\documentclass[10pt,twocolumn,letterpaper]{article}
\ifdefined\pdfminorversion\pdfminorversion=7\fi
\usepackage[T1]{fontenc}
\usepackage[pagenumbers]{cvpr}
\usepackage{times,graphicx,amsmath,amssymb,booktabs,array,microtype}
\microtypesetup{expansion=false}
\usepackage[dvipsnames]{xcolor}
\definecolor{cvprblue}{rgb}{0.21,0.49,0.74}
\definecolor{ink}{HTML}{000000}
\definecolor{mute}{HTML}{3E536B}

\newcommand{\win}[1]{{\color{black}\bfseries #1}}
\usepackage[pagebackref,breaklinks,colorlinks,allcolors=cvprblue]{hyperref}
\def\confName{CVPR}\def\confYear{2027}
\newcommand{\method}{CSVR}

\title{CSVR: \texorpdfstring{\underline{C}ode}{Code} as a World
\texorpdfstring{\underline{S}imulator}{Simulator},
\texorpdfstring{\underline{V}ideo}{Video} Models as Real-Time
\texorpdfstring{\underline{R}enderers}{Renderers}}
\makeatletter
\DeclareRobustCommand{\authorDagger}{{\font\csvrdagger=ptmr8r at \f@size pt\relax\csvrdagger\char134}}
\makeatother
\author{%
Junhao Chen\textsuperscript{1}\quad Saining Zhang\textsuperscript{2}\quad Weiqing Xiao\textsuperscript{3}\quad Mingjin Chen\textsuperscript{4}\quad Yuanbo Lyu\textsuperscript{1}\quad Ke Gui\textsuperscript{1}\\[-0.1ex]
Henghaofan Zhang\textsuperscript{1}\quad Mingze Sun\textsuperscript{1}\quad Jiawei Weng\textsuperscript{2}\quad Renkai Luo\textsuperscript{1}\quad Rui Qian\textsuperscript{2}\\[-0.1ex]
Jiarui Guo\textsuperscript{1}\quad Zichen Dang\textsuperscript{4}\quad Zongzheng Zhang\textsuperscript{1}\quad Chaojian Li\textsuperscript{5}\quad Hao Zhao\textsuperscript{1,\authorDagger}\\[0.55ex]
{\normalsize \textsuperscript{1}Tsinghua University\qquad \textsuperscript{2}Nanyang Technological University\qquad \textsuperscript{3}Nanjing University}\\[0.2ex]
{\normalsize \textsuperscript{4}The Hong Kong Polytechnic University\qquad \textsuperscript{5}The Hong Kong University of Science and Technology}\\[0.95ex]
{\small\href{https://yisuanwang.github.io/CSVR}{Project Page: \nolinkurl{https://yisuanwang.github.io/CSVR}}\qquad \authorDagger\ Corresponding author}}
\makeatletter
\hypersetup{pdftitle={CSVR: Code as a World Simulator, Video Models as Real-Time Renderers},
  pdfauthor={Junhao Chen, Saining Zhang, Weiqing Xiao, Mingjin Chen, Yuanbo Lyu, Ke Gui, Henghaofan Zhang, Mingze Sun, Jiawei Weng, Renkai Luo, Rui Qian, Jiarui Guo, Zichen Dang, Zongzheng Zhang, Chaojian Li, Hao Zhao}}
\g@addto@macro\@maketitle{%
  \noindent\begin{minipage}{\textwidth}\centering
  \includegraphics[width=.902\linewidth]{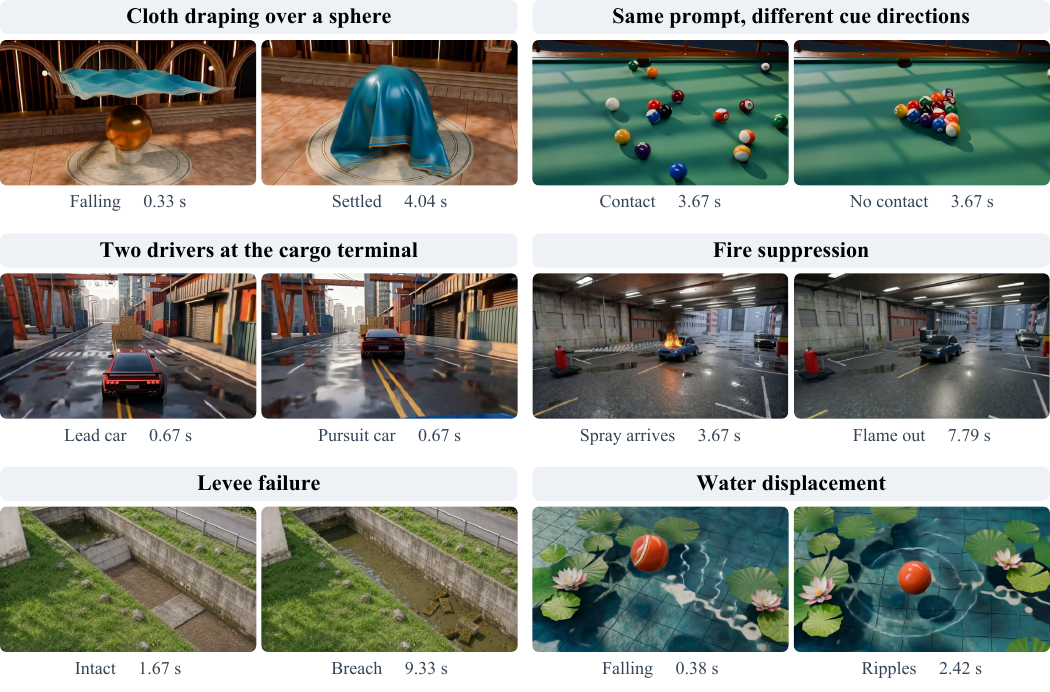}\par
  \def\@captype{figure}\captionsetup{hypcap=false}%
  \caption{\textbf{Physical interactions and shared views.} A fixed prompt requests a billiard break. The rack scatters only when the simulated cue ball makes contact (Fig.~\ref{fig:cue-directions}). Two drivers approach the same crates (Fig.~\ref{fig:terminal}). Other pairs show changes over time.}
\label{fig:teaser}
  \end{minipage}\par\vspace{3pt}%
}
\makeatother
\begin{document}\addtocontents{toc}{\protect\setcounter{tocdepth}{-1}}\maketitle

\begingroup
\renewcommand{\endabstract}{\par}
\begin{abstract}
An action outside the camera view can determine what a player
should do next. \method\ maintains a persistent 3D simulation and
projects its state into shaded coarse RGB video for each camera. We train a causal LTX-2.5 renderer on paired engine videos,
prioritize incoming guides early in denoising, and overlap generation
with decoding. Across six worlds, motion endpoint error on sites where
two simulator renders agree is 0.70 pixels with shaded RGB, 0.87
with white mesh and 1.03 with a structural proxy. On WorldDraft,
the true timing ranks first among 15 alignments with a separate render
in 40 of 48 scenes with simulation guides and 19 with abstract guides.
After a viewpoint change, a controller using only displayed frames
responds correctly to both action outcomes in seven of eight settings
with current RGB guides and none with frozen target poses. A two-step
renderer presents 24.01 FPS on one H800 at a median frame age of
1.62~s. With pre-encoded guides, two H800s deliver 25.45 FPS.
\end{abstract}
\endgroup
\clearpage

\begingroup
\clubpenalty=10000
\widowpenalty=10000
\section{Introduction}
A teammate lowers a bridge while a player looks away.
When the player turns back, the position of the deck determines
whether it is safe to cross. Robots face a similar problem when a
gripper hides a contact~\cite{Chen_2026_CVPR_hvg3d,ye2026worldcast}. In both settings, the
next action depends on seeing the effect of an earlier one.

Action-conditioned generators turn camera controls and instructions
into video~\cite{bruce2024genie,valevski2025gamengen,huang2026solarwm,zhang2026matrixgame4}.
History helps preserve appearance, and persistent geometry supports
reprojection across views~\cite{lin2026vista4d,zhao2026spatia,huang2026beingbeforeseeing}.
Yet the same camera history can precede two outcomes.
If the latch sticks, the bridge stays raised. A renderer needs access
to the state that changed outside the field of view.

Generative renderers synthesize video from explicit scenes~\cite{li2026generativerenderers,gu2025diffusionshader,liang2025diffusionrenderer}.
Agents can build 3D assets~\cite{chen2025idea23d,lyu2026partbloom,gao2026codeverse},
assemble scenes~\cite{tang2025unrealllm,xiao2026roomwright,li2026sceneagent} and implement playable rules~\cite{yin2026autoue,jiang2026opengame,wu2026code2games}.
We connect these capabilities through live code-to-video.
In \method, a program maintains one world for all cameras.
The simulator resolves contact and projects the updated state into
shaded coarse RGB. Color separates adjacent parts and cast shadows
reveal changes in support. We retain detailed geometry at contacts
while using simple materials elsewhere.

We adapt LTX-2.5 to paired coarse and detailed renders. Each view has its own appearance anchor and history. When the guide changes,
the causal student prioritizes new evidence early in denoising.
A streaming pipeline delivers the resulting frames to each browser,
where a viewer can act on the visible outcome (Fig.~\ref{fig:teaser}).

We test this design by changing one command and replaying the same
camera path. A controller must continue after success and retry after
failure. Freezing only the target pose in the guide eliminates paired
success on displaced returns. On WorldDraft, simulation guides more
than double the number of scenes in which CSVR recovers the timing
of an independent reference.

Our contributions span training, rendering and delivery.
\begin{itemize}\setlength\itemsep{0pt}
\item Simulator-Conditioned Adaptation (SCA) uses paired engine views
  to train a causal renderer that transfers motion across changes
  in scene detail.
\item State-Prioritized Causal Rendering (SPCR) weights current evidence
  against bounded visual history during denoising, with optional
  updates localized to the affected objects.
\item Pipelined Stream Execution (PSE) overlaps encoding, generation
  and decoding. We measure both the age of displayed frames and
  whether the next action succeeds.
\end{itemize}

\section{Related Work}
\subsection{Executable worlds and code-to-video}
Programs specify animations~\cite{Chen_2026_CVPR_LottieGPT}, editable 3D scenes~\cite{sun2023threeDgpt,hu2024scenecraft,gui2026worldsmith,lin2026procedura}
and rules for planning~\cite{tang2024worldcoder,lehrach2025codeggp,wang2026codeworld}. Rendered previews guide video
synthesis and editing~\cite{lv2023gpt4motion,li2026videococo,wang2026videocoder,zheng2026proxyeditor,mao2026lynnreal}.
Code Video Model~\cite{liang2026codevideomodel} drops the proxy video after the early denoising steps.
\method\ retains the current guide through the final step of each chunk.
Code world models project state into visual controls~\cite{chen2026codingbrain,fang2026coder,huang2026programmable,zhai2026worldruler,wu2026boxworld,li2026fightworld}
and revise objects as actions arrive~\cite{yang2026oneira,liu2026mallea,zhou2026statestream}.
Related systems execute embodied tasks~\cite{luo2026mundo,chen2026navcwm,liu2026stcwm,zhang2026code2worlds}
or separate game logic from appearance~\cite{gamedirector2026,zhang2026zing,he2026gamewm}.
Multiple players can share one world~\cite{li2026cocodeworld,ye2026worldcast,ma2026cswm,kim2026twinloop}.
A player may still see the previous state while the renderer catches up.
\method\ measures when a change becomes visible and tests whether
the next action succeeds.

\subsection{Generative rendering and spatial memory}
Renderers use projected tracks~\cite{gu2025diffusionshader,zheng2026versecrafter,chen2026dar,xu2026proxy2world,zhang2026gencine,zhao2026drivectrl},
geometry and material buffers~\cite{liang2025diffusionrenderer,beisswenger2025framediffuser,huang2026worldrenderer,zeng2026rgbx,lu2026neuralsrender,huang2025x2video},
or several controls together~\cite{guo2026lightcrafter,azer2026bodybridge,nvidia2025cosmostransfer}.
Coarse RGB carries shape and appearance~\cite{gomez2026coarsetoreal,cohenbar2026realmaster,liu2026anygamerenderer,zhou2026proxyup}
at different levels of detail~\cite{wang2026cwm2,wu2026wizard,ji2026codadavinci}.
Pose and motion cues direct actors and cameras~\cite{wang2024motionctrl,shin2026motionstream,chen2026dancetogether,li2026camloop4d}.
Geometry supports revisits~\cite{zhao2026spatia,lin2026vista4d,fang2026agiworld,ma2026closingloop,huang2026worldweave,yu2026gsexplorer}
and anchors features in space~\cite{shin2026meshtoremember,huang2026beingbeforeseeing,lin2026memorenderer,tian2026eidetic}.
Live renderers process engine frames or buffers~\cite{zhan2026magpie,wang2026playrender,lin2026alaya,huang2026edenlive,zhang2026uniworld}.
Few-step causal models~\cite{yin2025causvid,huang2025selfforcing} accept streaming references~\cite{huang2026solarwm,fang2026solarrenderer,lu2026streamrender,liao2026streamingcwm,wang2026contextrenderer}.
Caching and parallelism limit cost~\cite{li2026rollingsink,zhang2026memoryforcing,gao2026attnforcing,yang2025longlive,chen2026longlive2,jin2026waveforcing,li2026freqforcing,li2026solvideoinferenceengine}. When an object moves
during an occlusion, its previous appearance remains useful but its
cached location becomes stale. \method\ gives the current guide more weight early in denoising,
using recent video to maintain local appearance.

\subsection{Physical prediction and feedback}
Physics-guided video uses reconstructed scenes~\cite{liu2024physgen,chen2025physgen3d,chen2026one,li2025wonderplay}
or simulated motion~\cite{liu2026realwonder,lin2025controlhair,lee2026dexplicit,zhang2026playgen2,nvidia2026cosmosinteractive,wang2026demofoundry}.
Semantic parts localize 3D edits~\cite{weng2026feedforward}. For cloth, generation
and digitization methods provide sewing patterns and surface
textures~\cite{weng2026garmentgpt,chen2026unigarment}. Simulation also requires joints for articulated
objects~\cite{lyu2026rfw,zhang2026usdcraft} and material behavior for deformable ones~\cite{guo2026rfw}.
Such assets can be composed into scenes for a given task~\cite{weng2026rfw}.
Whether generated video preserves their motion is a separate question.
Benchmarks assess plausibility~\cite{bansal2024videophy,motamed2025physicsiq,li2025worldmodelbench,gao2026wmle},
measure physical errors~\cite{kang2025phyworld,wang2026gauge,jain2026rigidbench,chen2026pvbench,su2026vidphysoracle} or vary initial conditions~\cite{li2026physresponse,luo2026fliptest}.
Others test occluded events~\cite{ma2026outofsight,shin2026unobserved}, executable rules~\cite{peng2026exeworldbench,chan2026state,ying2026wbench,wang2026strideworld,ding2026playworld}
and adherence to guides~\cite{huang2026prowbench,hou2026worlddraft,wu2026boxworld}.
Rendered rollouts support evaluation~\cite{shang2026worldarena,zhao2026dreamexe}
and learning~\cite{chen2026physloop,chi2026agentgarten,wu2026fastcwm}. \method\ tests whether a controller
can distinguish two outcomes from the displayed frames in time
to choose its next action.

\clearpage
\endgroup

\twocolumn[{\centering
\includegraphics[width=\textwidth]{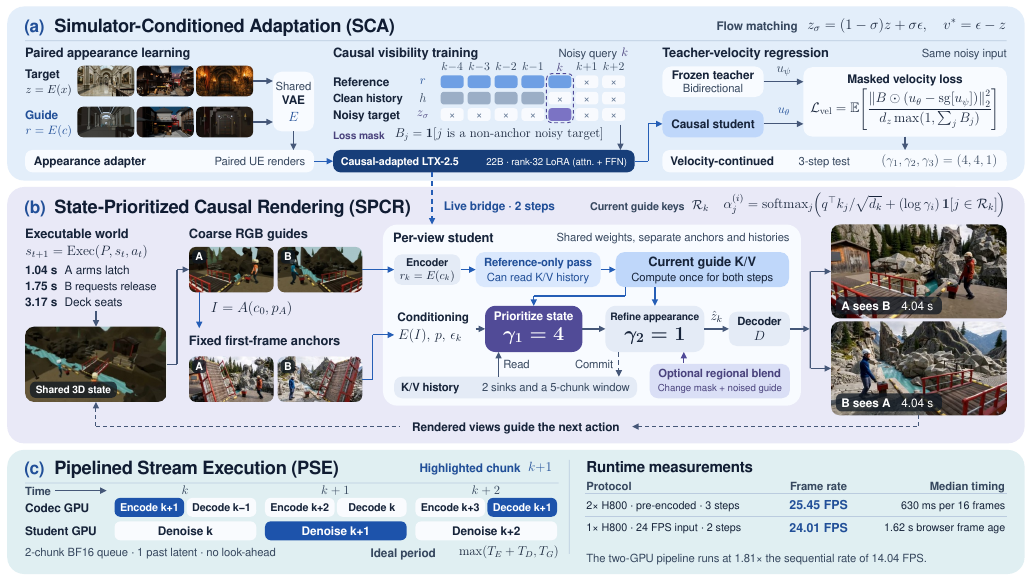}\par
\captionsetup{hypcap=false}\captionof{figure}{\textbf{CSVR multiplayer architecture.} (a) SCA trains one renderer on paired Unreal Engine (UE) videos. (b) A shared simulator applies the actions of $N$ players. Each player has one camera, an anchor and a separate history. The bridge shows two views with guide weights $(4,1)$. Three steps use $(4,4,1)$ (Eq.~\ref{eq:priority}). (c) PSE overlaps generation and codec work. We measure chunk intervals and browser frame age separately (Tables~\ref{tab:wmb74}b and~\ref{tab:budget138}).}
\label{fig:system}\vspace{10pt}}]
\section{Method}
\subsection{Overview}
In a world with $N$ players, player $v\in\{1,\ldots,N\}$ controls one
camera and supplies action $a_t^v$ at frame $t$. The program $P$
advances a shared state $s_t$ under the joint action
$\mathbf a_t=(a_t^1,\ldots,a_t^N)$. The state stores object identities,
poses and physical variables. We use validated programs for live control
and separately test initialization $P=C_\eta(o_0,d)$ by a coding model
$C_\eta$ with parameters $\eta$, image $o_0$ and description $d$.
Rasterizer $R$ projects the state into guide $c_t^v$ using camera
pose $\kappa_t^v$ and detail settings $\rho$.
\begin{equation}
\begin{aligned}
s_{t+1}&=\operatorname{Exec}(P,s_t,\mathbf a_t),\\
c_t^v&=R(P,s_t,\kappa_t^v;\rho).
\end{aligned}
\label{eq:world}
\end{equation}
Each tick requires one state update and $N$ projections. Objects continue to interact outside the field of view.

Figure~\ref{fig:system} illustrates the case $N=2$. SCA trains one
set of renderer weights for all views. For each player, an image
editor $A$ converts the opening guide and prompt $p_A$ into an anchor
$I^v=A(c_0^v,p_A)$. SPCR combines this anchor with the player's
arriving guides and bounded history. PSE delivers frames to each
client for the next action. We omit $v$ below when describing one view.

\subsection{Simulator-Conditioned Adaptation}
\paragraph{Paired appearance learning.}
Let $E$ and $D$ be the video encoder and decoder, respectively. Training pairs
contain a material reference sequence $c$, a detailed target $x$ and scene
prompt $p$. We write reference latents $r=E(c)$ and target latents $z=E(x)$.
The first target frame supplies the appearance anchor. For Gaussian noise
$\epsilon\sim\mathcal N(0,\mathbf I)$ and noise level $\sigma\in[0,1]$, latent
flow matching uses
\begin{equation}
 z_\sigma=(1-\sigma)z+\sigma\epsilon,\qquad
 v^*=\epsilon-z.
 \label{eq:interpolant}
\end{equation}
Here $\mathbf I$ is the identity covariance and $v^*$ the target velocity.
The task adapter learns the reference-to-appearance correspondence with the
pretrained backbone and its released sampling adapter. Low-rank updates
parameterize adaptation in attention and feed-forward projections.

\paragraph{Training causal visibility.}
We divide the reference, clean history and noisy target into chunks indexed
by $k$. Reference queries can read current and earlier reference tokens
and past clean history. Target queries can also read their own noisy
chunk. Only non-anchor noisy targets contribute to the flow loss
\begin{equation}
 \mathcal L_{\mathrm{FM}}=
 \mathbb E\left[\frac{\|B\odot
 (v_\theta^{\mathrm{causal}}(z_\sigma;r,h,p,\sigma)-v^*)\|_2^2}
 {d_z\max(1,\sum_j B_j)}\right].
 \label{eq:flow}
\end{equation}
Here $\theta$ denotes trainable weights and $h$ the clean history.
The binary mask $B_j$ selects supervised tokens, each of dimension $d_z$.
The product $\odot$ broadcasts the mask across features.

\paragraph{Teacher-velocity regression.}
The velocity-continued student starts from causal adaptation. At the same noisy
trajectory point in Eq.~\ref{eq:interpolant}, it matches a frozen bidirectional
teacher $v_\psi^{\mathrm{full}}$ with parameters $\psi$.
\begin{equation}
 \begin{aligned}
 u_\theta&=v_\theta^{\mathrm{causal}}(z_\sigma;r,h,p,\sigma),\\
 u_\psi&=v_\psi^{\mathrm{full}}(z_\sigma;r,h,p,\sigma),\\
 \mathcal L_{\mathrm{vel}}&=
 \mathbb E\left[\frac{\|B\odot(u_\theta-\operatorname{sg}[u_\psi])\|_2^2}
 {d_z\max(1,\sum_j B_j)}\right].
 \end{aligned}
 \label{eq:loss}
\end{equation}
The stop-gradient operator $\operatorname{sg}$ fixes the teacher.
The student prediction $u_\theta$ uses the causal mask and the teacher
prediction $u_\psi$ uses the full clip. We evaluate both the causal
checkpoint and its velocity-continued version.

\subsection{State-Prioritized Causal Rendering}
Let $r_k$ be the encoded incoming reference chunk, $h_k$ the committed target
cache and $\epsilon_k$ seeded target noise. Let $b_k$ be the last source-frame
index used to encode $r_k$ and $m(\tau)$ the latest frame received at wall-clock
time $\tau$. The student generates
\begin{equation}
 \hat z_k=G_\theta(r_{\le k},E(I),p,h_k,\epsilon_k),
 \qquad b_k\le m(\tau).
 \label{eq:renderer}
\end{equation}
$G_\theta$ integrates the trained velocity model. Each chunk uses bounded
history and its arrived reference, including later frames within the chunk.
We fix the anchor and commit the cache at the last step. The decoder outputs
$\hat x=D(\hat z_{0:K})$, where $K$ is the final chunk index.

New simulator evidence can conflict with established target history. For
example, the source may open a gate while the generated history retains its
closed silhouette. At denoising step $i$, let $q$ be a target query and
$k_j,v_j$ the key and value at position $j$. For current-reference positions
$\mathcal R_k$, SPCR uses
\begin{equation}
 \begin{aligned}
 \alpha_j^{(i)}&=\operatorname{softmax}_j\left(
 \frac{q^\top k_j}{\sqrt{d_k}}+
 \log\gamma_i\,\mathbf1[j\in\mathcal R_k]\right),\\
 o^{(i)}&=\sum_j\alpha_j^{(i)}v_j.
 \end{aligned}
 \label{eq:priority}
\end{equation}
The key dimension is $d_k$, $\alpha_j^{(i)}$ is the attention weight,
$o^{(i)}$ the attention output, $\gamma_i$ the priority multiplier, and
$\mathbf1[\cdot]$ the indicator function. Repeating identical reference keys
and values $\gamma_i$ times implements this log prior for integer multipliers.
A reference-only pass computes them once, and history stores a single copy.
Reusing this pass approximates repeated evaluation of timestep-modulated
reference activations.
We use $(4,4,1,1)$, $(4,4,1)$ and $(4,1)$ for four, three and two steps.
Thus $(4,1)$ multiplies the current guide's unnormalized attention
weight by four at the first step and restores unit weight at the second.
The cache pins two initial chunks and uses a five-chunk rolling window.

\paragraph{Regional state updates.}
We adapt noise-and-denoise guidance~\cite{meng2022sdedit} to changes localized
by the simulator. At step noise level $\sigma_i$, we blend the noise-matched
guide $(1-\sigma_i)r_k+\sigma_i\epsilon_k$ into the projected region of the
target latent before the final denoising step. The appendix specifies the
region weights and compares a spatially uniform blend at the same budget.
An idle simulator fork provides reference differences for signed updates.
For the rolling-camera test, we use three steps during the first
80 source frames after a follow-up. We then restore two steps and refresh
the two pinned history pages from committed chunks. This retains the
bounded cache and adds no transformer pass at refresh time.

\subsection{Pipelined Stream Execution}
On two H800s, one GPU encodes guides and decodes video while the other
denoises. A two-chunk BF16 queue allows generation of chunk $k+1$ during
decoding of chunk $k$. A full queue blocks the producer. The decoder
uses one latent frame of left context and no look-ahead. It emits nine
frames initially and sixteen thereafter. On one GPU, the stages share
a CUDA context and synchronize through stream-local events.

Let $T_E$, $T_G$ and $T_D$ denote encoding, generation and decoding service
times. Sequential execution has a chunk period of $T_E+T_G+T_D$. With
encoding and decoding on one device and denoising on another, the ideal
steady-state period is $\max(T_E+T_D,T_G)$ before transfer and queue overhead.
The supplied-guide protocol begins with encoded reference latents.

We measure warm output cadence directly. If $\tau_k^{\mathrm{out}}$ is the
publication time of decoded chunk $k$, $n_k$ its new-frame count, and
$\mathcal W$ the chunks following warm-up, then
\begin{equation}
 \Delta_k=\tau_k^{\mathrm{out}}-\tau_{k-1}^{\mathrm{out}},\qquad
 F_w=\frac{\sum_{k\in\mathcal W}n_k}{\sum_{k\in\mathcal W}\Delta_k}.
 \label{eq:delivery}
\end{equation}
We omit five initial chunks and include the last. For live input, displayed
frame $t$ has age
$L_t=\tau_t^{\mathrm{disp}}-\tau_t^{\mathrm{cap}}$, from source capture
begin to receipt of the browser's presentation callback. When the trace
starts at guide publication, we report publication-to-display age.
For action $j$,
we measure $L_j^{\mathrm{act}}=\tau_j^{\mathrm{vis}}-\tau_j^{\mathrm{cmd}}$.
Here $\tau_j^{\mathrm{cmd}}$ is the simulator's command receipt time and
$\tau_j^{\mathrm{vis}}$ is the callback receipt for the first frame of
the verified response window. This onset can precede the decision,
which requires six consecutive acknowledged frames.

\section{Experiments}

\subsection{Experimental setup}
\paragraph{Data.}
We render new camera trajectories in Lumera-2K scenes~\cite{chen2026engine}.
Paired views share a camera path. We simplify meshes, downsample textures
or replace selected objects with boxes in the guide. At 24 FPS, 16,445 UE windows and 2,470 windows labeled W3 total 19.48 hours of paired observations.
The legacy evaluation suite shares capture parents with 3,508 training
windows (Sec.~\ref{sec:data-audit}). For live tests, we pair delivered
and withheld commands under the same initial conditions. We evaluate
prediction from initial images on WorldModelBench, WMLE and Physics-IQ,
rules on WorldState-Bench and supplied guides on PROWBench and
WorldDraft~\cite{li2025worldmodelbench,gao2026wmle,motamed2025physicsiq,chan2026state,huang2026prowbench,hou2026worlddraft}.

\paragraph{Implementation.}
We adapt the LTX-2.5 22B transformer with rank-32 updates to attention
and feed-forward projections. The released sampling adapter supplies the
few-step prior. Training starts with appearance adaptation and continues
with causal visibility. We evaluate teacher-velocity regression as a
third stage. Causal training uses AdamW, learning rate $10^{-4}$, gradient
clipping at 1.0 and one example per worker. Velocity regression uses
eight workers, one example each, at $3\times10^{-6}$. Each chunk contains
two latent frames. We fix the prompt, seed, anchor and trajectory within
each matched guide comparison. MiniMax H3 refines initial views of authored
worlds. Predictive benchmarks start from the supplied image.
MuJoCo and Rapier simulate rigid contacts. We reconstruct Genesis particle
surfaces with pySplashsurf and render them in Blender.

We target 24 FPS at $960\times544$. We use eight steps for the teacher,
three for PROWBench and inferred programs, and four for the CSVR
student on WorldDraft and WorldModelBench. Teacher and student task-adapter strengths
are 1.2 and 1.0. We report GPU counts for each deployment.
We measure file publication and browser presentation separately. In all
ranked tables, \win{bold} marks the best value and \underline{underlining}
the runner-up within the stated comparison.

\begin{table*}[!tp]
\centering\small\setlength{\tabcolsep}{4pt}
\begin{minipage}[t]{.50\textwidth}
\centering
\win{(a) Predictive quality on WorldModelBench}\par
\begin{tabular}{lrrrr}
\toprule
Method & Instr. $\uparrow$ & Phys. $\uparrow$ & Common $\uparrow$ & Total $\uparrow$\\
\midrule
LongLive 2.0 5B & 2.103 & 4.706 & 1.666 & 8.474\\
LTX-2.5, eight steps & \win{2.354} & 4.723 & 1.786 & \underline{8.863}\\
EdenLive 5B & 1.717 & \win{5.000} & \win{1.949} & 8.666\\
Self Forcing 1.3B & 2.266 & 4.303 & 1.594 & 8.163\\
CSVR, repeated $I_0$ & 1.994 & \underline{4.826} & 1.743 & 8.563\\
Clay, empty guide & 2.266 & 4.794 & \underline{1.846} & \win{8.906}\\
Layout, empty guide & \underline{2.334} & 4.720 & 1.763 & 8.817\\
\midrule
Frozen $I_0$ control & 1.929 & 5.000 & 1.963 & 8.891\\
\bottomrule
\end{tabular}

\end{minipage}\hfill
\begin{minipage}[t]{.47\textwidth}
\centering
\win{(b) Pre-encoded guides on two H800s}\par
\begin{tabular}{lrr}
\toprule
Execution & Interval (ms) $\downarrow$ & FPS $\uparrow$\\
\midrule
Sequential decoding & \underline{1142.28} & \underline{14.04}\\
Pipelined execution & \win{630.35} & \win{25.45}\\
\bottomrule
\end{tabular}

\par\smallskip
\win{(c) Paced browser delivery on one H800}\par
\begin{tabular}{rlrr}\toprule
Input FPS & Renderer & FPS $\uparrow$ & Age (s) $\downarrow$\\\midrule
20 & CSVR & \win{20.08} & \underline{1.65} \\
 & EdenLive & \underline{20.06} & \win{1.29} \\
24 & CSVR & \underline{22.09} & \underline{3.46} \\
 & EdenLive & \win{23.99} & \win{1.28} \\
\bottomrule\end{tabular}
\end{minipage}
\caption{\win{Prediction and delivery under separate protocols.} (a) We evaluate 121 frames at $960\times544$ and 24 FPS for the same 350 WorldModelBench inputs per method. The first three metrics have maxima of 3, 5 and 2. CSVR and EdenLive repeat $I_0$. Clay and Layout use eight steps with empty guides. Rankings exclude the frozen control. Totals use unrounded scores. (b) We take separate medians over three scenes. Each run reports median chunk spacing and total FPS for ten 16-frame chunks after five warm-up chunks. (c) Four runs per model and input rate. Age runs from guide publication to acknowledged playback over frames 73--728. CSVR uses three steps and EdenLive four.}
\label{tab:wmb74}
\end{table*}

\subsection{Live consequences and closed-loop action}
\label{sec:interaction}
\paragraph{Acting on a visible change.}
\begin{table}[!t]
\centering\small\setlength{\tabcolsep}{3pt}
\setlength{\tabcolsep}{1pt}\begin{tabular*}{\linewidth}{@{\extracolsep{\fill}}lrrr@{}}
\toprule
One H800 & Complete $\uparrow$ & FPS $\uparrow$ & Age (s) $\downarrow$ \\
\midrule
CSVR, early & \win{12} & 23.98 & 1.68 \\
CSVR, uniform & \underline{8} & 24.02 & \underline{1.51} \\
CSVR, continued & 5 & \win{24.04} & 1.53 \\
EdenLive & \win{12} & \underline{24.03} & \win{1.28} \\
\bottomrule
\end{tabular*}
\caption{Action selection from 12 browser streams. Completion requires a correct command within 4~s and subsequent shuttle travel. Age starts at guide publication.}
\label{tab:heldout-live189}
\end{table}

In three workcells, a controller must continue if a hidden actuator
succeeded and retry otherwise. It sees only the browser video and waits
for six consecutive frames to agree. Success requires the correct command
within four seconds and at least 0.90~m of simulated travel. Across two
views and both outcomes, scheduled CSVR and EdenLive complete all 12
trials (Table~\ref{tab:heldout-live189}). A fixed action completes six.

\paragraph{What happened out of view?}
\begin{table}[!htbp]\centering\small
\setlength{\tabcolsep}{1pt}\begin{tabular*}{\linewidth}{@{\extracolsep{\fill}}lrrrr@{}}
\toprule
 &\multicolumn{2}{c}{Same pose} &\multicolumn{2}{c}{Shifted pose}\\
\cmidrule(lr){2-3}\cmidrule(lr){4-5}
Guide and model & All $\uparrow$ & Both $\uparrow$ & All $\uparrow$ & Both $\uparrow$\\
\midrule
CSVR, white mesh & \win{16}&\win{8}&\win{16}&\win{8}\\
CSVR, current RGB & \underline{15}&\underline{7}&\underline{15}&\underline{7}\\
CSVR, frozen object &7&0&7&0\\
EdenLive, current RGB &12&4&11&3\\
\bottomrule
\end{tabular*}
\caption{Off-screen changes. All counts completed trials out of 16. Both counts configurations out of eight where the controller succeeds after both an applied and a withheld request.}
\label{tab:returns}
\end{table}

The camera turns away while a mechanism moves, then returns to the same
pose or a displaced one. We test both hidden outcomes per configuration.
A pair succeeds only if the controller completes both trials. Freezing
the manipulated body in the guide preserves the camera path and the
underlying simulation, yet eliminates all paired successes
(Table~\ref{tab:returns}). White mesh also conveys the clearance cue.
These results isolate the importance of the updated object pose.

\begin{figure*}[t]\centering
\includegraphics[width=\textwidth]{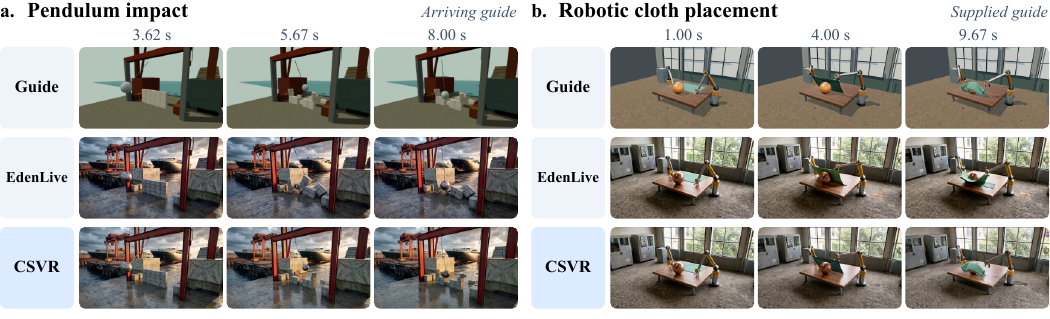}
\caption{\textbf{Matched trajectories.} (a) The command arrives at 3.67~s. The middle frame reaches the browser 4.40~s later for CSVR and 3.35~s later for EdenLive. CSVR preserves the separation between displaced blocks. (b) With the same supplied guide, CSVR keeps the cloth over the sphere after release. Columns align by simulator time.}
\label{fig:teacherstudent75}\end{figure*}

\paragraph{Timing the response.}
At 20 FPS input, three-step CSVR presents 20.08 FPS. At 24 FPS, the
browser falls behind and median age reaches 3.46~s (Table~\ref{tab:wmb74}c).
In a separate matched load test, two steps sustain 24.01 FPS at 1.62~s
median age (Table~\ref{tab:budget138}). Across four action--idle pairs,
EdenLive displays the first verified cues sooner on three. CSVR
preserves the separated blocks in the remaining pair (Fig.~\ref{fig:teacherstudent75}).

\subsection{Predictive and guided generation}
\begin{table}[t]
\centering\small\setlength{\tabcolsep}{2.3pt}
\setlength{\tabcolsep}{1pt}\begin{tabular*}{\linewidth}{@{\extracolsep{\fill}}lrrrr@{}}
\toprule
Method & Valid & Gate $\uparrow$ & Meas. $\uparrow$ & $S_{38}$ $\uparrow$\\
\midrule
Clay, empty guide & 132 & 71.2 & 52.7 & $[29.081,42.239]$\\
Layout, empty guide & 136 & 65.4 & 48.9 & $[28.940,39.466]$\\
Pretrained LTX & 143 & 69.2 & 43.7 & $[31.015,36.936]$\\
CSVR, repeated $I_0$ & 143 & 51.7 & 33.6 & $[22.126,28.047]$\\
EdenLive 5B & 151 & 23.2 & 19.9 & $[13.871,14.529]$\\
Self Forcing 1.3B & 151 & 31.8 & 16.6 & $[14.851,15.509]$\\
\bottomrule
\end{tabular*}
\caption{WMLE on 38 tasks with four seeds. Gate and measurement percentages use valid requests. $S_{38}$ assigns unscored requests the extremes of $[0,1]$ and scales by 100. These bounds can overlap, so we leave rows unranked.}
\label{tab:wmle74}
\end{table}

\paragraph{Prediction from an image.}
On WorldModelBench, four-step CSVR scores 8.563, exceeding Self Forcing
by 0.400 (95\% CI $[0.203,0.600]$). EdenLive scores 8.666 and a frozen
frame scores 8.891. Thus a high score alone provides little evidence of
action control. Automatic initialization yields executable programs for
71 of 350 images. On these 71, program guides lower mean scores by 0.535
for three-step CSVR and 0.310 for EdenLive relative to a repeated image.
On 38 shared WMLE tasks, CSVR's lower bound exceeds both streaming
baselines' upper bounds. Pretrained LTX-2.5 scores higher (Table~\ref{tab:wmle74}).

\paragraph{Physical prediction.}
From an initial frame, CSVR scores 30.87 on 198 Physics-IQ Original
views. The paired difference is 0.79 vs. pretrained LTX-2.5 (95\% CI
$[-6.58,9.42]$) and 8.39 vs. EdenLive ($[5.11,12.06]$). The frozen frame
scores 23.45. On reference frames with motion, pretrained LTX-2.5 has
higher IoU (4.53\% vs. 1.83\%). In 38 solid-mechanics experiments,
CSVR scores 38.71 and EdenLive 27.52. The 15 fluid trials
give a smaller gap of 5.20 points (Table~\ref{tab:iq117}).

\paragraph{Recovering the timing of a scene.}
We align each WorldDraft video with its separate Previs
render. We test all 15 circular offsets of the measured flow sequence.
The correct offset ranks first in 40 of 48 CSVR scenes with Simulation
guides and 19 with Abstract guides. EdenLive improves from 33 to 41.
Removing the median translation in each interval preserves the trend
(Table~\ref{tab:phase-overall}). The two guides differ in both appearance
and geometry.

\paragraph{Which guide preserves the effect of an action?}
\begin{table}[!htbp]\centering\small
\setlength{\tabcolsep}{1pt}\begin{tabular*}{\linewidth}{@{\extracolsep{\fill}}lrrrr@{}}\toprule
 & \multicolumn{2}{c}{CSVR} & \multicolumn{2}{c}{EdenLive}\\
Guide & EPE $\downarrow$ & IoU $\uparrow$ & EPE $\downarrow$ & IoU $\uparrow$\\\midrule
Shaded RGB & \win{0.888} & \win{0.859} & \underline{1.394} & \win{0.844} \\
White mesh & \underline{1.300} & \underline{0.812} & 1.421 & 0.801 \\
Structural proxy & 1.530 & 0.784 & \win{1.390} & \underline{0.825} \\
\bottomrule\end{tabular*}
\caption{Five matched trajectories at seed 42. Each renderer receives the same camera path, anchor and prompt. We rank guides within each renderer using native RGB motion. EPE is in pixels. Table~\ref{tab:matched-sensitivity} varies the reference.}
\label{tab:guide-motion156}
\end{table}

\begin{figure*}[t]\centering
\includegraphics[width=\textwidth]{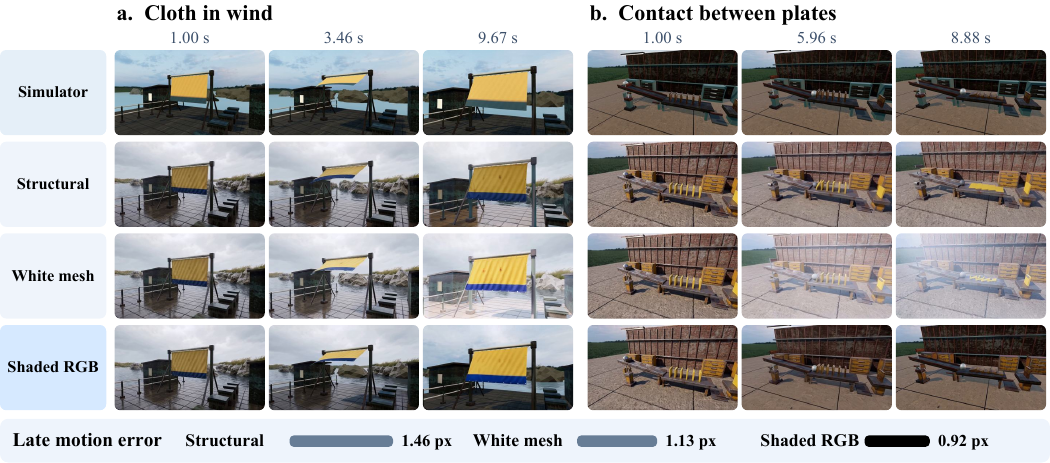}
\caption{\textbf{Changing the guide at fixed motion.} The top row shows the simulator. Each lower row shows CSVR video conditioned on the named guide. (a) A pinned cloth lifts and settles. (b) A ball knocks down a line of plates. With the structural guide, several plates merge into a single surface. The bars report late target motion EPE across all six worlds (Table~\ref{tab:same-world156}).}
\label{fig:guides}\end{figure*}

White mesh retains shape and lighting. A structural proxy
simplifies geometry~\cite{wang2026cwm2} (Fig.~\ref{fig:guides}). On five paths,
shaded RGB gives 0.89 pixels of endpoint error (EPE) for CSVR and
1.39 for EdenLive (Table~\ref{tab:guide-motion156}). Across 33 triplets,
RGB reduces CSVR error by 0.26 pixels over white mesh and 0.42 over
the proxy on native RGB motion (Table~\ref{tab:same-world156}).
Removing shadows raises EPE from 0.76 to 1.22 pixels across five scenes
and two seeds. RGB leads in all 15 applied trials. Its gain over
white mesh grows from 0.08 pixels with the command withheld to 0.53
with it applied (Table~\ref{tab:motion-pairs}). On changed regions, both
outputs match their own branch more closely in 15 of 15 RGB pairs,
13 white mesh pairs and ten structural pairs (Table~\ref{tab:branch-effects}).

At pixels that switch between wet and dry over 0.5~s, the wet
sample is darker in 87.1\% of RGB pairs, 84.1\% without chroma
and 61.3\% with white mesh (Table~\ref{tab:wet-switch}). All 126 sets preserve
the order of four programmed start times
(Table~\ref{tab:retime}).

\begin{table}[!htbp]
\centering\small
\setlength{\tabcolsep}{4pt}
\setlength{\tabcolsep}{1pt}\begin{tabular*}{\linewidth}{@{\extracolsep{\fill}}lrrr@{}}
\toprule
Renderer & ISR (\%) $\uparrow$ & LRA (\%) $\uparrow$ & Time (s) $\downarrow$\\
\midrule
CSVR & \underline{53.75} & \underline{60.25} & \underline{77.06} \\
EdenLive & \win{58.54} & \win{64.96} & \win{32.52} \\
\bottomrule
\end{tabular*}
\caption{PROWBench on 40 supplied-guide episodes. Success and adherence use the released evaluator. Median time includes initialization and video export on one H800.}
\label{tab:prow100}
\end{table}

On PROWBench, CSVR trails EdenLive by 4.8 percentage points in
interaction success (95\% CI $[-19.4,9.6]$). On a 729-frame
pendulum video, their position errors are 1.29 and 6.76 pixels.

\subsection{Ablation study}
\paragraph{SCA training stages.}
For each of five seeds, we run three checkpoints for 729 frames with the same guide, anchor, prompt, four steps and cache.
\begin{table}[t]
\centering\small\setlength{\tabcolsep}{3pt}
\setlength{\tabcolsep}{1pt}\begin{tabular*}{\linewidth}{@{\extracolsep{\fill}}lrrr@{}}
\toprule
Checkpoint & Coverage $\uparrow$ & Red hue $\uparrow$ & RMSE $\downarrow$\\
\midrule
Task-adapted & \underline{78.85} & 82.262 & --\\
Causal-adapted & \win{100.00} & \win{99.991} & \win{0.789}\\
Velocity continuation & \win{100.00} & \underline{99.866} & \underline{1.293}\\
\bottomrule
\end{tabular*}
\caption{Five seeds on a 729-frame sequence. Coverage and red hue are percentages. Full trajectory RMSE in pixels requires complete detection. Hue uses common support.}
\label{tab:sca77main}
\end{table}

After task adaptation, three seeds change the blue bob's color. Pooled coverage is 78.85\%.
Causal and continued checkpoints track all samples at 0.789 and 1.293
pixels RMSE (Table~\ref{tab:sca77main}). At three steps the causal checkpoint retains all six fracture outcomes and the continued model retains none (Sec.~\ref{sec:local}).

\begin{figure*}[t]\centering
\includegraphics[width=\textwidth]{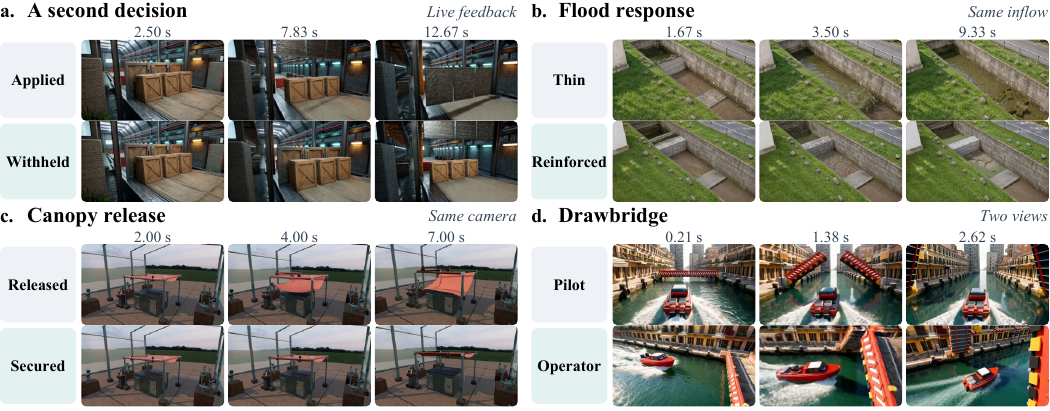}
\caption{\textbf{What changes after an action?} (a) A controller chooses its next action from the displayed shutter position. (b) Reinforcement reduces peak block displacement from 7.20 to 0.016~m under the same inflow. (c) Releasing a latch lets the fabric drop onto the cabinet. (d) The operator lifts the bridge and the pilot passes through (Fig.~\ref{fig:drawbridge}).}
\label{fig:overview75}\end{figure*}

\paragraph{When should the guide receive more weight?}
\begin{table}[t]
\centering\small\setlength{\tabcolsep}{3.2pt}
\setlength{\tabcolsep}{1pt}\begin{tabular*}{\linewidth}{@{\extracolsep{\fill}}lrrrrr@{}}
\toprule
Priority & Red $\downarrow$ & Blue $\downarrow$ & Mean $\downarrow$ & Hue (\%) $\uparrow$ & FPS $\uparrow$\\
\midrule
Unit & 1.81 & \underline{1.62} & 1.71 & \win{100.0} & \win{19.00}\\
Constant 4 & \win{1.34} & 1.70 & \underline{1.52} & 59.8 & 18.93\\
Scheduled & \underline{1.55} & \win{1.04} & \win{1.29} & \underline{99.9} & \underline{18.98}\\
\bottomrule
\end{tabular*}
\caption{Four steps and five seeds on a 729-frame pendulum sequence. Red and blue give centroid RMSE in pixels. Hue measures retained red color. The schedule is $(4,4,1,1)$. FPS is the median over seeds including
the final drain on two H800s.}
\label{tab:priority58}
\end{table}

Reversing $(4,1)$ to $(1,4)$ preserves the number of reference copies.
Early emphasis completes 12 of 12 fixed-view trials compared with seven
for late emphasis. On a new displaced-return test, both orders complete
13 of 16 trials (Table~\ref{tab:order}). Early weighting yields all 16 cues, three after the deadline. For four-step tracking, scheduling reduces mean error by
0.224 pixels relative to a constant weight of four. The red bob alone
favors constant weighting (Table~\ref{tab:priority58}).

\paragraph{Checkpoint and priority at three steps.}
\begin{table}[!t]
\centering\small\setlength{\tabcolsep}{3.2pt}
\setlength{\tabcolsep}{1pt}\begin{tabular*}{\linewidth}{@{\extracolsep{\fill}}lcrrr@{}}
\toprule
Checkpoint & Priority & Pair $\uparrow$ & Surface $\uparrow$ & File FPS $\uparrow$\\
\midrule
Causal & $(3,3,3)$ & \win{6} & \underline{15} & 24.95 \\
Causal & $(4,4,1)$ & \win{6} & 9 & \underline{24.99} \\
Continued & $(3,3,3)$ & \underline{5} & \win{18} & \win{25.02} \\
Continued & $(4,4,1)$ & \win{6} & \underline{15} & 24.98 \\
\bottomrule\end{tabular*}
\caption{Three-step sampling. Two AI readers, masked to method, score nine action--idle pairs and surface stability in 18 clips per row. FPS measures file delivery.}
\label{tab:factor138}
\end{table}

After continuation, scheduling recovers one cloth pair over a constant prior of equal weight. AI readers judge 15 versus 18 surfaces stable. Both causal settings pass six pairs (Table~\ref{tab:factor138}). Regional blending restores six fracture outcomes but also transfers coarse materials (Sec.~\ref{sec:local}).

\paragraph{Execution and context.}
With pre-encoded guides, overlapping denoising and decoding increases
median throughput by $1.81\times$ at fixed weights (Table~\ref{tab:wmb74}b).
At unit guide weight, one and two steps each complete all eight
trials. Four steps miss every deadline (Table~\ref{tab:steps194}).
Refreshing pinned history removes 21 duplicate detections in 36
late samples after a turn.

\paragraph{Object geometry in arriving guides.}
We hold source motion fixed across 16 live runs. Shaded coarse RGB
preserves both outcomes in all four action--idle pairs. Wire outlines
preserve two pairs (Table~\ref{tab:live-guide124}). With simple backgrounds, increasing target detail raises joint passes from two to four of eight (Table~\ref{tab:guide-factorial138}).

\begin{table}[!t]
\centering\small\setlength{\tabcolsep}{3.4pt}
\setlength{\tabcolsep}{1pt}\begin{tabular*}{\linewidth}{@{\extracolsep{\fill}}lrrrr@{}}
\toprule
Guide & Action $\uparrow$ & Idle $\uparrow$ & Pair $\uparrow$ & Browser FPS $\uparrow$ \\
\midrule
Wire & \underline{2} & \win{4} & \underline{2} & \underline{17.70} \\
Shaded RGB & \win{4} & \win{4} & \win{4} & \win{17.97} \\
\bottomrule
\end{tabular*}
\caption{Object representation on four live action--idle pairs per guide.
AI-assisted review uses displayed frames with guide labels hidden. FPS is the warm browser median on two H800s.}
\label{tab:live-guide124}
\end{table}

\subsection{Shared state across views}
RGB lowers motion error near the other vehicle in all six
views relative to white mesh (Table~\ref{tab:two-camera}). The larger idle-corrected
error averages 1.20 pixels for CSVR and 1.50 for EdenLive
(Table~\ref{tab:two-view-effects}). CSVR completes four spillway handoffs and
EdenLive two (Table~\ref{tab:live-spillway159}). All guides show the missed catch
(Fig.~\ref{fig:observer-branches}). RGB improves suit color agreement (91.5\%
vs.\ 57.9\% for gray and 56.6\% for white mesh) but not ball
localization (Table~\ref{tab:crew-agreement}). On paired color edits, $(4,4,1)$ raises
two-view accuracy from 9.5\% at unit priority to 54.3\% (Table~\ref{tab:cue-change}).

\section{Conclusion}
\method\ renders each camera from a shared simulation.
Updating object poses supports decisions after a camera returns.
Shading and color help reveal moving boundaries and distinguish
teammates. At 24 FPS, the delay from action to display
still limits how quickly a player can respond.

\clearpage
\section*{LLM Usage Statement}
We used AI tools to develop scene programs and analysis scripts, run experiments, prepare figures and edit the text. AI assistants also assessed sampled frames in the visual evaluations described in the supplement. The authors take responsibility for the methods, results and interpretation.

{\small\setlength{\bibsep}{0pt}\bibliographystyle{ieeenat_fullname}\bibliography{references}}

\clearpage
\hypersetup{pageanchor=true}
\input{supplement/contents}
\appendix
\addtocontents{toc}{\protect\setcounter{tocdepth}{1}}
\setcounter{figure}{0}\setcounter{table}{0}\setcounter{equation}{0}
\renewcommand{\thesection}{S\arabic{section}}
\renewcommand{\thefigure}{S\arabic{figure}}
\renewcommand{\thetable}{S\arabic{table}}
\renewcommand{\theequation}{S\arabic{equation}}
\renewcommand{\theHfigure}{supp.\arabic{figure}}
\renewcommand{\theHtable}{supp.\arabic{table}}
\renewcommand{\theHequation}{supp.\arabic{equation}}
\newcounter{supppart}
\newcommand{\supplementpart}[1]{%
  \par\addvspace{3pt}\noindent\refstepcounter{supppart}\setcounter{section}{0}%
  \addcontentsline{toc}{part}{\protect\numberline{\Alph{supppart}}#1}%
  {\large\bfseries\color{black} \Alph{supppart}\quad #1\par}\vspace{4pt}%
}
\renewcommand{\thesection}{\Alph{supppart}.\arabic{section}}
\providecommand{\theHsection}{}
\renewcommand{\theHsection}{supp.\Alph{supppart}.\arabic{section}}
\hypersetup{bookmarksdepth=1}

\makeatletter
\def\@seccntformat#1{\csname the#1\endcsname.\hspace{.43em}}
\let\section\cvprsection
\let\subsection\cvprsubsection
\makeatother
\raggedbottom

\supplementpart{Qualitative results and playable worlds}

\section{Extended temporal demonstrations}
\label{sec:gallery84}
The gallery shows selected examples of interactions and their aftermath.
We align guides with generated frames by source time. The two-camera
comparison in Table~\ref{tab:two-camera} covers all twelve generated clips
and the twelve corresponding guide streams. The figures show excerpts.

\paragraph{Reading the comparisons.}
\emph{Ours} denotes an actual student output wherever that label appears.
Teacher results are separately labeled. \emph{Fresh input} identifies a
recorded live run receiving observations incrementally; \emph{supplied guide}
identifies a conditional rendering experiment given the complete reference.
Source-video timestamps align corresponding frames, while measured delivery
times use the independent clocks in Sec.~\ref{sec:delivery84}.
For multiple players, the source state is shared but the neural views are
generated by separate calls. Camera motion, contact timing, persistent
changes, and appearance stability can therefore be examined independently.

\begin{figure*}[!tp]\centering
\includegraphics[width=\textwidth]{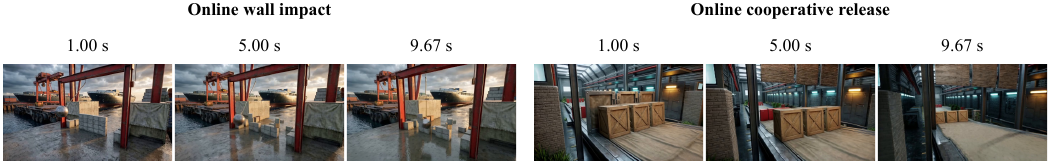}
\caption{Three moments from each of two actual online student runs.
Releasing the pendulum changes the wall configuration; cooperative inputs
permit cargo transport through the gate. Actions are selected after model
readiness. These are decoded generated frames at source times, not
measurements of semantic response latency.}
\label{fig:online-temporal84}\end{figure*}

\subsection{Additional interactions}
\begin{figure*}[!tp]\centering
\includegraphics[width=\textwidth]{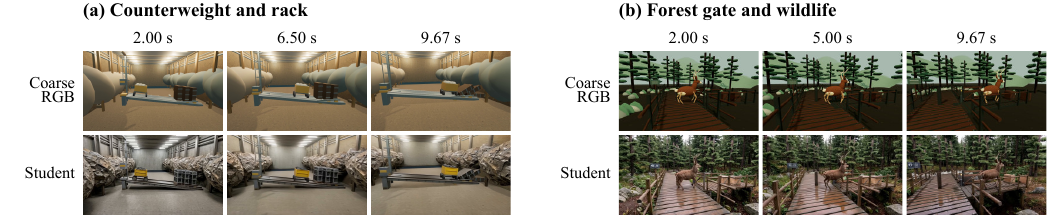}
\caption{Two supplied-guide sequences. Releasing a counterweight moves the
cart into the rack, which remains displaced. Opening the forest gate changes
the path as an animal crosses the camera view. The rows show the same source times.}
\label{fig:gallery-temporal84}\end{figure*}

In Fig.~\ref{fig:gallery-temporal84}, release precedes cart transport,
contact, and persistent displacement. The rack remains readable in the
generated sequence, with changes to wheel shape. The forest scene combines
first-person movement, a gate transition and animal motion. The generated
video follows the camera trajectory, with changes to detailed animal pose.

\subsection{Fluid--rigid interaction under different wall configurations}
\begin{figure*}[!tp]\centering
\includegraphics[width=\textwidth]{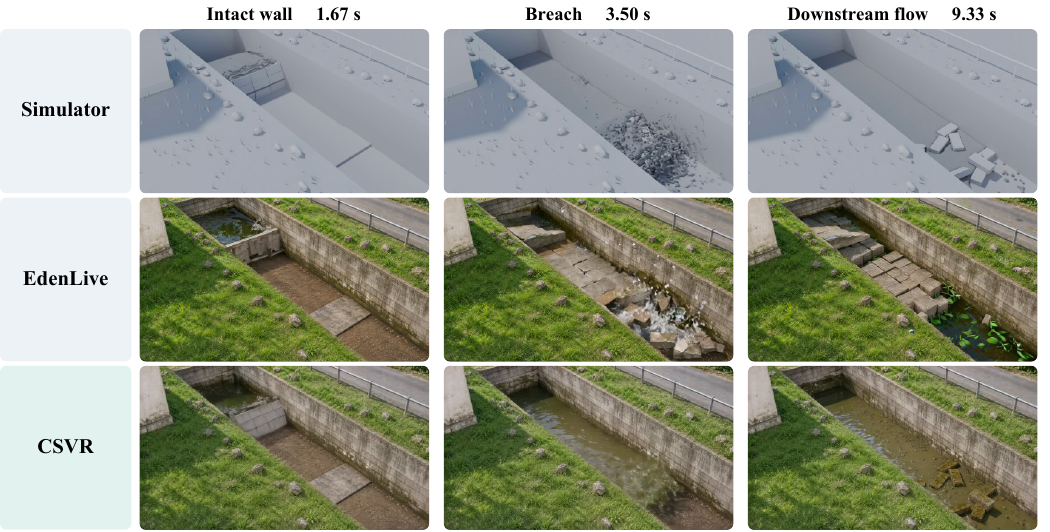}
\caption{\textbf{Where does the water go after the breach?} Both renderers receive the same simulation guide. At 3.50~s the blocks give way. At 9.33~s CSVR shows water filling the channel and displaced blocks near the outlet. EdenLive shows paving across the channel. These are full frames at matched source times.}
\label{fig:additional-physics}\end{figure*}

The creek simulation couples Genesis WCSPH particles to discrete rigid
masonry. Reconstructed free surfaces provide the geometric guide. The weak
and reinforced walls receive the same hydraulic forcing. Wall thickness is
0.20 m and 0.90 m, respectively, with foundation friction coefficients of
0.20 and 0.65. In the native states, maximum block displacement is 7.20 m
for the weak wall and 0.016 m for the reinforced wall. The solver represents
sliding and toppling blocks under authored parameters. These measurements
describe the simulator. Figure~\ref{fig:additional-physics} compares two renderers on the weak
wall using the matched protocol in Sec.~\ref{sec:physics116}.

\subsection{Additional material responses}
The glass interaction uses native contacts to trigger a pre-cut rigid-shard
release. In the archived comparison, the teacher depicts more of the breakup.
The student suppresses some fragments and retains reflections. The press
uses deformable source dynamics. Its native pad height decreases by
34.6\% and recovers to 99.98\% of its initial value. Figure~\ref{fig:highlight-elastic145} shows the pad through compression and recovery.

\subsection{Matched rendering of levee, press and robot interactions}
\label{sec:physics116}
We rendered four supplied-guide episodes with both CSVR and EdenLive.
Each pair uses the same input pixels, appearance image, prompt and numeric
seed 42. CSVR uses the three-step $(4,4,1)$ schedule on two H800s
with a dedicated decoder. EdenLive uses the released 5B checkpoint and
its four-step causal sampler on one H800. The 233-frame guides are
$960\times544$ at 24 FPS. EdenLive emits 229 frames for the press and 233
for the other episodes. All displayed comparisons use source indices
present in both outputs.

\paragraph{Levee breach and reinforcement.}
The new levee recordings add a 32-frame initial hold to each original
201-frame Genesis guide. From the end of the hold, the decoded guide
pixels follow the archived simulation frame for frame. The weak and
reinforced branches retain their own initial appearance images and share
the same prompt. At the weak levee, both renderers depict displaced
masonry at the first breach. CSVR subsequently shows water in the
channel and separated blocks near the outlet. EdenLive renders a largely
paved channel at the last sample. At the reinforced levee, the barrier
remains in place in both clips. CSVR retains the light masonry
face, while EdenLive depicts it as a dark step with additional slabs.

\paragraph{Elastic recovery and robotic release.}
Both press clips show compression and recovery. In the EdenLive sequence,
the pad flattens further during contact and new patches appear on the
floor. The native solver measurements above describe the simulated pad.
In the towel sequence, two articulated arms move the grasped corners,
release, and retract. The coarse RGB records a single towel settling on
the workbench. CSVR retains the released towel on the bench.
EdenLive lifts the fabric again during retraction. The paired videos allow
inspection of the appearances and intermediate states for all four scenes.

\begin{figure*}[!tp]\centering
\includegraphics[width=\textwidth]{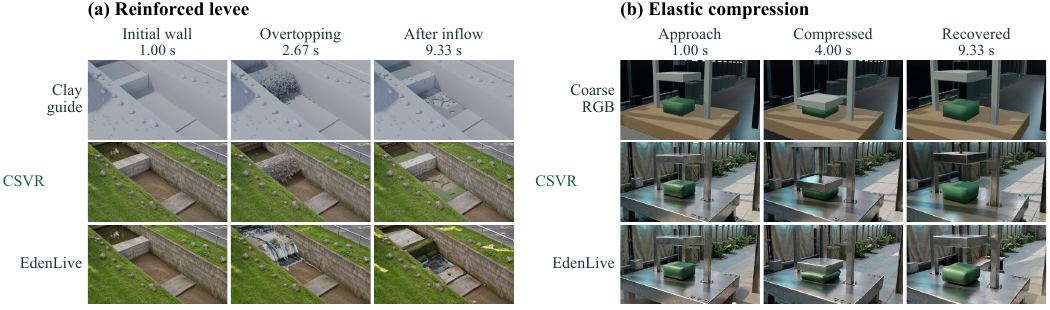}
\caption{Matched reinforced-levee and elastic-press sequences. Both
renderers retain the reinforced barrier after overtopping and show pad
compression and recovery. The barrier appearance and pad deformation differ.
Each sequence uses one fixed crop at three matching source times.}
\label{fig:press-reinforcement116}\end{figure*}

\subsection{Matched teacher, student and external renderer}

Two new EdenLive calls use the released 5B checkpoint and its four-step
causal sampler. The existing teacher and student outputs use the 22B
LTX-2.5 backbone. Both 233-frame source guides, initial images, prompt bytes
and numeric seed 42 are shared across methods; each model keeps its native
conditioning encoder, latent rate and cache policy. The scenes and frame
indices were fixed before the new external outputs were generated, after
inspecting the retained LTX examples. All six generated videos decode at
960$\times$544 and 24 FPS with complete presentation timestamps.

In the cloth sequence, the teacher and student depict coverage of the
sphere by the final sample; EdenLive leaves more of the sphere exposed and
changes the drape into a deeper fold. The forest sequence exposes gate
motion, animal pose and background detail under a moving camera. These are
source-aware qualitative comparisons, separate from the 36-clip study and
the predictive benchmark totals.

We align each comparison to its 233 recorded simulator states.
Cloth phases identify lifting, carrying, draping, jaw opening,
retraction and settling; the recorded command occurs at 1.46 seconds and
release at 5.73 seconds. The forest record exposes gate opening after the
3.00-second command, reaching the open phase at 4.38 seconds. These displayed
values come from simulator logs and serve as the expected state against
which the generated video can be inspected. They do not estimate state from
the generated pixels.

\section{Contact and environmental change in eight worlds}
We specified eight worlds, two guide representations and two renderers before generation, yielding $8\times2\times2=32$ videos.
All use seed 42, 233 frames at 24 FPS and 960 $\times$ 544 pixels. Each scene shares
its H3 appearance, prompt, camera and target seed across profiles. Decoder RNG
is fixed per profile and matched between coarse RGB and clay controls (Table~\ref{tab:profiles56}). Primary controls are Three.js PBR
material renders with environment light, cast/contact shadows and textured
surfaces. The clay pass overrides materials. Every output fully decodes, and
the retained review samples frames 0, 24, 36, 60, 84, 120, 168, 232. We use AI-assisted visual inspection at these times. The eight mechanisms and camera paths share some architectural assets. The solver logs provide a separate record of the simulated motion.

\begin{table*}[!tp]\centering\small
\setlength{\tabcolsep}{4pt}
\begin{tabular}{llll}
\toprule
World & Native mechanism & Action consequence & Source version\\
\midrule
Observatory & Ball, 11 dominoes, hinged door & Contact chain turns vault door & v3\\
Shipyard &45 kg pendulum, 20 wall blocks & Released impact displaces wall blocks & v1\\
Foundry & Retracting tray, 30 kg load, 9 crates & Gravity-driven descent scatters stack & v3\\
Gantry &17 $\times$ 15 shell cloth, 2 clamps & Lift, transport, release onto table & v2\\
Elastic press &5 $\times$ 5 $\times$ 3 deformable pad & Compression followed by recovery & v3\\
Road collision &90 kg truck, 14 kg buggy, 6 barrels & Driven contact changes vehicle poses & v2\\
Cargo interlock &2 booleans, gate, 3 crates, 5 stops & Both inputs permit gravity transport & v2\\
Mountain spillway &4,704 DFSPH particles, moving gate & Water enters downstream stone channel & v1\\
\bottomrule
\end{tabular}
\caption{New executable mechanisms. Masses and materials are authored,
uncalibrated parameters. Native outcomes specify controls; they do not score
generated-video physics.}
\label{tab:worlds55}
\end{table*}

The seven MuJoCo worlds retain action and no-action branches from the same settled
checkpoint. Interlock additionally retains a left-input-only branch: its gate
displacement stays below $4\times10^{-13}$ m. Finite bodies follow native solver
state; no free-body pose animation or launch impulse is injected. The truck
receives a declared smooth 130 N drive force. Gantry grasping uses two ideal
point constraints attached to visible motorized clamps, with no human or
disembodied hand in dynamics or prompts. These are prescribed grasps, without
grasp planning or a verified cloth-folding policy.

The source-development record preserves specific rejected programs. In the
observatory, early ramp overlap disrupts the chain, then a door/plinth contact
jams rotation; adding 3 cm clearance repairs the latter. In the foundry, the
tray initially contacts a column before clearing, and a later glancing impact
leaves the short stack mostly intact; clearance and stack geometry are revised.
The initial road buggy overlaps its ramp and moves without a command; the
corrected initial placement removes this large idle motion. Initial interlock
stops slide down the same ramp without input, motivating a flat end platform.
The first cloth version has residual oscillation; longer settling and changed
damping reduce its visible instability. The press version preceding the
accepted source overcompresses without recovering. These are agent-assisted
development traces, not a held-out autonomous repair-rate experiment.

The final press source has pad height 0.238651 m initially, minimum 0.156009 m and
final 0.238613 m:34.6\% compression and 99.98\% height recovery. Its elastic
parameters are not measured material properties. Cloth still has a maximum
idle vertex step of 0.01972 m over the clip; the last 24 action frames have a
maximum step of 0.00716 m. We retain those residuals. The generated pad is small
in-frame, preventing an accepted neural compression/recovery statistic.
Cloth lift/release and cargo scattering are readable in the inspected RGB
teacher and student frames. Vehicle bodies remain stylized, and some gates, crates
and background details drift. H3 may introduce static decorative objects,
such as distant parked vehicles; they exert no source collision forces.

We simulate the spillway in Genesis using GPU DFSPH with 0.05~m
particle spacing, eight substeps per $1/120$~s step and seed 7115.
Five steps correspond to each frame at 24 FPS. A winch raises the
kinematic gate. We record particle positions and velocities and
apply a slip-contact projection at the channel and gate to supplement
the native coupling. pySplashsurf reconstructs 233 closed meshes with
spatial smoothing and no temporal filter. Their volumes range from
0.8866 to 1.1118 times the initial volume. These variations limit
conclusions about conservation from the visible surface. We use
Three.js physically based rendering for this experiment.

In the upstream view, the gate moves visibly but the advancing
water leaves the field of view. We retain the four upstream videos
in the original comparison. For a separate downstream view, the
first H3 edit added water on a dry bank and softened the masonry.
We constrained the camera and initial water extent in a second
edit, which preserved the dry bank and the closed gate. We fixed this
image before rendering the four teacher and student videos with RGB
and clay guides. Water enters the downstream channel in the sampled
RGB frames. The clay student gives little contrast between the water
and the bed. This comparison changes the camera, static scenery and
initial appearance together, so the contrast between the two views
cannot be attributed to the camera alone.

\begin{figure*}[!tp]\centering
\includegraphics[width=\textwidth]{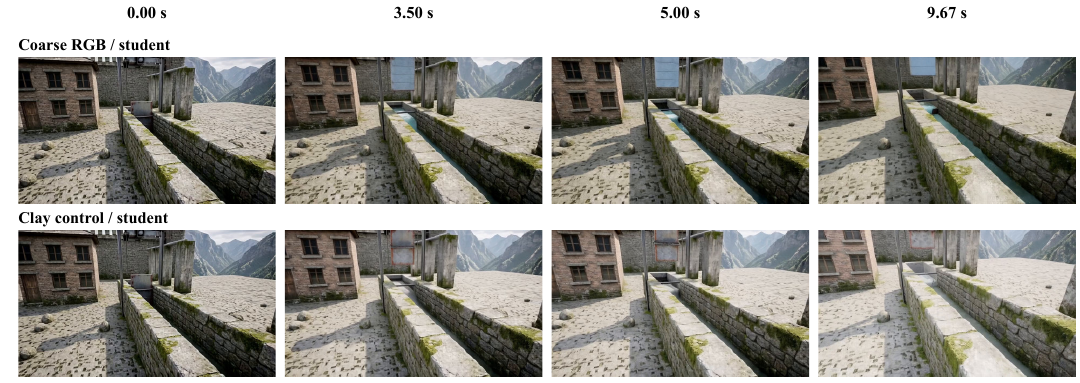}
\caption{Downstream-camera development follow-up. The same H3 initial image,
prompt and seed condition coarse RGB and clay student outputs. RGB depicts water arriving
after gate opening; clay has poor water/bed contrast. Complete future source
videos are supplied. Source particles are unchanged; these generated views do
not certify conservation, flow velocity or contact accuracy.}
\label{fig:spillway55}\end{figure*}

\section{Urban interactions and photographic appearance}
\label{sec:urban62}
We construct four original urban environments around persistent consequences:
a garage fire responds to a connected extinguisher, a vehicle displaces a
timber roadblock, a collision breaks a hydrant connection and initiates a
water leak, and a closing shutter intercepts a pursuing vehicle. Scene programs
use Rapier rigid-body dynamics at 120 Hz, with five simulation steps per
24 FPS observation. The fire uses explicit heat and suppressant-deposition
rules. The hydrant combines a breakable native joint with an analytic
ballistic jet and volume-driven puddle. These are executable game mechanisms;
the fluid effect is distinct from the Genesis DFSPH study.

The urban study contains 34 offline videos and two fresh-input online runs.
Sixteen offline comparisons cross four environments, two renderers and two
reference representations. Six additional RGB fire comparisons complete the
action and no-action controls under specific-state and generic prompts.
Eight retained outputs document earlier camera and water-visualization
versions. Four further videos evaluate a refined fire appearance with the
teacher and student under both action branches. Each video contains 233
frames at 24 FPS. The original bidirectional teacher uses eight denoising
steps; the causal student uses three steps with priorities $(4,4,1)$.

\begin{figure*}[!tp]\centering
\includegraphics[width=\textwidth]{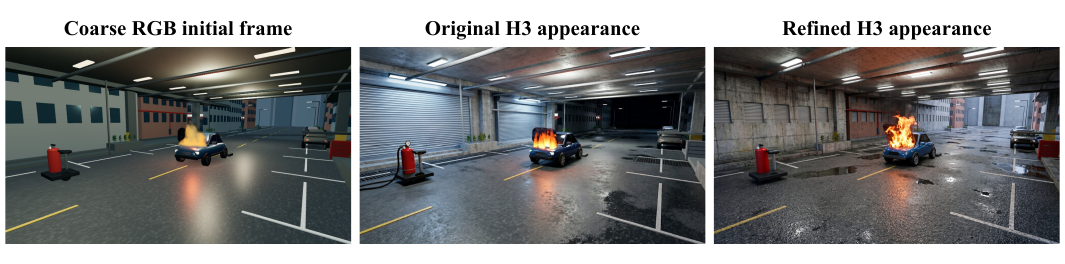}
\caption{Initial-frame appearance refinement. The revised pipeline combines
a volumetric fire proxy, coarse-RGB-only H3 conditioning and photographic
editing instructions. It replaces repeated vertical fire cards with irregular
flame detail, smoke and localized illumination. H3 receives initial-state
images only. The comparison concerns appearance generation; multiple pipeline
changes are combined in this development study.}
\label{fig:fire-realism63}
\end{figure*}

In the refined fire scene, independent replay confirms that all 466 native
states and camera poses match the preceding physical setup. The action and
no-action source images are identical for their first 36 frames. In sampled
student output, the action branch has a dark extinguished engine bay by
5.0 seconds and retains that state at 9.67 seconds; the no-action branch
continues burning. The teacher produces a later extinction and introduces
discharge in the no-action branch. Appearance completion and state realization
therefore provide complementary observations of the renderer. The four new
outputs use supplied offline RGB sequences; the separate online pair measures
fresh-input execution with the preceding appearance version.

\section{First-person actions and persistent environmental consequences}
\label{sec:firstperson65}
The first-person study comprises three environments, three actual initial-only
H3 images and 22 actual neural outputs. Eighteen primary offline outputs cross
three scenes with action RGB teacher, action clay teacher, no-action RGB
teacher and the corresponding three student conditions. Two additional
outputs are fresh-input drainage recordings. Two post-hoc drainage diagnostics
replace the text with explicit water-state instructions. Derived two-panel
comparison videos reuse those outputs and are not additional generations.
All neural outputs contain 233 frames at 24 FPS and fully decode. Initial and
tail playback, six paired playback controls and desktop/mobile presentation
checks are retained separately from the physical observations below.

\paragraph{World programs and viewpoints.}
The drainage courtyard is a new analytic-fluid game mechanism. A reach-gated
valve opens a sluice; water level and outflow follow explicit rules, and
buoyancy and drag act on four free cargo boxes. This effect is distinct from
SPH and computational fluid dynamics. The garage extends an earlier urban program with a first-person
camera and a new control interface. Its state tracks heat, suppressant
and char.
Walking cameras follow collision-aware eye-height capsules, and gait depends
on actual distance traveled. Mounted controls avoid detached hand geometry.
Native source validation covers 1,398 action/no-action states, twelve
material/clay videos and 216 identical initial PNG pairs.

\begin{figure*}[!tp]\centering
\includegraphics[width=\textwidth]{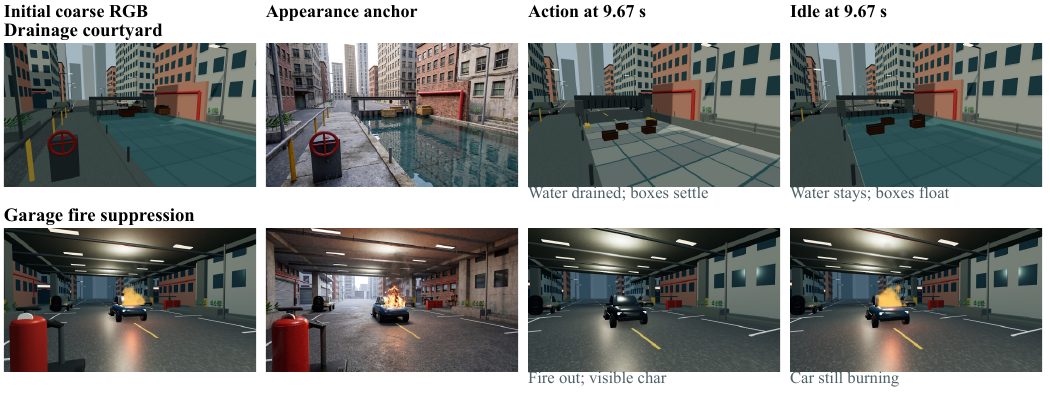}
\caption{\textbf{Drainage and suppression in the simulator.} Each row shows the initial
coarse RGB, appearance anchor, and native action and idle endpoints.
Opening the sluice exposes pavement and settles the boxes. Activating
the suppressant extinguishes the engine fire and leaves visible char.}
\label{fig:firstperson-source65}
\end{figure*}

\paragraph{Model and resource controls.}
Each scene shares an approved initial-only anchor, static conditional text
and seed within its primary action/no-action comparison. The bidirectional
teacher uses eight denoising steps. The causal student uses three steps,
reference priorities $(4,4,1)$, two latent frames per chunk, a five-chunk
window, two sink chunks and one latent frame of left decoder context without
future look-ahead. The nine student runs use one H800 for denoising
and decoding. In live recordings the same device also encodes incoming
guides. This replaces the planned two-device layout for these cases.
We kept the weights, step counts, priority schedules and decoder seeds
fixed. We report the single-device timings separately from the two-GPU
measurements. Three earlier launches stopped before model loading and
produced no candidate appearance images.

\paragraph{Generated consequences.}
In the garage, the coarse-RGB student extinguishes the action fire and
retains burning in idle. Its charred residue is weak, so extinction alone
does not establish accurate aftermath. The clay student extinguishes late
and adds late discharge; teacher idle introduces discharge despite receiving
no action. Eight-time RGB sheets are retained for every output. All six
primary fire outputs additionally have 89 inspected late hood crops per
video. These inspections support the stated event observations rather than
a calibrated whole-video physical-success rate.

Drainage fails at the visual-realization interface. The source valve,
water level, cargo settling and persistent final state pass their native
checks, while the original teacher and student outputs retain an incorrect
reflective water surface. Explicit state-change prompts do not remove that
surface. Both actual fresh-input branches likewise retain water, including
the branch whose source has drained. These diagnostics identify a state
following failure that cannot be explained solely by a missing text
description.

\paragraph{Actual fresh-input drainage pair.}
The two runs share initial appearance, neutral static text, weights, seed,
their first 46 source JPEGs and world states, and all 233 camera poses. The
action decision is sampled after model readiness. Only arriving RGB enters
the encoder; no complete future video or replay is read. Each run yields
233 generated frames, 15 chunks and 233 distinct browser callbacks. Native
time advances five 120 Hz steps per captured observation, rather than
running an independent wall-clock simulation.

\begin{table}[!htbp]\centering\small
\setlength{\tabcolsep}{3.8pt}
\begin{tabular}{lrrrr}\toprule
Branch & Source FPS $\uparrow$ & File FPS $\uparrow$ & P50 (s) $\downarrow$ & P95 (s) $\downarrow$\\\midrule
Action &17.567&12.930&7.247&8.201\\
No action &17.464&12.917&7.299&8.151\\\bottomrule
\end{tabular}
\caption{Single-H800 first-person live resource variant. Frame age runs
from source capture begin to browser callback receipt, including queueing.
Maximum ages are 8.567 seconds for action and 8.593 seconds for no action.
The generated drainage consequence fails in both runs; these delivery
measurements are not semantic response times.}
\label{tab:firstperson-online65}
\end{table}

\section{Shared-world first-person observation protocol}
\label{sec:multiplayer66}
To test Eq.~\ref{eq:world} with $N=2$, we give each player a vehicle in a shared Rapier simulation. Each driver's camera is attached to that vehicle's
native six-degree-of-freedom chassis. The other vehicle remains visible
from the driver's camera; the driver's own exterior is hidden to preserve
the cockpit view. A single physics update consumes both players' actions,
then both cameras capture the resulting state without another solver step.
The record stores joint controls, player and free-body poses, events and
both camera transforms under one source-frame identifier.

The native audit covers three underlying worlds and eight action branches,
with two observers per branch. Its 3,728 observer records correspond to
1,864 unique shared-world ticks. All 32 material/clay guide videos fully
decode, with 233 frames at 24 FPS and resolution $960\times544$. Both
observers record identical shared states within a branch, match their
approved initial PNGs exactly and retain matched pre-action image prefixes.

Three programs instantiate this interface. In the port cooperative-gate
world, player A operates a loading gate and player B drives through the
opening, contacting free cargo. In the intersection world, independently
controlled vehicles can collide and displace traffic barriers. In the
industrial fire-response world, player B opens a safety grille and player A
activates a connected vehicle-mounted suppression system. Gate state
governs whether suppression reduces the machine's heat. The gate and
suppression dynamics are explicit game rules, while free vehicles,
cargo and barriers use native rigid-body contacts. No external game scene
is copied into these programs.

\paragraph{Executed shared-state controls.}
The port test uses two independent addressed HTTP clients. The authority
waits for both players' inputs before advancing, processes 466 control
messages over 233 shared ticks, and returns identical authoritative
snapshots to both clients for all 233 ticks. Three view-switch checks leave
the world state unchanged. The final state has three displaced cargo boxes.
Neither participant alone displaces cargo (Table~\ref{tab:cooperative-source66}).
The native collision record places the vehicle contact at 3.5667 seconds
and subsequent vehicle--barrier contacts between 4.6083 and 4.8667 seconds.
Three of five barriers move farther than 0.25 m; idle moves none past that
threshold. The fire record reaches zero heat and unit char at 5.4167 seconds,
while idle retains unit heat and zero char. These values come from the
recorded native execution traces.

\begin{table}[!htbp]\centering\small
\setlength{\tabcolsep}{6pt}
\begin{tabular}{llll}\toprule
A opens gate & B drives & Gate state & Moved cargo\\\midrule
No & No & Closed & 0\\
Yes & No & Open & 0\\
No & Yes & Closed & 0\\
Yes & Yes & Open & 3\\\bottomrule
\end{tabular}
\caption{Native cooperative-gate intervention controls at 9.67 seconds.
Moved cargo counts boxes displaced by more than 0.40 m horizontally.
Without A's opening command, B contacts the closed gate at 4.8333 seconds.
All four branches share initial state; participant actions define the interventions.}
\label{tab:cooperative-source66}
\end{table}

These experiments distinguish three levels of evidence. Shared-state
execution provides a common source reference for both observations.
Camera-specific supplied-guide generation tests whether each video depicts
that reference. A synchronized interactive neural multi-view system would
add online generation and delivery for all viewpoints; that capability is
not established by separate offline calls. The implemented rendering
protocol uses individual per-view anchors and histories, without joint
multi-view training or a shared neural appearance cache. Cross-view
appearance, other-player identity and agreement on an event therefore
require inspection of the actual generated outputs.

\paragraph{Runtime resource profiles.}
The architecture figure depicts the primary two-H800 online implementation.
Its initial anchor and first source chunk are prepared on the denoising GPU.
For subsequent chunks, a separate encoder process shares the second GPU
with the decoder, and a bounded queue carries BF16 latents to the denoiser.
We verified the encoder placement across the six primary online runs. The offline reference-generation script instead
encodes its supplied guide on the denoising device. The new paired-view
offline calls use the separately declared single-H800 colocated profile
and run one viewpoint at a time. The diagram's two-GPU arrangement therefore
does not describe their actual resource allocation.

\paragraph{Initial appearance selection.}
Seven initial-only H3 calls produce six selected camera-specific anchors.
The first intersection-B anchor adds traffic barriers to a roadway that is
clear in the native image. It is rejected before any dependent video call;
a revised initial-only edit removes the invented obstacles and conditions
all B-view comparisons. Both appearance attempts remain recorded.
All selected anchors are derived from source frame zero. Neither future
frames nor the other observer's image enter the appearance edit.

\paragraph{Completed conditional comparisons.}
The frozen comparison produces all 28 requested videos. Its 24 primary
outputs cross three worlds, two cameras, action/no-action branches and
teacher/student profiles; four additional student outputs withhold one gate
participant. Each file fully decodes to 233 frames at 24 FPS. For a given
observer, branches share the same selected anchor, conditional scene text,
checkpoint and target/decoder seed. Their coarse videos specify actual
joint actions and camera-dependent outcomes. All future guide frames are
supplied in this offline experiment, and views use independent neural calls.

Fixed-time inspection uses frames 0, 24, 36, 72, 96, 120, 168 and 232 and
paired A/B sheets, with original-frame crops for ambiguous details.
The port action views retain yellow/blue peers and the raised grille.
The student, however, lifts or tilts cargo before the native contact at
5.13 seconds, including when A opens the gate without B driving. Late cargo
also merges or elongates. With B driving alone, observer A retains the
closed grille; observer B's late camera turns it out of view, matching
the source. The idle teacher invents an extra moving vehicle or moves the
peer despite the parked control.

Intersection action views show approach and near contact. During B's late
inspection turn, student barrier materials and geometry drift; teacher
completion adds cabin structure that obscures the reference barriers.
The source hides the driver's own exterior for forward viewing, which also
limits its over-shoulder geometry. Thus these images do not calibrate
physical contact accuracy. An idle teacher-B output invents additional
vehicles, whereas the student retains the broad action/no-action distinction.

In fire response, student action views retain late orange emission and
smoke, especially in B, and insufficient char. Idle student views retain
burning and the closed grille. Teacher action views lack obvious late flame
but retain a comparatively clean grey casing. Idle teacher A invents a
powder jet and reduces the fire; idle B weakens the fire without suppression.
The two views can diverge despite sharing state.
Table~\ref{tab:two-camera} measures motion in both projections.
It leaves object identity and agreement on the outcome unscored.

\section{Changing only the command}
\label{sec:actions128}
\begin{figure*}[!tp]
\centering
\includegraphics[width=0.963\linewidth]{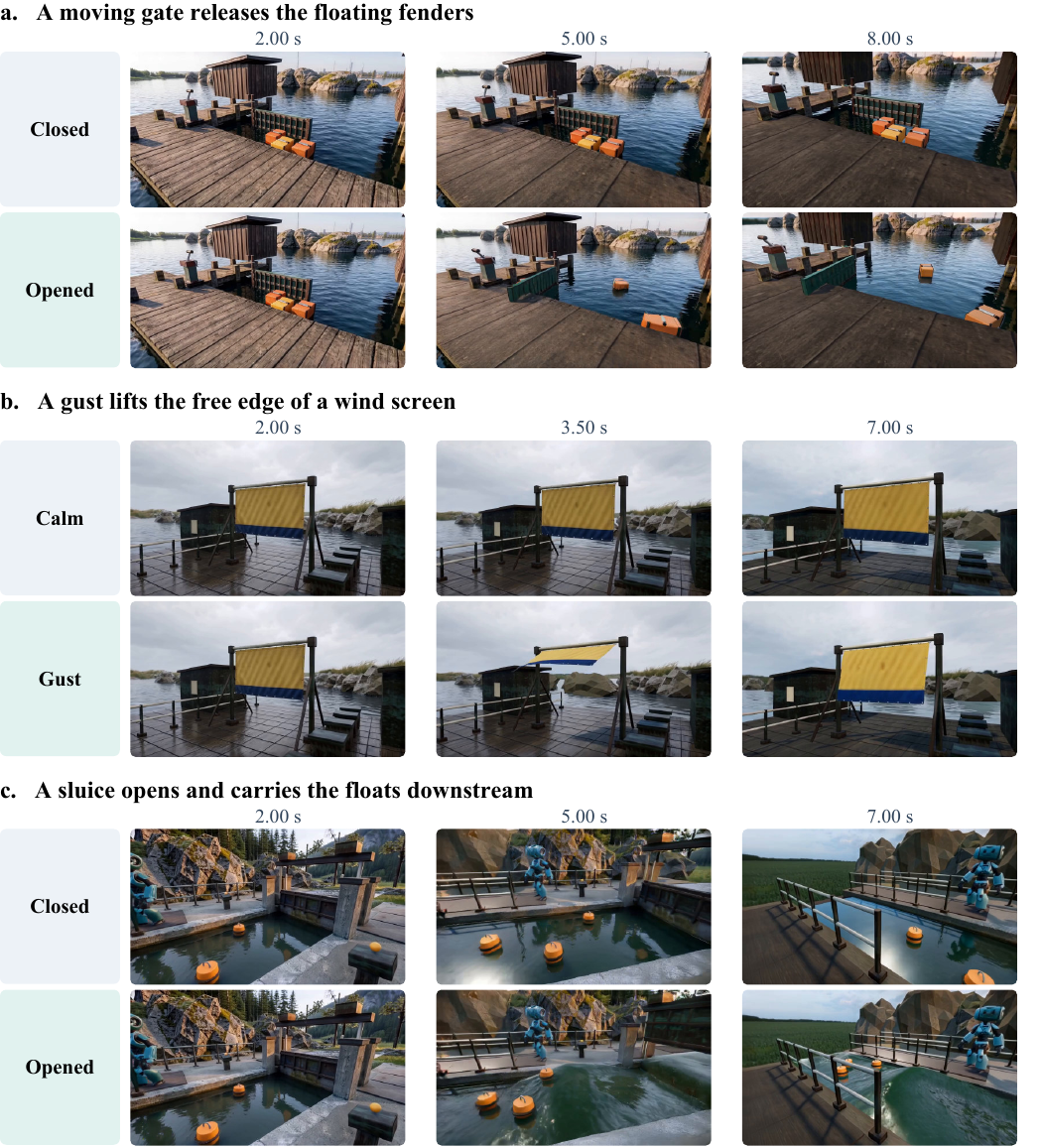}\par
\caption{\textbf{What would the camera see if the command were withheld?}
Each pair shows generated CSVR frames from the same path at seed 42.
The top row withholds the action. The bottom row applies it.
(a) The gate swings and the floating fenders separate.
(b) The screen lifts and then returns, so the final image alone
cannot reveal the gust. (c) With the gate open, the current carries
the floats toward the railing. All six videos use supplied shaded RGB.}
\label{fig:actions128}
\end{figure*}

The two branches share the prompt, initial appearance, camera
trajectory and random seed. Figure~\ref{fig:actions128} shows how the
same camera move can reveal different outcomes. We test each
branch against both reference motions in Table~\ref{tab:branch-effects}.

\begin{figure*}[!p]\centering
\begin{minipage}{\textwidth}
\captionsetup{hypcap=false}
{\large\bfseries Did the command change the world?\par}\smallskip

{\centering\includegraphics[width=1\linewidth]{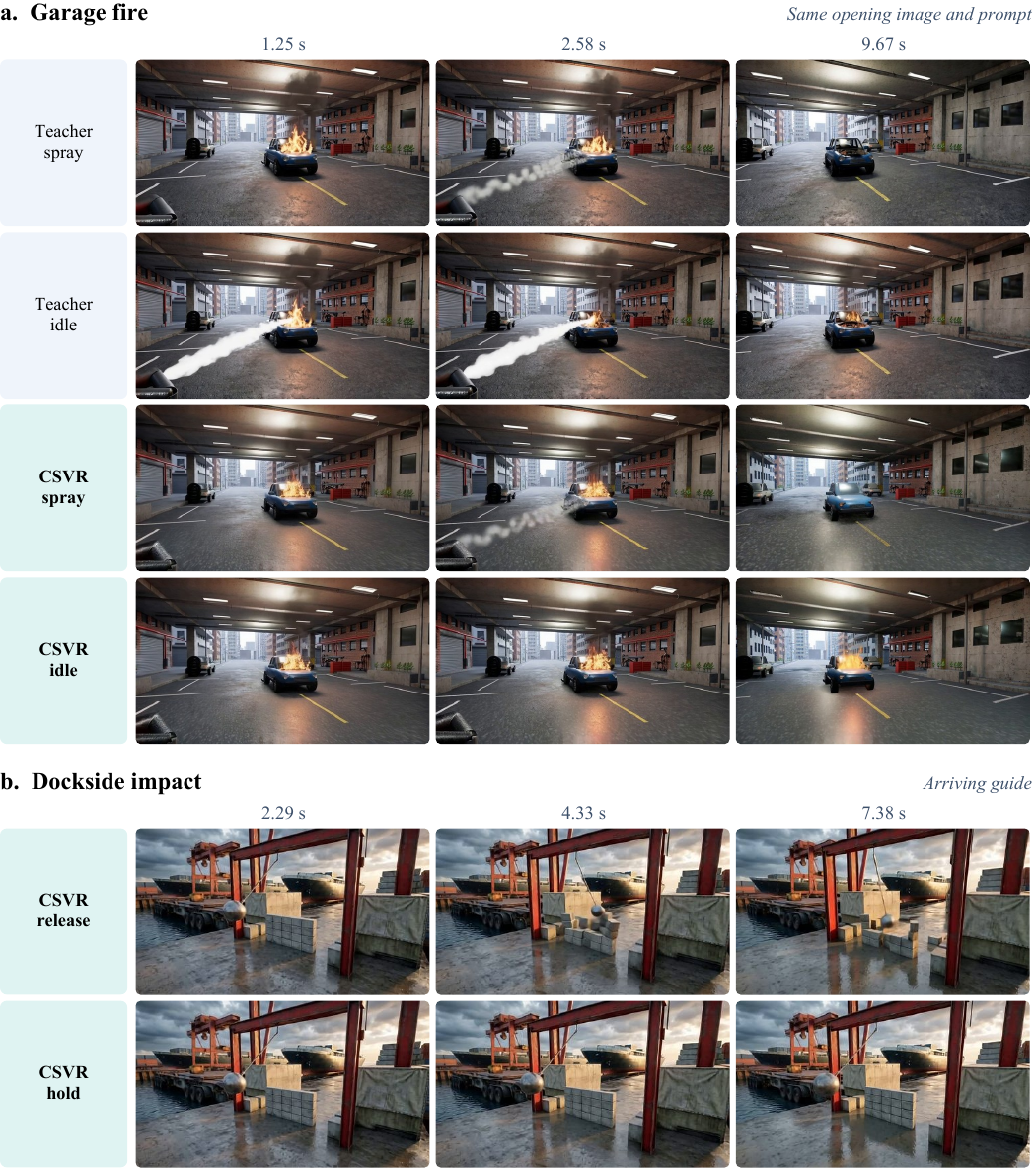}\par}
\caption{\textbf{Matched action and hold trials.}
(a) The student suppresses the garage fire after spraying and keeps the flame visible without that command. The teacher adds a plume even when the input is withheld. The garage uses an authored heat rule and supplied guides. (b) Releasing a pendulum displaces blocks. With the same initial view and no release the wall remains intact. The simulator supplies this guide as the trial runs. These selected frames illustrate the distinction between the two outcomes.}\label{fig:branch-contrast}
\end{minipage}
\end{figure*}

\section{Generated sequences under shared simulator inputs}
\label{sec:gallery137}
\paragraph{Release and contact.}
Releasing the first linkage changes the pose of a stranded robot and leaves
the hardware displaced in the snow. Pulling the mine counterweight frees
the cart, which tips the rack at the end of the rail. The Student and
Teacher use the same recorded coarse RGB guide within each example.

\begin{figure*}[!tp]
\centering
\includegraphics[width=0.98\linewidth]{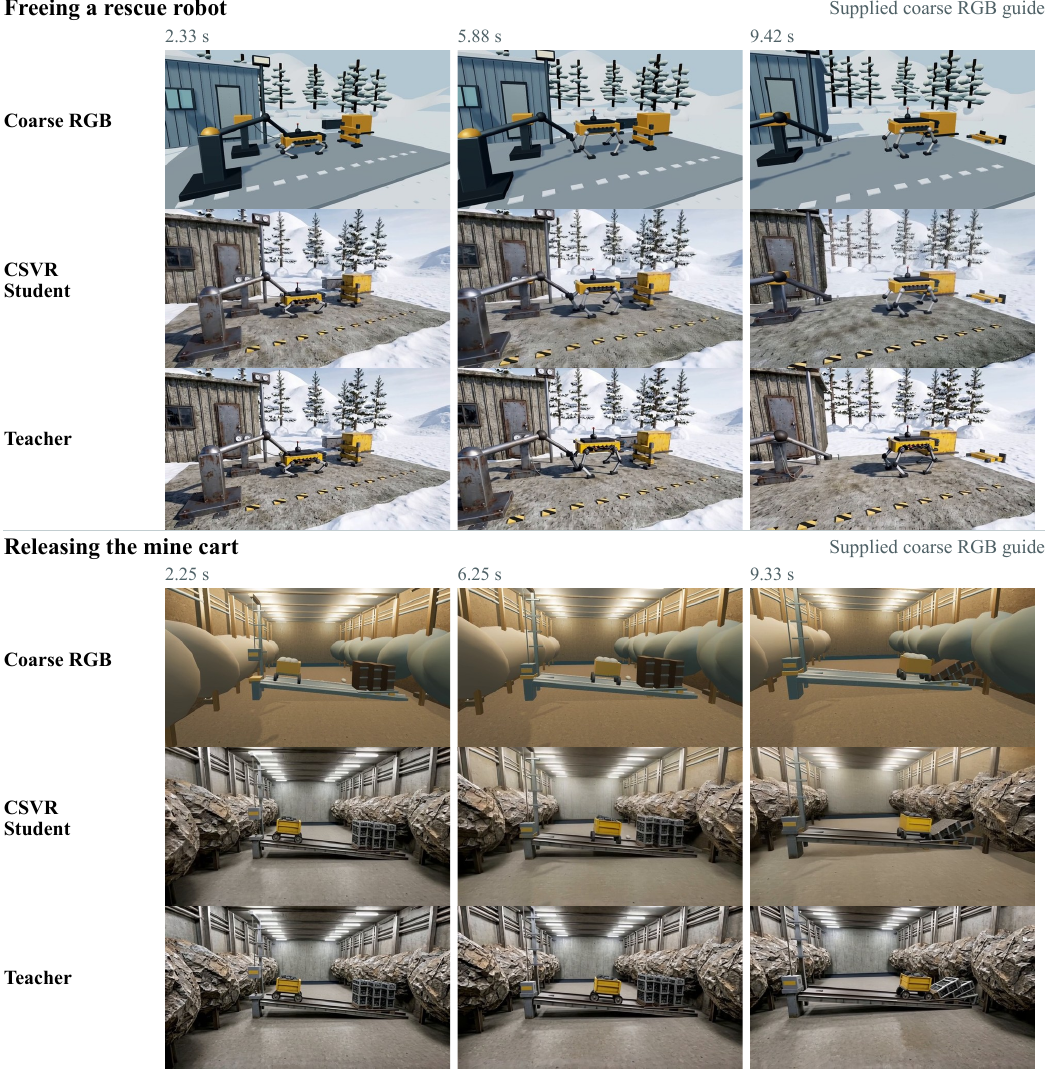}\par

\caption{Complete guide and model frames at three matching source times. The robot lifts from its initial low pose; the mine cart pushes the rack off its initial support.}
\label{fig:mechanisms137}
\end{figure*}
\paragraph{Material recovery and shared views.}
The press guide encodes compression and recovery of an elastic pad.
CSVR and EdenLive receive that same guide. In the match, the two
operators share the same source trajectory and each receives a separate
video render. Match timestamps align the camera views.

\begin{figure*}[!tp]
\centering
\includegraphics[width=0.98\linewidth]{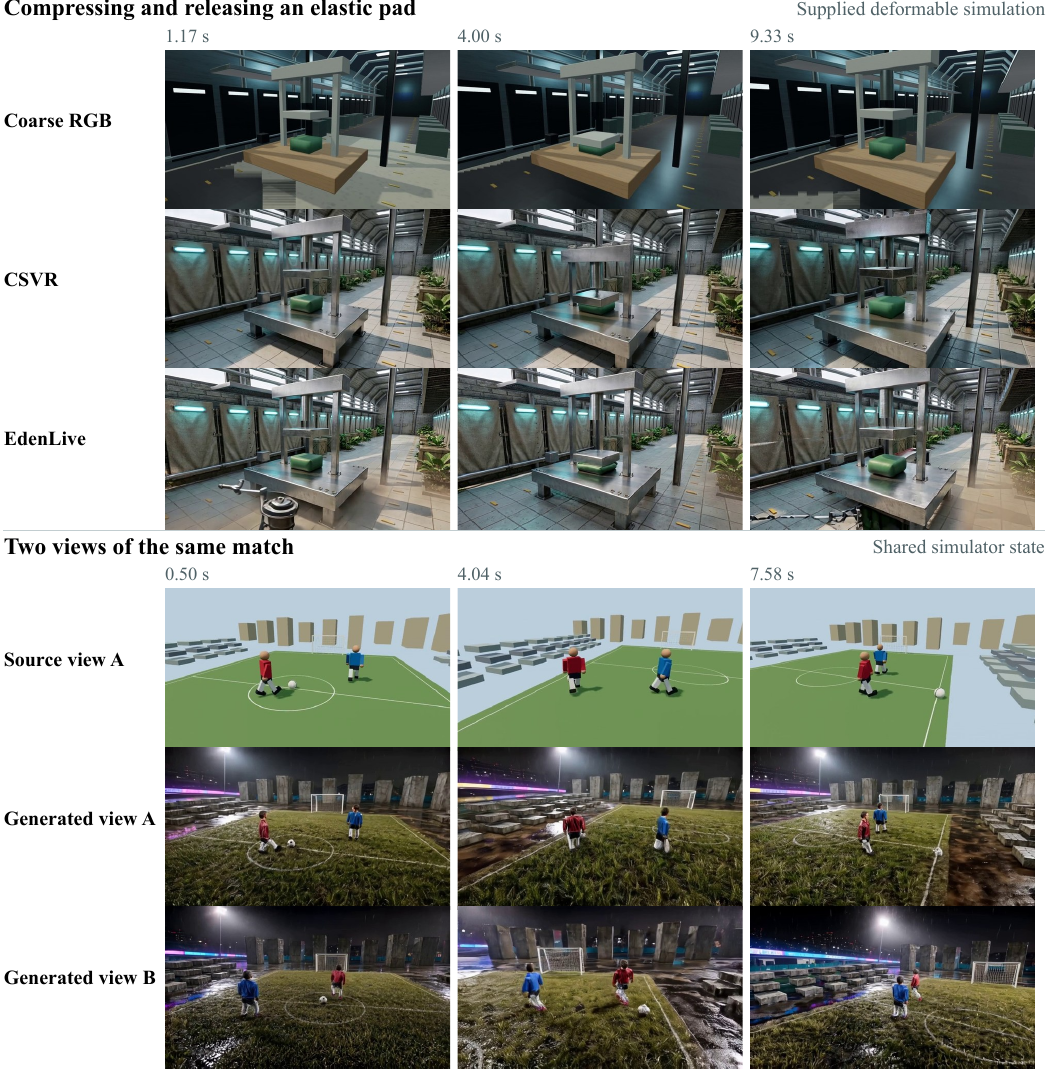}\par

\caption{Top: deformable pad before loading, during compression, and after release. Bottom: two independently generated views from the same match, with source view A at the same times.}
\label{fig:deform-match137}
\end{figure*}

\section{Matched multiplayer appearance}
\label{sec:matched-projections}
Both cameras observe one authoritative source. For the harbor match, the
two style conditions within each view share the same 121-frame guide,
written input, checkpoint and seed. MiniMax H3 Image supplies one initial
reference per style and view. The Amber Rain edition uses wet asphalt,
weathered metal and photographic light. The Graphic City edition uses
ink outlines and painted shadows. The native tag times are 1.58 and
3.12\,s on the 24 FPS source timeline. Video outputs are generated
independently for each view from supplied guides. The appearance comparison
uses fixed inputs and does not prescribe the exact generated tag appearance.

In Canal Viaduct, the spotter's command retracts the chock at 1.42\,s.
The utility vehicle contacts the cart at 4.33\,s, followed by
contacts with the markers at 5.00 and 5.33\,s.
Both views share the native rigid-body contacts and final cart position.
The cart ends at $-7.56$\,m in the action branch versus $-0.57$\,m when the
chock is held. We render two 233-frame videos from the same state sequence.
Each player controls one actor in the simulated scene.
The early views test whether removing the chock changes the cart
before contact. The later views test whether the displacement
persists in both camera views.
\par\newpage\paragraph{Selective vehicle detail.}
A rounded vehicle mesh replaces the procedural car only in player B's guide.
The two versions share all 233 authority states, controls, initial image,
prompt and seed. The revised guide supplies the rounded body during contact.
Late frames also inherit some of its flat materials. The paired figure
shows the changed geometry around the contact.

\par\smallskip
\begin{minipage}{\columnwidth}
\paragraph{Does the other player move as expected?}
Changing the camera changes how much of the partner is visible.
We compare the partner regions in each view with their own projected
motion. The plot shows the six camera measurements from
Table~\ref{tab:two-camera} for the same three shared worlds.
\par\medskip
\centering\includegraphics[width=\linewidth]{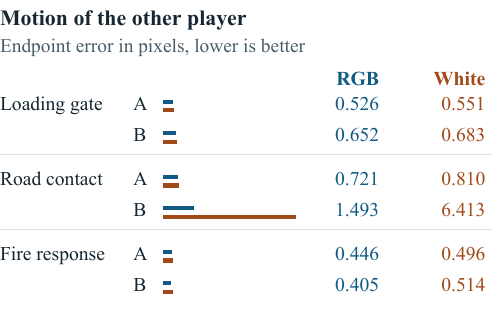}
\par\smallskip\raggedright
In the loading scene, the two guides differ by less than
0.04 pixels in each view. The road scene accounts for much
of the mean reduction. In camera B, the partner error falls
from 6.413 to 1.493 pixels. Each of the five remaining
views also favors shaded RGB. The direction holds for
the partner regions even in the fire scene, where white
mesh has lower error over the full view in both cameras.
\par\smallskip
Averaging equally over the six views gives a partner error of
0.707 pixels with shaded RGB and 1.578 with white mesh.
Omitting both road views narrows the difference to 0.507
versus 0.561 pixels. The improvement is consistent across
these three worlds, but its magnitude depends on the scene.
We treat the two views of each interaction as paired
observations of a single event.
\par\smallskip
This comparison tests whether the renderer follows the
other player's projected motion. A successful handoff
additionally requires a visible cue before each player's
decision deadline. Section~\ref{sec:live-spillway159} tests
that requirement with a gate that both players can operate.
\end{minipage}
\newsavebox{\atlasimage}
\newlength{\atlaslabelwidth}
\newlength{\atlasframewidth}
\newlength{\atlasrowheight}
\setlength{\atlaslabelwidth}{68pt}

\newcommand{\atlaspage}[1]{%
  \clearpage
  \begin{figure*}[!p]
    \begin{minipage}[t]{\textwidth}#1\end{minipage}
  \end{figure*}
  \clearpage
}

\newcommand{\atlasrow}[1]{%
  \parbox[c][\atlasrowheight][c]{\dimexpr\atlaslabelwidth-6pt\relax}{%
    \raggedright\footnotesize #1\par}\par
}

\newcommand{\atlastime}[1]{\makebox[\atlasframewidth][c]{#1}}

\newcommand{\atlascase}[6]{%
  \begingroup
  \sbox{\atlasimage}{\includegraphics[width=\dimexpr\linewidth-\atlaslabelwidth\relax]{figures/atlas-#1-v80.pdf}}%
  \setlength{\atlasframewidth}{\dimexpr\wd\atlasimage/3\relax}%
  \setlength{\atlasrowheight}{\dimexpr(\ht\atlasimage+\dp\atlasimage)/#2\relax}%
  \noindent{\footnotesize\makebox[\atlaslabelwidth][l]{Source time}#3}\par
  \vspace{2pt}%
  \nointerlineskip
  \noindent\parbox[c]{\atlaslabelwidth}{\offinterlineskip#4}%
  \parbox[c]{\wd\atlasimage}{\usebox{\atlasimage}}\par
  \captionsetup{skip=3pt,font=small,justification=raggedright,singlelinecheck=false}%
  \captionof{figure}{#5}\label{#6}%
  \endgroup\par\smallskip
}

\atlaspage{%
\section{Selected action-conditioned renders}
\label{sec:visual-highlights145}
Complete frames share source time. The corresponding studies report the full cohorts.\par\smallskip

\atlascase{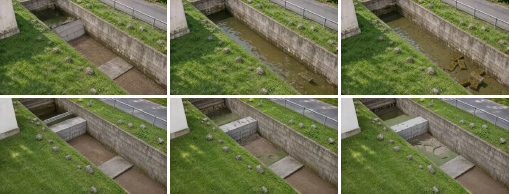}{2}{\atlastime{1.67\,s}\atlastime{4.63\,s}\atlastime{9.33\,s}}%
  {\atlasrow{CSVR\\Thin levee}\atlasrow{CSVR\\Reinforced levee}}%
  {\textbf{Levee breach.} Under matched inflow, the thin wall breaks and blocks move downstream. The reinforced wall stays in place.}%
  {fig:highlight-levee145}
\atlascase{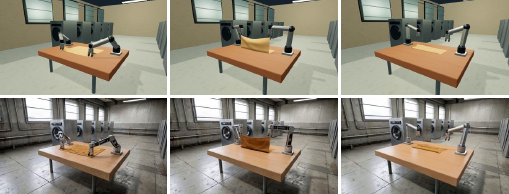}{2}{\atlastime{0.92\,s}\atlastime{3.38\,s}\atlastime{9.33\,s}}%
  {\atlasrow{Coarse RGB}\atlasrow{CSVR}}%
  {\textbf{Robotic cloth handling.} The grippers lift, turn and release the towel. The rendered cloth stays folded after they retract.}%
  {fig:highlight-towel145}
\atlascase{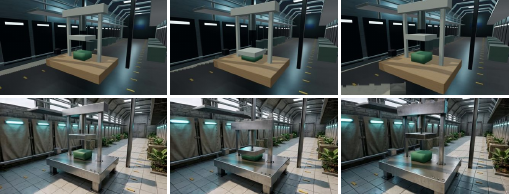}{2}{\atlastime{1.08\,s}\atlastime{4.00\,s}\atlastime{9.33\,s}}%
  {\atlasrow{Coarse RGB}\atlasrow{CSVR}}%
  {\textbf{Elastic recovery.} A platen compresses the soft pad. The pad recovers as the platen rises.}%
  {fig:highlight-elastic145}
}

\atlaspage{%
\subsection*{Selected action-conditioned renders (continued)}
\atlascase{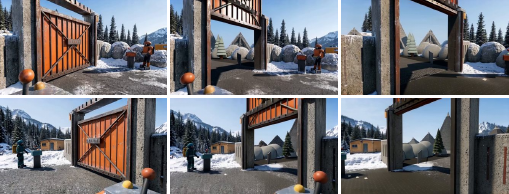}{2}{\atlastime{3.58\,s}\atlastime{5.92\,s}\atlastime{9.42\,s}}%
  {\atlasrow{CSVR\\Operator A}\atlasrow{CSVR\\Operator B}}%
  {\textbf{Two operators, one shutter.} After both operators latch their stations, the shutter rises and the passage stays open in independently guided views.}%
  {fig:highlight-alpine145}
\atlascase{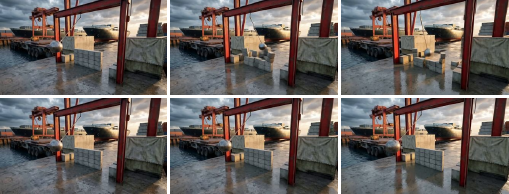}{2}{\atlastime{2.29\,s}\atlastime{4.33\,s}\atlastime{7.38\,s}}%
  {\atlasrow{CSVR\\Command applied}\atlasrow{CSVR\\Command withheld}}%
  {\textbf{Live dockside impact.} Starting from the same opening view, releasing the pendulum displaces masonry. Withholding the command leaves the wall intact.}%
  {fig:highlight-dock146}
\atlascase{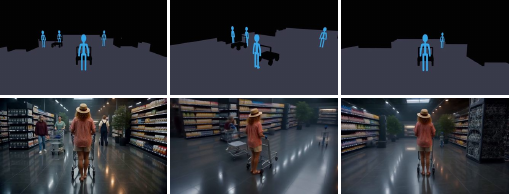}{2}{\atlastime{0.33\,s}\atlastime{2.42\,s}\atlastime{4.75\,s}}%
  {\atlasrow{Supplied guide}\atlasrow{CSVR}}%
  {\textbf{Public benchmark sequence.} In PROWBench episode \emph{dv200-130-indoor-cart}, CSVR keeps the shopper and cart in view through the aisle turn.}%
  {fig:highlight-benchmark145}
}

\atlaspage{%
\section{Urban sandbox interactions}
\label{sec:urban-sandbox147}
Original scenes rendered from 9.71-second coarse RGB replays. Rows align each render with the simulator clock.\par\smallskip

\atlascase{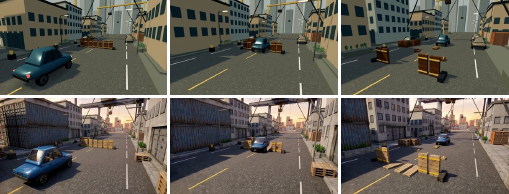}{2}{\atlastime{2.00\,s}\atlastime{4.12\,s}\atlastime{8.88\,s}}%
  {\atlasrow{Coarse RGB}\atlasrow{Teacher}}%
  {\textbf{Freight district roadblock.} The blue car drives into the barrier. Contact opens the lane and leaves timber scattered.}%
  {fig:atlas-roadblock148}
\atlascase{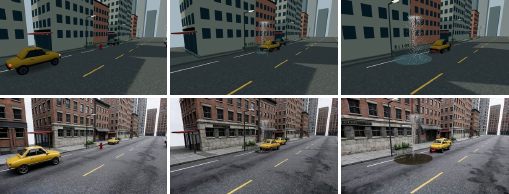}{2}{\atlastime{1.17\,s}\atlastime{4.67\,s}\atlastime{8.88\,s}}%
  {\atlasrow{Coarse RGB}\atlasrow{Teacher}}%
  {\textbf{Street hydrant and runoff.} Contact dislodges the hydrant. The water jet and wet pavement persist after the car moves on.}%
  {fig:atlas-hydrant148}
\atlascase{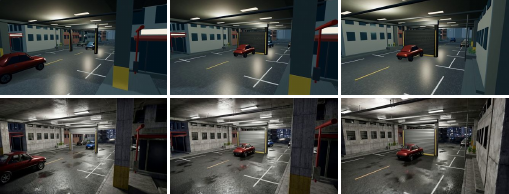}{2}{\atlastime{1.00\,s}\atlastime{3.79\,s}\atlastime{8.92\,s}}%
  {\atlasrow{Coarse RGB}\atlasrow{Teacher}}%
  {\textbf{Parking garage pursuit.} The lead car passes the exit. The lowered shutter stops the red pursuer and keeps the route blocked.}%
  {fig:atlas-shutter148}
}

\atlaspage{%
\subsection*{Urban sandbox interactions (continued)}
\atlascase{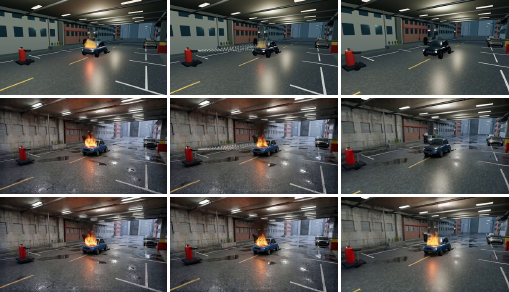}{3}{\atlastime{1.17\,s}\atlastime{3.67\,s}\atlastime{8.88\,s}}%
  {\atlasrow{Coarse RGB\\Spray applied}\atlasrow{CSVR\\Spray applied}\atlasrow{CSVR\\Spray withheld}}%
  {\textbf{Garage fire response.} The extinguisher suppresses the fire and the scorched car remains. The matched run with no spray keeps burning.}%
  {fig:atlas-fire148}
\atlascase{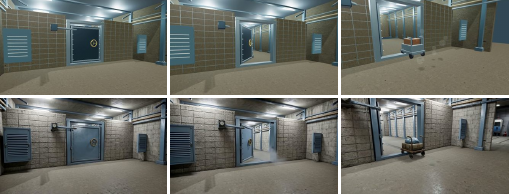}{2}{\atlastime{2.17\,s}\atlastime{4.33\,s}\atlastime{9.12\,s}}%
  {\atlasrow{Coarse RGB}\atlasrow{Teacher}}%
  {\textbf{Subway service door.} Unlocking the door exposes the passage. The cart moves out and the door stays open.}%
  {fig:atlas-subway148}

\noindent Vehicle and barrier contacts use rigid-body colliders. The hydrant spray and
subway pressure are authored effects of the source state. The extinguisher
uses a heat and suppressant rule. Section~\ref{sec:urban62} reports the full comparisons.
}

\newcommand{\cityplate}[5]{%
  \begingroup
  \sbox{\atlasimage}{\includegraphics[width=\dimexpr\linewidth-\atlaslabelwidth\relax]{figures/#1}}%
  \setlength{\atlasframewidth}{\dimexpr\wd\atlasimage/3\relax}%
  \setlength{\atlasrowheight}{\dimexpr(\ht\atlasimage+\dp\atlasimage)/3\relax}%
  \noindent{\footnotesize\makebox[\atlaslabelwidth][l]{Source time}#2}\par
  \vspace{2pt}\nointerlineskip
  \noindent\parbox[c]{\atlaslabelwidth}{\offinterlineskip#3}%
  \parbox[c]{\wd\atlasimage}{\usebox{\atlasimage}}\par
  \captionsetup{skip=3pt,font=small,justification=raggedright,singlelinecheck=false}%
  \captionof{figure}{#4}\label{#5}%
  \endgroup\par\smallskip
}

\atlaspage{
\section{Cooperative city scenes with arriving RGB}
\label{sec:city-coop150}
We record 233 observations at a 24 FPS time base per trial. The two viewers share an executable state sequence. Each render consumes only the arriving RGB for its view. Matched trials apply or hold B's input after model readiness.\par\smallskip
\cityplate{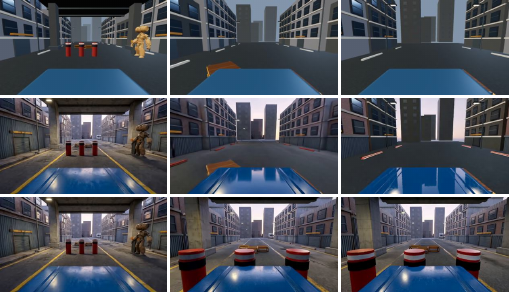}{\atlastime{1.00\,s}\atlastime{4.17\,s}\atlastime{8.88\,s}}{\atlasrow{Coarse RGB view A\\B applied}\atlasrow{CSVR view A\\B applied}\atlasrow{CSVR view A\\B held}}{\textbf{Viaduct diversion.} A drives past the retracted bollards. With B's input held, the car remains behind the raised barriers. Two viewers were served concurrently in each trial.}{fig:city-bridge150}
\cityplate{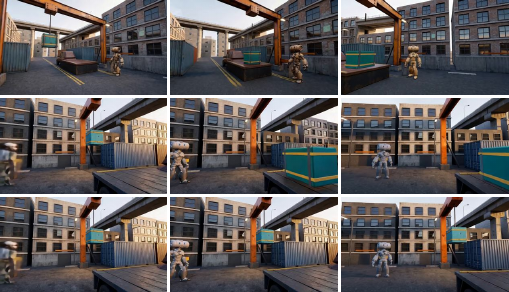}{\atlastime{1.00\,s}\atlastime{4.29\,s}\atlastime{8.88\,s}}{\atlasrow{CSVR view A\\B applied}\atlasrow{CSVR view B\\B applied}\atlasrow{CSVR view B\\B held}}{\textbf{Container yard -- Hoist and drop.} The turquoise load moves across the rail, falls and stays on the flatbed. With the motion held, the crate remains suspended. The two views replay identical native states in separate live runs.}{fig:city-yard150}
}

\newcommand{\screenedcase}[6]{%
  \begingroup
  \sbox{\atlasimage}{\includegraphics[width=\dimexpr\linewidth-\atlaslabelwidth-10pt\relax]{figures/#1}}%
  \setlength{\atlasframewidth}{\dimexpr\wd\atlasimage/3\relax}%
  \setlength{\atlasrowheight}{\dimexpr(\ht\atlasimage+\dp\atlasimage)/#2\relax}%
  \noindent{\footnotesize\makebox[\atlaslabelwidth][l]{Source time}#3}\par
  \vspace{2pt}\nointerlineskip
  \noindent\parbox[c]{\atlaslabelwidth}{\offinterlineskip#4}%
  \parbox[c]{\wd\atlasimage}{\usebox{\atlasimage}}\par
  \captionsetup{skip=3pt,font=small,justification=raggedright,singlelinecheck=false}%
  \captionof{figure}{#5}\label{#6}%
  \endgroup\par\smallskip
}

\atlaspage{
\section{Additional interaction and physics examples}
\label{sec:curated154}
Frames are aligned by source time. The causal student receives recorded coarse RGB in temporal order. The offline teacher receives the full guide.\par\smallskip
\screenedcase{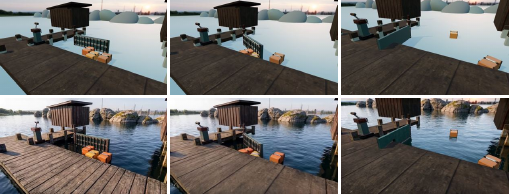}{2}{\atlastime{1.50\,s}\atlastime{3.92\,s}\atlastime{9.58\,s}}{\atlasrow{Coarse RGB}\atlasrow{CSVR}}{\textbf{Lakeside floating barrier.} A hinged gate pushes buoyant fenders apart. The causal render preserves their separation and depicts reflections over the flat water guide.}{fig:screened-float}
\screenedcase{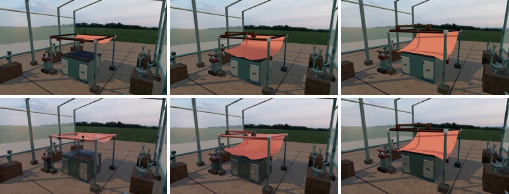}{2}{\atlastime{1.54\,s}\atlastime{4.25\,s}\atlastime{9.54\,s}}{\atlasrow{Coarse RGB}\atlasrow{CSVR}}{\textbf{Storm canopy.} Releasing the latch drapes the canvas over the cabinet. The simulated leading edge settles at 1.20 m with release and at 2.23 m with the latch held.}{fig:screened-canopy}
\screenedcase{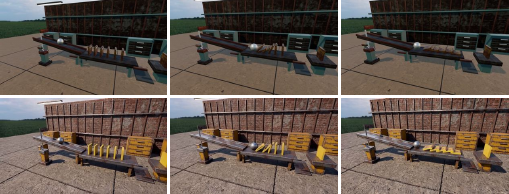}{2}{\atlastime{4.96\,s}\atlastime{6.46\,s}\atlastime{9.54\,s}}{\atlasrow{Coarse RGB}\atlasrow{Offline teacher}}{\textbf{Foundry sorting cascade.} A released ball topples six plates. The seventh plate stays upright on its separate support in both the native rollout and the offline rendering.}{fig:screened-sorter-wide}
}
\atlaspage{
\screenedcase{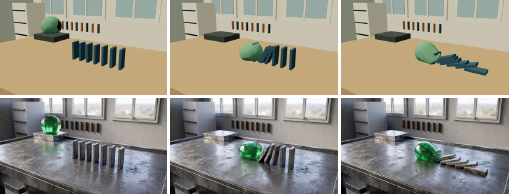}{2}{\atlastime{1.42\,s}\atlastime{2.58\,s}\atlastime{9.50\,s}}{\atlasrow{Coarse RGB}\atlasrow{Offline teacher}}{\textbf{Elastic gel and loose blocks.} A Genesis elastic body deforms against a row of loose blocks. The offline rendering shows the collision spreading along the row and the blocks remaining down at the end.}{fig:screened-elastic}
\screenedcase{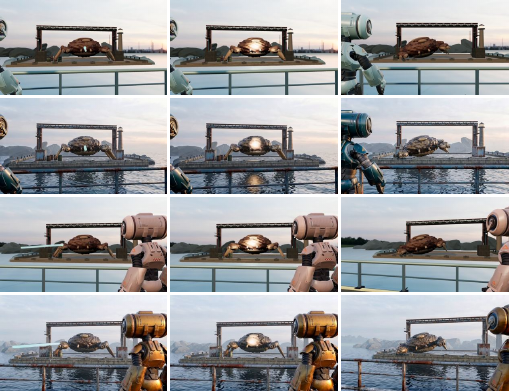}{4}{\atlastime{3.00\,s}\atlastime{4.79\,s}\atlastime{9.67\,s}}{\atlasrow{Coarse RGB\\Player A}\atlasrow{Offline teacher\\Player A}\atlasrow{Coarse RGB\\Player B}\atlasrow{Offline teacher\\Player B}}{\textbf{Outer Breakwater.} Two players interact with a fictional creature across an inlet. Both views depict the impact flash and the later recoil at matched source times. The views are rendered separately from the same native state sequence.}{fig:screened-reach}
}

\newcommand{\materialstrip}[6]{%
  \begingroup
  \sbox{\atlasimage}{\includegraphics[width=\dimexpr\linewidth-\atlaslabelwidth-21pt\relax]{figures/#1}}%
  \setlength{\atlasframewidth}{\dimexpr\wd\atlasimage/3\relax}%
  \setlength{\atlasrowheight}{\dimexpr(\ht\atlasimage+\dp\atlasimage)/#2\relax}%
  \noindent{\footnotesize\makebox[\atlaslabelwidth][l]{Source time}#3}\par
  \vspace{2pt}\nointerlineskip
  \noindent\parbox[c]{\atlaslabelwidth}{\offinterlineskip#4}%
  \parbox[c]{\wd\atlasimage}{\usebox{\atlasimage}}\par
  \captionsetup{skip=3pt,font=small,justification=raggedright,singlelinecheck=false}%
  \captionof{figure}{#5}\label{#6}%
  \endgroup\par\smallskip
}

\atlaspage{
\section{Two operators and a shared water release}
\label{sec:water155}
The two cameras observe a common shallow-water simulation. The downstream gauge peaks at 0.431 m after both inputs and stays at 0.135 m with the second input held.\par\smallskip
\materialstrip{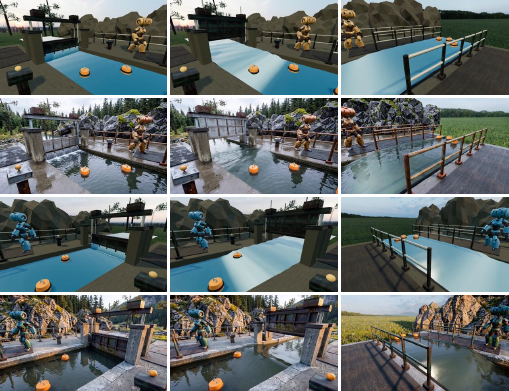}{4}{\atlastime{2.50\,s}\atlastime{4.04\,s}\atlastime{9.67\,s}}{\atlasrow{Coarse RGB\\Player A}\atlasrow{Offline teacher\\Player A}\atlasrow{Coarse RGB\\Player B}\atlasrow{Offline teacher\\Player B}}{\textbf{Blue Gorge Spillway.} From opposite banks, both keepers see the gate rise and the floats move downstream. Each offline view is rendered from the corresponding projection of the shared state.}{fig:gorge155}
\materialstrip{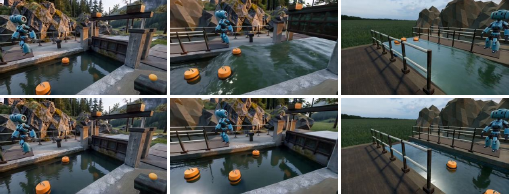}{2}{\atlastime{2.50\,s}\atlastime{4.79\,s}\atlastime{9.67\,s}}{\atlasrow{CSVR\\Both controls}\atlasrow{CSVR\\One control}}{\textbf{Holding the second input.} The student follows the same camera path with the same first image and prompt. The gate opens and the floats change position when both controls are applied. The single-input branch keeps the floats near their initial locations.}{fig:gorge-hold155}
}
\atlaspage{
\section{Wind-driven fabric and leaves}
\label{sec:wind155}
The simulated screen deflects by up to 1.59 m under the gust and by 0.16 m with the input held. A separate wind and contact simulation detaches and lands 22 leaves.\par\smallskip
\materialstrip{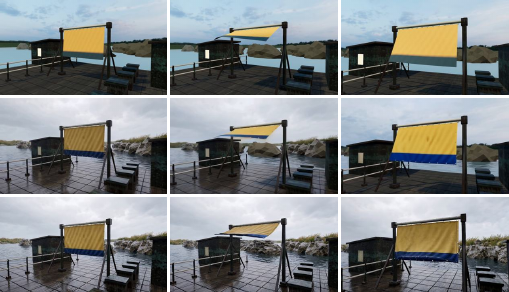}{3}{\atlastime{1.50\,s}\atlastime{3.71\,s}\atlastime{9.67\,s}}{\atlasrow{Coarse RGB}\atlasrow{CSVR}\atlasrow{EdenLive}}{\textbf{Harbor Wind Screen.} The gust lifts the free hem and the pinned edge stays attached. CSVR and EdenLive receive the same coarse RGB, first image and prompt. Both capture the lift and return, and EdenLive retains more distant rock detail in this example.}{fig:wind-screen155}
\materialstrip{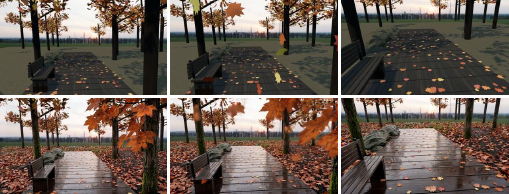}{2}{\atlastime{2.29\,s}\atlastime{4.42\,s}\atlastime{9.67\,s}}{\atlasrow{Coarse RGB}\atlasrow{Offline teacher}}{\textbf{Maple Walk in a Gust.} Airborne leaves cross the foreground in the offline rendering. The bench and path remain in place as the camera moves and the leaves descend. Individual rendered leaf trajectories can differ from the simulation.}{fig:maple-walk155}
}
\atlaspage{
\section{Moving-camera appearance}
\label{sec:motion155}
In these two replays the scene remains fixed as the camera moves.
The camera travels 6.40\,m in the arcade and 8.37\,m in the workshop.
Each column aligns an offline rendering with its input at the same source time.
The near arches and columns move rapidly across the image while the distant
openings shift more slowly. This depth dependence makes it possible to
inspect camera motion separately from object motion.\par\smallskip
\materialstrip{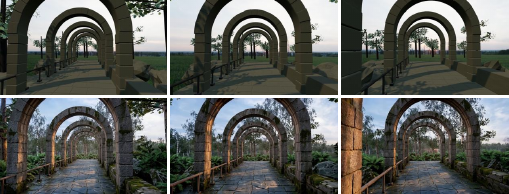}{2}{\atlastime{1.54\,s}\atlastime{5.79\,s}\atlastime{9.67\,s}}{\atlasrow{Coarse RGB}\atlasrow{Offline teacher}}{\textbf{Mosswater Aqueduct.} The forward camera reveals successive arches and near piers. Stone seams, moss and wet paving remain visible in the offline rendering.}{fig:moving-arcade155}
\materialstrip{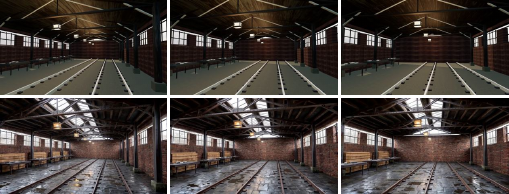}{2}{\atlastime{1.54\,s}\atlastime{5.71\,s}\atlastime{9.67\,s}}{\atlasrow{Coarse RGB}\atlasrow{Offline teacher}}{\textbf{Rainlit Rail Workshop.} The camera advances along fixed rails. The trusses, pillars and window pattern supply perspective cues. The offline result keeps wet stone and brick detail.}{fig:moving-depot155}
\par\smallskip\noindent\raggedright
\textbf{What the camera reveals.}
The arches repeatedly occlude the far wall as the viewpoint advances.
In the workshop the rails remain in view and the overhead beams
enter and leave the image. These sequences show which surfaces the
renderer must reveal. A return to a previously visited surface is a
different test. Table~\ref{tab:two-camera} uses simultaneous viewpoints,
while Table~\ref{tab:returns} tests what changes when one camera
leaves a scene and comes back.
}

\atlaspage{
\subsection{Matching the release in both student views}
\label{sec:spillway-student}
The two cameras observe one executable spillway state. Player A arms the
first control at 1.83 s. In the release branch, Player B supplies the
second input at 2.83 s. The gate rises and the outflow displaces the three
orange floats. In the hold branch, B withholds the second input.
The two state traces agree through frame 67, and both camera trajectories
are identical across branches. Each view uses the same H3 appearance
anchor, video prompt, seed and three-step student configuration in its
two runs. The prompt describes the possible outcomes conditional on the
guide. Each neural view has a separate rendering call.

\par\smallskip
\noindent\centering\includegraphics[width=.98\linewidth]{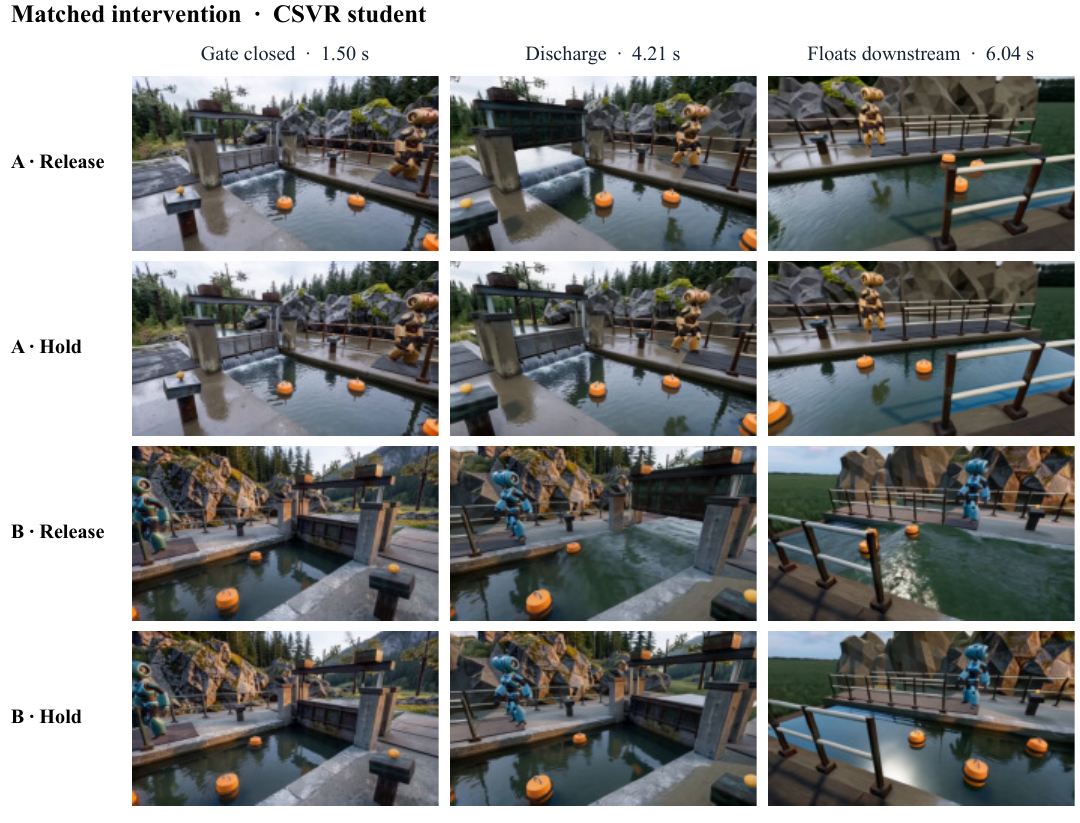}\par
\captionsetup{skip=4pt,font=small,justification=raggedright,singlelinecheck=false}
\captionof{figure}{\textbf{Two views of the same intervention.}
The matching source times show the gate before release, the discharge,
and the later float positions. With both inputs, the raised gate and
downstream motion are visible from both views. With one input, the
gate remains closed and the floats stay near their original positions.
Each row is decoded from a 233-frame student video with a supplied
shaded RGB guide.}
\label{fig:spillway-student-hold}\par

\smallskip\noindent\raggedright
\textbf{Simulator record.}
At 6.04 s the native floats have moved 1.37--2.97 m with both inputs,
and their final displacements range from 3.72 to 5.64 m.
The held branch yields zero displacement in the flow direction.
Peak downstream depths are 0.431 m after release and 0.135 m with the
gate held. These depths and displacements are measurements of the
simulator. The rendered frames illustrate the corresponding visible events.
}

\twocolumn[{
\begin{minipage}{\textwidth}
\section{Do both cameras follow the same event?}
\label{sec:two-camera}
\captionsetup{hypcap=false}\centering\small
\setlength{\tabcolsep}{2pt}
\begin{tabular*}{\linewidth}{@{\extracolsep{\fill}}lllr rrr rr@{}}
\toprule
& & &\multicolumn{2}{c}{View EPE $\downarrow$} &\multicolumn{2}{c}{Partner EPE $\downarrow$}&\multicolumn{2}{c}{Matched intervals}\\
\cmidrule(lr){4-5}\cmidrule(lr){6-7}\cmidrule(lr){8-9}
World & $N$ & Guide & A & B & A & B & Min IoU $\uparrow$ & Max EPE $\downarrow$\\
\midrule
Loading gate & 17 & Shaded RGB & \underline{0.566} & \textbf{0.881} & \textbf{0.526} & \textbf{0.652} & \textbf{0.749} & \textbf{1.301}\\
 &  & White mesh & \textbf{0.531} & \underline{0.947} & \underline{0.551} & \underline{0.683} & \underline{0.741} & \underline{1.363}\\
\midrule
Road contact & 19 & Shaded RGB & \textbf{0.608} & \textbf{0.950} & \textbf{0.721} & \textbf{1.493} & \textbf{0.823} & \textbf{1.510}\\
 &  & White mesh & \underline{0.700} & \underline{2.368} & \underline{0.810} & \underline{6.413} & \underline{0.758} & \underline{3.515}\\
\midrule
Fire response & 15 & Shaded RGB & \underline{0.550} & \underline{0.932} & \textbf{0.446} & \textbf{0.405} & \textbf{0.591} & \underline{1.052}\\
 &  & White mesh & \textbf{0.542} & \textbf{0.684} & \underline{0.496} & \underline{0.514} & \underline{0.538} & \textbf{0.849}\\
\midrule
Mean & --- & Shaded RGB & \textbf{0.575} & \textbf{0.921} & \textbf{0.564} & \textbf{0.850} & \textbf{0.721} & \textbf{1.288}\\
 &  & White mesh & \underline{0.591} & \underline{1.333} & \underline{0.619} & \underline{2.537} & \underline{0.679} & \underline{1.909}\\
\bottomrule\end{tabular*}
\captionof{table}{\textbf{Changing only the visual guide in two-player replays.}
View and partner columns pool moving sites for each camera. On each of the $N$ intervals with measurable motion in both views, we retain the lower motion IoU or the higher endpoint error across cameras. We average within each world, then over worlds. Errors are in pixels at $384\times218$.}
\label{tab:two-camera}
\end{minipage}\par\smallskip}]

\paragraph{Intervention.}
The same program advances both vehicles before either
camera is sampled. We verified identical state records
at every tick for the two captures. At the port, A raises
the gate and B displaces the cargo. At the intersection,
the cars make contact at 3.57~s. In the third scene, B
opens a gate and A suppresses a machine fire.
We replay each view with two guides, holding the first
image, a prompt that names neither guide type, seed 42
and the three-step student fixed. The 12 outputs have
233 frames each. All guide frames are available in advance.

\paragraph{Common motion.}
We score the consensus of the two source flows using
Sec.~\ref{sec:guide-motion156}. We project a box around
the other car using its logged pose and the camera matrix.
The box extends 1.12~m laterally and 2.17~m longitudinally
from the chassis center and spans heights of $-0.72$ to
$1.20$~m relative to that center. We exclude boxes crossing
the near plane. The projected rectangle can include nearby
surfaces and occluders. Partner EPE tests motion in that
region. It does not identify individual pixels of the car.

\paragraph{Simultaneous observations.}
A small error in one view can conceal a failure in the other.
At eight-frame intervals we measure the weaker view in each
pair (Table~\ref{tab:two-camera}). At the intersection, the
lower IoU increases from 0.758 to 0.823 and the higher error
falls from 3.52 to 1.51 pixels. The loading gate shows a
smaller change. Shaded RGB helps both partner regions
there, though white mesh has lower full-view error for A.
Across all three events, partner error decreases in 6
of six views. The paired measurements test whether both
cameras track the simulated motion. They leave appearance
matching across views as a separate question.

\paragraph{Where the gains occur.}
Mean partner error falls from 1.58 to 0.71 pixels, driven
mainly by B's view of the collision. Excluding the collision,
the reduction averages 0.054 pixels. During fire suppression,
both full views favor white mesh on endpoint error even
though the lower IoU favors shaded RGB. Only 271 and
313 moving sites fall inside the partner regions in that
scene, compared with 3,766 and 1,631 at the intersection.

\paragraph{Reference choice.}
Across the six views, full-view error is 0.75 pixels for
shaded RGB and 0.96 for white mesh. We repeat scoring
against each native flow separately, retaining its reliable
sites. With the white reference these errors are 1.03 and
1.28 pixels. With the shaded reference they are 1.11 and
1.47 pixels. The direction of the mean difference survives
either choice. The cameras share a trajectory per world,
so the experiment has three event pairs at a single seed.

\begin{table}[!ht]\centering\small
\captionsetup{hypcap=false}\setlength{\tabcolsep}{1pt}
\begin{tabular*}{\linewidth}{@{\extracolsep{\fill}}llrrrr@{}}
\toprule
& &\multicolumn{2}{c}{Min IoU $\uparrow$}&\multicolumn{2}{c}{Max EPE $\downarrow$}\\
\cmidrule(lr){3-4}\cmidrule(lr){5-6}
Task & Model & RGB & White & RGB & White\\
\midrule
Crate & Student & \textbf{0.940} & \underline{0.935} & \underline{10.33} & \textbf{9.89}\\
Crate & Teacher & \underline{0.987} & \textbf{0.989} & \underline{2.12} & \textbf{1.84}\\
Cars & Student & \underline{0.000} & \textbf{0.001} & \underline{14.70} & \textbf{12.96}\\
Cars & Teacher & \textbf{0.335} & \underline{0.279} & \underline{12.98} & \textbf{10.01}\\
\bottomrule\end{tabular*}
\caption{Earlier 729-frame replays. The same paired-interval
rule retains 39 intervals for the crate and 17 for the cars.
Ranks compare guides within a row.}\label{tab:old-dual}
\end{table}

\paragraph{Longer replays.}
We also examine two archived tasks, pushing a crate to
a pressure plate and a vehicle collision. The student uses
four steps and the teacher uses eight per segment. Both arms
share the original prompt, which explicitly refers to a coarse
RGB video. We keep this protocol separate. The four-step
student largely misses motion in the collision under both
conditions. The longer trials show no consistent advantage
for either guide (Table~\ref{tab:old-dual}).

\clearpage
\begin{figure*}[!p]\centering
\begin{minipage}{\textwidth}
\captionsetup{hypcap=false}
{\large\bfseries Shared contact from opposing cameras\par}\smallskip

{\centering\includegraphics[width=1\linewidth]{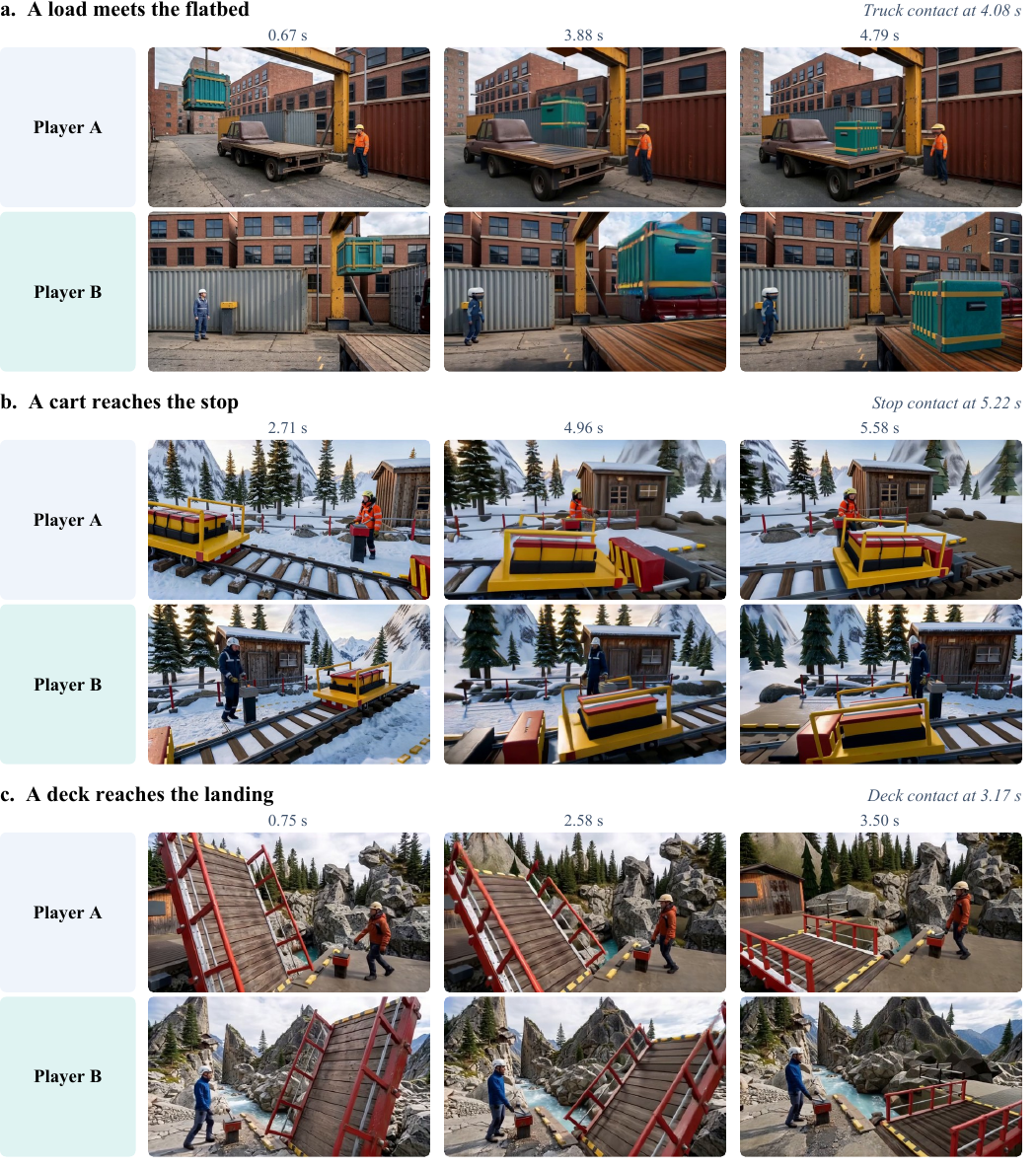}\par}
\captionof{figure}{\textbf{Two views, one contact time.} These are separate student replays from identical simulation states. (a) One operator traverses the crane and the other releases the load. (b) Releasing the brake moves the receiving stop by 0.45 m. (c) A enables the interlock and B releases the 280 kg deck. In the simulator, withholding either action leaves the deck raised. The live controls for the siding and crossing are reported separately.}\label{fig:two-view-contacts}
\end{minipage}
\end{figure*}
\clearpage

\begin{figure*}[!tp]
\centering
\includegraphics[width=.98\textwidth]{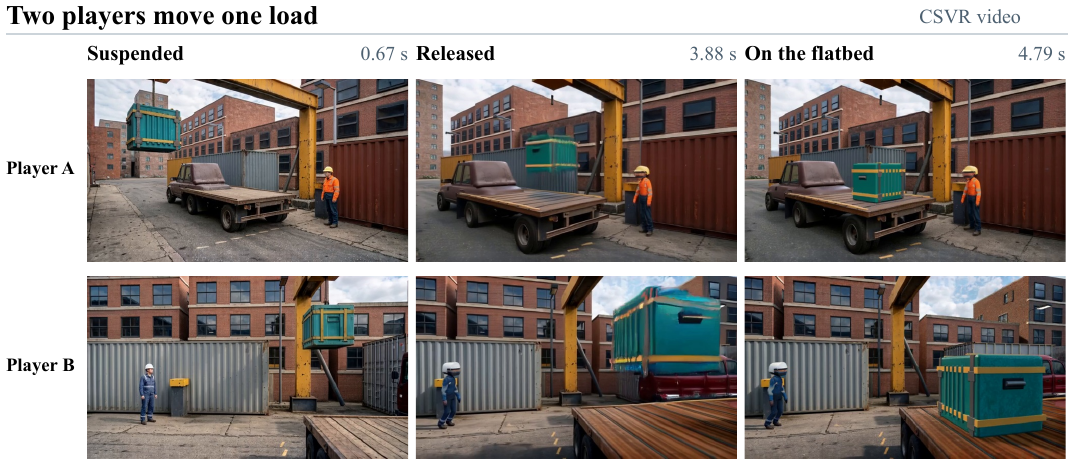}
\caption{Cooperative freight transfer. Player A sees the orange
operator and player B sees the blue operator. At each time the inputs
to both renderers are taken from the same native state.}
\label{fig:harbor-freight165}
\end{figure*}

\paragraph{Cooperative freight transfer.}
Player B traverses a crane and player A releases its suspended load.
Rapier resolves impact with the truck bed at 4.08\,s, after which the
box stays on the bed. In the matched held trajectory the load remains
suspended. Fig.~\ref{fig:harbor-freight165} shows the two first-person
views of the active branch. Separate students render both camera
replays with the corresponding shaded guides and H3 anchors.

\begin{figure*}[!tp]
\centering
\includegraphics[width=.98\textwidth]{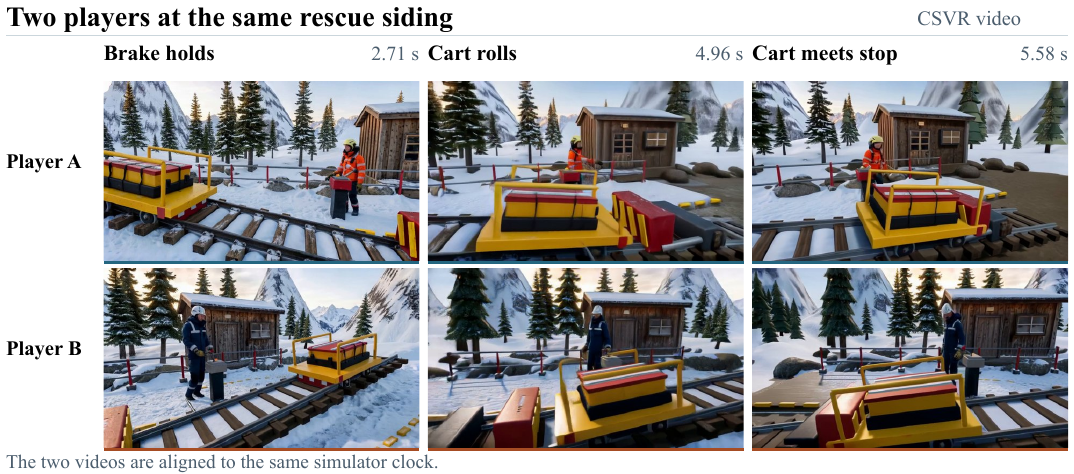}
\caption{Two first-person views of an alpine rescue siding. Each camera
sees the other player. The cart approaches the stop from opposite sides
of the frame before reaching the same physical contact. The renderer
uses the shaded RGB replay and an H3 anchor for each view.}
\label{fig:alpine-rescue167}
\end{figure*}

\paragraph{Cooperative alpine rescue.}
Player B aligns the receiving rail and player A releases the brake in a
shared simulator. Gravity drives the cart into the receiving stop at
5.22\,s. The stop moves 0.45\,m in the native run.
With either command withheld the brake retains the cart. Both camera
paths are shared across the active and withheld trajectories.
Fig.~\ref{fig:alpine-rescue167} shows the separate CSVR renders of
the active cameras at matched source times.

\paragraph{State changes outside the camera view.}
In the alpine rescue siding the observer turns away, then returns to
the same camera pose as the first frame. The cart and stop are outside
the observer frustum for 176 consecutive frames (7.33\,s). The second
player's release request occurs at 5.00\,s and the cart contacts the
stop at 7.72\,s. Both events occur while the cart is outside the view.
The held branch omits the request. For both guide representations,
the first 252 decoded input frames are identical between branches.
We render all four complete guides with the same three-step student,
initial image, seed, and prompt.

\begin{figure*}[!tp]
\centering
\includegraphics[width=.96\textwidth]{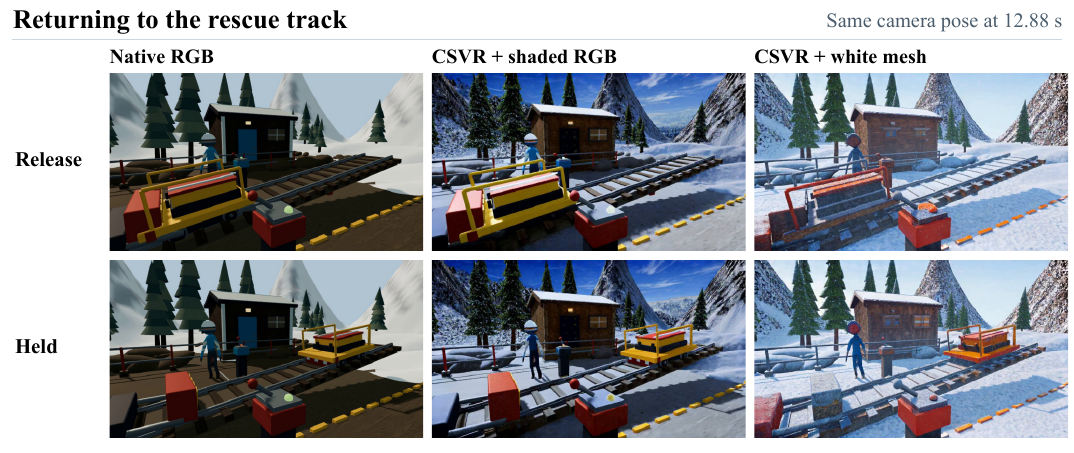}
\caption{Return to the original view in matched released and held
replays. The native RGB observations show the cart at its new or original
track position. Each renderer input varies only the representation of
the same executable state within its branch.}
\label{fig:occluded-action168}
\end{figure*}

The native projection separates the two cart positions by 433.7
pixels. An author-side visual check places the cart on the correct
side in all 24 prespecified frames (Table~\ref{tab:occluded-action168}).
The shaded guide retains the yellow cart. Under the white guide, the
released cart turns red, so a global yellow-component reader selects
a distractor. Measuring yellow support within the projected native
cart silhouette separates this appearance change from positioning.
Fig.~\ref{fig:occluded-action168} shows the matched return frames.
In the 70.0\% of pixels with stable native appearance,
mean RGB drift from the first frame is 70.88 levels with
the shaded guide and 38.35 with white mesh. Before the chunk
containing the first guide difference, the maximum frame-average
YUV difference between branches is 1.56 and 1.38 levels, respectively.
These supplied-guide replays use one scene and one sampling seed.

\begin{table}[!ht]
\centering\small
\caption{Cart position and appearance after return, with six frames per
branch. Position records the correct side of the track. Yellow support
is the fraction of pixels inside the projected cart silhouette meeting
the fixed color threshold.}
\label{tab:occluded-action168}
\setlength{\tabcolsep}{2.05pt}
\begin{tabular}{@{}lrrrr@{}}
\toprule
& \multicolumn{2}{c}{Position ($\uparrow$)} & \multicolumn{2}{c}{Yellow (\%, $\uparrow$)} \\
Guide & Release & Held & Release & Held \\
\midrule
Shaded RGB & 6 & 6 & \textbf{11.0} & \textbf{36.1} \\
White mesh & 6 & 6 & \underline{0.0} & \underline{16.1} \\
\bottomrule
\end{tabular}
\end{table}

\paragraph{Live feedback after concealed contact.}
We issue A's brake command from a second browser after model readiness.
The experiment forwards or withholds the packet while B looks away. In
the forwarded trials the trolley strikes the stop while both objects are
outside B's camera frustum. Without the initial release the trolley remains
at the top of its track. B returns to the same pose in both cases. The source
downsamples its shader workload to $360\times204$ and upscales the published
control frames to $960\times544$. One H800 renders B's stream. Both engines
receive the same opening image, disjunctive prompt, and identical simulator
projection. Of 1,294 paired guide frames before either engine takes a
feedback action, 1,294 are byte-identical. Across the two native
interventions, 237 of 237 concealed frames match between
the forwarded and withheld trajectories.

\begin{figure*}[t]
\centering
\includegraphics[width=\textwidth]{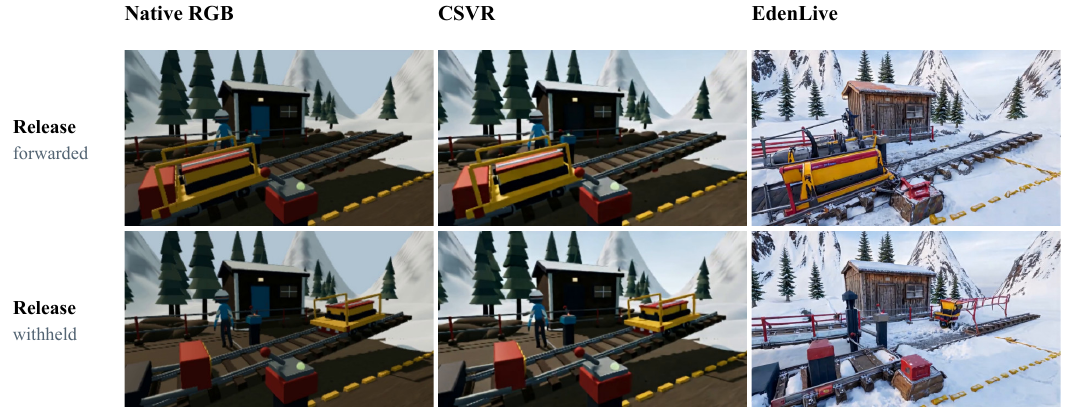}
\caption{Rendered frames after B returns to the original camera pose.
All six observations were acknowledged at source frame 296 and before
the receiving operator's first decision. The native observations and both
neural renderers use the same source clock.}
\label{fig:alpine-live170}
\end{figure*}

B reads two candidate cart poses using normalized grayscale and gradient
correlations on the silhouettes measured from an earlier simulator replay.
A response requires six successive browser acknowledgments with the same
classification within twelve source frames. B accepts a cart at the receiver.
If it observes the cart at the top, it retries and confirms arrival from
subsequent frames. The first response and clamp actuation have common
wall-clock limits of 6 and 15 seconds after the returned pose is published, alongside
the same source-frame limits. The source is paced at 18 frames per second.
The fixed policy retries at frame 335 and confirms at frame 453.
Table~\ref{tab:alpine-live170} reports two matched seeds per outcome.
Counted success requires both the correct initial action and the physical
clamp state. Presented frame age measures publication to acknowledgment.
Figure~\ref{fig:alpine-live170} shows the two initial outcomes before the first response.

Method-masked author inspection localizes the cart to the correct side in
12 of 12 selected CSVR frames and 12 of 12
EdenLive frames. A second grayscale probe tests the displaced stop in
pixels beyond both cart silhouettes. It agrees with the native branch
in 12 of 12 CSVR frames and 6 of 12 EdenLive
frames. In one forwarded EdenLive trial the cart is visible at the receiving end in all three inspected frames and the deployed reader abstains. The task outcome depends on both the rendered frames and the reader.

\begin{table}[t]
\centering
\small
\setlength{\tabcolsep}{3.3pt}
\caption{Browser decisions after a concealed intervention. Presentation
FPS and median frame age are aggregated across warm intervals. Bold and
underline rank the two neural renderers.}
\label{tab:alpine-live170}
\begin{tabular}{lrrrr}
\toprule
& First $\uparrow$ & Success $\uparrow$ & FPS $\uparrow$ & Age (s) $\downarrow$ \\
\midrule
CSVR & \textbf{4 of 4} & \textbf{4 of 4} & \underline{12.65} & \underline{1.65} \\
EdenLive & \underline{2 of 4} & \underline{2 of 4} & \textbf{14.02} & \textbf{1.40} \\
Native RGB & 4 of 4 & 4 of 4 & 14.64 & 1.07 \\
Fixed retry & 2 of 4 & 2 of 4 & 13.88 & 1.08 \\
\bottomrule
\end{tabular}
\end{table}

\paragraph{Appearance at a revisited pose.}
We replay the alpine cart release and hold with a three-step renderer,
one initial photograph, and matched guides and noise seeds. A surface
is eligible for appearance reuse when its simulator identity and depth
agree in the initial and returned views. The mask excludes the current
and former silhouettes of moving objects. At the final denoising step
of the first complete returned chunk, each eligible latent cell blends
toward the opening appearance at the same noise level. The mask covers
125 and 144 of 510 cells in the release and hold, respectively. Until
that update, the masked and full-image variants have peak frame-average
YUV differences of at most 1.71 from their matched five-chunk
controls, on the 8-bit scale.

\begin{figure*}[!tp]\centering
\includegraphics[width=.93\textwidth]{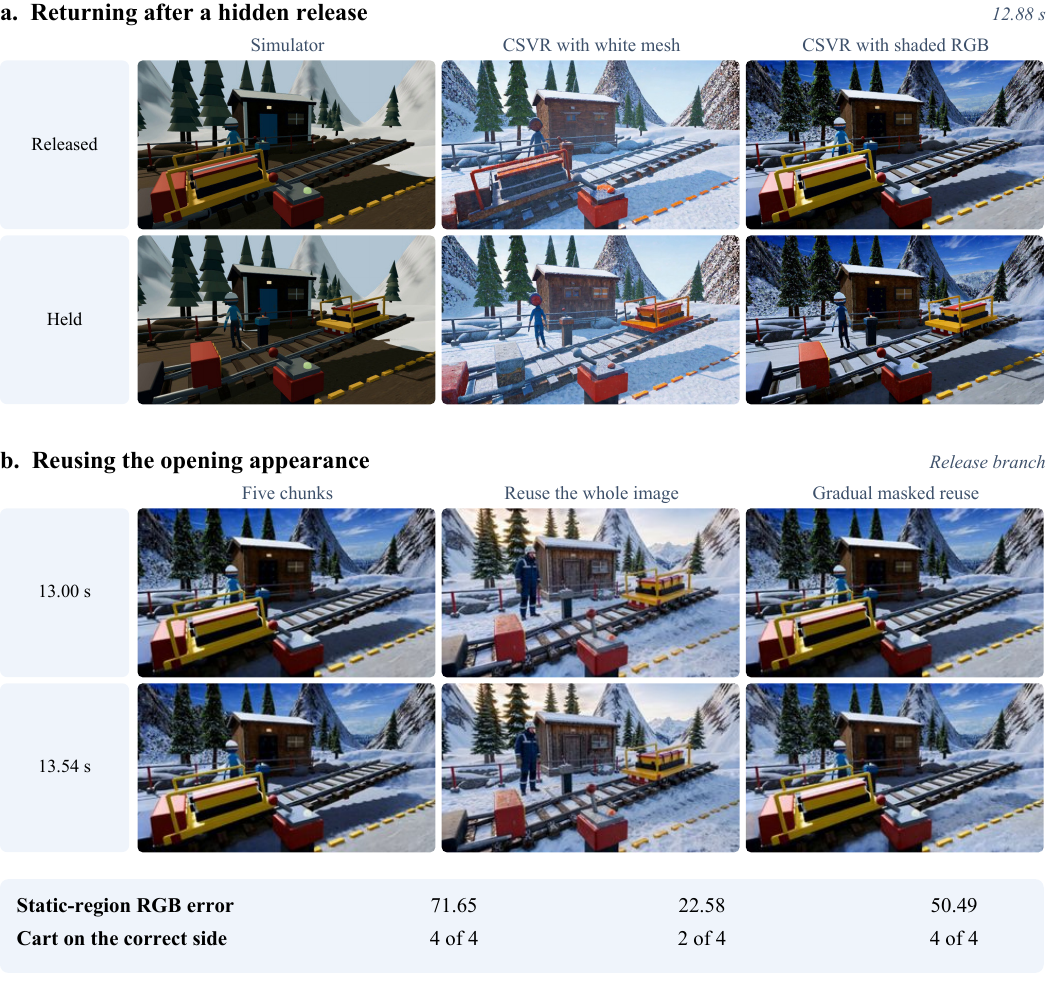}
\caption{\textbf{A cart returns at a new position.} (a) Under white guidance the released cart loses its yellow color. Shaded RGB preserves both color and side. (b) Reusing the whole opening image restores a stale cart. The masked update leaves the cart on the near track. The static-region error and side counts cover both branches.}\label{fig:revisited-appearance171}\end{figure*}

We evaluate RGB error against the stored appearance on 29.2\%
common static pixels over seven frames per trajectory. Each arm shows
two times per branch for cart-side inspection. Extending the history
from five to nine chunks retains the cart side and increases appearance
error. Full-image reuse changes the released cart back to its initial
side. Masked reuse retains the updated position and transfers texture
to the surrounding surfaces (Fig.~\ref{fig:revisited-appearance171}).
After inspecting the onset transition, we test a gradual schedule
across two chunks on the same replays. The peak change is 14.62
and the static RGB error is 50.49.
For shifted views, identity and depth checks admit 36.3\% to
45.1\% of the pixels in the alpine and foundry projections
after an 18 cm shift and a 6-degree turn. This measurement uses the
source buffers. Foreground residues can appear when the photograph
places a subject outside its simulated silhouette.

\begin{table}[t]
\centering\small
\setlength{\tabcolsep}{3pt}
\caption{Appearance recall after return. Peak change is the largest
successive-frame change on static pixels, averaged across branches.
Cart side is evaluated in two frames per branch.}
\label{tab:revisited-appearance171}
\begin{tabular}{@{}lrrr@{}}
\toprule
& RGB MAE $\downarrow$ & Peak $\downarrow$ & Side $\uparrow$ \\
\midrule
Five-chunk history & 71.65 & \underline{11.18} & \textbf{4 of 4} \\
Nine-chunk history & 83.91 & \textbf{10.70} & \textbf{4 of 4} \\
Full-image re-use & \textbf{22.58} & 34.66 & \underline{2 of 4} \\
Masked re-use & \underline{42.53} & 22.54 & \textbf{4 of 4} \\
Gradual masked re-use & 50.49 & 14.62 & \textbf{4 of 4} \\
\bottomrule
\end{tabular}
\end{table}

\begin{figure*}[!tp]
\centering
\includegraphics[width=.98\textwidth]{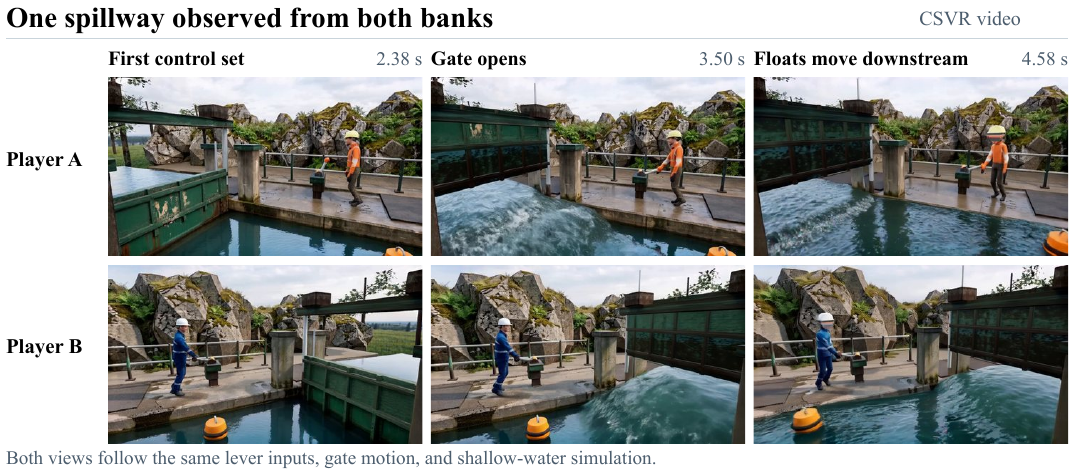}
\caption{Cooperative gate release. Each row uses one first-person camera
from the same native replay. The blue operator sets the first control,
the orange operator releases the gate, and the current moves the
foreground floats across their views.}
\label{fig:canyon-spillway166}
\end{figure*}

\paragraph{Two operators at a canyon spillway.}
The two first-person cameras see opposite sides of one shallow-water
simulation. A sets the interlock at 2.17\,s and B releases the gate
at 2.71\,s. The gate lifts and the outflow displaces the three survey
floats by 3.03--4.64\,m in the native simulation. In the matched native
hold, the second input is withheld and the floats stay in place.
The shaded videos and MiniMax H3 first-frame anchors drive separate
three-step student replays. The two operators, the raised gate,
and the foreground floats remain readable across the selected frames
in Fig.~\ref{fig:canyon-spillway166}.

\begin{figure*}[!tp]
\centering
\includegraphics[width=.98\textwidth]{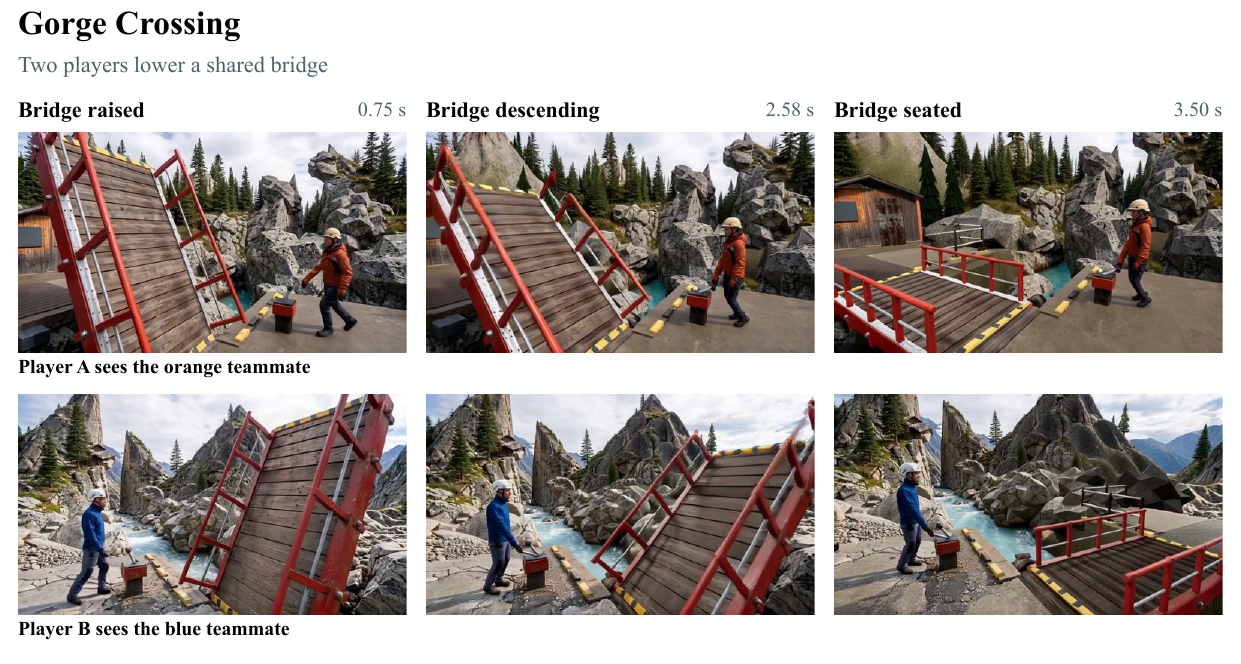}
\caption{Gorge Crossing. Each row shows one player view from a recorded
shared episode. The wood deck and its red rail assembly rotate together
and settle across the gap. The players see each other from the two
first-person cameras.}
\label{fig:gorge-crossing172}
\end{figure*}

\paragraph{A shared hinged crossing.}
Player A closes the safety interlock at 1.04\,s and player B pulls the
release at 1.75\,s. The 280\,kg bridge pivots about its hinge and contacts
the far landing shoes at 3.17\,s in Rapier. With either command withheld,
the bridge remains raised at \(64.2^\circ\). Both cameras are captured
at the same source times. Separate three-step CSVR runs show the
same descent and the seated bridge from their respective guides
(Fig.~\ref{fig:gorge-crossing172}). The running water is an animated
surface. Face and helmet details soften late in the full replay.

\paragraph{Live cooperation at a hinged bridge.}
We use the same shared bridge and two source cameras from
Fig.~\ref{fig:gorge-crossing172} with a live stream and an added
crossing task. In each trial, A sets the interlock and B sends a release
after both renderers are ready. The assigned transport either delivers
or withholds B's first request. Player B's browser reads the geometry
of the red rail assembly from a crop of its presented video and
chooses to confirm a seated bridge or retry a raised bridge. A second
confirmation is available after a retry. A requests crossing when its
own observations show the seated bridge. The response slots are fixed
across methods. The program requires B's
confirmation and Rapier contact at the landing. Support queries track
the moving player until it reaches the far side.

The same schedules, prompts, and appearance anchors are used for
CSVR and EdenLive. Each renderer serves both views simultaneously,
with one H800 per view. The GPU cap excludes source rendering, which
runs on the host. The two learned methods receive 1,268 byte-identical
per-view guide images through the first response point across four paired
trials. 4 paired trials receive identical guides through the last
frame on both views. The replay verifier reproduces the archived
classifications from all 180 decisive browser crops.
Each crop comes from a frame acknowledged before its corresponding request.

CSVR completes 4 of 4 loops. EdenLive completes
4, native RGB completes 4, and fixed
retry completes 2. Completion requires the correct
first response and a supported crossing. The CPU source supplies a
median of 8.01 and
8.12 frames per second per view to the
two learned renderers, respectively. The resulting browser measurements
describe this capture-paced setup (Table~\ref{tab:gorge-live173}).

\begin{table}[t]
\centering\small
\setlength{\tabcolsep}{3.1pt}
\caption{Shared bridge with two live browser views. Age measures the
interval from guide publication to browser receipt. Throughput and age
use warm samples. Ranking marks compare the learned renderers.}
\label{tab:gorge-live173}
\begin{tabular}{@{}lrrrr@{}}
\toprule
& First $\uparrow$ & Complete $\uparrow$ & FPS $\uparrow$ & Age (s) $\downarrow$ \\
\midrule
CSVR & \textbf{4 of 4} & \textbf{4 of 4} & \underline{6.70} & \underline{2.24} \\
EdenLive & \textbf{4 of 4} & \textbf{4 of 4} & \textbf{6.81} & \textbf{1.90} \\
Native RGB & 4 of 4 & 4 of 4 & 6.37 & 1.71 \\
Fixed retry & 2 of 4 & 2 of 4 & 6.36 & 1.70 \\
\bottomrule
\end{tabular}
\end{table}

\begin{figure*}[t]
\centering
\includegraphics[width=\textwidth]{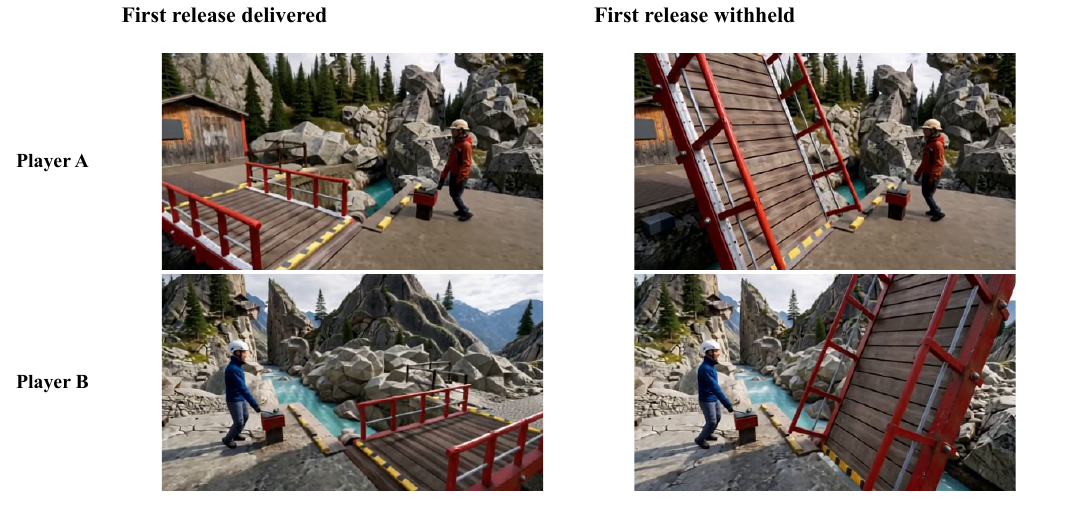}
\caption{Simultaneous CSVR observations before either response in
the matched bridge trials at 4.04\,s of source time. Both
views show the seated bridge after a delivered request and the raised
bridge after a withheld request.}
\label{fig:gorge-live-observations173}
\end{figure*}

\paragraph{Two-view rendering at 24 FPS input.}
We repeat the four bridge cases with the same program, controls,
camera poses, initial images, seeds, and decision slots in source
frames. An H800 draws both coarse views through EGL. Each learned
renderer uses one additional H800 per view. The graphics backend and
input pacing change together relative to the CPU capture experiment.
The observed source rates for CSVR and EdenLive are
24.01 and 24.02 FPS
per view. The paired runs match all 1,764 native state and camera
records. Of 1,268 view frames before the first response,
1,245 have identical guide files. Across the full runs,
3,411 of 3,528 files match. The largest mean difference
within a decoded guide frame is 0.51 on the 8-bit RGB scale.
We independently decode all 14,112 packet frames and reproduce the
readings from 180 recorded browser crops.

Table~\ref{tab:gorge-full-rate174} separates presentation cadence
from capture-to-browser age. After warm-up, the two methods write
24.15 and 24.09 frames per second
to playable files. For CSVR, waiting for the final observation in
a chunk takes a per-frame median of 315\,ms after
publication of that frame. With the newest required guide available,
encoding and staging take 181\,ms. Denoising takes
415\,ms and decode and mux take
77\,ms. The newest observation to playable file
takes 676\,ms, and the file to browser
acknowledgment takes 634\,ms. Each reported
stage is aggregated independently across the corresponding frames and
views. In the delivered branch, six agreeing acknowledgments are available a median of 3.83 s for CSVR and 3.58 s for EdenLive after the release request.

\begin{table*}[t]
\centering\small
\caption{Two simultaneous player views at GPU-paced capture.
Age statistics use views' warm presentation records and
include capture time. A missing frame has no presentation acknowledgment.
Rank marks compare the learned renderers.}
\label{tab:gorge-full-rate174}
\setlength{\tabcolsep}{6pt}
\begin{tabular}{@{}lccrrr@{}}
\toprule
Method & Complete $\uparrow$ & Browser FPS $\uparrow$ & Age P50 (s) $\downarrow$ & Age P95 (s) $\downarrow$ & Missing $\downarrow$ \\
\midrule
CSVR & \textbf{4 of 4} & \underline{23.97} & \underline{1.65} & \underline{1.66} & 6 \\
EdenLive & \textbf{4 of 4} & \textbf{23.99} & \textbf{1.39} & \textbf{1.40} & 0 \\
Native RGB & 4 of 4 & 23.99 & 0.98 & 0.99 & 2 \\
Fixed retry & 2 of 4 & 23.99 & 0.97 & 0.99 & 0 \\
\bottomrule
\end{tabular}
\end{table*}

\paragraph{Bridge-state readout across materials.}
The red-paint reader used above compares color distributions in a fixed
image crop. We also fit a luminance-based reader to the geometry of the red
native bridge. For each camera and bridge pose, we average unsigned
gradient histograms over four settled calibration images. Histograms
use a $7\times7$ spatial grid with nine orientation bins. We retain
the bins with the largest pose differences and compare cosine similarity
to both templates. The decision uses fixed gradient mass, similarity and
margin thresholds. The policy continues to require six agreeing presented
frames for an action.

\begin{figure*}[!tp]
\centering
\includegraphics[width=.98\textwidth]{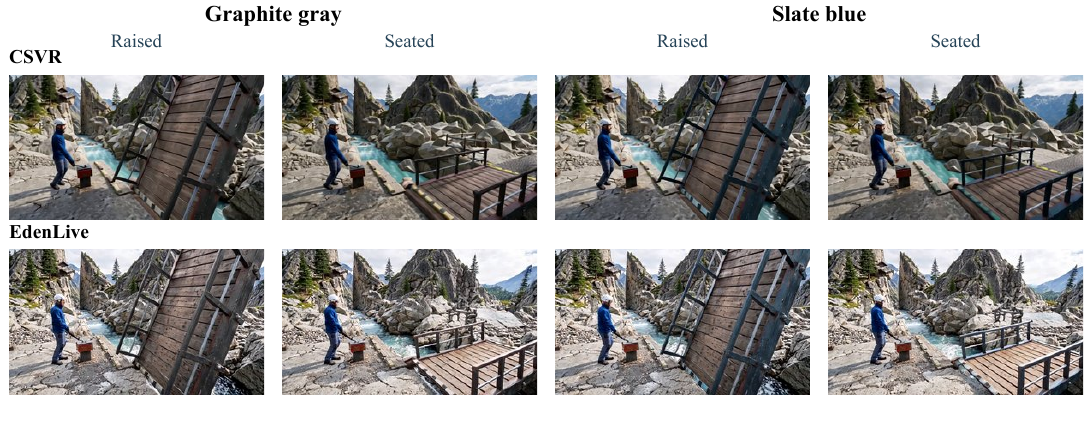}
\caption{Rendered Player B observations at 4.33~s of source time. Both learned renderers show the raised deck when the request is withheld and the seated deck when it is delivered. The two paint finishes share one bridge geometry.}
\label{fig:bridge-shape-transfer175}
\end{figure*}

We re-render the same two branches with graphite gray and slate blue rail
paint (Fig.~\ref{fig:bridge-shape-transfer175}). For each finish, all
242 native state and camera records match the red replays. The native test
uses six settled frames per pose from each camera, for 24 images per finish.
The shape reader classifies all 48 held-out-finish images correctly. The
red-color reader abstains on all 48. Both read all 24 red control images
correctly. The comparison holds the scene, camera and contact dynamics fixed.

\begin{table}[t]
\centering\small
\setlength{\tabcolsep}{3pt}
\caption{Native bridge-state recognition after a paint change. Each finish
contributes 24 frames from the two cameras and two bridge poses.}
\label{tab:bridge-native-finishes175}
\begin{tabular}{@{}lrrr@{}}
\toprule
Rail finish & Shape $\uparrow$ & Color $\uparrow$ & Color abstain $\downarrow$ \\
\midrule
Red & 24 & 24 & 0 \\
Graphite gray & 24 & 0 & 24 \\
Slate blue & 24 & 0 & 24 \\
\bottomrule
\end{tabular}
\end{table}

The same frozen shape reader selects actions in four trials per mode,
crossing two paint finishes with two release-transport branches. Each mode
uses identical camera paths, simulator parameters and scheduled response slots.
Both models use the same material-specific appearance images and prompts.
We recolor the rail regions of the existing initial images using a mask
from the simulator and update the paint description in the prompts.
A second readout evaluates the frozen red-color rule on the same presented
frames up to the first response deadline. It measures first-action agreement
and abstention on the observed prefixes. The fixed-retry control takes the
same first action in all trials.

CSVR completes 4 of 4 loops. EdenLive completes 4 of 4 loops. Before the first response, the two learning methods
receive 1,128 byte-identical pairs among 1,208 guide pairs.
Across all 1,764 matched native states and cameras, the maximum
mean RGB difference in a guide is 0.72 on the 8-bit scale.
Warm browser throughput is 24.01 and 23.96
FPS per view, and median age from capture to presentation is 1.63
and 1.39~s. The audit verifies all 14,112 decoded output frames
and 180 decisive browser crops.

\begin{table}[t]
\centering\small
\setlength{\tabcolsep}{2.8pt}
\caption{Live transfer across two held-out bridge finishes. Counts are
out of four. The color columns rescore the observed prefixes.}
\label{tab:bridge-live-finishes175}
\begin{tabular}{@{}lrrrr@{}}
\toprule
& \multicolumn{2}{c}{Live policy} & \multicolumn{2}{c}{Color readout} \\
\cmidrule(lr){2-3}\cmidrule(l){4-5}
Policy source & First $\uparrow$ & Complete $\uparrow$ & First $\uparrow$ & Abstain $\downarrow$ \\
\midrule
CSVR & 4 & 4 & 0 & 4 \\
EdenLive & 4 & 4 & 0 & 4 \\
Native RGB & 4 & 4 & 0 & 4 \\
Fixed retry & 2 & 2 & 0 & 4 \\
\bottomrule
\end{tabular}
\end{table}

\paragraph{Comparing decision deadlines across live trials.}
We reanalyze the archived sliding-tray, rotating-barrier and hinged-bridge
trials on the same wall clock. The clock starts when the source process
receives the initial request. A correct response requires the action
appropriate to its assigned branch. The evidence time is the latest
acknowledgment among the six frames supporting that correct response.
We measure actual response time and eventual validated completion
separately. Every attempt remains in the denominator, including abstention
and incorrect responses.

On the tray and rotating-barrier tasks, the same two-step CSVR
checkpoint, cached decoder and shared CUDA context serve each view on one
H800. With retrospective 4~s deadlines, CSVR sends
11 correct responses over 12 trials,
while EdenLive sends 12. Completion is
10 and 12 (Table~\ref{tab:decision-deadlines177}). Within
the shared warm frame range from 73 to 389, capture-to-presentation age P50 is
1.54 and 1.30~s.

The hinged-bridge protocol uses separate codec and generator processes
on the same GPU per CSVR view. Its scheduled response arrives about
4.54~s after the initial request. In this protocol the browser has the
six frames used for a correct response within 4~s in
4 of 8 CSVR
trials and 8 EdenLive trials. Both
renderers eventually complete every bridge trial. The evidence and
submission columns separate observed visual support from scheduled delay.

We also repeat the spillway with 24 FPS source capture, two new release
times, and two generation seeds. The fixed profile serves the two views
with one H800 each, while a third H800 draws both guides. The geometry and
reader calibration are fixed before the repeat. CSVR completes
four of four loops and EdenLive completes three.
Native RGB completes 4,
and fixed retry completes 2. The two learned
renderers receive 917 byte-identical guide pairs out of 1,304
before the earliest response in each pair. The maximum frame mean RGB
difference is 0.20 on the 8-bit scale. We verify all 14,112 decoded
packet frames. At the same source rate, the browser presents a median
23.97 and 23.86 FPS per view,
with capture-to-presentation P50 of 1.57 and
1.36~s.

\begin{figure*}[!tp]
\centering
\includegraphics[width=.98\textwidth]{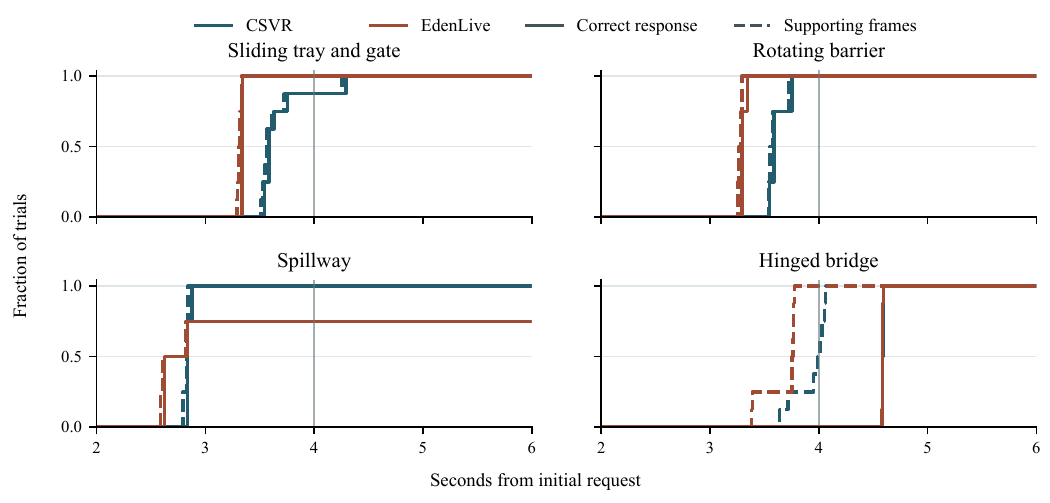}
\par\vspace{.09in}
\includegraphics[width=.98\textwidth]{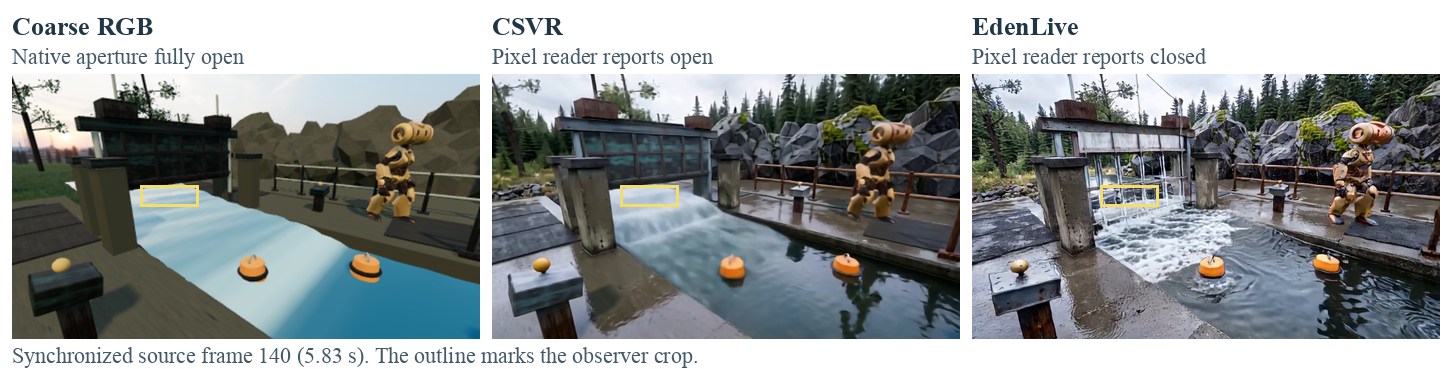}
\caption{Decision timing and a paired spillway observation. The curves
use all attempts per method and mechanism. Solid lines count issued
correct responses. Dashed lines count their supporting frames once
acknowledged. The three images show the same source time during a
delivered spillway request. The outline marks the browser observer crop.}
\label{fig:spillway-deadline177}
\end{figure*}

EdenLive retries after one delivered spillway request. The native aperture
is fully open and both renderers receive identical guides for the six
decisive frames. In the last frame, the median aperture intensity is
202.3 for CSVR and 134.9
for EdenLive. The shared reader labels these crops open and closed,
respectively (Fig.~\ref{fig:spillway-deadline177}). That difference leads
to an acceptance for CSVR and a retry for EdenLive.

\begin{table*}[t]
\centering\small
\caption{Common-clock result by mechanism. Each method has the shown
number of trials. Evidence counts correctly interpreted six-frame sets
received within 4~s after the initial request. Response counts correct
commands issued within that interval. Completion uses the program's
validated endpoint. The hinged bridge uses separate CSVR CUDA
contexts, while the other cohorts use a shared context.}
\label{tab:decision-deadlines177}
\begin{tabular}{@{}lrrrrrrr@{}}
\toprule
& & \multicolumn{2}{c}{Evidence by 4~s $\uparrow$} &
\multicolumn{2}{c}{Response by 4~s $\uparrow$} & \multicolumn{2}{c}{Complete $\uparrow$} \\
\cmidrule(lr){3-4}\cmidrule(lr){5-6}\cmidrule(l){7-8}
Mechanism & Trials & CSVR & EdenLive & CSVR & EdenLive & CSVR & EdenLive \\
\midrule
Sliding tray and gate & 8 & \underline{7} & \textbf{8} & \underline{7} & \textbf{8} & \underline{6} & \textbf{8} \\
Rotating barrier & 4 & \textbf{4} & \textbf{4} & \textbf{4} & \textbf{4} & \textbf{4} & \textbf{4} \\
Spillway & 4 & \textbf{4} & \underline{3} & \textbf{4} & \underline{3} & \textbf{4} & \underline{3} \\
Hinged bridge & 8 & \underline{4} & \textbf{8} & \textbf{0} & \textbf{0} & \textbf{8} & \textbf{8} \\
\bottomrule
\end{tabular}
\end{table*}

\section{Checkpoint attribution for streaming measurements}
\label{sec:live-checkpoint-lineage178}
We retain a causal-adapted checkpoint and a checkpoint continued with
teacher-velocity regression. Table~\ref{tab:live-checkpoint-lineage178}
identifies the adapter loaded by each reported runtime. The six repeated
throughput runs use the three-step continued checkpoint with pre-encoded
guides. In the live release-and-brake assay, that checkpoint runs with a
budget of two or three denoising steps. The two-view bridge, tray, barrier
and spillway studies use the two-step causal-adapted checkpoint. The
multiplayer observations in Fig.~\ref{fig:system} use that checkpoint.
Each row follows the actual model-load record for the served stream.

\par\smallskip\noindent
\begin{minipage}{\columnwidth}
\centering\small
\setlength{\tabcolsep}{3pt}
\captionof{table}{Attribution of runtime and feedback measurements. The stream count
is for CSVR and counts each concurrently rendered player view.}
\label{tab:live-checkpoint-lineage178}
\begin{tabular}{@{}llrr@{}}
\toprule
Measurement & Checkpoint & Steps & Streams \\
\midrule
Warm throughput & Velocity continuation & 3 & 6 \\
Release and braking & Velocity continuation & 2 & 8 \\
Release and braking & Velocity continuation & 3 & 8 \\
Hinged bridge & Causal adaptation & 2 & 16 \\
Sliding tray and gate & Causal adaptation & 2 & 16 \\
Rotating barrier & Causal adaptation & 2 & 8 \\
Spillway & Causal adaptation & 2 & 8 \\
\bottomrule
\end{tabular}
\end{minipage}\par

\section{Bridge readout under geometry and viewpoint shifts}
\label{sec:geometry-camera180}
The material transfer keeps object geometry and cameras fixed. We also
test the same luminance-gradient reader on two new physical deck widths,
rail layouts and initial hinge angles. We cross each geometry with two
camera placements that vary eye height, lateral position and field of
view. The nominal deck and camera form the reference. In each delivered
and withheld branch we sample both views at six predetermined frames
before the first follow-up. The original crops, templates and thresholds
are held fixed. The source raster is evaluated directly in this probe.

Prescribed follow-up actions yield supported crossings in all ten
native trials. The reader correctly identifies
78 of 96 held-out
observations and abstains on 18, all with the
bridge raised. There are 0 wrong decisions.
Camera changes leave the native contact trace identical within each
geometry. These results separate physical execution from the
viewpoint sensitivity of the visual reader.

\par\smallskip\noindent
\begin{minipage}{\columnwidth}
\centering\small
\setlength{\tabcolsep}{2.5pt}
\captionof{table}{Frozen-reader probe on native RGB. Each row contains 24
observations, paired across release delivery and both views.}
\label{tab:geometry-camera180}
\begin{tabular}{@{}lrrrrr@{}}
\toprule
Deck, viewpoint & Width & FoV & Right $\uparrow$ & Abstain $\downarrow$ & Wrong $\downarrow$ \\
 & (m) & (deg) & & & \\
\midrule
Nominal & 1.62 & 57 & 24 & 0 & 0 \\
Narrow, lower & 1.30 & 64 & 18 & 6 & 0 \\
Narrow, higher & 1.30 & 51 & 24 & 0 & 0 \\
Wide, lower & 1.98 & 64 & 24 & 0 & 0 \\
Wide, higher & 1.98 & 51 & 12 & 12 & 0 \\
\bottomrule
\end{tabular}
\end{minipage}\par

\subsection{Reading state relative to preceding observations}
\label{sec:observation-relative181}
The fixed templates in Table~\ref{tab:geometry-camera180} depend on the
calibration view. We also read state relative to a short record of the
player's preceding observations. The bridge starts raised, and the players
hold their viewing pose while checking the release. Let $g_t$ be the
orientation histogram of gradients in the current RGB crop at frame $t$.
Let $\bar g$ be the component-wise median across seven acknowledged
frames from before the first request. The distance
$d_t=1-g_t^\top\bar g/(\lVert g_t\rVert_2\lVert\bar g\rVert_2)$ measures
the change in the viewed geometry. We classify raised below
0.052, seated above
0.144, and abstain between them. Both cutoffs
are set from red-bridge recordings covering two seeds. The reader receives
RGB and source indices. Release delivery and simulator state are hidden
from the decision policy.

On archived videos from the two other bridge finishes, the reader
recognizes all 48 observations for each of CSVR, EdenLive, and
native RGB. We then evaluate the two readers on the same 96 native
observations across the four held-out deck and camera combinations.
The relative reader identifies all 96 states. The fixed reader identifies
78 and abstains on 18.

\paragraph{Live native feedback at the held-out viewpoints.}
We serve both native views while the shared simulator advances at
24 FPS. The players use the same relative reader with six acknowledged
frames supporting each command. A fixed controller retries at 96 ticks
and advances after confirmation. Both controllers finish the walk in all
eight trials. Four fixed-controller trials retry a release that was
already delivered. The relative reader chooses the correct first command
within four seconds in all eight trials. Its median response time is
3.04~s, with 23.93 FPS
presented per view. Capture-to-presentation is
0.97~s at the median and
0.99~s at P95.
Across both controllers, all 15,648 served frames are decoded and
verified. Before the earliest response in each pair, native states are
identical and 3,294 of 3,518 guide pairs are byte-identical.
The maximum frame-mean RGB difference is 0.57 on the 8-bit scale.
These trials isolate the observation policy with the native transport.

\par\smallskip\noindent
\begin{minipage}{\columnwidth}
\centering\small
\setlength{\tabcolsep}{3pt}
\captionof{table}{Native two-view feedback at four held-out deck and
camera combinations. Each policy has eight attempts. A complete loop
requires the correct first response and supported crossing.}
\label{tab:observation-relative181}
\begin{tabular}{@{}lrrr@{}}
\toprule
Policy & Correct $\uparrow$ & By 4~s $\uparrow$ & Complete $\uparrow$ \\
\midrule
Relative reader & \textbf{8} & \textbf{8} & \textbf{8} \\
Fixed retry & \underline{4} & \underline{3} & \underline{4} \\
\bottomrule
\end{tabular}
\end{minipage}\par

\subsection{Two live neural views under shared rasterization}
\label{sec:two-view-camera-181}
The two deck widths, two camera elevations, and two delivery outcomes
give eight matched conditions for each learned renderer. Each player
uses one H800. Both guides are rasterized on Player A's card and offered
at 24 FPS. The same reference-relative readout controls both methods.
The native trajectories match through the earliest response. Of 4,750
guide pairs within these prefixes, 4,525 are byte-identical, with
a maximum frame-mean RGB difference of 0.59 on the 8-bit scale.
We verify all 15,648 decoded frames and 126 observation crops used by the
actual actions.

Both renderers give the correct first response within four seconds in
six trials and abstain in the two delivered trials at the lower camera.
CSVR completes four supported crossings at the higher cameras.
EdenLive completes none with the same reader. The released deck is seated
in the original simulator for both methods. In the higher-view retry
example, EdenLive shows the seated deck and Player A's measured distance
stays within the reader's uncertainty band.

\par\smallskip\noindent
\begin{minipage}{\columnwidth}
\centering\small
\setlength{\tabcolsep}{3pt}
\captionof{table}{Learned two-view control across geometry and camera
shifts. Each renderer has eight attempts. Age is median capture to
browser presentation in seconds. Bold and underline distinguish ranks.}
\label{tab:learned-camera-181}
\begin{tabular}{@{}lrrrr@{}}
\toprule
Renderer & By 4~s $\uparrow$ & Complete $\uparrow$ & FPS $\uparrow$ & Age $\downarrow$ \\
\midrule
CSVR & \textbf{6} & \textbf{4} & \textbf{23.95} & \underline{1.84} \\
EdenLive & \textbf{6} & \underline{0} & \underline{23.94} & \textbf{1.41} \\
\bottomrule
\end{tabular}
\end{minipage}\par

\paragraph{Recalibration on identical presented frames.}
The wide-deck runs motivate dividing the calibrated distance gap in
log space. Let $r$ be the largest raised score and $s$ the smallest
seated score in the original red-bridge calibration. We place the new
cutoffs at $r(s/r)^{1/3}$ and $r(s/r)^{2/3}$, giving
0.019 and 0.061. This policy is
fixed before the narrow-deck runs. For each run, we read its browser
distances through the earlier of the original reply and four seconds.
Six agreeing frames count as one observation-level decision. On the
wide-deck development and narrow-deck holdout sets, each renderer has
correct evidence for all four first replies under the new cutoffs.
The original cutoffs yield three in each set. The new cutoffs also
find support for a seated deck in Player A's recorded observations
for four of four CSVR runs and two of four EdenLive runs in the
holdout. These replays count available evidence along the original
action trajectories. Table~\ref{tab:learned-camera-181} reports the
executed feedback loops with the original cutoffs.

\paragraph{Paired guide replay.}
We feed both renderers the same recorded native guides, one view at a time.
All 32 streams use 24 FPS input and the same two appearance anchors for each
camera configuration. We decode 15,648 frames and sample six registered
post-request frames per stream, before the first follow-up. Both learned
renderers reach 96 of 96 under either log-spacing rule. The global rule
changes the calibration of the original distance. The local rule averages
the largest quartile of energy-normalized changes across the orientation
histogram cells. The comparison holds the guide trajectory fixed.

\par\smallskip\noindent
\begin{minipage}{\columnwidth}
\centering\small
\captionof{table}{Bridge state in paired guide replay. Each renderer
has 96 classified observations from 16 streams.}
\label{tab:decoded-readout-182}
\begin{tabular}{@{}lrr@{}}
\toprule
Reader & CSVR $\uparrow$ & EdenLive $\uparrow$ \\
\midrule
Fixed templates & 78 & 66 \\
Relative (original) & \underline{90} & \underline{78} \\
Relative (log margins) & \textbf{96} & \textbf{96} \\
Local (log margins) & \textbf{96} & \textbf{96} \\
\bottomrule
\end{tabular}
\end{minipage}\par

\paragraph{Prospective checkpoint and priority control.}
We rerun all eight geometry, camera and delivery conditions with the
global log-spaced reader, new seeds and a four-tick shift in launch
time. We use the two-step causal renderer with priority weights, the
same renderer with uniform weights, the velocity-continued checkpoint
with priority weights, and EdenLive. The profiles share hardware,
incoming resolution, camera, observations before the request, and
decision deadlines. Each view has one H800, with shared rasterization
on Player A's device. We verify 31,296 decoded frames and register
26 missing presentation callbacks in the entire run set. The
earliest-response prefixes agree in their native states. Across the
matched profile pairs, 22,161 of 22,964 guide pairs are
byte-identical, with maximum frame-mean RGB difference 0.67
on the 8-bit scale.

\par\smallskip\noindent
\begin{minipage}{\columnwidth}
\centering\small
\setlength{\tabcolsep}{2.6pt}
\captionof{table}{New live trials with the recalibrated reader.
Each row has eight trials. Frame age is capture to presentation in
seconds. P50 and P95 are summarized across views.}
\label{tab:prospective-bridge-182}
\begin{tabular}{@{}lrrrrr@{}}
\toprule
Profile & By 4~s $\uparrow$ & Complete $\uparrow$ & FPS $\uparrow$ & P50 $\downarrow$ & P95 $\downarrow$ \\
\midrule
Causal, priority & \underline{7} & \underline{7} & \textbf{23.98} & 1.83 & 1.84 \\
Causal, uniform & \textbf{8} & \textbf{8} & \textbf{23.98} & \underline{1.81} & \underline{1.82} \\
Continued, priority & \textbf{8} & \textbf{8} & 23.93 & 1.86 & 1.88 \\
EdenLive & \textbf{8} & 6 & \underline{23.96} & \textbf{1.43} & \textbf{1.46} \\
\bottomrule
\end{tabular}
\end{minipage}\par

\paragraph{Decision-stage audit.}
The causal-priority profile misses one first reply when six supporting frames arrive at 4.20~s and its reply window closes at 3.99~s. In the two EdenLive trials at the lower narrow-deck viewpoint, the deck makes native contact and B confirms. The highest six-frame minimum distance in A's decision window is below the seated cutoff, so A stays at the near approach.
The matched causal-priority comparison has
3 discordant cases (two-sided exact
$p=1.00$). The table gives the outcomes of the two isolated changes to our reference profile.

\begin{table}[t]
\centering\small\setlength{\tabcolsep}{3pt}
\begin{tabular}{lrrr}
\toprule
Reference weights & First raise $\uparrow$ & Transitions $\uparrow$ & Cycles $\uparrow$\\
\midrule
Unit & \underline{0} & \underline{0} & \underline{0}\\
Scheduled (ours) & \textbf{3} & \textbf{8} & \textbf{2}\\
\bottomrule
\end{tabular}
\caption{Online freight-bay ablation at three steps, three new seeds per schedule. A full cycle contains three confirmed transitions. The first command is matched. The later commands depend on observed video.}
\label{tab:feedback90}
\end{table}

\section{Matched live feedback across new mechanisms}
\label{sec:heldout-live189}
The simulator exposes a driven sliding guard, a driven hinge, or a
rigid cylinder released under gravity above a catch tray. Each has
a front and an oblique view. One
hidden actuator response per view is delivered and one is withheld.
The reader estimates the centroid of the painted part from each
displayed frame relative to its opening footprint. We freeze common
thresholds from a separate practice mechanism. The test reader sees
only video and presented frame indices. It commits after six
successive acknowledged frames agree. The next input reaches the
simulator within 4 s of first dispatch. A trial completes when the
input is correct and the native sample shuttle advances 0.90 m.

All learned arms use the same 24 FPS capture, images, static prompt,
seed, and browser transport per case. Each has one H800. Native RGB uses
the shared transport and CPU encoding. Timer policies send
their fixed command after 48 source frames. The two-step CSVR
profiles compare shared causal weights with scheduled or uniform
reference copies, and the continued weights with scheduled copies.
After preflight the drop source was corrected to release by switching
a fixed body to a dynamic body. All four original native traces are
retained. The correction was registered before any learned result for
that mechanism and preserved the rest of the protocol.

\begin{table*}[!t]
\centering\small
\caption{Mechanism completions, failure modes and browser timing across
12 trials per row. Each mechanism contributes four trials. Wrong counts
the incorrect first follow-up. Native incomplete counts a correct
response followed by an incomplete simulated endpoint.}
\label{tab:heldout-details189}
\begin{tabular}{@{}lrrrrrrr@{}}
\toprule
Profile & Slide $\uparrow$ & Hinge $\uparrow$ & Drop $\uparrow$ & Wrong $\downarrow$ &
Abstain $\downarrow$ & Native incomplete $\downarrow$ & P95 age (s) $\downarrow$ \\
\midrule
CSVR, scheduled & 4 & 4 & 4 & 0 & 0 & 0 & 1.70 \\
CSVR, uniform & 4 & 2 & 2 & 2 & 2 & 0 & 1.52 \\
CSVR, continued & 2 & 2 & 1 & 0 & 7 & 0 & 1.55 \\
EdenLive & 4 & 4 & 4 & 0 & 0 & 0 & 1.31 \\
Native rgb & 4 & 4 & 4 & 0 & 0 & 0 & 0.90 \\
Fixed continue & 2 & 2 & 2 & 6 & 0 & 0 & 0.91 \\
Fixed retry & 2 & 2 & 2 & 6 & 0 & 0 & 0.91 \\
\bottomrule
\end{tabular}
\end{table*}

We validate all 84 decoded streams and compare 252 same-branch JPEG
prefixes through the earliest decision-dependent input. Release and
hold also match exactly through the initial command. We report
medians over trial-level playback FPS and age, with samples starting
at source frame 73. We recover the selected decisions from captured
browser pixels, with every witness acknowledged before dispatch.

\section{Does early guide weighting transfer?}
\label{sec:equal-order190}
We compare $(4,1)$ and $(1,4)$ on the same two-step causal checkpoint.
The two schedules use identical numbers of reference copies and
transformer calls. Their normalized attention weights can differ.
In the fixed test we use a fresh seed per view. For displaced returns,
we use a fresh seed for each path and request time, with the same seed
for both outcomes. Schedules run successively on the same H800 within
each trial. Their order reverses between outcomes. The guide images and
native states match through the earlier follow-up.

\begin{table*}[!t]\centering\small
\setlength{\tabcolsep}{3.0pt}\begin{tabular*}{\linewidth}{@{\extracolsep{\fill}}llrrrrrrrr@{}}
\toprule
Test & Multipliers & Applied $\uparrow$ & Withheld $\uparrow$ & Total $\uparrow$ & Both $\uparrow$ & Wrong $\downarrow$ & Abstain $\downarrow$ & FPS $\uparrow$ & Age (s) $\downarrow$\\
\midrule
Fixed & $(4,1)$ & \win{6} & \win{6} & \win{12} & \win{6} & \win{0} & \win{0} & \underline{24.02} & \underline{1.62}\\
 & $(1,4)$ & \underline{4} & \underline{3} & \underline{7} & \underline{2} & \underline{1} & \underline{4} & \win{24.03} & \win{1.58}\\
\midrule
Displaced & $(4,1)$ & \underline{7} & \win{6} & \win{13} & \win{5} & \win{0} & \win{3} & \win{23.54} & \win{1.85}\\
 & $(1,4)$ & \win{8} & \underline{5} & \win{13} & \win{5} & \win{0} & \win{3} & \underline{20.64} & \underline{1.86}\\
\bottomrule
\end{tabular*}
\caption{Reference order at a fixed number of copies. The fixed test contains six configurations and the displaced test eight. Each configuration has two outcomes. \emph{Both} counts configurations with two successes. FPS is the median browser presentation rate. Age is the median of per-run median publication-to-display delays. Ranks are within each test.}
\label{tab:order}\label{tab:equal-order190}
\end{table*}

The fixed test has five discordant trials, all favoring early weighting.
The displaced test has three in each direction. Both schedules complete
five of eight configurations on both branches. The tests also differ in
mechanisms and readout. They do not isolate camera motion as the reason
for this difference. The new test uses the original displaced-return
scenes with fresh random seeds.

Each decision uses six consecutive frames acknowledged by the browser.
\paragraph{Timing and verification.}
We decoded all 11,040 frames from the 32 new streams, verified the
camera and contact records, and checked the six decision frames against
recorded pixel values. Two calibrations froze before the last opening
frame was acknowledged. Using all opening frames preserved the decision
labels in both cases. Although the target was 24 FPS, median source
rates were 24.00 and 21.54 FPS for early and late schedules. Median
browser rates were 23.54 and 20.64 FPS. These trials test completion
under the observed load. Timing comparisons use the dedicated paced
runs in Sec.~\ref{sec:pacing138}.

\paragraph{Separating cue quality from delivery.}
In a secondary analysis we compare the two schedules over the same
source frames. We stop at the last full chunk for which neither
schedule has seen a guide affected by a follow-up. This gives a
common end frame of 184, 200 or 216. The first eligible frame is
166. We rerun the same six-frame rule on the presented observations
within this interval and ignore the wall-clock deadline only for
this diagnostic. Early emphasis yields a correct cue in 16 of 16
trials and late emphasis in 13. For the three early-weighted
abstentions, the sixth supporting frame arrived 5.65, 6.28 and
7.66~s after the return. All three remain failures under the
four-second endpoint. For the three late-weighted abstentions,
no six-frame cue appears in the matched interval.

\section{Live control from slot occupancy}
\label{sec:occlusion192}
We test whether image-based decisions extend to geometric cues.
In one workcell, a shutter slides out of an observation slot and exposes
a recess. In the other, a released ball falls onto a shelf and fills a
previously empty slot. Rapier integrates the ball and records its first
contact with the shelf. Each applied or withheld input is paired across
two evaluation cameras. A controller can advance a carrier or retry the
release. Success requires the correct command within four seconds and
at least 0.90\,m of subsequent native carrier travel.

\paragraph{Luminance reader.}
The two workcells share one descriptor measured on acknowledged
$160\times90$ browser images. For frame $t$, let $L_t^s$ be the
mean 8-bit luminance in the slot and $L_t^f$ the average of the two flanks.
We use $c_t=(L_t^s-L_t^f)/(L_t^f+48)$ and subtract its median over
frames 40 to 50. Revealing the recess decreases contrast, and the ball
increases it. We multiply the change by $-1$ and $1$ respectively.
We classify the input as withheld when the absolute change is at most
0.055. A signed change of at least
0.2736 for the shutter or
0.2482 for the catch indicates applied.
Intermediate values abstain. Six consecutive acknowledged frames,
starting at least 27 frames after the first command, support a decision.
The thresholds are frozen using a separate development view and shared
by the native and generative arms. The first catch preflight kept the
ball suspended. We fixed its fixed-to-dynamic release and verified the
same opening raster before freezing both learned comparisons.

\paragraph{Geometry-matched evaluation.}
The two CSVR arms use the same causal checkpoint, two steps,
$(4,1)$ reference weights and decoder. Between white and coarse RGB,
we change material color, texture and reflectance and retain all
meshes, illumination, camera parameters and solver settings.
EdenLive receives the same coarse RGB and all learned runs receive
the same opening image and text. In each block the three learned runs
use one H800 in succession. We check 80
matching solver and camera prefixes up to the earlier follow-up.
Streams with the same guide share identical source JPEGs over each
matched prefix. We decode all 9,960 delivered frames.
Within CSVR, 1 matched cases
complete only with RGB and 2 only with white.
All 8 native RGB trials and
8 native white trials complete.
The proxy comparison uses fixed learned weights and tests inference-time
robustness to a guide change. We use a fixed region and a known camera
throughout each trial.

\paragraph{Cue and delivery diagnostics.}
We replay the acknowledged frames in source order with the original
reader. All arms share a settled window that ends before any chunks
condition on a dependent command. With delivery times removed, the
reader identifies the correct cue in 8 CSVR RGB,
8 CSVR white and 8 EdenLive RGB trials.
Among learned runs, 8 such cues finish their required six-frame
sequence after the original deadline. The CSVR media stage,
which includes RGB conversion, host transfer, compression and
fragmentation, takes over one second on the opening block of 4 runs.
The replay sends no follow-up commands.

\begin{table*}[!tp]
\centering\small
\setlength{\tabcolsep}{7pt}
\begin{tabular}{lrrrrrr}
\toprule
Browser source & 3 s deadline $\uparrow$ & 4 s deadline $\uparrow$ &
Wrong $\downarrow$ & Abstain $\downarrow$ & FPS $\uparrow$ & Age (s) $\downarrow$ \\
\midrule
Native coarse RGB & 8 & 8 & 0 & 0 & 23.98 & 0.88 \\
Native white mesh & 8 & 8 & 0 & 0 & 24.03 & 0.86 \\
CSVR, coarse RGB & \underline{3} & 4 & \textbf{0} & 4 & 21.24 & 2.54 \\
CSVR, white mesh & 1 & \underline{5} & \textbf{0} & \underline{3} & \textbf{24.00} & \underline{1.77} \\
EdenLive, coarse RGB & \textbf{7} & \textbf{7} & \textbf{0} & \textbf{1} & \underline{23.94} & \textbf{1.30} \\
\bottomrule
\end{tabular}
\caption{Geometry-derived decisions in eight trials per arm. Each
deadline applies to the dispatch of a correct command, followed by
successful carrier travel. Four seconds is the prospective cutoff.
FPS and publication-to-callback age are medians across runs.
Bold and underline rank the learned arms.}
\label{tab:occlusion192}
\end{table*}

\begin{figure*}[!tp]
\centering
\includegraphics[width=\textwidth]{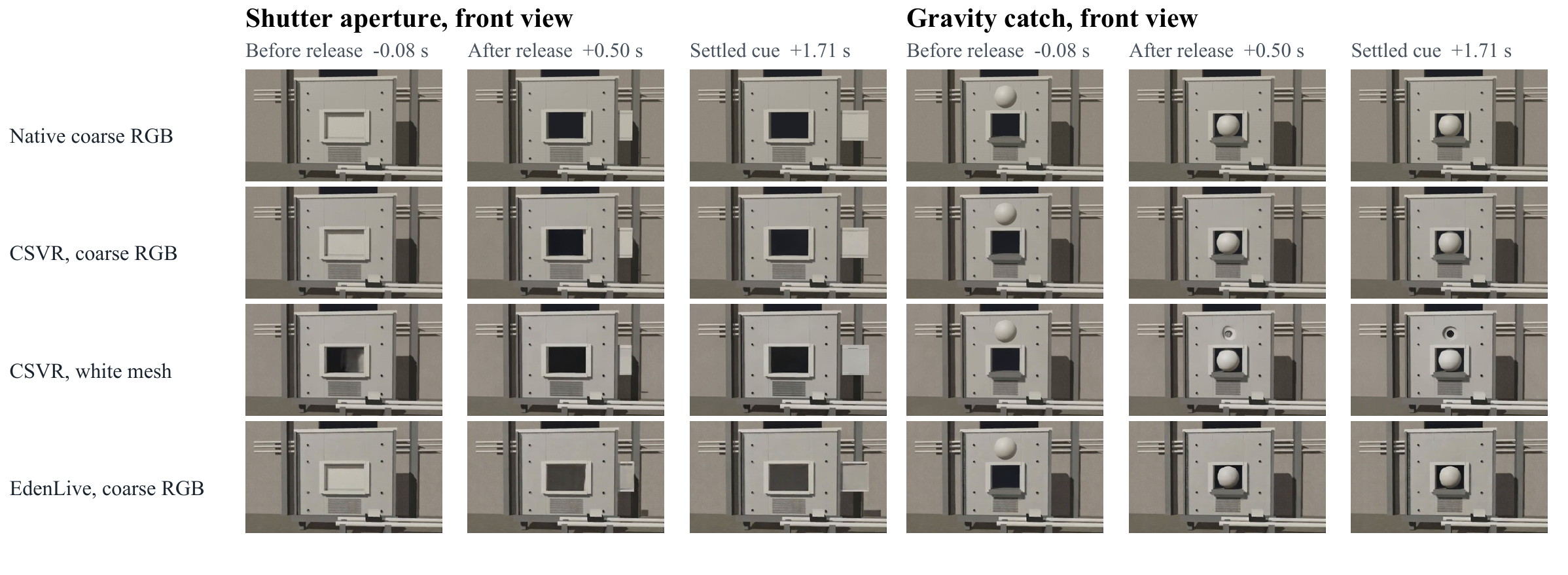}
\caption{Matched browser-video frames from two applied inputs. Times
are relative to the source frame of the first command.
The samples precede the earliest follow-up for each illustrated input.
The same physical state and camera produce every input at a given
instant. The shutter exposes a rectangular recess and the ball
comes to rest on the catch shelf.}
\label{fig:occlusion192}
\end{figure*}

\paragraph{Media warm-up pilot.}
We repeat four of the RGB workcell inputs in matched pairs with
the same renderer, seed and hardware. Both arms log pixel conversion,
host wait and copy, H.264 encoding, and fragmentation. The preheated
arm encodes deterministic 9- and 16-frame ramps before readiness.
The preheat takes a median 92.7 ms. The first media stage
takes 71.8 ms with the standard path and 67.1 ms with
preheating. We observe 0 media stages above one second in this
eight-run pilot. Across chunks conditioned before the first dependent
command, 495 of 532 decoded frames match exactly.

\begin{table*}[!tp]
\centering\small
\begin{tabular}{lrrrrr}
\toprule
Media path & Closed $\uparrow$ & FPS $\uparrow$ & P50 age (s) $\downarrow$ &
P95 age (s) $\downarrow$ & First media stage (ms) $\downarrow$ \\
\midrule
Standard & \textbf{4} & \underline{24.00} & \textbf{1.541} & \textbf{1.555} & \underline{71.8} \\
Preheated & \textbf{4} & \textbf{24.02} & \underline{1.575} & \underline{1.589} & \textbf{67.1} \\
\bottomrule
\end{tabular}
\caption{Media warm-up on four matched inputs. Latency and FPS
entries are medians of trial-level measurements. The age clock
runs from source publication to browser acknowledgment.
Bold and underline rank the values within a column.}
\label{tab:media-warmup193}
\end{table*}

\section{Denoising budget and cue readout}
\label{sec:step194}
\paragraph{Paired live inference.}
We cross the causal adaptation and teacher-velocity continuation
checkpoints with one to four denoising steps. Both checkpoints share the
LTX-2.5 architecture and the same cached causal runtime. We use the
runtime's default schedule for each step budget and one copy of the arriving
reference at each step. We hold the RGB guide, initial appearance,
prompt, simulator, seed and H800 fixed within each matched case.
The two slot-occupancy mechanisms each have two fixed evaluation views,
with a separate seed per view. For each, we either apply or withhold the
first command. Eight configurations produce 64 learned streams, and native
RGB supplies eight control streams. Each stream has 249 decoded frames
at $960\times544$ and a 24 FPS source. All pre-follow-up input image
prefixes match within each case.

\begin{figure*}[!tp]
\centering
\includegraphics[width=\textwidth]{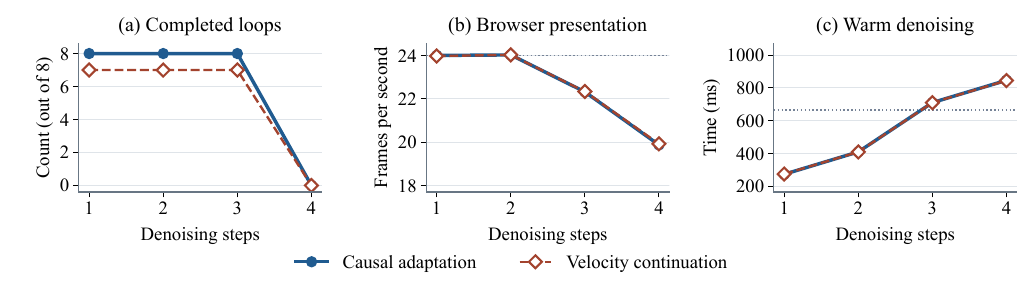}
\caption{Sampling budget and live feedback with two LTX-2.5 checkpoints.
Completion is the number of correct, timely responses followed by native
carrier travel. The dotted lines mark the 24 FPS source rate and the 667 ms
arrival interval for a 16-frame chunk. Each point summarizes eight trials.}
\label{fig:steps194}
\end{figure*}

\paragraph{Throughput and action timing.}
At one, two, three and four steps, the causal checkpoint completes
8, 8, 8 and 0 of eight cases. The velocity continuation
checkpoint completes 7, 7, 7 and 0.
At one and two steps, the causal checkpoint presents 24.01 and
24.03 FPS, with publication-to-browser median frame ages of
1.37 and 1.50 seconds.
Across the 8 causal pairs completed at both one and two steps, one step dispatches the follow-up a median 0.12 seconds earlier.
The matched source window ends before the first follow-up of any arm.
At four steps the six-frame cue is correct in 7 causal and
7 continuation streams. Allowing each stream its own
pre-follow-up window, 7 and 7 correct cues arrive
after four seconds, respectively. The 16-frame arrival interval is 667 ms.
At four steps, median warm denoising takes 846 and
845 ms per chunk, and the browser falls below
20 FPS for both checkpoints. Figure~\ref{fig:steps194} and
Table~\ref{tab:steps194} report these clocks alongside actual task completion
in the two fixed-camera mechanisms.

\begin{table*}[!tp]
\centering\small\setlength{\tabcolsep}{6pt}
\begin{tabular}{lrrrrrrr}
\toprule
Checkpoint & Steps & Correct cue $\uparrow$ & Completed $\uparrow$ & Browser FPS $\uparrow$ &
Denoise (ms) $\downarrow$ & P50 age (s) $\downarrow$ & P95 age (s) $\downarrow$ \\
\midrule
Causal adaptation & 1 & \textbf{8} & \textbf{8} & \underline{24.01} & \textbf{274} & \textbf{1.37} & \textbf{1.39} \\
Causal adaptation & 2 & \textbf{8} & \textbf{8} & \textbf{24.03} & 410 & 1.50 & 1.51 \\
Causal adaptation & 3 & \textbf{8} & \textbf{8} & 22.32 & 710 & 2.36 & 2.54 \\
Causal adaptation & 4 & \underline{7} & 0 & 19.88 & 846 & 3.76 & 4.21 \\
Velocity continuation & 1 & 6 & \underline{7} & 23.98 & \underline{275} & \underline{1.38} & \textbf{1.39} \\
Velocity continuation & 2 & \underline{7} & \underline{7} & \textbf{24.03} & 410 & 1.48 & \underline{1.50} \\
Velocity continuation & 3 & \underline{7} & \underline{7} & 22.34 & 710 & 2.19 & 2.49 \\
Velocity continuation & 4 & \underline{7} & 0 & 19.93 & 845 & 3.80 & 4.23 \\
\midrule
Native RGB & -- & 8 & 8 & 24.00 & -- & 0.88 & 0.89 \\
\bottomrule
\end{tabular}
\caption{Live denoising-budget ablation. All rows have eight matched cases.
Correct cue reports six acknowledged frames identifying the state in a shared
source-index window. Completed requires a correct command within four host
seconds and subsequent native shuttle travel. FPS and publication-to-browser
age exclude the first 73 frames. Denoising times and ages are medians of
trial-level statistics. Bold and underline rank the learned configurations.}
\label{tab:steps194}
\end{table*}

\paragraph{Whole-frame grayscale readout.}
We test sensitivity to the task-specific color and slot regions on
the archived browser streams of Secs.~\ref{sec:heldout-live189} and
\ref{sec:occlusion192}. A single reader converts each frame to grayscale,
normalizes by its 10th and 90th luminance percentiles, and registers it
to a median opening template using global translation. The template uses
source frames 40 through 50. We compute the local mean absolute residual in
$7\times7$ patches and take its 99.5th percentile across the registered frame,
omitting a five-pixel registration margin. A displacement above three
pixels, phase correlation below 0.15, or an intermediate residual counts
as uncertain. One pair of thresholds (0.189
and 0.489) is fixed using 12 separate native
development clips. Six consecutive, settled, acknowledged frames must
agree to classify the first outcome. Both readers use the same source-index
window and omit entire generated chunks conditioned on any later action.

The whole-frame reader recovers 9 of 12 continuation
workcell outcomes versus 5 with the original color descriptor.
The state-aware priority arm and EdenLive each retain all 12 correct workcell
outcomes. The uniform causal arm yields 3
wrong classifications and one abstention. On both slot mechanisms the whole-frame
and original readers agree on all 40 outcomes. The additional reader only
uses the archived observations (Table~\ref{tab:whole195}). Scene activity and
camera motion can confound this residual statistic outside these fixed-camera
experiments.

\begin{table*}[!tp]
\centering\small\setlength{\tabcolsep}{5pt}
\begin{tabular}{lrrrrr}
\toprule
Browser source & Trials & Original correct $\uparrow$ & Whole correct $\uparrow$ &
Whole wrong $\downarrow$ & Whole within 4 s $\uparrow$ \\
\midrule
\multicolumn{6}{@{}l}{\emph{Workcell translations}} \\
Native RGB & 12 & \textbf{12} & \textbf{12} & 0 & 12 \\
CSVR causal, priority & 12 & \textbf{12} & \textbf{12} & 0 & 12 \\
CSVR causal, uniform & 12 & \textbf{8} & \textbf{8} & 3 & 8 \\
CSVR continued, priority & 12 & \underline{5} & \textbf{9} & 0 & 9 \\
EdenLive RGB & 12 & \textbf{12} & \textbf{12} & 0 & 12 \\
\midrule
\multicolumn{6}{@{}l}{\emph{Slot occupancy}} \\
Native RGB & 8 & \textbf{8} & \textbf{8} & 0 & 8 \\
Native white & 8 & \textbf{8} & \textbf{8} & 0 & 8 \\
CSVR RGB & 8 & \textbf{8} & \textbf{8} & 0 & 4 \\
CSVR white & 8 & \textbf{8} & \textbf{8} & 0 & 5 \\
EdenLive RGB & 8 & \textbf{8} & \textbf{8} & 0 & 7 \\
\bottomrule
\end{tabular}
\caption{Retrospective readout on 100 archived streams. Both readers
use the same acknowledged frames through a shared pre-follow-up cutoff.
The last column counts correct six-frame evidence before the original
deadline. The readers send no commands during replay. Bold and underline
compare the two correct-count columns within each row.}
\label{tab:whole195}
\end{table*}

\section{Live control with a moving observer}
\label{sec:moving196}
\paragraph{Hidden interventions during a camera turn.}
We keep both slot-occupancy mechanisms and replace their static views with
moving observation paths. The camera turns into the aisle, translates by up
to 0.43\,m laterally, and returns to its original pose at source frame 142.
We apply or withhold an initial command at one of two source times.
On every applied run the native state reaches the relevant clearance
or contact while the target region is outside the observing frustum.
The observer receives browser video. Its first eligible decision frames
start at the return pose, using the previously calibrated regions and
six consecutive acknowledgments. The controller has four host seconds
from publication of the returned-pose frame to dispatch the appropriate
command. Correct dispatch must lead to 0.90\,m of authorized shuttle travel.

\paragraph{Matched guide and renderer controls.}
We use two mechanisms, two camera trajectories per mechanism, two request
times with separate seeds, and both delivery outcomes. Each arm receives
16 trials. The two native raster arms supply reference controls. CSVR's
coarse RGB and white mesh share camera, geometry, lighting, checkpoint,
anchor and sampling. The frozen-object RGB arm retains the same camera and
simulator. Its renderer draws the manipulated body at its opening transform.
This intervention leaves native collisions and authorization intact.
EdenLive receives the same current coarse RGB as CSVR. Before the
earliest dependent response, native state and camera prefixes match within
each case. The applied and withheld frozen-object guides match byte for byte
over that prefix in all eight pairs. None of the renderers receives the full
future guide before a trial. Each matched set uses one H800 for neural rendering.

\paragraph{Visual state and timely action.}
The RGB, white mesh and frozen-object CSVR arms finish 15,
16 and 7 cases. EdenLive finishes 12
(Table~\ref{tab:moving196}). Among eight applied requests, current RGB
CSVR finishes 8 and EdenLive finishes 4.
Compared with frozen-object RGB, the current RGB
guide alone completes 8 paired trials, and frozen-object
RGB alone completes 0. We also check the first stable cue
at matched source times, excluding generated chunks that consume any
dependent action. This identifies 15,
14, 7 and
12 correct outcomes for current RGB, white mesh,
frozen-object RGB and EdenLive, respectively. The experiment measures
the effect of supplying the current object state at a known
return pose after a controlled camera motion. We verified all
28,512 browser frames.

Re-scoring the recorded dispatches at two seconds retains 13
CSVR RGB, 11 CSVR white-mesh and 12
EdenLive completions. The live cutoff is 4\,s.

\paragraph{Whole-frame reader transfer.}
We apply the whole-frame grayscale rule of Table~\ref{tab:whole195} to
the same returned-pose windows. Its thresholds remain fixed. It reads
15, 8, 7 and 9 cases correctly for current
RGB, white mesh, frozen-object RGB and EdenLive. The reread issues no
actions. These scores measure the readability of the returned state
without using an object-specific window.

\begin{table*}[!tp]
\centering\small\setlength{\tabcolsep}{5.5pt}
\begin{tabular}{lrrrrrrr}
\toprule
Browser source & Correct cue $\uparrow$ & Completed $\uparrow$ & Applied $\uparrow$ &
Withheld $\uparrow$ & FPS $\uparrow$ & P50 age (s) $\downarrow$ & P95 age (s) $\downarrow$ \\
\midrule
Native RGB & 16 & 16 & 8 & 8 & 24.02 & 0.93 & 0.94 \\
Native white mesh & 16 & 16 & 8 & 8 & 24.02 & 0.89 & 0.91 \\
\midrule
CSVR, current RGB & \textbf{15} & \underline{15} & \textbf{8} & \underline{7} & \underline{24.01} & \underline{1.71} & \underline{1.73} \\
CSVR, current white mesh & \underline{14} & \textbf{16} & \textbf{8} & \textbf{8} & \textbf{24.02} & 1.73 & 1.75 \\
CSVR, frozen object RGB & 7 & 7 & 0 & \underline{7} & \underline{24.01} & 1.72 & 1.74 \\
EdenLive, current RGB & 12 & 12 & \underline{4} & \textbf{8} & 23.98 & \textbf{1.33} & \textbf{1.35} \\
\bottomrule
\end{tabular}
\caption{Closed-loop control after an observation camera looks away.
Each arm has 16 trials, evenly split between applied and withheld releases.
Correct cue uses a common source-index window before dependent commands.
Completed measures actual responses within four host seconds after return,
followed by authorized shuttle travel. Rates and frame ages are medians of warm
trial statistics. Bold and underline rank the learned configurations.}
\label{tab:moving196}
\end{table*}

\section{Live feedback after a displaced return}
\label{sec:offset197}
\paragraph{Viewpoint and mechanism transfer.}
The observer returns to the inspected opening after translating by
0.38 or 0.43\,m from the starting position and changing orientation.
We retain the sliding gravity catch and add a flap with a revolute joint.
Releasing the flap lets gravity rotate it toward a bumper. Rapier contact
and a pose-and-speed check determine when the blockage is clear.
On applied trials these events occur outside the view frustum.
Each mechanism has two camera paths and two off-screen request times.
We use distinct seeds for each path and time, and pair applied and withheld
requests. The replay contains 32 native controls and 64 learned streams.

\paragraph{Causal readout.}
The same frozen slot reader observes the browser stream for every arm.
After the camera settles, six consecutive acknowledged frames establish
the observed state. The four-second action window begins at publication
of the settled return pose. A correct action must move the native shuttle
at least 0.90\,m. We use the opening native RGB image as the common anchor.
CSVR shares its checkpoint and inference schedule across RGB, white-mesh
and frozen-object guides. Frozen-object
RGB displays the initial object transform while preserving the camera and
physics. In each of the eight applied--withheld pairs, these guides are
byte-identical until the earliest dependent action. CSVR and EdenLive
receive the same current RGB before their responses diverge. Each matched
trial set uses one H800 for learned rendering.

\paragraph{Completion and visual cues.}
Current RGB, white mesh, and frozen-object RGB CSVR complete
15, 16, and 7 of 16 trials, respectively.
EdenLive completes 11 (Table~\ref{tab:offset197}).
Current RGB alone completes 8 of its pairs with frozen-object
RGB. Frozen-object RGB alone completes 0.
We separately score the returned frames at matched times, excluding video
chunks whose conditions include a dependent action. Transferring the earlier
translation-only whole-frame reader gives 8, 7, 8,
and 8 correct cases in the four learned arms. That reader registers
at least six frames in 16 native RGB and 16 native
white-mesh trials. It labels 8 of eight held native RGB cases and
8 of eight held native white-mesh cases as open. Viewpoint changes
can trigger this whole-frame rule even in native renders. The primary
controller uses the local slot cue throughout.
We decode all 33,120 frames and verify the camera, contact,
browser, and dispatch records. We repeated 6 interrupted
launches with their original seeds and device assignments. Both mechanisms
use the same workcell layout.

\begin{table*}[!tp]
\centering\small\setlength{\tabcolsep}{5pt}
\begin{tabular}{lrrrrrrr}
\toprule
& \multicolumn{3}{c}{Closed-loop completions $\uparrow$}
& \multicolumn{2}{c}{Correct cues $\uparrow$} & & \\
\cmidrule(lr){2-4}\cmidrule(lr){5-6}
Browser source & All (16) & Catch (8) & Flap (8) & Slot & Whole frame &
FPS $\uparrow$ & Age (s) $\downarrow$ \\
\midrule
Native RGB & 16 & 8 & 8 & 16 & 8 & 23.98 & 0.92 \\
Native white mesh & 16 & 8 & 8 & 16 & 8 & 23.98 & 0.89 \\
\midrule
CSVR, current RGB & \underline{15} & \underline{7} & \textbf{8} & \underline{14} & \textbf{8} & 24.01 & 1.73 \\
CSVR, white mesh & \textbf{16} & \textbf{8} & \textbf{8} & \textbf{16} & \underline{7} & \underline{24.02} & 1.74 \\
CSVR, frozen-object RGB & 7 & 3 & 4 & 6 & \textbf{8} & \textbf{24.03} & \underline{1.70} \\
EdenLive, current RGB & 11 & 6 & \underline{5} & 11 & \textbf{8} & 24.00 & \textbf{1.34} \\
\bottomrule
\end{tabular}
\caption{State readout after a displaced camera return. A completion requires a
correct video-based response in four seconds and at least 0.90\,m of native
shuttle travel. Both cue columns use matched source times before a dependent
action. FPS and frame age use warm browser acknowledgments. Age is measured
from source publication. Bold and underline rank the learned arms.}
\label{tab:offset197}
\end{table*}

\supplementpart{Simulator, training and reproducibility}

\section{Program generation, execution and repair}
The coding model constructs executable scene and transition programs; the
physics runtime then advances their state without a language-model call at
each substep. Interactive demonstrations use agent-assisted authored programs.
The independent predictive experiment uses the frozen Qwen3.6 initial-image
compiler, with executable programs for 71 of 350 WMB inputs and 3 of 40 WMLE inputs. Its
reconstruction and generated-video failures remain in the reported results.
These creation routes are distinguished throughout the main paper.

The metro world retains an actual development repair. Its first program placed
motor guides at $x=\pm0.89$ m, where they intersected the moving lift link and
jammed the barrier. Source execution rejected that version before appearance
editing or neural generation. The coding assistant shifted the guides to
$x=\pm1.02$ m. Re-executing both preserved source versions reproduces the jam
and its clearance: the original gate stays below 0.10 m and never releases the
trolley into the stops; the repaired gate exceeds 1.30 m and produces native
trolley/stop contacts. This is one agent-assisted repair trace, not a held-out
autonomous repair-success estimate. Replaying the original and revised programs confirms both outcomes.

The design thesis does not assume that executable code is automatically a
correct model of the world. Code may contain bugs or inaccurate parameters;
the video renderer may also alter an otherwise correct state. We check program
execution, source dynamics, generated state realization and delivery separately.

\subsection{Compilation preflight on PhysResponse}
\label{sec:physresponse-compiler-184}
We freeze the 100 released initial images and Standard instructions
and evaluate the first scheduled wave of eight distinct scenarios.
The frozen Qwen3.6 compiler receives one initial image and instruction
per case. It returns a MuJoCo world with a camera and controls. We score
serialization, solver execution, target visibility and the physical
event separately at a fixed 121-frame diagnostic horizon.

Seven returns parse and two run to completion. The two running
programs initially frame zero of their articulated or free bodies.
Given the model at time zero, we rotate the static camera toward the
centroid of the jointed bodies, preserving its center and field of view.
A target counts as visible if it covers at least 16 pixels in a
$320\times180$ geometry-ID render. After this rotation, three target
bodies are visible in each of the two scenes. All 242 solver-state
records match exactly across the two camera settings.

Both scenes fail the requested dynamics check. For the tilting books,
the commanded book rotates by at most 1.40$^\circ$ toward the
second book and never touches it. The Standard instruction requests
71.5$^\circ$. In the sliding book case, the support moves by
0.80~m during the requested stationary interval. The generated
force command is zero and relies on an unsupported impulse field.
Table~\ref{tab:physresponse-compiler184} retains all eight attempts
in its denominator. These measurements are native compiler diagnostics.

\par\smallskip\noindent
\begin{minipage}{\columnwidth}
\centering\small
\captionof{table}{First-wave compiler outcomes on eight released
PhysResponse inputs. Visibility follows an independent rendering check
on source programs that run.}
\label{tab:physresponse-compiler184}
\begin{tabular}{@{}lr@{}}
\toprule
Gate & Cases $\uparrow$ \\
\midrule
Structured compiler response & 7 \\
Verified native execution & 2 \\
Target visible after rotation & 2 \\
Requested physical event & 0 \\
\bottomrule
\end{tabular}
\end{minipage}\par

\subsection{Typed program validation}
\label{sec:typed-program-validation185}
We test a typed intermediate program on two additional released
PhysResponse inputs. The code generator specifies object primitives,
supports, camera, masses and controls from the same initial image and
Standard instruction. A deterministic compiler emits the MuJoCo
geometry. Impulses become finite force intervals, and constraints and
passive contacts determine the object motion. We inspect source
trajectories at 24 FPS and retain contact onsets at solver resolution.

For the phone and guides, the generated cylindrical guides have their
axes along the table. Allowing the axis to follow the primitive's
specified extents lets the program execute. A two-second unactuated
settle reduces the largest pre-input shift from
11.79 mm to less than $0.001$ mm.
One revision from solver feedback increases phone travel from
7.31 to
24.86 mm. The phone comes to
rest without the requested side-guide contact.

For the four-object tabletop chain, the source produces book--can,
can--box and box--cup contacts in the specified order. Across integration
rates, the maximum spread in these first-contact times is
3.65 ms. With the same initial states and the input held,
the source produces only support contacts. The terminal trajectory is
more sensitive. We compare the exact same geometry and command at four
solver rates. Several resolutions show post-input energy growth, and the
cup's ground contact changes with integration rate. Accordingly, correct
contact order and terminal event validity are recorded separately.

\par\smallskip\noindent
\begin{minipage}{\columnwidth}
\centering\small
\setlength{\tabcolsep}{2.8pt}
\captionof{table}{Source integration sensitivity for the generated
tabletop scene. Energy is the maximum increase above the first sample
after the impulse. Can travel is maximum horizontal displacement.}
\label{tab:typed-solver185}
\begin{tabular}{@{}lrrr@{}}
\toprule
Solver Hz & Cup reaches floor & Energy (J) $\downarrow$ & Can (m) \\
\midrule
240 & Yes & 1.489 & 13.67 \\
480 & Yes & 0.131 & 2.78 \\
960 & No & 0.000 & 0.28 \\
1,920 & Yes & 2.364 & 6.93 \\
\bottomrule
\end{tabular}
\end{minipage}\par

\paragraph{Transfer to video.}
We render the 960 Hz action and hold trajectories with the same released
appearance image and neutral text for both renderers. The original
source state and camera match for the first 20 frames across branches.
The measured red-can centre moves by 156.7 pixels horizontally
in the action guide and by 0.23 and 1.69 pixels in
the corresponding CSVR and EdenLive videos. A colour-based
readout covers all 169 frames of each branch. The vertical separation
between guide and generated red-can centres is 234
pixels in the opening window. This trial separates executable contact
from registration and rendered-motion fidelity.

\paragraph{Matched compiler comparison.}
We compare the raw XML compiler and the revised typed pipeline on the
same eight first images and Standard instructions with one frozen
Qwen3.6 checkpoint. Two inputs informed development. We report the other
six in Table~\ref{tab:typed-match185}. The typed pipeline is evaluated at
both 960 and 1,920 Hz. The raw XML path uses the 240 Hz diagnostic runner.
The table compares complete pipelines. In the full set, four typed
programs and two raw programs execute.

\par\smallskip\noindent
\begin{minipage}{\columnwidth}
\centering\small
\captionof{table}{Six held-out inputs for each compiler. Visibility
requires at least 16 projected pixels from a jointed body on a
$320\times180$ initial frame.}
\label{tab:typed-match185}
\begin{tabular}{@{}lrrr@{}}
\toprule
Pipeline & Parsed $\uparrow$ & Executed $\uparrow$ & Visible $\uparrow$ \\
\midrule
Raw XML & 5 & 2 & 0 \\
Typed & \textbf{6} & \textbf{3} & \textbf{3} \\
\bottomrule
\end{tabular}
\end{minipage}\par

\paragraph{A held-out contact chain.}
The typed program for T06 C01 applies the requested push to one of ten
books. At both integration rates all nine neighboring contacts occur
in order. Each book moves at least 126 mm and the largest
terminal speed is 3.22 mm/s. The first-contact times differ by
at most 2.60 ms across rates. With the push withheld, the first 17
states agree exactly, and the neighboring contacts are absent. This
check verifies the native move-and-rest event with two integration rates.

\paragraph{Registration and transfer to video.}
We keep the released appearance frame, neutral rendering prompt, and
169 solver states fixed for each branch. We register the guide to 20
manually marked spine endpoints on the opening image. One fit varies a
bounded pinhole pose and focal length. A second retains the camera pose
and fits horizontal and vertical focal lengths and principal point.
We re-render the same states without stepping the solver. In both
fits, the first 17 raw action and hold guide frames agree exactly.

\par\smallskip\noindent
\begin{minipage}{\columnwidth}
\centering\small
\setlength{\tabcolsep}{3.2pt}
\captionof{table}{Opening-image registration for the ten-book chain.
Act and Hold count the ten spine patches that retain at least $0.80$
normalized correlation in the terminal window at seed 0.}
\label{tab:book-align187}
\begin{tabular}{@{}lrrr@{}}
\toprule
Guide & RMSE (px) $\downarrow$ & Act $\downarrow$ & Hold $\uparrow$ \\
\midrule
Original & 184.78 & 10 & 10 \\
Pinhole pose & \underline{28.85} & 10 & 10 \\
Image-plane fit & \textbf{4.43} & 0 & 10 \\
\bottomrule
\end{tabular}
\end{minipage}\par\smallskip

The original and pinhole action renders keep the row upright. The
image-plane fit transfers the tilt and preserves the upright hold.
Mean terminal RGB separation in the book region increases from
2.93 to 21.39 intensity levels. In a static region
below the books the registered difference is 2.55 levels.
Replacing the appearance anchor with the native opening frame also
transfers the event, with the simpler guide appearance. When seeded
with 42, CSVR leaves the books upright under both projections,
with scale drift. EdenLive at seed 0 keeps the row upright in the
original projection and reproduces the tilt with the image-plane fit.
Several tips extend past the apparent round table rim. The single case
isolates image registration as a factor in reproducing visible motion.
Contact order is verified in the simulator.

\par\smallskip\noindent
\begin{minipage}{\columnwidth}
\centering
\includegraphics[width=\columnwidth]{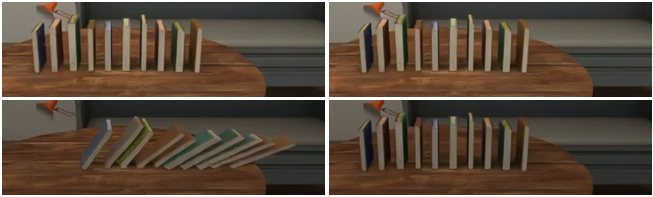}
\captionof{figure}{CSVR at 7.00 s, with the original projection
above and registered projection below. Push is on the left and hold
is on the right. All four crops use the released image and seed 0.}
\label{fig:book-align187}
\end{minipage}\par

\paragraph{Current-reference priority after registration.}
We compare uniform reference weighting with four copies of the
current reference in the first two denoising steps at seed 42.
Both arms use the registered guide and the same causal runtime and
decoder horizon. With uniform weights the books stay upright.
Prioritization transfers the tilt and maintains the
upright hold. The terminal context difference drops from
9.39 to
1.75 intensity levels. The
resulting action frames also inherit saturated cover colours from
the guide. This diagnostic shows how stronger conditioning can
transfer pose and guide appearance together.

\paragraph{Material calibration at fixed geometry.}
We replace each book's RGB material with the median colour of its
projected footprint in the released opening frame. The same prioritized
sampler transfers the tilt and maintains the hold. In the fixed
terminal book rectangle, the fraction of pixels whose largest and
smallest RGB channels differ by more than 64 levels drops from
36.77\% to 0.60\%. The metric measures
extreme colour saturation in the crop. Geometry, timebase, and
visible body footprints agree exactly between the two guides.

\paragraph{Twenty-input native validation.}
The next 20 inputs in the frozen PhysResponse order cover one sample
from each task template. The direct XML and typed compilers share the
Qwen3.6 weights, image processor, decoding budget, released image and
instruction. Both source configurations use the same seven-second
horizon at 24 FPS. We run the proposed control and a withheld-control
copy at 960 and 1,920 Hz. Fixed clauses query motion, contact order,
visibility and terminal state. The task gate requires both rates to
satisfy the specified clauses. Missing bodies count as failures.

\par\smallskip\noindent
\begin{minipage}{\columnwidth}
\centering\small
\setlength{\tabcolsep}{3.2pt}
\captionof{table}{Native validation across 20 new inputs. Solved
requires complete integration of both control branches at both rates.
Visible event adds the specified state clauses and initial visibility.}
\label{tab:physresponse-repair188}
\begin{tabular}{@{}lrrr@{}}
\toprule
Representation & JSON $\uparrow$ & Solved $\uparrow$ & Visible event $\uparrow$ \\
\midrule
Direct XML & 18 & 2 & 0 \\
Typed & \underline{19} & \underline{16} & \textbf{4} \\
Typed + feedback & \textbf{20} & \textbf{18} & \textbf{4} \\
\bottomrule
\end{tabular}
\end{minipage}\par\smallskip

Typing yields 15 newly solved cases and loses one relative to direct
XML. The median first-pass output decreases from 1,941
to 911 tokens. Four typed scenes meet the event
gate, including two task templates absent from the earlier compiler
pilot. They show a stapler contacting a box, a moving phone in contact
with a folder, a four-object tabletop interaction, and the ten-book
cascade. Each has a matched prefix and a change when the driving input
is removed. In the phone case, the program applies the impulse directly
to the phone. The other three apply the command only to the initiating
stapler or book. We report the four clause matches and the three
initiator-only cases separately.

The feedback arm revises the 16 cases that miss the event gate. The
code model sees its previous proposal, its own solver measurements,
and the original input. The four verified programs carry forward.
This increases the count solved at both rates from 16 to 18 and
retains four visible events. Image-based registration resolves the
required object categories on three of the four validated cases. The
detector misses the stapler on the fourth opening image.

\paragraph{Transfer from automatically compiled scenes.}
We render all four verified sources with the original camera and all
three eligible sources with the fitted camera, for 14 videos. The
released appearance image, text and renderer seed are fixed within each
scene. Inspection of matched frames confirms an upright hold and a
toppled row in the registered T06 C02 pair. In the unfitted pair a
duplicate tilted row appears above the original books. Registration
also transfers can displacement in T20 C04, where the cup and box are
lost from the action view. The phone motion remains unresolved in T07
C01. With the original guide, the stapler and box remain separated.
One of the four original native successes retains its visible event
with automatic registration, including the detection failure in the
denominator. Solver contacts and visible endpoints are assessed
separately.

\paragraph{Contact actuation check.}
In a follow-up to T07 C01 we redirect the original impulse to the
folder and keep the scene and command timing fixed. The phone travels
11.63\,mm at 960\,Hz and 11.48\,mm at 1,920\,Hz while in
contact with the folder. It remains stationary in the matched hold.
We generate one new action clip per camera and compare each with its
unchanged held clip. The generated views leave the small phone
displacement visually unresolved. This intervention is reported
separately from the automatic compilation cohort.

\section{Training the causal LTX-2.5 renderer}
SCA specializes a released 22B LTX-2.5 backbone through task appearance
adaptation, causal visibility training and teacher-velocity regression.
These are trained components. Reference-priority schedules, history retention
and execution overlap are subsequent inference and serving controls.
The released sampling adapter and the low-rank parameterization are inherited
components rather than independently proposed architectures.

\paragraph{Paired UE video construction.}
We add camera trajectories to the editable Unreal Engine scenes of
Lumera-2K~\cite{chen2026engine}. For each path, we render a full-detail
target and a simplified guide. Simplifications include mesh decimation,
texture downsampling, bounding-box substitutions and clay materials.
The paired renders share the camera and scene timing. The target shows
the appearance produced by the engine. This procedure accounts for
16.94 of the 19.48 indexed window-hours. A second source, identified
as W3 in the index, accounts for the remaining 2.54 hours
(Table~\ref{tab:window-hours}).

\paragraph{Sampling units.}
The training index groups 18,915 short windows into 1,004 original
pairs and 340 capture groups. Each short window consists of 89 frames
at 24 FPS. A window is counted once for the aligned target and guide.
Two windows can belong to the same capture, and different lengths can
reuse the same footage. The teacher configuration lists 5,392 longer
windows of 241 frames each. We report these separately so that the
duration does not double-count captures across training stages.
Section~\ref{sec:data-audit} distinguishes the complete short index
from a subset that excludes the capture groups of an earlier evaluation.

\paragraph{Causal training.}
Causal training constructs reference, clean-history and noisy target streams. Reference rows receive zero diffusion time and no
loss; clean-history rows also receive no loss. Noisy target rows use the
flow-matching target $\epsilon-z$, with the appearance-anchor rows excluded.
The archived configuration sets two latent frames per chunk, a five-chunk
window, clean history without added noise and appearance anchoring with
probability one. Target queries see their own noisy chunk, current and past
reference, and the previous four clean-history chunks. Its \emph{refpast}
variant also permits reference queries to see earlier clean history.
An independently evaluated strict-reference runtime is recorded separately
from this archived training configuration.

The causal configuration specifies one sample per worker, no gradient
accumulation beyond that batch, AdamW, learning rate $10^{-4}$, a linear
schedule, BF16, gradient clipping at 1.0 and gradient checkpointing. The
budget is 4,000 updates. The selected checkpoint is labeled 2,800.
The teacher configuration specifies 676 continuation updates at a learning
rate of $5\times10^{-6}$ on eight H200 GPUs. We obtained these settings
from the configuration and checkpoint metadata. Full optimizer histories
for these stages are unavailable.

\paragraph{Selected student continuation.}
The deployed adapter corresponds to update 10 of the eighth continuation
segment. The logs specify eight workers, a student learning rate of
$3\times10^{-6}$, a critic learning rate of $1.5\times10^{-5}$ and two
critic iterations per student update. The training loop evaluates the
critic, but the coefficients for distribution matching and endpoint
regression in the student loss are zero. Teacher-velocity regression is
active. The loader reads one sample per worker. The logs do not record
an override for gradient accumulation, so the effective batch size of
this continuation cannot be inferred from the loader alone.
Section~\ref{sec:data-audit} describes how the available logs constrain
the cumulative update count.

\paragraph{Multiplayer rendering.}
The formulation allows any number of players. Each additional player needs a camera, a guide stream and a separate history of attention keys and values. All players share one simulator and the same renderer weights. Rendering and decoding work grows with the number of views.
Figure~\ref{fig:system} shows two players at a drawbridge. This trial
uses the causal checkpoint and two denoising steps. The per-step labels
give the multiplicity of the current guide in attention
(Eq.~\ref{eq:priority}). The measured frame rates apply to the tested
stream configurations.

\section{Training data and overlap checks}
\label{sec:data-audit}
We checked the data indices and training configurations against 253 job
logs, 164 of which record optimizer measurements. The window counts
below come from the indices. The original video and latent caches
were unavailable for a direct comparison of pixels.

\begin{table}[!htbp]
\centering\small
\setlength{\tabcolsep}{3pt}
\begin{tabular}{lrrrr}
\toprule
View & Windows & Pairs & Parents & \shortstack{Overlapping\\windows}\\
\midrule
89 f all-source train &18,915&1,004&340&3,508\\
89 f strict subset &15,407&515&265&0\\
89 f original holdout &1,022&57&15&250\\
241 f strict &5,392&508&265&0\\
241 f mixed &5,409&3,634&3,245&0\\
\bottomrule
\end{tabular}
\caption{Training indices and capture overlap. The last column counts
windows that share a parent capture with the earlier interaction suite.
No exact window IDs overlap. The mixed long index includes 3,011
generated GMod targets. The teacher uses the strict long index according
to its training configuration.}
\label{tab:training-provenance}
\end{table}

\begin{table}[!htbp]
\centering\small
\setlength{\tabcolsep}{3pt}
\begin{tabular}{lrrrr}
\toprule
& \multicolumn{2}{c}{All-source train} & \multicolumn{2}{c}{Strict train}\\
Source & Windows & Hours & Windows & Hours\\
\midrule
Unreal Engine & 16,445 & 16.94 & 14,797 & 15.24 \\
W3 & 2,470 & 2.54 & 610 & 0.63 \\
Total & 18,915 & 19.48 & 15,407 & 15.87 \\
\bottomrule
\end{tabular}
\caption{Window accounting for the short paired data.
We count each 89-frame target--guide pair once at 24 FPS.
The strict view selects rows from the all-source index.}
\label{tab:window-hours}
\end{table}

\paragraph{Capture groups.}
Across the eight training shards, 3,508 short windows share a parent
capture with a case in the earlier interaction suite. Removing them
leaves 15,407 windows. For every retained window we matched the target
and guide paths to the original row and verified its start time in
multiples of 89 frames. The strict subset contains 515 video pairs
from 265 capture groups. The 89-frame training configuration points to
the full index. The existence of the strict subset alone therefore
does not establish that the trained student excluded those captures.

\paragraph{Evaluation overlap.}
The original holdout includes 250 windows from captures shared with
the earlier suite. A separate fixed evaluation uses eight windows
from eight capture groups and seven scene names. Their window IDs
are absent from the full training index, and their capture groups are
absent from the strict subset. These checks establish membership at
the indicated levels only. A different window can depict the same
scene. Neither the legacy suite nor the fixed evaluation is
WorldModelBench or WMLE. We could not check perceptual overlap
with the inputs of those two benchmarks.

\paragraph{Checkpoint history.}
The teacher configuration specifies a rank and scaling parameter of
32 and the strict 241-frame index. The causal initializer matches its
recorded checksum. Seven student logs trace segments 2 through 8 to
a checkpoint labeled update 100 of segment 0. The selected checkpoints
add 100 updates, ending at local update 10 of segment 8. At that step
the teacher-velocity regression loss is $0.10109$ on a single training
batch. The logs verify the last 100 updates of the reported 200.
The optimizer history of the first 100 updates is unavailable.

\section{Matched training-stage rendering ablation}
\begin{table*}[t]
\centering\small\setlength{\tabcolsep}{5pt}
\begin{tabular}{llllll}
\toprule
Mechanism & Adapter & Trigger alignment $\uparrow$ & Principal identity $\uparrow$ & Contact or effect $\uparrow$ & Persistent aftermath $\uparrow$\\
\midrule
Port & Task only & No & No & Uncertain & No\\
Port & Causal stage & Yes & Yes & Uncertain & Uncertain\\
Port & Selected student & No & Yes & Uncertain & Uncertain\\
Collision & Task only & Yes & Yes & Uncertain & Yes\\
Collision & Causal stage & Yes & Yes & Uncertain & Yes\\
Collision & Selected student & Yes & Yes & Uncertain & Yes\\
Fire & Task only & No & Yes & No & No\\
Fire & Causal stage & No & Yes & Uncertain & No\\
Fire & Selected student & No & Yes & Uncertain & No\\
\bottomrule
\end{tabular}
\caption{Checkpoint comparison on three mechanisms at a matched seed.
An AI assistant inspected sampled event windows and late frames from all
nine clips with the stage labels visible. Yes indicates a visible match
to the simulated event. No indicates a discrepancy. Uncertain includes
occlusions where the contact or its outcome cannot be determined.}
\label{tab:sca74-stage-review}
\end{table*}

We isolate checkpoint stage using a task-adapted teacher adapter, the causal
initialization and the selected teacher-velocity student. The task-only
checkpoint runs under the same causal inference mask as both later stages,
rather than changing inference architecture with the treatment. All use
three steps, two latent frames per chunk, a five-chunk window, two sink
chunks, reference priority $(4,4,1)$, adapter strength 1.0, the same
references, photographic anchors, scene prompts, target seed 42 and decoder
seed 42. All three adapters have 960 compatible BF16 low-rank tensors with
identical names and shapes. The saved unique scalar count is 163,577,856.
The historical log reports 327,155,712, twice this saved-tensor count;
we report the independently verified unique saved count without inferring
the cause of the discrepancy.

The three original mechanisms give nine comparison rows. Six are newly
executed task-only and causal-stage calls; three are proven request-matched
aliases of previously executed selected-student timing calls. All twelve
source and model videos pass independent 233-frame decoding and timestamps.
Within each mechanism the entry-point bytes match across stages. The port
entry and the two other entries differ only by a trace-clock write; an AST
comparison establishes that the model and sampling statements are identical.
Within each case we fixed the input, guide and sampling settings and
varied the checkpoint. These observations cover one seed per case.

An AI assistant that did not generate the scenes or the videos assessed
20 sheets of fixed, event and late frames, plus nine full-resolution
crops. It saw the stage labels, some author notes and a preview during
source inspection. This was an unblinded qualitative assessment.
For example, the driver's view can hide the contact between vehicles.
Table~\ref{tab:sca74-stage-review} retains an Uncertain label whenever
the visible evidence does not resolve a question.

Effects differ across mechanisms. Port task-only output duplicates the yellow
peer and alters the gate and cargo; the selected student anticipates cargo
motion before native contact. The causal stage has a simpler visible release
sequence, while exact cargo conservation remains unresolved. In collision,
all three retain coarse peer approach and late displacement, but contact
surfaces and barrier identities are obscured. Fire task-only retains spray
and large flames; the causal stage later reignites. The selected student
removes the large final flame but fails persistent blackening. Both later
stages show precommand mist in native frames 70 and 71. These findings
establish observable checkpoint effects without a uniform stage winner or
complete physical-consequence realization.

The deployed and archived student checkpoints differ in metadata. A complete CPU comparison verifies identical keys, shapes, BF16
dtypes and raw values for all 960 tensors. Predictive benchmark requests bind
the archived file, while the served three-step profile binds the canonical
file; their tensor payloads are bitwise identical. Section~\ref{sec:data-audit} gives the corresponding training history.

\subsection{Five-seed quantitative checkpoint comparison}
\label{sec:sca77}
A separate finite study executes all three checkpoints on the same 729-frame
P12 pendulum guide with seeds 100--104. All 15 videos are newly generated;
none is an alias of the earlier schedule study. Input RGB, appearance anchor,
prompt, four-step priority $(4,4,1,1)$, chunk size, history window, decoder
context and target/decoder seeds are matched. Three native two-H800 queues
use the original scheduled inference entry point. Full input, adapter and
base-weight hashes are verified before and after execution. Each video
independently passes 729-frame decoding and timestamps, giving 10,935 frames.

\begin{table*}[t]
\centering
\small
\setlength{\tabcolsep}{3pt}
\begin{tabular}{lrrr}
\toprule
Checkpoint & Coverage (\%) $\uparrow$ & Red hue (\%) $\uparrow$ & Full RMSE (px) $\downarrow$ \\
\midrule
Task-adapted & \underline{78.85} & 82.262 $\pm$ 31.786 & -- \\
Causal-adapted & \textbf{100.00} & \textbf{99.991 $\pm$ 0.002} & \textbf{0.789 $\pm$ 0.019} \\
Velocity-continued & \textbf{100.00} & \underline{99.866 $\pm$ 0.273} & \underline{1.293 $\pm$ 0.409} \\
\bottomrule
\end{tabular}
\caption{Seed means and sample standard deviations on the pendulum task. Coverage counts unique detections over 7,290 bob frames per checkpoint. Hue uses common red-bob support. Full RMSE requires complete tracking.}
\label{tab:sca-p12-five-seed}
\end{table*}

The original initial-image-calibrated color-and-shape detector, its source
tracks and thresholds are frozen before inspecting these outputs. Unique
component detections provide coverage, bob centroid error and red-hue
retention. Missing and ambiguous detections remain missing; no interpolation,
zero imputation or source-position-based component selection is used. The
predeclared three-checkpoint common-support threshold is 90\% for every
seed and bob. The task adapter changes the blue bob to black or cyan in three seeds.
The detector finds a unique blue bob in 2,120 of 3,645 frames
(58.16\%) and a unique red bob in 3,628 of 3,645 (99.53\%).
Pooling the two tracks gives 5,748 detections in 7,290 opportunities
(78.85\%). Causal
adaptation and the deployed checkpoint retain complete detection support.

The three-checkpoint coverage gate fails. Its conditional centroid errors
are diagnostics of detected frames, not estimates of whole-video trajectory
accuracy. The table preserves the small common blue support in the affected
seeds. Fixed-time overlays are checked against original RGB frames; visible
recoloring is distinguished from disappearance or a calibrated identity score.

A post hoc comparison uses the causal and deployed
checkpoints, which both retain all 729 frames for every seed and bob under
the unchanged detector. Their two-bob mean errors are
$0.789\pm0.019$ and $1.293\pm0.409$ pixels, respectively. The matched
deployed-minus-causal difference is $0.504\pm0.401$ pixels, with all five
seed differences reported. Deviations are sample standard deviations across
five seeds, not cross-mechanism confidence intervals. Causal adaptation is
stronger on this screen-space tracking measure. The separate short-mechanism
controls test consequences such as suppression and persistent damage. Together
these studies measure checkpoint-dependent behavior without assigning a
uniform winner to every training stage or isolating an individual loss.

\paragraph{Why the error changes with detection support.}
For each seed and bob, we take the square root of the mean squared
Euclidean distance between the generated center and its source center.
We average the two errors within a seed before averaging over seeds.
On the intersection of detections from all three checkpoints, seed 101 supplies just 15
blue centers. Each of these frames therefore has more influence on
that seed's blue error than a frame in a complete track.
Table~\ref{tab:sca-p12-three-stage-conditional} describes this common
subset. When we compare only the two complete tracks, all 729 frames
enter every estimate (Table~\ref{tab:sca-p12-complete-pair}).

\paragraph{What disappears when the detector fails?}
The 1,525 missing observations all belong to the blue track.
The 17 ambiguous observations all belong to the red track.
For the task adapter, the blue detections in seeds 100, 101 and
102 account for 662 frames in total. The last two seeds each
supply a full track. Pooling all detected frames would therefore
give the last two seeds most of the weight. The per-seed average
makes the weighting explicit but still cannot recover positions
for frames on which the detector failed.
We also measure red-hue retention on common red detections.
A change in hue and a change in position can occur independently.
In particular, complete detection on the two later checkpoints
does not guarantee equal centroid accuracy.
\paragraph{Sensitivity to the starting noise.}
The largest change occurs for the red bob at seed 100.
Its 1.953-pixel increase raises the two-bob difference for that
seed to 1.222 pixels. Across the other four seeds the two-bob
differences range from 0.323 to 0.327 pixels. The median across
all five seeds is 0.326 pixels. Omitting one seed at a time places
the mean increase between 0.325 and 0.550 pixels.
Thus the magnitude depends on the seed, but all five comparisons
favor the causal checkpoint on this trajectory
(Table~\ref{tab:sca-p12-complete-pair-differences}).

\twocolumn[{\begin{minipage}{\textwidth}
\par\begingroup\captionsetup{hypcap=false}
\centering
\small
\setlength{\tabcolsep}{3pt}
\begin{tabular}{lrrr}
\toprule
Checkpoint & Cond. RMSE (px) $\downarrow$ & Missing $\downarrow$ & Ambiguous $\downarrow$ \\
\midrule
Task-adapted & 3.908 $\pm$ 1.031 & 1525 & 17 \\
Causal-adapted & 0.790 $\pm$ 0.026 & 0 & 0 \\
Deployed student & 1.276 $\pm$ 0.436 & 0 & 0 \\
\bottomrule
\end{tabular}
\captionof{table}{\textbf{Three-stage detection-conditioned diagnostic.} RMSE uses the same within-seed valid-frame intersection across all three checkpoints, with no zero imputation or interpolation. Common blue-bob support is 265, 15, 382, 729 and 729 frames for seeds 100--104. The predeclared 90\% common-support gate fails, so these conditional errors receive no ranking and do not estimate all-frame trajectory performance. Missing and ambiguous counts are retained over 7290 bob frames per checkpoint.}
\label{tab:sca-p12-three-stage-conditional}
\par\endgroup

\medskip
\par\begingroup\captionsetup{hypcap=false}
\centering
\small
\setlength{\tabcolsep}{3pt}
\begin{tabular}{lrrr}
\toprule
Checkpoint & Red RMSE (px) $\downarrow$ & Blue RMSE (px) $\downarrow$ & Mean RMSE (px) $\downarrow$ \\
\midrule
Causal-adapted & \textbf{0.906 $\pm$ 0.024} & \textbf{0.672 $\pm$ 0.035} & \textbf{0.789 $\pm$ 0.019} \\
Deployed student & \underline{1.545 $\pm$ 0.755} & \underline{1.042 $\pm$ 0.076} & \underline{1.293 $\pm$ 0.409} \\
\bottomrule
\end{tabular}
\captionof{table}{\textbf{Complete-support two-checkpoint comparison.} This post hoc analysis uses the unchanged frozen detector and existing tracks, with all 729 frames valid for each bob and seed in both checkpoints. The last column averages the two bob RMSEs within each seed before computing the mean and sample standard deviation over five seeds. This subset leaves the failed three-stage support gate and all original measurements unchanged.}
\label{tab:sca-p12-complete-pair}
\par\endgroup

\medskip
\par\begingroup\captionsetup{hypcap=false}
\centering
\small
\setlength{\tabcolsep}{3pt}
\begin{tabular}{rrrr}
\toprule
Seed & Red $\Delta$ (px) $\downarrow$ & Blue $\Delta$ (px) $\downarrow$ & Mean $\Delta$ (px) $\downarrow$ \\
\midrule
100 & 1.953 & 0.491 & 1.222 \\
101 & 0.318 & 0.328 & 0.323 \\
102 & 0.319 & 0.328 & 0.323 \\
103 & 0.301 & 0.352 & 0.326 \\
104 & 0.302 & 0.352 & 0.327 \\
\midrule
Mean $\pm$ SD & 0.639 $\pm$ 0.735 & 0.370 $\pm$ 0.069 & 0.504 $\pm$ 0.401 \\
\bottomrule
\end{tabular}
\captionof{table}{Change in centroid error from the causal to the velocity-continued model. Positive values indicate higher error after continuation. The last column averages both bobs for a given seed.}
\label{tab:sca-p12-complete-pair-differences}
\par\endgroup

\medskip
\par\begingroup\captionsetup{hypcap=false}\centering
\includegraphics[width=1\textwidth]{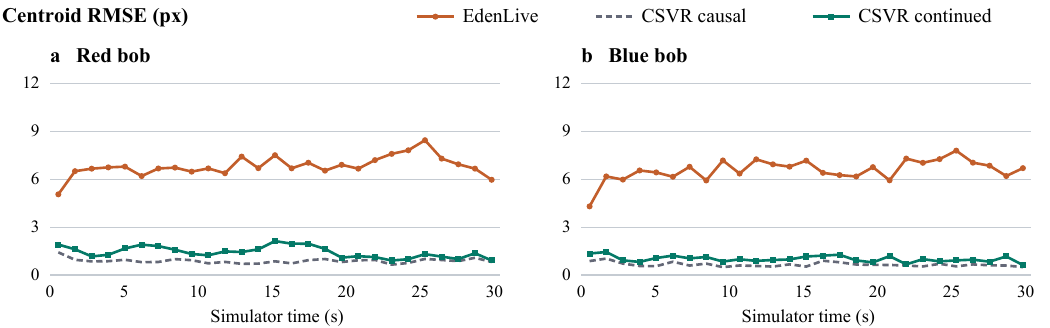}
\captionof{figure}{\textbf{Tracking error through time.} Each point averages the centroid RMSE of five seeds within a disjoint 27-frame window. The two panels share one scale. We plot EdenLive and both CSVR checkpoints with full coverage. The task adapter loses one bob on part of the trajectory.}\label{fig:tracking-windows}\par\endgroup

\end{minipage}\smallskip}]
\paragraph{Does the difference persist?}
We split each recording into three 243-frame intervals.
Each interval lasts 10.125 seconds. We compute the centroid
RMSE for each bob and seed separately, then average those
ten values. The error of the continued CSVR checkpoint
is 1.39 pixels in the first interval, 1.37 in the middle and
1.04 in the last. EdenLive averages 6.38, 6.79 and 7.07
pixels, respectively. The causal checkpoint averages 0.86, 0.75 and 0.75 pixels. The gap between EdenLive and each CSVR checkpoint persists after the
opening image has left the recent context. Figure~\ref{fig:tracking-windows}
shows how the two objects contribute to it. The experiment
uses one motion program and cannot separate errors in
temporal sampling from those in appearance synthesis.

\twocolumn[{\begin{minipage}{\textwidth}
\section{Inference profiles and decoder context}
We recorded the teacher and student task adapters, base transformer, sampling adapter, VAE and runtime for each call. The following table distinguishes deployed
profiles from the isolated strict-reference test. Decoder context is reported separately for the left and right sides.
Target seeds are matched within each comparison; decoder randomness is
specified independently.

\par\medskip\begingroup\captionsetup{hypcap=false}\centering\small\renewcommand{\arraystretch}{1.16}\setlength{\tabcolsep}{4pt}
\begin{tabular}{lrlrrrrrl}
\toprule
Study & Steps & Priorities & Chunk & Window & Sinks & Left & Right & Decoder seed\\
\midrule
P12 original &4 &$(1,1,1,1)$ &2 &5 &2 &2 &1 & Unseeded\\
P12 priority 4 &4 &$(4,4,1,1)$ &2 &5 &2 &2 &1 & Unseeded\\
P12 priority 3 &3 &$(4,4,1)$ &2 &5 &2 &1 &0 & Unseeded\\
Automatic route &3 &$(4,4,1)$ &2 &5 &2 &1 &0 &$42+k$\\
Paired offline &3 &$(4,4,1)$ &2 &5 &2 &1 &0 &$42+k$\\
Online replay &3 &$(4,4,1)$ &2 &5 &2 &1 &0 &$42+k$\\
PSE matched pair &3 &$(4,4,1)$ &2 &5 &2 &1 &0 &$42+k$\\
Teacher controls &8 & Unmodified & \multicolumn{5}{c}{Full bidirectional segment} &42 in paired study\\
\bottomrule
\end{tabular}
\captionof{table}{Inference configurations. Chunk is the number of latent frames per generation chunk. Window and Sinks count attention chunks; Left and Right count decoder-context latent frames. Priorities are ordered by denoising step, and $k$ is the chunk index. The paired offline study contains 16 student and 16 teacher clips. The numerical strict-reference test uses eight chunks and is evaluated independently of these serving configurations.}
\label{tab:profiles56}
\par\endgroup

\end{minipage}\medskip}]

\paragraph{Comparing schedules.}
The first two P12 rows share four steps and decoder context.
The three-step row also shortens the context. The separate
five-seed comparison in Table~\ref{tab:priority58} fixes four
steps and seeds the decoder for each chunk.
\paragraph{What does the decoder know?}
With one frame of right context the decoder needs a future latent
before it can emit the full current block. The three-step profiles
use one latent on the left and zero on the right. Their decoders
can start as soon as the current block is ready. For the pipelined
comparison, both execution orders use this same configuration.
This distinction separates waiting for a future latent from
waiting for an available device.

\paragraph{Attention and random seeds.}
Guide queries attend to a bounded history of target keys and values.
The strict-reference test removes these keys. We also control decoder
noise separately from target noise. A fixed target seed alone does
not determine the decoder stream.

\section{Media interpretation}
\paragraph{Comparison coverage.}
Seven neural renderers or configurations each generate 350
WorldModelBench videos, for 2,450 videos in total. We also evaluate
350 frozen-image controls. LongLive2 uses a zero-shot image-conditioned
adaptation of a text-to-video checkpoint. We report four primary WMLE
profiles and the matched program route. The external baselines have
different coverage. We obtained no complete matched suites for
Streaming Code World Model or MotionStream. For Matrix-Game we
evaluate two operating points on one authored collision scene.
The 36-clip comparison uses full future guides. PROWBench covers 40
episodes, and Physics-IQ Original covers all 66 experiments.
Sections~\ref{sec:prow100} and~\ref{sec:physicsiq112} specify their
respective inputs.

\paragraph{What the videos establish.}
Each guide records the simulator observation at the time of the corresponding generated frame. Fixed-replay tests supply that entire sequence in advance. The online experiments deliver observations as the program advances and record when the viewer displays each result. Source time identifies matching events. Presentation time determines which events are available to a player choosing the next action.

\paragraph{Single and paired interventions.}
Read the garage action next to its withheld trial (Fig.~\ref{fig:branch-contrast}). The appearance image alone cannot distinguish these futures. For shared environments, inspect the two cameras at the same contact time (Fig.~\ref{fig:two-view-contacts}). Their projections differ even when the program state agrees. Table~\ref{tab:two-camera} therefore scores motion separately in each camera before combining the two errors over intervals in which both observe motion.

\paragraph{Physical controls.}
Table~\ref{tab:motion-pairs} pairs each physical action with a control that withholds the command. The five sequences starting in Fig.~\ref{fig:sim-float} show where water, fabric and rigid objects move. The paired error measures how closely rendering follows this simulated motion. In the separate prediction experiment on Physics-IQ, filmed outcomes provide an external reference (Table~\ref{tab:physicsiq112}).
\clearpage

\supplementpart{Live control and multiplayer}

\section{Code-world online intervention protocol}
\begin{figure*}[!tp]\centering
\includegraphics[width=\textwidth]{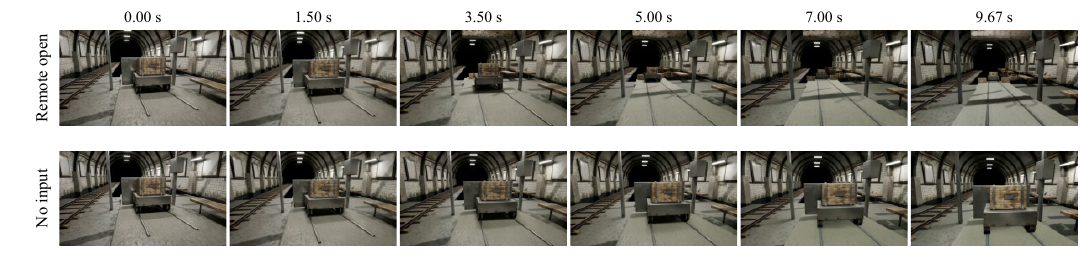}
\caption{Actual online generated action and no-action pair. Both branches share
appearance, text, weights, seeds and moving camera. A fresh motor command opens
clearance and releases the trolley; withholding it retains the barrier. The
first 37 source JPEGs match exactly. Times denote source/video time.}
\label{fig:online51}\end{figure*}
The new online pair uses one authored MuJoCo world with a wheeled trolley,
a fixed strapped crate, a motorized barrier and four free-body end stops.
The source XML contains no human or mocap body. Each world settles for 720
substeps, resets its visible clock, then advances 20 substeps of $\frac{1}{480}$ s for each
captured frame. The motor smoothly changes its target over 1.15 s after a command;
gravity and native contacts determine trolley motion. No free-body poses or
launch impulses are supplied by the renderer.

The browser first captures nine source frames and waits for the model-ready
signal. For the open run, it then samples an integer action frame in [36,52];
the realized frame is 36. The command arrives before that capture, at native
tick 700. The second run sends no command. Both runs use the same initial
appearance image, neutral scene prompt, target and decoder seeds 42, task weights
and camera path. Their first 37 JPEG inputs are byte-identical. Independent
re-execution from the received commands matches all 466 native states to numerical
precision. The no-action run was added after inspecting the open run, so this
is a development pair rather than an independent intervention-success estimate.

The live browser fetches a descriptor containing geometry and frame zero only.
It subsequently obtains states from the running MuJoCo service. Its network
receipt checks that no future source replay was fetched, and the model's offline
video argument is a nonexistent sentinel. Only successively received JPEGs
enter the encoder. The initial-image editor also receives only initial
coarse RGB and clay, with no future frame. Four separate offline comparisons receive
complete 960 $\times$ 544 PBR or clay guides; those inputs never enter the live run.

The software live renderer uses 360 $\times$ 204 pixels and upscales before the
neural encoder. It retains PBR on dynamic objects, textured diffuse lighting on
the static environment, cached static shadows and procedural moving contact
shadows. The measured source rate is 20.69 FPS for the action branch and 20.90 FPS for idle; its simulation clock follows
capture rather than independent physical wall time. MP4 timestamps remain 24 FPS.
These rates therefore describe distinct clocks. Each live run yields 233 frames
in 15 chunks, with 15 valid media segments and 233 distinct browser callbacks.
Warm statistics omit five chunks, corresponding to 73 frames, and include the
drained tail. Maximum capture-to-callback ages are 3.49 seconds for the action branch and 3.24 seconds for idle.
The open command reaches its corresponding condition-frame callback after 2.445 s.
That interval measures exposure of the condition, not the first correctly
rendered semantic response or physical display scanout.

Actual eight-time source/generated sheets show gate clearance and trolley
descent in the open run and a retained barrier in the no-action run. No human
limb appears. Distant cart/crate geometry simplifies. In the separate clay
student output, the raised barrier acquires crate-like wood detail; all four
declared offline outputs are retained. Source determinism, media integrity,
qualitative action readability and generated-contact accuracy have separate
records. The last of these has no accepted new quantitative metric.

\section{Additional trials with arriving guides}
\begin{figure*}[!tp]\centering
\includegraphics[width=\textwidth]{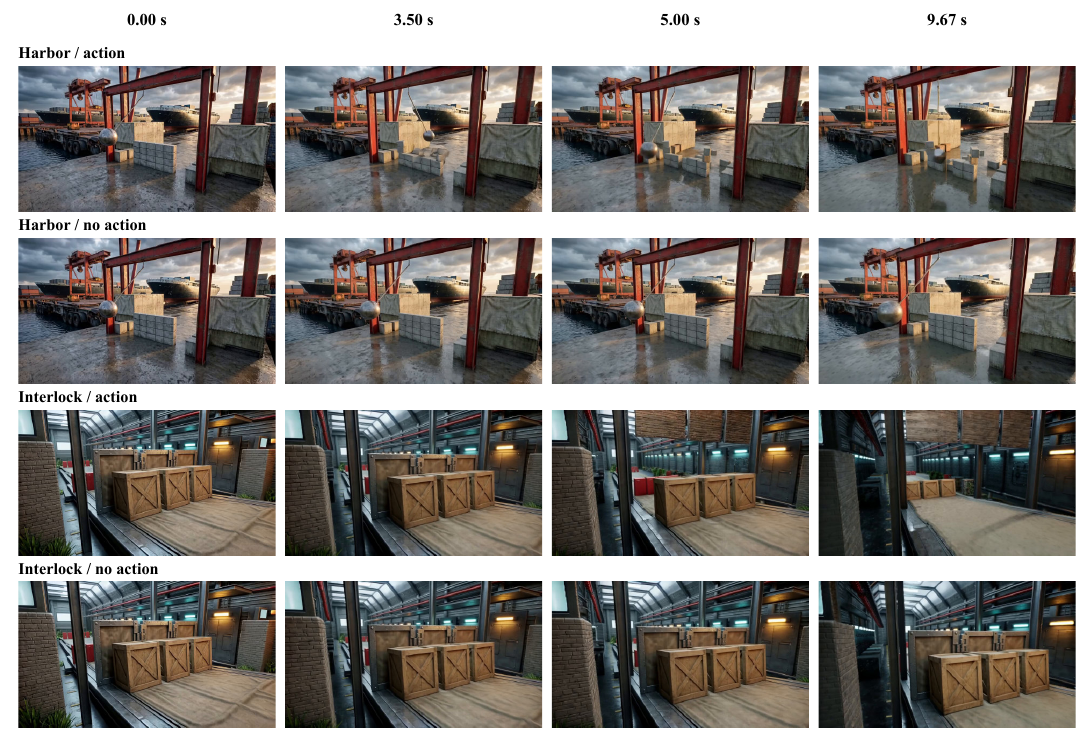}
\caption{Four actual online generated videos from two new worlds. Action and
idle branches share the initial image, neutral prompt, seeds, source initial
state and camera. The shipyard's fresh latch command precedes impact; the cargo
gate requires two client inputs. The idle branches retain the original wall
and closed gate. Columns show complete decoded views at matched source times.
These sampled observations do not estimate semantic reliability.}
\label{fig:online55}\end{figure*}
Unlike the first metro development pair, the shipyard and interlock plan lists
both action and idle runs before any of their neural outputs are produced.
The first action frame is uniformly sampled in $[36,52]$ after model readiness.
The interlock's second command is sampled 28--36 source frames after the first
and arrives from a separately joined browser client. Joining never resets the
authoritative room. This experiment has one generated camera view per run;
it does not measure cross-view neural multiplayer consistency.

The initial live descriptor contains geometry and state zero only. Subsequent
states come from the running native service. The browser does not fetch the
offline replay, and the model receives an intentionally nonexistent offline-
video sentinel. Input JPEG hashes, capture timestamps, received commands,
source states, model chunks and browser callbacks are retained. Each of the
four runs has 233 source images,233 decoded generated frames and 233 unique
browser callbacks. Independent execution of the received command histories
reproduces all 932 native snapshots exactly, including source positions and
actuator states. The first 48 shipyard and 84 interlock action and idle JPEGs are
byte-identical. This is re-execution using the same solver/code, not a second
independent physics implementation.

All use two H800s, three steps, priority $(4,4,1)$, two latent frames per chunk,
window five, two sinks, last-step commit and decoder left 1/right 0. The source
renders 360 $\times$ 204 and upscales to 960 $\times$ 544. Dynamic objects retain PBR;
static textured diffuse lighting, cached shadows and approximate moving contact
shadows make CPU capture practical. Native time advances 20 steps of $\frac{1}{480}$ s
per capture, rather than following an independent wall-clock simulation.

Warm statistics omit five chunks/73 frames and retain the decoded and presented
tail. Shipyard maximum frame ages are 3.145 seconds for action and 3.128 seconds for idle; the corresponding interlock maxima are 3.152 and 3.383 seconds. The 95th-percentile ages are 2.428 and 2.365 seconds for the shipyard, and 2.604 and 2.707 seconds for the interlock,
respectively. These ages end at the local receipt of headless Chromium frame-
presentation callbacks, not a physical monitor. Condition exposure after each
command is recorded separately. No accepted quantitative semantic-response
latency, generated-contact score or repeated-seed success probability is
available for these authored pairs. Figure~\ref{fig:online55} preserves the
actual branch differences and remaining appearance simplifications.

\section{Repeated actions from displayed video}
\begin{table*}[t]
\centering\small\setlength{\tabcolsep}{4pt}
\begin{tabular}{lrlrrrrr}
\toprule
Observer & Seed & Weights & Issued & Visible $\uparrow$ & Confirmed $\uparrow$ & File FPS $\uparrow$ & Browser FPS $\uparrow$\\
\midrule
Color cue & 42 & Priority & 1 & 1 & 0 & 20.27 & 18.45\\
Color cue & 42 & Unit & 1 & 0 & 0 & 20.29 & 18.67\\
Color cue & 43 & Priority & 1 & 1 & 0 & 19.78 & 18.34\\
Color cue & 43 & Unit & 1 & 0 & 0 & 19.74 & 17.80\\
Color cue & 44 & Priority & 1 & 1 & 0 & 19.94 & 18.46\\
Color cue & 44 & Unit & 1 & 0 & 0 & 20.15 & 18.60\\
\midrule
Panel shape & 45 & Priority & 2 & 2 & 1 & 19.34 & 17.84\\
Panel shape & 45 & Unit & 1 & 0 & 0 & 20.21 & 18.91\\
Panel shape & 46 & Priority & 2 & 2 & 1 & 19.45 & 18.34\\
Panel shape & 46 & Unit & 1 & 0 & 0 & 19.87 & 18.24\\
Panel shape & 47 & Priority & 2 & 2 & 1 & 19.66 & 18.17\\
Panel shape & 47 & Unit & 1 & 0 & 0 & 20.24 & 19.01\\
\midrule
Panel shape incl. closure & 48 & Priority & 3 & 3 & 3 & 19.31 & 18.11\\
Panel shape incl. closure & 48 & Unit & 1 & 0 & 0 & 20.27 & 18.89\\
Panel shape incl. closure & 49 & Priority & 3 & 3 & 2 & 20.33 & 19.23\\
Panel shape incl. closure & 49 & Unit & 1 & 0 & 0 & 20.99 & 19.32\\
Panel shape incl. closure & 50 & Priority & 3 & 3 & 3 & 19.41 & 18.03\\
Panel shape incl. closure & 50 & Unit & 1 & 0 & 0 & 20.31 & 18.81\\
\bottomrule
\end{tabular}
\caption{All eighteen planned configurations. Issued counts commands from the second client. Visible counts state changes verified in the generated video, including those missed by the observer. Confirmed requires a six-frame window and native-state agreement. Observer settings and generation seeds vary across phases. Two startup interruptions are documented separately.}
\label{tab:feedback89-all}
\end{table*}

\paragraph{Scene and actions.}
A MuJoCo freight bay has one vertical shutter, three gravity-driven crates
and two input clients. The left client holds a switch beginning at source
frame 41. A second client presses its switch at frame 121 after model
readiness, producing the same first opening command in each run. The
native shutter requires both inputs. Releasing and pressing the second
switch can lower and raise the shutter after the cargo has moved. The
controller requests each of those follow-ups using the output video. It
continues to receive frames if an event is not confirmed.

Every run advances 20 MuJoCo substeps for each captured observation. The
camera makes a slow standing turn and return along one fixed path. We
capture $360\times204$ shaded RGB and upload it at $960\times544$. The
three-step student receives arriving JPEGs, the same initial appearance
image and one prompt describing the environment and state correspondence.
It emits 729 frames in 46 chunks with a 24-FPS media clock. The two H800s
use the placement in the main paper. The observer watches one generated
view. Two separate browser contexts send commands to one executable world.

\paragraph{Visual feedback.}
Each browser presentation callback makes its decoded pixels available to
the controller. An eligible visual confirmation consists of six consecutive
displayed frame indices classified as the requested state. Eligibility
begins 28 source indices after the preceding command to allow actuator
travel. The right client dispatches the next command only after obtaining
the acknowledgement of the whole window. We stop issuing commands after
nine seconds without confirmation. We also stop issuing new commands if
fewer than 100 source frames remain. There are no timed follow-up commands.
The native and browser logs share the host monotonic clock. Independent
replay checks the logged states, while the presentation trace establishes
that every follow-up follows the callback that triggered it.

\paragraph{Two observer configurations.}
The development observer thresholds the fraction of warm-colored pixels
in two bands. Inspection shows that increased reference weight can render
the raised shutter in gray, even when the event is visible. The color cue
then abstains and the controller cannot advance. We use this recorded
failure to design a second observer. It classifies cell averages of
luminance and horizontal and vertical gradient magnitude in the overhead
panel region, outside the foreground crate area. Balanced ridge regression
fits raised and initially lowered labels from development seeds 42 and 43.
Seed 44 and two earlier runs check the cue before tests on new seeds 45--47.
The final observer also uses a genuine post-release closure from seed 45.
Seed 47 checks this added state before the final test on seeds 48--50.
The main ablation varies reference priority at the same three-step sampling
budget and holds the cue fixed. The first command and its source trajectory
match until a visually triggered follow-up changes the trajectory. Later
policy outcomes therefore compare the effective closed loop.

\paragraph{Latency and verification.}
At each issued command we require native gate heights of at least 1.2 m for
raised or at most 0.2 m for lowered throughout the matching window. We also
inspect the depicted panel and clearance in the untrimmed generated frames.
A missing shutter, color change alone or crate movement alone cannot
confirm a transition. Let $t_c$ be the native command receipt time, $t_f$
the receipt time of the first presented frame of a qualified window, and
$t_v$ the delivery of its final confirmation. We report $t_f-t_c$ and
$t_v-t_c$ for qualified responses. The first interval includes actuator
travel, arriving input, inference and playback. To measure streaming
capacity we separately report warm decoded-file FPS and browser callbacks
per second. Warm metrics omit the first 73 frames and include final
delivery. Browser frame age measures capture begin to callback receipt.
These quantities can differ even when the presentation timebase is fixed.

\begin{table*}[t]
\centering\small\setlength{\tabcolsep}{4pt}
\begin{tabular}{rrlrrrr}
\toprule
Seed & Command frame & State & First frame & Native (s) $\downarrow$ & Visible (s) $\downarrow$ & Confirmed (s) $\downarrow$\\
\midrule
48 & 121 & Raised & 155 & 1.172 & 4.353 & 4.556\\
48 & 208 & Lowered & 236 & 1.170 & 4.131 & 4.362\\
48 & 290 & Reopened & 318 & 1.178 & 4.025 & 4.243\\
49 & 121 & Raised & 149 & 1.124 & 3.893 & 4.233\\
49 & 205 & Lowered & 233 & 1.099 & 3.982 & 4.179\\
50 & 121 & Raised & 149 & 1.155 & 3.943 & 4.273\\
50 & 203 & Lowered & 240 & 1.171 & 4.440 & 4.655\\
50 & 291 & Reopened & 327 & 1.181 & 4.519 & 4.728\\
\bottomrule
\end{tabular}
\caption{Matched source index and host-clock latency for each verified transition in the final test. Native is the first capture reaching the target gate height. Visible is the first browser callback of the qualified window. Confirmation includes its last callback. Only verified events enter the latency columns.}
\label{tab:feedback90-delay}
\end{table*}

\begin{figure*}[!tp]\centering
\includegraphics[width=\textwidth]{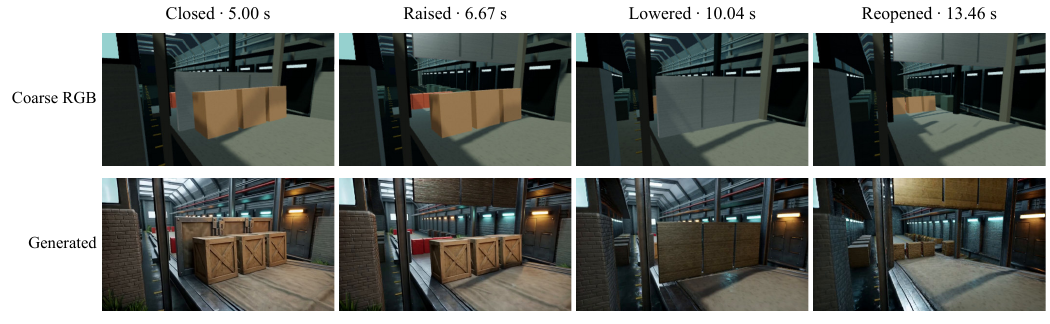}
\caption{One complete recorded response cycle using only incoming coarse
RGB. The generated video shows the closed shutter, raised shutter, lowered
shutter and reopening. Each follow-up is triggered after the prior state
is observed. The reopened view reveals the cargo at its displaced location.
We show the earliest complete seed and the last displayed frame of each
confirmed state.}
\label{fig:feedback90-phases}\end{figure*}

\begin{figure*}[!tp]\centering
\includegraphics[width=\textwidth]{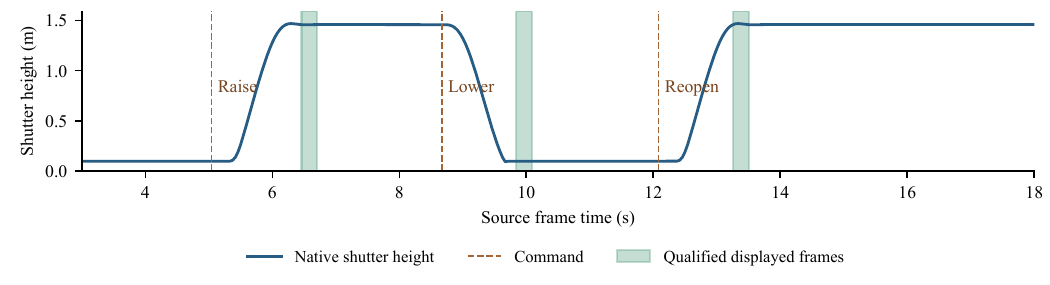}
\caption{Native shutter height and confirmation windows for the sequence
in Fig.~\ref{fig:feedback90-phases}. A command changes the executable
state before the corresponding source capture. The next command follows
the receipt of the preceding confirmation window. The horizontal axis
uses source frame time. Table~\ref{tab:feedback90-delay} gives elapsed
host-clock response times.}
\label{fig:feedback90-clock}\end{figure*}

\paragraph{State changes and readout errors.}
In the color-cue trials, the three scheduled videos depict the first opening,
but none triggers a follow-up. The second observer confirms all three first
openings and commands the shutter to descend. It misses the post-release
closure in the three resulting videos. Adding one development example of
that state allows both follow-ups in each of the three final scheduled
trials. All nine requested positions are visible. Eight meet the online
confirmation rule and two trials confirm the full cycle. In the remaining
trial, reopening is visible but the cue abstains, and the generated cargo
also changes shape. Across the three final unit-weight controls, the
shutter stays visually lowered after its first native release and no
follow-up is issued. The first opening has identical arriving reference
frames within each pair up to the first follow-up. Table~\ref{tab:feedback89-all}
includes both the development and final results.

\paragraph{Full output and delivery.}
We decode all 13,122 generated frames in the eighteen completed videos and
verify that their decoded pixels match the browser fragments. Replay of the
received commands reproduces every recorded native pose. Two launchers were
interrupted before model readiness or the first command. We repeat only
those two startups on the original physical GPU pairs and retain the
interrupted logs. These repeats complete the eighteen intended configurations.
For the final scheduled trials, warm decoded-file throughput is
19.31--20.33 FPS, and browser delivery is 18.03--19.23 callbacks per second.
Callback coverage ranges from 96.02\% to 97.81\%, with median frame ages
of 2.47--2.52 s. The eight qualified responses become visible after
3.89--4.52 s from native command receipt, with a median of 4.08 s. The
six-frame confirmation has a median delay of 4.32 s. These are single-scene
measurements for a motorized mechanism and a scene-specific observer.

\begin{table}[t]
\centering\small\setlength{\tabcolsep}{2.8pt}
\begin{tabular}{lrrrrr}
\toprule
Live branch & Src. $\uparrow$ & File $\uparrow$ & Callback $\uparrow$ & Med. $\downarrow$ & 95th $\downarrow$\\
\midrule
Metro (action) & 20.69 & 21.30 & 18.74 & 2.42 & 2.61\\
Metro (idle) & 20.90 & 21.39 & 19.19 & 2.40 & 2.48\\
Pendulum (action) & 23.80 & 24.53 & 21.63 & 2.40 & 2.43\\
Pendulum (idle) & 23.23 & 23.95 & 21.20 & 2.32 & 2.37\\
Interlock (action) & 19.70 & 19.97 & 18.31 & 2.49 & 2.60\\
Interlock (idle) & 18.83 & 18.66 & 17.13 & 2.58 & 2.71\\
\bottomrule
\end{tabular}
\caption{Online execution on two H800s: source, file and browser-callback FPS; median and 95th-percentile capture-to-callback age in seconds. Each run delivers 233 frames. Warm clocks omit 73 initial frames and include drain. Different worlds and branches are not ranked.}
\label{tab:online56}
\end{table}

\section{Matched controls across mechanisms}
\label{sec:serving92-appendix}

\paragraph{Interventions.}
The counterweight release lowers one end of a hinged platform through
native rigid-body contact. The robot raises a deformable sheet and releases
it over a sphere. The drainage gate lowers the water level in an analytic
area--volume model with rigid-body buoyancy. In the idle branch, the
platform remains level, the sphere remains uncovered and water continues
to cover the basin, respectively. The three mechanism pairs use identical
233-frame camera tracks. Before the first differing source frame, we
equalize the decoded RGB prefix of 36 frames to eliminate codec-only
differences. The initial appearance image, neutral prompt, resolution and
frame timebase are shared within each mechanism. At the final source
frame, the released platform tilts by $12.60^\circ$, compared with
$0.00^\circ$ in the idle branch. The cloth source records 186 vertices
above the cover object in the action branch and zero in idle. The analytic
water heights are 0.025 and 0.560~m in action and idle, respectively.
These native quantities establish the intended branch outcomes.

\paragraph{Matched sampling.}
Three fresh seeds cross the three LTX-2.5 reference weight policies and an
EdenLive 5B baseline in both branches. For LTX-2.5, the unit, constant and
scheduled settings use $(1,1,1)$, $(4,4,4)$ and $(4,4,1)$, respectively.
They share the checkpoint, target and decoder seeds, cache window,
sink, chunk size and two-H800 placement within each tuple of scene and
seed. EdenLive uses its released four-step causal pipeline on one H800.
Both methods receive the same RGB guide bytes in each branch and use
their native encoders and causal sampling. All reference frames are
supplied as files at $960\times544$, 24~FPS, and 233 frames per clip.
This protocol tests rendering of supplied simulator consequences.

\paragraph{Visible-state assessment.}
An author-side assessor inspects sheets with the renderer, seed and
branch masked. At frames 24, 192, 216 and 232, the assessor marks the
recognizable initial state, the source-defined changed state, another
visible state, or an unobservable state. The paired criterion requires
both clips to show the initial state at frame 24. The action clip must
show the expected change and the idle clip must retain the initial state
at all three later frames. For the counterweight this means the same
load contacts the tilted platform; for cloth, the same sheet drapes
over the original sphere; for drainage, the basin floor becomes exposed.
Occlusion, disappearing objects and incorrect visible configurations
cannot pass. The four sampled observations assess initial state and
persistence at those times. Table~\ref{tab:serving92-detail} lists all
mechanism and renderer counts.

\begin{table*}[t]
\centering\small
\begin{tabular}{llrrrrr}
\toprule
Scene & Renderer & Paired $\uparrow$ & Action $\uparrow$ & Idle $\uparrow$ & Initial $\uparrow$ & Unobservable $\downarrow$\\
\midrule
Counterweight & Unit weight & 3 & 3 & 3 & 6 & 0\\
 & Constant weight & 3 & 3 & 3 & 6 & 0\\
 & Step schedule (ours) & 3 & 3 & 3 & 6 & 0\\
 & EdenLive 5B & 3 & 3 & 3 & 6 & 0\\
\midrule
Robotic cloth & Unit weight & \underline{1} & \underline{1} & 3 & 6 & 0\\
 & Constant weight & \textbf{3} & \textbf{3} & 3 & 6 & 0\\
 & Step schedule (ours) & \textbf{3} & \textbf{3} & 3 & 6 & 0\\
 & EdenLive 5B & 0 & 0 & 3 & 6 & 0\\
\midrule
Drainage & Unit weight & 0 & 0 & 3 & 6 & 0\\
 & Constant weight & 0 & 0 & 3 & 6 & 0\\
 & Step schedule (ours) & 0 & 0 & 3 & 6 & 0\\
 & EdenLive 5B & 0 & 0 & 3 & 6 & 0\\
\bottomrule
\end{tabular}
\caption{Outcome counts for matched action and idle clips. Each renderer has three pairs per scene.
Action and Idle count clips passing both the initial and late checks. Initial counts recognizable
initial states among six clips. Unobservable counts uncertain frame grades among 24 inspected
frames. Bold and underlined values mark the best and second distinct values within each scene.}
\label{tab:serving92-detail}
\end{table*}

\paragraph{Observed trends and execution.}
All 72 clips pass complete decoding and timestamp verification. A
pre-generation interruption is recovered once on the original GPU pair
and with the same seed. All four renderers depict the counterweight
displacement and preserve the idle outcomes. Cloth realization
distinguishes the profiles. The scheduled and constant weights both
pass all three cloth pairs, while the unit weight passes one and EdenLive
passes none. The drainage renderings retain the water surface after the
source basin is exposed. Median warm LTX file rates across these guides
are 25.81 FPS for unit, 24.66 for constant and 25.03 for scheduled weights.
Cold process wall times are 78.50, 78.86 and 78.95~s, respectively.
EdenLive's cold process median is 44.83~s on one H800. This launch-to-exit
measurement covers setup and offline rendering under each native profile.

\paragraph{Secondary assessment.}
We calibrate a fixed Qwen3.6-27B judge on the eight native source frames
per scene, using the same rubric. It identifies all eight counterweight
states correctly. Its cloth answers miss three covered states, and its
drainage answers misclassify the four idle states. The counterweight
scene therefore supplies the model-judge sensitivity check. The judge
agrees with the author-side grades on 23 of 24 generated clips and
differs on the last frame of one constant-weight idle clip. The
primary grades remain those recorded before joining the clip labels
to the method and branch.

\begin{figure*}[!tp]
\centering
\includegraphics[width=\textwidth]{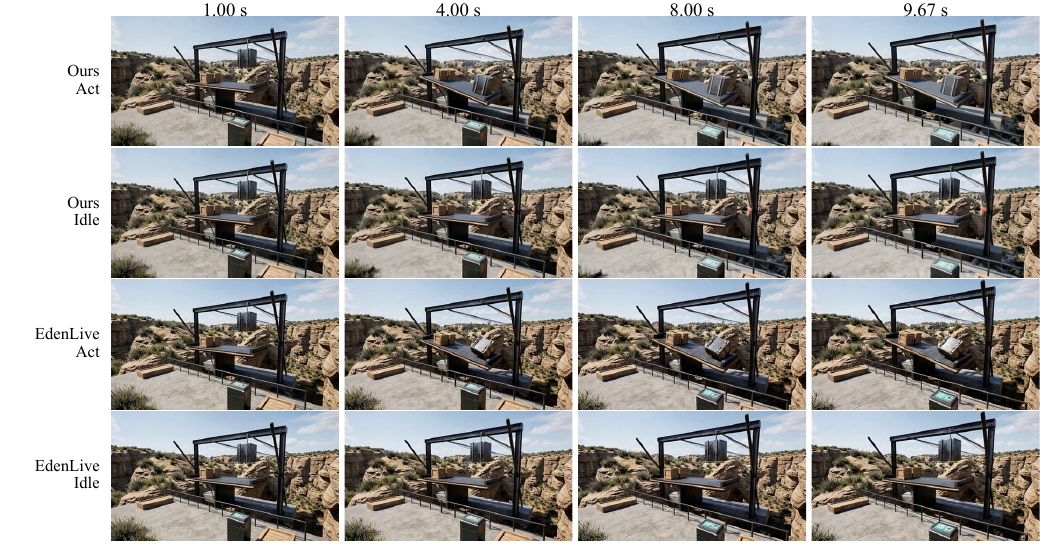}
\caption{Rigid-body consequence on the fixed middle seed. Full frames from
the action and idle branches use matched supplied guides between methods
and the same sampling times. The native action drops the load onto the
right side of the platform.}
\end{figure*}

\begin{figure*}[!tp]
\centering
\includegraphics[width=\textwidth]{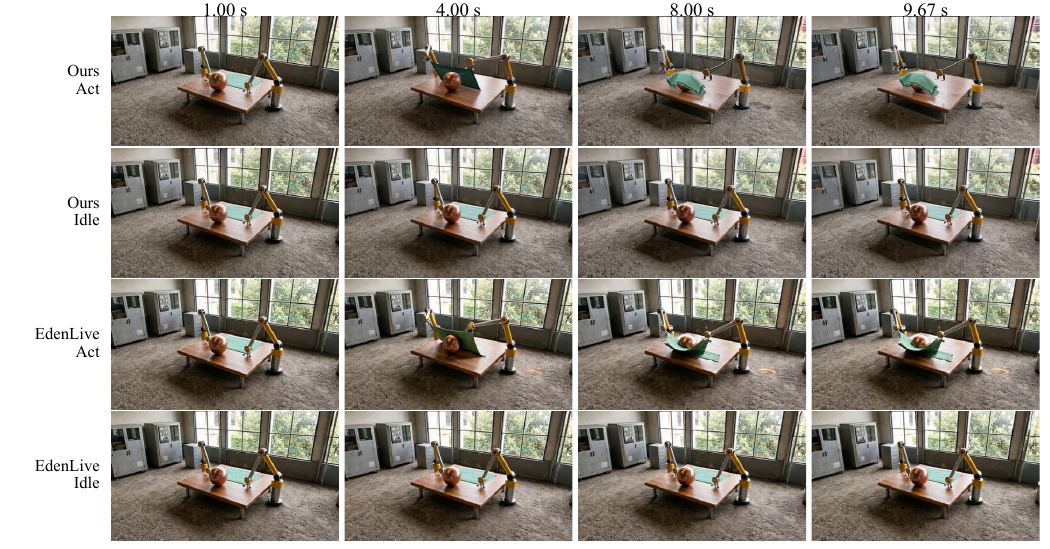}
\caption{Robotic cloth consequence on the fixed middle seed. After pickup
and release, the native sheet covers the sphere; the idle sphere remains
uncovered. Columns include the initial state, lift interval and two
late observations.}
\end{figure*}

\begin{figure*}[!tp]
\centering
\includegraphics[width=\textwidth]{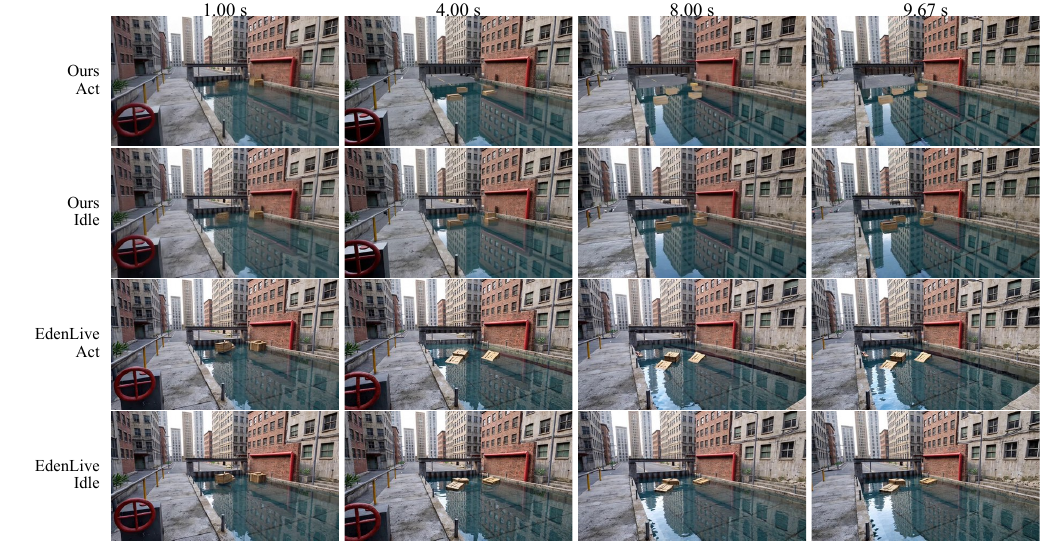}
\caption{Drainage consequence on the fixed middle seed. Exposed pavers and
resting crates distinguish the native action branch from the submerged
idle branch. These images retain failures when the renderer loses the
water state or its aftermath.}
\end{figure*}

\section{Response intervals in the online freight bay}
\label{sec:feedback-clock92}

\begin{figure*}[!tp]
\centering
\includegraphics[width=\textwidth]{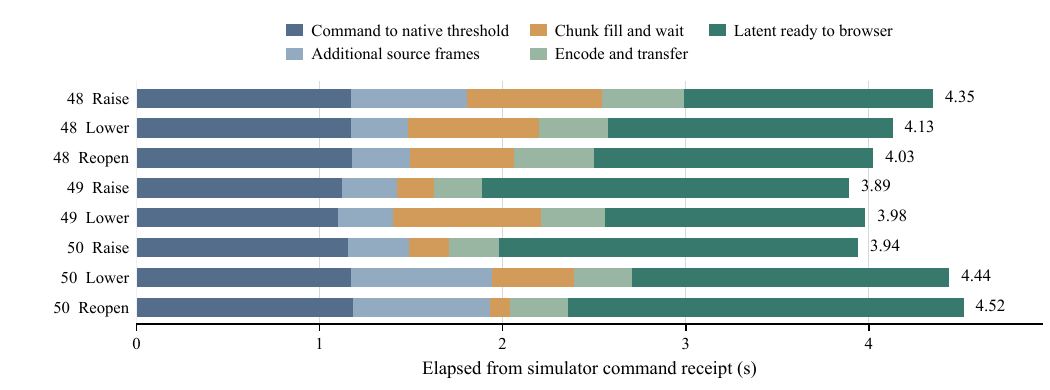}
\caption{Host-clock intervals for the eight verified responses. End
labels are the total seconds from simulator command receipt to the
first presented frame of the verified response window.}
\end{figure*}

The action clock starts when the simulator receives the command. The
first two intervals reach the first capture at the target shutter
height, then the later capture corresponding to the first verified
displayed frame. The next intervals reach the start of guide encoding
and receipt of the resulting latent by the renderer. The remaining
interval covers denoising, decoding and delivery to the presentation
callback. The respective medians are 1.17, 0.33, 0.51, 0.34 and 1.65
seconds. The median total is 4.08 seconds. The bars sum exactly within
each response and expose both the native actuator travel and the time
spent between the corresponding capture and display.

\section{Paired simulator views during online rendering}
\label{sec:live97}

\paragraph{Arriving inputs.}
We run two native instances, applying the command only to the factual instance. They share every camera pose and emit the same view until the command. The actuated observation pane uses a pre-cut brittle rule triggered by Rapier contact. The courtyard uses an area--volume drainage law with rigid-body buoyancy. Each scene has two new seeds and command times. After the first nine frames initialize the system, the remaining frames and the command arrive during inference. All render modes use the same simulator workload and factual view.

\paragraph{Conditional reference encoding.}
Two CPU browser processes capture $360\times204$ material renders at the same simulator time. Each committed packet contains both images and the native state. The factual encoder operates on a bounded context and resizes to $960\times544$. Only a nonzero projected update schedules the idle VAE encode, on the decoder device. We compare absolute blending at weight $0.55$ and differences at $0.275$ at the same third denoising step. An idle run tests the difference implementation on the initial state with no update.

\paragraph{Observation and delivery.}
We score persistent consequences at frames 192, 216 and 232 with method and seed labels hidden. Opening and fragments qualify the pane response. Exposed paving and crate contact qualify drainage. For action passes we measure elapsed time from the native command receipt to the host receipt of the first qualifying browser callback on the eight-frame sampling grid. We assemble evaluation videos with unchanged packets from the original delivered fragments and verify all decoded frame hashes. Warm file rate spans publications 4 to 14 and browser rate counts presented frames from index 73 onward.

\begin{table*}[!tp]

\centering\small

\begin{tabular}{llrrrrr}

\toprule

World & Update & State $\uparrow$ & Coarse $\downarrow$ & File FPS $\uparrow$ & Browser FPS $\uparrow$ & Visible delay (s) $\downarrow$\\

\midrule

Observation room & Original student & \underline{0 of 2} & \textbf{0 of 2} & \underline{17.58} & \underline{15.85} & ---\\

Observation room & Absolute update & \textbf{2 of 2} & \underline{2 of 2} & \textbf{17.59} & \textbf{16.63} & \textbf{6.12}\\

Observation room & Latent difference & \textbf{2 of 2} & \textbf{0 of 2} & 15.83 & 14.97 & \underline{10.71}\\

Observation room & No action & 2 of 2 & 0 of 2 & 20.32 & 17.14 & ---\\

\midrule

Drainage courtyard & Original student & \underline{0 of 2} & \textbf{0 of 2} & \underline{22.46} & \underline{18.17} & ---\\

Drainage courtyard & Absolute update & \textbf{2 of 2} & \underline{2 of 2} & \textbf{24.08} & \textbf{19.29} & 9.31\\

Drainage courtyard & Latent difference & \underline{0 of 2} & \textbf{0 of 2} & 20.14 & 16.77 & ---\\

Drainage courtyard & No action & 2 of 2 & 0 of 2 & 24.33 & 18.95 & ---\\

\bottomrule

\end{tabular}

\caption{Arriving-input runs at two seeds and command times per scene. State and coarse columns count persistent consequences and obvious material transfer. Idle state passes retain the initial appearance. File and browser measures use warm presentation. Visible delay is a median over verified action responses. Ranks compare the three action rows per scene.}

\label{tab:live97}

\end{table*}

\paragraph{Observed states.}

The difference retains texture but delays visible fracture. In the drainage runs it leaves a reflective surface. Absolute guidance exposes the paving and transfers coarse material (Table~\ref{tab:live97}).

\paragraph{Timing.}

The absolute update reaches the first checked observation after 6.12 seconds from command delivery and 4.11 seconds from native fracture. The latent difference reaches the first checked observation after 10.71 seconds from command delivery and 8.65 seconds from native fracture.

In matched pane trials, the difference renders qualify at frames 176 and 192, versus 112 and 120 for the absolute update. The median additional wait to capture the qualifying frame is 3.61 s and its additional observation age is 0.98 s. The extra idle preparation, including JPEG read and VAE encoding, takes a median 418.71 ms over 28 active blocks. For the two fracture difference runs, browser throughput is 14.50 to 15.44 FPS. Factual encoding takes a median 375.64 ms per non-initial block in those runs.

\paragraph{Matched inputs.}

Stored factual and idle guidance are exact across each set of action variants. The independent idle controls match the native idle states. In drainage, corresponding counterfactual and independent idle images differ by 0.027 to 0.032 mean 8-bit RGB levels after the actuation time.

\begin{figure*}[!tp]
\centering
\includegraphics[width=\textwidth]{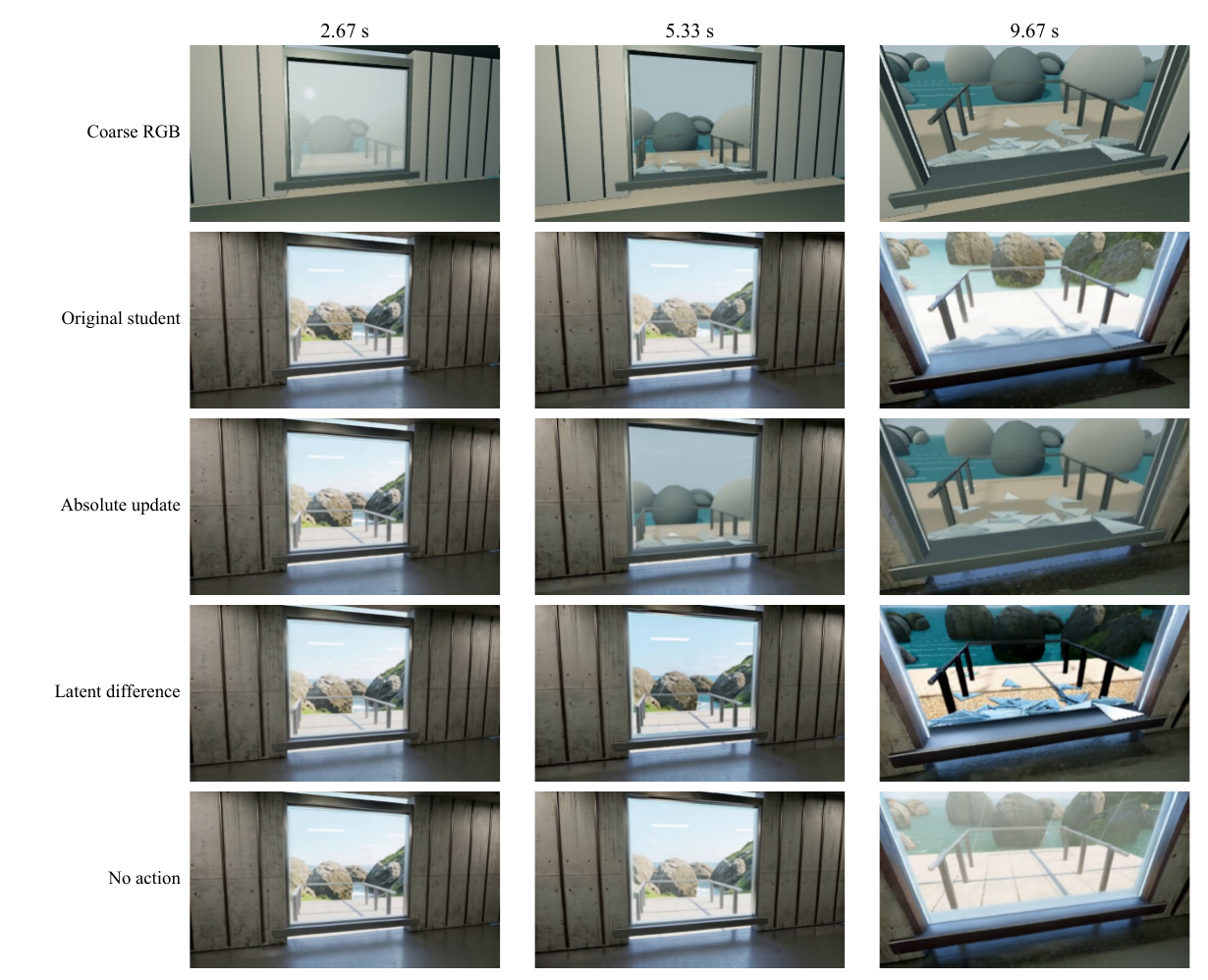}
\caption{Arriving views at the coastal observation room. The pane starts intact. The same input moves the native actuator in all action runs. Both the texture and fragments are visible in the last difference rendering. The no-action run retains the pane. Generated panels are decoded from browser-delivered fragments.}
\label{fig:live97pane}
\end{figure*}

\begin{figure*}[!tp]
\centering
\includegraphics[width=\textwidth]{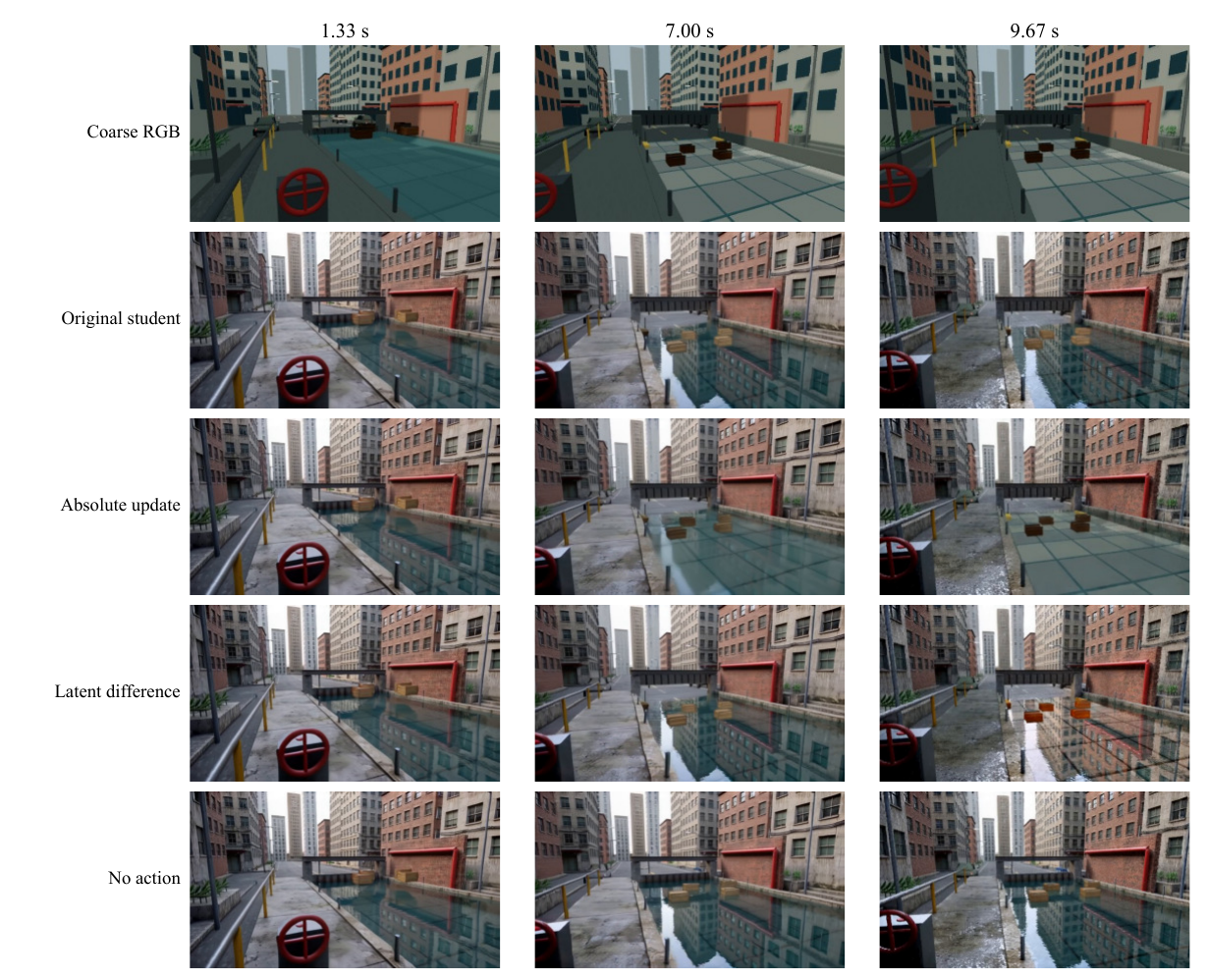}
\caption{Arrival-driven drainage in the courtyard. The simulator exposes the stone floor, and the absolute renderer reproduces the exposed paving and grounded crates with visible coarse appearance. The difference renderer retains a reflective basin surface.}
\label{fig:live97drain}
\end{figure*}

\section{Action selection from live video}
\label{sec:feedback-branch107}

\paragraph{Blinded actuator intervention.}
The freight scene contains a two-console gate. One input arms the interlock at
frame 41. At frame 121 the other client transmits an opening request. The
actuator applies or withholds it. Both commands arrive after the model has
initialized from nine frames. Four held-out denoising seeds cross both
actuator outcomes and both observation policies, giving sixteen streams of
601 source frames at $960\times544$. The appearance anchor, prompt, simulator,
camera, renderer and GPU pair are held fixed within each seed. The request
starts a new latent block. All 121 preceding RGB guide captures are
byte-identical within each matched actuator comparison. The observer never
receives the actuator assignment or the native shutter height.

\paragraph{Observation policy.}
For current-frame control, the same fixed shutter detector reads Chromium's
presented pixels. Once at least 45 source frames have elapsed after the
request, the controller accepts the first six consecutive frames that agree
on a raised or lowered state. It closes a raised gate and retries a lowered
gate. The control policy waits for the same post-request presentation
window but decides from six earlier frames that were already displayed
before the request. Both policies have a 9 s wall-clock deadline. A trial
with insufficient evidence within the deadline issues no command.
Comparison of image hashes verifies the same coarse RGB history for both
policies up to the earlier follow-up.

\begin{table*}[!tp]
\centering\small
\begin{tabular}{lrrrr}\toprule
Presented frames used & Correct $\uparrow$ & Incorrect $\downarrow$ & Abstained $\downarrow$ & Native goals $\uparrow$\\
\midrule
Current frames & \textbf{5} & \textbf{0} & \underline{3} & \textbf{5} \\
Pre-request frames & \underline{4} & \underline{4} & \textbf{0} & \underline{4} \\
\bottomrule\end{tabular}
\caption{Eight decisions per policy, with four delivered and four withheld
opening requests. A native goal requires a correct follow-up and the
requested shutter height throughout the final two seconds. Bold and
underlining indicate the highest and second-highest ranks by metric.}
\label{tab:feedback-branch107-summary}
\end{table*}

\paragraph{Audit and results.}
Replay reproduces the native poses exactly. We remux the delivered fragments
and verify all decoded frames against the original browser packets.
Current and pre-request images yield 5 and 4 correct decisions,
respectively (Table~\ref{tab:feedback-branch107-summary}). The former issues
0 incorrect commands and abstains 3 times. The latter issues
4 incorrect commands. The current-frame trials yield
1 complete visible loops. A visible loop requires six
native-agreeing frames within 9 s of the follow-up, with both observations
also passing full-frame inspection of the shutter and its supports.
After the deadline, a native-agreeing classifier window appears in 3 abstaining trials at 11.61--20.00 s. Median warm browser delivery is 17.67 FPS
with current frames and 17.63 FPS with pre-request frames.
Decision latencies include shutter travel, frame capture, denoising,
decoding and browser presentation. They use the initial request as the
decision clock origin. The matched replay tests a single shutter and
one frozen image classifier.

\begin{table*}[!tp]
\centering\small
\begin{tabular}{rl lr lr}\toprule
& & \multicolumn{2}{c}{Current frames} & \multicolumn{2}{c}{Pre-request frames}\\
Seed & Opening request & Follow-up & Latency (s) $\downarrow$ & Follow-up & Latency (s) $\downarrow$\\
\midrule
61 & Delivered & Abstain & \textemdash & Retry (wrong) & 5.52 \\
62 & Delivered & Close & 8.14 & Retry (wrong) & 5.59 \\
63 & Delivered & Abstain & \textemdash & Retry (wrong) & 5.54 \\
64 & Delivered & Abstain & \textemdash & Retry (wrong) & 5.49 \\
61 & Withheld & Retry & 5.75 & Retry & 5.48 \\
62 & Withheld & Retry & 5.75 & Retry & 5.21 \\
63 & Withheld & Retry & 5.52 & Retry & 5.32 \\
64 & Withheld & Retry & 5.40 & Retry & 5.34 \\
\bottomrule\end{tabular}
\caption{Branch outcomes for all held-out runs. Latency runs from the
first request to the follow-up command. A dash indicates that the
controller abstained.}
\label{tab:feedback-branch107-trials}
\end{table*}

\begin{figure*}[!tp]
\centering
\includegraphics[width=\textwidth]{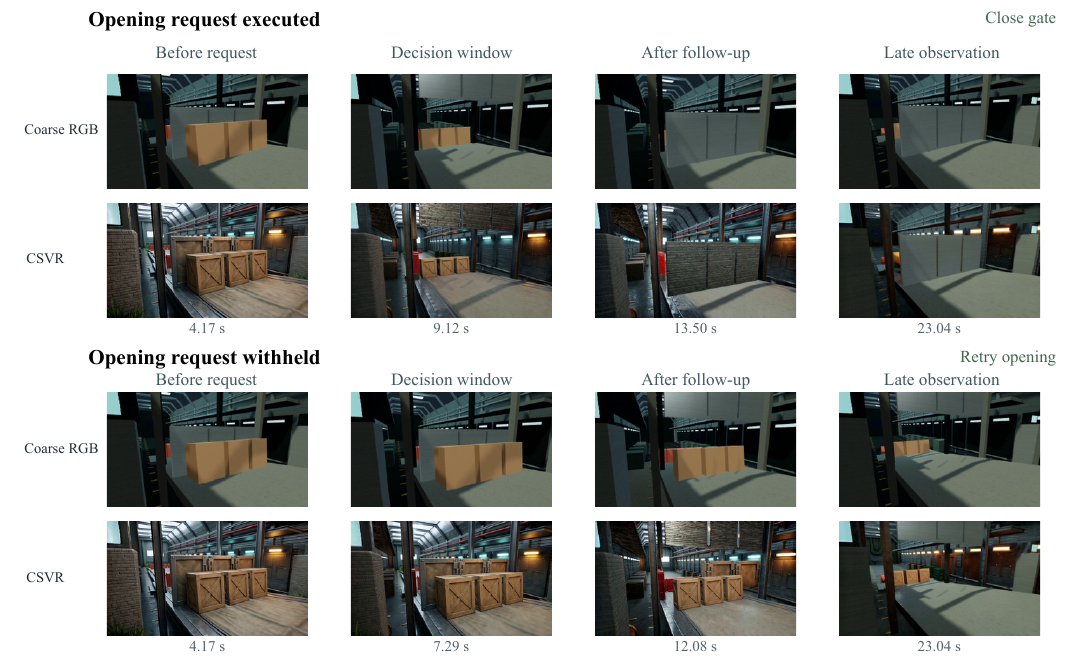}
\caption{Paired outcomes for the seed with a verified video feedback loop.
Each panel aligns the coarse observations and generated frames on the
source clock. Decisions are timed from their actual browser presentation.}
\label{fig:feedback-branch107}
\end{figure*}

\section{Calibration of the visual observer}
\label{sec:observer-calibration108}

\paragraph{Diagnosis.}
The observation deadline depends on what the display shows and what its
observer can recognize. In the three abstaining opening trials in
Sec.~\ref{sec:feedback-branch107}, multiple generated frames already show
an elevated panel before the deadline. The fixed detector assigns those
frames a score inside its abstention band. The panel's tone and apparent
contrast change between videos. We use a prefix measurement to align the
detector score with the initial appearance in each stream.

\paragraph{Causal score centering.}
Let $q(\hat x_i)$ be the fixed overhead structure score of a presented
frame at source index $i$. A causal prefix uses the displayed frames
generated from source indices 25 through 80. When at least 32 of those
frames are available and their median score qualifies as lowered under the
original detector, let $b$ be their median score. The centered score is
\begin{equation}
 r_t=q(\hat x_t)-b ,
\end{equation}
where $t$ is the displayed frame's source index. The new classifier reports
raised above 0.456 and lowered below 0.404,
with abstention between the thresholds. We select these thresholds from the
worst seed-wise 95th percentile of lowered intervals and 5th percentile of
raised intervals in the preceding eight current-frame trials. The center
half of their gap defines the abstention interval. Each stream initializes
with a lowered shutter. Six consecutive confident observations are required
for the follow-up. Both observers use the same thresholded safety deadline
of 9 s after a request.

\paragraph{Held-out trials.}
Four fresh seeds vary the first request among source frames 121, 137, 153
and 169. We cross the two observer policies with delivered and withheld
requests. Each comparison shares the same renderer, prompt, anchor, camera
and GPU pair. The incoming RGB captures are byte-identical through the
frame before the first follow-up of either run. The closed reference uses
only images with source indices before the request. Their actual browser
receipts also precede the observations used for the follow-up.

\paragraph{Results.}
The fixed and centered observers issue 6 and 8
correct commands across eight cases each
(Table~\ref{tab:observer-calibration108-summary}). Centering adds 2
correct decisions and loses 0 in matched comparisons. Among 6 trials with two correct decisions, the median time change is +0.05 s. 
The corresponding complete visible loops number 6
and 7. Native replay verifies the selected action
and the endpoint. The same two score screens locate candidate endpoints
for both policies. Full-frame inspection checks the shutter position and
its supports before the command and after the response.

Separately rendered prefixes differ by 2.04--2.25 levels in mean absolute
8-bit YUV value. To measure the observer's effect on the same pixels,
we apply both rules to the two fixed-policy timeout traces. The centered
rule finds a six-frame raised cue at 5.24--5.44 s.
The fixed rule abstains on those same observations. The controlled scene
starts with a known lowered gate and uses a scene-specific score.

\begin{table*}[!tp]
\centering\small
\begin{tabular}{lrrrr}\toprule
Observer & Correct $\uparrow$ & Incorrect $\downarrow$ &
Abstained $\downarrow$ & Visible loops $\uparrow$\\\midrule
Fixed threshold & \underline{6} & \textbf{0} & \underline{2} & \underline{6} \\
Prefix-centered threshold & \textbf{8} & \textbf{0} & \textbf{0} & \textbf{7} \\
\bottomrule\end{tabular}
\caption{Fresh online decisions under matched actuator outcomes. The deadline
applies to each command. A visible loop also requires the generated view to
confirm the resulting shutter position. Bold and underlined values mark
the best and second-best result in each column.}
\label{tab:observer-calibration108-summary}
\end{table*}

\begin{table*}[!tp]
\centering\small
\begin{tabular}{rrl lr lr}\toprule
& & & \multicolumn{2}{c}{Fixed threshold} & \multicolumn{2}{c}{Prefix-centered threshold}\\
Seed & Request frame & Actuator outcome & Follow-up & Time (s) $\downarrow$ &
Follow-up & Time (s) $\downarrow$\\\midrule
71 & 121 & Delivered & Abstain & \textemdash & Close & 5.44 \\
71 & 121 & Withheld & Retry & 6.25 & Retry & 6.57 \\
72 & 137 & Delivered & Abstain & \textemdash & Close & 5.19 \\
72 & 137 & Withheld & Retry & 5.45 & Retry & 5.54 \\
73 & 153 & Delivered & Close & 5.44 & Close & 5.41 \\
73 & 153 & Withheld & Retry & 5.40 & Retry & 5.44 \\
74 & 169 & Delivered & Close & 5.18 & Close & 5.24 \\
74 & 169 & Withheld & Retry & 5.33 & Retry & 5.29 \\
\bottomrule\end{tabular}
\caption{Every decision in the matched study. Time runs from the first
request to the follow-up command. The two observers can produce different
simulation trajectories after a follow-up.}
\label{tab:observer-calibration108-trials}
\end{table*}

\begin{figure*}[!tp]
\centering
\includegraphics[width=\textwidth]{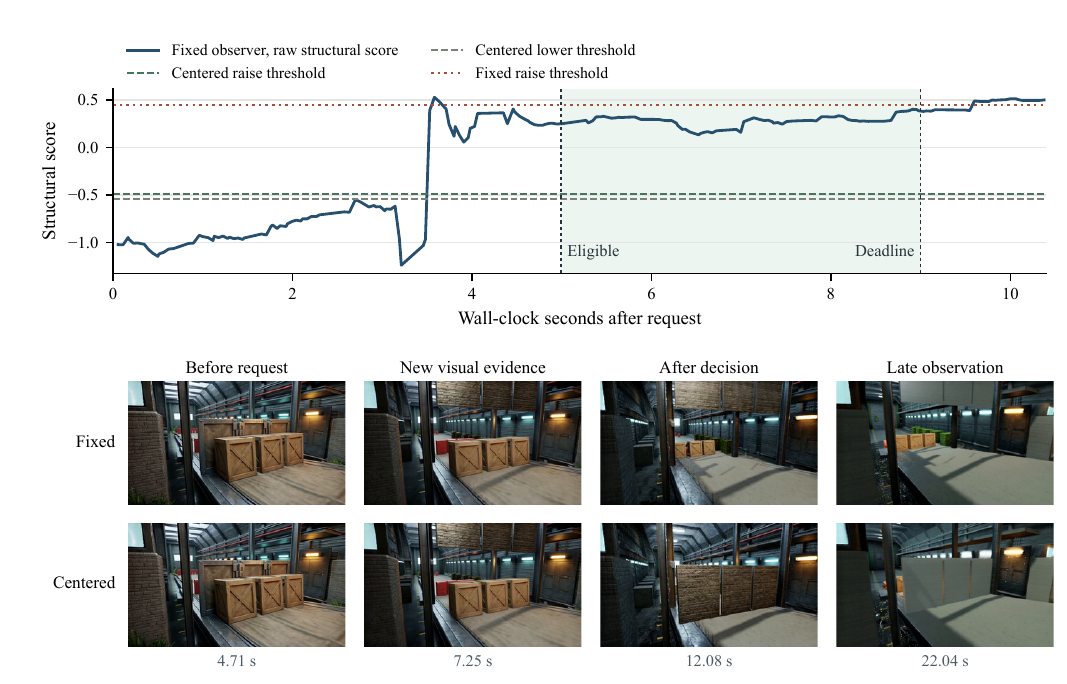}
\caption{Identical incoming state before the first follow-up, two observer policies. The graph plots the raw score from the fixed-policy
stream and locates both decision thresholds on its score scale. The image
rows are matched by source-frame index. The displayed video later diverges
when the simulated inputs diverge.}
\label{fig:observer-calibration108}
\end{figure*}

\section{Sustained neural rendering under independently paced input}
\label{sec:pacing138}
\paragraph{Protocol.}
Both renderers receive the same JPEG stream, initial image and prompt
for each four-trial rate and method group. The two mechanisms are an
oscillating pendulum and two growing sand piles. Two seeds are used in
each scene, with serial runs and counterbalanced order within each pair
on the same physical H800. Nine initial frames prime the system. After
the model-ready flag an independent monotonic process releases 720
remaining frames at 20 or 24 FPS. Playback uses a 24 FPS timebase. Each
model receives frames only as they are published. CSVR outputs
16-frame chunks and EdenLive 12 after their nine-frame initial packets.
For both methods the newest required source frame is the final frame of
each packet. Across 16 runs, every packet and all 729 frame indices per
run reach the browser.

\begin{figure*}[!tp]
\centering
\includegraphics[width=0.98\linewidth]{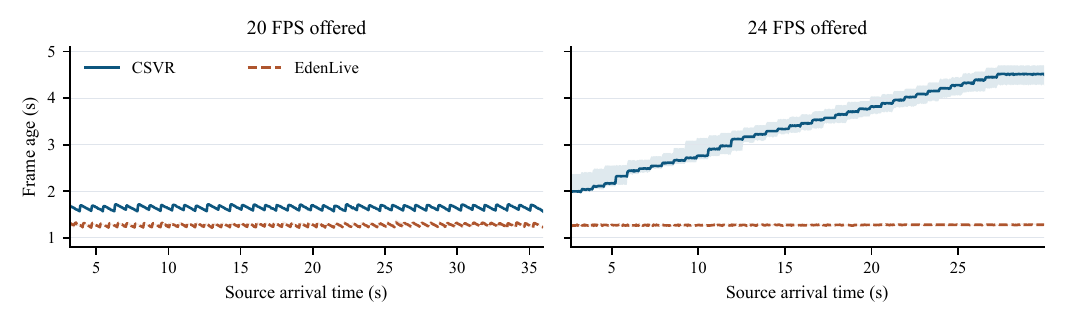}\par

\caption{Frame age from paced source publication to acknowledged Chromium
callback. Lines show the pointwise median over four runs. Bands span the
individual runs. Horizontal axes count source arrivals.}
\label{fig:clock138}
\end{figure*}

\begin{table*}[!tp]
\centering\small
\setlength{\tabcolsep}{6pt}
\begin{tabular}{rlrrrrrr}
\toprule
Input FPS & Renderer & FPS $\uparrow$ & Age $\downarrow$ & P95 $\downarrow$ &
Drift & Final age $\downarrow$ & Peak backlog $\downarrow$\\
\midrule
20 & CSVR & \textbf{20.08} & \underline{1.65} & \underline{1.70} & +0.01 & 1.57 & 3 \\
 & EdenLive & \underline{20.06} & \textbf{1.29} & \textbf{1.32} & -0.00 & 1.22 & 0 \\
24 & CSVR & \underline{22.09} & \underline{3.46} & \underline{4.52} & +2.36 & 4.51 & 67 \\
 & EdenLive & \textbf{23.99} & \textbf{1.28} & \textbf{1.29} & +0.01 & 1.28 & 1 \\
\bottomrule
\end{tabular}

\caption{Medians of four trial-level measurements. Ages and signed drift
are in seconds. Final age refers to frame 728. Peak backlog counts arrived source frames newer than
the last source frame of the block when its generation input is acquired.}
\label{tab:pacing138}
\end{table*}

\paragraph{Overload behavior.}
CSVR acquires a guide when its latent reaches the generator. EdenLive
acquires a guide when the sampled condition is available. At 24 FPS,
CSVR's peak source backlog has a median of 67 frames.
At 20 FPS the corresponding median is 3. Both deliver in order.
They retain pending source frames on overload and drain after input stops.
The latent queue is bounded independently of the waiting source files.
We measure drift as the change in median age between indices 73--104
and 695--726. At 24 FPS the paired drift gap is
2.36 s across four pairs (range 2.27--2.53 s).

\paragraph{Reproducing the timing measures.}
We align each source arrival, packet and presentation callback by
frame index. Control receipts record the next decision. This separates
the interval between frames at the browser from the time elapsed since
the underlying state was observed. Section~\ref{sec:data-audit}
describes the training index and the limits of the overlap checks.

\section{Concealed outcomes in three live worlds}
\label{sec:feedback138}
\paragraph{Control task.}
A request may apply or be withheld without informing the controller.
At a coastal window it triggers a ram, in a courtyard it releases
a sluice, and in a forest it opens a gate. A correct continuation passes
an applied request. A correct retry executes a withheld request. Success
requires the intended native outcome and at least 0.43 m of follow-up
camera travel. Both renderers use one H800. Commands can first arrive
at frame 52, 64 or 92, with three applied and three withheld trials per
world, plus an idle trial. Runs in each matched block share a physical
H800, prompt, appearance and seed. The 21 of 21 audited paired
prefixes before the first request or throughout idle are byte-identical.
After the second command, trajectories reflect each controller's decision.
The native RGB control uses the middle request frame and both dispositions.

\paragraph{Decision rule and deadline.}
Each observer sees only the presented video. From native development
examples we freeze 192 pixels with the greatest state contrast. Each run
centers the templates on its first closed video prefix. After the
mechanism-specific settling interval, six consecutive acknowledged
frames with the same confident classification trigger one follow-up.
The host deadline is 9 s after the request. An untriggered policy abstains.
The three settling intervals are 27, 132 and 42 source frames, respectively.
The source attempts 20 FPS on a fixed 24 FPS timebase. Forest capture
arrives slower. Limited source cadence also delays the native observer.

\begin{table*}[!tp]
\centering\small
\setlength{\tabcolsep}{5pt}
\begin{tabular}{llrrrrrr}
\toprule
World & Renderer & Applied $\uparrow$ & Withheld $\uparrow$ &
Wrong $\downarrow$ & Incomplete $\downarrow$ & Abstain $\downarrow$ & Input FPS\\
\midrule
Window & Native RGB & 1 of 1 & 1 of 1 & 0 & 0 & 0 & 20.03 \\
 & CSVR & 0 of 3 & 3 of 3 & 3 & 0 & 0 & 20.04 \\
 & EdenLive & 0 of 3 & 3 of 3 & 3 & 0 & 0 & 20.04 \\
Drain & Native RGB & 1 of 1 & 1 of 1 & 0 & 0 & 0 & 20.01 \\
 & CSVR & 0 of 3 & 3 of 3 & 3 & 0 & 0 & 20.01 \\
 & EdenLive & 0 of 3 & 3 of 3 & 3 & 0 & 0 & 19.96 \\
Forest gate & Native RGB & 0 of 1 & 0 of 1 & 0 & 0 & 2 & 4.13 \\
 & CSVR & 0 of 3 & 0 of 3 & 0 & 0 & 6 & 3.84 \\
 & EdenLive & 0 of 3 & 0 of 3 & 0 & 0 & 6 & 3.75 \\
\bottomrule
\end{tabular}

\caption{Task completion by initial actuator disposition. Wrong decisions,
correct decisions without native completion, and abstentions are distinct.
Input FPS is the median over active trials. Idle trials are reported
separately.}
\label{tab:feedback138}
\end{table*}

\paragraph{Visual diagnosis.}
Two AI readers independently assess masked frames from each neural
run. They see a closed prelude, the decision cue, and a late frame.
For an abstention the cue is the latest eligible callback by the deadline,
with missing cues marked separately. Both readers must identify the
expected state. An applied request produces a recognizable cue in
0 of nine CSVR and 3 of nine EdenLive trials.
For each renderer, three forest trials have no eligible cue before
the deadline. After withheld requests, both readers identify the
unchanged state in 6 of nine trials per renderer.
CSVR's applied branches expose a state-rendering failure in this
cohort. In some EdenLive trials a visible cue is present and the
RGB template reader still chooses to retry.

\paragraph{Sampling budget at fixed load.}
Four paired scene--seed blocks share one H800 at 24 offered FPS.
The two-step profile uses the released two-step sigma grid and weights
$(4,1)$. The three-step profile uses $(4,4,1)$. All eight streams present
729 frame indices. We retain the pendulum detector and measure sand
silhouettes with a luminance threshold calibrated on two native
initial-frame patches. Its repeated-native-frame control scores 72.88\% IoU.

\begin{table*}[!tp]
\centering\small
\setlength{\tabcolsep}{5pt}
\begin{tabular}{rrrrrrrr}
\toprule
Steps & FPS $\uparrow$ & Age (s) $\downarrow$ & Final age (s) $\downarrow$ &
Drift (s) & Bob error $\downarrow$ & Coverage $\uparrow$ & Pile IoU $\uparrow$\\
\midrule
2 & \textbf{24.01} & \textbf{1.62} & \textbf{1.61} & +0.00 & \underline{1.44} & \textbf{100.00} & \textbf{95.90} \\
3 & \underline{21.94} & \underline{3.61} & \underline{4.77} & +2.54 & \textbf{1.14} & \textbf{100.00} & \underline{80.01} \\
\bottomrule
\end{tabular}

\caption{One-H800 sampling budgets at 24 offered FPS. Timing columns show
medians over four runs. Age is the within-run median over frames 73--728. Final age uses frame 728 alone. Bob error is in pixels, coverage is the worst
detected share and IoU is in percent.}
\label{tab:budget138}
\end{table*}

\section{Motion-triggered feedback under a fixed input cadence}
\label{sec:motion-live138}
\paragraph{Mechanisms.}
Two executable rigs test whether visible motion resolves a concealed
actuator outcome. One releases two pendulums initially held at opposite
angles. A velocity Verlet integrator applies gravity to fixed-length rods.
The other releases a sphere on a sloped track. Its longitudinal acceleration
uses the rolling-without-slip factor $5/7$, and a stop limits travel.
A correct continuation applies a brake after release. A correct retry
releases a held object. The program logs brake or release and moves an
inspection camera after an accepted follow-up. We test each disposition
at two command indices and with new noise seeds. These two diagnostic
rigs make the relevant object visible on the first view.

\paragraph{Video-only policy.}
Each controlled world presents shaded RGB at a requested 24 FPS. The
browser computes blue-object centroids from its own displayed pixels.
The mean at indices 40--50 defines the held position. A displacement
of at least five pixels on the $96\times54$ observer grid indicates release.
Within 1.4 pixels indicates held. The controller waits 30 source frames
after the request and issues a follow-up after six acknowledged frames
agree, within 9 s. The same readout runs on native RGB, both CSVR
budgets and EdenLive. Each renderer uses one H800, with placement matched
within each block. Both fixed-action controls execute on fresh native
states at 96 source frames after the request. Each completes four of the
eight tasks.

\begin{table*}[!tp]
\centering\small
\setlength{\tabcolsep}{5pt}
\begin{tabular}{lrrrrrrrr}
\toprule
Video source & Applied $\uparrow$ & Withheld $\uparrow$ & Wrong $\downarrow$ & Abstain $\downarrow$ &
FPS $\uparrow$ & Age $\downarrow$ & P95 $\downarrow$ & Confirm $\downarrow$\\
\midrule
Native RGB & 4 of 4 & 4 of 4 & 0 & 0 & 23.99 & 0.87 & 0.88 & 2.33 \\
CSVR, two steps & 4 of 4 & 4 of 4 & 0 & 0 & 24.01 & 1.53 & 1.54 & 3.01 \\
CSVR, three steps & 4 of 4 & 4 of 4 & 0 & 0 & 22.00 & 2.76 & 3.39 & 3.69 \\
EdenLive & 4 of 4 & 4 of 4 & 0 & 0 & 23.99 & 1.29 & 1.31 & 2.76 \\
\bottomrule
\end{tabular}

\caption{Eight controlled requests per renderer. Frame age starts at
source publication. Confirmation times start at the command and end with
the last callback in the six-frame decision window, over completed tasks.
Timing columns give run medians, in seconds except FPS.}
\label{tab:motion-live138}
\end{table*}

\paragraph{Interpretation.}
The two-step stream presents 3,518 of
3,528 indices. It receives 24.01
FPS in the monitored runs. A successful follow-up changes the native
brake or release state and completes the camera movement. The centroid
observer tests these two high-visibility fixtures. It uses object cue
calibration supplied by the task design.
For the two-step profile, the same displacement rule agrees with native
pixels throughout the decision window in 8 of
eight requests. Over the last 72 source indices, the median per-run
centroid error is 0.17 pixels on the observer
grid, with 144 of 144 sampled pairs detected.
Two rolling trials contribute late errors of 22.91 and 26.27 pixels.
Blue-object duplication after the inspection camera translates shifts
the detected center away from the native single-object position.

\paragraph{Complex scenes.}
In the initial multiworld runs, low capture cadence prevents eligibility
in the forest. Baking distant static geometry at the decision viewpoint
raises median capture to 10.12 FPS in a new eight-run pilot.
The original reader incorrectly retries applied gates, including on
native RGB. It completes all withheld runs. The gate overlaps the animal
in the decision view. We also test the two-step renderer with and without
localized late guide blending in eight window and drainage runs on the
same renderer and observer. 0 of four applied trials complete
the correct follow-up. The positive motion results apply to the fixtures
where displacement is directly visible.

\section{Linked-load action after occlusion}
\label{sec:linked-loads138}
\paragraph{Prospective mechanism variation.}
A cable hoist exchanges the height of two counterweighted crates.
A separate rail mechanism constrains loads to opposing horizontal motion.
After the same release request a foreground post clears the view as the
camera shifts. The browser observer tracks both load bodies and checks
their signed displacements against a pre-request calibration. It waits
for six matching frames, then confirms release or retries the withheld
request. In all 23 successful applied trials the loads have already reached
their travel stop. The confirmation enables inspection, and retry initiates
motion. Section~\ref{sec:timed-braking138} tests braking before contact.
A separate native-only geometry serves as rehearsal. The two
test geometries cross two command times and two hidden outcomes each.

\paragraph{Common serving protocol.}
Each model uses one H800 per trial and the same source schedule, appearance
frame, and renderer-specific seed across the paired profiles. Arrivals
match byte-for-byte until the request. After a follow-up, its command
time may change the course of capture. The reversed two-step schedule
uses one and four copies instead of four and one. The two schedules
therefore use the same total copies. Fixed brake and fixed retry complete
4 and 4 of eight simulated episodes, respectively.

\begin{table*}[!tp]
\centering\small
\setlength{\tabcolsep}{4.6pt}
\begin{tabular}{lrrrrrrrrrr}
\toprule
Video & Applied $\uparrow$ & Held $\uparrow$ & Wrong $\downarrow$ & Abstain $\downarrow$ &
FPS $\uparrow$ & Age $\downarrow$ & P95 $\downarrow$ & Confirm $\downarrow$ &
Color $\uparrow$ & Masked $\uparrow$\\
\midrule
Native RGB & 4 & 4 & 0 & 0 & 23.97 & 0.88 & 0.90 & 3.44 & 8 & 8 \\
Deployed, two steps & \textbf{4} & \underline{3} & \textbf{0} & \underline{1} & \textbf{24.02} & 1.70 & 1.71 & 4.26 & 3 & \underline{7} \\
Causal, two steps & \textbf{4} & \textbf{4} & \textbf{0} & \textbf{0} & \underline{24.01} & \underline{1.68} & \underline{1.69} & \underline{4.23} & \textbf{7} & \textbf{8} \\
Deployed, reversed priority & \underline{3} & 2 & \underline{1} & 2 & \textbf{24.02} & 1.72 & 1.74 & 4.28 & \underline{4} & 4 \\
Deployed, adaptive refresh & \textbf{4} & \underline{3} & \textbf{0} & \underline{1} & 23.57 & 1.93 & 2.01 & 4.30 & 2 & \underline{7} \\
EdenLive & \textbf{4} & \textbf{4} & \textbf{0} & \textbf{0} & 23.99 & \textbf{1.30} & \textbf{1.31} & \textbf{3.84} & \textbf{7} & \textbf{8} \\
\bottomrule
\end{tabular}

\caption{Eight paired trials per profile. Applied and withheld columns each
cover four hidden requests. We measure age from JPEG publication to callback
in seconds, and confirmation from command to the sixth callback in successes.
Color and Masked count correct decisions with qualified inspection frames.
Best and second-best neural results are bold and underlined.}
\label{tab:linked-loads138}
\end{table*}

\paragraph{Appearance through inspection.}
A registered color-component readout requires both load centroids within
four pixels of the simulator locations and one component per paint color
on at least 16 of 18 late samples, on a $96\times54$ grid. Paint and
reflections from scenery can penalize this readout. Two method-masked AI readers independently inspect the native and generated views at 15.38 and
18.04 s. Both readers must identify the two unique load bodies in their
guide-relative locations at both times. They agree on
96 of 96 judgments. These judgments concern the two sampled times in each view.

At two denoising steps, the causal-adapted profile presents
24.01 FPS and completes all eight tasks with matched late
object identities and positions. The deployed profile completes seven.
Reversing its copy schedule at fixed budget reduces the decision count
to five and the joint count to four. Both neural families retain both
loads in all eight masked comparisons at their best tested profile.

\begin{figure*}[!tp]
\centering
\includegraphics[width=\linewidth]{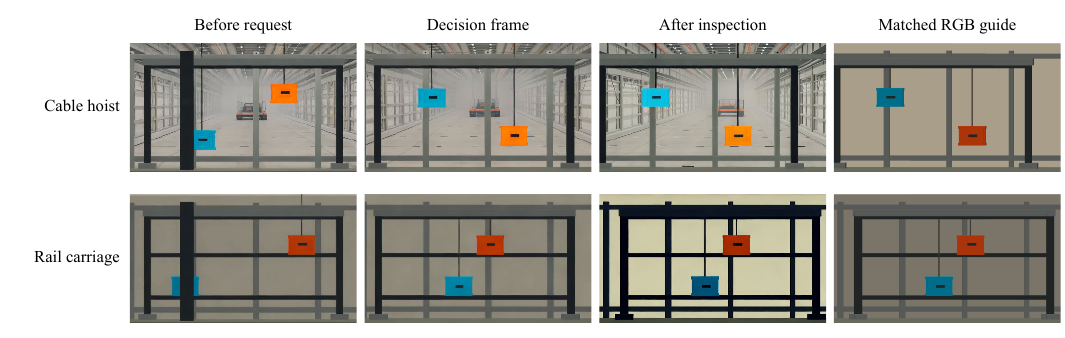}\par

\caption{Causal-checkpoint video used by the controller. It observes the
loads after the post clears, then issues the follow-up and inspects the
result. The final guide column matches the generated inspection frame.}
\label{fig:linked-loads138}
\end{figure*}

\section{Braking before a physical deadline}
\label{sec:timed-braking138}
\paragraph{Native stopping opportunity.}
A second hoist uses a smaller mass imbalance and accepts a brake when
speed exceeds 0.06 m/s and travel remains below 1.00 m. The brake removes
the driving force and dissipates velocity. Without it the loads contact
the end stop at 1.08 m. A valid trial reaches the inspection camera,
retains clearance and ends below 0.03 m/s. Retrying a withheld release
engages the parking latch. The model and reader are blind to the hidden
disposition until it changes the incoming observation.

\paragraph{Paired controls and effective timing.}
Four test cases cross two request times and two concealed dispositions.
A separate native-only rehearsal and the same dual-load readout fix the
observer before testing. Native simulations of unconditional braking and
unconditional retry pass 2 and 2 of four.
Each successful applied brake acts on nonzero native velocity, measured
immediately before the command. The causal profile brakes with 0.67--0.83 s left and prevents 0.24--0.29 m of travel in qualifying applied trials.
The no-brake track shares the initial states and motion until the brake.
At two evaluations and six total reference copies, $(4,2)$ and $(3,3)$
both complete all four tasks. The late color and position check qualifies
4 and 3 of four tasks, respectively.

\begin{table*}[!tp]
\centering\small
\begin{tabular}{lrrrrrrr}\toprule
Video & Applied $\uparrow$ & Held $\uparrow$ & Abstain $\downarrow$ & FPS $\uparrow$ &
Age (s) $\downarrow$ & Confirm (s) $\downarrow$ & Late pass $\uparrow$\\\midrule
Native RGB & 2 & 2 & 0 & 23.96 & 0.88 & 3.43 & 4 \\
Causal & \textbf{2} & \textbf{2} & \textbf{0} & 24.00 & 1.54 & 4.10 & 0 \\
Deployed & \textbf{2} & \underline{1} & \underline{1} & \textbf{24.02} & 1.63 & 4.25 & 0 \\
Early priority, six copies & \textbf{2} & \textbf{2} & \textbf{0} & \underline{24.01} & \underline{1.49} & \underline{4.04} & \textbf{4} \\
Constant priority, six copies & \textbf{2} & \textbf{2} & \textbf{0} & \underline{24.01} & 1.50 & 4.06 & \underline{3} \\
EdenLive & \textbf{2} & \textbf{2} & \textbf{0} & 23.97 & \textbf{1.30} & \textbf{3.86} & \textbf{4} \\
\bottomrule\end{tabular}

\caption{Timely braking and retry on four trials per profile using one
H800 per neural trial. Applied and withheld columns each have two cases.
Confirmation times summarize the sixth displayed callback among successes.
Late pass also requires both colored loads in their expected locations.
Bold and underlined values are the best and second-best neural results.}
\label{tab:timed-braking138}
\end{table*}

\begin{figure*}[!tp]
\centering
\includegraphics[width=\linewidth]{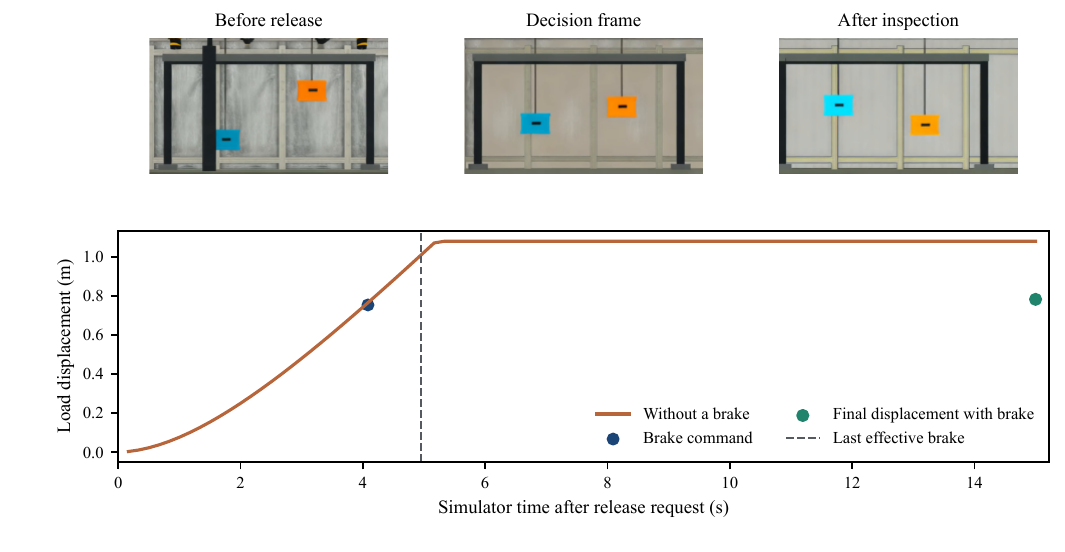}\par

\caption{Generated cue and simulated consequence of an accepted brake
under the early-priority six-copy profile.
The trajectory uses the same hoist without a brake. Points mark the activation
and late state from the interactive run.}
\label{fig:timed-braking138}
\end{figure*}

\section{Feedback from a material response}
\label{sec:thermal138}
\paragraph{Cooling with a reference component.}
A hidden actuator permits or withholds cooling of a metal flange.
The simulator integrates exponential temperature decay toward ambient
air and changes the emissive material accordingly. A second flange
stays hot. The same pixel-only reader waits for a consistent change
relative to the reference and requests inspection or retries cooling.
Completion requires the native flange below $110^\circ$C and inspection
travel. During inspection, a separate late check requires the target
and reference to show different heat states on at least 16 of 18 frames.
Both guides use the same two-step causal checkpoint. Before the final
step, entry-wise weights $M$ blend the current latent $z_k^{(i)}$ with
$(1-\sigma_i)r_k+\sigma_i\epsilon_k$, the guide latent at the same noise
level. The local mask covers both projected flange footprints. The
uniform mask gives each entry the arithmetic mean of the local weights.
This control holds the total weight fixed while changing its location.
The two masks give the same result on both withheld requests.
On applied requests the local mask succeeds twice and the uniform
mask fails twice (Table~\ref{tab:thermal138}). The difference arises
when the reader must recognize a change in a specific flange.

\begin{table*}[!tp]
\centering\small
\begin{tabular}{lrrrrrrrr}\toprule
Video & Applied $\uparrow$ & Held $\uparrow$ & Abstain $\downarrow$ & FPS $\uparrow$ &
Age (s) $\downarrow$ & Confirm (s) $\downarrow$ & Late pass $\uparrow$ & Masked $\uparrow$\\\midrule
Native RGB & 2 & 2 & 0 & 23.96 & 0.88 & 3.34 & 4 & 4 \\
Object-local & \textbf{2} & \textbf{2} & \textbf{0} & 23.99 & 1.81 & 4.30 & \textbf{4} & \textbf{4} \\
Uniform & 0 & \textbf{2} & \textbf{0} & \underline{24.01} & 1.86 & 4.51 & 2 & 2 \\
Causal & \underline{1} & \textbf{2} & \textbf{0} & \textbf{24.02} & \underline{1.52} & \underline{4.01} & \underline{3} & \underline{3} \\
Deployed & 0 & \underline{1} & \underline{2} & 23.99 & \underline{1.52} & 4.11 & 0 & 1 \\
EdenLive & 0 & \textbf{2} & \textbf{0} & 23.99 & \textbf{1.28} & \textbf{3.74} & 0 & 0 \\
\bottomrule\end{tabular}

\caption{The shared material-response protocol. Each profile serves two
applied and two withheld trials. Late pass uses the 18-frame readout.
Masked uses two independent AI readers at the late inspection frame. Both
columns require native completion. The readers agree on
46 of 48 paired frame judgments across request and
inspection samples. Best and second-best neural values are bold and underlined.}
\label{tab:thermal138}
\end{table*}

\begin{figure*}[!tp]
\centering
\includegraphics[width=\linewidth]{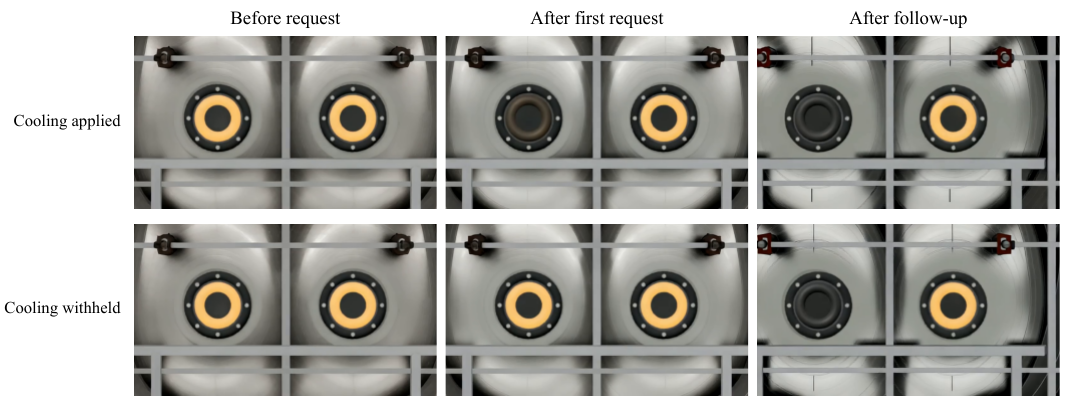}\par

\caption{Matched cooling outcomes before the concealed request, before the
follow-up, and after inspection. Videos use the object-local profile.}
\label{fig:thermal138}
\end{figure*}

\paragraph{Sampling and cache transfer.}
On four paired linked-load paths, one versus two causal steps complete
4 and 4 tasks. Median publication age is
1.35 and 1.62 s. The late color metric qualifies
4 and 3 tasks. On eight matched native replays of the
linked loads at the same adaptive schedule, original and refreshed history
qualify 2 of eight each. The localized color check qualifies
49 and 36 of 144 frames. This bounds the rolling result
to the demonstrated configuration.

\section{Visibility after leaving the initial guide footprint}
\label{sec:extended-camera138}
The same thermal cue is evaluated in a new scene with steel guards that
partly cover both flanges. The camera shifts laterally by 1.22\,m after the
reader confirms the observed outcome. At the final pose the projected
flanges have zero box overlap with their initial location and both stay
within the image. The selected checkpoint, blend and reader are frozen.
All arms share the same guide bytes through their earliest follow-up.
We compare fixed and updated projections at peak 0.82, uniform weights
at the same mean, an eight-cell mask translation with the same histogram,
EdenLive, and an equal-mask RGB blend applied after the video decoder.

\begin{table*}[!tp]
\centering\small
\setlength{\tabcolsep}{3.5pt}
\begin{tabular}{lrrrrrrrrr}\toprule
Renderer & Task $\uparrow$ & Joint $\uparrow$ & Aligned $\uparrow$ & Scene $\uparrow$ & Surface $\uparrow$ &
FPS $\uparrow$ & Age (s) $\downarrow$ & P95 (s) $\downarrow$ & Drift $\downarrow$\\\midrule
Native RGB & 4 & 4 & 4 & 4 & 0 & 23.93 & 0.89 & 0.91 & 0.00 \\
Current projection & \textbf{4} & \textbf{4} & \textbf{4} & \textbf{3} & \textbf{2} & \underline{24.01} & 1.56 & 1.57 & 0.76 \\
Initial mask & \textbf{4} & \underline{2} & \underline{2} & \underline{0} & \underline{0} & \textbf{24.03} & \underline{1.53} & \underline{1.55} & 0.76 \\
Uniform & \underline{2} & \underline{2} & \underline{2} & \underline{0} & \textbf{2} & 23.99 & 1.61 & 1.62 & \underline{0.46} \\
Displaced & 1 & 0 & 0 & \underline{0} & \textbf{2} & 23.98 & 1.62 & 1.63 & 0.75 \\
RGB composite & \textbf{4} & \textbf{4} & \textbf{4} & \underline{0} & \textbf{2} & \underline{24.01} & 1.77 & 1.79 & 1.08 \\
EdenLive & \underline{2} & 0 & 0 & \underline{0} & \underline{0} & 23.97 & \textbf{1.28} & \textbf{1.30} & \textbf{0.18} \\
\bottomrule\end{tabular}

\caption{Four trials per arm at 24 FPS offered on one H800. Joint requires the native task
and correct inspection appearance. Aligned requires at least 16 of 18 sampled late cues.
Scene additionally requires coherent bench and room structure. Surface counts trials judged
to retain convincing physical material detail, independent of the action outcome.
Age and P95 measure publication-to-display time. Drift is preroll background luminance change in percent.}
\label{tab:extended-camera138}
\end{table*}

Within 4.5\,s, the task-and-inspection counts for current projection,
initial mask, uniform, RGB composite and EdenLive are 4, 2, 2, 4, 0.
Native task counts under the same limit are 4, 4, 2, 4, 2.
Independent masked AI readers judge state, scene continuity and surface fidelity
on two thermal layouts. Agreement is 84 of 88 state decisions,
34 of 44 scene ratings and 38 of 44 surface ratings.
The two thermal layouts yield scene-qualified joint scores of zero and
3 for local guidance. The equal-mean uniform scores are one and
0. The RGB composite retains the cues under large motion and
receives zero scene-qualified passes in that setting.

\begin{figure*}[!tp]
\centering
\includegraphics[width=\linewidth]{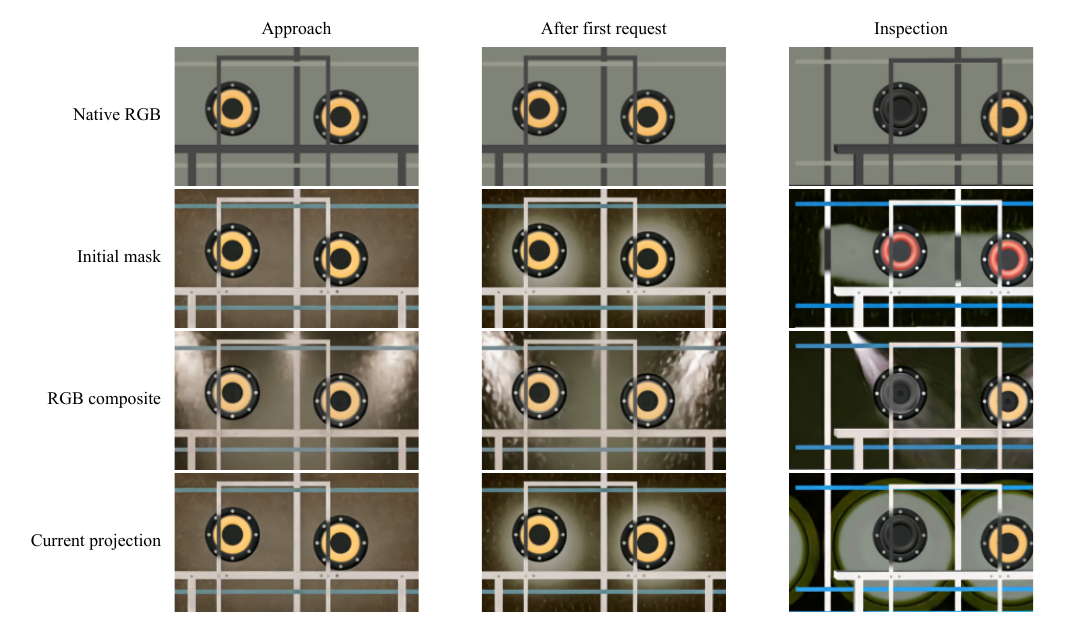}\par

\caption{Exact source-aligned outputs from the occluded thermal experiment. Before the
follow-up, both masks use the same initial pose. The inspection views follow independently
timed commands under the same camera program.}
\label{fig:extended-camera138}
\end{figure*}

\section{Guide dose and timed control}
\paragraph{Matched mean.}
At mean weight 0.085, a narrow rectangle and an ellipse
(peak 0.68) each pass one of four trials. A broad mask (peak
0.30) passes none. Widening the mask at peak 0.68 raises
the mean to 0.193 and yields four passes.

\paragraph{Block timing.}
We release the load at the start or end of a 16-frame block,
fixing seed, geometry and actuation. Guides match before frame
73 and, after alignment, up to the first follow-up. The two
geometries allow 105 and 94 frames to brake. Both loads hit the
stop without braking. Always braking and always retrying each
pass two of four trials per setting.

\begin{table*}[!tp]
\centering\small
\begin{tabular}{lrrrrrrr}\toprule
Video & Decision $\uparrow$ & Late $\downarrow$ & Joint $\uparrow$ & FPS $\uparrow$ &
Age (s) $\downarrow$ & P95 (s) $\downarrow$ & Confirm (s) $\downarrow$\\\midrule
\multicolumn{8}{l}{\textit{Brake deadline 4.38 s}}\\
Native RGB & 4 & 0 & 4 & 23.99 & 0.88 & 0.90 & 3.43 \\
One step & \textbf{4} & \textbf{0} & \textbf{4} & \underline{24.00} & \underline{1.35} & \underline{1.36} & \underline{3.90} \\
Two steps & \textbf{4} & \textbf{0} & \textbf{4} & \textbf{24.01} & 1.52 & 1.54 & 4.08 \\
EdenLive & \textbf{4} & \textbf{0} & \textbf{4} & 23.95 & \textbf{1.29} & \textbf{1.31} & \textbf{3.86} \\
\midrule
\multicolumn{8}{l}{\textit{Brake deadline 3.92 s}}\\
Native RGB & 4 & 0 & 4 & 24.00 & 0.88 & 0.90 & 3.45 \\
One step & \textbf{4} & \underline{2} & \underline{2} & \underline{24.02} & \underline{1.37} & \underline{1.38} & \underline{3.92} \\
Two steps & \textbf{4} & \underline{2} & \underline{2} & \textbf{24.03} & 1.53 & 1.55 & 4.09 \\
EdenLive & \textbf{4} & \textbf{0} & \textbf{4} & 23.99 & \textbf{1.29} & \textbf{1.31} & \textbf{3.85} \\
\bottomrule\end{tabular}

\caption{Four trials per profile and deadline. Decision counts correct choices, including late commands.
Late counts a brake issued after native feasibility. Joint requires task completion and correct aligned load
positions in at least 16 of 18 samples. Confirmation ends at the sixth matching presentation and includes
all correct choices, even when the submitted brake arrives late.}
\label{tab:deadline-same-seed138}
\end{table*}

\paragraph{Phase and brake feasibility.}
Starting at the first position leaves about 0.62\,s until the last source
publication in the CSVR block. Starting at the last leaves zero.
The corresponding EdenLive waits are about 0.29 and 0.17\,s in its 12-frame
blocks. The delays describe the packet containing the first request. A
usable motion cue can require later blocks. Two samplers complete both
applied brakes for the 4.38\,s window. At 3.92\,s both samplers issue the
right commands too late at both offsets. Under the same deadline the native
stream and EdenLive complete both applied brakes. These measurements give
the observed control envelope at 24 FPS on the tested device.

\section{Shared city state and viewer continuity}
The city branches share all state and guide frames through frame 33.
The released branch retracts the chock at frame 34 and moves the cart
to $-7.56$\,m. The held branch stops it at $-0.57$\,m. Both branches use
the same respective initial image, neutral prompt, noise seed and model.
The four observation streams are generated
independently from complete guides. The cart moves beyond the spotter's
immediate view on release and remains adjacent to the vehicle on hold.
Late observations retain some proxy materials. For each branch, we aligned both observation streams to the recorded state at each simulator tick.

\begin{figure*}[!tp]
\centering\includegraphics[width=\linewidth]{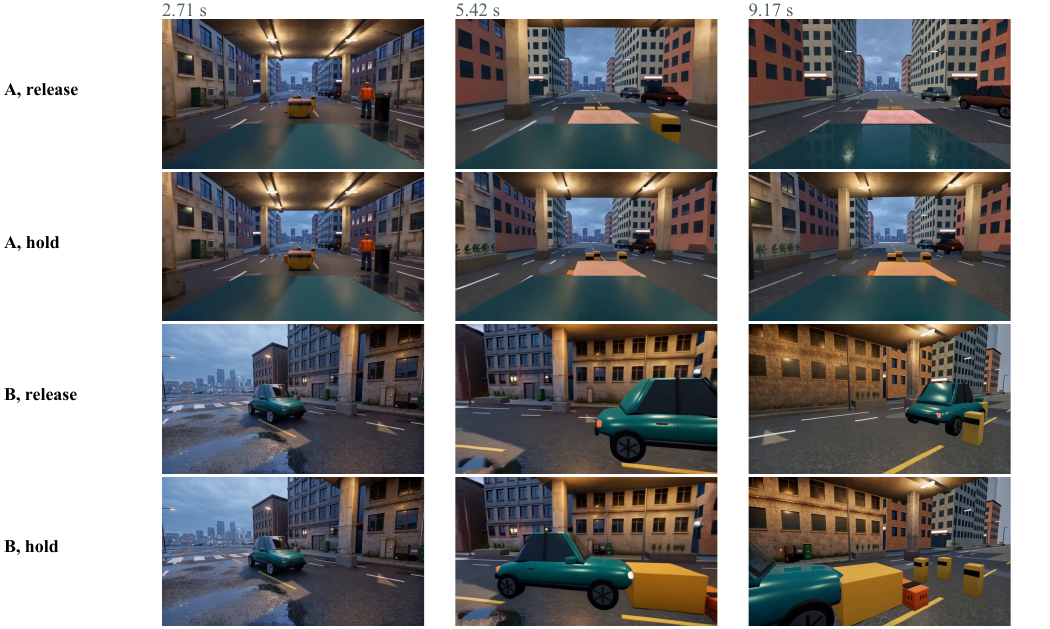}

\caption{Matched released and held lane-clearing branches from two first-person
viewpoints. Both players share the same authority state within either branch.
The sequence shows complete generated frames.}
\label{fig:city140}
\par\medskip\centering\includegraphics[width=.98\linewidth]{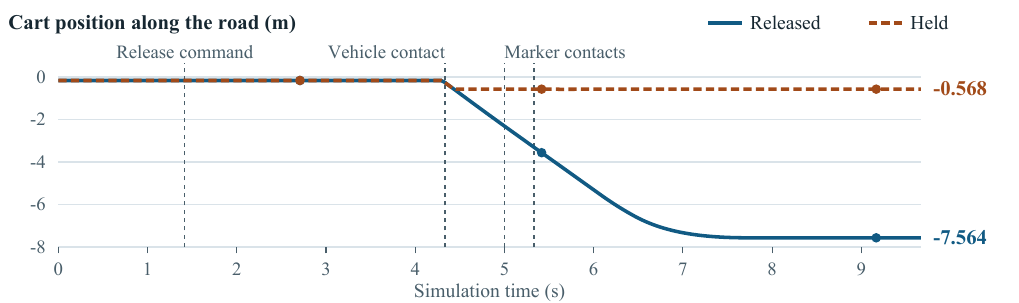}
\par\smallskip\begin{minipage}{.98\linewidth}\small
\textbf{The command precedes the visible effect.}
Dots mark the three source times above. The curves show simulated cart
positions, measured along the road in world coordinates.
At 2.71\,s the cart occupies the same position in both branches, even
though the operator has already issued the release command in one.
The vehicle reaches the cart in both trials at frame 104. Three frames
later the retained chock blocks the cart. In the release trial the cart
reaches the two markers at frames 120 and 128. By the last sampled image
the final positions differ by 6.996\,m.
\end{minipage}
\end{figure*}

\paragraph{Presentation continuity.}
We count browser waiting intervals that start between source times
3.04 and 18.00\,s and measure intervals between acknowledged presentations.
Across the two added seeds, fixed and bounded playback each pass seven of
eight one-step trials. The median accumulated waiting per run is
0.00 versus 0.68\,s, and the median of per-run
95th percentile inter-presentation gaps is 52 versus
60\,ms. Bounded playback drops two acknowledgment indices over eight runs.
One missing frame shifts six-frame confirmation from 129--134 to 131--136
and moves the brake one source frame past the deadline. Among the original
trials, the recovered brakes have one and two native frames of slack. At least
439 frames are presented in each original one-step trial, and the minimum
across all renderers is 437 frames.

\begin{table*}[!p]
\centering\small
\begin{tabular}{llrrrr}\toprule
Renderer & Viewer & Waiting (s) $\downarrow$ & P95 gap (ms) $\downarrow$ & Missing $\downarrow$ & Task $\uparrow$\\\midrule
CSVR, one step & Fixed & 0.00 & 53 & 0 & 2 \\
CSVR, one step & Bounded & 0.64 & 65 & 1 & 4 \\
CSVR, two steps & Fixed & 0.00 & 53 & 0 & 2 \\
CSVR, two steps & Bounded & 0.67 & 64 & 4 & 2 \\
EdenLive & Fixed & 0.02 & 53 & 0 & 4 \\
EdenLive & Bounded & 0.87 & 65 & 1 & 4 \\
\bottomrule\end{tabular}

\caption{The original tight-deadline trial block. Waiting and P95 gap are
medians over four trials. Missing acknowledgment indices and task completions
are summed. Both viewers use identical native settings within each pair.}
\label{tab:viewer140}
\par\smallskip\noindent\begin{minipage}{.98\textwidth}\small
\textbf{Reading the deadline trial.}
Each viewer sees a new execution with the same settings.
In the one-step runs, the bounded policy completes four tasks and
the fixed policy completes two. That change is absent at two steps.
The result motivates replaying the very same packets to measure
how much waiting the viewer introduces independently of model execution
(Table~\ref{tab:viewer-replay140}).
\end{minipage}
\end{table*}

\section{Two clients in one executable world}
The two clients view the same native freight terminal from distinct
positions. In each layout, player A requests access. Player B observes
the request lamp in its displayed video and confirms delivery or retries.
The native interlock accepts only the matching response, then lifts the
physical barrier. Player A observes the clearance lamp and moves the
trolley through the open passage. Both choices require six consecutive
presented frames with the expected color. The readers access only video.
The two-view source captures publish concurrently at 24 FPS, and each
learned renderer occupies two H800s, one per client. Each view has its own
cache, output queue, viewer page and presentation acknowledgments.
CSVR uses the same two-step schedule and projected lamp bounds
in both streams. EdenLive receives RGB and the same first images.
The guide bytes within each case are identical across renderers
through the earliest response, with at least 151 common frames in
each view. Four cases cross delivered and withheld requests with two layouts.

\begin{figure*}[!p]
\centering\includegraphics[width=\linewidth]{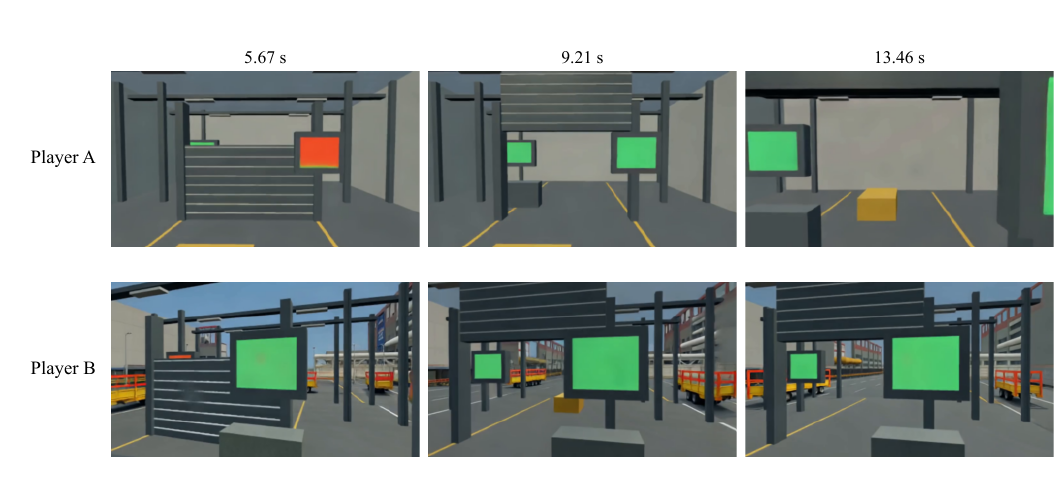}

\caption{Two generated views of one delivered request. B sees the green
request lamp. The visible clearance in A follows B's confirmed action.
The trolley subsequently crosses the opened barrier. The images are
matched on the native timeline.}
\label{fig:duplex140}
\par\smallskip\noindent\begin{minipage}{.98\textwidth}\small
\textbf{Which event must agree across views?}
The two clients see different lamps. B must read the request before
A can observe clearance. A comparison of simultaneous pixel colors
would miss this dependency. The completion count below tests the
ordered decisions, while the skew column measures how far apart
the clients display the same source index.
\end{minipage}
\end{figure*}

\begin{table*}[!p]
\centering\small
\begin{tabular}{lrrrrrrr}\toprule
Renderer & Pass $\uparrow$ & FPS A $\uparrow$ & FPS B $\uparrow$ & Age A (s) $\downarrow$ & Age B (s) $\downarrow$ &
Skew (ms) $\downarrow$ & Min. frames $\uparrow$\\\midrule
Native RGB & 4 & 22.27 & 22.34 & 1.28 & 1.32 & 14 & 431 \\
CSVR, two steps & \textbf{4} & \textbf{24.00} & \textbf{23.99} & \underline{1.70} & \underline{1.70} & \underline{98} & \underline{422} \\
EdenLive & \underline{2} & \underline{23.75} & \underline{23.98} & \textbf{1.30} & \textbf{1.29} & \textbf{13} & \textbf{428} \\
\bottomrule\end{tabular}

\caption{Four handoffs per renderer. Frame age starts at each guide's
publication. Skew is the median absolute acknowledgment difference at
equal source indices. The minimum presentation count is over all eight streams,
with 441 available frames per stream. Native RGB uses CPU encoding and
the same browser transport.}
\label{tab:duplex140}
\end{table*}

\paragraph{Confirmation across clients.}
For the two-step CSVR handoff, the sixth confirming frame arrives at a median of 3.55\,s from
A's native request to B's display, and 3.64\,s from B's response to
A's display. Both intervals include the task's deliberate confirmation
windows. The aggregate skew reflects independent per-view scheduling.
At 24 frames per second, the 98\,ms skew in Table~\ref{tab:duplex140}
corresponds to about 2.4 source frames. Shared state thus permits
separate presentation times.
EdenLive completes two tasks. In the other two its incorrect request
classification leaves the barrier closed, and the simulator denies crossing.
We align each decision with its guide frame and the corresponding video packet by timestamp.

\twocolumn[{
\begin{minipage}{\textwidth}
\begingroup
\centering\small
\begin{tabular}{lrrrrr}\toprule
Renderer & Correct B $\uparrow$ & Authorized A $\uparrow$ & Complete $\uparrow$ & Both-view matches $\uparrow$ & View matches $\uparrow$ \\\midrule
Native RGB & 4 & 4 & 4 & 32 & 64 \\
CSVR & \underline{2} & \underline{2} & \underline{2} & 0 & 8 \\
RGB composite & \underline{2} & \underline{2} & \underline{2} & 1 & \underline{14} \\
EdenLive & \textbf{4} & \textbf{4} & \textbf{4} & \textbf{28} & \textbf{60} \\
CSVR, swept region & \underline{2} & \underline{2} & \underline{2} & \underline{2} & 11 \\
\bottomrule\end{tabular}

\captionof{table}{Four handoffs per renderer. The last columns count tray and gate
centroids within five pixels of the arriving source at 96 $\times$ 54, at
four fixed late times. The denominators are 32 object-time pairs for joint
agreement and 64 for the individual views. Missing detections count as misses.}
\label{tab:geometric-handoff142}
\endgroup
\par\vspace{8pt}
\begingroup
\centering\includegraphics[width=.69\linewidth]{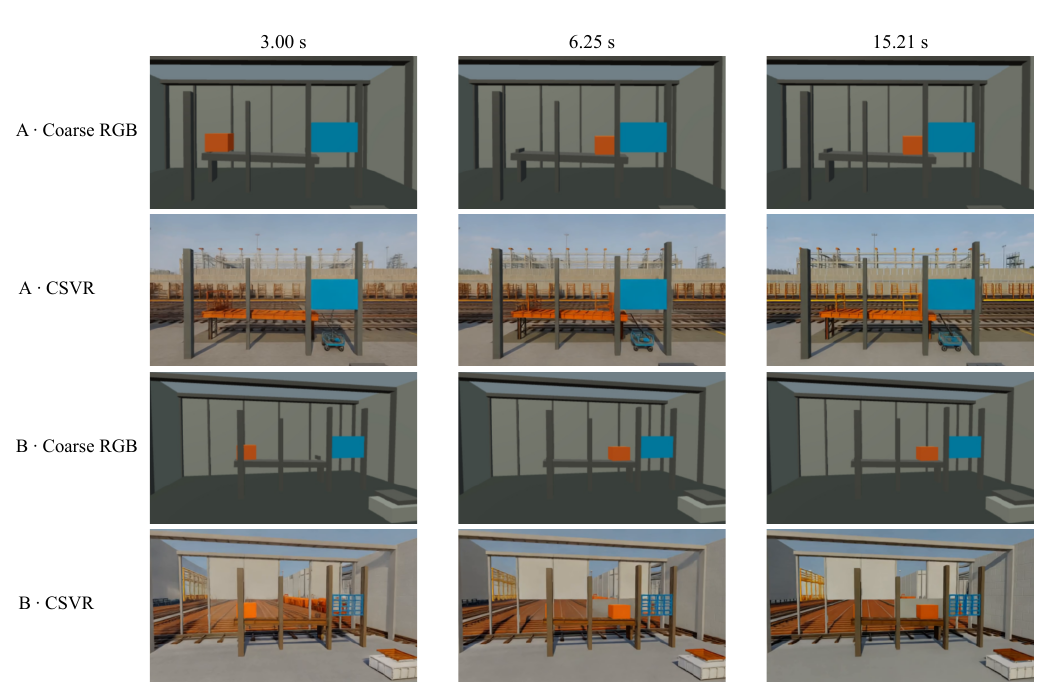}

\captionof{figure}{A delivered request with matched coarse and generated frames.
The tray shifts along the rail before B's incorrect retry. A subsequently
requests crossing after a false clearance in its video. The simulator
keeps the gate closed and denies crossing.}
\label{fig:geometric-handoff142}
\endgroup
\end{minipage}
}]

\section{Geometry-based handoff under partial occlusion}
Controller A requests release of an orange tray on a short rail. A foreground
post partly hides its motion. Controller B chooses accept or retry from the
tray's displacement in its own displayed video. A correct response causes
the blue gate to rise after the tray reaches the stop. A requests crossing
after observing the gate rise. The simulator authorizes crossing at 88\%
clearance and scores completion at a trolley position below $-2.50$\,m.
Both cue readers check six consecutive acknowledged frames. The gate and
tray retain their colors throughout the interaction. Two mirrored layouts,
two new layout seeds and a delivered or held release form four trials per
renderer. All renderers have at least 151 byte-identical guide frames
and object projections per view before the first B action in each trial.

\noindent\begin{minipage}{\columnwidth}
\centering\small
\setlength{\tabcolsep}{2.1pt}
\begin{tabular}{@{}>{\raggedright\arraybackslash}p{.27\columnwidth}rrrrrr@{}}\toprule
& \multicolumn{2}{c}{FPS $\uparrow$} & \multicolumn{2}{c}{Age (s) $\downarrow$} & & \\
\cmidrule(lr){2-3}\cmidrule(lr){4-5}
Renderer & A & B & A & B & \shortstack{Skew\\(ms) $\downarrow$} & \shortstack{Min. frames\\$\uparrow$} \\\midrule
Native RGB & 23.92 & 23.94 & 0.89 & 0.89 & 16 & 436 \\
CSVR & \textbf{24.00} & 23.94 & \underline{1.71} & 1.70 & \textbf{14} & \underline{438} \\
RGB composite & 23.94 & 23.95 & 1.79 & \underline{1.61} & 115 & 425 \\
EdenLive & 23.96 & \underline{23.97} & \textbf{1.29} & \textbf{1.29} & \textbf{14} & 433 \\
CSVR, swept region & \underline{23.98} & \textbf{24.00} & \underline{1.71} & 1.72 & \underline{35} & \textbf{440} \\
\bottomrule\end{tabular}

\captionof{table}{One H800 per learned view. Native RGB uses CPU encoding. Age
starts at coarse-frame publication. Skew uses jointly presented indices
73--389. Each stream has 441 available frames at 24 FPS.}
\end{minipage}\par

CSVR and the RGB composite share the two-step checkpoint, resolution
and mask. A follow-up expands the mask to cover the initial and current
projections. Completion is 2 tasks with the expanded mask and 2 with
the original mask. B and A submit after median receipt delays of
38 and 20\,ms in the CSVR runs. The replay includes both streams and native outcomes.

\atlaspage{
\subsection{A live spillway handoff from two views}
\label{sec:live-spillway159}
Player A arms the sluice in an authored shallow-water world.
B submits a release attempt that the harness applies or withholds.
A accepts a visible release or retries a withheld attempt. B then
observes the opening in its own browser and requests closure.
A retry reopens the control path after a withheld attempt.
The native gate lowers in 18 source frames after a valid closure.

The readers use aperture luminance relative to the same view before
the attempt. A rise of 42 levels on an 8-bit scale, with median aperture
luminance at least 70, triggers an open reading. Each decision requires six consecutive matching presentations
received before its command. The deadlines are source frames 212 and 284.
The fixed policy retries at frame 176 and requests closure at frame 259.
Two attempt times and seeds give four balanced cases. CSVR uses two
sampling steps and EdenLive four. Each serves one view per H800 at
$960\times544$. A third H800 captures the world and composites both
browser views. The source offers 19.98 to 20.02 FPS.
The state and cameras match across renderers before the first follow-up.
The largest frame RGB mean absolute difference over these prefixes is
0.22 on an 8-bit scale.

\par\smallskip\noindent\centering
\small\setlength{\tabcolsep}{5pt}
\begin{tabular}{lrrccrr}
\toprule
Display & Correct reply $\uparrow$ & Complete $\uparrow$ &
Released $\uparrow$ & Held $\uparrow$ & FPS $\uparrow$ & Age (s) $\downarrow$\\
\midrule
Native RGB & 4 of 4 & 4 of 4 & 2 & 2 & 19.96 & 1.00 \\
Fixed retry & 2 of 4 & 2 of 4 & 0 & 2 & --- & --- \\
CSVR & \textbf{4 of 4} & \textbf{4 of 4} & \textbf{2} & \textbf{2} & \textbf{20.08} & \underline{1.54} \\
EdenLive & \underline{2 of 4} & \underline{2 of 4} & \underline{0} & \textbf{2} & \underline{20.04} & \textbf{1.35} \\
\bottomrule
\end{tabular}\par
\captionof{table}{Correct first response and applied closure before the
deadline. Released and Held count completed trials out of two. FPS and
publication-to-display age are warm-trace medians. Bold and underline
rank the two learned renderers.}
\label{tab:live-spillway159}

\smallskip\noindent\raggedright
At 20 FPS, CSVR completes four trials and EdenLive completes
two. Table~\ref{tab:decision-deadlines177} reports the separate
24 FPS replication with new release times. A masked visual inspection finds a clearly raised gate in
A's two CSVR release frames. A's two EdenLive release frames show
ambiguous panel geometry. The two held cases admit a retry, so success on those cases alone
cannot show that the observer read the release.
The issued releases distinguish the two policies. CSVR succeeds in
both, while the fixed retry policy misses both. This contrast accounts
for the difference between four and two completions.
\par\smallskip\noindent
\textbf{Matching the two cameras.}
The columns below align the decision evidence by source time. The open
gate is visible to A before B asks to close it. A closed gate at the end
is compatible with either an unsuccessful release or a release followed by
closure. The intervening views distinguish those possibilities.

\par\smallskip\noindent\centering
\includegraphics[width=.98\linewidth]{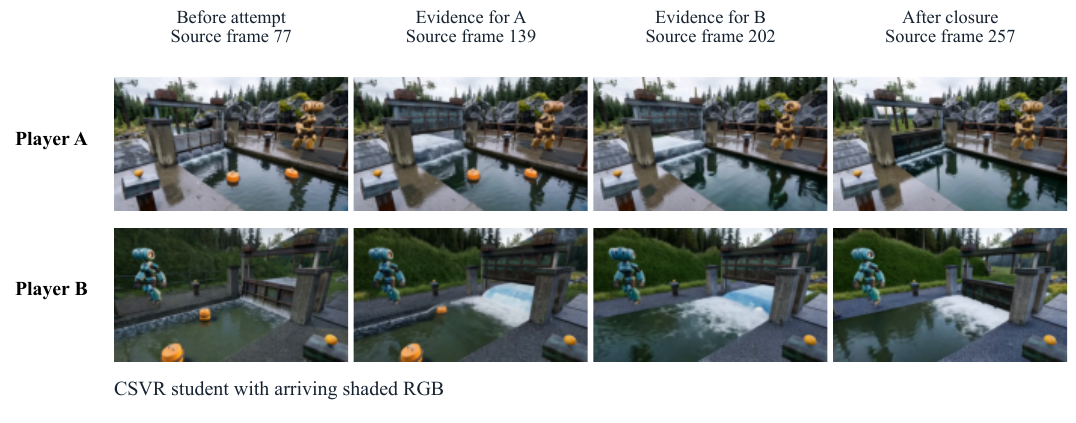}\par
\captionof{figure}{From release to closure in one live session.
Columns share source indices. A chooses from its upper-row stream.
B uses its lower-row stream to make the subsequent request. Closure
begins at source frame 235.
The renderers receive incrementally captured RGB.}
\label{fig:live-spillway159}
}

\atlaspage{
\subsection{Separating visual evidence from the observer}
\label{sec:rigid-reader160}
We revisit the earlier tray handoff in Table~\ref{tab:geometric-handoff142}.
The initial color-centroid reader combines the tray with surrounding
surfaces of similar color. In both delivered CSVR trials, moving
the readout to the departure and receiving regions recovers the translated
tray in frames acknowledged before the original decision or deadline.
These paired readouts use the same archived video and timestamps.
They diagnose the earlier first decision.

\smallskip
\noindent\centering
\includegraphics[width=.97\linewidth]{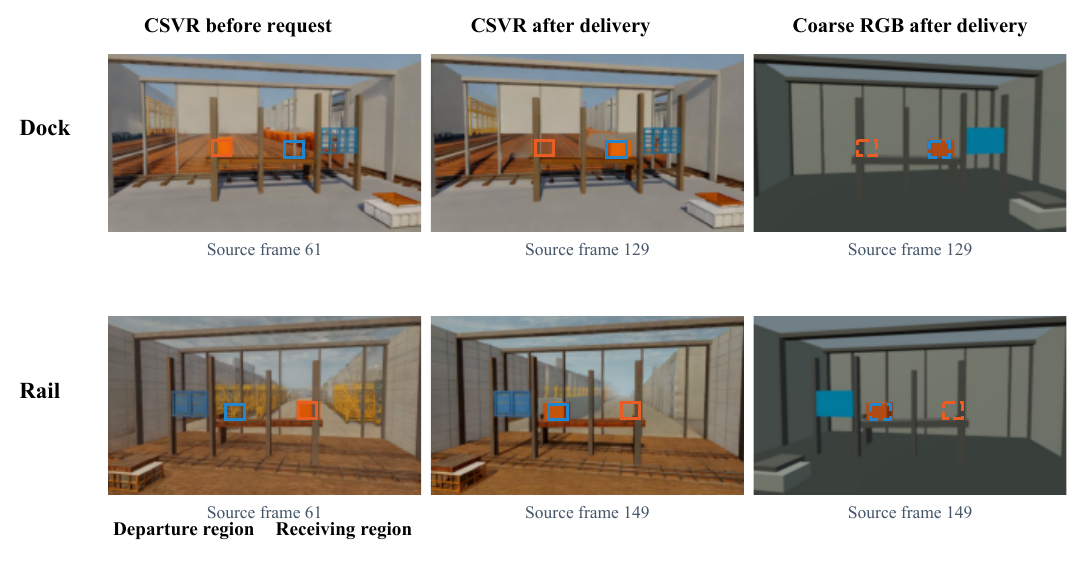}\par
\captionof{figure}{The two archived delivered trials from B's
camera. The orange rectangle marks the departure region and the
blue rectangle the receiving region. Images at the center and right
share the same source frame.}
\label{fig:rigid-reader160}

\smallskip\noindent\raggedright
We calibrate the two regions using the initial acknowledged images.
Let $\chi=(R-G,G-B)$ denote the median pixel chromaticity in a region,
$a$ the reference departure chromaticity, and $b$ the reference receiving
chromaticity. For either current region, the normalized score is
$q(\chi)=(\chi-b)^\top(a-b)/\lVert a-b\rVert_2^2$.
The reading uses contrast along the calibrated color direction.
In the development pair an absolute color-distance rule abstains after
shading changes on a parked crate. The directional scores recover its
position from those frames. We freeze the windows and decision rule
before evaluating the remaining layouts and new seeds.

In a method-masked visual review, object positions agree with the source
categories in 32 of 32 decision or deadline views.
For trials completed by both renderers, we compare frame 420
in 12 views. 11 use byte-identical guide files.
Both models show the crate at the receiver and the gate raised.
CSVR adds slats to the gate in 8 views. EdenLive changes
the crate color in 4 views.

\smallskip\noindent\centering
\includegraphics[width=.97\linewidth]{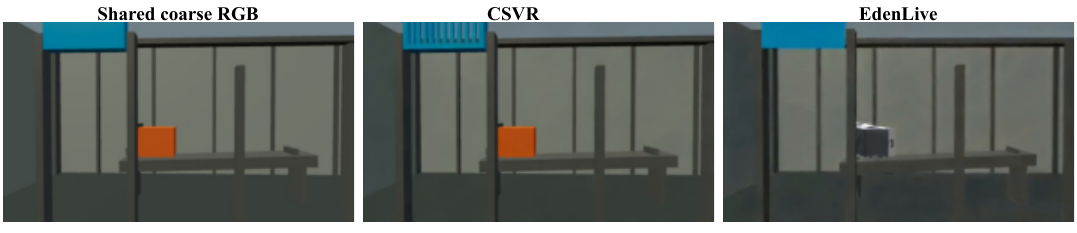}\par
\captionof{figure}{Matched final state from A's camera at source frame
420. A raised gate and a received crate are visible in all
three images. Gate and crate appearance vary under the same RGB input.}
\label{fig:rigid-late160}
}

\atlaspage{
\subsection{Online rigid-load handoff}
\label{sec:rigid-feedback160}
A requests release of a constrained Rapier body. A force moves the crate
along a rail until the collision solver reports contact with a fixed stop.
B views the crate between foreground posts and accepts a delivered
release or retries a withheld request. The gate rises after correct
authorization and contact. A uses its own video to request crossing.
The state machine authorizes crossing at 88\% clearance.
Completion requires the correct B response followed by crossing and
trolley travel past $-2.65$~m.

Four layout and onset combinations test eight balanced held-out cases.
The camera drifts laterally during the approach. The readers use fixed
regions with calibration from frames 24--63. Commands require six
consecutive matching acknowledgments before their deadlines.
CSVR uses two steps and EdenLive four. Each learned view runs on
one H800 with a shared graphics device. Offered rates range from
23.99 to 24.01 FPS. States match before the first B command.
The largest frame-mean RGB difference in those prefixes is
0.13 on an 8-bit scale.

\par\smallskip\noindent\centering\small
\setlength{\tabcolsep}{4.4pt}
\begin{tabular}{lrrrrrrr}\toprule
Protocol & Correct B $\uparrow$ & Complete $\uparrow$ & Released $\uparrow$ &
Held $\uparrow$ & FPS $\uparrow$ & P50 age (s) $\downarrow$ & P95 age (s) $\downarrow$\\
\midrule
Native RGB & 8 & 8 & 4 & 4 & 24.01 & 1.40 & 1.41 \\
Fixed retry & 4 & 4 & 0 & 4 & --- & --- & --- \\
CSVR & \textbf{8} & \underline{6} & \underline{3} & \underline{3} & \textbf{23.99} & \underline{1.53} & \underline{1.54} \\
EdenLive & \textbf{8} & \textbf{8} & \textbf{4} & \textbf{4} & \underline{23.96} & \textbf{1.28} & \textbf{1.30} \\
\bottomrule
\end{tabular}\par
\captionof{table}{Eight live trials per protocol. Released and Held
count completions out of four each. FPS and age are medians of the warm
per-view statistics. Bold and underline rank the two learned renderers.}
\label{tab:rigid-feedback160}

\smallskip\noindent\raggedright
On the same acknowledged CSVR frames, B's correct initial
readings number 5, 8 and 8 for the global,
absolute-distance and directional rules, respectively. These numbers
use the evidence available by the actual B command or its deadline.
Median CSVR delays from the final supporting presentation to
dispatch are 29 ms for B and 31 ms for A.
The median release-to-crossing request interval is
7.73 s on completed trials.
Recomputing scores from the recorded chromaticity summaries reproduces
all 180 supporting frame labels.

In one delivered dock trial, B accepts the crate and the rendered gate
reaches the raised position. CSVR renders a grille, yielding an
initial chromatic separation of 17.5 below the calibration
minimum of 32. It abstains at A. The global readout recovers six
confirming frames from that same clip before the deadline.
\par\smallskip\noindent
\textbf{From recognition to completion.}
Correct responses by B are necessary for all eight handoffs.
In CSVR, the two incomplete trials occur after B has made the correct
choice. One is a released case and one is a held case.
The completed sequence below separates the two decisions in time.
The change in cargo position precedes the clearance that A uses to
request a crossing. The completion count therefore tests both
successive observations, while the first column tests cargo location alone.

\par\smallskip\noindent\centering
\includegraphics[width=.98\linewidth]{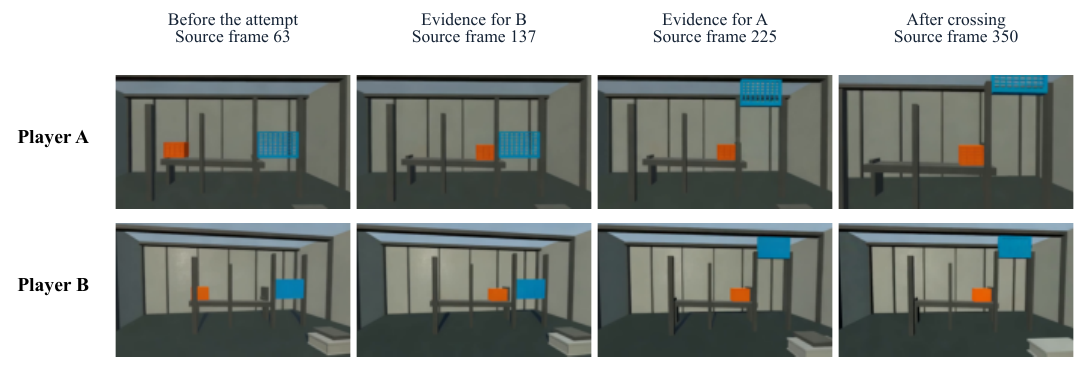}\par
\captionof{figure}{One completed CSVR handoff.
B acts on cargo position and A on gate clearance. All depicted
frames come from video served incrementally during the interaction.}
\label{fig:rigid-feedback160}
}

\atlaspage{%
\subsection{Reading a gate when its appearance changes}
\label{sec:gate-support162}
Both unsuccessful CSVR trials in Table~\ref{tab:rigid-feedback160}
use the same dock layout and seed. B correctly routes both loads. In A's
render, the solid guide panel appears as a grille in both cases. The
regional median contrast is $17.46$ and $16.76$, below the threshold of
$32$ used by the directional reader. A receives no crossing cue.

We estimate projected gate support from player A's decoded pixels. A
pixel belongs to the support if $b-r>32$ and $g-r>20$, where $r,g,b$
are the 8-bit channels. For each of the closed and clear regions,
$q$ is the fraction of support pixels and $e$ is the larger of the
fractions of rows and columns that contain at least two support pixels.
Let $q_0$ and $q_1$ be the median fractions of the closed and clear
regions over frames 24--63. A frame indicates clearance when
\begin{equation*}
 q_0\geq 0.08,\quad q_0-q_{\mathrm{closed}}\geq\max(0.07,0.56q_0),\quad
 q_{\mathrm{clear}}-q_1\geq 0.07,\quad e_{\mathrm{clear}}\geq 0.50.
\end{equation*}
The controller requires six consecutive acknowledged frames. The rule
uses a blue gate cue and fixed image regions. The simulator still
checks aperture and determines whether the trolley moves.

In a separate browser replay of the original encoded fragments, we
recreate 338{} crop pairs across both original runs and their
reruns, with the same regional medians as in the live receipt on every
recovered frame. On the original acknowledged images, the support rule
finds both cues before their original deadlines (Table~\ref{tab:repaired162}).
The final frame of each cue reaches the native $0.88$ clearance threshold.
These computations reuse the original acknowledgment times.

We then rerun both branches with the same cameras, seed, coarse RGB
capture, model weights and B reader. Only A's decision rule changes.
Both now request crossing and complete physical passage.
Warm presentation is 24.00{} FPS at a median guide-publication-to-display
age of 1.51{}~s over four learned views. The two reruns diagnose the
known failure conditions.

\smallskip\noindent\centering\small
\begin{tabular}{lrrr}\toprule
Branch & Cue in original frames & Rerun crossing frame & Request to crossing (s) $\downarrow$\\
\midrule
Released & 244--249 & 284 & 6.96 \\
Withheld & 259--264 & 302 & 7.71 \\
\bottomrule\end{tabular}\par
\captionof{table}{The original reader abstains in both branches. The
support cue uses only the original browser acknowledgments. The crossing
frames and times are measured in the two live reruns.}
\label{tab:repaired162}

\smallskip\noindent\centering
\includegraphics[width=.98\linewidth]{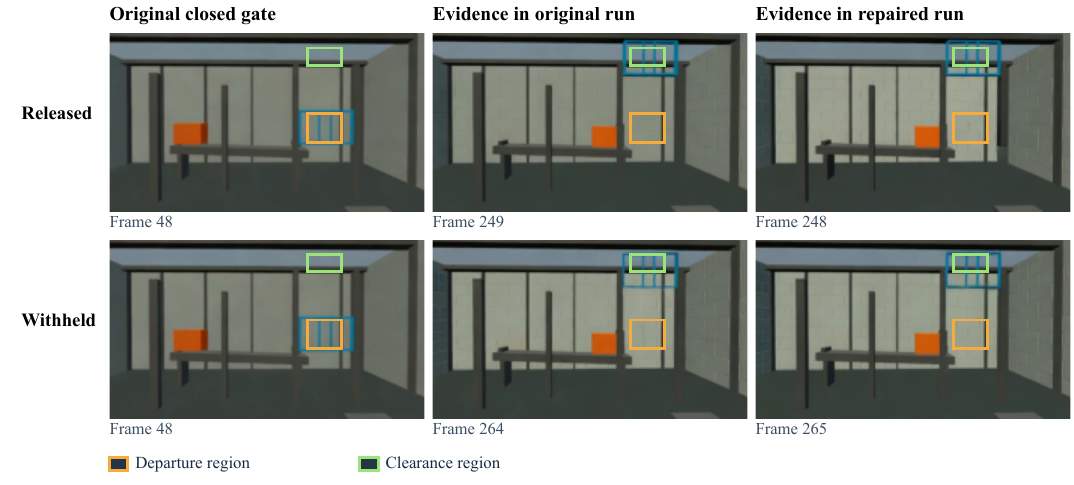}\par
\captionof{figure}{A's displayed view before opening and at the final
frame of the clearance cue. Colored boxes locate the two sampled image
regions. The sparse grille persists in both passes. Each rerun permits
passage only after the simulator verifies clearance.}
\label{fig:repaired162}
}

\atlaspage{%
\subsection{Live completion with a rotating barrier}
\label{sec:rotating-hinge162}
Four new conditions combine an initially released or withheld load
with a solid plate or an open grille on a rotating shaft. After B routes
the load, a kinematic hinge moves through $1.54$ rad. A Rapier contact
between this hinge and a free block displaces the block upward. Authorized
crossing requires both that contact and $0.88$ aperture. Completion also
requires B's correct response and actual trolley passage beyond $-2.65$~m.
The two variants use the same hinge collider. Native tests under matched
controls give the same state at all 36{} sampled times across
the released, withheld and denied routes. On completed live trials the
block moves by at least 0.546{}~m.

We freeze the camera paths, anchor images, one new seed, and the four
conditions before rendering. A's camera drifts during approach. B uses
the same regional cargo reader for both learned systems. A reads either
regional median contrast or spatial support on CSVR. EdenLive and
native RGB use spatial support. Only the fixed policy requests a retry
and crossing on a timestamp. The renderer receives incoming coarse RGB
at 24 Hz. Each learned view runs on one H800. Before the first B response,
the native trajectories match, with at most 0.121{} mean RGB error
on the 8-bit input frames.

\smallskip\noindent\centering\small
\setlength{\tabcolsep}{4.5pt}
\begin{tabular}{lrrrrrrr}\toprule
Protocol & Correct B $\uparrow$ & Complete $\uparrow$ & Solid $\uparrow$ & Grille $\uparrow$ &
FPS $\uparrow$ & P50 age (s) $\downarrow$ & P95 age (s) $\downarrow$ \\
\midrule
Native RGB & 4 & 4 & 2 & 2 & 24.01 & 1.41 & 1.42 \\
Fixed retry & 2 & 2 & 1 & 1 & 24.01 & 1.41 & 1.42 \\
CSVR, median contrast & \textbf{4} & \underline{2} & \textbf{2} & \underline{0} & \textbf{24.00} & 1.54 & 1.56 \\
CSVR, spatial support & \textbf{4} & \textbf{4} & \textbf{2} & \textbf{2} & \textbf{24.00} & \underline{1.53} & \underline{1.54} \\
EdenLive, spatial support & \textbf{4} & \textbf{4} & \textbf{2} & \textbf{2} & \underline{23.95} & \textbf{1.28} & \textbf{1.30} \\
\bottomrule\end{tabular}\par
\captionof{table}{Four live trials per protocol, with two per gate
appearance. Age measures guide publication to browser acknowledgment.
Shown are medians of the per-view warm statistics. Bold and underline
rank values among the learned protocols.}
\label{tab:hinge162}

\smallskip\noindent\raggedright
CSVR completes two of four cases with median contrast and four with spatial support. Both median-readout failures are grille trials. Their acknowledged video frames contain six consecutive frames that meet the support rule before the crossing deadline. In the released pair, the two CSVR runs follow identical simulator states through frame 268, with at most 0.13 mean RGB error on the 8-bit guides. The spatial reader then requests crossing. In the withheld case, the last supporting frame represents 0.71 aperture. Its acknowledgment follows simulator clearance by 1.52 s, and the solver checks the current aperture at crossing.{}
We decode all 40 streams and verify the decisions against their recorded
clock order and the solver's contact. These tests vary panel morphology
under one unseen seed and two initial outcomes. The spatial rule uses
the calibrated blue cue in both variants.

\smallskip\noindent\centering
\includegraphics[width=.98\linewidth]{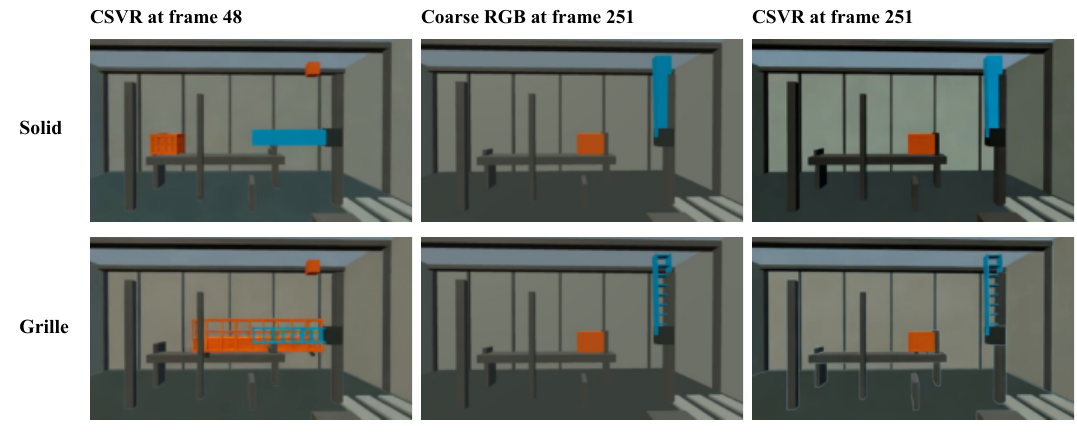}\par
\captionof{figure}{Player A's views in the initially released cases.
Corresponding frames share a source index. The plate and grille have
matching physical envelopes, with different projected silhouettes.}
\label{fig:hinge162}
}

\section{Timing audit of live decisions}
\label{sec:timing-replay126}

\paragraph{Presentation age within trials.}
We recompute age from native capture starts and the first browser callback
for each displayed frame in the eight matched trials of
Sec.~\ref{sec:single-h800111}. Each trial uses 201 source frames (8.38 s of
video at 24 FPS) and one H800 per method. Warm statistics use frames 73--200.
For each run, we take the empirical 95th percentile of its observed ages
and subtract the median age at indices 73--88 from the median at 185--200.
Table~\ref{tab:clock126} reports the median of each run statistic. All four
harbor source streams run at 23.96--24.01 FPS, and CSVR age increases
by 0.43--0.49 s over the two windows. In the freight interlock, source rates
range from 20.74 to 22.08 FPS and age decreases in both methods. The traces
cover only the stated horizon. Source rate and scene change together.

\begin{table}[!htbp]
\centering\small\setlength{\tabcolsep}{4pt}
\begin{tabular}{llrrr}
\toprule
World & Renderer & FPS $\uparrow$ & P95 (s) $\downarrow$ & Drift (s) \\
\midrule
Harbor & CSVR & \underline{22.09} & \underline{2.58} & +0.45 \\
 & EdenLive & \textbf{24.00} & \textbf{1.38} & +0.01 \\
Interlock & CSVR & \textbf{22.12} & \underline{1.98} & $-0.12$ \\
 & EdenLive & \underline{21.62} & \textbf{1.43} & $-0.06$ \\
\bottomrule
\end{tabular}
\caption{Run-level presentation statistics, four runs per world. P95 is
capture-to-browser frame age. Drift is signed to show age movement.}
\label{tab:clock126}
\end{table}

\paragraph{Persistent consequences on the browser clock.}
At 6 s, each renderer passes three action--idle pairs. In the three pairs
passed by both methods, EdenLive reaches the first sample of the verified
response 0.58--1.10 s earlier. The review uses matched source indices for
both renderers. In the remaining harbor pair, CSVR retains separate
displaced blocks at 4.40 s and EdenLive's fracture sections remain fused.
The next sample in the interlock places CSVR at four passes by 7 s.
This comparison grades persistent states retrospectively at fixed samples.
A controller needs observations through its confirmation window to act.

\paragraph{Native-state timing controls.}
We replay the two freight-controller studies in
Secs.~\ref{sec:feedback-branch107} and~\ref{sec:observer-calibration108}.
The first command and native trajectory are logged. We retain only the prefix
before the actual follow-up, if one occurred. After the original 45-frame
settling interval, a native-state reader requires six consecutive captured
frames on the same side of the high or low gate threshold. We record the
latest capture-end timestamp in that window, relative to the first command.
A second reader times the final presentation callback over its qualifying
window. Both replay the native state at recorded indices.
Both use the original 9 s decision window. The online video policy used
only generated pixels to choose closure or retry in the original run.

\begin{table}[!htbp]
\centering\small\setlength{\tabcolsep}{3.6pt}
\begin{tabular}{lrrrr}
\toprule
 & \multicolumn{2}{c}{Native readout (s) $\downarrow$} & \multicolumn{2}{c}{Video policy} \\
Arm & Capture & Display & Right $\uparrow$ & Wrong $\downarrow$ \\
\midrule
Current & 2.80 & 5.54 & 5 & 0 \\
Stale & 2.80 & 5.45 & 4 & 4 \\
Fixed & 2.77 & 5.37 & 6 & 0 \\
Centered & 2.72 & 5.37 & 8 & 0 \\
\bottomrule
\end{tabular}
\caption{First-decision controls on 32 recorded gate trajectories. Times
are medians over eight eligible prefixes per arm. Right and wrong count
actual commands. Remaining trials abstain.}
\label{tab:readout126}
\end{table}

\paragraph{Interpretation.}
The median paired gap between the first qualifying capture and display
windows is 2.60--2.76 s across arms. In ten trials the first capture window
lacks a callback and the display reader waits for later indices. Comparing
the same six source indices reduces the arm medians to 2.56--2.62 s. These
controls describe availability on recorded trajectories. Actual command
outcomes come from the randomized online trials. The centered, fixed, and
current arms add one correct command each between 6 and 9 s. All four
mistakes in the stale arm occur by 6 s.

\paragraph{Longer gate streams.}
The same 32 runs supply 601 source frames apiece with separate H800s for
generation and codecs. We analyze warm indices 73--600, using capture start
for frame ages. The reported frame spans have median wall times of 27.08
and 26.59 s in the freshness and calibration cohorts, respectively.
Capture runs below the nominal 24 FPS. Among 8,448 warm indices per cohort,
we record 8,038 and 8,068 unique presentation callbacks. The callback count
captures observation coverage at the audit interface.

\begin{table}[!htbp]
\centering\small\setlength{\tabcolsep}{2.8pt}
\begin{tabular}{lrrrrr}\toprule
Cohort & Input FPS & Browser FPS $\uparrow$ & Age $\downarrow$ & P95 $\downarrow$ & Drift \\
\midrule
Freshness & 19.46 & 17.64 & 2.52 & 2.67 & $-0.10$ \\
Calibration & 19.82 & 17.96 & 2.50 & 2.64 & $-0.12$ \\
\bottomrule\end{tabular}
\caption{Long gate traces. Medians of 16 run measurements per cohort.
Age, P95 and drift are in seconds. Drift compares the first and last 32
warm indices. Cohorts share a serving profile. Input FPS describes the
observed workload.}
\label{tab:gate-pacing126}
\end{table}

Median tail ages are 2.67 and 2.64 s. The last warm window is at most
0.20 s younger than the first across all 32 runs. These traces describe
delivery under the observed source cadence and the short matched trials
describe its behavior near 24 FPS. Sustained evaluation at a fixed offered
rate requires independent source pacing.

\clearpage

\supplementpart{Physical mechanisms and guide ablations}

\section{Short controlled bounce and counterfactual pilots}
\subsection{Controlled bounce pilot}
We compare an eight-step teacher without future video conditioning, the same
teacher with the physics guide, and the four-step streaming student with that
guide. All three share native material frame zero, exact text, seed 42,
$960\times544$, and 121 frames at 24 FPS. Physical parameters are supplied in
the prompt. The guided methods receive the full offline control video; the
no-guide model call receives no future video condition. The controller may
read source files to verify provenance, which is separate from model inputs.

The color-mask evaluator uses the same fixed ROI and thresholds for all clips:
HSV hue 0--31, saturation at least 120, value at least 40, three-pixel closing,
and one connected component of area 500--22,000 pixels. It finds a unique orange
component in all 121 frames of each video and the native reference. No missing
point is filled. Table~\ref{tab:pilot} reports Euclidean image-centroid error
against the same-frame decoded native RGB centroid.

\begin{table}[t]
\centering\small
\setlength{\tabcolsep}{3.2pt}
\begin{tabular}{lrrrr}
\toprule
Method & Steps & RMSE $\downarrow$ & Max $\downarrow$ & Wall (s) $\downarrow$\\
\midrule
Teacher, no guide & 8 & 183.06 & 308.76 & 47.86\\
Teacher, guide & 8 & \textbf{2.49} & \textbf{10.01} & 77.72\\
Student, guide & 4 & \underline{14.37} & \underline{56.59} & 73.55\\
\bottomrule
\end{tabular}
\caption{Completed bounce pilot: one authored episode, seed 42, 121 frames,
$960\times544$ at 24 FPS. Errors are image-centroid proxies in pixels; detection
coverage includes all 121 frames for every method. Wall time includes model loading and
offline preprocessing, not online response latency. No confidence interval
over independently generated samples is available. Error emphasis compares the same episode; native end-to-end wall times are not ranked as a hardware-controlled speed comparison.}
\label{tab:pilot}
\end{table}

The guided teacher preserves repeated impacts much more closely than its
unguided counterpart in this episode. The student follows the broad bounce
sequence but has higher peak and aggregate error than the guided teacher.
The student and teacher difference confounds causal layout, learned
adapter, and sampling steps; it is not an isolated estimate of the cost of
causality. The long-pendulum experiment below separately measures five seeds.

A first attempt to calibrate the color centroid against a projected 3 D center
failed its predeclared eight-pixel threshold (8.110 pixels). That failed result
is retained. The accepted statistic in Table~\ref{tab:pilot} instead has the
explicitly narrower target of RGB-to-RGB centroid agreement; it does not measure
a restitution coefficient or calibrated world-space trajectory.

\subsection{Shared-appearance counterfactual futures}
We next change only the future control while fixing the edited appearance
image, neutral prompt, seed 42, initial state, frame count, and normalization.
The source has restitution coefficients $e=0.50$ or $e=0.90$, but the shared text
does not name either coefficient. Two guided teachers and two guided students
receive the corresponding source video. One common no-guide teacher is generated
once and evaluated against both targets; it is not counted as two independent
outputs. All five clips fully decode to 121 frames.
The native initial states, scene bytes, and cameras agree, but the two native
material first frames differ at 129 pixels by at most one 8-bit level. Their
separately compressed guide first frames also differ. We retain those rendering
and codec differences rather than asserting identical control RGB. All five
generator jobs use the same fixed appearance PNG.

\begin{table}[t]
\centering\small
\setlength{\tabcolsep}{4pt}
\begin{tabular}{llrr}
\toprule
Source $e$ & Method & RMSE (px) $\downarrow$ & Detected\\
\midrule
$0.50$ & Teacher, guide & 2.71 & 121\\
$0.50$ & Student, guide & 23.03 & 115\\
$0.50$ & Common no-guide & 217.59 & 121\\
\midrule
$0.90$ & Teacher, guide & 2.64 & 121\\
$0.90$ & Student, guide & 29.35 & 119\\
$0.90$ & Common no-guide & 157.76 & 121\\
\bottomrule
\end{tabular}
\caption{Five actual outputs with one shared edited image, a neutral prompt
without restitution, and seed 42. The same no-guide video is measured against
both targets. Each clip contains 121 frames. RMSE uses only uniquely detected frames; student ambiguity and
missing detections are retained. These are conditional RGB proxy errors, not
estimated physical coefficients, independent-trial averages, or final-quality
acceptance. Full future guides are provided offline. No ranking is marked because uniquely detected frame subsets differ between methods.}
\label{tab:counterfactual}
\end{table}

Table~\ref{tab:counterfactual} supports a narrow conclusion: the supplied
trajectory selects distinct visible bounce futures despite identical image and
text conditions. The teacher's centroid error is below three pixels in both
branches. The student's low-rebound clip creates a second ball late in the
video, making frames 90--95 ambiguous under the unchanged detector. Its
high-rebound clip flattens the ball at frame 28 and splits it at frame 73.
These missing/ambiguous frames are not filled, and the reported student RMSE
is conditional on the remaining unique detections. A merged component at a
later frame also does not certify identity recovery. Fast-motion trails remain
in the teacher clips. None of the five has passed final visual-quality review,
and no restitution coefficient is estimated from generated pixels.

\paragraph{Sink diagnostic.}
One additional low-rebound run changes only the sink setting from two chunks to
zero. The extra falling ball remains. On the same 113 uniquely measurable
frames, centroid RMSE increases from 23.23 to 28.20 pixels. Separately, each
clip's own valid-frame set gives 23.03 pixels (115 of 121 detections) for sink two
and 63.90 pixels (119 of 121) for sink zero; these different supports must not be
confused with the matched-frame comparison. This single-case test does not
support simply disabling sinks as a fix or establish the failure's root cause.

\section{Short hand-contact rendering study}
We additionally freeze six scene families, six renderer configurations and
seeds 42--44 before generation, yielding 108 actual videos. Each clip has 233
frames at 24 FPS ($9.71$ seconds), with a slow source camera. Families comprise
pulling and releasing a tablecloth, compressing an elastic pad, pushing a roller
into cargo, rolling a stone into a block wall, two prescribed button inputs
opening a cargo gate, and lifting an outdoor sluice gate. MuJoCo supplies rigid,
shell-cloth and volumetric-elastic dynamics. Fluid uses Genesis DFSPH with
explicit slip-contact channel/gate projection and pySplashsurf reconstruction;
particle dynamics are not temporally filtered, and supplied smoothed normals
are retained. Materials and fluid parameters are uncalibrated. Reconstructed
fluid volume varies by about 11\%, so this does not certify volume conservation.

All profiles receive the same 233-frame Three.js PBR coarse-RGB reference,
reviewed H3 initial image, scene-specific action prompt and target seed within
each case. Stationary detail, roughness, environmental light and cast shadows
are in the source reference. The task-adapter-zero baseline retains the released
eight-step sampling adapter. Teacher uses the trained task adapter at 1.2;
students use the same trained student adapter at 1.0. Three student ablations
separately shorten decoder context, reduce denoising steps and add reference
priority. All student configurations retain target window five and two sinks.
Student decoder seeds are $42+k$; teacher target seeds vary with a fixed decoder
seed 42. These are supplied-future conditional renderings, and the two-button
case uses prescribed inputs rather than a new live multiplayer experiment.

\begin{table}[t]\centering\small\setlength{\tabcolsep}{2.5pt}
\begin{tabular}{lrrrr}\toprule
Configuration & GPU & Job /s $\downarrow$ & Warm $\uparrow$ & Drain $\uparrow$\\\midrule
Task adapter zero, 8 steps & 1 & \textbf{87.6} & -- & --\\
Teacher, 8 steps & 1 & \underline{88.0} & -- & --\\
\midrule
Student 4, original & 2 & 69.3 & 18.56 & 12.31\\
Student 4, short decoder & 2 & 65.1 & 20.56 & 13.95\\
Student 3, short decoder & 2 & \textbf{62.9} & \textbf{25.79} & \textbf{16.21}\\
Student 3, priority & 2 & \underline{63.1} & \underline{25.04} & \underline{15.83}\\
\bottomrule\end{tabular}
\caption{Short conditional study: medians over 18 actual videos per configuration.
Job time includes model loading and output. Warm and Drain are reported in FPS. Warm file throughput uses chunks 5--14;
drain throughput uses the entire rollout through final drain. Both exclude
startup and source capture; controls are preencoded. These file clocks are
separate from browser display or semantic action latency. All videos contain 233
frames. Student 4 original decoder uses left 2/right 1, short decoder left 1/right 0. Emphasis is restricted to rows with the same GPU count; single-GPU and two-GPU results are separate execution blocks.}
\label{tab:short49performance}\end{table}

All 108 outputs pass full decoding. Fixed-time actual RGB review at frames
0, 24, 48, 96, 144, 192, 232 finds that the priority student depicts tablecloth
sliding/falling and cargo-gate opening across all three seeds, whereas the
unprioritized students often leave the cloth on the table or the gate closed.
The eight-step teacher also follows these events. Remaining failures include
exposed sleeve ends during stone/roller withdrawal, altered crate detail,
weak pad deformation and extra falling water columns in the fluid teacher.
The task-adapter-zero baseline returns to coarse appearance after the first
frame. These judgments concern sampled frames from the reported seeds.
They measure whether the simulated outcome is visible at those times.

\section{Long sequences with physical controls}
Three source worlds are evaluated at 729 frames/24 FPS with five seeds 42--46:
equal-length pendulums of different bob sizes/masses, a bar magnet crossing a
coil connected to an indicator, and two separately growing sandpiles. Four
renderer profiles produce 60 clips. We use the four-step student, four steps with
$\gamma=(4,4,1,1)$, three steps with $\gamma=(4,4,1)$ and the bidirectional teacher
with approximately 10-second endpoint continuation. Native material frame zero
is the common appearance image. All methods share their source, image, prompt, clock and matched target-noise seeds. These are new rendered worlds, not original
WMLE images, and all receive the full simulated future. P30 computes magnetic flux by dipole-field quadrature with a circuit/indicator response under prescribed magnet motion. P35 uses an axisymmetric finite-volume heightfield avalanche model with gravitational display tracers. These source-model quantities are not neural physical measurements. The pendulums have
mirrored initial directions with equal unsigned release angles, rather than
the same signed displacement.

The P12 tracker uses warm hue $H\leq45$ or $H\geq170$, $S\geq60,V\geq45$ and
cool hue $90\leq H\leq140$, $S\geq70,V\geq40$ in OpenCV HSV. Component area
must be in $[0.25A_0,\min(12000,4A_0)]$, width/height in $[0.5,2]$ and mask/bounding-box
fill at least $0.4$, with $A_0$ calibrated only from native $I_0$. Exactly one
component is required; zero/multiple components are missing/ambiguous.
No expected future position, interpolation or best-matching trajectory selects
a generated object. The initial-red hue fraction is measured separately on
the detected warm bob.

The detector was developed after viewing seed 42. An earlier largest-warm-mask
rule picked the horizontal support in the original student and yielded a false
194-pixel error; that statistic is rejected. The final rule rejects a thin-bar
control, marks duplicate circles ambiguous and rejects a stationary trajectory
as periodic motion. Seeds 43--46 were not reviewed before the final rule was
frozen. All 20 resulting P12 clips have 729 unique detections for both bobs.
Frame counts are not independent statistical samples.

\begin{table}[t]\centering\small\setlength{\tabcolsep}{4pt}
\begin{tabular}{lrrrr}\toprule
Method & Warm $\downarrow$ & Cool $\downarrow$ & Cov.\% $\uparrow$ & Red\% $\uparrow$\\\midrule
Student 4 & 2.037 & 1.462 & 100 & \textbf{100.0}\\
Priority 4 & \underline{1.299} & \underline{1.055} & 100 & \textbf{100.0}\\
Priority 3 & 1.354 & 1.110 & 100 & \underline{69.5}\\
Teacher 10 s & \textbf{0.767} & \textbf{0.549} & 100 & \textbf{100.0}\\
\bottomrule\end{tabular}
\caption{P12 seeds 43--46, not used for detector development. Warm and Cool report RMSE. Errors are native
image pixels; color retention is distinct from trajectory following. Emphasis compares the reported trajectory and color metrics on the same held-out seeds; detection coverage is reported without ranking.}
\end{table}

\begin{figure*}[!tp]\centering
\includegraphics[width=\textwidth]{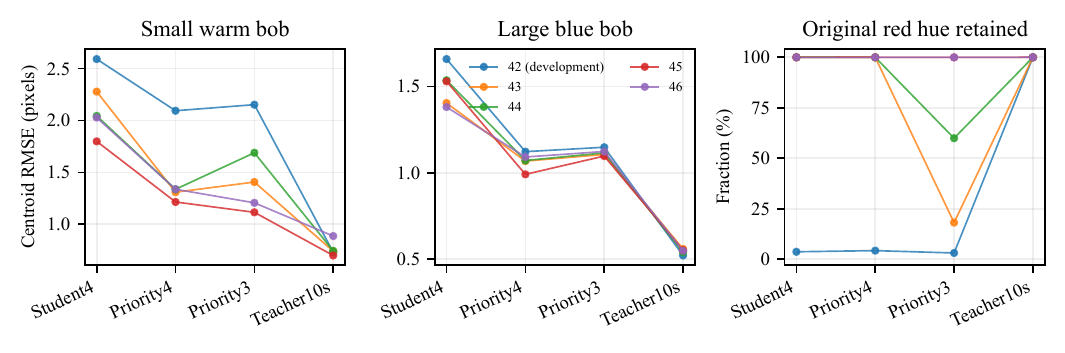}
\caption{Each line is one actual generation seed. Motion error and color identity
have different trends. Seed 42 is the detector-development sample, not an
independent validation sample. All source guides are supplied futures.}
\end{figure*}

Harmonic fitting uses an intercept plus sine/cosine over $0.1$--$3$ Hz with 6,000
equally spaced candidate frequencies and actual detected timestamps. Motion
requires at least 100 detections, coverage $\geq.5$, fitted $R^2\geq.5$ and amplitude
at least $\max(3\text{ px},0.25\text{ source amplitude})$. Matching source and
generated frequency bins is not proof of exact physical equality or mass/gravity
recovery. Indicator and sandpile source quantities are not reused as neural RGB
scores: the small filament and material/topology changes need independent,
validated image measurement. The sandpile source uses a finite-volume height
field rather than a discrete-element grain solver.

\section{Paired actions and physical outcomes}
\begin{figure*}[!tp]
\centering
\includegraphics[width=\textwidth]{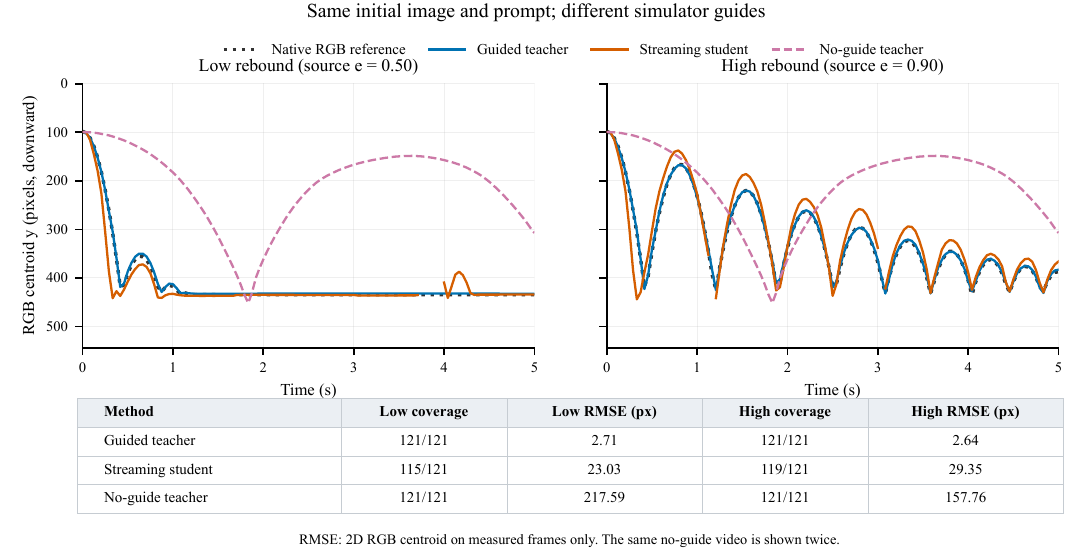}
\caption{Shared-appearance counterfactuals with two source futures. Curves are
actual vertical RGB centroids; the inset table reports two-dimensional
conditional centroid RMSE and coverage. Missing or ambiguous detections remain
gaps. The same no-guide video is plotted in both panels and counts as one
output. Restitution labels describe the analytic source, not properties
recovered from RGB; all future guides are offline inputs.}
\label{fig:counterfactual}
\end{figure*}

Shared-image restitution branches use one appearance image, neutral prompt and
seed. Their full native futures are supplied controls. The guided teacher follows
the measured centroids closely, while the student sometimes creates an extra
ball or flattens it. Missing/ambiguous detections remain gaps. The common
no-guide video counts once, even when evaluated against two alternative targets.
Disabling sink chunks does not remove the extra ball and increases error on the
same 113 matched frames from 23.23 to 28.20 pixels.

Seven complete teacher-weight transfer pilots expose different failures:
small full-module mixtures recover detail but return the final wreck upright;
larger mixtures change vehicle identity or suppress approach. A clay ablation
duplicates the vehicle, and an opposite-view candidate fails to retain the
inverted perspective. Selective cross-attention/feed-forward mixing at one
development setting improves windows while background drift remains. It has
not been accepted as a general replacement for the evaluated original weights.
On the same three-step profile, cross-attention/feed-forward weight mixing is
also tested on five pendulum seeds with the unchanged frozen detector.
Mean two-bob error on seeds 43--46 is 1.359 pixels, versus 1.232 without mixing;
original-red hue retention is 70.4\%, versus 69.5\%. Complete detection does not
make the worse trajectory error a general improvement.

An own procedural moving-car refinement adds curved panels, windows, lamps,
mirrors and wheel spokes. Both 729-frame coarse RGB and clay guides retain exactly the
original physics and camera states. Five complete teacher and student renderings
show that source detail can survive translation, but the original student still
misses the collision, the fast RGB student changes the city background into a
field, and the RGB teacher has late ghosting. The fast clay student retains
visible windows and roof-down pose while showing saturated color and deformation.
None passes final photorealistic acceptance. Collision proxies are unchanged.
Six additional fixed three-step game mixtures retain seed-dependent failure:
one collision seed changes cabin/viewpoint and loses the event, while cooperative
seeds retain toy-like anatomy and uncertain contacts. All six outputs are retained.

A blind $I_0$-to-MuJoCo compiler diagnostic receives ten original images/prompts
only. Seven programs execute after bounded syntax repairs, but none of the seven
passes initial-image alignment review. Camera/material feedback cannot repair
wrong object geometry or an incorrect initial pendulum state. No successful
automatic reconstruction, full-system predictive score or physical advantage
is attributed to those programs.

Two real-video continuation preparations fit motion to manually tracked observed
prefix coordinates only, using the last observed frame as the neural anchor.
This is not an automatic visual state estimator. Source SI parameters depend on
author-supplied calibration, without an independently observed metric ruler.
Their guides use a 3D sphere over
an orthographic observed-prefix texture plane, not a recovered metric 3D room.
The 25 FPS bounce preserves native 720 $\times$ 576 through explicit 8-pixel side
padding/cropping; the 24 FPS pendulum preserves 480 $\times$ 640. Unobserved generated
extension frames have no real truth. Under the frozen source-detector controls,
bounce has 43 of 44 detections and 3.61-pixel author-mark error; pendulum has 67 of 78 and
3.26 pixels but fails the predeclared 90\% coverage gate. Its accepted neural
physical statistic is withheld. Against withheld author marks, the frozen
analytical forecasts have 17.39-pixel bounce error and 4.61-pixel pendulum error;
these source-model errors are distinct from neural RGB errors.

All six native-clock neural continuations were generated. In the bounce,
the unguided teacher has 0 of 44 unique detections and 44 ambiguous frames; visual
review confirms an extra ball. Guided teacher and student have respectively
9 of 44 and 22 of 44 detections, with conditional centroid errors 9.31 and 16.37 pixels.
The differing supports prevent a direct error ranking. Their moving balls change
color or flatten, and the teacher can render metadata from the initial JSON-like
prompt as visible text. A separate six-output natural-language follow-up retains
the frozen fit, guide and detector after viewing seed 42. The prompt-metadata
overlay is absent in the inspected frames, but unguided teacher trajectory error
is 110.05 pixels with 30 of 44 unique detections. Guided teacher and student errors are
14.89 pixels for the teacher and 15.34 pixels for the student with 20 of 44 detections each. Color/shape failures persist; differing
supports prevent an error ranking. These are development results, not an
independent validation. Neither these failures nor the source-model fit establish a real-world
physical advantage. The pendulum recording is excluded from redistributed media
because its reuse license has not been established.

A material-only bounce development follow-up replaces the guide sphere's lit
material with its observed-prefix RGB under an unlit material. All 57 projected
centers, forecast, first image, natural prompt, seed, clock and detector stay fixed.
Teacher and student unique detections increase from 20 of 44 each to 42 of 44 and 33 of 44;
conditional real-future centroid errors are 18.10 pixels for the teacher and 18.90 pixels for the student. On the 29 common
unique frames with the reused no-guide teacher, teacher errors are 110.25 without
and 20.09 pixels with the forecast guide. The analogous 25-frame student comparison
is 108.45 versus 20.59 pixels. These supports are unique-detection intersections,
not error-based filtering; missing/ambiguous frames remain in coverage. This
one already-inspected recording supports a narrow continuation result, not an
independent benchmark or general physical advantage. The prefix-only analytical
forecast itself has 17.39 pixels of error and was never refit to withheld frames.

\paragraph{Inference reproducibility.}
A separate installation of the renderer decodes 729 frames with unchanged input
and adapter tensor bytes. Its mean decoded difference from the historical run
is 3.780 levels out of 255; an unchanged-original-code repeat also differs by 3.774.
The historical independent DiffVAE decoder passes no generator: its noise is
not seeded by the target-latent generator. A fixed-latent GPU audit confirms
identical decoder values with the same explicit seed and different values
without it. This identifies an RNG source, not a complete bound on full-video
variance. Historical target seeds and seed-bootstrap intervals do not control
this extra decoder randomness. We tested explicit per-chunk decoder seeds in separate runs and retained the original measurements.
Two full 729-frame runs with that option still differ by 0.302 mean 8-bit RGB levels,
so the full pipeline is not claimed to be bitwise deterministic.

The additional P35 warm-component silhouette rule passed all 729 source frames and source-only thin-feed/duplicate controls. Actual seed 42 overlays nevertheless showed that a thick generated feeding column could be selected as the pile apex, with texture/color fragmentation reducing pile coverage. We reject this neural shape statistic and do not evaluate the other four seeds with it. This case illustrates why source-only detector controls cannot replace validation on generated pixels.

\section{Prospective matched priority-schedule ablation}
\label{sec:priority58}
This additional experiment isolates noise-dependent priority from a constant
current-reference prior. Before generation, we freeze five new target seeds
100--104 and three four-step schedules: $(1,1,1,1)$, $(4,4,4,4)$ and
$(4,4,1,1)$. All 15 calls share the same 729-frame material guide, appearance,
text, frozen student adapter, four-step sigmas, cache with two latent frames per chunk, five attention chunks and two sink chunks, together with decoder context of two left latent frames and one right latent frame. Within a seed, all profiles use the same two physical
H800s, target seed $s$ and decoder seed $s+k$ for chunk $k$. Profile order is
rotated by seed. Every declared call completes and fully decodes; no failed
output is removed or retried. These are offline full-future-guide conditional
renderings of one world, separate from official predictive benchmarks and
the three-step live serving profile.

The accepted earlier detector is reused without changing its four functions,
$I_0$ calibration or thresholds. Missing and ambiguous detections remain
explicit. Pairwise comparisons use the common unique-frame intersection of
all three profiles for each seed and bob. The predeclared interpretation gate
requires at least 90\% common coverage for a trajectory ranking; here all
15 clips have 100\% unique coverage for both bobs. The original motion gate
also remains: coverage at least 0.5, harmonic $R^2\geq0.5$ and amplitude at
least $\max(3\text{ px},0.25a_{\mathrm{src}})$, where $a_{\mathrm{src}}$ is the
source fit amplitude. All fits pass. We do not infer real-world masses,
material properties or collision accuracy from centroid agreement.

\begin{table}[t]\centering\small\setlength{\tabcolsep}{3.3pt}
\begin{tabular}{rlrrrr}\toprule
Seed & Priority & Red $\downarrow$ & Blue $\downarrow$ & Hue (\%) $\uparrow$ & FPS $\uparrow$\\\midrule
100 & Unit & \underline{1.989} & \underline{1.493} & \textbf{99.99} & \textbf{19.02}\\
100 & Constant 4 & \textbf{1.499} & 2.623 & 6.08 & 18.98\\
100 & Scheduled & 2.897 & \textbf{1.155} & \underline{99.38} & \underline{18.99}\\
101 & Unit & 1.719 & 1.979 & \textbf{99.99} & \textbf{19.00}\\
101 & Constant 4 & \textbf{1.207} & \underline{1.009} & \underline{99.77} & 18.93\\
101 & Scheduled & \underline{1.213} & \textbf{0.946} & \textbf{99.99} & \underline{18.95}\\
102 & Unit & 1.631 & \underline{1.612} & \textbf{99.99} & 18.73\\
102 & Constant 4 & \underline{1.251} & 2.419 & \underline{92.76} & \underline{18.91}\\
102 & Scheduled & \textbf{1.221} & \textbf{1.012} & \textbf{99.99} & \textbf{18.98}\\
103 & Unit & 1.873 & 1.495 & \textbf{99.99} & \underline{18.97}\\
103 & Constant 4 & \underline{1.383} & \underline{1.144} & \underline{85.11} & 18.87\\
103 & Scheduled & \textbf{1.177} & \textbf{1.065} & \textbf{99.99} & \textbf{19.04}\\
104 & Unit & 1.817 & 1.500 & \textbf{99.99} & \textbf{19.03}\\
104 & Constant 4 & \underline{1.349} & \underline{1.295} & \underline{15.25} & \underline{19.00}\\
104 & Scheduled & \textbf{1.218} & \textbf{1.033} & \textbf{99.99} & 18.93\\
\bottomrule\end{tabular}
\caption{All 15 new schedule outputs. Each bob has unique detections in all 729 frames;
the unchanged motion-fit validity gate passes for both. Errors are image-centroid RMSE in pixels. Scheduled denotes priorities $(4,4,1,1)$; Hue measures original-red hue retention. Emphasis compares schedules only within each seed; ties share emphasis. Seed identifiers are metadata.}
\label{tab:priority58-seeds}\end{table}

\begin{figure*}[!tp]\centering
\includegraphics[width=\textwidth]{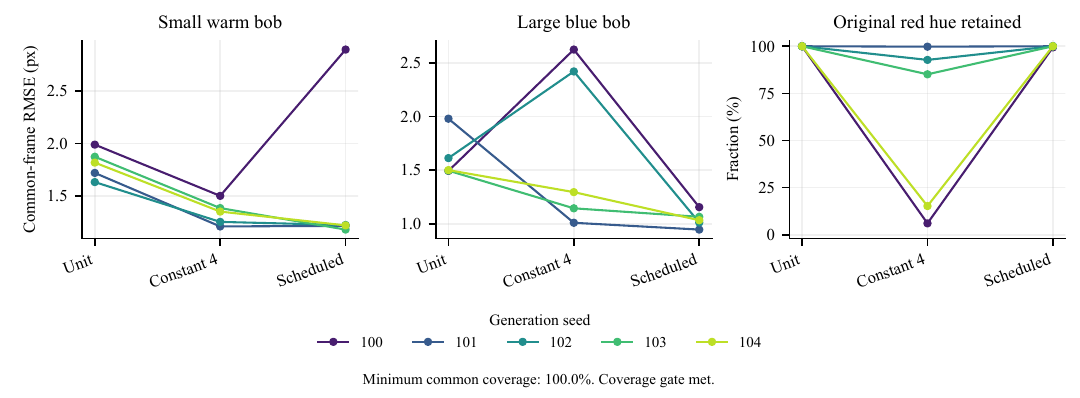}
\caption{All five new seeds under matched four-step sampling and decoder
context. Lines connect the same target seed. Scheduling improves mean two-bob
error and original red-hue retention relative to constant-four priority, but
the warm-bob error is higher on average and seed 100 is a visible exception.
No generated-RGB detection is replaced with a source position.}
\label{fig:priority58}\end{figure*}

The scheduled run averages 1.294 pixels over the two bobs.
The independent checkpoint runs in Table~\ref{tab:sca-p12-complete-pair}
average 1.293 pixels with the same schedule. Here the mean is 1.518 for constant
priority and 1.711 for unit priority. A paired seed bootstrap with 5,000 draws
and fixed analysis seed gives scheduled-minus-constant error $-0.224$ pixels
(95\% interval $[-0.476,-0.054]$). Original red-hue retention is 99.866\%
versus 59.794\%; their paired difference is 40.072 percentage points
(interval $[5.957,74.372]$). This five-seed uncertainty estimate concerns
generation variation in one source world. Decoder seed ranges overlap
between different target seeds because the frozen policy uses $s+k$; it is
not an estimate over fully independent decoder randomness or source worlds.
The scheduled warm-bob error is 1.545 pixels versus constant priority's 1.338;
the blue-bob error falls from 1.698 to 1.042. We retain both object errors,
all per-seed values and the seed-100 exception rather than claiming universal
improvement.

Median warm valid-file rates are 19.00, 18.93 and 18.98 FPS for unit, constant
and scheduled priority. The common window excludes the first 73 frames and
includes the final drain, using 656 remaining frames. Median total job elapsed
times are 101.94, 101.30 and 101.18 seconds; these include lease waiting,
process startup, inference, drain and full CPU validation, and are not pure
inference or model-loading latency. Actual eight-time sheets of all 15 clips
show the two bobs and the constant-priority hue drift. Some late frames have
a narrow colored border and changed string/highlight appearance; the centroid
metric does not assess those defects. This study supports schedule behavior
on the measured pendulum scene, while cross-world semantic reliability and
the closest proxy-conditioned streaming comparison remain open.

\section{Cache semantics and reference priority}
The student uses two latent frames per chunk, a five-chunk window, two pinned
sink chunks and last-step K/V commits. Sinks are complete chunks. A reference-only
pass caches the current coarse K/V, reused across denoising steps. Integer
reference multiplicity $\gamma_i$ is equivalent to an additive $\log\gamma_i$
attention-logit prior; the cache stores one copy after the forward call.
The four-step schedule is $[1,0.909375,0.725,0.421875,0]$; the three-step profile
uses $[1,0.909375,0.421875,0]$.

The separately supplied strict visibility mask allows reference queries to read only
reference history; the archived causal-stage configuration instead uses refpast.
The historical inference hook also exposes target history
and evicts reference prefixes. The isolated correction separates these roles.
Eight-chunk CPU tests against the actual role mask reduce maximum attention
output error from $0.56724$ to $7.15\times10^{-7}$ with unbounded references/no sinks.
Changing target history leaves corrected reference outputs bitwise equal.
Both actual corrected-cache collision videos still fail to recover the intended
motion; this negative outcome is retained. Bounded prefixes, sinks and last-step
commits remain explicit approximations.

We reuse fixed task/sampling adapters. The code implements clean-history
conditional velocity regression and a pure-regression option with auxiliary
weights zero. Recovered late-hop logs record positive ODE regression and zero
DMD/endpoint coefficients, despite the checkpoint's legacy objective label.
This verifies those recorded updates, rather than the missing early history.

\section{Bounded per-role cache diagnostic}
The historical serving hook allows a reference pass to read committed target
history. We construct a separate candidate that stores reference and target
K/V by role and restricts reference queries to reference history. Target
queries retain both histories and the staged current reference. The candidate
preserves the three-step priority tuple $(4,4,1)$, two-latent chunks, five-chunk
window, two sink chunks, last-step commits and decoder context. Historical
sink--rolling overlap retains its original read multiplicity, while stored
tensors remain unique. Keys retain their absolute post-RoPE coordinates.

The CPU regression runs 15 chunks through four residual layers with independent
projections, timestep inputs, gates and the LTX positional construction. An
independently specified dense bounded-role oracle recomputes historical states
and compares outputs and retained K/V. It also exercises the actual LTX
Attention, RMSNorm, gating and output modules with small random weights.
Across the random FP32 fixtures, the maximum projected-K/V error is
$7.2\times10^{-7}$; the FP64 error is below $1.4\times10^{-15}$.
The BF16 arithmetic comparison has maximum K/V difference 0.03125.
The original mixed-history hook has reference-output error 0.1328 against
the bounded-role oracle. Perturbing target history leaves the candidate's
reference outputs bitwise unchanged. Checks additionally cover all 240
per-layer role traces, window eviction, immutable early-step history and
rejection of future IDs and duplicate commits. Incorrectly resetting positions
produces output error 0.0768 in the negative control.

This test verifies bounded-cache semantics with synthetic weights. The finite
reference horizon and last-step approximation still differ from unbounded
training visibility. A separately frozen six-call diagnostic applies the
candidate to the three authored shared-world action branches and both cameras,
holding the original guide, anchor, prompt, checkpoint and random seeds fixed.
Its selection follows observed failures and is treated as a post-hoc
implementation diagnostic rather than a new training experiment or an
independent benchmark.

All six calls complete and fully decode to 233 frames. Fixed-time comparisons
with the original three-step student show mixed effects. For port observer A,
cargo remains at rest at frames 36 and 72, removing the premature lift seen
in the original output at those inspected times. Late boxes still merge,
and observer B's cargo is partially occluded. Collision observer B better
retains the red/yellow barrier arrangement at frame 232 but returns toward
the coarse reference appearance. Observer A develops an additional
windshield-frame structure. Fire response remains incorrect: late flame is
more prominent, A continues spraying at frame 168, and B retains flame at
frames 168 and 232. Both casings remain grey instead of the source's fully
charred state. The diagnostic has no corresponding candidate no-action or
withheld-player branches, so it does not establish improved intervention
isolation. These observations separate a verified cache property from
rendered event fidelity and appearance quality.

\section{State-conditioned cache ablation}
\label{sec:state-conditioned-cache}

The courtyard drainage scene tests whether historical features preserve
superseded visual states. The paired branches have the same
camera, first image and text and have exactly matched RGB through frame 35.
Opening the gate lowers the simulator's water depth from 0.560 to 0.025 m
and exposes the pavers beneath the cargo. The idle branch retains 0.560 m of
water. The depth traces come from an analytic area--volume simulator with
rigid-body buoyancy. We use them for this mechanism-specific diagnostic.

For a current block $k$ and a historical latent slice $j$, let $h_k$ be the
latest available simulator water level, $h_j$ the level at the historical
slice, and $c_j(p)$ the fraction of subpixel rays in token $p$ that intersect
the historical water rectangle. We ray-cast at the historical camera pose,
ignoring occlusion. The intervention excludes cached keys and values at
$p$ when $h_j-h_k\geq0.10\,\mathrm{m}$ and $c_j(p)\geq0.25$.
We apply this rule to pinned target tokens, to pinned and rolling target
tokens, or to both target and reference tokens in the pinned and rolling
cache. Each variant retains the incoming guide latents, the three-step
schedule and the original first image. Its rule reads state at or before the
current block boundary. The video guide is pre-encoded for these runs.

\begin{table*}[!tp]
\centering\small
\begin{tabular}{lrr}
\toprule
Cache tokens subject to removal & Action passes $\uparrow$ & Exposed frames $\uparrow$\\
\midrule
Original cache & 0 of 3 & 0 of 9\\
Pinned target & 0 of 3 & 0 of 9\\
All past target & 0 of 3 & 0 of 9\\
All past target and reference & 0 of 3 & 0 of 9\\
\bottomrule
\end{tabular}
\caption{One existing scene and three matched generation seeds. The visual rubric requires a flooded basin at 1.00 s and exposed pavers at 8.00, 9.00 and 9.67 s for an action pass. Exposed frames count the nine late observations per mode.}
\label{tab:cache-diagnostic}
\end{table*}

We generated 11 additional 233-frame videos at $960\times544$ and 24 FPS. We assessed four prespecified frames per video with the cache variant masked. The idle guard selected zero removals and the surface remained flooded. The unfiltered action replay and guarded idle replay at seed 4101 differed from the archived videos by 0.77 and 2.43 RGB levels on average (0--255 scale). Both replays reproduce the archived visible-state grades. 
All filtered action clips retain water around the cargo at each late sample. The localized removal of historical keys and values is insufficient to recover the state transition in this scene.

\begin{figure*}[!tp]
\centering
\includegraphics[width=\textwidth]{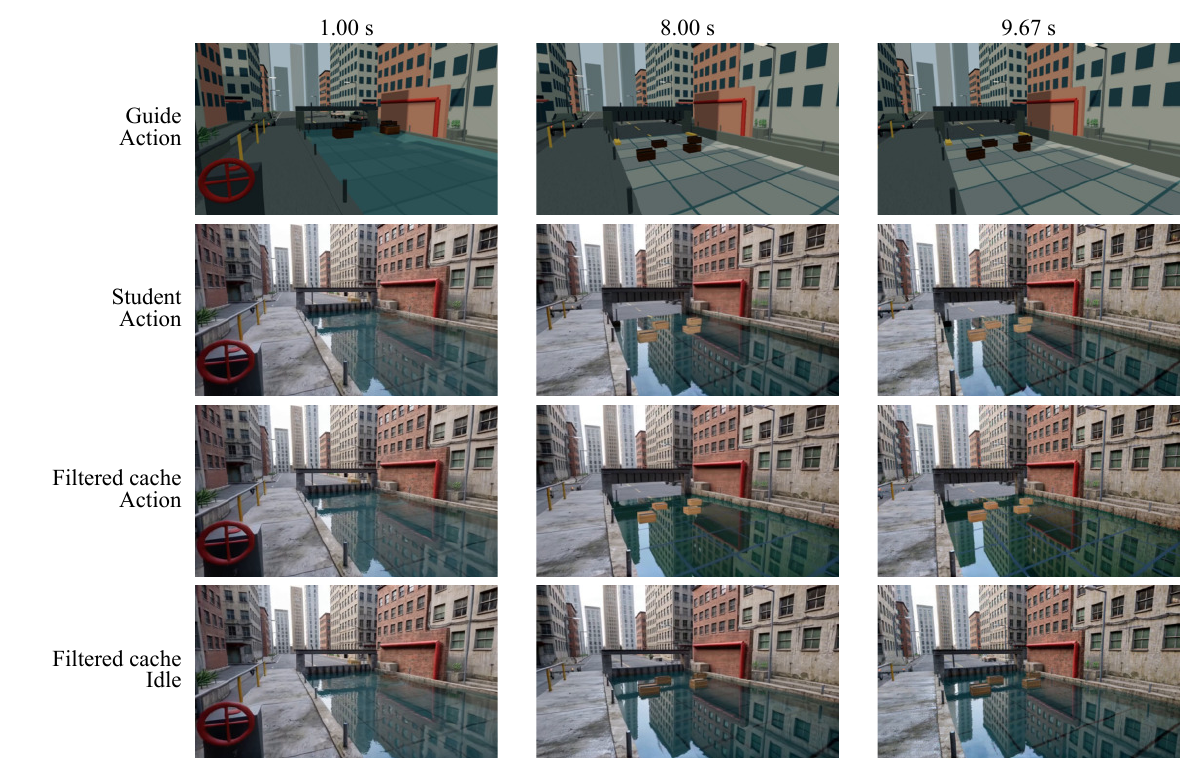}
\caption{Matched camera times from the drainage guide, baseline and cache
  intervention at seed 4101. Full frames show the water, pavers and cargo
  used to assess the final state.}
\label{fig:state-conditioned-cache}
\end{figure*}

\section{Simulator-conditioned regional re-anchoring}
\label{sec:reanchor94}

The drainage study in Sec.~\ref{sec:state-conditioned-cache} identifies a
case where the rendered water surface persists after the simulated basin
has drained. We use the updated simulator observation to re-anchor the
latent representation of the affected region during denoising. For block
$k$ and denoising step $i$, let $x_{k,i}$ be the current target latent,
$z_k$ the encoded RGB guide, $\epsilon_k$ the Gaussian noise sampled for
the block, and $\sigma_i$ the noise level. We apply the update
\begin{equation}
  x_{k,i} \leftarrow x_{k,i} + r_k \odot
  \big[(1-\sigma_i)z_k + \sigma_i\epsilon_k - x_{k,i}\big].
\end{equation}
The weight $r_k$ is shared across latent channels. At a latent cell and
time, let $m$ indicate that the camera ray footprint intersects the
basin and that the measured water level is at most 0.030 m. Let $n$ be
the number of the cell's four spatial neighbors with $m=1$. We set
$r_k=\eta m(0.5+0.125n)$, where $\eta$ sets the blend strength. The footprint
test samples sixteen rays per cell and requires at least four hits.
The blend uses the current guide and the same noise sample as the target.
A scheduled denoising step follows the blend. Three-step evaluation uses
noise levels $1.000$, $0.909375$, $0.421875$ and $0$.

\paragraph{Sampling and strength.}

We first compare three blends and the original renderer at seed 4101. The full blend at $\sigma_i=0.909375$ retains flooding. Both blends at $\sigma_i=0.421875$ expose the pavers. A full late blend exposes the coarse surface material. We select the 0.55 late blend, which retains more of the rendered appearance. We freeze that choice before sampling two additional seeds.

\begin{table*}[!tp]
\centering\small
\begin{tabular}{llrrr}
\toprule
Guide delivery & Three-step renderer & Action passes $\uparrow$ & Idle passes $\uparrow$ & Warm output FPS $\uparrow$\\
\midrule
Pre-encoded & Original & \underline{0 of 2} & 2 of 2 & \textbf{25.35}\\
 & Regional re-anchor & \textbf{2 of 2} & 2 of 2 & \underline{24.97}\\
\midrule
Arriving RGB and state & Original & \underline{0 of 1} & 1 of 1 & \textbf{15.46}\\
 & Regional re-anchor & \textbf{1 of 1} & 1 of 1 & \underline{14.35}\\
\bottomrule
\end{tabular}
\caption{Paired drainage test with two additional pre-encoded seeds and one arriving-guide seed. An action pass requires a flooded basin before exposure and visible pavers with supported cargo at 8.00, 9.00 and 9.67 s. The idle branch requires continued flooding. FPS is measured across the final ten 16-frame publications for the action clips and aggregated by median. The arriving-guide row includes receiving and encoding new RGB; browser presentation is reported in the text. First and second results are bold and underlined within each delivery mode. The idle pass counts tie.}
\label{tab:reanchor94}
\end{table*}

\paragraph{Pre-encoded guides.}

Across two further seeds, the selected setting exposes the pavers and supports the crates at all three late evaluation times in 2 of 2 action clips. The original renderer passes 0 of 2. Both settings preserve flooding in the idle clips. A masked author assessment checks the initial state, exposed pavers and crate support. The basin keeps a broad wet sheen and some coarse texture. The transition becomes visible over a few frames.

\paragraph{Arriving guides.}

Four concurrent calls use a further seed and matched action and idle branches on two H800s per call. A browser steps the simulator and sends only the first nine frames before renderer readiness. The next 224 frames and their state records arrive incrementally. The command is delivered at source frame 44. The paired streams have 44 identical initial RGB frames, all 233 camera poses in common, and exactly matching RGB and state within each action or idle branch.

The water reaches the exposure threshold at frame 164. The first eligible latent in the re-anchored run is at frame 168. Among the examined frames, frame 176 is the first to show both readable pavers and supported crates. Chromium presents that verified sample 12.55 s after the command and 3.61 s after receipt of the first floor-exposure state. The original action stream retains water, and both idle streams remain flooded. The re-anchored action run delivers 14.35 decoded-file FPS and 12.66 browser FPS in the measured warm interval.

\begin{figure*}[!tp]
\centering
\includegraphics[width=\textwidth]{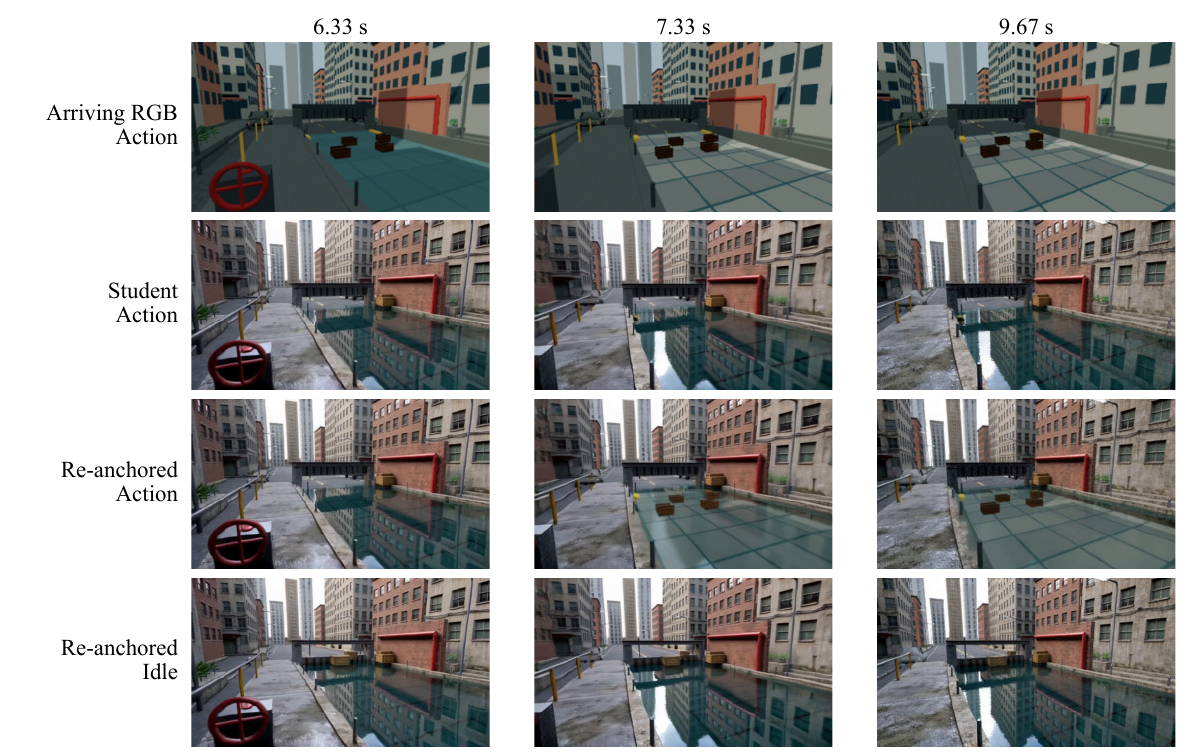}
\caption{Drainage with arriving-frame guidance at seed 6101. At 6.33 s,
the basin is flooded. The generated sequence with regional re-anchoring
shows the pavers and supported crates at 7.33 and 9.67 s. The matched
original action run and the idle control retain a reflecting water surface.
All columns show full frames at the same source times.}
\label{fig:reanchor94}
\end{figure*}

Figure~\ref{fig:reanchor94} shows the actual browser-guided rollouts. These measurements cover this engineered basin with an analytic water-level state and a camera-projected region.

\section{Transfer across cloth and rigid-body interactions}
\label{sec:reanchor95}\label{sec:local}

We test whether the optional regional blend in Fig.~\ref{fig:system}, evaluated in Sec.~\ref{sec:reanchor94}, transfers
from drainage to deformation and fracture. In the workshop, two robot arms
lift and release one textile over a brass sphere. At the coastal observation
station, a connected ram contacts a pane. In the railway gallery, one routed
rigid body breaks the fronts of two exhibition cases in sequence. The cloth
uses an XPBD solver with contact projections. In the two fracture scenes,
native contact triggers a pre-cut replacement and the resulting shards
evolve as free rigid bodies. We keep the blend strength $\eta=0.55$ and use
it at $\sigma_i=0.421875$, as selected in the drainage study.

\paragraph{Projected regions.}
For latent time $\ell$ and affected component $o$, let $m_{\ell,p}^{o}$ be
one when at least four of sixteen rays in cell $p$ intersect $o$'s bounds,
and zero otherwise. The cloth region uses the union of its current and
initial bounds after observed displacement reaches 0.05 m. Each fractured
pane uses its fixed envelope and the current positions of its shards. The
projection uses the camera pose at $\ell$. With $n_{\ell,p}^{o}$ the
number of covered four-neighbor cells, and $\tau_o$ the first observed
latent time at which $o$ changes, the weight is
\begin{equation}
r_{\ell,p}=\eta \max_{o\in\mathcal C(\ell)} \left[
m_{\ell,p}^{o}\left(0.5+\frac{n_{\ell,p}^{o}}{8}\right)
\min\left(1,\frac{\ell-\tau_o+1}{2}\right)\right],
\end{equation}
where $\mathcal C(\ell)$ contains the affected components observed by
time $\ell$. An empty set yields zero weight. These coarse bounds omit
occlusion queries. The area-matched uniform control applies
$\bar r_\ell=P^{-1}\sum_{p=1}^{P}r_{\ell,p}$ to all $P=510$ cells in the
same latent slice. It retains the regional blend's total weight and timing.

\paragraph{Matched protocol.}
For each of the three scenes and three additional seeds, we generate the
original and regional renderers on action and idle branches, plus the
uniform blend on the action branch. All 45 runs use the same three-step
schedule, resolution, and output length. The two branches share all 233
camera poses and their initial image and neutral text. The decoded guides
are identical until the command, for 36 frames in the workshop and 72 in
each fracture scene. The guidance is pre-encoded. Original and regional
comparisons use the same physical GPU pair within each seed and scene.
Three launches were interrupted before producing video and were replayed
on the same devices with the frozen settings.

An author checks full frames under masked method labels. A positive
action score requires a recognizable initial state and the specified
consequence at 8.00, 9.00 and 9.67 s. Cloth coverage requires a recognizable
sphere contour beneath the sheet. The observation station requires an
open aperture with retained fragments. The gallery requires evidence for
both fronts. Idle success requires retention at all five sampled times.
We also record visible changes in material quality and temporal continuity.

\begin{table*}[!tp]

\centering\small

\begin{tabular}{lrrrrr}

\toprule

 & \multicolumn{3}{c}{Action passes $\uparrow$} & \multicolumn{2}{c}{Idle passes $\uparrow$}\\

\cmidrule(lr){2-4}\cmidrule(lr){5-6}

Mechanism & Original & Regional & Uniform & Original & Regional\\

\midrule

Cloth placement & 3 of 3 & 3 of 3 & 3 of 3 & 3 of 3 & 3 of 3\\

Observation pane & \underline{0} of 3 & \textbf{3} of 3 & \textbf{3} of 3 & 3 of 3 & 3 of 3\\

Gallery cascade & \underline{0} of 3 & \textbf{3} of 3 & \underline{0} of 3 & 3 of 3 & 3 of 3\\

\bottomrule

\end{tabular}

\caption{Masked assessment of paired action and idle trials. The uniform blend has the same aggregate weight as the regional blend at each latent time. Best and second distinct results are bold and underlined within each scene and branch. Fully tied groups have plain values.}

\label{tab:reanchor95}

\end{table*}

\paragraph{Observed consequences.}

The original, regional, and uniform variants pass 3, 9, and 6 of nine action trials, respectively. Within matched seeds and scenes, regional blending recovers 6 action trials and loses 0. Joint action and idle passes are 3 of nine for the original and 9 of nine for the regional renderer (Table~\ref{tab:reanchor95}).

Cloth coverage passes in all three settings. The regional renderer reproduces the openings and fragments in both fracture scenes. 6 of the 6 successful regional fracture clips also show obvious coarse material transfer. In the gallery, both openings persist with regional blending, and the uniform blend renders partial outcomes. The larger observation aperture can be recovered with either blend.

\paragraph{Delivery and spatial differences.}

Median output rates for the action trials are 25.06, 24.96 and 25.03 FPS, with publication intervals of 638.40, 641.01 and 639.14 ms per 16-frame block. The median paired change from the original to the regional renderer is -0.07 FPS. At late times the mean RGB difference against the original renderer outside the projected region dilated by one cell is 7.82 on the 8-bit scale. Identical zero-blend idle settings vary by 0.81 RGB levels on average. These quantities describe pixel differences between runs.

\paragraph{Projected sphere color cue.}

An auxiliary cloth measure uses brass and teal color fractions at the sphere's projected upper surface. We freeze hue and occupancy thresholds with the native guides and the first image. Both native branches match their expected labels at all six checked times. The original, regional and uniform action videos pass this cue in 3, 3 and 3 of three clips. This measure is sensitive to color and projected location. The visual rubric additionally checks that the textile covers the sphere contour.

\paragraph{Three-step checkpoint comparison.}

We exchange the task adapter for the causal checkpoint before teacher-velocity regression. The prompt, guide, appearance image, seed, and three-step serving configuration match each deployed run. Eight pairs use the same physical GPUs. One gallery call is recovered on a second H800 pair after two startup interruptions. This comparison evaluates rendered states.

\begin{table*}[!tp]

\centering\small

\begin{tabular}{lrrr}

\toprule

Mechanism & Causal checkpoint $\uparrow$ & Deployed $\uparrow$ & Deployed with regional blend $\uparrow$\\

\midrule

Cloth placement & 3 of 3 & 3 of 3 & 3 of 3\\

Observation pane & \textbf{3} of 3 & \underline{0} of 3 & \textbf{3} of 3\\

Gallery cascade & \textbf{3} of 3 & \underline{0} of 3 & \textbf{3} of 3\\

\bottomrule

\end{tabular}

\caption{Action passes at the shared three-step budget. First and second distinct results are bold and underlined within each scene. Ties across all methods are plain.}

\label{tab:checkpoint95}

\end{table*}

\begin{figure*}[!tp]
\centering
\includegraphics[width=\textwidth]{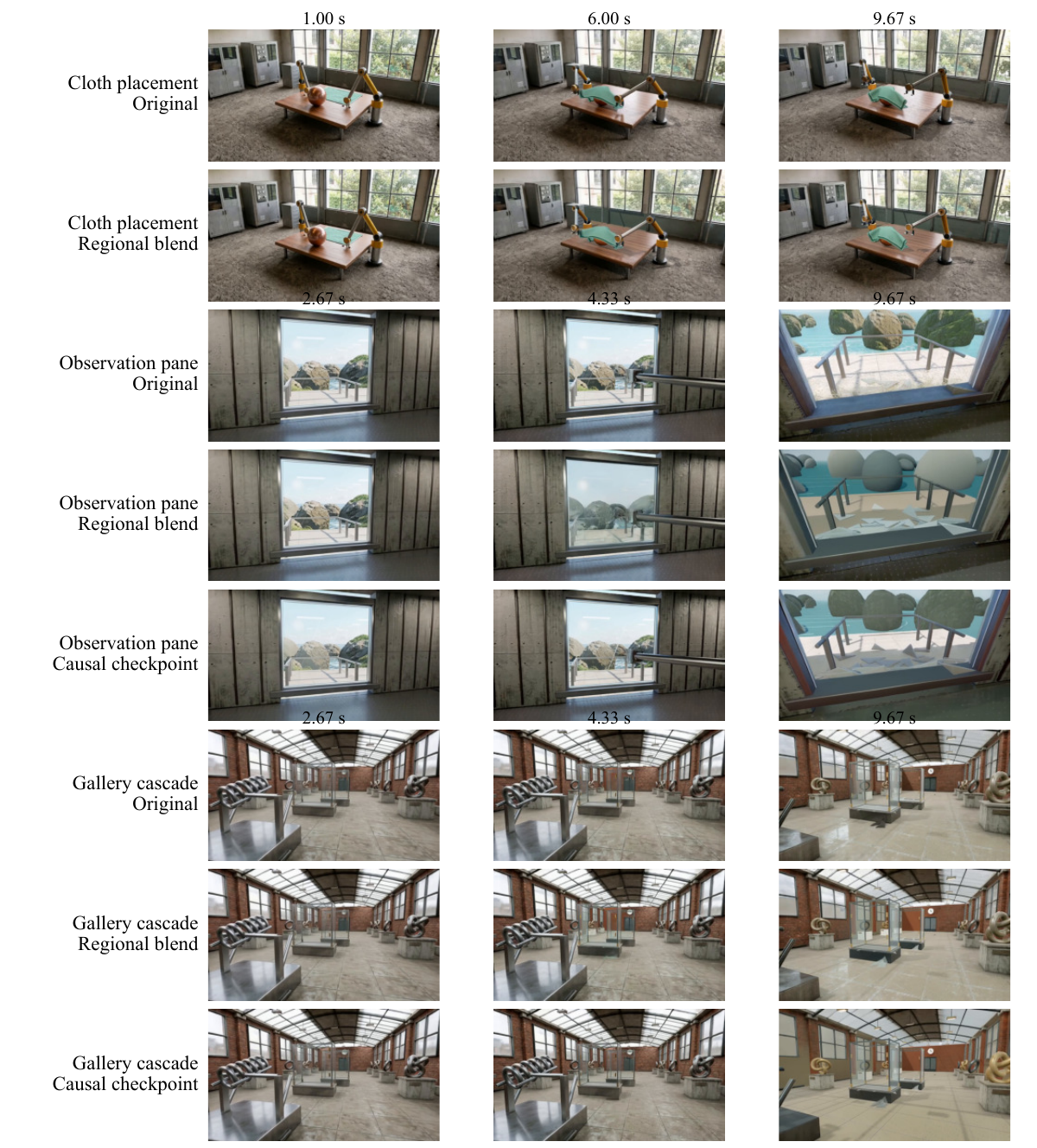}
\caption{All three mechanisms at fixed seed 7101. Columns follow the same
source times within each mechanism. The first column shows the initial
state, the second shows physical motion or contact, and the third shows
the late consequence. The fracture rows include the earlier causal
checkpoint alongside the deployed checkpoint with and without the blend.}
\label{fig:reanchor95}
\end{figure*}

The causal checkpoint and deployed renderer with regional updates each pass all nine action trials. The deployed checkpoint alone passes the three cloth trials. Across the two fracture scenes, the mean late RGB difference outside the projected region, against the original deployed video, is 16.93 for the causal checkpoint and 7.95 for the deployed checkpoint with regional updates. The generated sequences retain visibly coarse material inside the changed region. Figure~\ref{fig:reanchor95} compares the resulting appearances at matched times.

\section{State updates and appearance transfer}
\label{sec:transitions96}

We compare absolute regional blending with two alternatives. Each scene contributes three new seeds. The action guide, appearance anchor, text, three-step sampler and physical H800 pair match within each group.

\paragraph{Latent state difference.}
Action and idle share 233 camera poses and an identical decoded prefix of 36 cloth frames or 72 fracture-scene frames. Let $r_k^A$ and $r_k^I$ be their guide latents at chunk $k$. Both use encoder $E$. The transformer receives the action reference tokens. At the final noise level $\sigma_i=0.421875$, we update
\begin{equation}
 z_{k,i}^{+}=z_{k,i}+(1-\sigma_i)\,w_k\odot(r_k^A-r_k^I),
 \label{eq:transition96}
\end{equation}
where $z_{k,i}$ is the current target, $w_k$ denotes the feathered region weights, and $\odot$ multiplies them across channels. Subtracting the two noise-matched latents cancels shared noise. Before the command the latent difference is exactly zero. Target denoising takes three transformer calls.

\paragraph{Event-limited blending.}
We apply the absolute update in Sec.~\ref{sec:reanchor95} to each object for six latent samples after cloth displacement exceeds $0.05$ m or a pane fractures. We ramp up over two samples and taper at the end. The late evaluation follows the end of every update.

\paragraph{Assessment.}
With method and seed labels hidden, we require a recognizable initial state and the expected consequence at $8.00$, $9.00$, and $9.67$ s. Every affected pane must show a persistent opening or fracture and fragments. We separately grade visible transfer of coarse materials, texture or lighting. The joint criterion combines state retention and absence of obvious transfer.

\begin{table*}[!tp]

\centering\small

\begin{tabular}{lrrrrrr}

\toprule

Variant & Cloth $\uparrow$ & Single pane $\uparrow$ & Two panes $\uparrow$ & Glass, no coarse transfer $\uparrow$ & FPS $\uparrow$ & Interval (ms) $\downarrow$\\

\midrule

Original student & 3 of 3 & \underline{1} of 3 & \underline{0} of 3 & \underline{1} of 6 & 24.97 & 640.72\\

Persistent update & 3 of 3 & \textbf{3} of 3 & \textbf{3} of 3 & 0 of 6 & \underline{25.08} & \underline{637.94}\\

Latent difference & 3 of 3 & \textbf{3} of 3 & \textbf{3} of 3 & \textbf{6} of 6 & 24.99 & 640.32\\

Timed update & 3 of 3 & \textbf{3} of 3 & \underline{0} of 3 & 0 of 6 & \textbf{25.12} & \textbf{637.04}\\

\bottomrule

\end{tabular}

\caption{Matched action trials at three new seeds per scene. The joint glass criterion requires both the expected persistent consequence and no obvious coarse-material transfer. Warm file intervals span ten 16-frame blocks after five initial blocks. Bold and underlined numbers indicate first and second distinct results where applicable.}

\label{tab:transition96}

\end{table*}

\paragraph{State and material checks.}

\begin{figure*}[!tp]
\centering
\includegraphics[width=\textwidth]{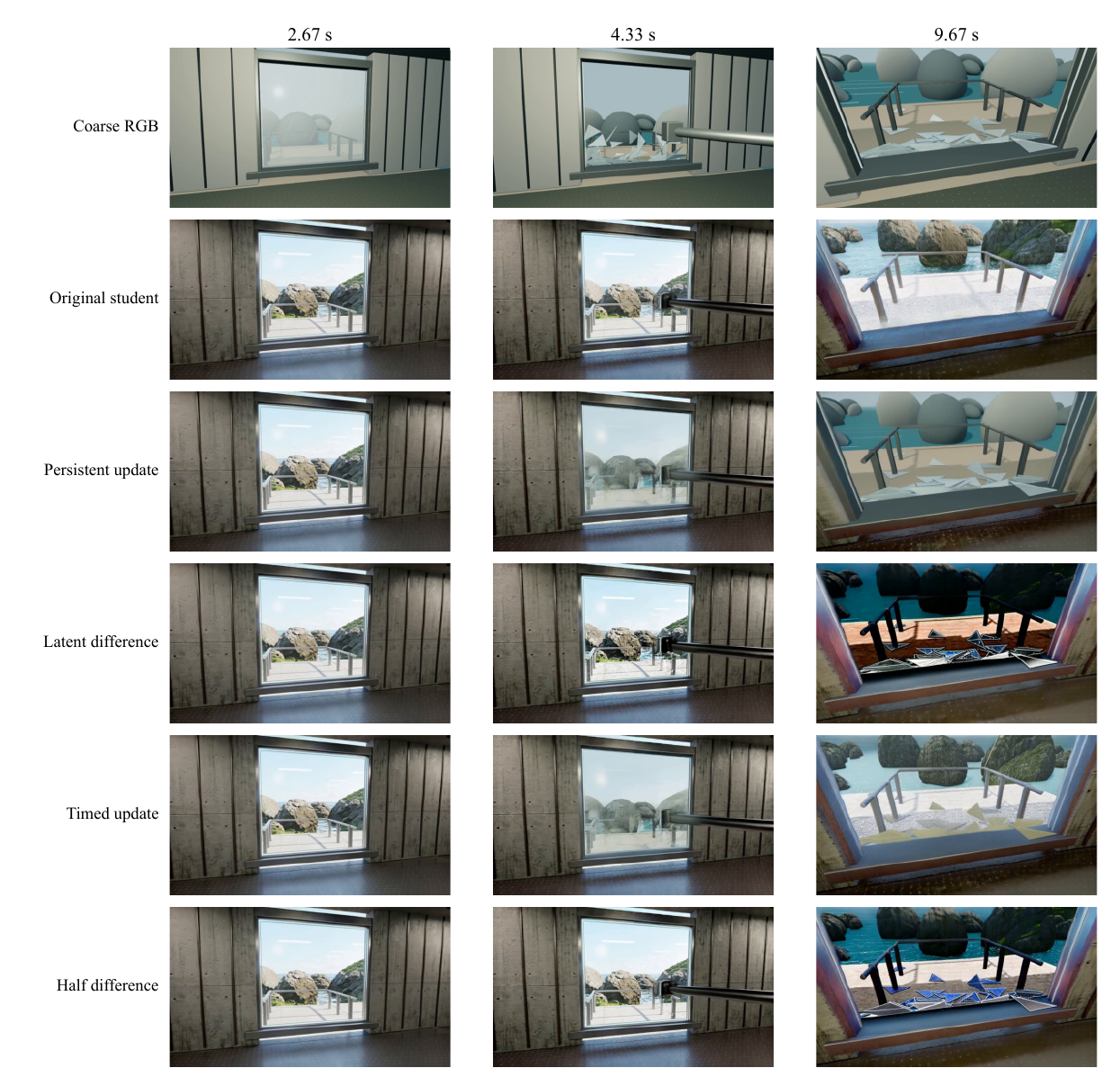}
\caption{Observation room at matched source times. The piston breaks a single tall pane, followed by a viewpoint change toward the opening. All generated rows use the same initial image, guide, prompt and seed 8101. The last sample is long after the timed update ends.}
\label{fig:transition96observation}
\end{figure*}

\begin{figure*}[!tp]
\centering
\includegraphics[width=\textwidth]{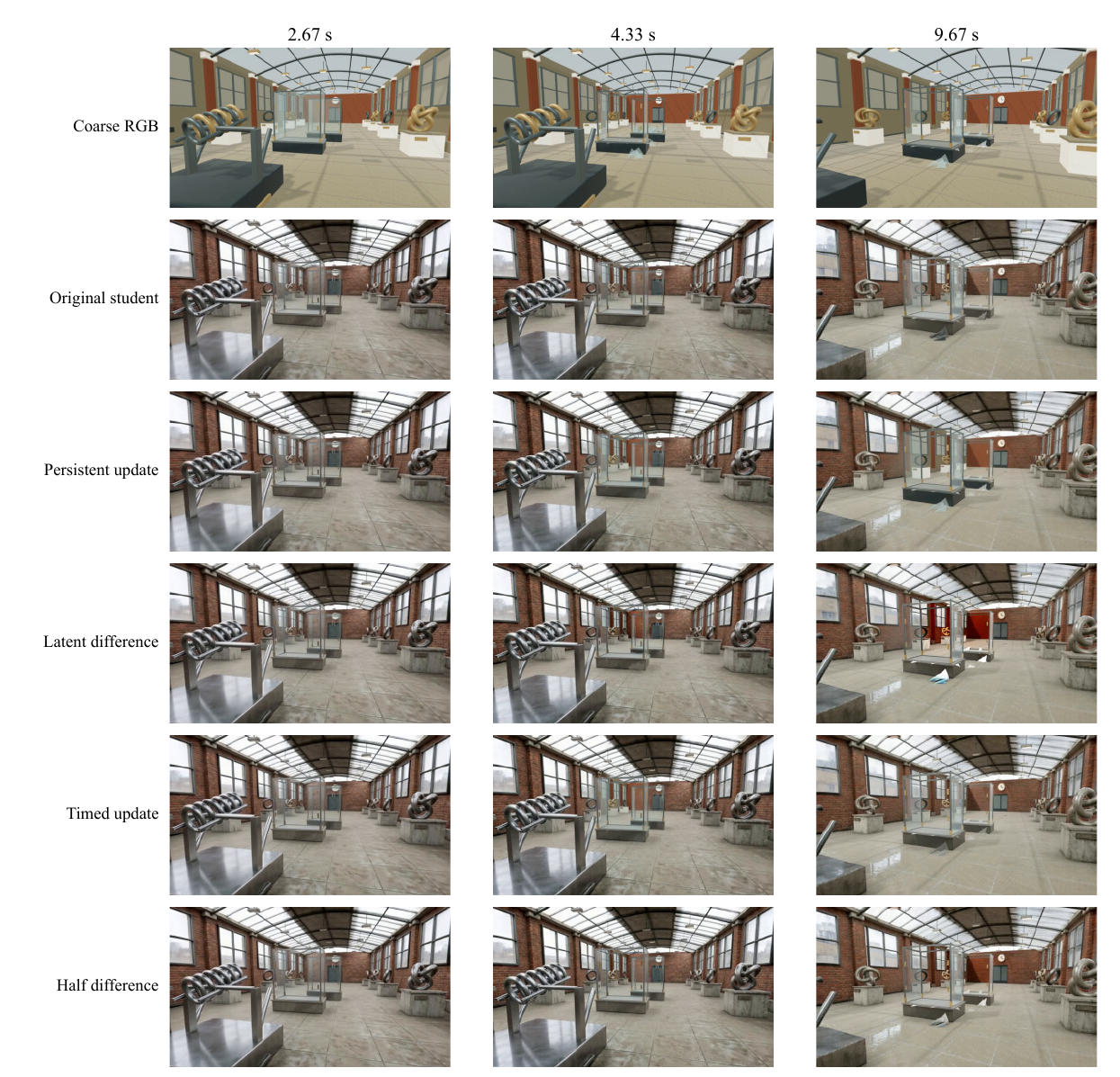}
\caption{Two fracture events in the exhibition gallery. The left glass fronts respond to successive contacts. The top row shows the simulator guide. Generated rows retain the full frame and use the same three times and seed 8101.}
\label{fig:transition96gallery}
\end{figure*}

The original, persistent, difference and timed variants realize 4, 9, 9 and 6 of nine action consequences, respectively (Table~\ref{tab:transition96}). In the six fracture trials, the three update variants show obvious coarse-material transfer in 6, 0 and 3 clips. The timed update persists through the end of the single-pane episode. It leaves at least one incomplete front in each two-pane episode. Figures~\ref{fig:transition96observation} and~\ref{fig:transition96gallery} show the first seed across all methods.

\paragraph{Relative changes in the background.}

The persistent, difference and timed variants differ from the original by 8.45, 10.57 and 5.70 mean 8-bit RGB levels outside a one-cell dilation of the fracture region. Within the region, on pixels whose factual and idle guides differ by at most six levels in every channel, the corresponding differences are 25.22, 15.38 and 12.22. This is relative deviation from the original generated appearance at the three late times.

\paragraph{Preparation and delivery.}

Across nine difference calls, preparing idle latents has a median wall time of 1.78 seconds. Median warm delivery is 24.99 FPS with a 640.32 ms publication period. Idle preparation includes its video decode, causal VAE encode and subtraction before the denoiser is loaded. The measured warm output rate begins after reference encoding and excludes online acquisition and display.

\paragraph{Difference strength.}

The shuffled clips show dark coastal shadows and overbright gallery fragments. We halve the maximum difference weight from $0.55$ to $0.275$ and rerun the six fracture trials. The original difference strength and the reduced strength each retain 6 of six consequences. A second shuffled pair review finds excessive contrast in 6 clips at full weight and 0 at half weight. Mean in-region HSV saturation at the three late samples is 0.411 and 0.291. Saturation describes the color shift, while the state and appearance observations use separate labels. Some gallery fragments retain large opaque folds. This follow-up uses the same six episodes and seeds.

We preserve 2 interrupted starts with zero emitted fragments. The retries use the originally assigned seeds and GPU pairs.

\section{Caching live guides and redistributing reference attention}
\label{sec:reference98}

We ablate guide preparation and rendering in 16 live runs, using two
command times and seeds per environment. Both simulator instances advance
after model readiness. Within each group, all 233 factual and idle rasters,
states and cameras match across profiles. The two H800s, weights,
three denoising steps and decoder configuration are fixed within each group.

\paragraph{Preprocessing cache.}
Independent buffers retain the factual and idle frames after resizing and
BF16 normalization while they remain in the overlapping causal windows.
The encoder concatenates the retained and newly prepared frames and
computes the original VAE transform for the full current window.

\paragraph{Redistributing reference slots.}
Let $N$ denote the number of keys in the current reference chunk and
$\mathcal R_k\subseteq \{1,\ldots,N\}$ the nonempty projected consequence
region for chunk $k$. During the first two denoising steps, two copies
of the $N$ reference keys and values remain global. The other $2N$ entries
cycle through indices in $\mathcal R_k$. If $q_{ki}$ counts the resulting
copies of key $i$, this is equivalent to adding $\log q_{ki}$ to its
attention logit. A block without a projected update uses four global copies.
The final denoising step uses one global copy. All profiles keep the same
reference sequence length and use the same history cache. One regional
profile uses attention with the factual guide only. The second also adds
the half-strength latent difference in the last denoising step.

\paragraph{Outcomes and clocks.}
An author-side review masks the profile and seed. Passes require the initial
state and a clear outcome at frames 192, 216 and 232. Fracture requires an
opening and separated debris. Drainage requires paving and crate contact.
Command-to-visible time runs from command receipt to the browser callback
of the first sustained result sampled on an eight-frame grid.
Throughput uses browser callbacks after the initial 73 frames.
Observation age measures capture to callback receipt. Scored media match
the original browser fragments frame by frame.

\paragraph{Cache only.}

Reusing the resized and normalized buffers reduces median changed-block preparation from 836 to 703 ms. Both runs per scene keep their state labels. The 56 checked BF16 input windows are bitwise identical. The corresponding decoded videos have mean absolute RGB differences of 0.027 to 1.517 levels on the 8-bit scale. The pair with the largest difference already diverges in the initial nine frames, before the cache is first used.

\paragraph{Regional weighting.}

\begin{figure*}[!tp]\centering
\begin{minipage}{\textwidth}
\centering\small
\begin{tabular}{lrrrrr}\toprule
Condition & State $\uparrow$ & Coarse $\downarrow$ & Guide prep. (ms) $\downarrow$ & Browser FPS $\uparrow$ & Age (s) $\downarrow$\\\midrule
Latent difference & \textbf{2 of 4} & \textbf{0 of 4} & 836.43 & 15.99 & 3.15\\
Cached difference & \textbf{2 of 4} & \textbf{0 of 4} & 702.92 & \underline{16.74} & 2.94\\
Regional attention & \underline{1 of 4} & \underline{2 of 4} & \textbf{295.43} & \textbf{17.13} & \textbf{2.45}\\
Regional and difference & \textbf{2 of 4} & 4 of 4 & \underline{620.37} & 16.44 & \underline{2.84}\\
\bottomrule\end{tabular}
\captionof{table}{Matched live-input ablation at $960\times544$ with two H800s per run. Each condition covers four scene and command pairs. Guide preparation pools blocks with a changed region. Browser FPS and observation age take the median of the four run-level summaries.}
\label{tab:reference98}

\end{minipage}\par\medskip
\includegraphics[width=\textwidth]{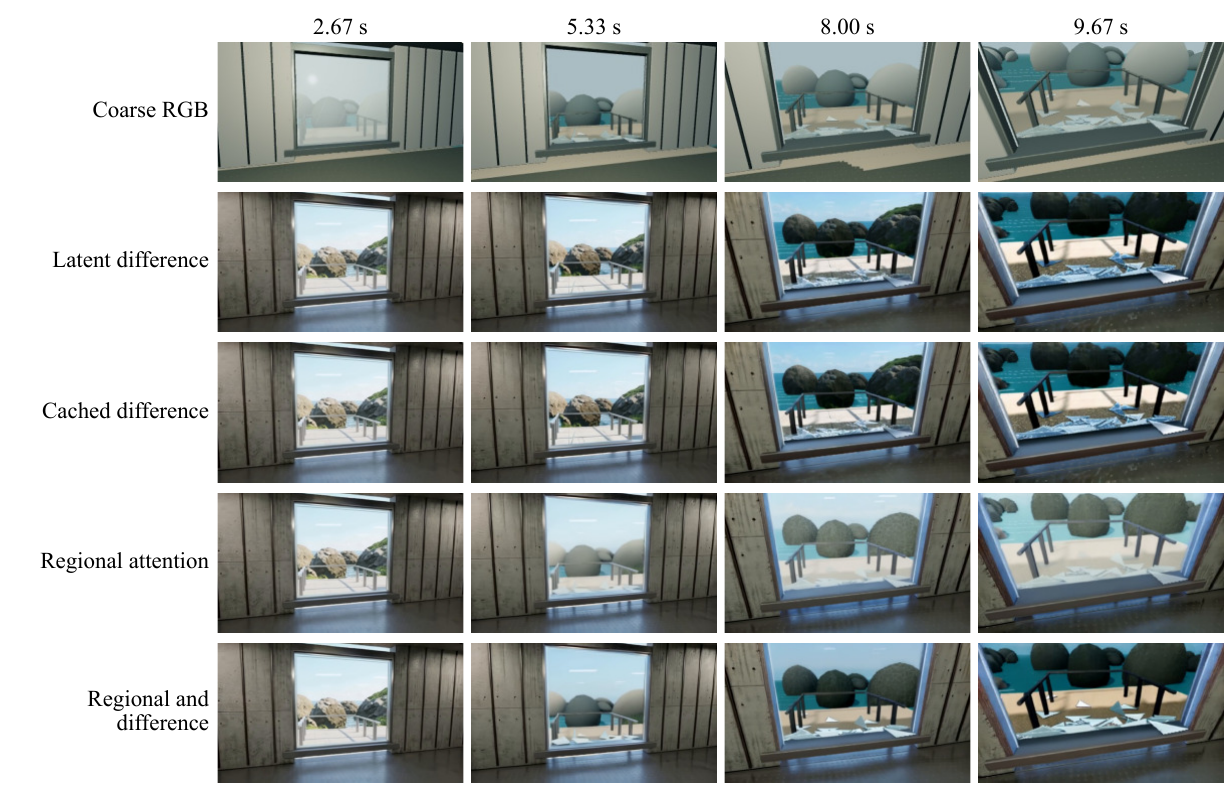}
\caption{Live reference weighting in the coastal observation room.
At 5.33 seconds the regional difference already shows separated debris.
The full-frame difference maintains rock and deck detail through the view.
The first row shows the matching simulator observations.}
\label{fig:reference98pane}
\end{figure*}

\begin{figure*}[!tp]\centering
\includegraphics[width=\textwidth]{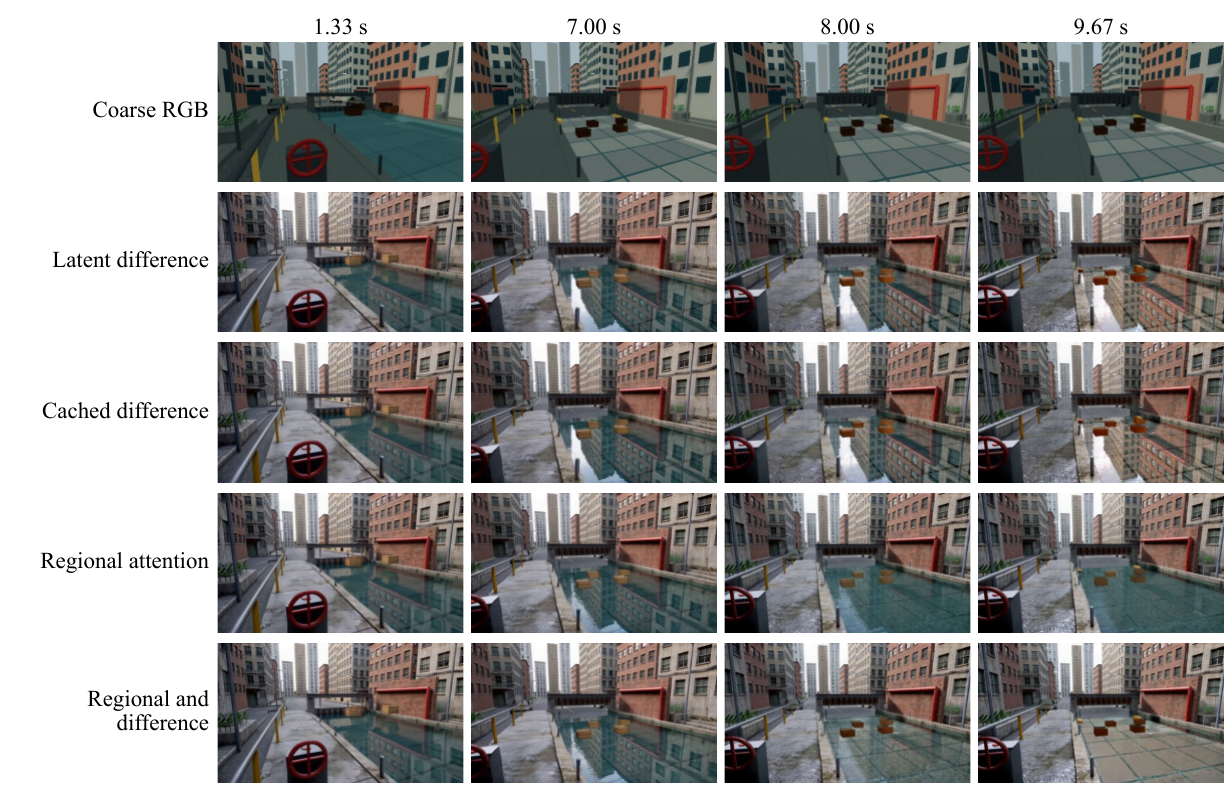}
\caption{Live reference weighting in the drainage courtyard. At 8 seconds
the regional difference still shows reflections over the emerging paving.
By 9.67 seconds it depicts coarse exposed tiles with duplicated crates.
All rows show matched times from one seed.}
\label{fig:reference98drain}
\end{figure*}

Adding regional weighting to the cached difference exposes fracture 48 and 56 video frames earlier. The median from command receipt to presentation of the first sustained, visually verified sample falls from 9.83 to 7.07 s. The four regional-difference clips visibly inherit coarse proxy appearance. In the two drainage runs, floor exposure is still ambiguous at frame 192. Paving is exposed later, accompanied by coarse tiles and duplicated crates. Attention alone retains one of the two fractured states and leaves both basins visibly flooded. Figure~\ref{fig:reference98pane} and Figure~\ref{fig:reference98drain} show the corresponding appearance changes.

\section{Timing of signed guide updates}
\label{sec:residual99}
The preceding results relate visible state changes to the placement of
reference attention. Here we vary when the signed guide difference is
injected. The global reference copy counts remain $(4,4,1)$. For a block $k$, let
$\delta_k=z_k^{\mathrm{act}}-z_k^{\mathrm{idle}}$ denote the encoded
difference and $m_k$ the same feathered region used above. Immediately
before velocity prediction at denoising step $i\in\{1,2,3\}$, we apply
\begin{equation}
\widetilde{x}_{k,i}=x_{k,i}+\gamma a_i m_k\odot\delta_k,\qquad
\gamma=1-\sigma_3=0.578125 ,
\end{equation}
where $x_{k,i}$ is the current noisy latent, $\sigma_3$ is the noise level
at the third step, and $a_i$ is the multiplier for step $i$. The sum of
the multipliers matches across $(0,0,1)$, $(0.25,0.25,0.50)$ and
$(0.50,0.50,0)$. The doubled profile uses $(0.50,0.50,1)$. All
variants use the same number of network calls. The nominal sum controls
the update magnitude before its interaction with the nonlinear denoiser.

We compare 16 fresh executions over two seeds and command times in each
of the two live environments. All 233 factual and idle images, camera
poses and recorded states match within each four-way comparison.
Each group uses the same two H800s. Review, rendering and latency
criteria follow Sec.~\ref{sec:reference98}.

\paragraph{Matched nominal strength.}

Moving the signed update from the final step to the first two changes the command-to-visible delay from 10.90 to 6.41 s in the first fracture trial and from 9.99 to 10.26 s in the second. The first case retains exterior texture and gains repeated dark debris near the sill. Early injection exposes one basin by frame 176. The left walkway loses surface detail. The other basin retains reflections across all four settings.

\paragraph{Strength and timing.}

Doubling the distributed update yields the same three late state passes as the early schedule. It adds extreme contrast to both fracture clips and one flooded scene. Warm browser medians are 16.15--16.68 FPS. These observations come from four matched source runs, with a single masked author review.

\begin{figure*}[!tp]\centering
\begin{minipage}{\textwidth}
\centering\small
\begin{tabular}{lccccc}\toprule
Update steps & Fracture $\uparrow$ & Drainage $\uparrow$ & Coarse $\downarrow$ & Fracture delay (s) $\downarrow$ & Browser FPS $\uparrow$\\\midrule
Final step & 2 of 2 & \underline{0 of 2} & 1 of 4 & 10.44 & 16.43\\
All three steps & 2 of 2 & \underline{0 of 2} & 1 of 4 & 10.37 & \underline{16.52}\\
First two steps & 2 of 2 & \textbf{1 of 2} & 1 of 4 & \textbf{8.34} & \textbf{16.68}\\
All steps, double & 2 of 2 & \textbf{1 of 2} & 1 of 4 & \underline{8.57} & 16.15\\
\bottomrule\end{tabular}
\captionof{table}{Signed-update placement with identical reference weights, model and guides. Delay takes the median of the two fracture trials. FPS takes the median of the four warm browser observations. Coarse appearance is scored separately from the persistent consequence.}
\label{tab:residual99}

\end{minipage}\par\medskip
\includegraphics[width=\textwidth]{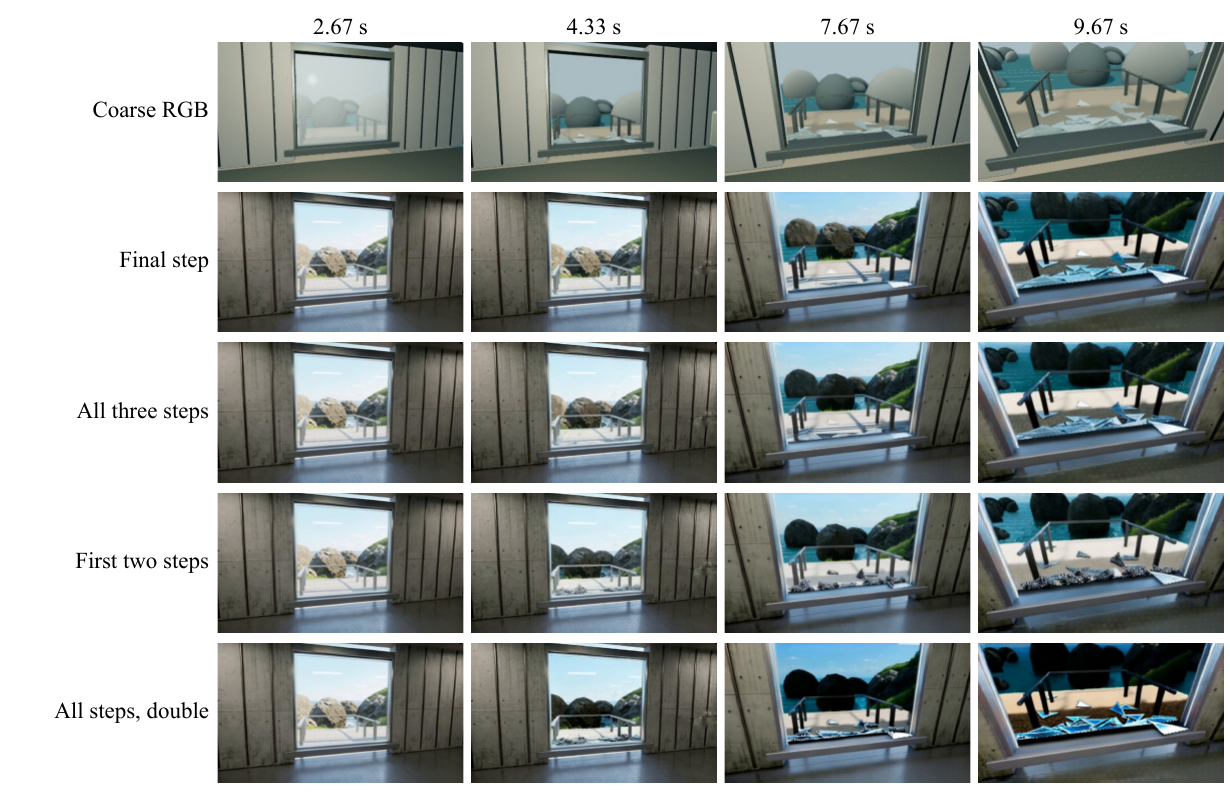}
\caption{Signed guide timing at the coastal observation room. At 4.33
seconds the early update leaves visible debris. The matched final-step
setting reaches the qualified state later. Rock detail remains visible
in the early update and repeated dark debris appears on the sill.}
\label{fig:residual99pane}
\end{figure*}

\begin{figure*}[!tp]\centering
\includegraphics[width=\textwidth]{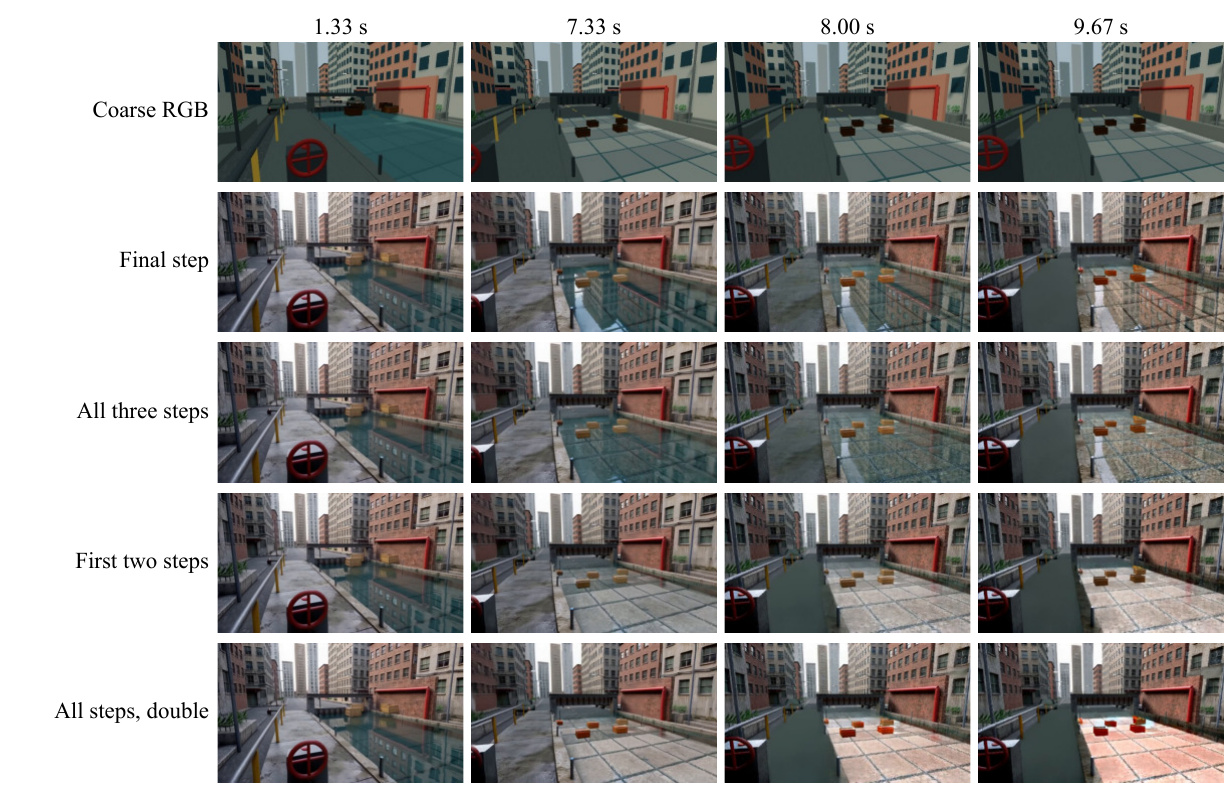}
\caption{Signed guide timing for the drainage trial with a visible floor.
The early update reveals the pavers and loses texture on the static
walkway. The final-step update leaves a coherent reflective surface.
The other command and seed group retains water in all conditions.}
\label{fig:residual99drain}
\end{figure*}

\section{Visible object surfaces and manipulation outcomes}
\label{sec:manipulation-guides}
\paragraph{Matched manipulation episodes.}
We evaluate all eight verified-first-frame PROWBench episodes with push or
carry--place events. Both models use the released mixed, white and colored
bounding-box guides. The anchor, text, camera, seed and H800 match across
the six calls in each case. Outputs contain 121 frames at 24 FPS and $960\times544$.

\paragraph{Surface and endpoint checks.}
We report the released ISR and its selected terminal release or placement
decision. A separate Qwen3.6-27B prompt uses the anchor, full frames and
projected target crops to check for recognizable physical surfaces in both
late samples. Carts and chairs can retain natural openings. Joint passes
require affirmative terminal and surface decisions.

\paragraph{Localized guide change.}
The second experiment replays the released frame log, camera and GLB.
The control uses the replay's mixed style. The treatment replaces the
manipulated entity's adapter with its recorded mesh parts and materials
under the same lights. The other entities retain their mixed adapters.
Both passes share time, crop and encoder. Every draw checks camera matrices,
world transforms and the source record. Raw changes extend at most
4.4 pixels beyond the projected target box.

\begin{table}[!htbp]\centering\small
\setlength{\tabcolsep}{4pt}\begin{tabular}{lrrrr}\toprule
Guide & ISR (\%) $\uparrow$ & End $\uparrow$ & Surface $\uparrow$ & Joint $\uparrow$\\\midrule
\multicolumn{5}{l}{\emph{CSVR}}\\
Mixed & \underline{41.67} & \underline{3} & \underline{6} & \underline{2} \\
White & \underline{41.67} & \underline{3} & \textbf{8} & \textbf{3} \\
Colored OBB & \textbf{45.83} & \textbf{4} & \underline{6} & \underline{2} \\
\midrule
\multicolumn{5}{l}{\emph{EdenLive}}\\
Mixed & \underline{37.50} & \underline{3} & \underline{6} & \textbf{3} \\
White & \textbf{45.83} & \underline{3} & \textbf{7} & \textbf{3} \\
Colored OBB & \underline{37.50} & \textbf{4} & 4 & \underline{2} \\
\bottomrule
\end{tabular}
\caption{Released representations on the same eight episodes. End counts terminal release or placement. Surface counts recognizable physical surfaces at both late samples. Joint requires End and Surface. Ranks are within each renderer.}
\label{tab:manipulation101}
\end{table}

\begin{table}[!htbp]\centering\small
\setlength{\tabcolsep}{4pt}\begin{tabular}{lrrrr}\toprule
Guide & ISR (\%) $\uparrow$ & End $\uparrow$ & Surface $\uparrow$ & Joint $\uparrow$\\\midrule
\multicolumn{5}{l}{\emph{CSVR}}\\
Mixed replay & \underline{33.33} & \textbf{4} & \underline{6} & \underline{2} \\
Object surface & \textbf{37.50} & \textbf{4} & \textbf{8} & \textbf{4} \\
\midrule
\multicolumn{5}{l}{\emph{EdenLive}}\\
Mixed replay & \underline{37.50} & \underline{3} & \textbf{6} & \underline{1} \\
Object surface & \textbf{45.83} & \textbf{6} & \underline{5} & \textbf{3} \\
\bottomrule
\end{tabular}
\caption{Matched replay of the eight episodes with a single manipulated entity changed. Metric definitions follow Table~\ref{tab:manipulation101}.}
\label{tab:manipulation101-replay}
\end{table}

\paragraph{Released guide results.} CSVR retains surfaces in 6 mixed and
8 white outputs. Each guide passes the endpoint in 3 cases.
The joint count goes from 2 with the mixed guide to 3 with the white guide.
The paired white-minus-mixed joint difference has a 95\% interval
$[-25.0,+50.0]$ percentage points. EdenLive passes 3
joint checks with white and 3 with mixed.
The white guide also alters geometry elsewhere in the scene.

\paragraph{Localized replay results.} With the mixed replay and object surface guides,
CSVR passes 6 and 8 surface checks, and
2 and 4 joint checks. The paired joint difference has
a 95\% interval of $[+0.0,+62.5]$ percentage points.
EdenLive passes 1 and 3 joint checks.
Intervals resample the eight paired episodes 10,000 times. The results
describe these episodes and the fixed generation seed.

\paragraph{Inspection of late frames.} A review of the 16 CSVR replay strips
with condition labels hidden finds recognizable physical surfaces in 4 mixed and
6 surfaced clips. It leaves 2 clips unresolved
in each condition. The inspection is AI-assisted, and the first-person crate
example had already been viewed with labels.

\paragraph{Replay and output repeatability.} Relative to the released mixed guides,
the mixed replay has median per-clip RGB mean absolute difference
1.18 intensity levels. We use its paired render for the localized comparison.
All eight regenerated mixed EdenLive clips are byte-identical to their earlier
outputs. The CSVR repeats have median RGB difference 0.71
levels. The metrics use the 8-bit range.

\begin{figure*}[!tp]\centering
\includegraphics[width=\textwidth,height=.87\textheight,keepaspectratio]{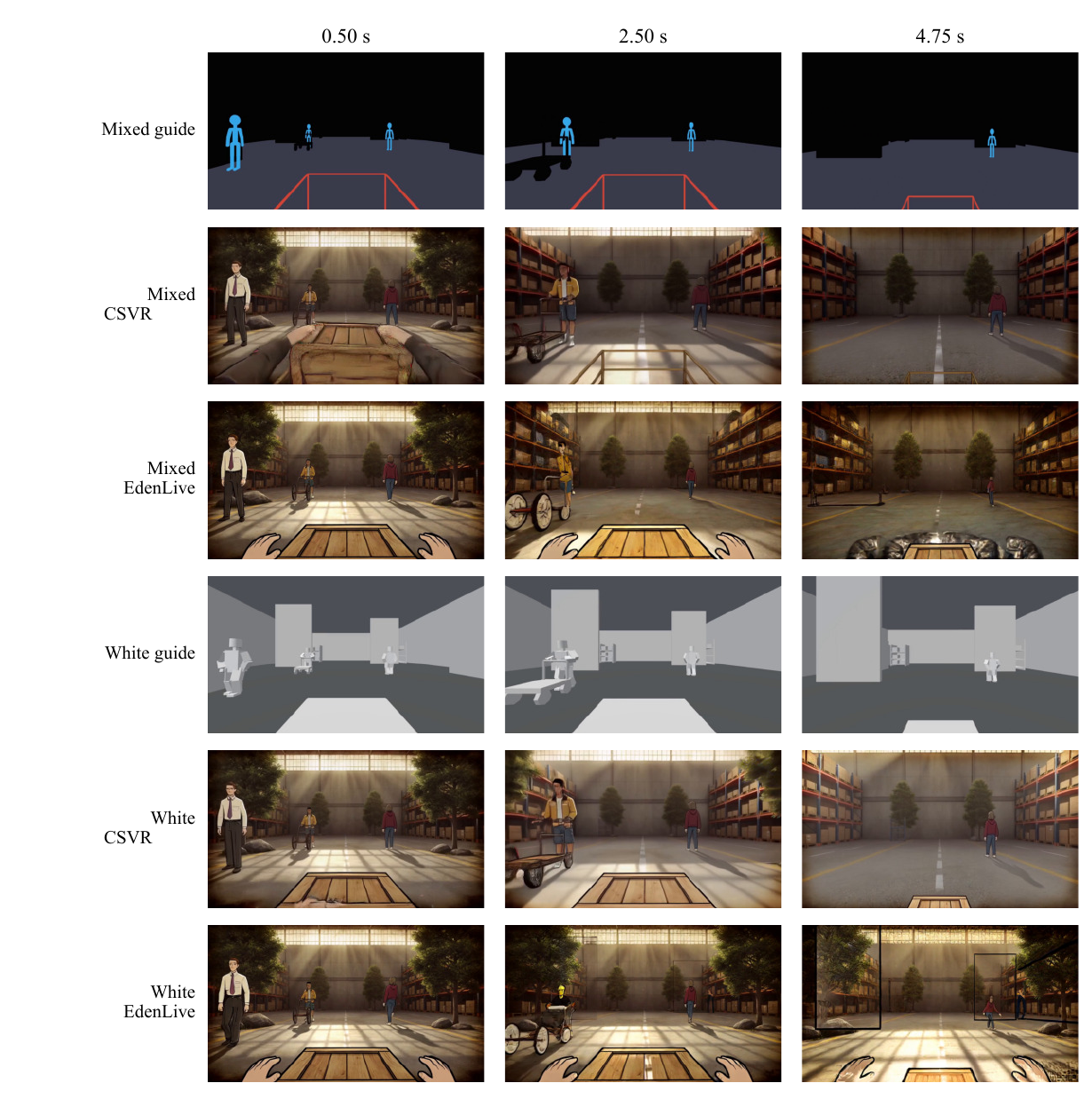}
\caption{First-person crate push with the released mixed and white guides.
Both video renderers receive the same original first frame and text.
The guide and generated panels are complete video frames at matched times.}
\label{fig:manipulation101-crate}\end{figure*}

\begin{figure*}[!tp]\centering
\includegraphics[width=\textwidth,height=.87\textheight,keepaspectratio]{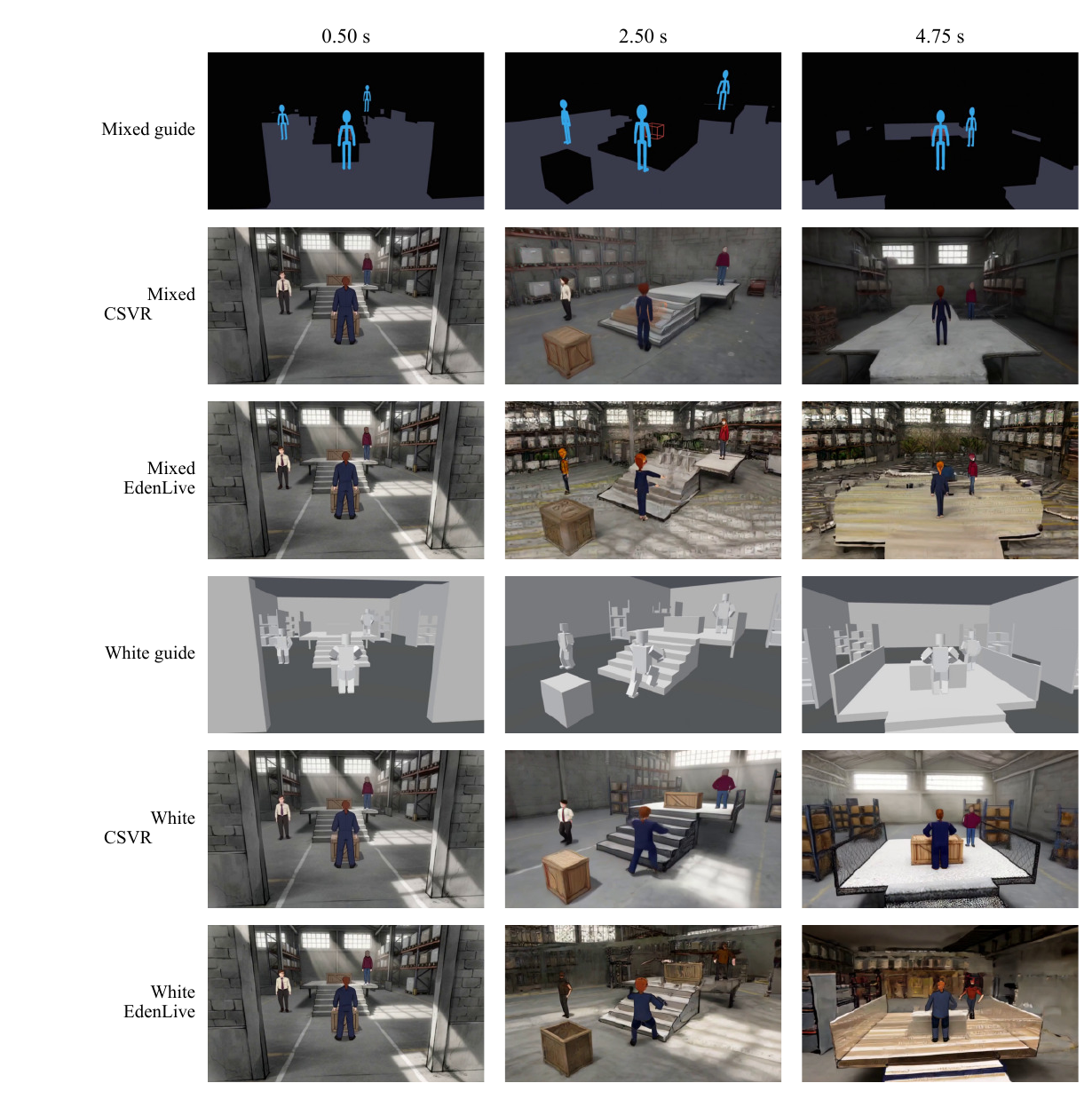}
\caption{Carrying a parcel up stairs and placing it on a table.
The comparison uses both released guides and both renderers at the same
source times in episode 033.}
\label{fig:manipulation101-parcel}\end{figure*}

\begin{figure*}[!tp]\centering
\includegraphics[width=\textwidth,height=.87\textheight,keepaspectratio]{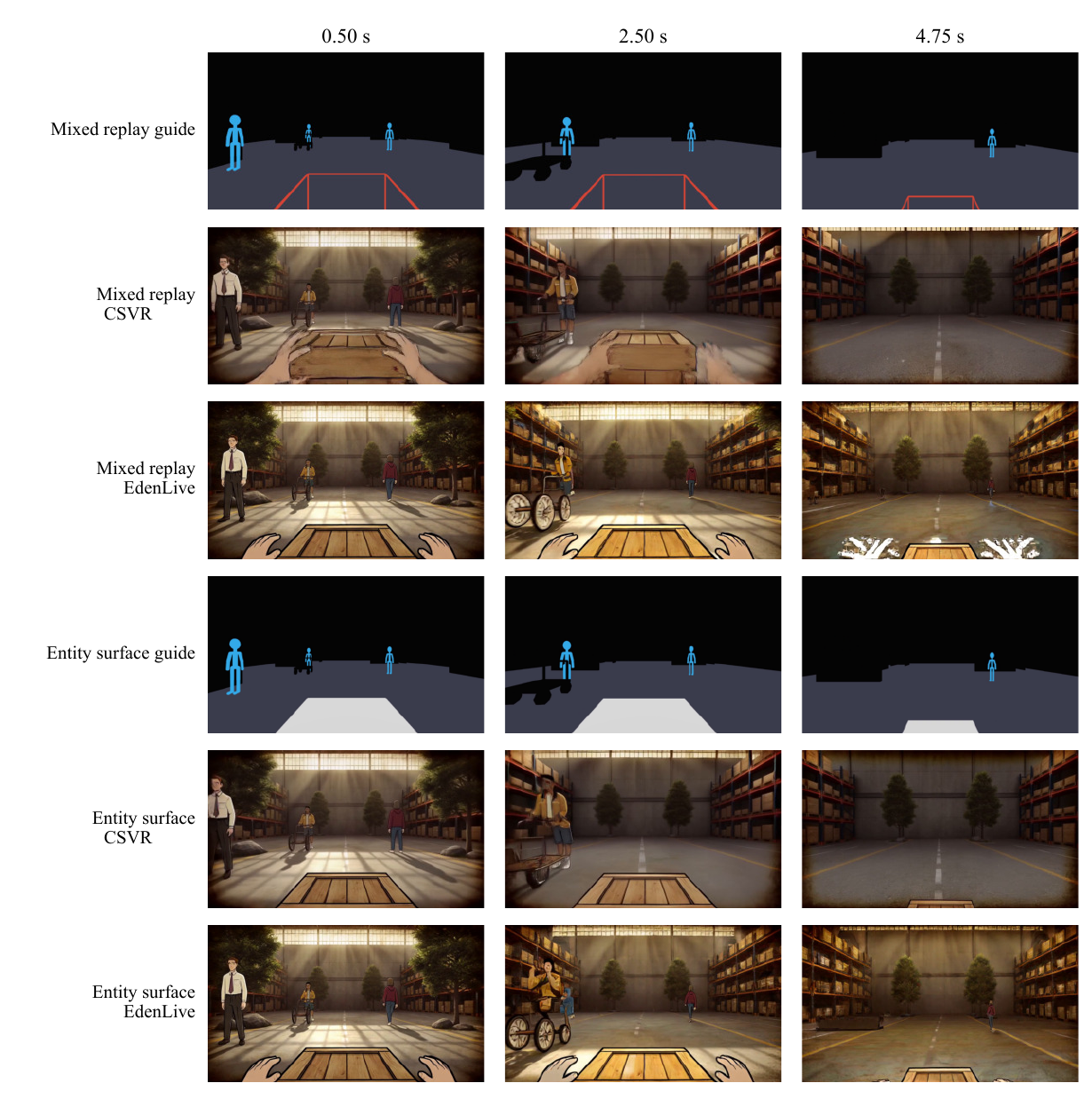}
\caption{Entity-local changes in the first-person crate replay.
The replay and treatment retain the same camera and native motion.
The treatment replays the crate with its mesh and material.
Both image generators receive the same unchanged appearance anchor.}
\label{fig:manipulation101-surface}\end{figure*}

\paragraph{Qualitative observations.}
In Figure~\ref{fig:manipulation101-crate}, a wire-like outline replaces the
planked crate in the middle and late mixed-guide CSVR frames. The
white-guide frames retain the wooden surface. In the stair case
(Fig.~\ref{fig:manipulation101-parcel}), the white-guide result shows a
parcel on the elevated table in the last frame. The two examples illustrate
the terminal condition and surface checks. In the localized experiment
(Fig.~\ref{fig:manipulation101-surface}), the mixed replay CSVR result
loses the crate at 4.75 seconds. The surfaced guide preserves the visible
wooden top along the bottom of the frame.

\section{Object surfaces in live interaction}
\label{sec:live-object-surfaces}
\paragraph{Paired scene execution.}
We test two MuJoCo scenes with two seed and command schedules each.
A crane releases a pendulum into a masonry stack. A standing camera
observes two player inputs opening a freight gate and releasing three crates.
Each group runs the command and its idle control with solid and wire guides.
Only the moving masonry or freight geometry changes representation.
Anchors, text, camera, solver, generation seed and H800 pair are fixed.
Both freight trials include the first player's arming command.

\paragraph{Frame and clock verification.}
Each stream has 233 frames at $960\times544$. The source draws at
$360\times204$ and upsamples before ingress. Frames after the initial
nine enter the model after readiness. Each physics frame advances
twenty solver steps. We check camera and solver state across guide pairs.
The masonry event requires at least three bricks displaced by more than
0.22 m. Freight passage requires a crate center past the gate and a gate
height above 1.2 m. The native event marks the earliest eligible time
for a generated observation to count as a causal response.

\begin{table}[!htbp]\centering\small
\setlength{\tabcolsep}{3pt}\begin{tabular}{lrrrrr}\toprule
Guide & Act $\uparrow$ & Idle $\uparrow$ & Pair $\uparrow$ & File FPS $\uparrow$ & View FPS $\uparrow$\\\midrule
Solid & \textbf{4} & \textbf{4} & \textbf{4} & \textbf{21.82} & \textbf{17.97} \\
Wire & \underline{2} & \textbf{4} & \underline{2} & \underline{21.42} & \underline{17.70} \\
\bottomrule\end{tabular}
\caption{Four live scene and seed groups. Counts are out of four. File and View FPS are warm medians over eight runs per guide. View uses browser presentation receipts.}
\label{tab:live-surface102}\end{table}

\paragraph{Visible outcome review.}
The browser display stream is reconstructed by packet-only concatenation
and checked against the pixels decoded from the delivered fragments.
The AI-assisted inspection uses hidden condition labels and checks three
late frames for the expected state and visible material. A scene passes
the paired review when both action and idle qualify. Latency is the time
from native command receipt to the host receipt of the first qualifying
browser presentation in two inspected samples eight frames apart.
This reports the first reviewed observation at the specified sampling interval.

\paragraph{Observed state and appearance.}
Both guides realize the shipyard consequence in both seeds. In the
interlock scene, both wire-guide videos show the gate rising. Orange
outlines and red stop blocks occupy the far loading area in their late
frames. With solid guides, three timber crates remain visible on the
far side in both trials. All idle clips retain the initial state.
The simulator displaces eight bricks in each release and moves three
crates beyond the gate in each opening.

\paragraph{Response timing.}
First qualified browser observations occur 3.55--4.02 s
after the command across the four shipyard releases, including both
guide styles. In the two qualifying solid-guide freight runs, responses
take 6.73--6.78 s. Native-event capture occurs
2.95--3.31 s after the freight command.
The table reports warm cadence over both action and idle streams.
Timing includes physical evolution, encoding, sampling and delivery.

\begin{figure*}[!tp]\centering
\includegraphics[width=\textwidth,height=.87\textheight,keepaspectratio]{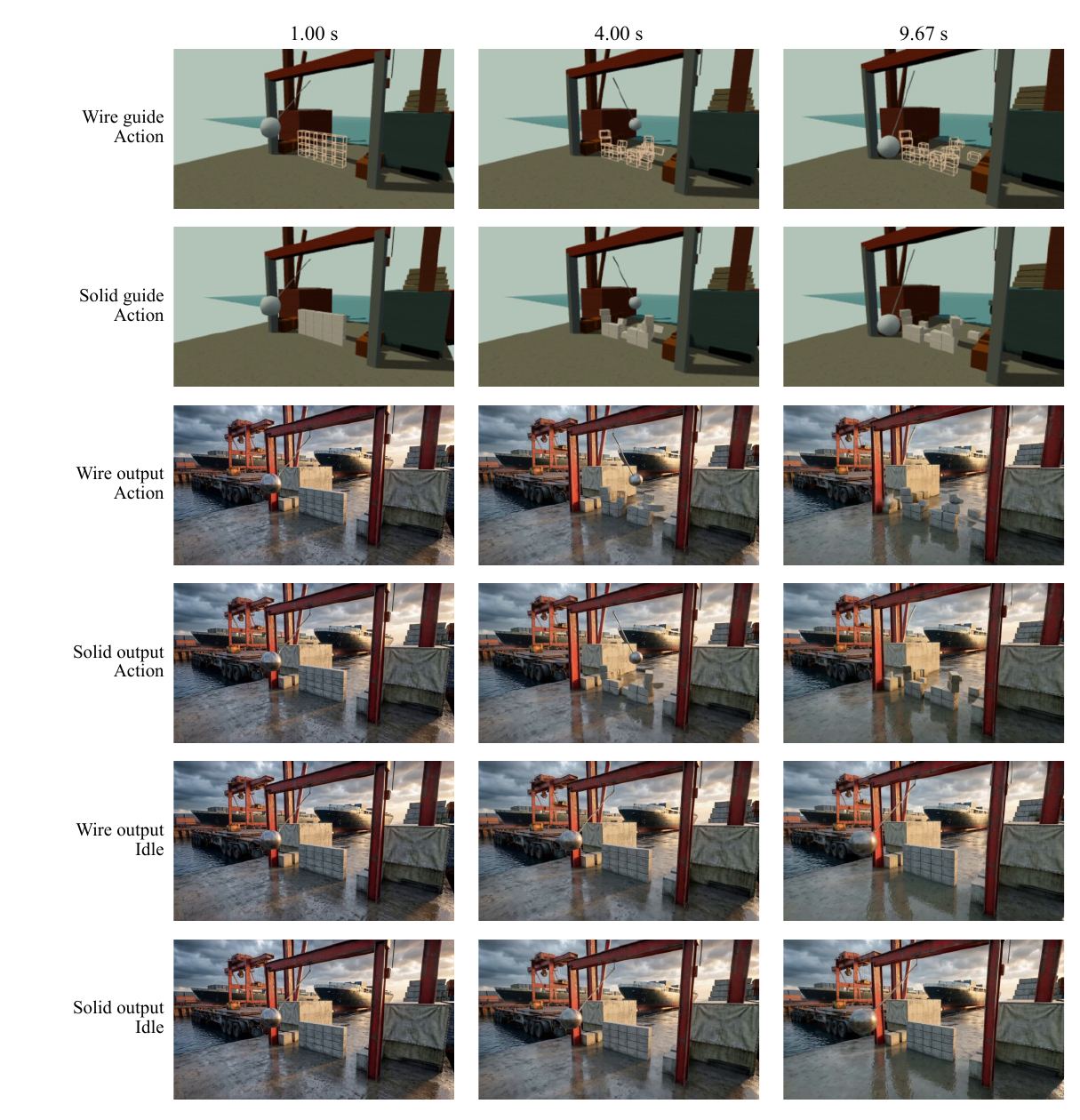}
\caption{Arriving guides and delivered frames from the first shipyard pair.
The camera and native inputs are the same within each matched branch.
The action releases the pendulum, which displaces bricks.
The bottom two rows show the generated idle responses at the same times.}
\label{fig:live-surface102-harbor}
\end{figure*}

\begin{figure*}[!tp]\centering
\includegraphics[width=\textwidth,height=.87\textheight,keepaspectratio]{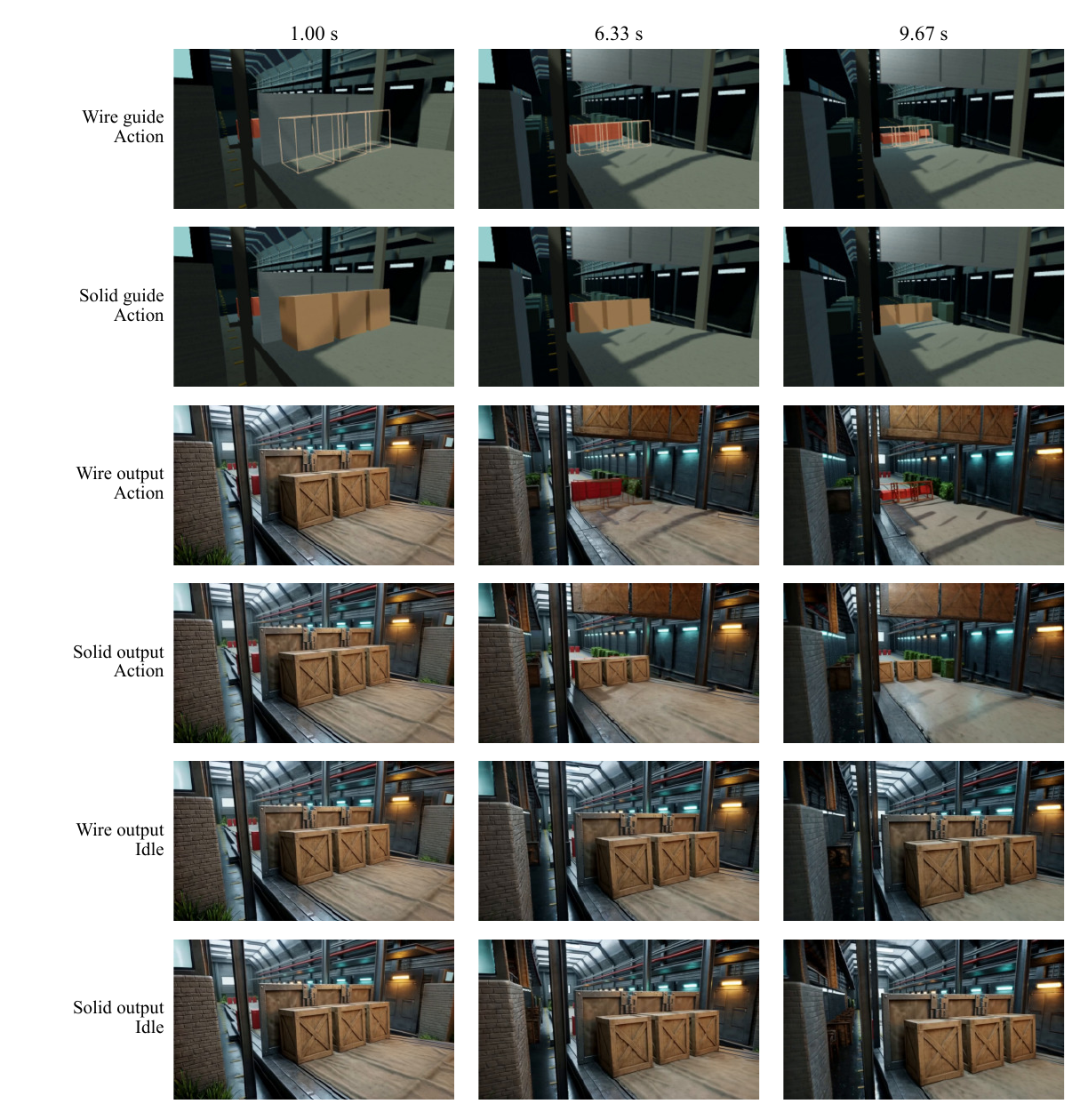}
\caption{Arriving guides and delivered observations for the first interlock pair.
Both branches arm one console. The action branch receives the second
console signal, raising the gate and releasing the crates.
Time labels follow source frames.}
\label{fig:live-surface102-interlock}
\end{figure*}

\section{Checkpoint and reference weighting at equal sampler budget}
\label{sec:factor-evidence138}
\paragraph{Design.}
We cross the causal-adapted checkpoint and the deployed continuation
with constant $(3,3,3)$ and scheduled $(4,4,1)$ reference weights.
Both schedules have three denoising steps and nine cumulative copies.
Three seeds cross three mechanisms, with each action and idle clip
sharing an anchor, prompt and source timebase. These 72 supplied-guide
calls use two H800s. They test rendered consequences and file publication
throughput. The live controller experiments separately measure presentation.

\paragraph{Judgment and outcome.}
Masked model-assisted readers agree on 288 of
288 state samples. A pair passes when both readers
identify the initial, changed and late states in the action clip,
and the unchanged state in every idle sample. We score surface stability
separately. For the deployed checkpoint, the scheduled prior recovers
one cloth pair, with the other mechanisms unchanged. No tested cell
preserves a drained basin. The readers identify stable late surfaces
in 15 deployed scheduled clips and 9 causal scheduled clips. Both
reader scores must support stability for a clip to count.

\section{Reappearance under varied guide detail}
\label{sec:rendered-return138}
Four 489-frame outputs use the same forest trajectory and appearance
anchor. The camera excludes all manipulated objects for 81 source frames.
Both method-masked AI readers see the open gate after the return in all four
videos. They cannot establish the identity and placement of both crates.
The deer remains recognizable in the two coarse-actor outputs under
this view and seed. The guide-detail factor thus produces effects that
depend on the visible object and the state being assessed.

\begin{figure*}[!tp]
\centering
\includegraphics[width=\linewidth]{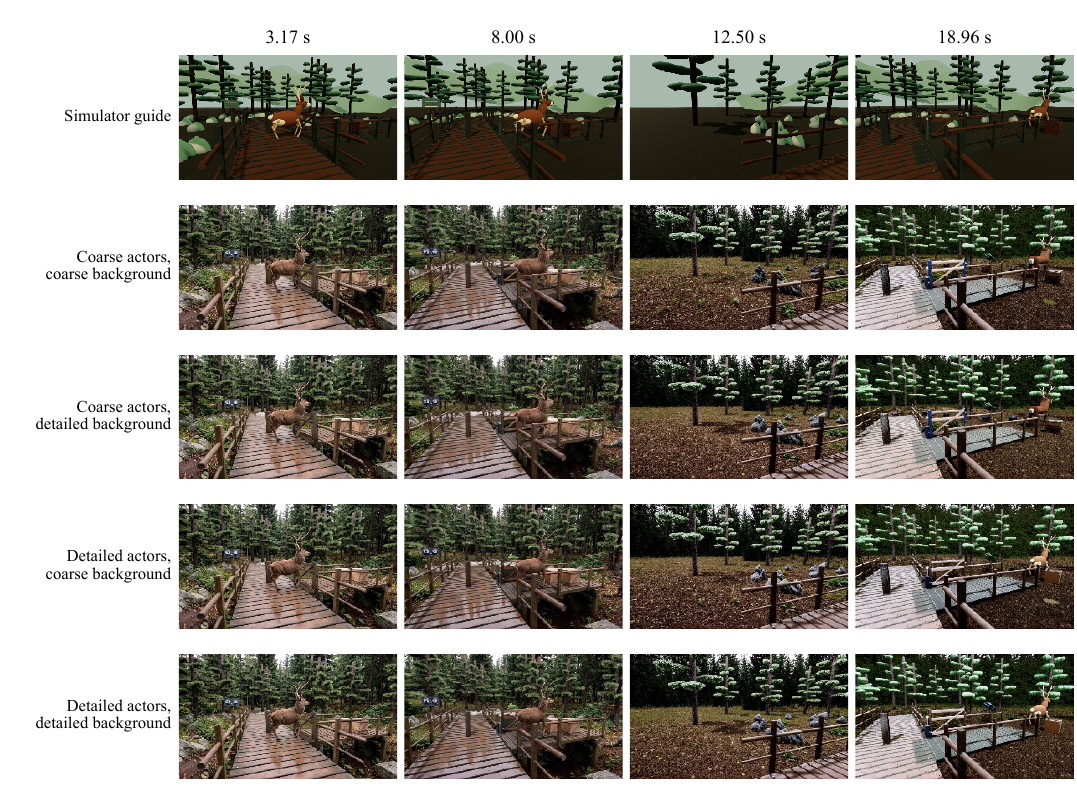}\par

\caption{Native reference and four actual renderings at aligned source
times. The camera turns away and then returns to the side gate. Variant
labels describe detail in the guide.}
\label{fig:rendered-return138}
\end{figure*}

\section{Capillary wetting under reordered occlusion}
Two held-out sandstone layouts reverse the depth order of two coupons.
Water enters the upper boundary of a $12\times5$ grid on the left
coupon when the inlet opens. Neighbor fluxes conserve water. The measured
water content equals cumulative input. Saturation reduces local albedo
and roughness. The controller continues on wetting and retries on a dry
observation. A timer starts the 1.13\,m camera movement at source frame
276 in every trial. Near-side occlusion before the move switches to the
far side at inspection. MiniMax H3 supplies a dry, aligned first image
for each layout. Each method receives the same 24 FPS arriving guide up
to the earliest follow-up within a case. The reader uses six presented frames.

\begin{figure*}[!tp]
\centering\includegraphics[width=.94\linewidth]{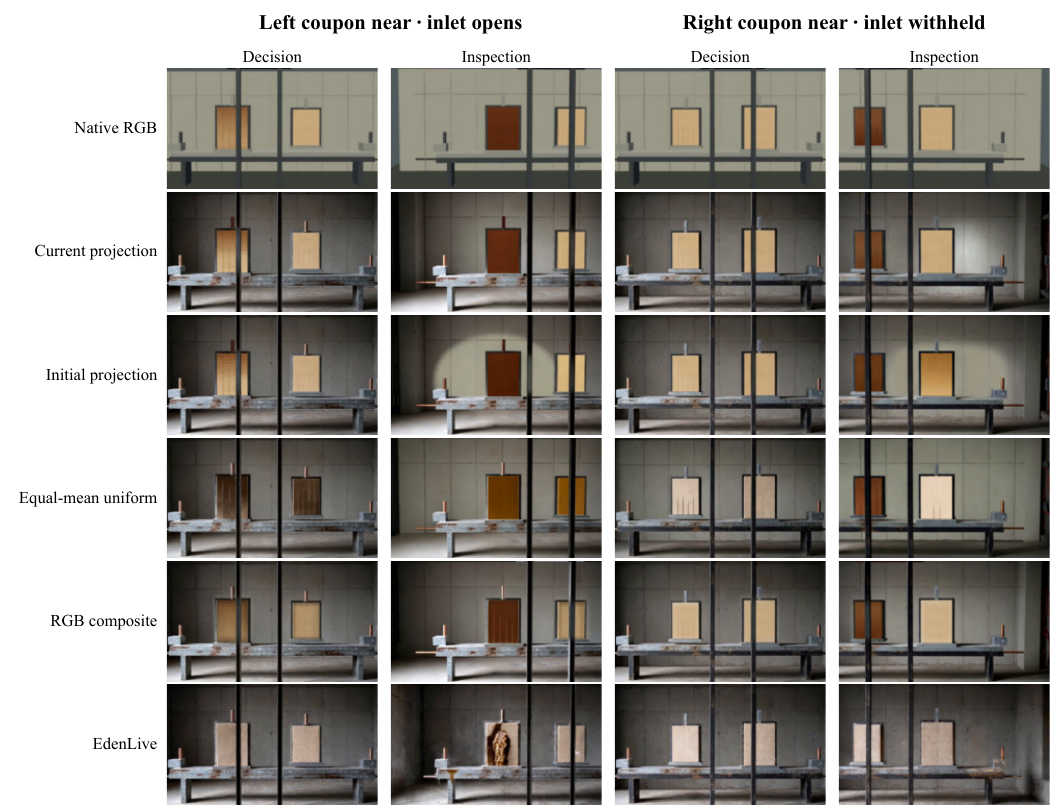}

\caption{Matched live wetting trials. The left layout admits water on the
first command. In the right layout the controller receives a dry observation
and can retry. The fixed-time inspection switches the occluded surface.}
\label{fig:wetting140}
\end{figure*}

\begin{table*}[!tp]
\centering\small
\begin{tabular}{lrrrrrr}\toprule
Method & Task $\uparrow$ & State $\uparrow$ & Scene $\uparrow$ & Surface $\uparrow$ & FPS $\uparrow$ & Age (s) $\downarrow$\\\midrule
Native RGB & 4 & 4 & 4 & 0 & 23.94 & 0.88 \\
\midrule
Current projection & \textbf{4} & \textbf{4} & \textbf{4} & \underline{2} & \textbf{24.02} & \underline{1.52} \\
Initial projection & \textbf{4} & \textbf{4} & \textbf{4} & 0 & \underline{24.01} & 1.55 \\
Equal-mean uniform & \underline{3} & 1 & \underline{1} & \textbf{3} & 23.99 & 1.66 \\
RGB composite & \textbf{4} & \textbf{4} & \textbf{4} & 1 & \underline{24.01} & 1.60 \\
EdenLive & \underline{3} & \underline{2} & 0 & \underline{2} & 23.99 & \textbf{1.29} \\
\bottomrule\end{tabular}

\caption{Four matched trials per row. State requires a correct task and
at least 16 of 18 late wet or dry judgments from pose-aligned images. Scene
also requires structural continuity. Surface denotes photographic surface
continuity according to both masked AI readers. Age is publication to display.}
\label{tab:wetting140}
\end{table*}

The two AI readers agree on
23 of 24 scene ratings and
15 of 24 surface ratings.

\section{Where does the guide need detail?}
\label{sec:selective-detail123}
We evaluate all four guide representations across eight manipulation episodes. Table~\ref{tab:guide-factorial138} reports the surface, endpoint and joint outcomes. A joint pass requires the manipulated object to retain its surface in the two late samples and reach the correct terminal state.

\paragraph{Separating the target from its surroundings.}
For episode $i$, let $g_i^{ab}(t)$ denote the guide at source frame $t$.
The target factor $a\in\{0,1\}$ selects the mixed adapter or the target's
native mesh parts and materials. The background factor $b\in\{0,1\}$ selects
flat shading or native materials on the same static, opaque building meshes
outside the interaction set. Thus $a$ changes both geometry and materials
where the mixed target was a box, while $b$ changes appearance with background
geometry held fixed. The renderer receives $g_i^{ab}$ with the original
anchor, prompt, seed and settings. Lighting, camera matrices, timing, object
transforms and contact trajectories match across the four replays.

\begin{figure*}[!tp]\centering
\includegraphics[width=\textwidth]{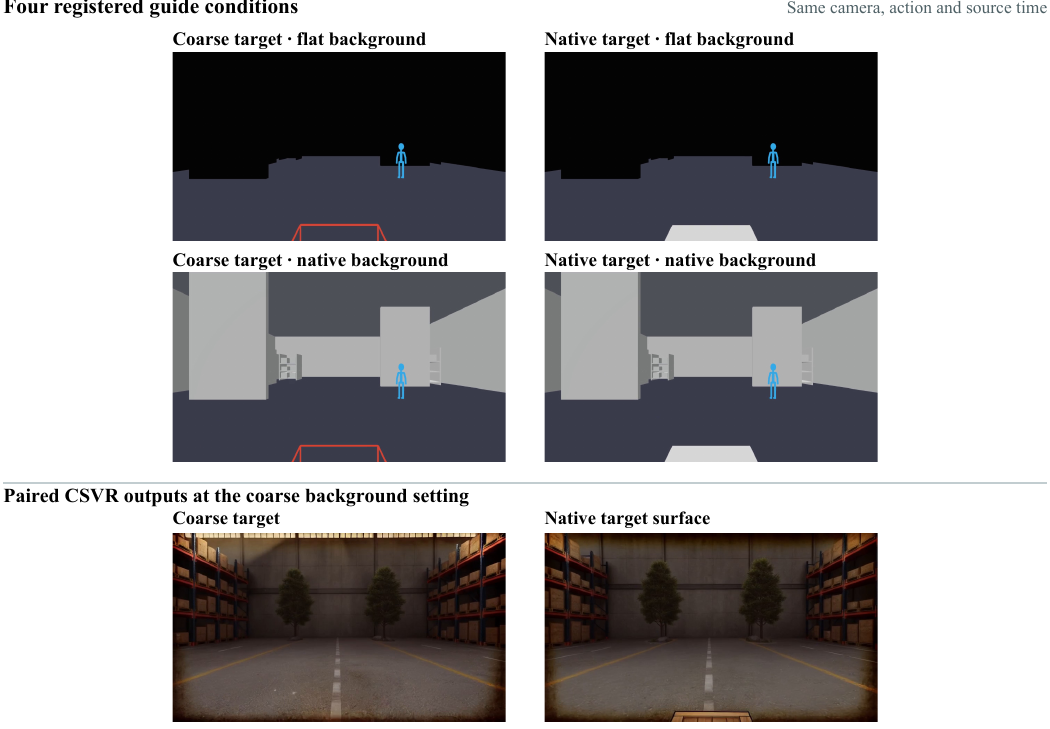}
\caption{Guide construction and existing paired outputs for a crate push.
The top four panels show source guides at 4.75 s. The bottom two are actual
CSVR frames at the same index, with the background setting held fixed.
All panels show the decoded frame in its original aspect ratio.}
\label{fig:detail123}\end{figure*}

All 32 guide clips decode to 121 frames at $960\times544$ and 24 FPS.
The four conditions in Fig.~\ref{fig:detail123} illustrate the actual
input differences. Pixel equality at every decoded frame connects 14 of
the 16 flat-background inputs to existing outputs. The remaining two
flat-background inputs and the 16 native-background inputs were generated with the frozen renderer. We decode all 32 outputs, totaling 3,872 frames.

\paragraph{Paired contrasts.}
Let $Y_i^{ab}$ be a generated-video outcome, such as the joint pass, for
$g_i^{ab}$. The target effect at fixed background $b$ is
$\Delta_A(b)=\frac{1}{n}\sum_i(Y_i^{1b}-Y_i^{0b})$ and the background effect
at fixed target $a$ is $\Delta_B(a)=\frac{1}{n}\sum_i(Y_i^{a1}-Y_i^{a0})$,
where $n$ counts matched episodes. The contrast $\Delta_A(1)-\Delta_A(0)$
tests whether background detail changes the benefit of target detail.
Intervals resample whole episodes so that the four conditions remain paired.
With simplified backgrounds, omitting one episode at a time gives a joint-pass gain from 14.3 to 28.6 percentage points. With detailed backgrounds, the same check spans 0.0 to 14.3 percentage points. Appearance and endpoint scores remain separate.

\paragraph{Long-range consistency and interaction roles.}
For an outdoor extension, the program can assign detail by role. A passive
grass patch may vary individual blades while preserving ground coverage.
A path landmark needs a stable silhouette where it guides navigation.
Water participating in a collision carries the simulated surface and its
motion. For each actor, prop or vehicle, the long-range test samples before
contact, while occluded and after reappearance. It checks object recovery,
pose and persistent effects against the simulator, alongside appearance on
passive regions. That protocol distinguishes background variation from a
change to an object or material that determines the next action.

\begin{figure*}[!tp]\centering
\includegraphics[width=\textwidth]{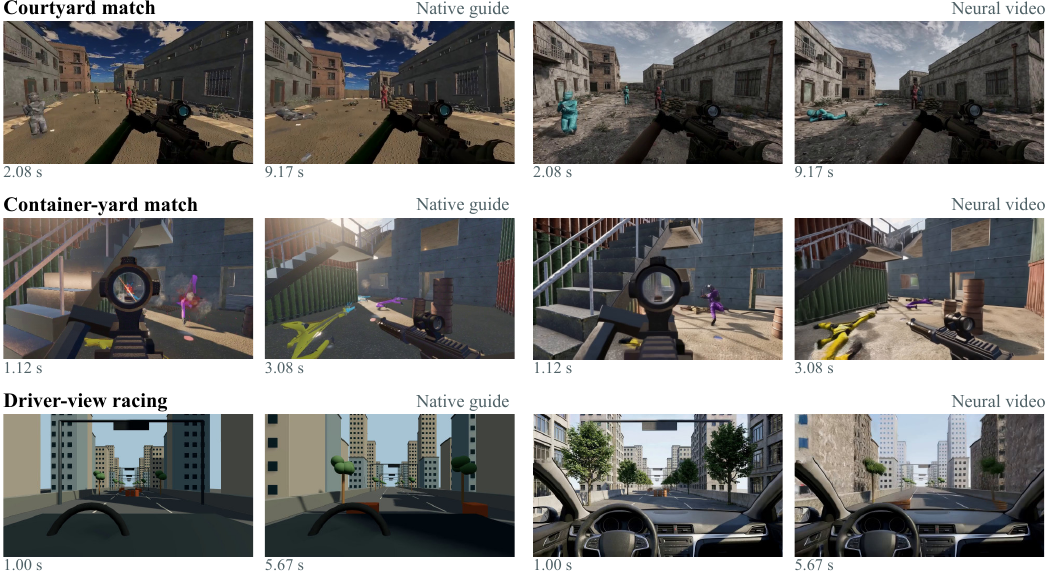}
\caption{Registered first-person replay guides and generated videos. The two
FPS examples use scripted player trajectories and simulated opponents. The
race uses a supplied guide. The two times per case index the simulator replay.
Full native frames retain the source field of view.}
\label{fig:matches123}\end{figure*}

\paragraph{Source encoding cost.}
At native target detail, the eight flat-background guides occupy
3.66 MB in total versus 4.55 MB for the native-background guides. At the
same encoding settings this is a 19.5\% reduction in guide payload.
Two episodes have larger flat-background files. This comparison measures
guide bytes at fixed raster dimensions.

\begin{figure*}[!tp]\centering
\includegraphics[width=\textwidth]{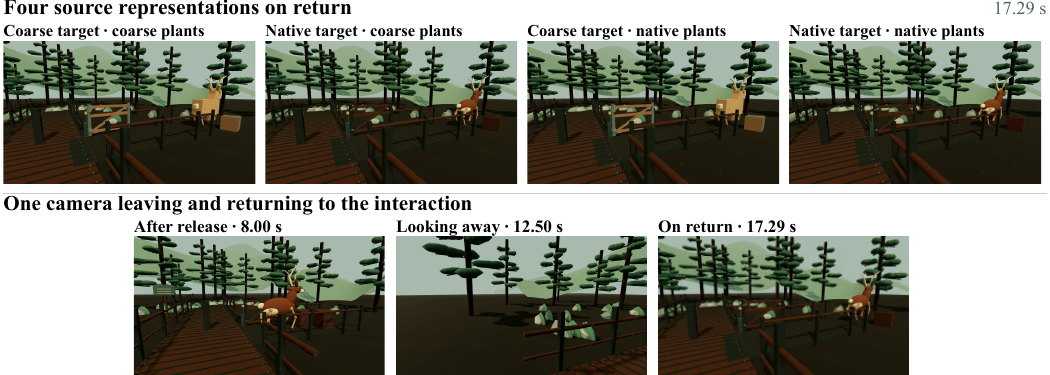}
\caption{Outdoor reappearance protocol. Top, four complete frames on return
to the gate. Bottom, camera trajectory with native target parts and simplified
vegetation. The frames are simulator guides at matched source times.}
\label{fig:forest-revisit123}
\end{figure*}
\subsection{Revisiting an outdoor interaction}
Figure~\ref{fig:forest-revisit123} extends the control to a 20.38 s
forest replay. A command opens a gate, an animated deer advances, and the
simulator records contact with a loose crate. The camera turns toward the
surrounding trees and returns to the gate and crates. The solid native
objects, contact solver and camera path are common to the four recordings.
The capture checks identical world state and camera matrices across
representations at every index. The native-detail frame zero is identical
to the original guide frame used to edit the shared appearance anchor.

\noindent
The active factor switches the rendered gate, deer and crate parts between
their native meshes and enclosing boxes with the same transforms. Vertex
counts in that set are 1,416 and 16,029. For foliage, rocks and
ground, the background factor reduces tessellation and downsamples color
textures to $16\times16$. Vertex counts in that set are 50,794 and
407,554, respectively. The four variants share the same command time
and contact sequence. All four clips contain 489 frames
at 24 FPS and $960\times544$. At least 81 sampled
frames in the middle interval place all manipulated objects and the deer
outside the frustum. The camera subsequently recovers the gate and at least
one displaced crate. These clips register the inputs for the reappearance
test. The shorter 9.71 s forest sequence was recorded separately.

\section{Selective detail in a shaded RGB guide}
\label{sec:coarse-rgb130}
Shaded RGB conveys projected object motion through surface marks and
silhouettes. Lighting and contact shadows give shape and depth-order cues.
The simulator retains metric positions and geometry and independently
controls which visual details appear in the guide.

\paragraph{Assigning visual detail.}
In the 233-frame canal replay, a gate opens, the worker and cart cross the
bridge, and the camera looks away before returning. Selective RGB retains
the textured worker and marked crate, using $16\times16$ texture tiles
for grass and inactive water and particles for the gate and beacon effects.
Full-detail RGB adds water geometry, vegetation and finer textures. Clay
uses a uniform material and omits particles. Coarse actors substitute
simpler worker and crate shapes. Camera and state trajectories match.
The worker uses the Pilot rig by Juan Linietsky and Fernando Miguel
Calabr\'o (CC BY 3.0).

\paragraph{Correspondence in the guide.}
We project a grid on the crate face, use ray visibility and a screen
margin, and retain points moving more than two pixels. Lucas--Kanade
tracks them over disjoint eight-frame windows. A hit has endpoint error
at most three pixels and forward--backward error at most 1.5 pixels.
On return, a local template search around the known projection between
frames 155 and 227 requires correlation of 0.60 and error at most three
pixels. This measures simulator images. Section~\ref{sec:selective-detail123}
defines the longer generated-video protocol.

\begin{table}[!htbp]
\small\centering\setlength{\tabcolsep}{3.0pt}
\begin{tabular}{@{}lccc@{}}\toprule
Guide & Tracks $\uparrow$ & Return $\uparrow$ & MB $\downarrow$ \\
\midrule
Selective RGB & \textbf{74 of 158} & \textbf{18 of 20} & 3.23 \\
Full-detail RGB & \underline{62 of 158} & \textbf{18 of 20} & 4.41 \\
Clay & 41 of 158 & \underline{3 of 20} & \textbf{1.84} \\
Coarse actors and props & 41 of 158 & 0 of 20 & \underline{3.10} \\
\bottomrule\end{tabular}
\caption{Local correspondence and return matches at fixed native positions.
The points share one simulator trajectory.
Bytes use the same video encoding settings.}
\label{tab:coarse-rgb130}\end{table}

Selective RGB retains 18 of 20 tested points on return, matching full-detail
RGB with 26.6\% fewer encoded bytes. The main paper measures action
outcomes in the live wire--RGB comparison. The manipulation pairs in
Sec.~\ref{sec:selective-detail123} measure rendered surface and state
with fixed backgrounds. For fluid--rigid interactions, the guide carries
the evolving surface from the solver.

\begin{figure*}[!tp]
\centering
\includegraphics[width=\linewidth]{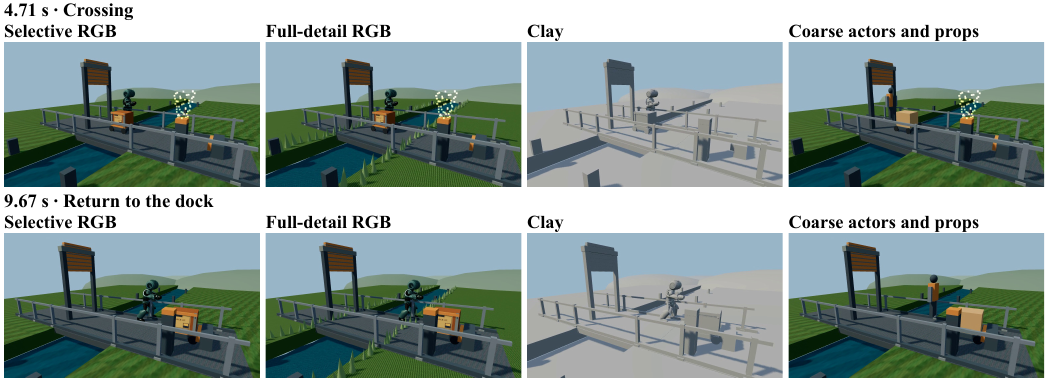}\par

\caption{Rendering variations on the same canal trajectory. The worker
and cart cross the bridge and reappear after the camera turns away.
All panels show simulator guides at the two corresponding times.}
\label{fig:canal-guide130}
\end{figure*}

\section{Guide representation and motion transfer}
\label{sec:guide-motion156}
\paragraph{Controlled source pairs.}
We compare RGB and white-mesh guidance on 39 previously rendered student
pairs across 33 executable scenes. The two calls of each pair use
the same camera and scene trajectory, first image, prompt, model,
inference settings and seed. We verify the consumed guide and the decoded
output against the original run records. The 17 three-step pairs are
233 frames long. The other 22 pairs use four steps at 121 or 729 frames.
All outputs are evaluated at 24 FPS.

\paragraph{Common motion reference.}
We evaluate grayscale optical flow every eight frames on a four-pixel grid
at $384\times218$. A native site is retained if both source guides have a
minimum structure-tensor eigenvalue of $2\cdot10^{-5}$ and forward--backward
flow residual at most 1.20 pixels. The two reference flow vectors must
differ by at most $1.35+0.25\|\mathbf{v}\|_2$ pixels, where $\mathbf{v}$ is
their mean. We use $\mathbf{v}$ for scoring both outputs. Endpoint error is
the mean Euclidean vector difference on retained moving sites
($\|\mathbf{v}\|_2\ge1$ pixel). Direction is the mean cosine, assigning
zero to output motion below this threshold. False motion is the fraction
of near-static sites (under 0.5 pixels) exceeding the movement threshold
in the output. We average branches within a scene, then average scenes,
and bootstrap paired scenes for 20,000 replicates.

\paragraph{Independent WorldDraft reference.}
On all 48 worlds of WorldDraft, both CSVR
and EdenLive were run with the released Abstract and Simulation guides,
holding the input image, prompt and renderer settings fixed.
We compute optical flow from a separately rendered aligned Previs
video (the P2-AA cell) from the same scene trajectory. Neither
generation uses that video. The mask requires reliable flow in Previs
and is identical across the four outputs. Motion accuracy is therefore
measured against the same distinct rendering for both condition levels.
The two WorldDraft inputs differ in geometry and shading as well as
appearance. The native pairs additionally test removing material cues
with the meshes held in place.
\begin{table*}[!tp]\centering\small
\setlength{\tabcolsep}{5pt}
\begin{tabular}{llrrrrr}\toprule
Set & Guide & EPE $\downarrow$ & Direction $\uparrow$ & Motion IoU $\uparrow$ & False motion (\%) $\downarrow$ & Paired EPE 95\% CI\\\midrule
Native (all) & Shaded RGB & \textbf{1.90} & \textbf{0.59} & \textbf{0.56} & \textbf{4.55} & $[-1.31,0.04]$ \\
 & White mesh & \underline{2.34} & \underline{0.57} & \underline{0.53} & \underline{5.68} & {---} \\
\midrule
Native (three step) & Shaded RGB & \textbf{0.74} & \underline{0.856} & \underline{0.810} & \textbf{4.04} & $[-0.19,0.02]$ \\
 & White mesh & \underline{0.80} & \textbf{0.860} & \textbf{0.811} & \underline{4.52} & {---} \\
\midrule
Native (30 s) & Shaded RGB & \underline{1.88} & \underline{0.15} & \underline{0.21} & \textbf{8.53} & $[0.01,0.28]$ \\
 & White mesh & \textbf{1.75} & \textbf{0.18} & \textbf{0.22} & \underline{8.90} & {---} \\
\midrule
WorldDraft (CSVR) & Simulation & \textbf{5.10} & \textbf{0.57} & \textbf{0.57} & \textbf{17.82} & $[-3.18,-1.33]$ \\
 & Abstract & \underline{7.31} & \underline{0.28} & \underline{0.42} & \underline{29.32} & {---} \\
\midrule
WorldDraft (EdenLive) & Simulation & \textbf{4.20} & \textbf{0.64} & \textbf{0.65} & \textbf{17.44} & $[-3.18,-1.29]$ \\
 & Abstract & \underline{6.34} & \underline{0.44} & \underline{0.54} & \underline{26.48} & {---} \\
\bottomrule\end{tabular}
\caption{Matched guide representations. EPE is the optical-flow endpoint error in
pixels. Ranks apply within each pair of guides. We retain a third decimal where rounding would hide a difference.
Intervals refer to the first row minus the second within each pair.}
\label{tab:guide-motion156-supp}\end{table*}

\begin{figure*}[!tp]\centering
\includegraphics[width=\linewidth]{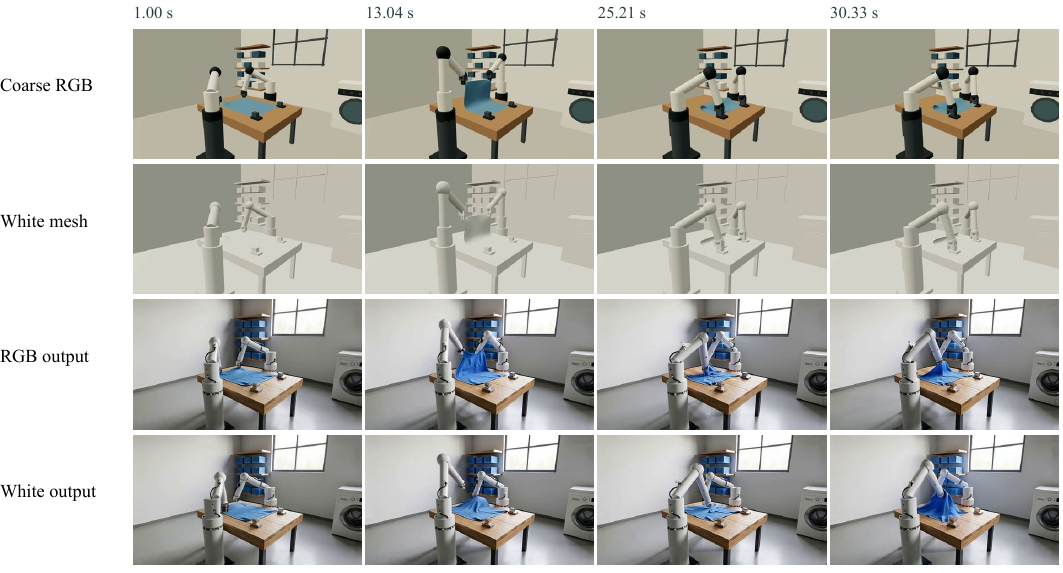}
\caption{Two-arm cloth placement with the same appearance anchor, text,
seed and source motion. At 30.33 s the RGB-conditioned result keeps the
cloth on the table. The white-mesh result lifts part of the cloth again.
The panels show four matched source times from the original sequences.}
\label{fig:guide-cloth156}\end{figure*}

\paragraph{Results.}
Simulation guidance improves motion EPE over Abstract by 30.2\%
for CSVR and 33.7\% for EdenLive, with lower error in
43 and 42 of the 48 worlds, respectively. Direction and motion IoU both improve.
The native finite-motion comparison retains 38 pairs in 33 scenes.
Removing the sliding-friction scene changes the estimated RGB-minus-white
EPE gap to $-0.03$ pixels (95\% CI $[-0.15,0.06]$).
Scoring all pairs on RGB-only or white-only reference sites yields gaps
of $-0.30$ and $-0.18$ pixels.
Both intervals include zero. The 30-second four-step subgroup favors
white mesh on motion EPE. Optical flow can be influenced by the output
texture and measures image motion rather than successful completion.
Figure~\ref{fig:guide-cloth156} illustrates one observed difference between
the guide conditions after the placement operation.

\subsection{Same-state three-way comparison}
\label{sec:same-world-guides156}
We render each simulator step three ways before advancing to the next
step. Shaded coarse RGB retains inexpensive surface materials,
cast shadows and view-dependent shading. White mesh uses the same
geometry, camera, lamps and visibility, with uniform diffuse material
and no object textures. The coarse structural proxy retains semantic
background regions, positions and headings, rigid mannequins, and
primitive objects. Surface grids for water and cloth are decimated.
This approximates the coarse family of appearance-free inputs described
by Code World Model and Invoker-Render. Both publications support finer
controls. All three inputs reuse the same byte-identical appearance
anchor and prompt within each scene.

The six scenes include a spillway, a millrace, two cloth mechanisms,
a contact chain, and a traversal with static geometry. Five mechanisms
use paired applied and withheld actions. Each such pair has the same
camera for all 233 frames. The first divergent simulator state is the
applied command. CSVR renders 33 matched triplets across
seeds 42, 73, and 167. The initial EdenLive set covers the spillway, wind screen,
contact chain and camera traversal at seed 42. Table~\ref{tab:guide-motion156} adds the canopy at the same seed.
CSVR uses three steps and EdenLive uses four. All guide frames are supplied offline.

We estimate grayscale optical flow using the established protocol and
reject unreliable native pixels. The support is a depth-tested simulator
mask for cloth, displaced fenders, or plates. For the camera-only scene
we use all reliable pixels. All arms share the support. We report a white
reference and shared reliable motion from both guides as checks on
reference sensitivity. RGB minus white and RGB minus structural paired
95\% intervals on the primary CSVR metric are
$[-0.47,-0.11]$ and $[-0.73,-0.21]$ pixels.
Each contrast favors RGB in all six scenes. For the two primary contrasts,
the 97.5\% intervals $[-0.50,-0.10]$ and $[-0.75,-0.20]$ both exclude
zero after Bonferroni adjustment.

\begin{table*}[!tp]\centering\small
\begin{tabular}{lrrrr}\toprule
Reference and support & Shaded RGB $\downarrow$ & White mesh $\downarrow$ &
Structural proxy $\downarrow$ & Valid scenes\\\midrule
\multicolumn{5}{l}{\emph{CSVR}}\\
Native RGB reference & \textbf{1.06} & \underline{1.32} & 1.48 & 6\\
Native white reference & \textbf{0.97} & \underline{1.05} & 1.25 & 6\\
Shared reference sites & \textbf{0.70} & \underline{0.87} & 1.03 & 6\\
Full frame RGB reference & \textbf{0.75} & \underline{0.82} & 0.90 & 6\\
Late target motion & \textbf{0.92} & \underline{1.13} & 1.46 & 6\\
\midrule
\multicolumn{5}{l}{\emph{EdenLive}}\\
Native RGB reference & 1.53 & \textbf{1.48} & \underline{1.52} & 4\\
Native white reference & 1.74 & \textbf{1.34} & \underline{1.55} & 4\\
Shared reference sites & \underline{1.05} & \textbf{1.00} & 1.17 & 4\\
Full frame RGB reference & \textbf{0.79} & \textbf{0.79} & \underline{0.98} & 4\\
Late target motion & \underline{1.79} & \textbf{1.65} & 1.94 & 4\\
\bottomrule
\end{tabular}
\caption{\textbf{Guide ablations in the initial study.} Errors are in pixels. Each block averages over its own worlds, with equal weight per world. The support is fixed across guides. Table~\ref{tab:guide-motion156} adds a fifth matched trajectory.}
\label{tab:same-world156}\end{table*}

\begin{figure*}[!tp]\centering
\includegraphics[width=\linewidth]{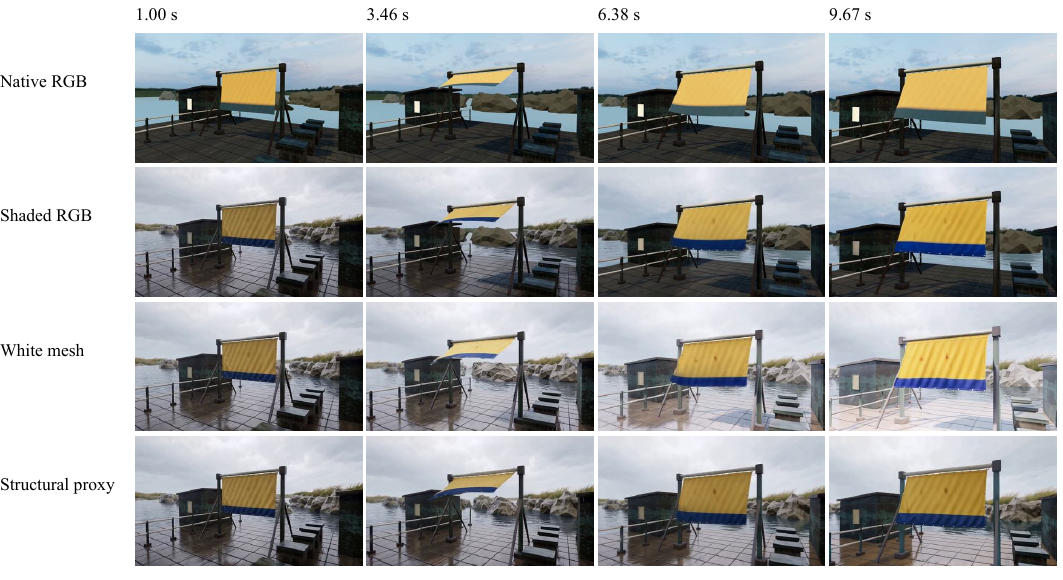}
\caption{Wind deformation with one edge pinned. Shaded RGB preserves the colors of the cloth and deck as the hem lifts and settles. White mesh preserves the main deformation with a lighter deck. All clips have the same source trajectory,
photo, text and generation seed. Output rows are labeled by input guide.}
\label{fig:guide-wind156}\end{figure*}

\begin{figure*}[!tp]\centering
\includegraphics[width=\linewidth]{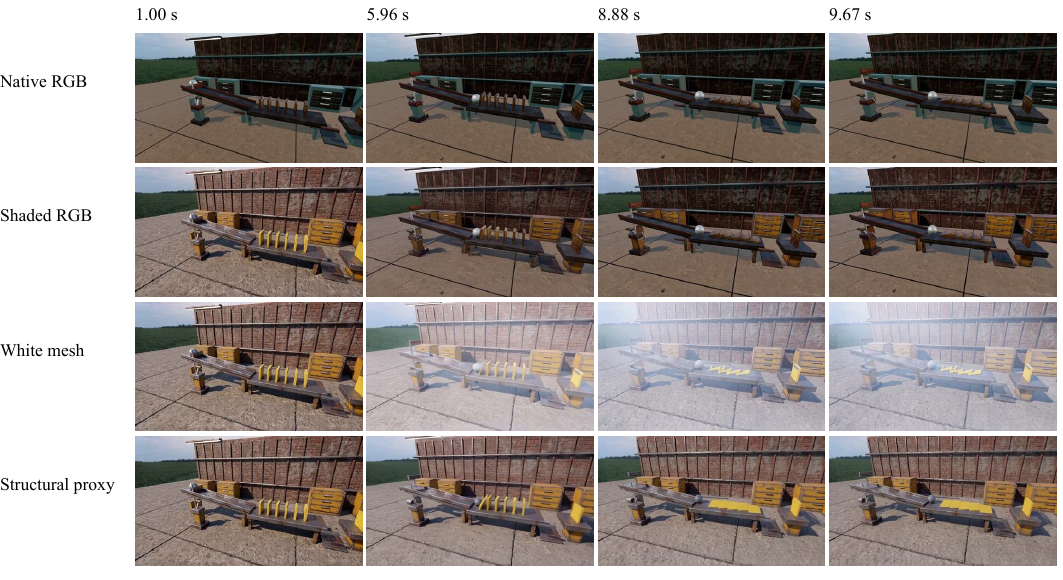}
\caption{Rigid-body contact chain. The ball reaches the row of plates. The shaded RGB output retains individual falling plates. The coarse structural output merges much of the row into one yellow surface. All clips have the same source trajectory,
photo, text and generation seed. Output rows are labeled by input guide.}
\label{fig:guide-contact156}\end{figure*}

\paragraph{Shared inputs across renderers.}
Table~\ref{tab:guide-motion156} compares 30 videos on five matched
trajectories. We fix each initial image, text, simulator frames and
seed label across renderers. With shaded RGB, CSVR has lower error
on all five native RGB references. The largest difference occurs at
the spillway, where EPE is 1.15 pixels for CSVR and 2.86 for EdenLive.
On sites where two simulator renders agree, the five-trajectory
means are 0.67 and 0.93 pixels. Table~\ref{tab:matched-sensitivity} separates
the effect of the reference from the effect of the renderer.
\paragraph{Brightness and material patterns.}
In a follow-up exposure sensitivity check we render 18 matched
action--seed groups. For the tone-matched white guide we apply a
time-constant luma transform, fitted to the first 33 frames to match
the RGB median and approximate the difference between the 90th and
10th percentiles. We also remove RGB chroma while retaining its luma
patterns. These two inputs share the same camera and simulated motion.
On shared reliable motion sites, EPE is 0.85 pixels for RGB,
0.98 for tone-matched white, and 1.02 for grayscale
RGB. The paired RGB-minus-control 95\% intervals are $[-0.26,-0.03]$
for tone-matched white and $[-0.52,0.02]$ for grayscale RGB.
With a white reference, tone-matched white leads by just 0.004 pixels.
The size and direction of the difference depend on which
motion field supplies the reference.

\begin{table*}[!tp]\centering\small
\begin{tabular}{lrrrrr}\toprule
Reference & Shaded RGB $\downarrow$ & Grayscale RGB $\downarrow$ &
Tone-matched white $\downarrow$ & White mesh $\downarrow$ & Valid scenes\\\midrule
RGB reference & \textbf{1.109} & 1.391 & \underline{1.334} & 1.555 & 6\\
White reference & \underline{1.273} & 1.421 & \textbf{1.269} & 1.432 & 6\\
Shared sites & \textbf{0.848} & 1.021 & \underline{0.977} & 1.152 & 6\\
\bottomrule\end{tabular}
\caption{Motion endpoint error under luma and chroma controls.
Scoring uses the specified native reference for all guide arms.}
\label{tab:photometry156}\end{table*}

\paragraph{Material-only consequences.}
We hold world geometry and the moving camera fixed while varying the
outcome of a cooling request or capillary inlet. Physically modeled
temperature changes emission on one coil. A conservative diffusion
update changes the porous tile's saturation and reflectance.
Under white mesh and structural guidance, the paired branch inputs
are byte-identical. The explicit-state proxy supplies coarse hot or
cool colors on the coil and wet or dry colors per tile cell without
lighting or original materials.

We classify 17 late frames using the projected target and reference
panels. The thresholds are those used in the prior material tests.
A clip requires 13 agreeing frames. Uncertain clips count as failures.
The shared-input arms reuse the same actual output for the two
indistinguishable branches. The study covers 9 layout--seed groups.
Coarse RGB represents these states without changing geometry. A
structural proxy can also carry this information through a state marker.
All three RGB cooling pairs preserve both states. Across the two wetting
layouts, no tested guide yields a complete pair.

\begin{table}[!tbp]\centering\small
\begin{tabular}{lrr}\toprule
Guide & Branch accuracy (\%) $\uparrow$ & Both (\%) $\uparrow$\\\midrule
Shaded RGB & \textbf{50.0} & \textbf{33.3}\\
Proxy + state & \underline{38.9} & \underline{0.0}\\
White mesh & 5.6 & \underline{0.0}\\
Structural proxy & \underline{38.9} & \underline{0.0}\\
\bottomrule\end{tabular}
\caption{Material state observed under matched geometry. Both requires
success on the applied and withheld branches with the same seed.}
\label{tab:material-guide156}\end{table}

\paragraph{Paced-arrival replay.}
We replay the curtain and contact-chain inputs with both action
dispositions. Nine priming frames are available at readiness. Each
remaining JPEG becomes readable at its scheduled 24 FPS release time.
The H800, anchor, prompt, seed and three-step renderer match within each
block. The programmed actions follow fixed replay times. A browser
receives the fragmented video, and its presentation callbacks provide
the time of frame display. We compute observation age from each guide
frame's publication time to the corresponding video callback. Warm
statistics use callback samples at source indices 73 and later.

\begin{table}[!tbp]\centering\small
\setlength{\tabcolsep}{3.2pt}
\begin{tabular}{@{}lrrr@{}}\toprule
Guide & EPE $\downarrow$ & FPS $\uparrow$ & Age (s) $\downarrow$\\\midrule
Shaded RGB & \textbf{1.43} & \underline{22.11} & \underline{2.45}\\
White mesh & 1.48 & 22.08 & \textbf{2.44}\\
Structural proxy & \underline{1.44} & \textbf{22.13} & \textbf{2.44}\\
\bottomrule\end{tabular}
\caption{Paced replay on four matched blocks and one H800 per run.
EPE measures target motion. FPS and age are median warm
browser measurements across the four blocks.}
\label{tab:paced-guide156}\end{table}

\paragraph{Applied-interaction subset.}
We additionally restrict the motion comparison to the 15 guided
triplets with an applied command, three seeds in each of five
physical scenes. Shaded RGB, white mesh, and the structural proxy
give target endpoint errors of 1.18, 1.70, and 1.89
pixels, respectively. The shaded guide has lower error in each scene
under these paired comparisons.

\paragraph{Lighting, cast shadows and spatial texture.}
We render 20 additional outputs from five fixed physical trajectories,
with the same appearance anchor, prompt and generation seed in each
four-way comparison. Removing cast-shadow reception keeps the lights
and materials. An unlit pass retains base color and texture on lit
meshes. A texture control averages each albedo map spatially while
preserving alpha, lighting and other material maps. The four source
renders share all 233 simulator states, camera poses and target masks
per scene. In all five cases, base RGB reproduces the recorded guide and disabling cast shadows changes the input pixels.

\begin{table*}[!tp]
\centering\small
\setlength{\tabcolsep}{3.1pt}
\begin{tabular}{@{}lrrr@{}}
\toprule
Guide & Shared EPE $\downarrow$ & RGB EPE $\downarrow$ & Shared IoU $\uparrow$ \\
\midrule
Shaded RGB & \textbf{0.73} & \underline{1.06} & \textbf{0.807} \\
Cast shadows off & 1.27 & 1.66 & \underline{0.797} \\
Unlit albedo & 1.00 & 1.38 & 0.768 \\
Flat RGB texture & \underline{0.74} & \textbf{0.99} & 0.785 \\
\bottomrule
\end{tabular}\quad
\begin{tabular}{@{}lrr@{}}
\toprule
Paired contrast & $\Delta$ EPE & 95\% interval \\
\midrule
RGB vs. shadows off & -0.539 & [-1.277, -0.050] \\
Shadows off vs. unlit & +0.261 & [-0.040, +0.741] \\
Mapped vs. flat texture & -0.016 & [-0.121, +0.090] \\
\bottomrule
\end{tabular}
\caption{Guide components on five physical trajectories. EPE is measured
in pixels with fixed target support. The shared reference uses reliable
native pixels that agree between RGB and white-mesh optical flow.
Paired intervals resample scenes.}
\label{tab:guide-components191}
\end{table*}

\paragraph{Cast-shadow replication at a new seed.}
We generate ten additional clips at a new seed on the same five
worlds. Shaded RGB and the no-shadow guide have shared-reference
errors of 0.79 and 1.17 pixels.
Averaged over both seeds, the paired difference is
$-0.461$ pixels (95\% interval $-1.192$ to $-0.025$).
The interval resamples scenes after averaging the matched seeds
within each scene. The spillway has the largest difference. Leaving
it out gives a mean contrast of $-0.102$ pixels.

\section{When does shading help most?}
\label{sec:motion-pairs}
An action can move a target relative to its support even when the
camera is stationary. A camera pan can also make a stationary
target appear to move. We ask if shaded RGB helps most when
a command changes the physical trajectory. We reuse all five
worlds with both branches in Sec.~\ref{sec:same-world-guides156}.
The sixth world contains only camera motion and has no paired
intervention.

\begin{table*}[!tp]\centering\small
\setlength{\tabcolsep}{3pt}
\begin{tabular*}{\linewidth}{@{\extracolsep{\fill}}lrrrrrrrr@{}}
\toprule
&\multicolumn{3}{c}{Applied, EPE (px) $\downarrow$}
&\multicolumn{3}{c}{Withheld, EPE (px) $\downarrow$}
&\multicolumn{2}{c}{Change in gain (px) $\uparrow$}\\
\cmidrule(lr){2-4}\cmidrule(lr){5-7}\cmidrule(lr){8-9}
World & RGB & White & Structure & RGB & White & Structure & White & Structure\\
\midrule
Floating fenders & \win{1.174} & \underline{1.579} & 1.786 & \win{0.329} & \underline{0.365} & 0.423 & 0.369 & 0.519\\
Spillway & \win{2.237} & \underline{3.559} & 4.005 & \win{0.833} & \underline{0.994} & 1.420 & 1.161 & 1.182\\
Wind screen & \win{1.219} & \underline{1.778} & 1.891 & \win{3.176} & 3.244 & \underline{3.234} & 0.492 & 0.616\\
Canopy & \win{0.760} & \underline{0.924} & 1.008 & \win{0.530} & 0.587 & \underline{0.562} & 0.107 & 0.216\\
Contact chain & \win{0.493} & \underline{0.682} & 0.755 & \win{0.458} & \underline{0.549} & 0.583 & 0.098 & 0.137\\
\midrule
Mean & \win{1.176} & \underline{1.704} & 1.889 & \win{1.065} & \underline{1.148} & 1.244 & 0.445 & 0.534\\
\bottomrule\end{tabular*}
\caption{\textbf{Does an interaction change the value of the guide?}
Each cell averages three seeds. RGB, White and Structure denote
shaded RGB, white mesh and the structural proxy. The last two
columns subtract the withheld gain from the applied gain. Positive
values mean that RGB helps more during the action. Each world
contributes equally to the final row.}
\label{tab:motion-pairs}
\end{table*}
\paragraph{Paired comparison.}
We group 90 videos by world, command outcome and seed.
Each group uses identical dynamics, camera poses, initial image,
prompt and generation seed across all three representations.
For world $w$, outcome $b$ and guide $g$, let $e_{w,b,g}$
be the three-seed mean target endpoint error relative to the
native RGB motion. Define the gain over an alternative guide as
$G_{w,b,g}=e_{w,b,g}-e_{w,b,\mathrm{RGB}}$.
We compare the two gains within each world,
\begin{equation}
 \Delta_{w,g}=G_{w,\mathrm{applied},g}-
                 G_{w,\mathrm{withheld},g}.
\label{eq:command-contrast}
\end{equation}
This secondary analysis holds the camera path fixed within
each action pair. The amount of motion, the visible support
and the difficulty of flow estimation can change with the action.

\paragraph{Results.}
The shaded guide gives the lowest target motion error on all
15 applied world--seed combinations. The advantage over
white mesh grows from 0.082 pixels with the request withheld
to 0.528 with it applied. The corresponding gains over the
structural representation are 0.179 and 0.713 pixels.
Both differences increase in all five worlds. The largest change
occurs at the spillway. Excluding it leaves increases of 0.266
and 0.372 pixels, respectively.

\paragraph{Uncertainty and scope.}
We enumerate all $5^5$ ordered bootstrap samples of five
worlds with replacement. Each draw keeps both branches and
all seeds together. The central 95\% ranges of mean $\Delta$
are $[0.156,0.817]$ pixels for white mesh and $[0.245,0.876]$
for the structural proxy. These descriptive intervals summarize
variation across the five mechanisms. The three seeds share
one trajectory per branch.
On applied clips, mean motion IoU is 0.848 for shaded RGB,
0.799 for white mesh and 0.779 for the structural proxy.
The structural guide has the least false motion on near-static
pixels (1.9\% versus 3.0\% for RGB). This distinction matters
for scenes dominated by an unmoving background.

\newpage
\paragraph{Which guide details matter?}
The comparisons in Tables~\ref{tab:guide-components191}
and~\ref{tab:motion-pairs} answer different questions. The first
changes the shading of a fixed trajectory. The second compares guides
on both branches of an action. In the first comparison, disabling cast
shadows increases the mean error against the shared reference from
0.73 to 1.27 pixels. Averaging the color within each texture map
changes it to 0.74 pixels. When the reference comes from RGB alone,
the flat texture has the smaller error. In this test, retaining
cast shadows matters more for motion transfer than preserving spatial
variation in the base color. We did not vary texture resolution
independently of the texture content.

\paragraph{Sensitivity to individual scenes.}
Averaging the action contrast over the four remaining worlds after
omitting each world in turn gives a range of 0.266 to 0.532 pixels
against white mesh and 0.372 to 0.633 pixels against the structural
guide. The spillway contributes the largest gain. At the wind screen,
all three guides have larger absolute errors in the withheld branch.
The positive contrast there means that shading helps more when the
command takes effect, even though the applied clip is easier for
all guides.

\newpage
\paragraph{Variation across seeds.}
For each seed we repeat the contrast in Eq.~\ref{eq:command-contrast}
within each world before averaging over the five worlds. Against white
mesh the mean increase in the RGB advantage is 0.388 pixels at seed 42,
0.626 at seed 73 and 0.323 at seed 167. Against the structural proxy
the corresponding increases are 0.486, 0.719 and 0.397 pixels.

\paragraph{Two different comparisons.}
Shaded RGB gives the smallest error in all 15 applied trials. A stricter
question is whether its advantage also grows when the command is
applied. This holds in all 15 comparisons with the structural guide
and 13 of 15 with white mesh. In the contact chain at seed 42 and the
canopy at seed 73, the advantage over white mesh shrinks by 0.021
and 0.060 pixels, respectively. These are repeated renders of the same
five action pairs. The uncertainty calculation therefore keeps seeds
from one world together.

\begin{figure*}[!p]\centering
\begin{minipage}{\textwidth}
\captionsetup{hypcap=false}
{\large\bfseries Simulation fidelity \quad Floating fenders after gate contact\par}\smallskip
On this trajectory, the target motion error is \textbf{1.14 pixels} with shaded RGB, 1.42 with white mesh and 1.59 with the structural proxy. Table~\ref{tab:motion-pairs} reports all three seeds.\par\medskip
{\centering\includegraphics[page=9,width=1\linewidth]{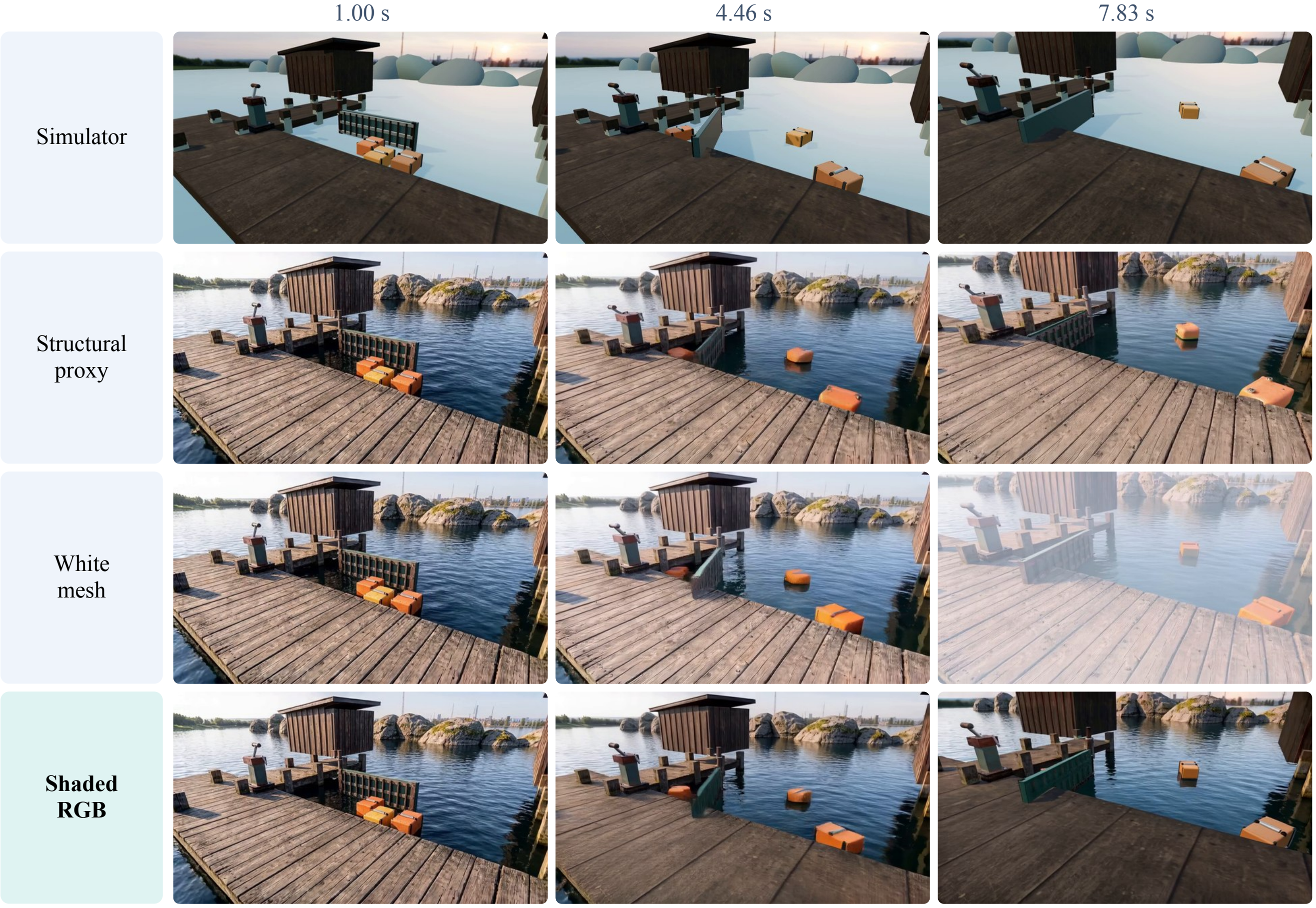}\par}
\captionof{figure}{\textbf{Floating fenders after gate contact.} The hinged gate separates the orange fenders. As the gate swings, the gap between the dock and the drifting fenders widens. The shaded guide retains the dark edge of the gate and separates the orange bodies from the water. The target region follows the displaced fenders. The wake and reflections are generated appearance.}\label{fig:sim-float}
\end{minipage}
\end{figure*}

\begin{figure*}[!p]\centering
\begin{minipage}{\textwidth}
\captionsetup{hypcap=false}
{\large\bfseries Simulation fidelity \quad Outflow past a raised gate\par}\smallskip
On this trajectory, the target motion error is \textbf{1.15 pixels} with shaded RGB, 2.15 with white mesh and 2.90 with the structural proxy. Table~\ref{tab:motion-pairs} reports all three seeds.\par\medskip
{\centering\includegraphics[page=10,width=1\linewidth]{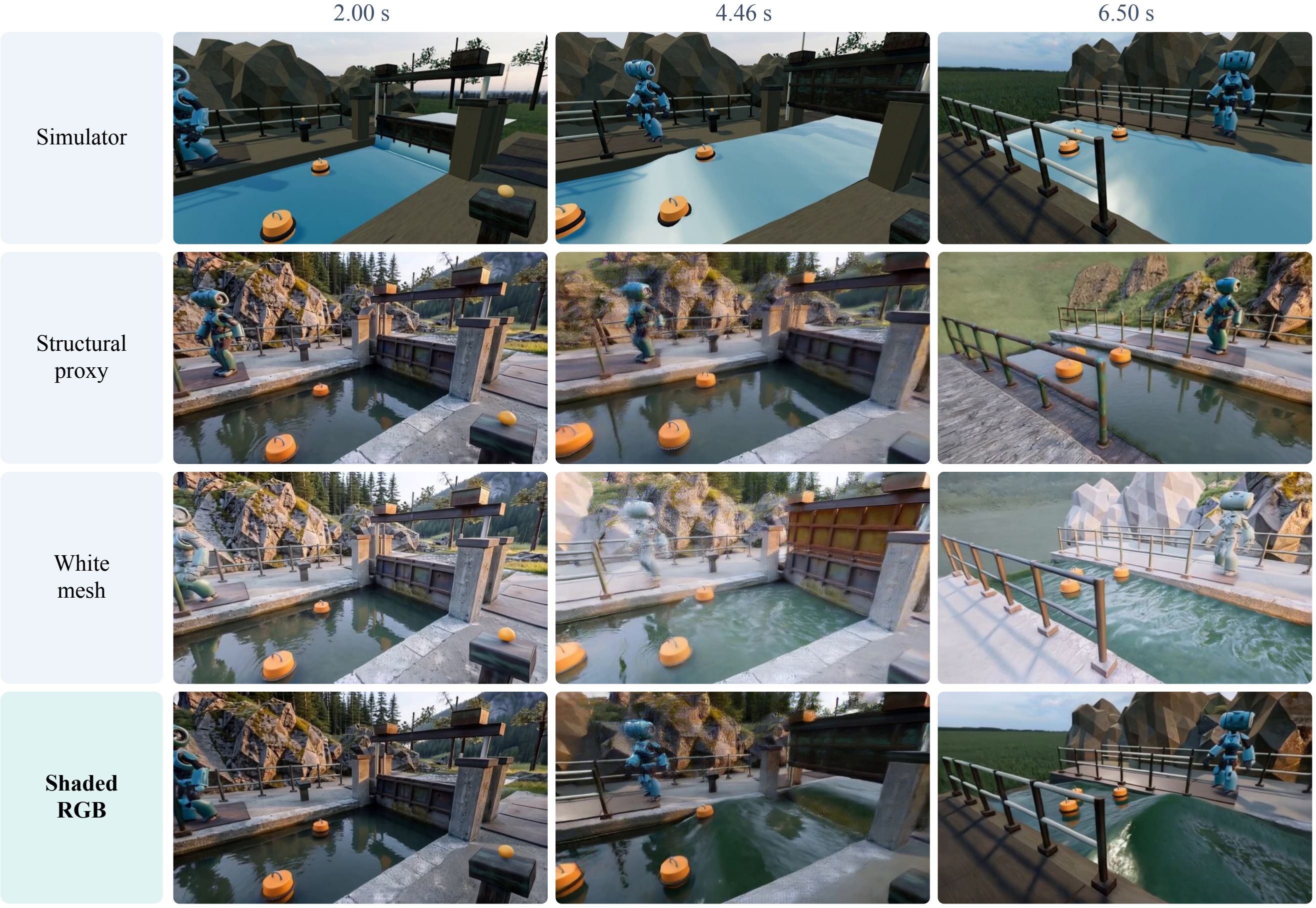}\par}
\captionof{figure}{\textbf{Outflow past a raised gate.} The camera turns from the lifting gate toward the moving floats. The shaded condition keeps the floats distinct from their reflections as they approach the rail. The structural reconstruction of the scene leaves the water boundary less distinct from the bank. The three floating bodies mark the simulated transport. Their displacement provides a check on the video even when the rendered wave pattern changes.}\label{fig:sim-spillway}
\end{minipage}
\end{figure*}

\begin{figure*}[!p]\centering
\begin{minipage}{\textwidth}
\captionsetup{hypcap=false}
{\large\bfseries Simulation fidelity \quad A released canopy settles on a cabinet\par}\smallskip
On this trajectory, the target motion error is \textbf{0.74 pixels} with shaded RGB, 0.96 with white mesh and 0.99 with the structural proxy. Table~\ref{tab:motion-pairs} reports all three seeds.\par\medskip
{\centering\includegraphics[page=11,width=1\linewidth]{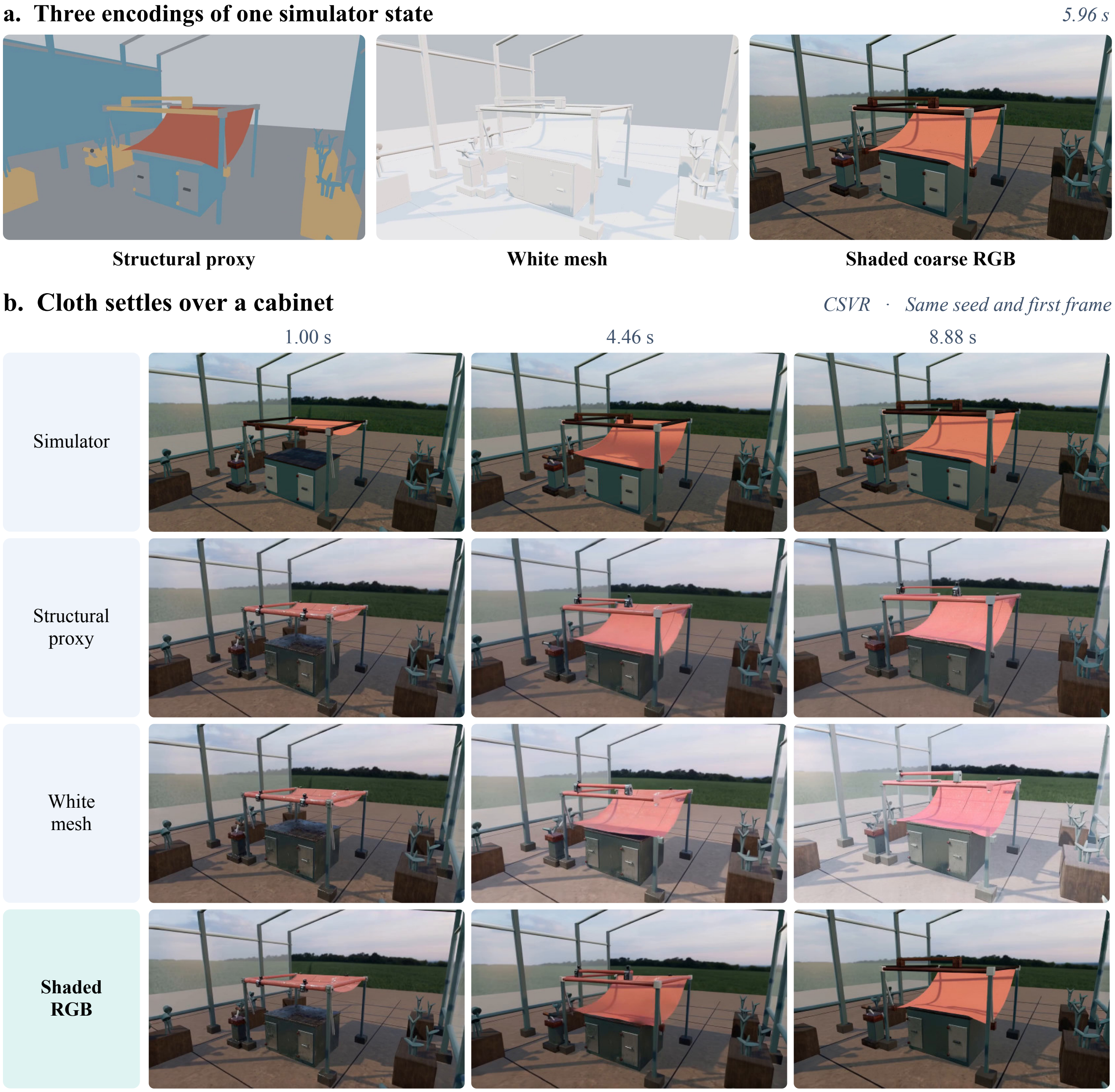}\par}
\captionof{figure}{\textbf{A released canopy settles on a cabinet.} The front hem slides down while the back edge remains supported. The shaded guide preserves a dark band below the fold and separates the fabric from the cabinet. The white guide loses much of that contrast during the release. The simulated leading edge settles at 1.20 m after release and remains at 2.23 m when the latch is held.}\label{fig:sim-canopy}
\end{minipage}
\end{figure*}

\begin{figure*}[!p]\centering
\begin{minipage}{\textwidth}
\captionsetup{hypcap=false}
{\large\bfseries Simulation fidelity \quad A pinned wind screen lifts and returns\par}\smallskip
On this trajectory, the target motion error is \textbf{1.24 pixels} with shaded RGB, 1.86 with white mesh and 1.95 with the structural proxy. Table~\ref{tab:motion-pairs} reports all three seeds.\par\medskip
{\centering\includegraphics[page=12,width=1\linewidth]{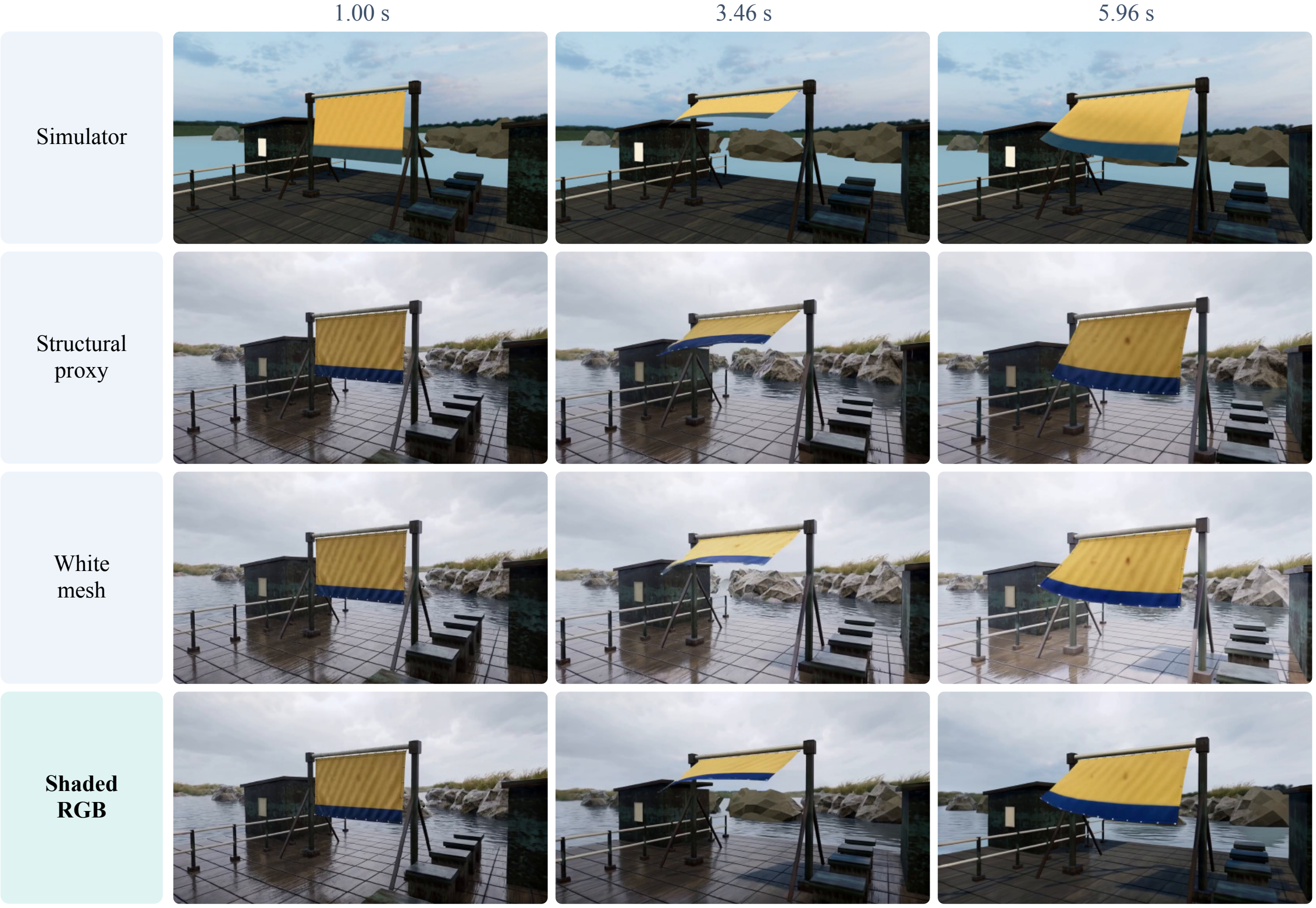}\par}
\captionof{figure}{\textbf{A pinned wind screen lifts and returns.} The upper edge stays fixed as the wind lifts the free hem. The change in projected area is largest near the middle sample. The shaded guide retains the hem against the bright water and the dark frame through the turn. The motion metric tracks the projected cloth. The renderer may introduce seams or folds that are absent from the low-resolution simulation.}\label{fig:sim-canvas}
\end{minipage}
\end{figure*}

\begin{figure*}[!p]\centering
\begin{minipage}{\textwidth}
\captionsetup{hypcap=false}
{\large\bfseries Simulation fidelity \quad Contact propagates along a row of plates\par}\smallskip
On this trajectory, the target motion error is \textbf{0.54 pixels} with shaded RGB, 0.73 with white mesh and 0.78 with the structural proxy. Table~\ref{tab:motion-pairs} reports all three seeds.\par\medskip
{\centering\includegraphics[page=13,width=1\linewidth]{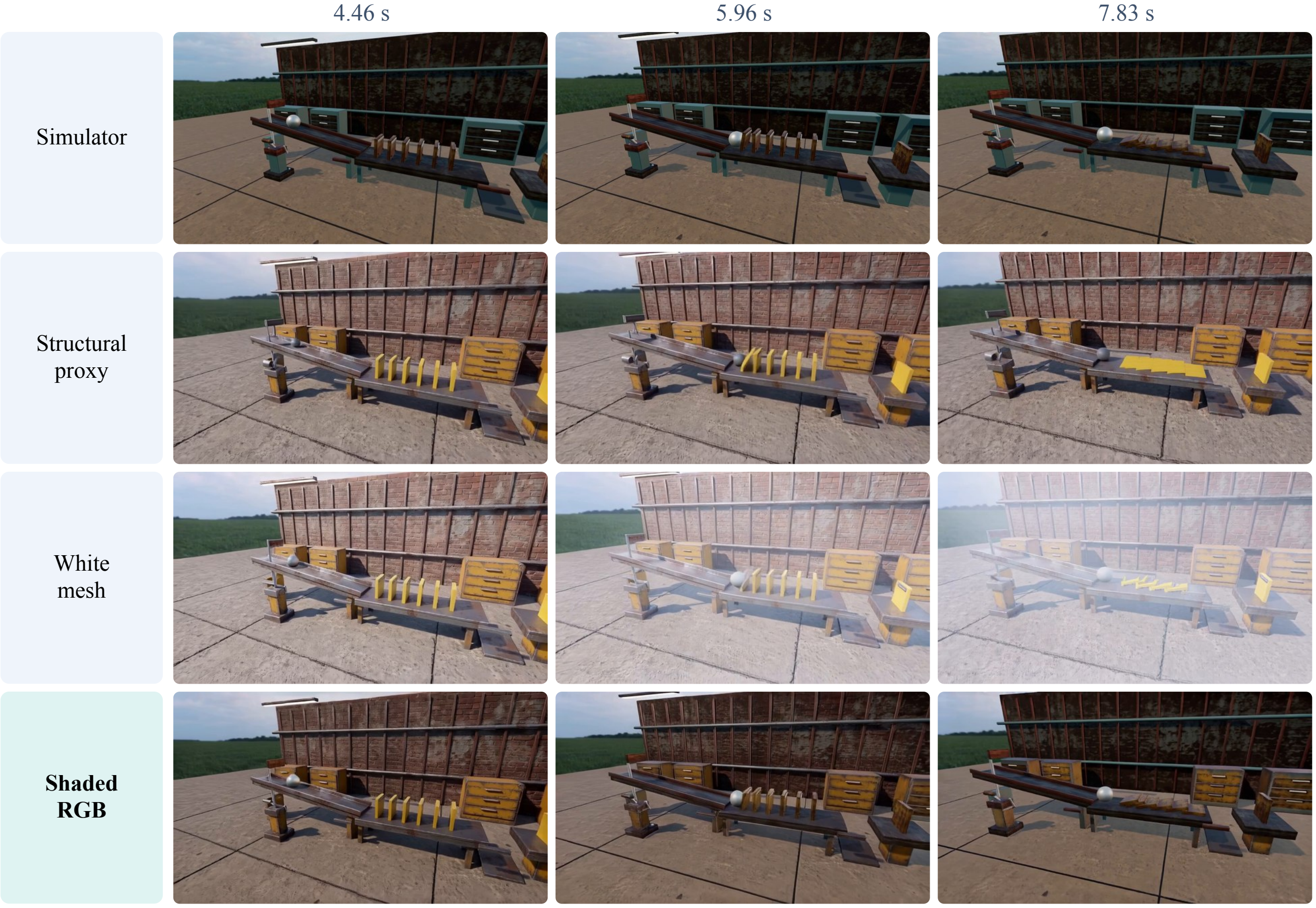}\par}
\captionof{figure}{\textbf{Contact propagates along a row of plates.} The incoming ball tips the plates in succession. A gap isolates the final support. At the last sample the structural guide produces a nearly continuous strip, while the shaded condition retains separate edges along the track. The simulator supplies one common contact sequence. A smaller image-plane error means that the rendered movement agrees more closely with that sequence.}\label{fig:sim-sorter-wide}
\end{minipage}
\end{figure*}

\paragraph{Reading the sequences.}
Figures~\ref{fig:sim-float}--\ref{fig:sim-sorter-wide}
show the applied branch of every paired physical world at seed 42.
Each top strip compares the actual guides at one instant.
Below it, the simulator row specifies the target motion.
Every other row shows the same video renderer with one guide.
The local measurements describe agreement with simulated image
motion. Fluid depth, contact and constraint values come from
the simulator. No physical measurement is inferred from a
single generated image.

\clearpage
\clearpage
\clearpage
\clearpage
\clearpage
\clearpage
\clearpage
\clearpage
\clearpage
\clearpage

\section{Refreshing pinned history after camera motion}
\label{sec:pinned-refresh138}
\paragraph{State-conditioned schedule.}
Let $u$ be the first source index at which the inspection command is
applied. The encoder reports the newest source index $b_k$ available
to chunk $k$. Use three denoising steps for $u\le b_k<u+80$ and two
otherwise. On the first chunk with $b_k\ge u+80$, replace the two
pinned layer-wise keys and values by the two previous committed pages.
The update copies the already position-encoded pages and retains the recent
window. A page contributes twice until it leaves the rolling window.
The simulator reports the inspection command during capture. The runtime considers
it once the associated source frames arrive.

\paragraph{Matched arriving RGB.}
We replay both recorded rolling paths, with 441 JPEGs released at 24 FPS.
Each pair shares all input bytes, anchor, prompt, seed, device and the
inspection command index. Both schedules use exactly five three-step
chunks and two steps elsewhere. The only active difference is whether
the pinned pages are updated. We track the number of blue components on
18 fixed late frames per branch. The native guides have one sphere.

\begin{table*}[!tp]
\centering\small
\begin{tabular}{llrrrr}
\toprule
Request & Pinned history & Extra object $\downarrow$ & FPS $\uparrow$ &
Age (s) $\downarrow$ & P95 (s) $\downarrow$\\
\midrule
Applied & Original & 3 of 18 & 23.33 & 1.93 & 1.95 \\
 & Refreshed & 0 of 18 & 23.35 & 1.94 & 1.96 \\
Withheld & Original & 18 of 18 & 23.33 & 1.94 & 1.96 \\
 & Refreshed & 0 of 18 & 23.30 & 1.97 & 1.99 \\
\bottomrule
\end{tabular}

\caption{The same rolling guides and adaptive step schedule, with and
without refreshing the pinned cache. Each output has 441 source frames.}
\label{tab:cache-refresh138}
\end{table*}

\paragraph{Live diagnostic.}
Across two release dispositions and two command times, the refreshed
profile completes 4 of four tasks and presents 23.34 FPS at
1.94 s median age. At the first command time, the rolling
streams show zero duplicate balls across 36 late samples. The original
two-step streams show duplicates at all 36. Increasing the step budget
during camera motion alone reduces duplication in one of the two
branches. Changing the camera prompt also leaves visible duplicates.
These trials use the same mechanism and track geometry.

The replay excerpts span source indices 24 through 263.
\section{Generated effects of foreground and background detail}
\label{sec:guide-factorial138}
\paragraph{Complete rendering comparison.}
We render the full four-cell condition matrix referenced in
Sec.~\ref{sec:selective-detail123}. Across eight held-fixed
manipulation episodes, 18 fresh calls combine with 14 verified outputs
whose decoded guides match exactly. Target detail restores the original
material surface and mesh of the manipulated object. The background factor restores native materials on the same static meshes. The appearance
input, motion, camera and generation seed match across the four cells.
The released episode windows and judge prompts define endpoint and
surface scoring. Two affirmative labels define the joint outcome.

\begin{table}[!tbp]
\centering\small
\setlength{\tabcolsep}{2.8pt}
\begin{tabular}{@{}>{\raggedright\arraybackslash}p{.39\columnwidth}rrr@{}}
\toprule
Guide representation & Surface $\uparrow$ & Endpoint $\uparrow$ & Joint $\uparrow$\\
\midrule
Coarse target, coarse background & 6 & \textbf{4} & 2 \\
Detailed target, coarse background & \textbf{8} & \textbf{4} & \textbf{4} \\
Coarse target, detailed background & \underline{7} & \underline{3} & 2 \\
Detailed target, detailed background & \textbf{8} & \underline{3} & \underline{3} \\
\bottomrule
\end{tabular}

\caption{Complete guide-detail factorial. Each cell has eight paired
episodes. Surface checks the manipulated object, and joint requires
simultaneous surface and endpoint passes.}
\label{tab:guide-factorial138}
\end{table}

\paragraph{Object and scene effects.}
At low background detail, detailed targets raise the joint count from
two to four. At high background detail the joint count rises from
two to three and the surface score increases by 12.5
percentage points. The endpoint count remains fixed within each
background level. These results isolate preservation of visible object
surfaces on matched trajectories. The forest return clips in
Fig.~\ref{fig:rendered-return138} show where held gate geometry and
object identity diverge.

\section{Transfer to a transparency change}
\label{sec:opacity-transfer138}
\paragraph{Opaque-to-clear surface.}
A first request clears or leaves a frosted pane depending on a concealed
actuator outcome. The source program decreases pane opacity and reveals a
dark stencil behind it. An adjacent pane stays frosted. The video-only
reader uses the difference between the 87th and 13th luminance percentiles
inside each pane and subtracts its pre-request calibration. It confirms a
clear pane after six agreeing displayed frames or retries the withheld
request. The native endpoint requires an opacity below 0.13 and camera
inspection. A separate native-only geometry fixes the observation rule.

\paragraph{Frozen spatial weighting.}
We transfer the local weighting and uniform control from
Sec.~\ref{sec:thermal138} with the same two-step checkpoint. Both use
the same mean blend weight (0.0847) on the arriving guide. The two
projected footprints now correspond to panes. The tests cross two
request indices with both hidden actuator dispositions. Original guide
bytes match through the first request for each paired group. Source
arrival is paced at 24 FPS and one H800 serves each neural renderer.
The displaced control translates the same weights by half the latent
image height and preserves their histogram.

The local guide allows three correct follow-ups by the contrast reader.
Independent inspection finds markings on the comparison pane in all
three trials. We therefore test whether aligning the mask to the current pose preserves the second pane.

\section{Projection and packet-phase controls}
\label{sec:phase-control138}

\paragraph{Material support through camera motion.}
In the earlier pane trials, the contrast reader confirms three correct
follow-ups under local guidance. The masked late views reject all three
because markings also appear in the frosted pane. We acquire a new camera
path, with 0.63 m of inspection travel, and change the two request times
and seeds. Both variants apply the same initial soft rectangular weight
profile to the pane interiors. Current projection updates the rectangles
from the simulator pose associated with the newest arrived observation.
Fixed projection retains the initial rectangles. The controller still
uses only displayed RGB. Masked inspection uses pose-aligned guide frames
because the fixed-coordinate decision reader can miss the stencil even
in native RGB after the camera travels. Both placement rules yield four
correct follow-ups and four matched inspection views.

\paragraph{Timely braking at different chunk phases.}
A new authored hoist lowers the mass difference and uses a 1.04 m stop.
The last effective brake occurs before 0.97 m. The requests at source
indices 85 and 122 occupy offsets 12 and 1 within a 16-frame input block.
The first hoist requests occupy offset 7. We retain the same observer,
compare one and two denoising steps using the causal checkpoint, and
compare EdenLive under the same native controls. The no-brake trajectories
confirm that the applied load reaches the end stop without intervention.
For applied successes, time from the commanded brake to the last feasible
brake ranges over 0.79--1.00 s for Causal, two steps, 1.17--1.17 s for Causal, one step, 1.17--1.25 s for EdenLive. A separate masked comparison of the
late crate positions uses two fixed source times per trial.

\section{A shared policy for projected material regions}
\label{sec:shared-projection138}
\paragraph{Two held-out material cues.}
The same two-step causal checkpoint and weight function apply to a glass
pane and a new thermal layout with offset flanges. Both trials use
the newest arrived object projections and a soft rectangle with peak
weight 0.82. The uniform control uses the same per-chunk arithmetic mean.
EdenLive and the native stream receive the same source observations.
We keep each reader, camera program, seed and actuator outcome fixed
within a matched block. Before the earliest follow-up, all arms see
identical guide JPEGs. The renderer alone uses the projected bounds.
The decision rule reads displayed RGB. The projection code is selected
on panes and transferred unchanged to the new thermal layout.

\paragraph{Response time and late appearance.}
Within 4.5\,s of the first request, the video reader confirms
7 local, 4 uniform and 4 EdenLive decisions over eight
matched cases per renderer. These counts
require the eventual native task endpoint. At the aligned late frame,
the automatic rule and both masked AI readers agree on
16 of 16 cooling trials and
32 of 32 pane trials across all evaluated
configurations. We use the mask-blind labels for the task-and-inspection
comparison. The aligned readout quantifies the other late frames.

\section{Mask support, peak weight and pose}
\label{sec:mask-shape138}
\paragraph{Identical pane branches.}
Four paired cases share the same mask origin, projected objects, arrived
source frames, anchor, prompt, noise seed and two-step checkpoint until
the first follow-up. The original ellipse and the small rectangle share
both peak and arithmetic-mean weight. The full rectangles share the same
spatial support and differ by peak. Both pose policies have the same
initial profile. The camera path displaces the panes by approximately
40 percent of their initial width. The tracked control updates the
rectangles in the simulator's viewport on arrival.

\paragraph{Support and peak.}
The ellipse and its mean-matched rectangle each pass 1
joint trial. At the same peak, full rectangular support yields
4 joint passes. Raising the peak at full support preserves
the 4 masked outcomes and increases aligned passes from
3 to 4. Fixed and current-pose masks tie on this path.

\paragraph{Independent visual checks.}
Two AI readers masked to method compare the cue and inspection frames with pose-matched guides in 32 pane and 16 thermal trials. The automatic reader thresholds luminance contrast on each pane and glowing area on each flange. We record disagreements per frame. Background drift measures normalized luminance change outside both projections with the initial camera fixed.

\onecolumn
\noindent\begin{minipage}{\textwidth}
\captionsetup{hypcap=false}
\noindent\textbf{Appearance changes under matched requests}\par\medskip
\centering\small
\setlength{\tabcolsep}{3.7pt}
\begin{tabular}{lrrrrrrrrr}\toprule
Video & Applied $\uparrow$ & Held $\uparrow$ & Wrong $\downarrow$ & Abstain $\downarrow$ &
FPS $\uparrow$ & Age $\downarrow$ & Confirm $\downarrow$ & Contrast $\uparrow$ & Masked $\uparrow$\\\midrule
Native RGB & 2 & 2 & 0 & 0 & 23.97 & 0.87 & 3.38 & 4 & 4 \\
Object-local & \textbf{2} & \underline{1} & \textbf{0} & \underline{1} & \textbf{24.02} & \underline{1.50} & \underline{4.02} & \textbf{3} & \textbf{0} \\
Uniform & \underline{0} & 0 & \textbf{0} & 4 & \textbf{24.02} & 1.53 & --- & \underline{0} & \textbf{0} \\
Displaced mask & \underline{0} & 0 & \textbf{0} & 4 & \underline{24.00} & 1.51 & --- & \underline{0} & --- \\
Causal & \underline{0} & \underline{1} & \underline{1} & 2 & 23.99 & 1.61 & 4.22 & \underline{0} & \textbf{0} \\
EdenLive & \underline{0} & \textbf{2} & 2 & \textbf{0} & 23.95 & \textbf{1.31} & \textbf{3.87} & \underline{0} & \textbf{0} \\
\bottomrule\end{tabular}

\captionof{table}{Matched opacity-change trials with two applied requests and two
withheld requests per profile. Age and confirmation are in seconds.
Contrast requires native completion and at least 16 correct readings out
of 18 late frames. Masked requires native completion and independent
agreement on both pane states at inspection. Readers agree on
39 of 40 early and late frame judgments in the main paired cohort.}
\label{tab:opacity-transfer138}

\par\medskip
\centering\small
\begin{tabular}{lrrrrrrr}\toprule
Profile & Applied $\uparrow$ & Held $\uparrow$ & Abstain $\downarrow$ & FPS $\uparrow$ &
Age (s) $\downarrow$ & Confirm (s) $\downarrow$ & Masked $\uparrow$\\\midrule
Native RGB & 2 & 2 & 0 & 23.98 & 0.90 & 3.41 & 4 \\
Fixed projection & \textbf{2} & \textbf{2} & \textbf{0} & \underline{23.97} & \textbf{1.55} & \textbf{4.08} & \textbf{4} \\
Current projection & \textbf{2} & \textbf{2} & \textbf{0} & \textbf{23.98} & \underline{1.63} & \underline{4.15} & \textbf{4} \\
\bottomrule\end{tabular}

\captionof{table}{The initial mask and the pose-updated mask, with the same
checkpoint and two-step budget. Each profile has four trials and two
requests of each disposition. Masked combines correct follow-up and late
agreement with the guide.}

\par\medskip
\centering\small
\begin{tabular}{lrrrrrrr}\toprule
Profile & Applied $\uparrow$ & Held $\uparrow$ & Abstain $\downarrow$ & FPS $\uparrow$ &
Age (s) $\downarrow$ & Confirm (s) $\downarrow$ & Masked $\uparrow$\\\midrule
Native RGB & 2 & 2 & 0 & 23.98 & 0.88 & 3.43 & 4 \\
Causal, one step & \textbf{2} & \textbf{2} & \textbf{0} & \textbf{24.01} & \underline{1.35} & \underline{3.90} & \textbf{4} \\
Causal, two steps & \textbf{2} & \underline{1} & \underline{1} & \underline{24.00} & 1.54 & 4.11 & \underline{3} \\
EdenLive & \textbf{2} & \textbf{2} & \textbf{0} & 23.97 & \textbf{1.30} & \textbf{3.85} & \textbf{4} \\
\bottomrule\end{tabular}

\captionof{table}{Braking and retry on four trials per profile with matched
source timing and pose. The masked outcome requires a successful native
intervention and both inspection-time position and identity judgments.}

\par\medskip
\centering\small
\begin{tabular}{lrrrrrrr}\toprule
Renderer & Task $\uparrow$ & Masked $\uparrow$ & Aligned $\uparrow$ & FPS $\uparrow$ &
Age (s) $\downarrow$ & P95 (s) $\downarrow$ & Drift $\downarrow$\\\midrule
\multicolumn{8}{l}{\textit{Thermal layout}}\\
Native RGB & 4 & 4 & 4 & 23.95 & 0.88 & 0.90 & 0.00 \\
Projected local & \textbf{4} & \textbf{4} & \textbf{4} & \underline{24.01} & \underline{1.52} & \underline{1.53} & 1.69 \\
Uniform & \underline{3} & \underline{3} & \underline{3} & 24.00 & 1.53 & 1.55 & \underline{0.60} \\
EdenLive & 2 & 0 & 0 & \textbf{24.02} & \textbf{1.28} & \textbf{1.30} & \textbf{0.21} \\
\midrule
\multicolumn{8}{l}{\textit{Frosted panes}}\\
Native RGB & 4 & 4 & 4 & 23.98 & 0.90 & 0.91 & 0.00 \\
Projected local & \textbf{4} & \textbf{4} & \textbf{4} & \textbf{23.98} & 1.63 & 1.65 & 0.57 \\
Uniform & \underline{2} & \underline{0} & \underline{0} & \underline{23.97} & \underline{1.51} & \underline{1.53} & \underline{0.35} \\
EdenLive & \underline{2} & \underline{0} & \underline{0} & 23.93 & \textbf{1.29} & \textbf{1.31} & \textbf{0.16} \\
\bottomrule\end{tabular}

\captionof{table}{Four hidden requests per layout and profile. Task requires a
correct follow-up and the native endpoint. Masked also requires both late
appearance readers to agree. Aligned also requires a qualification in at
least 16 of 18 frames using pose-aligned object regions. Drift is the
median background luminance change in percent of the output range before
the request. Age and P95 summarize publication-to-display time.}
\label{tab:shared-projection138}

\par\medskip

\centering\small
\begin{tabular}{lrrrrr}\toprule
Mask & Mean & Peak & Task $\uparrow$ & Masked $\uparrow$ & Aligned $\uparrow$\\\midrule
Ellipse, initial & 0.085 & 0.68 & \textbf{4} & \underline{1} & 1 \\
Rectangle, matched mean & 0.085 & 0.68 & \textbf{4} & \underline{1} & 1 \\
Rectangle, matched peak & 0.193 & 0.68 & \textbf{4} & \textbf{4} & \underline{3} \\
Rectangle, full strength & 0.233 & 0.82 & \textbf{4} & \textbf{4} & \textbf{4} \\
Rectangle, current pose & 0.233 & 0.82 & \textbf{4} & \textbf{4} & \textbf{4} \\
\bottomrule\end{tabular}

\captionof{table}{Pane shape and support controls on the same trajectories. Mean
and Peak describe the applied mask. Outcome definitions follow
Table~\ref{tab:shared-projection138}.}
\label{tab:mask-shape138}

\end{minipage}\par
\clearpage
\noindent\begin{minipage}{\textwidth}
\section{Two players acting in a shared scene}
\label{sec:port}
\captionsetup{hypcap=false}
\noindent
A single program advances both players and the environment. Each camera has its own coarse RGB stream and initial image refined by MiniMax H3 Image. Across the two runs of each game we fix the image, prompt and seed for each camera. The three-step student renders the recorded streams independently at 24 frames per second of video.
\par\smallskip\centering
\includegraphics[page=5,width=.936\linewidth]{figures/supplementary-plates.pdf}
\captionof{figure}{\textbf{Two drivers at a cargo terminal.}
In the first two rows the red coupe strikes the center of a stack of ten crates at 2.20~s. Both views show the emerging gap. In the last row the lead driver takes the left lane. The pursuit camera follows the same path in both runs. The cars follow prescribed paths while MuJoCo resolves the crate contacts at 480~Hz.}
\label{fig:terminal}
\par\medskip
\includegraphics[page=6,width=.936\linewidth]{figures/supplementary-plates.pdf}
\captionof{figure}{\textbf{Coordinating a drawbridge crossing.}
The bridge operator raises both leaves and the pilot crosses. The last row shows the alternative in which the bridge stays down and the pilot brakes. Both commands change together. A moving displacement excites waves on a damped height field. The shader adds the white wake.}
\label{fig:drawbridge}
\end{minipage}\par
\clearpage
\noindent\begin{minipage}{\textwidth}
\section{Contact and deformation under matched controls}
\label{sec:port-contact}
\captionsetup{hypcap=false}
\noindent
We change one simulator parameter in each pair. The two runs use the same camera path, text, initial path-traced frame and noise seed. The top row shows the shaded guide for the middle row. The bottom row uses the alternate guide. All four figures in these two sections show selected offline replays with 121 frames per view.
\par\smallskip\centering
\includegraphics[page=7,width=.936\linewidth]{figures/supplementary-plates.pdf}
\captionof{figure}{\textbf{A longer reach tips the top plate.}
A parallel gripper lifts the cube through frictional contact. With 74~cm of lateral travel the cube loads the edge and falls along with the top plate and one support. With 65~cm of travel it rests on the tower. The fingers follow prescribed paths and MuJoCo integrates the free bodies at 960~Hz.}
\label{fig:grasp}
\par\medskip
\includegraphics[page=8,width=.936\linewidth]{figures/supplementary-plates.pdf}
\captionof{figure}{\textbf{A softer membrane deflects farther.}
The ball and membrane share a compliant contact force. Increasing the linear stiffness of a single radial mode from 64 to 310~N/m reduces peak simulated deflection from 26 to 11~cm. In the lower row the ball rebounds sooner. Playback is slowed by a factor of 2.5. The deflections come from the simulator.}
\label{fig:rebound}
\end{minipage}\par
\twocolumn

\supplementpart{Public benchmarks and renderer comparisons}

\section{Information boundaries and reproducibility}
There are three distinct experimental settings. The strict predictive setting
uses original benchmark $I_0$ and instructions only. No future simulator video,
H3 image, answer or evaluation annotation is passed to its generator. The
conditional rendering setting supplies a complete simulated coarse-RGB future
and isolates errors in its neural depiction. The live setting receives successive
coarse observations as they arrive; its future actions are selected after model
readiness. These settings have different information and timing boundaries and
are never combined into one claimed predictive score.

We use the released WorldModelBench evaluator and VILA judge. All eight raw question answers
are retained. The original instruction parser and absence-of-violation parser
are unchanged. The default sampled judge policy is retained, using the same
recorded source-ID-derived Torch seed across methods. Two unused FP8 architecture
registrations are disabled only for import compatibility; the selected model
forward and weights are unchanged.

Every complete method uses 350 original inputs, generation seed 42 and 121 evaluated
frames at 24 FPS. LongLive2 uses the released checkpoint and upstream implementation.
Its model card describes
text-to-video weights; we use the original image-clamping path as an explicitly
zero-shot I2V adaptation. Native 125-frame samples are retained alongside the
121-frame evaluated prefix. The runtime constructs the model from its official
configuration and strictly loads all published parameters. Where FlashAttention
is unavailable, PyTorch SDPA implements the same variable-key-length, scale,
causal and local-window semantics. CPU comparison with manual softmax has maximum
error $4.44\times10^{-16}$ in float 64. This functional check does not certify
identical kernel performance to a released benchmark configuration.

\begin{table*}[t]\centering\small
\begin{tabular}{lrrrrrr}\toprule
Domain & Clay $\uparrow$ & Layout $\uparrow$ & CSVR $\uparrow$ & Pretrained LTX $\uparrow$ & LongLive 2 $\uparrow$ & Frozen $I_0$ $\uparrow$\\\midrule
animation & 8.90 & \textbf{9.02} & 8.46 & 8.88 & \underline{8.94} & 8.30\\
autonomous vehicle & \underline{8.70} & 8.26 & \textbf{8.86} & 8.62 & 7.64 & 9.14\\
human & \textbf{8.12} & \underline{7.94} & 7.72 & 7.84 & 7.78 & 8.30\\
industrial & 9.22 & \textbf{9.44} & 8.88 & \underline{9.24} & 9.08 & 8.88\\
natural & \textbf{9.68} & \underline{9.62} & 9.26 & \textbf{9.68} & 9.42 & 9.16\\
robotics & \underline{8.86} & \underline{8.86} & 7.96 & \textbf{9.02} & 8.26 & 9.20\\
video games & \textbf{8.86} & 8.58 & \underline{8.80} & 8.76 & 8.20 & 9.26\\
\bottomrule\end{tabular}
\caption{Original WorldModelBench domains, 50 inputs each. A value is a full
domain mean out of ten; a fraction denotes scored coverage and is not a score.
Frozen $I_0$ is a non-neural evaluation control. Emphasis compares the neural methods within each domain row; the frozen-image diagnostic is excluded. Domains are not ranked against one another.}
\end{table*}

Input-bootstrap intervals use 5,000 resamples of 350 inputs at one fixed generation
seed. Each statistic receives an independent deterministic seed derived from its
scope and method identities, so completing another method does not change an
already-complete comparison. These intervals do not estimate generation-seed
variation. Domain subsets with fewer than 50 scores are reported by coverage,
without a domain ranking. A frozen-image negative control repeats one encoded
frame, and every one of its 121 decoded RGB frames is byte-identical within each
clip. It has no learned video generator and receives the same official judge.

The WMLE evaluation covers 40 tasks,
four seeds 42--45 and four model profiles, totaling 640 requests. The unmodified
generation controller freezes its original inputs and required evaluation-side
annotations. The original root evaluator gates physics extraction at consistency
$C\geq0.8$. P3 and P14 retain the upstream calibration warning; results for all 40
tasks are qualified, with the 38-task scope reported separately. Missing media, input errors and runtime failures remain missing/error records, rather than
being converted to observed physical zeros. Intervals resample tasks while
retaining all four seeds within a task.
\begin{table*}[t]\centering\small\setlength{\tabcolsep}{3.5pt}
\begin{tabular}{lrrrrrrrr}\toprule
Scope and method & Recorded & Errors & $C$ $\uparrow$ & Gate pass & Physics attempted & $P_{\rm gate}$ $\uparrow$ & Cov.\% $\uparrow$ & Complete $S$ $\uparrow$\\\midrule
40 tasks: Clay empty guide & 160 & 22 & 0.775 & 95 & 95 & 0.353 & 50.4 & $[27.9,41.6]$\\
40 tasks: Layout empty guide & 160 & 16 & 0.745 & 92 & 92 & 0.365 & 46.2 & $[27.9,37.9]$\\
40 tasks: CSVR, repeated $I_0$ & 160 & 9 & 0.656 & 76 & 76 & 0.300 & 31.8 & $[21.4,27.0]$\\
40 tasks: Pretrained LTX & 160 & 9 & 0.751 & 101 & 101 & 0.356 & 41.4 & $[29.7,35.4]$\\
38 tasks: Clay empty guide & 152 & 20 & 0.791 & 94 & 94 & 0.357 & 52.7 & $[29.1,42.2]$\\
38 tasks: Layout empty guide & 152 & 16 & 0.758 & 89 & 89 & 0.377 & 48.9 & $[28.9,39.5]$\\
38 tasks: CSVR, repeated $I_0$ & 152 & 9 & 0.663 & 74 & 74 & 0.309 & 33.6 & $[22.1,28.0]$\\
38 tasks: Pretrained LTX & 152 & 9 & 0.772 & 99 & 99 & 0.364 & 43.7 & $[31.0,36.9]$\\
\bottomrule\end{tabular}
\caption{Official WMLE controller records. The 40-task scope includes tasks P3 and P14, which await upstream calibration. Recorded gives completed evaluation attempts; Errors counts missing scores caused by execution failures or malformed judge replies. Consistency-gate rejection is an observed outcome. Consistency $C$, conditional physics $P$ and measurement coverage are averaged over valid records. The $P_{\rm gate}$ column retains the official zero contribution for defined but unmeasurable metrics. The final column bounds the mean score over all planned requests by allowing missing values to range from 0 to 1 before conversion to the 100-point scale. These are missing-value bounds rather than bootstrap confidence intervals. Missing-value score bounds and nonidentical valid subsets are not ranked; attempt and gate-pass counts are accounting fields.}
\end{table*}

\paragraph{Post-hoc format-only follow-up.}
Two unchanged-settings pilots reproduce the original malformed judge replies,
recovering no scores. A separately labeled punctuation-only compatibility audit
preserves every original key and scalar token and reproduces all 584 previously
valid gate decisions. It recovers 24 of the 56 errored observability gates,
leaving 32 ambiguous or unknown. Each recovered gate then receives fresh
unchanged native physical extraction on the original video and annotations.
Seventeen obtain measurement coverage; seven have no scoreable evidence and
retain the official defined-zero policy. The compatibility variant therefore
has 608 valid scores and 32 unknown, while the original primary set of 584 valid records and 56 errors
and reported bounds remain unchanged. A CPU check verifies all 640 original
raw responses, 24 fresh extraction records and all scope/profile bounds.
Gate recovery alone is not a physical pass. These post-hoc results and their
raw audit/execution records are distinct from the primary official protocol.

The frozen control scores 8.891 out of 10: instruction following contributes 1.929 out of 3, physics contributes 5.000 out of 5, and common-sense quality contributes 1.963 out of 2, despite having no temporal RGB change in any clip. A CPU diagnostic
samples 11 decoded frames at half-second intervals and resizes each to
$224\times128$ before computing mean absolute RGB change and Farneback flow.
Its 2,100 clips include all five neural suites and this control. Motion can arise
from camera movement, object movement or flicker; these measurements are not
physical accuracy, semantic action success or a threshold-based ranking. Tiny
flow estimates on identical images are numerical artifacts, not measured motion.
\begin{table}[t]\centering\small\setlength{\tabcolsep}{3pt}
\begin{tabular}{lrrr}\toprule
Method & Clips & RGB change & Flow (px)\\\midrule
LongLive 2, zero-shot I2V & 350 & 0.06892 & 3.0781\\
Clay empty guide & 350 & 0.04402 & 2.2438\\
Frozen $I_0$ control & 350 & 0.00000 & 0.0009\\
Layout empty guide & 350 & 0.03446 & 1.4567\\
Pretrained LTX & 350 & 0.04071 & 1.8630\\
CSVR, repeated $I_0$ & 350 & 0.01618 & 0.5276\\
\bottomrule\end{tabular}
\caption{Medians of per-video mean screen-change diagnostics. RGB differences
are divided by 255; flow is at the $224\times128$ measurement canvas per 0.5 s.
Neither column estimates physical accuracy or action success. These motion diagnostics have no preferred direction, so directional arrows and best/second rankings are inapplicable.}
\end{table}

\subsection{Frozen automatic routing experiment}
The compiler/executor policy was frozen before the new routed scores were
observed. Greedy compilation uses a 3,500-token limit, original $I_0$ pixels
and exact instructions, without benchmark annotations, H3 editing or reference
future. The source executor normalizes XML grammar and runs MuJoCo at 240 Hz,
then records native 24 FPS controls. Successful execution does not certify
scene reconstruction, physical parameters or neural contact fidelity.
All 390 compilation outcomes and failures are retained. WMB has 71 executable
sources and 279 static fallbacks; WMLE has three executable sources and 37
fallbacks. During compiler development we inspected seven WMB
images and WMLE tasks P2, P8 and P12. Table~\ref{tab:wmb74} includes
all 350 images. Table~\ref{tab:wmb112-splits} also reports the automatic
routing comparison on the 343 images outside the development set.
The policy was fixed before scoring.

The matched baseline replaces only the predicted guide with repeated $I_0$.
Both configurations use three steps, reference priority $(4,4,1)$, target
window five, two sinks, one left decoder chunk and no right lookahead. WMB uses
seed 42; WMLE uses seeds 42--45. Decoder seeds are $42+k$ for chunk $k$.
When a routed source falls back to repeated $I_0$, the generator requests are
identical and share one actual output. Thus 1,020 evaluated rows represent
593 unique neural calls and 427 aliases, rather than 1,020 independent samples.
All generations pass full decoding; all 700 WMB scores and 320 WMLE attempt
records are retained. The four first executable WMB outputs were selected by
fixed source order for actual frame review: they exhibit missed advance,
incorrect leaf uncovering, a poor lane-change camera and an empty road source.
These observations motivate better construction rather than certify physics.
\begin{table}[t]\centering\small\setlength{\tabcolsep}{3pt}
\begin{tabular}{lrrr}\toprule
WMB scope & Pairs & $\Delta$ /10 $\uparrow$ & Input CI $_{95}$\\\midrule
animation & 50 & -0.080 & $[-0.320,0.100]$\\
autonomous vehicle & 50 & -0.400 & $[-0.660,-0.200]$\\
human & 50 & -0.160 & $[-0.480,0.040]$\\
industrial & 50 & 0.080 & $[0.000,0.200]$\\
natural & 50 & -0.020 & $[-0.060,0.000]$\\
robotics & 50 & -0.060 & $[-0.280,0.140]$\\
video games & 50 & -0.120 & $[-0.420,0.120]$\\
Executable source & 71 & -0.535 & $[-0.930,-0.169]$\\
Static fallback & 279 & 0.000 & $[0.000,0.000]$\\
\bottomrule\end{tabular}
\caption{Routed minus matched-static WMB scores. All 279 fallback pairs share
one byte-identical generation and the same judge scores. Intervals resample
source IDs at generation seed 42; source-route subsets are post-compilation
descriptions, not randomized task groups. Rows describe distinct domains or post-compilation subsets and are not ranked against one another.}
\label{tab:routed-domains48}\end{table}

Across all 40 WMLE tasks, each method has 154 valid records and six errors out
of 160 attempts. Routed versus matched-static consistency is 0.477 versus
0.484, with 45 versus 47 gate passes. Measurement coverage is 21.1\% versus 21.8\%.
The all 40-qualified score ranges are $[14.991,18.741]$ and $[14.752,18.502]$.
Excluding P3 and P14 leaves 148 valid records and four errors per method out of 152;
the respective ranges are $[15.628,18.260]$ and $[15.376,18.008]$.
They are unknown-value bounds, not confidence intervals. We reprocessed all 700 eight-answer WMB responses and checked all 320 WMLE records, routing and reuse counts, domain means and paired bootstrap intervals.

\section{Completed external comparisons}
\subsection{Predictive WorldModelBench suites}
\begin{table}[t]
\centering\small
\caption{Cold process on one H800. We time launch through file validation on the first three WorldModelBench inputs. Each clip has 121 frames at $960\times544$. FPS divides 363 frames by total elapsed time.}
\label{tab:wmb-cold-runtime80}
\setlength{\tabcolsep}{3pt}
\begin{tabular}{lrr}
\toprule
Method & Latency (s) $\downarrow$ & Clip FPS $\uparrow$\\
\midrule
LongLive 2.0 5B & 131.377 $\pm$ 7.031 & 0.921 \\
LTX-2.5 (8 steps) & 60.164 $\pm$ 1.167 & 2.011 \\
EdenLive 5B & \win{30.612} $\pm$ 0.994 & \win{3.953} \\
Self Forcing 1.3B & 87.997 $\pm$ 3.031 & 1.375 \\
CSVR, repeated $I_0$ & 60.392 $\pm$ 11.382 & 2.004 \\
Clay, empty guide & \underline{59.879} $\pm$ 0.394 & \underline{2.021} \\
Layout, empty guide & 63.993 $\pm$ 7.604 & 1.891 \\
\bottomrule
\end{tabular}
\end{table}

\begin{table*}[t]
\centering
\caption{WorldModelBench with the same 350 official initial images and instructions, seed 42, 121 frames, 24 FPS, and $960\times544$ resolution. EdenLive and CSVR use four steps and repeated-initial-image RGB proxies. Self Forcing uses its four-step EMA checkpoint with an explicit resolution, sequence-length, and frame-rate port of official I2V inference; no future guide is supplied. LongLive uses a zero-shot initial-image adaptation. The frozen image is a diagnostic control. Physics and common sense sum five and two binary criteria, respectively. Intervals use 5,000 input bootstrap resamples at one generation seed. Bold and underline denote the highest and second-highest reported neural-method scores within each metric; tied values share emphasis. The frozen-image diagnostic is excluded from this ranking.}
\label{tab:wmb-predictive-sf-full}
\small
\setlength{\tabcolsep}{3pt}
\begin{tabular}{lrrrrr}
\toprule
Method & Instruction $\uparrow$ & Physics $\uparrow$ & Common sense $\uparrow$ & Total $\uparrow$ & 95\% CI\\
\midrule
LongLive 2.0 5B & 2.103 & 4.706 & 1.666 & 8.474 & [8.311, 8.634]\\
LTX-2.5 (8 steps) & \textbf{2.354} & 4.723 & 1.786 & \underline{8.863} & [8.703, 9.011]\\
EdenLive 5B & 1.717 & \textbf{5.000} & \textbf{1.949} & 8.666 & [8.551, 8.780]\\
Self Forcing 1.3B & 2.266 & 4.303 & 1.594 & 8.163 & [7.974, 8.349]\\
CSVR & 1.994 & \underline{4.826} & 1.743 & 8.563 & [8.411, 8.714]\\
Ours, empty clay guide & 2.266 & 4.794 & \underline{1.846} & \textbf{8.906} & [8.769, 9.037]\\
Ours, empty layout guide & \underline{2.334} & 4.720 & 1.763 & 8.817 & [8.660, 8.969]\\
\midrule
Frozen initial image & 1.929 & 5.000 & 1.963 & 8.891 & [8.777, 9.006]\\
\bottomrule
\end{tabular}
\end{table*}

The added EdenLive evaluation completes all 350 original WorldModelBench
inputs and their 2,800 official questions. The same fixed VILA evaluator,
question wording, instruction parser and generation configuration are used
as in the original comparison. Every generated video independently decodes
to 121 frames at 24 FPS and $960\times544$, with expected timestamps and
verified output hashes. EdenLive receives each original initial image and
exact instruction. A static RGB control repeats that initial observation;
no future simulation, future frame or physical annotation is supplied.
The four-step CSVR student uses the same repeated-image guide.

EdenLive's total is 8.666, comprising instruction 1.717, physics 5.000 and
common-sense quality 1.949. CSVR scores 8.563. Resampling the same 350
inputs 5,000 times gives a student-minus-Eden mean difference of $-0.103$
and 95\% interval $[-0.251,0.040]$. This interval measures variation over
inputs at generation seed 42, rather than multiple-generation seed variation.
Backbone capacity, training, encoders and samplers differ. A complete future
reference is absent from both of these predictive runs, in contrast to the
conditional shared-world comparisons. The frozen-image control's score of
8.891 further motivates evaluating visible action and motion alongside
absence-of-violation judgments.

The initial Eden wrapper produced latents but failed on an output-container
API mismatch before an encoded video was completed. That failed launch is
preserved. A separately frozen software correction repairs the container
access, and all 350 completed videos use the corrected wrapper. No failed
launch is counted as a completed video.

\paragraph{Self Forcing predictive evaluation.}
The additional Self Forcing suite completes all 350 new videos and their
2,800 official questions, with zero missing or failed evaluations.
An independent full-decode pass checks all 42,350 frames and timestamps.
The official four-step EMA checkpoint uses its I2V initial-latent path with
our explicitly recorded 121-frame, 24 FPS and $960\times544$ port. Its native
released writer uses 16 FPS and $832\times480$; the port retains the original
initial image, instruction, generation seed and no-future-information policy.
The evaluated CLI returns decoded RGB after its full latent rollout; this
entry-point behavior does not characterize other official GUI or codec paths.

Self Forcing scores 8.163, comprising instruction 2.266, physics 4.303 and
common-sense criteria 1.594. Its 95\% input-bootstrap total interval is
$[7.974,8.349]$. CSVR minus Self Forcing is 0.400 with paired 95\% interval
$[0.203,0.600]$. The compared backbones have different capacities and training.
The initial environment lacked FlashAttention. For all 350 evaluated
videos we used the official scaled dot-product attention helper for
unpadded cross-attention. Each input contributes one generated video,
with no retries based on output quality.

\subsection{Released Matrix-Game renderer on our collision scene}
We additionally run the released Matrix-Game racing checkpoint on our original
intersection mechanism. The checkpoint, release manifest, tokenizer, text
encoder and VAE payloads pass their complete release hashes. The native
quality profile uses two denoising steps, the Wan VAE, native transformer
runtime and its first-frame sink policy. The input is our own reference
video, H3 appearance anchor and scene-specific prompt; seed 42 and the
233-frame, 24 FPS timebase match the student. The model's native preprocessing
centre-crops and resizes incoming frames to $864\times480$. This is a
scene-specific checkpoint transfer probe, not a claim of matched training
or a general-purpose renderer.

The completed output passes full frame-count, timestamp and hash checks.
First CPU-decoded RGB becomes available 61.45 seconds after cold parent
launch, or 0.36 seconds after native model readiness. Parent launch to
complete native file takes 84.91 seconds. After five initial chunks, native
CPU-decoded throughput is 10.51 FPS. This entry returns one frame initially
and four per subsequent chunk; its warm-up boundary differs from that of CSVR. The native \emph{push} call copies decoded tensors to CPU before
returning, so these timestamps include that copy. We measure the availability of CPU-decoded RGB. This timing includes the transfer to host memory.

The retained inspection frames preserve the city, red vehicle and changing
cockpit viewpoint, while vehicle and cockpit details are resynthesized.
Contact and persistent-consequence success has not been quantified for this
single transfer clip. We installed a missing text-normalization dependency
after an initial launch stopped before model loading. The completed run
uses the original checkpoint, inputs, sampler and model code.

\subsection{Released real-time Matrix-Game configuration}
\begin{table*}[t]
\centering
\small
\begin{tabular}{lcllrrrr}
\toprule
Official profile & Steps & Codec & DiT runtime & First CPU RGB (s) $\downarrow$ & Full file (s) $\downarrow$ & Warm CPU FPS $\uparrow$ & Peak (MiB) $\downarrow$\\
\midrule
Quality & 2 & WanVAE & Native & \textbf{61.453} & \underline{84.910} & \underline{10.507} & \underline{22745}\\
Realtime & 1 & TAEHV & Ring/fused & \underline{62.315} & \textbf{72.770} & \textbf{26.490} & \textbf{21307}\\
\bottomrule
\end{tabular}
\caption{Matrix-Game native operating points on one H800 per call. Both process the same authored collision guide, initial image, prompt and seed at native $864\times480$, 233 frames and 24 FPS. Each row is one actual cold call. First RGB includes device-to-host transfer; frame zero reconstructs the supplied sink. Realtime reaches its first generated future RGB at 62.480 seconds from process launch, or 0.318 seconds after stream initialization and native graph priming. Warm CPU FPS uses push-completion intervals after five initial chunks, before final file completion; it is neither browser throughput nor semantic action latency. The codec, denoising step count and floating-point reduction path differ between rows, so this is an operating-point comparison rather than an isolated exact-math optimization. The released racing checkpoint is used out of domain without retraining. Emphasis compares these two complete native operating points on the same input; it does not isolate any individual optimization.}
\label{tab:matrix-native-operating-points74}
\end{table*}

We also run the official real-time preset with one denoising step, TAEHV,
ring/fused transformer execution and native VAE CUDA graphs on one H800.
The same collision reference, appearance image, prompt and seed produce
233 valid frames at native $864\times480$ and 24 FPS. The measured CPU-decoded
warm rate after five chunks is 26.49 FPS. Native stream initialization and
graph priming finish 62.16 seconds after parent launch. The first frame,
which reconstructs the appearance sink, is available at 62.32 seconds;
the first generated four-frame continuation is available at 62.48 seconds,
or 0.32 seconds after stream readiness. Full native file completion takes
72.77 seconds. These are one offline call's native API boundaries, rather
than live action-to-browser measurements.

The quality preset likewise reconstructs frame zero before generating the
continuation. Both presets differ in codec, step count and floating-point
reduction order. Their runtime difference therefore evaluates complete
released operating points. It does not isolate the proposed PSE module or
provide a matched-resolution speed ranking against LTX. Actual sampled
frames preserve the red vehicle and evolving cockpit view, with local
steering-wheel and vehicle-face geometry changes; collision success has not
been independently quantified for these two transfer clips.

\subsection{Visible consequences in matched videos}
\begin{table*}[t]
\centering\small\setlength{\tabcolsep}{3pt}
\begin{tabular}{llrrrrrr}
\toprule
Split & Renderer & Timing $\uparrow$ & Order $\uparrow$ & Contact $\uparrow$ & Identity $\uparrow$ & Persistence $\uparrow$ & Appearance $\uparrow$\\
\midrule
All & EdenLive 5B/4 & \textbf{6/9 (3)} & \underline{6/8 (4)} & \underline{6/8 (4)} & 5/11 (1) & \textbf{6/9 (3)} & \textbf{9/12 (0)}\\
All & Student 22B/3 & \underline{5/9 (3)} & \textbf{7/9 (3)} & \textbf{7/9 (3)} & \textbf{8/11 (1)} & \textbf{6/9 (3)} & 1/12 (0)\\
All & Teacher 22B/8 & 4/9 (3) & 5/9 (3) & \textbf{7/8 (4)} & \underline{7/10 (2)} & \underline{3/9 (3)} & \underline{7/12 (0)}\\
\midrule
Act & EdenLive 5B/4 & \underline{0/3 (3)} & 0/2 (4) & 0/2 (4) & \underline{0/5 (1)} & \underline{0/3 (3)} & \textbf{4/6 (0)}\\
Act & Student 22B/3 & \underline{0/3 (3)} & \underline{2/3 (3)} & \underline{2/3 (3)} & \textbf{4/6 (0)} & \textbf{1/3 (3)} & \underline{0/6 (0)}\\
Act & Teacher 22B/8 & \textbf{2/3 (3)} & \textbf{3/3 (3)} & \textbf{3/3 (3)} & \textbf{4/4 (2)} & \textbf{1/3 (3)} & \textbf{4/6 (0)}\\
\midrule
Idle & EdenLive 5B/4 & \textbf{6/6 (0)} & \textbf{6/6 (0)} & \textbf{6/6 (0)} & \textbf{5/6 (0)} & \textbf{6/6 (0)} & \textbf{5/6 (0)}\\
Idle & Student 22B/3 & \underline{5/6 (0)} & \underline{5/6 (0)} & \underline{5/6 (0)} & \underline{4/5 (1)} & \underline{5/6 (0)} & 1/6 (0)\\
Idle & Teacher 22B/8 & 2/6 (0) & 2/6 (0) & 4/5 (1) & 3/6 (0) & 2/6 (0) & \underline{3/6 (0)}\\
\bottomrule
\end{tabular}
\caption{Visible outcomes in 36 matched videos. Each cell gives Yes
over the number of resolved judgments, followed by the number of
Uncertain judgments in parentheses. For example, 7/9 (3) represents
seven Yes, two No and three Uncertain. Each renderer has six action
and six idle clips. We rank by the Yes count at a fixed total of 12
for all clips and six for each branch, including uncertain cases in
these totals. One AI assistant scored all clips after prior exposure
to CSVR and one EdenLive pilot. The six criteria are reported separately.
Views of the same world are correlated.}
\label{tab:paired-quality74}
\end{table*}

\begin{figure*}[!tp]\centering
\includegraphics[width=\textwidth]{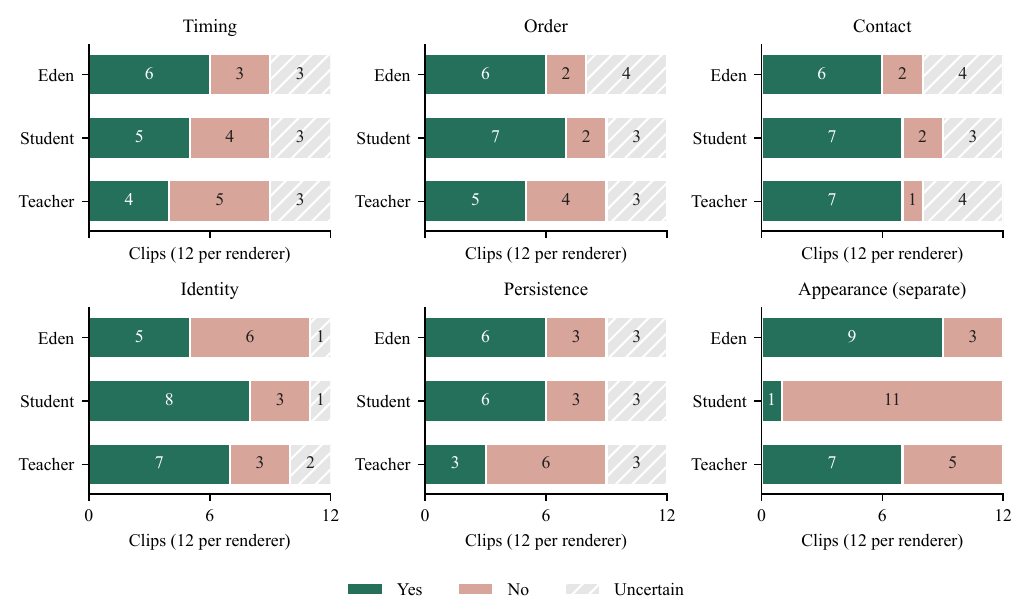}
\caption{AI-assisted assessment of visible outcomes. Each panel counts
12 clips per renderer and retains unresolved judgments. Appearance is
scored separately from the event. Table~\ref{tab:paired-quality74}
separates actions from the corresponding idle controls.}
\label{fig:paired-quality74}
\end{figure*}
We compare EdenLive, the teacher and the three-step student on three
worlds, each with two views and two action conditions. For every
matched request, all three methods receive the same appearance image,
full coarse RGB video, prompt and seed 42. All 36 clips have 233
frames at 24 FPS and $960\times544$ pixels. This comparison measures
how renderers use a complete guide. The predictive setting in
Table~\ref{tab:wmb74} supplies only the initial image and instruction.
The models differ in backbone, training, encoders, samplers and
negative prompts. Equal seeds need not produce the same noise across
models.

\paragraph{Assessment protocol.}
One AI assistant defined the criteria after inspecting the CSVR clips
and one EdenLive pilot, before inspecting the other 11 EdenLive clips.
The criteria cover event timing within eight source frames, event order,
contact response, identity and persistent consequences. Photographic
appearance is a separate judgment. The assistant inspected eight fixed
frames per output and consecutive frames around commands, contacts and
late states, with additional full-resolution frames as needed. We randomized
the order of methods within each request. Prior exposure limits blinding.
Before revealing the order, one identity rating changed from No to
Uncertain because a red pipe was already present in the initial image
and the fire obscured its white face.

\paragraph{Action and idle outcomes.}
EdenLive preserves all six idle states on timing, order, contact and
persistence. In the active clips, it sometimes adds hands or vehicles
and replaces the stream of suppressant with a rigid pipe. The teacher
shows a contact response in three active clips. In other views the
point of contact is hidden. Its idle clips sometimes introduce vehicles
or spray. The student preserves principal identities in eight of twelve
clips, while surface appearance can revert to the coarse guide late in
the sequence. The collision simulation displaces three of five barriers.
The driver's view hides the exterior of the vehicle, and the generated
cabin can obscure the barriers. We keep such cases unresolved when the
consequence cannot be seen. The six views share three simulations.

\subsection{Same-guide external trajectory comparison}
Five new EdenLive 5B calls use the same original P12 RGB guide, initial
image, prompt and seed labels 100--104 as the deployed LTX-2.5 checkpoint.
The released four-step renderer consumes its native 183-frame control
representation and produces 729 frames at 24 FPS and $960\times544$.
All five calls exit normally and independently pass full frame-count and
timestamp verification. No retry, shortened substitute or detector
adjustment enters this comparison. Equal seed labels specify matched
experimental cases; they do not imply identical noise tensors across
different model architectures.

\begin{table*}[t]
\centering\small\setlength{\tabcolsep}{6pt}
\begin{tabular}{lrrrrrr}
\toprule
Target seed & Eden red $\downarrow$ & Eden blue $\downarrow$ & Eden mean $\downarrow$ & CSVR red $\downarrow$ & CSVR blue $\downarrow$ & CSVR mean $\downarrow$\\
\midrule
100 & \underline{7.056} & \underline{6.726} & \underline{6.891} & \textbf{2.895} & \textbf{1.154} & \textbf{2.024} \\
101 & \underline{4.190} & \underline{4.240} & \underline{4.215} & \textbf{1.212} & \textbf{0.947} & \textbf{1.079} \\
102 & \underline{9.061} & \underline{8.652} & \underline{8.856} & \textbf{1.221} & \textbf{1.012} & \textbf{1.117} \\
103 & \underline{7.379} & \underline{6.980} & \underline{7.179} & \textbf{1.178} & \textbf{1.065} & \textbf{1.122} \\
104 & \underline{6.704} & \underline{6.613} & \underline{6.658} & \textbf{1.218} & \textbf{1.033} & \textbf{1.125} \\
\midrule
Mean $\pm$ SD & \underline{6.878 $\pm$ 1.754} & \underline{6.642 $\pm$ 1.576} & \underline{6.760 $\pm$ 1.664} & \textbf{1.545 $\pm$ 0.755} & \textbf{1.042 $\pm$ 0.076} & \textbf{1.293 $\pm$ 0.409} \\
\bottomrule
\end{tabular}
\caption{P12 pendulum tracking with a common 729-frame guide. Both renderers
yield a unique detection of each bob in every frame for all five seeds.
We compute centroid RMSE in pixels for each bob and average the two errors
within each seed. The final row reports the mean and sample standard
deviation across seeds. All five EdenLive runs completed at full length
despite memory allocation warnings.}
\label{tab:eden78perseed}
\end{table*}

Both methods provide a unique detection for every frame of each bob in
all five seeds. Their paired support therefore contains all 729 frames
per bob and passes the frozen 90\% coverage threshold. The original
initial-image-calibrated detector gives two-bob mean errors of
$6.760\pm1.664$ pixels for EdenLive and $1.293\pm0.409$ for the deployed
checkpoint; deviations are sample standard deviations over five seeds.
These supplied-guide measurements assess screen-space trajectory following
under different model capacities and native rendering components.

\begin{figure*}[!tp]\centering
\includegraphics[width=\textwidth]{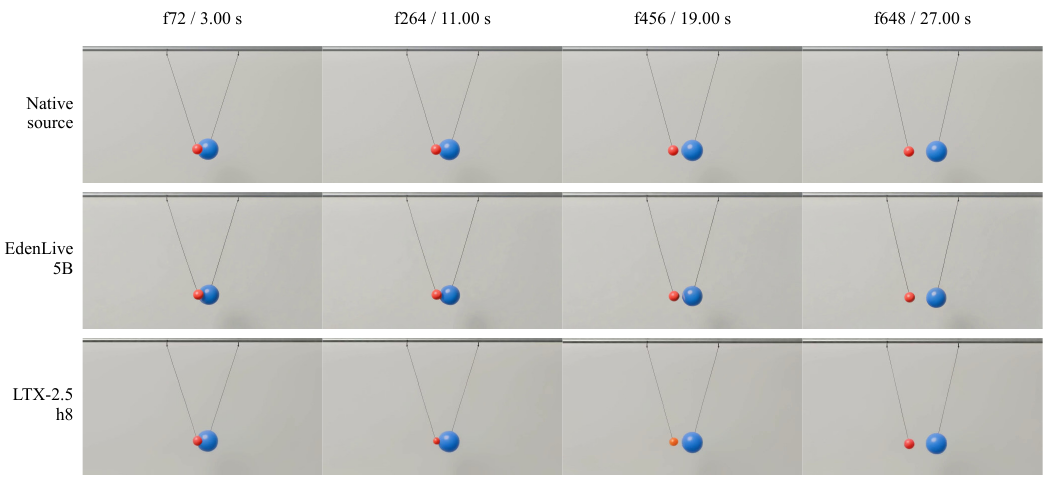}
\caption{Original source RGB, EdenLive and the deployed student at four
fixed source times from seed 100. The label h8 denotes the continued CSVR checkpoint. Panels preserve the complete original
frames. Fixed-time and first/late-cycle inspection confirms visible bobs
and rods; the student briefly shifts the small bob toward orange at
frame 456. Lower centroid error does not imply uniformly better appearance.}
\label{fig:eden78fixed}\end{figure*}

\subsection{Additional renderer comparisons}
The archived port and suppression comparisons share the coarse guide,
appearance anchor and scene text within each case. The full videos show
premature cargo motion, changes to peer identity, residual flame and
incomplete charring. Separate single-H800 runs provide the available timing
measurements. The EdenLive fire cold-start measurement is unavailable.

\section{Additional predictive WMLE baselines}
\label{sec:wmle74external}
\begin{table*}[t]
\centering\small\setlength{\tabcolsep}{3.5pt}
\begin{tabular}{lrrrrrr}
\toprule
Method & Scored & Unknown & Gate (\%) $\uparrow$ & Meas. (\%) $\uparrow$ & Observed mean $\uparrow$ & Unknown-value range $\uparrow$\\
\midrule
\multicolumn{7}{l}{\textit{40 tasks, 160 requests per method, including P3 and P14}}\\
\midrule
Clay, empty guide & 138 & 22 & 68.8 & 50.4 & 32.314 & $[27.870,41.620]$\\
Layout, empty guide & 144 & 16 & 63.9 & 46.2 & 30.980 & $[27.882,37.882]$\\
Pretrained LTX-2.5 & 151 & 9 & 66.9 & 41.4 & 31.522 & $[29.749,35.374]$\\
CSVR, repeated $I_0$ & 151 & 9 & 50.3 & 31.8 & 22.693 & $[21.417,27.042]$\\
EdenLive 5B & 159 & 1 & 22.0 & 18.9 & 13.421 & $[13.337,13.962]$\\
Self Forcing 1.3B & 159 & 1 & 30.2 & 15.7 & 14.390 & $[14.300,14.925]$\\
\midrule
\multicolumn{7}{l}{\textit{38 tasks excluding P3 and P14; 152 requests per method}}\\
\midrule
Clay, empty guide & 132 & 20 & 71.2 & 52.7 & 33.487 & $[29.081,42.239]$\\
Layout, empty guide & 136 & 16 & 65.4 & 48.9 & 32.344 & $[28.940,39.466]$\\
Pretrained LTX-2.5 & 143 & 9 & 69.2 & 43.7 & 32.967 & $[31.015,36.936]$\\
CSVR, repeated $I_0$ & 143 & 9 & 51.7 & 33.6 & 23.518 & $[22.126,28.047]$\\
EdenLive 5B & 151 & 1 & 23.2 & 19.9 & 13.963 & $[13.871,14.529]$\\
Self Forcing 1.3B & 151 & 1 & 31.8 & 16.6 & 14.949 & $[14.851,15.509]$\\
\bottomrule
\end{tabular}
\caption{WMLE on all tasks and on the calibrated subset. Gate and measurement rates use scored requests. Observed means use the 100-point scale. Bounds include every request by allowing each missing score to vary over the full range. Rows may cover different inputs.}
\label{tab:wmle74full}
\end{table*}

\paragraph{Matched prediction inputs.}
We add EdenLive 5B and Self Forcing 1.3B on the same 40 tasks and
four seeds 42--45 as the frozen initial-image predictive experiment.
All 320 new videos contain 121 frames at 24 FPS with native resolution
$960\times544$. Both methods receive the original initial image and
instruction, without H3 editing, future observations or evaluation annotations.
EdenLive uses its released four-step proxy-conditioned backend with the
initial RGB image repeated throughout the proxy stream; this is an
initial-image prediction setting. Self Forcing uses the explicit image-to-video
evaluation port of its released 1.3B checkpoint. Target seeds are reset for each
episode. The official measurement preparation function resizes only P3 and P14
scorer copies to $1344\times768$, preserving all frames and their timing;
this does not change the native generation resolution.

\paragraph{Official evaluation and retained unknowns.}
The additions use the unmodified root evaluator with the original consistency threshold 0.8,
24 sampled frames, maximum edge 640 and up to 3,072 judge tokens.
Input, instruction and required scoring-annotation hashes, sample names,
task implementations and recorded evaluator parameters match the original
requests. Annotations are exposed only to the scorer. We verified the checksum of the available Qwen3.6-27B judge. The saved model path alone cannot establish that earlier runs used identical weights.
Each added method has 159 valid scores and one unknown outcome.
EdenLive P2 at seed 45 retains an interrupted evaluator attempt;
Self Forcing P20 at seed 44 retains a malformed JSON response.
Neither request is retried or repaired. Consequently, the original 640
requests with 584 valid scores and 56 errors, together with the new 320
requests, give 960 recorded attempts, 902 valid scores and 58 unknowns.
The separate format-only follow-up and automatic-program route are excluded
from this primary accounting. A consistency rejection remains a valid
official score and is distinguished from an evaluation error.

\paragraph{Results at the same task scope.}
Table~\ref{tab:wmle74full} retains the original four profiles and reports
both qualified 40-task results and the 38-task scope excluding P3 and P14.
In the latter scope, each external baseline has 151 valid scores and one
unknown out of 152 requests. The CSVR score lies in
$[22.126,28.047]$, compared with $[13.871,14.529]$ for EdenLive and
$[14.851,15.509]$ for Self Forcing. The CSVR lower bound exceeds both
external upper bounds under this predictive protocol. Pretrained LTX-2.5
nevertheless has a higher range, $[31.015,36.936]$, whose lower bound
exceeds the CSVR upper bound. These ranges describe the possible contribution
of missing evaluation outcomes, rather than confidence intervals.
They do not remove the P3/P14 calibration requirement or establish an
unqualified 40-task score. The comparison measures prediction from an
initial image and instruction; following newly arriving simulator states
is evaluated separately in the interactive rendering experiments.

\section{Matched reference rendering on PROWBench}
\label{sec:prow100}

\paragraph{Evaluation inputs.}
We use all 40 episodes in the released verified first-frame partition.
Each software renderer receives the same released mixed guide,
appearance anchor, and prompt. The source has 150 frames at 30 FPS.
We map output frame $t$ at 24 FPS to source frame
$\min(149,\lfloor 30t/24\rfloor)$ for $t=0,\ldots,120$.
The final index holds the last available source image at 5 seconds.
We apply the same center crop and resize to the guide and appearance
anchor to obtain $960\times544$ pixels. One fixed seed is used for each
method. CSVR uses three denoising steps and EdenLive uses four.
Each run uses one H800 and produces 121 frames. The source sequence is
available at generation, so this comparison measures prescribed motion
and appearance transfer in a supplied-guide setting.

\paragraph{Windowed event and alignment evaluation.}
We use the released greedy Qwen3.6-27B judge with eight frames per ISR event
and twelve per LRA segment. The 40 episodes contain 71 event windows and
104 dynamic description segments. An ISR event requires an affirmative
action and an affirmative outcome. LRA uses the dynamic checklist.
Each paired confidence interval resamples 40 episodes with replacement
10,000 times. The released white source videos provide a judge control.
For ISR, the CSVR--EdenLive gap is \(-4.8\) percentage points, with a 95\% interval $[-19.4,+9.6]$. The white-source mean is 62.5\%. The scorer reports 0, 1 and 0 invalid answers for CSVR, EdenLive and the white-source control, respectively.
For LRA, the CSVR--EdenLive gap is \(-4.7\) percentage points, with a 95\% interval $[-14.8,+5.4]$. The white-source mean is 72.3\%. The scorer, including static and foil questions, reports 0, 0 and 8 invalid answers for CSVR, EdenLive and the white-source control, respectively.
\paragraph{Action and outcome decisions.}
The judge recognizes 41 actions and 35 outcomes in the 71 CSVR event windows. It recognizes both in 33 windows.
The judge recognizes 46 actions and 38 outcomes in the 71 EdenLive event windows. It recognizes both in 36 windows.
The judge recognizes 53 actions and 46 outcomes in the 71 white-source event windows. It recognizes both in 44 windows.
The judge recognizes 76 dynamic source segments.
Both renderers receive an affirmative action judgment in 33 windows. The judge assigns opposite outcome labels in 5 of these windows.
\paragraph{Initial appearance.} At frame zero, the median per-episode RGB mean absolute error against the shared anchor is 4.50 intensity levels for CSVR and 2.28 for EdenLive on the 8-bit scale.

\begin{figure*}[!tp]
\centering
\includegraphics[width=.98\linewidth,trim=0 626bp 0 0,clip]{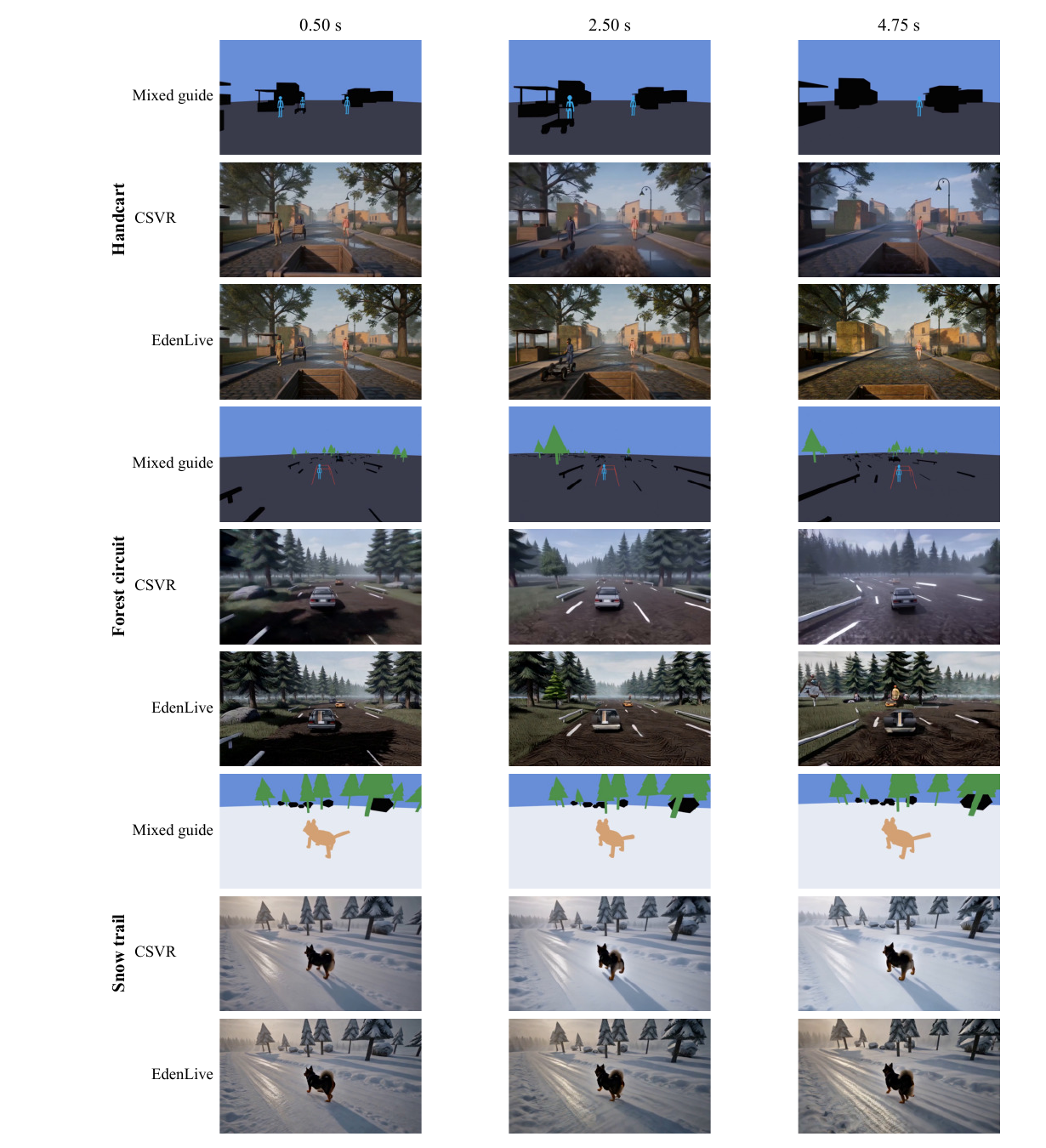}\par\nobreak
\nointerlineskip\includegraphics[width=.98\linewidth,trim=0 0 0 227bp,clip]{figures/prow-matched100.pdf}
\caption{\textbf{Subject motion on PROWBench.} The rows in each group show the common guide, CSVR and EdenLive. Columns show full frames at 0.50, 2.50 and 4.75~s in Forest Circuit (079) and Snow Trail (150).}
\label{fig:prow100}
\end{figure*}

\paragraph{Following a moving subject.}
In Fig.~\ref{fig:prow100}, CSVR preserves the rear outline of the
vehicle as it rounds a bend. EdenLive changes its shape and introduces
figures beside the track. Both renderers follow the dog on the snow trail.

\paragraph{Interpreting endpoint scores.}
In episode 001, the judge credits only EdenLive with reaching the far
side of the road, although both protagonists end near a road marking.
In episode 134, the judge credits only CSVR with releasing the crate.
The hands disappear and the crate loses its texture. These cases illustrate
why the outcome score and object appearance require separate assessments.

\section{Renderer comparison with the same inferred world}
\label{sec:benchmark112}

We cross the rendering model (three-step CSVR or four-step EdenLive
5B) with the guide (repeated initial observation or automatic program
route). The three-step repeated-image CSVR profile scores 8.469.
Table~\ref{tab:wmb74}(a) uses a four-step profile, which scores 8.563. Each cell uses the same 350 original WorldModelBench images, text
instructions, target seed 42 and 121 frames at 24 FPS. Both renderers
receive the exact same program guide. The program generator observes only
the original image and instruction. It executes 71 MuJoCo scenes and
uses static fallback for 279 inputs. The programs specify predicted
scene motion and geometry. Table~\ref{tab:wmb112-splits} measures what
the neural output does with those predictions.

We generated and judged 87 new EdenLive videos, comprising the 71 executed
scenes and 16 differently encoded static fallback views. We verified that
the remaining 263 guide files match the existing EdenLive requests byte
for byte and reused their videos and ratings. The repeated-image references
are byte-identical across renderers for 333 inputs. The remaining repeated-image
references use renderer-specific encoding. We preserve original prompt bytes,
reset each generation and derive the VILA judge seed from the source ID.
The judge uses its released no-CoT scoring procedure. Paired intervals
resample source inputs 5,000 times at the fixed generation seed. All 71
executed worlds are outside the seven observation examples used for
compiler development.

\begin{figure*}[!tp]\centering
\includegraphics[width=.98\textwidth,trim=0 299bp 0 23bp,clip]{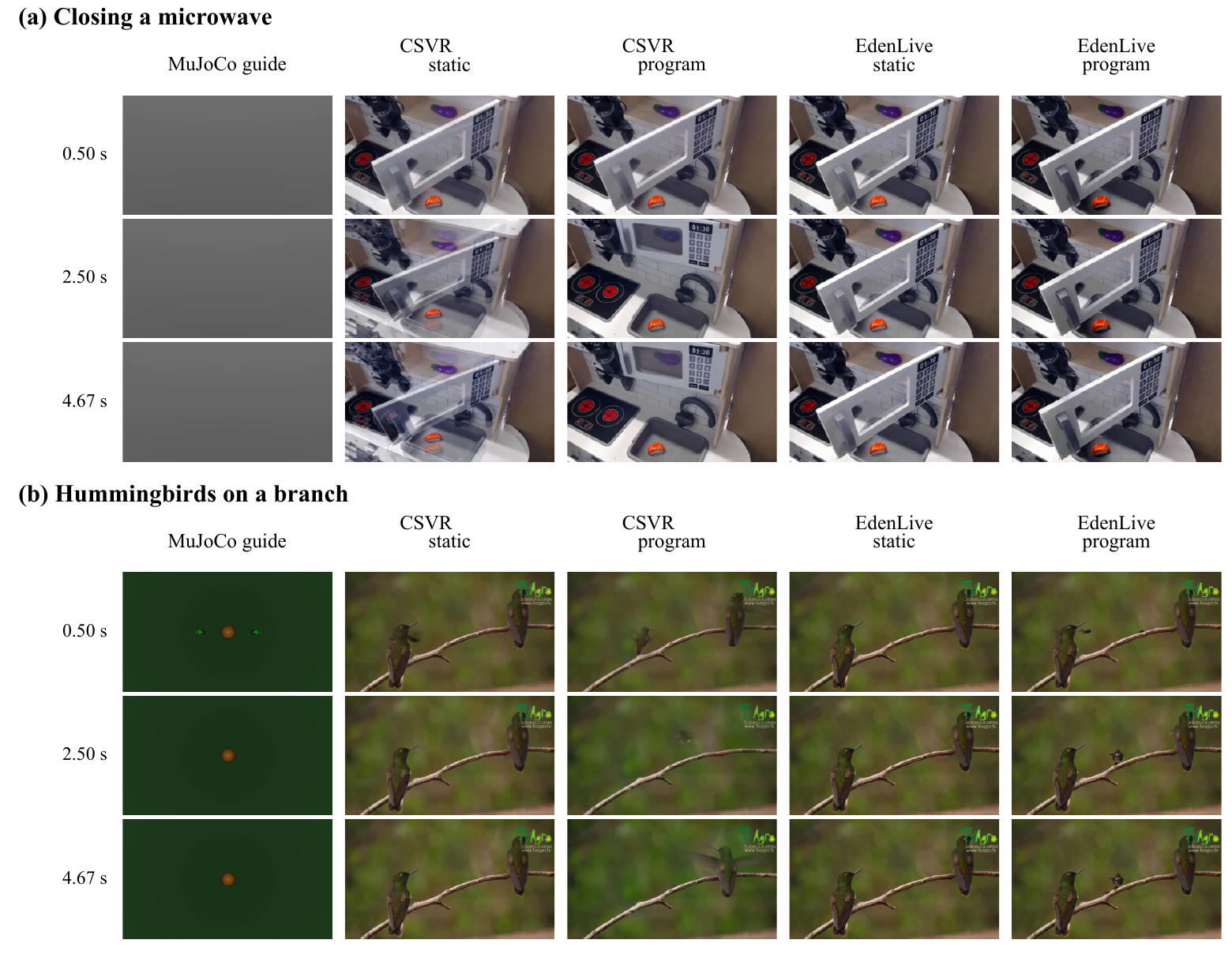}
\caption{\textbf{Door motion on WorldModelBench.}
The two renderers receive a static guide or a programmed motion inferred from the same starting image. The program increases the displacement of the microwave door in CSVR. The three rows show complete frames at matched times. The simulated shape approximates the visible door geometry.}
\label{fig:wmb112}
\end{figure*}

The executed subset captures the largest changes in guide content.
Both renderers receive higher mean instruction scores and lower mean
physics and temporal scores after adding these guides. The interval for
the difference in total-score guide effects includes zero.
In the microwave example (Fig.~\ref{fig:wmb112}), the inferred guide increases door motion. The guide also introduces errors in other scenes, including early loss of a bird. All paired outputs contribute to the scores.

\begin{table*}[!tp]\centering\small
\begin{tabular}{lrrrrr}\toprule
 & & \multicolumn{2}{c}{CSVR} & \multicolumn{2}{c}{EdenLive}\\
Subset & Inputs & Static $\uparrow$ & Program $\uparrow$ & Static $\uparrow$ & Program $\uparrow$\\\midrule
All inputs & 350 & 8.469 & 8.360 & \textbf{8.666} & \underline{8.603}\\
Executed program & 71 & \textbf{8.648} & 8.113 & \underline{8.606} & 8.296\\
Static fallback & 279 & \underline{8.423} & \underline{8.423} & \textbf{8.681} & \textbf{8.681}\\
Excluding development & 343 & 8.469 & 8.359 & \textbf{8.668} & \underline{8.603}\\

\bottomrule\end{tabular}
\caption{WorldModelBench totals out of 10. Bold and underlined entries
mark the highest and second-highest distinct totals within each row.}
\label{tab:wmb112-splits}\end{table*}

\begin{table*}[!tp]\centering\small
\setlength{\tabcolsep}{5pt}
\begin{tabular}{lccc}\toprule
Signed contrast & All 350 & Executed 71 & Development excluded 343\\\midrule
Program $-$ static, CSVR & \(-0.109\), \([-0.189,-0.031]\) & \(-0.535\), \([-0.930,-0.169]\) & \(-0.111\), \([-0.192,-0.035]\)\\
Program $-$ static, EdenLive & \(-0.063\), \([-0.126,-0.006]\) & \(-0.310\), \([-0.606,-0.028]\) & \(-0.064\), \([-0.128,-0.006]\)\\
CSVR $-$ EdenLive, static & \(-0.197\), \([-0.331,-0.071]\) & \(+0.042\), \([-0.254,+0.324]\) & \(-0.198\), \([-0.332,-0.067]\)\\
CSVR $-$ EdenLive, program & \(-0.243\), \([-0.389,-0.097]\) & \(-0.183\), \([-0.634,+0.254]\) & \(-0.245\), \([-0.397,-0.099]\)\\
Difference in guide effects & \(-0.046\), \([-0.137,+0.049]\) & \(-0.225\), \([-0.690,+0.239]\) & \(-0.047\), \([-0.140,+0.050]\)\\

\bottomrule\end{tabular}
\caption{Paired mean difference and 95\% source-input bootstrap interval in
WorldModelBench points. The guide-effect interaction compares the two
within-renderer differences.}
\label{tab:wmb112-effects}\end{table*}

\begin{table*}[!tp]\centering\small
\begin{tabular}{lrrrrr}\toprule
 & & \multicolumn{2}{c}{CSVR} & \multicolumn{2}{c}{EdenLive}\\
Domain & Inputs & Static $\uparrow$ & Program $\uparrow$ & Static $\uparrow$ & Program $\uparrow$\\\midrule
Animation & 50 & \textbf{8.400} & \underline{8.320} & 8.200 & 8.060\\
Autonomous vehicle & 50 & \textbf{9.360} & \underline{8.960} & 8.760 & 8.820\\
Human & 50 & 7.800 & 7.640 & \underline{8.280} & \textbf{8.300}\\
Industrial & 50 & 8.660 & \underline{8.740} & \textbf{8.880} & \textbf{8.880}\\
Natural & 50 & \textbf{9.200} & \underline{9.180} & 9.160 & 9.160\\
Robotics & 50 & 7.320 & 7.260 & \textbf{8.640} & \underline{8.480}\\
Video games & 50 & \underline{8.540} & 8.420 & \textbf{8.740} & 8.520\\

\bottomrule\end{tabular}
\caption{WorldModelBench domain means with the routing policy fixed before scoring. The same 50 inputs are used per domain.}
\label{tab:wmb112-domain}\end{table*}

\section{Physics-IQ Original}
\label{sec:physicsiq112}

We generate five-second continuations for all 198 camera views from
66 filmed experiments. Inputs are the official take-1 switch frame
and its caption. All models use seed 42. We evaluate the first
120 frames at 24 FPS and $960\times544$ for every method.
CSVR and EdenLive attach a static guide derived from the
initial observation and use four denoising steps. Pretrained LTX-2.5
uses its released eight-step image-to-video profile with the sampling
adapter and an empty video guide. LongLive 2.0 5B
uses the released BF16 checkpoint with the upstream image-latent clamp.
This is a zero-shot adaptation of its text-to-video checkpoint.
The repeat-image control holds the switch frame for five seconds.
The generation paths receive only the switch frame and its caption.

The public Original evaluator compares each prediction with
filmed take 1 at the matching view. Agreement between the filmed
takes supplies the normalization for motion-mask overlap and RGB
error. The released temporal overlap counts a pair of empty masks as
agreement, which can contribute to the frozen-frame score. We report
the released original rounded score on the
0--100 scale. Uncertainty resamples all three views of an experiment
together 5,000 times. Table~\ref{tab:physicsiq112} reports the published
arithmetic and its components. Table~\ref{tab:physicsiq112-categories}
recomputes the same arithmetic within each physical category.
This protocol tests continuation from a physical initial observation.
The live interaction tests in the main paper use newly arriving
program states and measure browser delivery.

\begin{table*}[!tp]\centering\small
\setlength{\tabcolsep}{4pt}
\begin{tabular}{lrcrrrr}\toprule
Method & Physics-IQ $\uparrow$ & 95\% CI & Spatial IoU $\uparrow$
& Weighted IoU $\uparrow$ & Temporal IoU $\uparrow$ & RGB MSE $\downarrow$\\\midrule
CSVR & \textbf{30.87} & \([24.13,38.53]\) & \underline{0.2045} & \underline{0.1221} & 0.2210 & \underline{0.0060}\\
Pretrained LTX-2.5 & \underline{30.08} & \([25.43,34.76]\) & \textbf{0.2964} & \textbf{0.1771} & 0.0853 & 0.0078\\
EdenLive 5B & 22.48 & \([16.69,28.79]\) & 0.0268 & 0.0238 & \underline{0.3230} & 0.0064\\
LongLive 2.0 5B & 16.77 & \([13.49,20.34]\) & 0.1750 & 0.0890 & 0.0624 & 0.0137\\
Frozen frame & 23.45 & \([16.90,30.88]\) & 0.0303 & 0.0303 & \textbf{0.3285} & \textbf{0.0057}\\

\bottomrule\end{tabular}
\caption{Physics-IQ Original on all 66 experiments and 198 input
views. The three intersection-over-union components and RGB error
are shown before physical-variance normalization.}
\label{tab:physicsiq112}\end{table*}

\begin{table*}[!tp]\centering\small
\setlength{\tabcolsep}{4pt}
\begin{tabular}{lrrrrrr}\toprule
Category & Experiments & CSVR $\uparrow$ & Pretrained LTX $\uparrow$ & EdenLive $\uparrow$
& LongLive 2 $\uparrow$ & Frozen frame $\uparrow$\\\midrule
Fluid Dynamics & 15 & \textbf{30.33} & \underline{27.24} & 25.13 & 20.46 & 25.06\\
Magnetism & 2 & 13.09 & 17.03 & \underline{17.26} & 5.50 & \textbf{17.32}\\
Optics & 8 & 7.36 & \textbf{29.97} & 4.20 & \underline{14.33} & 4.29\\
Solid Mechanics & 38 & \textbf{38.71} & \underline{32.81} & 27.52 & 18.54 & 28.42\\
Thermodynamics & 3 & \textbf{43.47} & 21.53 & 27.62 & 7.85 & \underline{39.56}\\

\bottomrule\end{tabular}
\caption{Original Physics-IQ arithmetic within a category.
Each experiment contributes three camera views.}
\label{tab:physicsiq112-categories}\end{table*}

\begin{table}[!htbp]\centering\small
\begin{tabular}{lr}\toprule
Baseline & Difference and 95\% CI\\\midrule
Pretrained LTX-2.5 & \(+0.79\), \([-6.58,+9.42]\)\\
EdenLive 5B & \(+8.39\), \([+5.11,+12.06]\)\\
LongLive 2.0 5B & \(+14.10\), \([+8.46,+20.31]\)\\
Frozen frame & \(+7.42\), \([+3.97,+11.26]\)\\

\bottomrule\end{tabular}
\caption{Paired Physics-IQ Original differences for CSVR minus
each baseline across experiments.}
\label{tab:physicsiq112-paired}\end{table}

\begin{table}[!htbp]\centering\small
\setlength{\tabcolsep}{4pt}
\begin{tabular}{lrr}\toprule
Method & Motion IoU (\%) $\uparrow$ & 95\% CI\\\midrule
CSVR & 1.83 & \([1.25,2.49]\)\\
Pretrained LTX-2.5 & \textbf{4.53} & \([3.31,5.83]\)\\
EdenLive 5B & 0.04 & \([0.01,0.07]\)\\
LongLive 2.0 5B & \underline{1.89} & \([1.45,2.39]\)\\
Frozen frame & 0.00 & \([0.00,0.00]\)\\

\bottomrule\end{tabular}
\caption{Temporal overlap on the 15,955 of
23,760 frame--view pairs with a nonempty motion mask
in filmed take 1. The diagnostic pools active time points and resamples
the same 66 experiments.}
\label{tab:physicsiq112-active}\end{table}

\begin{table}[!htbp]\centering\small
\setlength{\tabcolsep}{4pt}
\begin{tabular}{llrr}\toprule
Renderer & Guide & All (350) $\uparrow$ & Executed (71) $\uparrow$\\\midrule
CSVR & Repeated $I_0$ & 8.469 & \textbf{8.648}\\
CSVR & Program & 8.360 & 8.113\\
EdenLive & Repeated $I_0$ & \textbf{8.666} & \underline{8.606}\\
EdenLive & Program & \underline{8.603} & 8.296\\
\bottomrule\end{tabular}
\caption{WorldModelBench with two renderers and two guide policies. Both
receive the same program guide for each input. The 71 executed programs
supply simulated trajectories. Other requests use a repeated initial image.}
\label{tab:routed48}
\end{table}

\section{Rule-conditioned outcomes on WorldState-Bench}
\label{sec:state113}
\paragraph{Inputs.}
We use all 50 counterfactual twin pairs from \href{https://arxiv.org/abs/2610.26811}{WorldState-Bench}.
The two sides share an initial image, action and transition rule. They assign
different hidden-state values and require different observable endings.
For each side we use the released rule-only instruction. In the resolved
condition, a deterministic interpreter evaluates the supplied rule on
the initial state, then verbalizes the resulting fields using the released
visual vocabulary. We verify the resulting state against the terminal annotations
after execution. The two conditions reproduce the released Rule-only and
Rule+end instruction templates.

\paragraph{Matched video generation.}
CSVR and EdenLive 5B receive the same original image, instruction
and repeated-image guide. The guide is constant across both sides and
prompt conditions of a pair. Both use four denoising steps with seed 42,
producing 121 frames at $960\times544$ and 24 FPS. The 400 outputs isolate how the
renderers realize a resolved state in words under fixed visual conditions.

\begin{table*}[!tp]\centering\small
\begin{tabular}{llrrrr}\toprule
Renderer & Prompt & EndFollow $\uparrow$ & Strict $\uparrow$ & PairFollow $\uparrow$ & PairStrict $\uparrow$\\\midrule
CSVR & Rule & \textbf{44.0} & \textbf{38.0} & \textbf{12.0} & \textbf{6.0}\\
CSVR & Rule + end & \textbf{44.0} & \underline{37.0} & \textbf{12.0} & \textbf{6.0}\\
EdenLive & Rule & \underline{14.0} & 14.0 & \underline{0.0} & \underline{0.0}\\
EdenLive & Rule + end & 13.0 & 13.0 & \underline{0.0} & \underline{0.0}\\
\bottomrule\end{tabular}
\caption{WorldState-Bench outcomes (\%) on 100 clips and 50 twin pairs per row.
PairFollow requires both clips to show their respective endings. PairStrict
also requires the absence of each opposite ending.}
\label{tab:state113}\end{table*}

\paragraph{Observation and scoring.}
The released evaluator samples at 3 FPS and appends its near-end sample.
Qwen3.8-27B uses the published frame questions in bfloat16 without
reasoning mode. EndFollow checks the expected terminal answer. Strict
also requires a negative answer to the whole-clip counter-outcome question.
Missing or invalid verdict fields count as failures under the official scoring
policy. The exact weights, prompts, sampled frames and per-clip verdicts
are bound to the corresponding generated files.
As a secondary diagnostic, requiring the judged action as well as Strict
yields 12.0\% for CSVR and
1.0\% for EdenLive with resolved endings.

\paragraph{Paired analysis.}
We draw 10,000 bootstrap replicates over twin pairs. Adding the resolved
ending changes PairFollow by +0.0 points (95\% CI \([-10.0,+10.0]\))
for CSVR and by +0.0 points (95\% CI \([+0.0,+0.0]\)) for EdenLive.
The changes in PairStrict are +0.0 points (95\% CI \([-10.0,+10.0]\))
and +0.0 points (95\% CI \([+0.0,+0.0]\)), respectively.
For the resolved condition the CSVR minus EdenLive PairStrict difference
is +6.0 points (95\% CI \([+0.0,+14.0]\)).

\section{Supplied-draft rendering on WorldDraft}
\label{sec:draft113}
\paragraph{Canonical input cell.}
We evaluate P1\_AN from the released
\href{https://arxiv.org/abs/2611.16217}{WorldDraft} grid on all 48 scene
families. Each renderer receives the same animated reference and scene
caption. We use the first draft frame as the shared appearance anchor.
We resample the reference to 24 FPS by frame selection and resize the
full canvas to $960\times544$ using bicubic interpolation. Both renderers
use four steps and seed 42, yielding 96 five-second outputs. The unchanged
draft is a reference control that retains its authored motion and materials.

\paragraph{Metrics.}
We run the released evaluator for appearance, count, interaction and timing with Qwen3.6-27B in bfloat16.
For each metric, Table~\ref{tab:draft113} averages the common scenes with
defined scores for all three profiles. The timing error is conditional on
localization and is read together with timing coverage. Timing error uses the same 15 localized events for all three profiles. The comparison
targets one of the nine draft cells, under the shared anchor described above.

\begin{table*}[!tp]\centering\small
\begin{tabular}{lrrrr}\toprule
Metric & Matched scenes & Draft reference & EdenLive & CSVR\\\midrule
Global count $\uparrow$ & 48 & \textbf{37.2} & \underline{35.1} & 30.9\\
Regional count $\uparrow$ & 48 & \textbf{79.8} & \underline{75.5} & 72.7\\
Reference fidelity $\uparrow$ & 48 & 37.5 & \underline{41.0} & \textbf{42.8}\\
Appearance persistence $\uparrow$ & 48 & 29.5 & \underline{30.2} & \textbf{32.7}\\
Interaction success $\uparrow$ & 45 & 72.2 & \underline{77.8} & \textbf{79.1}\\
Timing coverage $\uparrow$ & 30 & 55.0 & \textbf{70.0} & \underline{66.7}\\
Timing error (s) $\downarrow$ & 15 & 0.598 & \underline{0.585} & \textbf{0.510}\\
\bottomrule\end{tabular}
\caption{WorldDraft results on the canonical cell. All scores are in
percent except event timing error in seconds.}
\label{tab:draft113}\end{table*}

\paragraph{Paired analysis.}
CSVR minus EdenLive differences use 10,000 paired scene bootstrap
replicates. Appearance persistence changes by +2.5 points (95\% CI \([-0.9,+6.0]\)). Interaction success changes by +1.3 points (95\% CI \([-5.2,+7.4]\)). Timing coverage changes by -3.3 points (95\% CI \([-20.0,+15.0]\)).

\section{Paired analysis of visible deadlines and physical mechanisms}
\label{sec:paired117}

\paragraph{Live observation.}
We rejoin the original one-H800 presentation callbacks to the native
command logs and the masked fixed-time annotations. For a deadline $t$,
an action--idle pair passes if the first sample of a subsequently
persistent effect has been presented by $t$ seconds after the action,
and the matched idle sequence retains its initial state at the late
samples. A missing effect contributes zero to every deadline. The
endpoint is verified retrospectively from the sampled frames.

\begin{table}[!htbp]\centering\small
\begin{tabular}{lrrrrr}\toprule
Renderer & 4 s $\uparrow$ & 5 s $\uparrow$ & 6 s $\uparrow$ & 7 s $\uparrow$ & 8 s $\uparrow$\\\midrule
EdenLive & \textbf{1} & \underline{1} & \textbf{3} & \underline{3} & \underline{3} \\
CSVR & \underline{0} & \textbf{2} & \textbf{3} & \textbf{4} & \textbf{4} \\
\bottomrule\end{tabular}
\caption{Persistent action--idle pairs observed by each deadline, out
of four pairs. Each renderer uses one H800 here. Table~\ref{tab:arrival109-scenes} uses a separate two-GPU CSVR run.}
\label{tab:deadline117}\end{table}

\paragraph{Closed-loop choice.}
The shutter controller chooses whether to retry or close. We evaluate
its recorded decisions at a common six-second cutoff after the first
opening request. A later or missing decision is unresolved at the cutoff.
The two cohorts use distinct seeds. In each, both arms see the same
balance of applied and withheld opening requests. The final visible
loop count also requires the subsequent command's consequence to appear.

\begin{table}[!htbp]\centering\small\setlength{\tabcolsep}{3.3pt}
\begin{tabular}{lrrrr}\toprule
Observer & Correct $\uparrow$ & Wrong $\downarrow$ & Final $\uparrow$ & Loops $\uparrow$\\\midrule
Stale & \textbf{4} & \underline{4} & \underline{4} & \underline{0} \\
Current & \textbf{4} & \textbf{0} & \textbf{5} & \textbf{1} \\
\midrule
Fixed & \underline{5} & \textbf{0} & \underline{6} & \underline{6} \\
Centered & \textbf{7} & \textbf{0} & \textbf{8} & \textbf{7} \\
\bottomrule\end{tabular}
\caption{Closed-loop decisions over eight trials per row. Correct and
Wrong count choices by six seconds. Final and Loops count correct
decisions and visible closed loops over the full recorded horizon.}
\label{tab:choice117}\end{table}

\paragraph{Physical mechanisms.}
For Physics-IQ Original we recompute the released score within all five
physical domains. A paired bootstrap over independent experiments
retains the three views of each experiment as one resampling unit.
The solid-mechanics gain over EdenLive is 11.19 points.
For fluids the interval spans zero. The optics comparison
favors pretrained LTX-2.5.

\begin{table*}[!tp]\centering\small
\setlength{\tabcolsep}{5pt}
\begin{tabular}{lrrrrr}\toprule
& & \multicolumn{2}{c}{CSVR minus pretrained LTX-2.5} & \multicolumn{2}{c}{CSVR minus EdenLive}\\
\cmidrule(lr){3-4}\cmidrule(lr){5-6}
Domain & Experiments & Difference $\uparrow$ & 95\% CI & Difference $\uparrow$ & 95\% CI\\\midrule
Fluid Dynamics & 15 & $+3.08$ & $[-14.66,+18.66]$ & $+5.20$ & $[-4.17,+14.50]$\\
Magnetism & 2 & $-3.94$ & $[-8.05,+1.84]$ & $-4.17$ & $[-6.67,+2.27]$\\
Optics & 8 & $-22.60$ & $[-33.61,-9.75]$ & $+3.16$ & $[-0.51,+10.23]$\\
Solid Mechanics & 38 & $+5.91$ & $[-4.45,+17.36]$ & $+11.19$ & $[+6.88,+15.97]$\\
Thermodynamics & 3 & $+21.94$ & $[-12.14,+64.20]$ & $+15.85$ & $[-0.26,+87.11]$\\
\bottomrule\end{tabular}
\caption{Paired differences in Physics-IQ points for the domain scores
in Table~\ref{tab:physicsiq112-categories}. Positive values favor CSVR.
For each of 10,000 draws we sample experiments with replacement within
a domain and recompute both scores on the same sample. Intervals are
percentile ranges. The two smallest domains contain only two and three
experiments.}
\label{tab:iq117}\end{table*}

\section{WorldDraft abstract proxy condition}
\label{sec:proxy117}
We preserve the appearance image and prompt used for each world in
Sec.~\ref{sec:draft113} and substitute its released P0\_AN guide. This
isolates draft detail under a fixed appearance condition. The two
renderers again use four denoising steps, seed 42, and $960\times544$
frames at 24 FPS. We complete 96 model outputs over all 48 worlds. The
unchanged P0\_AN draft is the reference control. We follow the same
frame-question and event-evaluation protocol as the simulation guide.

\begin{table*}[!tp]\centering\small
\begin{tabular}{lrrrr}\toprule
Metric & Matched worlds & Draft reference & EdenLive & CSVR\\\midrule
Global count $\uparrow$ & 48 & 12.5 & \textbf{20.8} & \underline{18.4} \\
Regional count $\uparrow$ & 48 & \underline{68.0} & \textbf{68.6} & 59.7 \\
Reference fidelity $\uparrow$ & 48 & 29.3 & \textbf{41.0} & \underline{38.2} \\
Appearance persistence $\uparrow$ & 48 & 20.9 & \textbf{29.0} & \underline{27.7} \\
Interaction success $\uparrow$ & 45 & 68.1 & \textbf{75.4} & \underline{74.6} \\
Timing coverage $\uparrow$ & 30 & 28.3 & \textbf{53.3} & \underline{46.7} \\
Timing error (s) $\downarrow$ & 6 & \textbf{0.766} & 1.000 & \underline{0.990} \\
\bottomrule\end{tabular}
\caption{WorldDraft proxy results. Metrics use the common eligible worlds.
Timing error is given in seconds and all other values in percent. Timing
error uses events localized by all three methods.}
\label{tab:proxy117}\end{table*}

\paragraph{Paired outcomes.}
Interaction success changes by $-0.74$ points for CSVR relative to EdenLive (paired 95\% CI $[-7.96,+6.30]$).
Reference fidelity changes by $-2.80$ points for CSVR relative to EdenLive (paired 95\% CI $[-5.46,-0.29]$).

\raggedbottom
\section{Reference-motion agreement on public benchmarks}
\label{sec:motion135}
We measure image-plane motion on 136 matched pairs of five-second CSVR
and EdenLive videos across two neutral-appearance WorldDraft cells and
40 mixed-guide PROWBench episodes. Each pair shares its guide, image and
prompt. The two WorldDraft cells keep image and prompt fixed while changing
the guide from flat-shaded primitives to physical meshes with basic lighting.

\paragraph{Motion measurement.}
At $240\times136$ we sample DIS flow on a four-pixel grid across disjoint
four-frame intervals. Valid guide points stay in frame with forward--backward
error at most one pixel. Motion IoU uses displacement at least 0.75 pixels.
At moving guide points, direction averages flow cosines (zero for stationary
predictions) and endpoint error averages displacement error. Identity yields
unit IoU and shifted guides circularly offset the fields by one second.
One abstract draft has no valid moving points. We macro-average over valid scenes.

\begin{table*}[!tp]
\centering\small
\renewcommand{\arraystretch}{0.92}
\begin{tabular}{lllr r r}
\toprule
Guide cell & Valid scenes & Output & Motion IoU $\uparrow$ & Direction $\uparrow$ & Endpoint error $\downarrow$\\
\midrule
WorldDraft, simulation & 48 of 48 & CSVR & \underline{36.17} & \underline{58.79} & \underline{1.794}\\
 &  & EdenLive & \textbf{43.65} & \textbf{68.56} & \textbf{1.318}\\
 &  & Frozen & 0.00 & 0.00 & 3.033\\
 &  & Shifted guide & 30.85 & 16.51 & 3.344\\
\midrule
WorldDraft, abstract & 47 of 48 & CSVR & 21.42 & \underline{24.77} & \textbf{2.404}\\
 &  & EdenLive & \textbf{28.53} & \textbf{35.90} & 2.430\\
 &  & Frozen & 0.00 & 0.00 & \underline{2.408}\\
 &  & Shifted guide & \underline{28.51} & 16.63 & 2.595\\
\midrule
PROWBench, mixed & 40 of 40 & CSVR & \textbf{57.60} & \textbf{67.04} & \underline{2.081}\\
 &  & EdenLive & 50.05 & \underline{59.22} & \textbf{1.960}\\
 &  & Frozen & 0.00 & 0.00 & 3.111\\
 &  & Shifted guide & \underline{50.77} & 29.08 & 3.607\\
\bottomrule
\end{tabular}

\caption{Motion IoU and direction on a 100-point scale, with endpoint error in
downsampled pixels. Bold and underline show the first and second distinct
values in each cell. These supplemental image-plane measurements complement
the benchmark event and appearance scores.}
\end{table*}

\paragraph{Paired results.}
On PROWBench, CSVR gains 7.56 IoU points (95\% CI [3.55, 12.10]). EdenLive leads both WorldDraft cells. Using one simulation reference for both guides over 48 scenes, CSVR rises from 22.72 to 36.17 IoU (gain CI [9.89, 17.55]). Intervals bootstrap scenes 10,000 times.

\begin{figure*}[!t]\centering
\includegraphics[width=\textwidth]{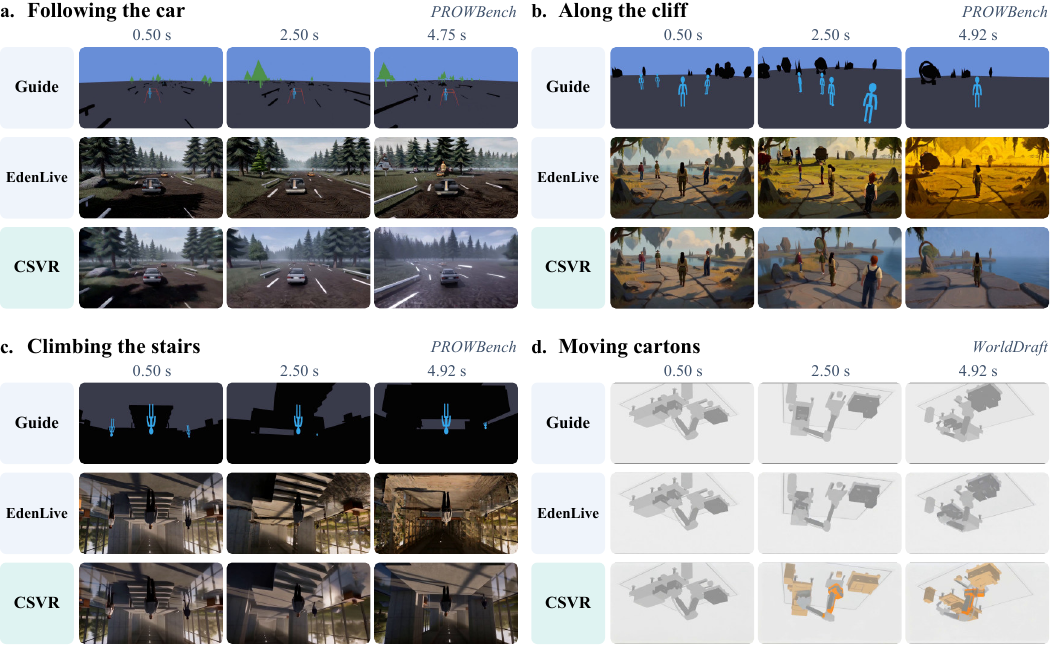}
\caption{\textbf{Following a supplied guide.} The guide and both generators are sampled at the same times. The first three sequences come from PROWBench, the last from WorldDraft. We select examples where CSVR preserves a visible detail through motion. Aggregate results include every episode in each evaluated partition.}
\label{fig:publicpaired}\end{figure*}

\paragraph{Appearance across motion.}
The atrium camera follows the actor up the stairs and across the landing.
In the WorldDraft example, evaluation asks for an orange arm and cardboard
cartons as the arm swings between stations. The appearance-persistence
score on this case is 64.06 for CSVR and 25.00 for EdenLive.
The image-plane overlap alone favors EdenLive on this case.

\section{Multi-turn text conditioning on WBench}
\label{sec:wbench137}
\paragraph{Matched predictive inputs.}
We run both renderers on 16 fixed \href{https://arxiv.org/abs/2605.25874}{WBench}
cases, giving 58 turns per renderer. The pilot takes two released cases per
initial perspective and interaction stratum, preferring cases with a
single interaction type. Both methods receive the original starting image
and the released text-track prompts. After the first turn, each uses its
own preceding last frame as the next appearance input. We repeat that image
as the video guide. Each turn uses four denoising steps and 121 frames at
24 FPS and $960\times544$, resetting the renderer and seed 42 between turns.

\paragraph{Evaluation.}
We apply the released semantic turn questions, frame sampling and
aggregation with local Qwen3.8-27B in bfloat16 via vLLM at temperature 0.1.
Temporal flickering uses the released CPU metric. The first three
rows measure text adherence on the applicable cases. Flickering rewards
pixel stability, which can also occur in nearly frozen clips. Navigation
cases are included in the stability row. Intervals resample paired cases
10,000 times at fixed generator and judge settings.

\begin{table*}[!tp]
\centering\small
\begin{tabular}{lrrrrrc}
\toprule
Metric $\uparrow$ & Cases & Turns & CSVR & EdenLive & Difference & 95\% CI\\
\midrule
Event editing & 4 & 12 & \textbf{42.50} & \underline{17.50} & +25.00 & [3.75, 48.75]\\
Subject actions & 6 & 22 & \textbf{18.67} & \underline{12.33} & +6.33 & [-1.00, 14.00]\\
Perspective switches & 4 & 8 & \textbf{0.00} & \textbf{0.00} & +0.00 & [0.00, 0.00]\\
Temporal flickering & 16 & -- & \underline{98.58} & \textbf{99.48} & -0.90 & [-1.37, -0.48]\\
\bottomrule
\end{tabular}

\caption{Four measures on the matched WBench text pilot, in points out
of 100. Semantic rows report per-case means and applicable turns.}
\end{table*}

\paragraph{Changing the time of day.}
The first instruction requests a horse in the field. Neither renderer
clearly depicts that change. On the second turn, the request changes
to a starry night. CSVR darkens the field and shifts the horizon from
gold to blue. EdenLive keeps the original daylight.
\begin{figure*}[!tp]
\centering
\includegraphics[width=0.98\linewidth]{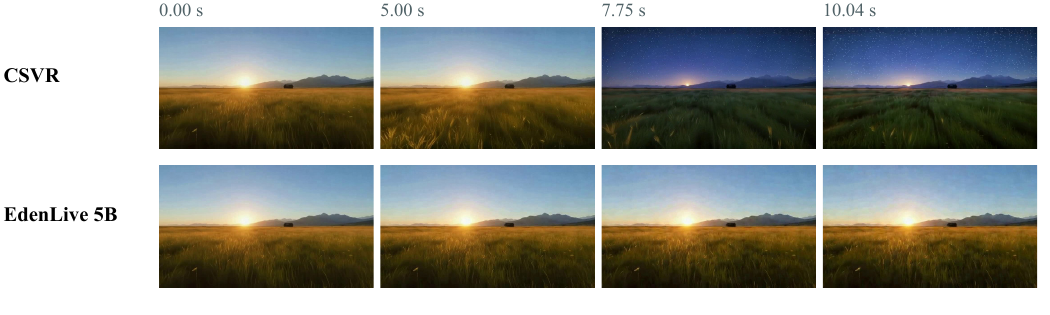}\par

\caption{\textbf{From daylight to night on WBench.} In case 238, the second instruction arrives at 5.00~s. The two renderers share the initial photograph and then use their own last frame to start the next turn. Compare the field and the horizon at 7.75 and 10.04~s.}
\label{fig:wbench-night137}
\end{figure*}

\paragraph{Action-derived reference.}
To isolate the contribution of camera motion in the guide, we select the
first released first-person fore--aft round trip (case 12) and the first
four-direction translation cycle (case 72). For each, we estimate one
depth map from the initial image. We back-project a coarse textured mesh
and hold that mesh fixed across turns. We resample the released
action-to-pose trajectory to 121 frames per turn. We rasterize gray wherever
the initial surface provides no support. The minimum visible support is
81.2\% for case 12 and 55.9\% for case 72. Both renderers receive
identical guides. Each static--moving comparison uses the same initial
photo, exact turn text, seed and sampler. Both chains use their own last
output frame as the next appearance condition.

\paragraph{Image-space motion.}
We match corners with forward--backward flow in the upper central
field and fit a robust similarity transform to each of six 16-frame
intervals per turn. The median horizontal shift indicates lateral motion.
The median log scale indicates forward or backward motion. At the
$480\times272$ measurement raster, a turn must exceed 0.35 pixels for
lateral motion or 0.0025 log-scale units for radial motion and have at
least four supported intervals. We compare the sign to the requested
direction. The projected guides pass all ten turns. This screen-space
test measures directional response. The pose protocol estimates camera
motion independently from the rendered pixels.

\begin{table}[!tbp]
\centering\small
\setlength{\tabcolsep}{2.7pt}
\begin{tabular}{@{}llrrr@{}}
\toprule
Renderer & Guide & Correct $\uparrow$ & Opposite $\downarrow$ & Small $\downarrow$ \\
\midrule
CSVR & Repeated frame & 0 & 2 & 8 \\
CSVR & Action-derived & \underline{7} & \underline{1} & \underline{2} \\
EdenLive & Repeated frame & 0 & \textbf{0} & 10 \\
EdenLive & Action-derived & \textbf{10} & \textbf{0} & \textbf{0} \\
\bottomrule
\end{tabular}
\caption{Directional response over ten matched WBench turns. Small
denotes motion below the fixed threshold. All turns yield a supported
image-motion estimate.}
\label{tab:action-guide163}
\end{table}

\noindent The moving guide raises the number of correct directions from
zero to 7 for CSVR and
from zero to 10 for EdenLive. CSVR
passes all four turns in case 72. In case 12 it follows the three forward
turns, while two backward turns yield small motion and one expands the
image. This comparison isolates the effect of added geometric motion on
two scripted camera paths.

\paragraph{Coverage of the released text track.}
Both renderers complete all 289 released text-track cases, with 1,058 turns per method. The models start from the same
released still and receive the same instruction at each turn. Each model
reuses the last frame from its own output as the next appearance anchor.
Temporal flickering is evaluated for every pair.
All 158 released navigation cases have paired, verified trajectories.
Consistency uses the 147 pairs with a defined
score in both renderers
(Table~\ref{tab:wbench-text-coverage163}).
The paired case-bootstrap intervals for CSVR minus EdenLive at 95\%
are 0.14 to 3.90 points in trajectory accuracy,
-3.12 to -0.89 in NavScore, and -0.63 to -0.44
in temporal stability.
Both models score zero accuracy on cases 1, 2 and 6.
CSVR achieves higher trajectory accuracy on case 10
(74.90 versus 49.89).
These cases measure prediction when motion is supplied through text.

\begin{table}[t]
\centering\small
\setlength{\tabcolsep}{3pt}
\caption{Paired WBench text-track scores on a scale of 100. Flickering
uses all 289 cases. Pose accuracy and consistency use 158 and
147 cases. NavScore combines the last two components.}
\label{tab:wbench-text-coverage163}
\begin{tabular}{@{}lrrrr@{}}
\toprule
Method & Flickering $\uparrow$ & Pose acc. $\uparrow$ & Consist. $\uparrow$ & NavScore $\uparrow$ \\
\midrule
CSVR & \underline{98.94} & \textbf{35.28} & \underline{93.65} & \underline{64.47} \\
EdenLive & \textbf{99.47} & \underline{33.30} & \textbf{99.57} & \textbf{66.43} \\
\bottomrule
\end{tabular}
\end{table}

\paragraph{Action and event semantics.}
We evaluate 140 matched text-track cases with annotated semantic
turns. We score the released visual questions with a shared local
Qwen3.8 reader and retain the benchmark's rule for each turn type.
Table~\ref{tab:wbench-semantics} reports the mean across matched turns.
The 95\% case-bootstrap intervals for the CSVR minus EdenLive
differences are [4.39, 9.89] points for event editing
and [3.62, 7.73] points for subject action.
Among 61 perspective-switch turns, the reader detects a
viewpoint change in 0 CSVR and 0 EdenLive outputs.
The strict criterion passes 0 and 0, respectively.

\begin{table}[!ht]
\centering\small
\caption{WBench text controls on matched semantic turns. Higher scores
indicate greater agreement with the released visual questions.}
\label{tab:wbench-semantics}
\setlength{\tabcolsep}{2.5pt}
\begin{tabular}{@{}lrrrr@{}}
\toprule
& & & \multicolumn{2}{c}{Score (\%, $\uparrow$)} \\
Task & Cases & Turns & CSVR & EdenLive \\
\midrule
Event editing & 65 & 183 & \textbf{23.17} & \underline{16.17} \\
Subject action & 76 & 213 & \textbf{20.66} & \underline{15.02} \\
Perspective switching & 31 & 61 & 0.00 & 0.00 \\
\bottomrule
\end{tabular}
\end{table}

\paragraph{Calibrating the viewpoint rubric.}
We audit the same questions on three authored multiplayer scenes.
For each scene, we take both switching directions in the native RGB
replay and in the generated video. A switch at 2.50\,s exchanges the
displayed projection and preserves the simulator timestamp. Matched
controls continue the same camera, including its motion. The clips copy
the decoded source pixels exactly. The reader identifies a viewpoint
change in all 12 switches. It also identifies motion as a viewpoint
change in some continued-camera controls. In all six native switches,
the reader treats the visible teammate as the camera wearer and rejects
the valid first-person view. Table~\ref{tab:viewpoint-calibration163}
reports the rubric's individual questions as well as its conjunction.
This diagnostic uses authored scenes with known camera identities.

\begin{table}[!ht]
\centering\small
\caption{Viewpoint rubric on six clips per row. The three strict
requirements are viewpoint change ($Q_1$), first-person target view
($Q_3$), and absence of impossible self-view ($Q_4$).}
\label{tab:viewpoint-calibration163}
\setlength{\tabcolsep}{3.4pt}
\begin{tabular}{@{}llrrrr@{}}
\toprule
& & \multicolumn{4}{c}{Passing clips ($\uparrow$)} \\
Source & Camera & $Q_1$ & $Q_3$ & $Q_4$ & Strict \\
\midrule
Native RGB & Continue & 5 & 0 & 0 & 0 \\
Native RGB & Switch & 6 & 0 & 0 & 0 \\
CSVR & Continue & 2 & 1 & 1 & 1 \\
CSVR & Switch & 6 & 1 & 1 & 1 \\
\bottomrule
\end{tabular}
\end{table}

\paragraph{Image-derived camera pose.}
For case 72 we also use WBench's released MegaSAM pipeline and trajectory
evaluator. We estimate 484 poses for each rendered clip. Table~\ref{tab:pose-guide163}
reports normalized translation and rotation errors and their combined
accuracy. The translated trajectory comes through more clearly with the
action-derived guide. The repeated frame has full normalized translation
error in both models. Its small rotation error can still yield accuracy
near 50 in the combined metric. The two renderers trade off translation
and rotation error on this trajectory.

On the fore--aft route in case 12, all four runs yield 726 poses. With the
action-derived guide, CSVR and EdenLive obtain accuracies of
92.16 and 95.99, with normalized translation errors
of 0.143 and 0.019. Repeated-frame guides give
translation error 1.000 in both. The directional test above isolates
the reverse turns that contribute to these trajectory-level scores.

\begin{table}[!tbp]
\centering\small
\setlength{\tabcolsep}{2.5pt}
\begin{tabular}{@{}llrrr@{}}
\toprule
Renderer & Guide & nATE\textsubscript{t} $\downarrow$ & nATE\textsubscript{r} $\downarrow$ & Accuracy $\uparrow$ \\
\midrule
CSVR & Repeated frame & 100.00 & \underline{0.51} & 49.74 \\
CSVR & Action-derived & \underline{1.64} & 0.99 & \textbf{98.69} \\
EdenLive & Repeated frame & 100.00 & \textbf{0.24} & 49.88 \\
EdenLive & Action-derived & \textbf{0.59} & 10.15 & \underline{94.63} \\
\bottomrule
\end{tabular}
\caption{Official WBench pose evaluation for case 72, with all values
scaled to 100. The same two guide conditions are applied to both renderers.}
\label{tab:pose-guide163}
\end{table}

\paragraph{Return anchors and continuity.}
For the three reverse turns in case 12, the original chaining policy
matches zero directions. We reuse the first three forward segments and reset
the appearance anchor to the current projection once at the reversal, or
at the beginning of each reverse turn. One reset matches 1 direction.
Repeated resets match 2 directions. We measure the largest mean
absolute 8-bit RGB change between adjoining terminal and initial frames.
It is 9.62 for chaining, 52.29 for a single reset,
and 52.29 for repeated resets. The extra geometric alignment thus
improves some turns while producing visible joins.

\paragraph{Reference priority with chained anchors.}
We compare uniform current-reference multiplicity with $(4,4,1,1)$ in
the instrumented four-step student. Both arms use the same asynchronous
decoder and keep the previous generated frame as the appearance anchor.
The uniform policy matches 0 of the three directions, with a maximum
join difference of 9.89. The prioritized policy matches 2, with
a maximum join difference of 12.30. These figures describe one
camera reversal and use a separate decoder profile from the earlier
appearance-reset comparison.

\section{Physical outcomes on PhysResponse}
\paragraph{Book contact from the initial image.}
We register the 100 published Standard inputs and generate the 69
endpoints per renderer in the fixed 51-pair roster~\cite{li2026physresponse}. Both renderers
receive the released dataset image and prompt, with the same image
repeated as a guide. The 169-frame clips use 24 FPS, four steps and seed 0.
The inversion release supplies separate condition images for the same
Standard prompts, which we keep as a distinct protocol.

We assess the published tabletop-contact event for the two book-stack
variants T09\_C02 and T09\_C03. The masked visual readout follows the
upper, non-pulled books from the initial state and allows an unresolved
label if their identity or contact is ambiguous. In the reference videos
the non-pulled books stay stacked in the first variant; an upper book
rests on the table in the second. CSVR agrees on the first variant.
In the second, additional red covers appear while the stack retains its
top book, leaving identity unresolved. EdenLive retains the upper books
on the stack in both variants. This comparison evaluates one registered
event pair with the supplied prompts.

\paragraph{From a simulated response to a video.}
A separate rendering test uses the released dimensions, masses, poses and
pull forces for the two book variants in a Rapier simulation. Gravity is
the sole intervention. At 3.71\,m/s$^2$, the upper books remain supported
by the lower stack. At 9.81\,m/s$^2$, two upper books maintain direct table
contact across the final 30 source frames. The mean terminal position
difference from the released upper-book trajectories is 0.9\,cm at low
gravity and 6.2--7.1\,cm at high gravity.

Both renderers use one common initial image and a neutral text instruction.
We compare a repeated guide against the shaded trajectory at each gravity.
Both repeated-guide runs leave the stack upright. With the dynamic guide,
CSVR shows a tracked upper book on the table at high gravity; the
upper group disappears in the low-gravity video. EdenLive preserves
the support relation at low gravity, while the high-gravity books merge
and their individual contacts are ambiguous. The conditioned test is a
separate diagnostic for this pair. The 138 Standard videos all pass
complete decoding. The 51 pairs contain 56 event-level registrations.
For two clip and event-name combinations, distinct registrations carry
different labels. We preserve their released reference bindings when
constructing the masked endpoint review.

\paragraph{Calibration of a video event reader.}
The released reference keys bind each label to a clip, an event contract
and an observation window. Of the 85 distinct keys, 23 have a unique
directly observable question with the same registered contract and
window in the available annotations. These cover both endpoints of
15 of the 56 registered events. A local Qwen3.8 reader sees 16 ordered
frames in the registered window and chooses yes, no or uncertain.
On the original reference videos it agrees with 16 of 23 endpoint
labels, disagrees with six and abstains on one. We use this calibration
to identify events for visual adjudication. The reader's agreement is
insufficient for a model ranking.

For the two registered T16 folder pairs, a masked visual inspection at
matched times confirms support on the downstream box in variants C03 and
C04, and separation in C05. Both generated videos for each contact
variant retain an upright folder that stays apart from the box.
EdenLive retains this separation in C05. In the corresponding CSVR
video the original folder disappears and its identity is unresolved.
These observations use the released Standard prompts and repeated guides.

\paragraph{Separating the source and the renderer.}
A mismatched contact has two possible origins. The simulation may
place the folder on the wrong side of the box, or the renderer may
lose a contact already present in the guide. We first compare the
simulated poses against the recorded poses and then render the
recorded trajectories directly.

\twocolumn[{\begin{minipage}{\textwidth}
\subsection{Replaying the support withdrawal}
\label{sec:folder-replay}
The released T16 trajectories track the folder, its moving support and a
downstream box. The folder lands on the box in C03 and stays clear in C05.
We replay the same recorded support motion twice in each case, changing
only when the folder and box receive their initial poses.
\par\medskip
\centering\includegraphics[width=.99\linewidth]{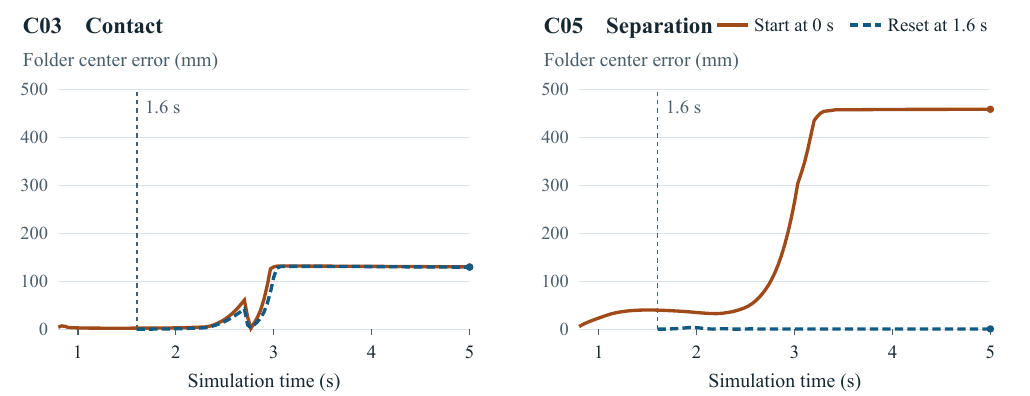}\par
\smallskip\raggedright\small
\textbf{Position error before and after support withdrawal.}
Each point measures the Euclidean distance between the simulated and
recorded folder centers at the same time. The solid curve follows a
simulation initialized at frame zero. The dashed curve starts from
the recorded poses at frame 48, just before withdrawal. The simulation
time axis uses the 30\,Hz pose records. Both panels use the same scale.
\end{minipage}\medskip}]

\paragraph{A small pose error changes the outcome.}
When the replay starts at frame zero, the simulated folder makes
contact in both cases. In C05, its center and inclination already
differ from the recorded pose by 39.7\,mm and $6.7^\circ$ at
1.60\,s. The folder reaches the box at 3.05\,s although the recorded
objects remain apart. At 5\,s the two folder centers are
458.8\,mm apart.

Starting from the recorded pose at 1.60\,s restores separation
and reduces the final C05 error to 0.4\,mm. The post-reset trajectory
still depends on the simulated contact forces and the prescribed support
motion. Only the starting pose comes from the recording.

\paragraph{Correct contact can coexist with position error.}
In C03 the two replays first touch the box at 2.77\,s to two decimal
places. Their final errors are 130.0 and 129.3\,mm, respectively.
The coarse contact label therefore agrees in both runs even though
the folder ends at different positions from the recorded one.
A smaller center error can leave the binary event unchanged.
Conversely, a correct event does not specify where a sliding folder
stops. The replay identifies the event from the simulated contacts
and compares positions against the time-aligned poses independently.

\par\newpage
\paragraph{Rendering the recorded motion.}
To remove the replay error from the rendering comparison, we project
the released poses into a shaded RGB view with a fixed camera.
One guide repeats its first frame. The other follows the recorded
motion. The two guides share their first 19 decoded frames.
Within each variant we keep the released initial image and a neutral
prompt fixed. We inspect the first five seconds of eight outputs
with the renderer labels masked.

In C03, both renderers keep the folder upright with a repeated
guide. With the moving guide, both show the support moving.
EdenLive shows contact and CSVR keeps the folder apart from
the box. In C05 the folder stays separated in all four clips.
The next comparison holds the moving guide fixed and changes
how strongly the renderer attends to it.

\paragraph{Why C05 matters.}
An output that always leaves the folder upright can agree with
C05 without reproducing the mechanism. The two recorded cases
jointly require a rotation that ends in contact and a separate
trajectory that avoids contact. This paired criterion prevents
an unchanged initial frame from counting as a solution.
The support is visible in both cases. Checking its motion alone
would accept both renderers on C03 even though they disagree
on what the folder does next.

\twocolumn[{\begin{minipage}{\textwidth}\captionsetup{hypcap=false}
\centering
\includegraphics[width=\textwidth]{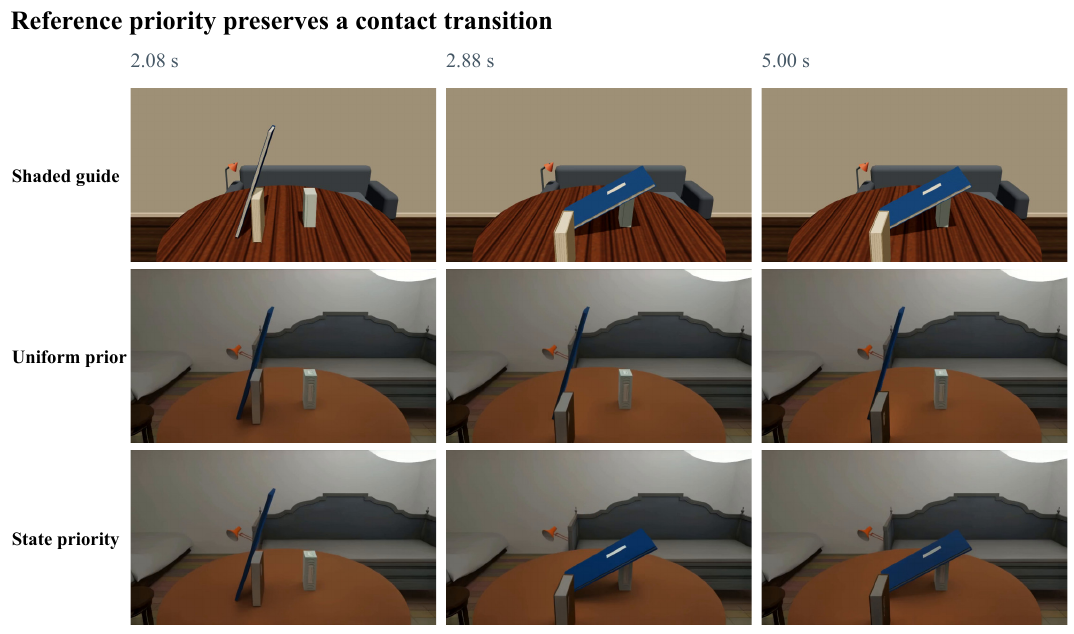}
\captionof{figure}{Fixed-budget reference weighting on the released C03 trajectory.
The blue folder falls onto the pale downstream box in the top-row guide.
Uniform weighting retains the initial folder angle as the support moves.
State priority preserves the rotation and the contact at the same times.}
\label{fig:t16-priority}
\end{minipage}\medskip}]

\paragraph{Reference priority at a fixed step count.}
We compare unit reference weighting with the four-step schedule
$(4,4,1,1)$ on the two recorded T16 trajectories. Both arms share
the same checkpoint, guide, prompt, seed and decoder. We decode all
676 frames and apply the same masked contact criterion. Uniform
weighting moves the support and leaves both folders apart from
their boxes. The prioritized arm recovers the missing C03 contact
and retains the C05 gap. Fig.~\ref{fig:t16-priority} traces the
contact case. This is a paired diagnostic of the reference prior
on recorded motion. The two weighting schedules share the same source poses,
so the reversal in C03 occurs in the rendering step. Both schedules
retain the C05 separation. Every output contains 169 frames.
The contact decision uses only the first five seconds, the same
interval used to compare the folder trajectories.
The four-step schedules change the weight of the reference
in the first two steps and leave the last two unchanged.
\par\smallskip
The three columns in Fig.~\ref{fig:t16-priority} distinguish the
initial support, the rotation during withdrawal and the terminal
contact. The two output rows remain aligned to the same source
clock throughout the comparison.

\par\newpage
\paragraph{Transfer to a second mechanism.}
We apply the same frozen schedules to the two gravity-conditioned
book guides above and decode the other 676 output frames. Both
arms show an upper book resting on the table at high gravity.
At low gravity the uniform arm loses the original upper group.
The prioritized arm preserves that group and its support relation.
Across these two motion-conditioned pairs, the early-step prior
preserves the source event contrast in both mechanisms. The high-gravity observation alone cannot distinguish
the schedules. The lower-gravity reference supplies the second
test because it requires the upper books to remain visible and
supported. Disappearance would leave the table clear while
violating this relation.

Together the two mechanisms provide four matched inputs per
schedule. We inspect each physical relation separately because
the folder turns onto a box and the books lose or retain vertical
support. These are two specific tests of contact and support. Broader trajectory comparisons use
all matched seeds and the motion errors in Table~\ref{tab:motion-pairs}.

\clearpage

\supplementpart{Streaming execution and delivery}

\section{Streaming traces and timing definitions}
\label{sec:delivery84}
We measure frame age for all 1,398 frames in the six primary online runs. For source frame $i$, let $c_i$ denote the
monotonic timestamp immediately before capture, and $b_i$ the local receipt
time of its browser presentation callback. The measured frame age is
\begin{equation}
a_i=b_i-c_i.
\end{equation}
It includes capture, transport, inference, decoding and browser delivery
along that frame's path. It does not identify the first semantically
correct response to an action. The source simulation advances with capture,
and the saved video uses a 24 FPS source clock; neither quantity is the
browser's delivered throughput.

\begin{figure*}[!tp]\centering
\includegraphics[width=\textwidth]{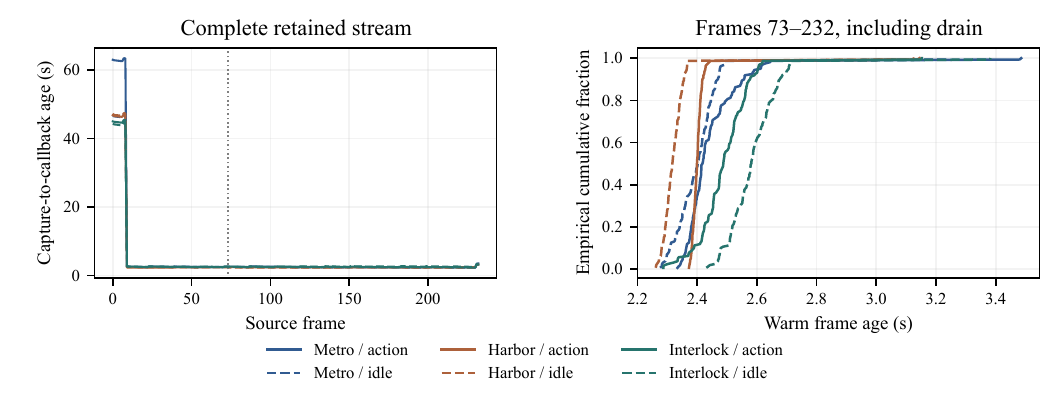}
\caption{All retained online frame ages and the warm empirical
distributions. The left plot includes startup and marks the warm boundary
at frame 73. The right plot includes frames 73--232, including drain.
Solid and dashed curves denote action and idle branches. The early startup
cost is visible rather than folded into steady-state throughput.}
\label{fig:delivery84}\end{figure*}
\begin{table*}[t]\centering\small
\begin{tabular}{lrrrr}\toprule
Online branch & Warm frames & Median age (s) $\downarrow$ & P95 age (s) $\downarrow$ & Maximum age (s) $\downarrow$\\\midrule
Metro / action & 160 & 2.418 & 2.613 & 3.486 \\
Metro / idle & 160 & 2.402 & 2.476 & 3.244 \\
Harbor / action & 160 & 2.399 & 2.428 & 3.145 \\
Harbor / idle & 160 & 2.317 & 2.365 & 3.128 \\
Interlock / action & 160 & 2.488 & 2.604 & 3.152 \\
Interlock / idle & 160 & 2.581 & 2.707 & 3.383 \\
\bottomrule\end{tabular}
\caption{Frame-age statistics recomputed from all six retained browser traces. Each run has 233 distinct callbacks; the warm subset is frames 73--232. Ages include the drained tail. Rows are different worlds or interventions and are not ranked as competing methods.}
\label{tab:ages84}\end{table*}

\paragraph{Startup, steady state and the tail.}
Each run has 233 unique callbacks. The first five chunks contain 73 frames;
the remaining 160 frames define the previously used warm interval.
Table~\ref{tab:ages84} recomputes its median, 95th percentile and maximum
directly from the complete traces. Warm medians range from 2.317 to
2.581 seconds, and maxima range from 3.128 to 3.486 seconds. The distributions
show both the central behavior and the drained tail. The corresponding
reported browser-callback throughput is 17.13--21.63 FPS on two H800s.

\paragraph{Controlled pipeline execution.}
The matched execution ablation holds the guide, weights, seeds, attention
state and three-step profile fixed while changing decode synchronization.
Warm valid-file throughput rises from 13.90 FPS under serialized decoding
to 25.07 FPS with overlap, a factor of 1.803. Its 95th-percentile file
publication interval falls from 1.154 to 0.647 seconds. This supplied-guide
measurement uses a different clock from online callbacks. Mean decoded
RGB difference is 0.571 on the 8-bit scale, so scheduling overlap is not
asserted to make the full stochastic renderer bitwise identical.

\paragraph{Relationship to the cold benchmark measurements.}
WorldModelBench cold timing starts before the child process is launched
and ends after independent validation of the complete output file.
It therefore includes imports, weight loading and preparation. The
two-H800 warm pipeline result, one-H800 resident baseline measurements,
and seven-profile cold benchmark table retain their separate hardware
and clock definitions. Their numerical differences reflect those operating
conditions, rather than contradictory definitions of the same FPS.

\paragraph{Supplementary experimental coverage.}
The following sections retain the complete seven-method WorldModelBench
comparison, the additional WMLE evaluations, the prospective priority
schedule study, the five-seed checkpoint comparison, per-object tracking
errors, native execution controls, and the source-level training records.
Best and second-best formatting applies only within compatible comparisons;
metric directions appear in table headings. Missing physical observations
and evaluator errors retain their original coverage definitions. The new
delivery plots are reanalyses of retained traces, not additional model runs.

\section{Delivery measurements and their limits}
Offline collision throughput is valid-file publication rate after five initial
chunks, including VAE decode, mux and drain. Every sample fully decodes to 729
frames with native 24 FPS timestamps; there is no interpolation, looping or
frozen-tail completion. The three-step schedule $(4,4,1)$ reaches 25.24 FPS on two H800s;
the faster schedule $(4,1,1)$ reaches 25.54 FPS but incorrectly makes the final wreck
upright. It is rejected despite higher speed.

The live experiments use a running two-client authoritative source room,
HTTP JPEG ingress and actual MediaSource playback. The direction of one turn
is sampled only after model readiness. Six subsequent actions are fresh inputs;
the model has no complete prerecorded future guide. The first nine frames form
an initialization prefix. Source capture, simulation, transport, bounded encoding,
queueing, denoising, decoding and callback transport are included in frame age.
All host processes use Linux \textsf{CLOCK\_MONOTONIC}. Browser callbacks retain
their own clocks but are timed at local transport receipt.

With separate encoding on the decoder GPU, warmed temporal shapes and duplicate
source rendering removed, the input rate is 24.01 FPS and the valid-file rate is 24.17 FPS. Every
one of 729 generated frames has a distinct presentation callback. After the first
73 frames, the median frame age is 2.418 seconds and its 95th percentile is 2.433 seconds. The final two callbacks wait
behind post-run work until about 13.15 seconds, reducing tail-inclusive callback
throughput to 17.23 FPS. A new actual neural run publishes EOS after decoder drain
and before post-run work: all 729 callbacks complete, file throughput is 24.23 FPS,
the median frame age is 2.492 seconds and its 95th percentile is 2.508 seconds, maximum age is 3.265 seconds and tail-inclusive
callback throughput is 23.35 FPS. Only two warmed frames exceed three seconds.
The visual shape failure persists. An independent installation of the same code
also completes 729 callbacks, with valid-file throughput of 24.23 FPS, median frame age of 2.493 seconds, 95th-percentile age of 2.509 seconds, maximum age of 3.116 seconds and browser callback throughput of 23.46 FPS. Its fresh source room initializes
from frame zero alone; this is a separate run, not a replacement of old traces.

A zero-shot one-latent chunk adaptation keeps the same latent history budget
but generates 92 segments. Its full 729-frame output reaches only 12.21 file FPS.
Browser playback stops after the first frame. Late decoded frames exhibit severe color artifacts. We count this trial as a playback failure.

Condition exposure after a command does not measure semantic response accuracy.
The final crate loses its solid shape; source multiplayer agreement therefore
does not certify neural cross-view identity or shared contacts. CPU and native
state checks are retained separately from neural visual review.

\section{Warm steady-state renderer performance}
\begin{table*}[t]
\centering\small\setlength{\tabcolsep}{4pt}
\begin{tabular}{llrrrrr}
\toprule
Environment & Execution & Denoise (ms) $\downarrow$ & Decode (ms) $\downarrow$ & Interval (ms) $\downarrow$ & P95 (ms) $\downarrow$ & FPS $\uparrow$\\
\midrule
Shipyard contact & Sequential & \textbf{618.50} & \underline{520.00} & \underline{1144.79} & \underline{1163.54} & \underline{14.01}\\
Shipyard contact & Pipelined & \underline{636.00} & \textbf{511.00} & \textbf{629.51} & \textbf{649.19} & \textbf{25.45}\\
\midrule
Cloth manipulation & Sequential & \textbf{621.50} & \textbf{516.00} & \underline{1142.28} & \underline{1150.57} & \underline{14.04}\\
Cloth manipulation & Pipelined & \underline{631.00} & \underline{528.00} & \textbf{630.35} & \textbf{644.76} & \textbf{25.55}\\
\midrule
Shared-world interlock & Sequential & \textbf{628.00} & \textbf{502.00} & \underline{1134.07} & \underline{1138.07} & \underline{14.10}\\
Shared-world interlock & Pipelined & \underline{640.00} & \underline{504.00} & \textbf{639.62} & \textbf{656.51} & \textbf{25.04}\\
\bottomrule
\end{tabular}
\caption{Six new native renderer calls, three same-hardware pairs and one generation seed. Each produces 233 frames at $960\times544$. Timing omits five initial chunks; the ten remaining chunks include all 160 final frames. Denoise includes the reference pass; Decode includes decoder-worker processing and MP4 packaging. Interval is consecutive decoded-file publication time, and P95 is its within-run 95th percentile. FPS is 160 divided by the full warm publication interval. Bold/underline identify the smaller/larger measured time or higher/lower throughput within each environment; small service-time differences are not interpreted as isolated algorithmic improvements.}
\label{tab:warm87}
\end{table*}

\begin{figure*}[!tp]\centering
\includegraphics[width=\textwidth]{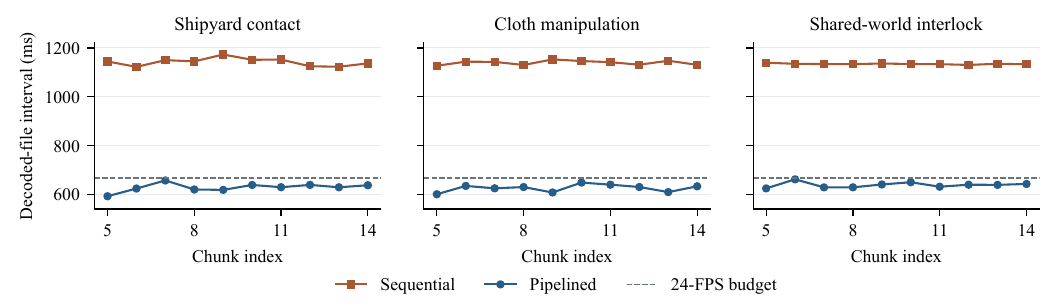}
\caption{Every measured warm publication interval in three new paired
execution tests. Points are the ten actual intervals after the five-chunk
warm-up, including the final chunk. A 16-frame chunk has a 666.67 ms budget
at 24 FPS. Pipelined output sustains approximately 630--640 ms per chunk,
while sequential decoding requires approximately 1140 ms. These clocks
measure decoded-file publication cadence.}
\label{fig:warm87}\end{figure*}

\paragraph{Protocol.}
We freeze three environments and six calls before execution: a shipyard
contact mechanism, cloth manipulation and a shared-world interlock.
Each scene is tested with sequential and pipelined decoding on the same two
physical H800s. Call order alternates across environments. The scene,
coarse-RGB guide, photographic anchor, text, adapters, three-step sampling
schedule, target seed and decoder seed remain fixed within each pair.
The history window contains five chunks with two initial sink chunks;
decoder left context is one latent frame with zero future look-ahead.
Inputs are supplied and pre-encoded before the measured interval.

Each call produces 233 frames at $960\times544$ and a 24-FPS source timebase.
The first five chunks contain 73 frames; the final ten contain 160.
Let $u_k$ be the monotonic-clock publication time of chunk $k$, with indices
starting at zero. Warm throughput is $160/(u_{14}-u_4)$, and the ten measured
intervals are $u_k-u_{k-1}$ for $k=5,\ldots,14$. All final frames are included.
CUDA synchronization brackets the recorded denoising duration. Its reference
pass is already included and is not added a second time. Decoder-worker
duration includes decoding and MP4 packaging. Publication additionally
includes interprocess receipt of the playable file. These measurements
exclude process startup, weight loading, initial compilation, complete guide
preparation and final whole-file stitching.

\paragraph{Results and interpretation.}
Pipelined warm throughput ranges from 25.04 to 25.55 FPS across the three
environments, with median 25.45 FPS. Sequential throughput ranges from
14.01 to 14.10 FPS, with median 14.04 FPS. The ratio of median rates is $1.81\times$
(Table~\ref{tab:wmb74}b). Taking the speedup within each scene
before computing the median gives $1.82\times$. The median of the three within-run median publication
intervals is 630.35 ms under pipelining and 1142.28 ms under sequential
decoding. Corresponding pipelined denoising and decoder-worker service
medians are 636 and 511 ms. The benefit comes from overlapping these stages;
it is not a proportional reduction in either stage's computation.
Each P95 in Table~\ref{tab:warm87} uses the ten intervals of that individual
run. No confidence interval over independent repeat or generation seeds is
inferred from these three environments.

All six outputs passed checks on frame count, decoding and timestamps.
The mean absolute RGB difference between corresponding frames averages
0.317 on the 0--255 scale across the three pairs. For timing we count
15 publication events per run. We exclude 14 intermediate files created
during repackaging because they contribute no additional decoded frames.
We made one model call per configuration and scene.

\paragraph{Clock boundaries.}
The approximately 630 ms result is a steady-state chunk interval, and the
636 ms result is synchronized denoising service. Neither is
source-capture-to-browser age, request-to-first-frame time or semantic
action-response latency. The six retained online traces separately measure
17.13--21.63 callback FPS and 2.32--2.58 s median capture-to-callback age.
Single-H800, external-renderer and cold-start measurements retain their own
hardware, codec, sampling and clock definitions below. The separate single-scene overlap test uses a different
run of the shipyard sequence.

\section{Native external-renderer runtime}
\begin{table}[t]
\centering\small\setlength{\tabcolsep}{3pt}
\begin{tabular}{lrrrr}
\toprule
Renderer & Steps & RGB (s) $\downarrow$ & Full (s) $\downarrow$ & FPS $\uparrow$\\
\midrule
EdenLive 5B & 4 & 36.16 & 42.11 & 5.53\\
\midrule
LTX teacher 22B & 8 & \underline{85.04} & \underline{86.56} & \underline{2.69}\\
LTX student 22B & 3 & \textbf{46.35} & \textbf{67.53} & \textbf{3.45}\\
\bottomrule
\end{tabular}
\caption{Native offline runtime on one H800, 233 frames at $960\times544$.
RGB and Full measure parent launch to first GPU-decoded RGB and full valid-file
completion, including model loading and guide preparation; FPS is 233 divided
by completion time. LTX reports medians over three scenes; EdenLive uses one
separate port-scene cold probe. This table measures cold process execution,
not resident streaming throughput or action-response latency. Emphasis compares only the matched three-scene LTX pair. The separate one-scene Eden probe is not ranked against those medians.}
\label{tab:runtime74}
\end{table}

All measured clips use original port, road-collision or industrial-fire
conditions, seed 42, 233 frames, 24 FPS and $960\times544$ output. Each call
uses one physical H800. LTX teacher and student share each scene's coarse
RGB guide, appearance anchor and prompt. Their eight-step and three-step
profiles retain the deployed adapters and their respective native runtimes.
Full output decoding, frame count and presentation timestamps pass for all
six LTX calls. An earlier student process stopped before loading the model and produced no inference measurements.

\paragraph{Cold process execution.}
Table~\ref{tab:runtime74} starts timing immediately before launching the inference process. It includes imports, model loading, guide preparation, inference and file completion. Across three scenes, the student reaches its
first GPU-decoded RGB at a median 46.35 seconds and completes its file at
67.53 seconds. Teacher medians are 85.04 and 86.56 seconds. EdenLive's
separate port-scene cold probe reaches GPU-decoded RGB at 36.16 seconds and
the complete valid file at 42.11 seconds. This is one Eden cold probe,
compared with three-scene LTX medians; no scene-independent cold ranking is
inferred. The video, model and sampler sizes differ between implementations.

\paragraph{Resident and chunk measurements.}
EdenLive is also loaded once for three scene conditions, with one warm-up
and three measured calls per scene. Across nine measured calls, median
request-to-GPU-RGB time is 21.28 seconds, request-to-CPU-RGB time is
25.55 seconds and request-to-valid-file time is 27.14 seconds. The latter
corresponds to 8.59 FPS. Its native generation interval, including prompt
encoding, proxy encoding and full VAE decoding, gives 11.39 FPS. The native
offline strategy commits all 20 latent chunks before decoding the complete
RGB tensor. There is therefore no five-chunk-warm RGB emission statistic
for this strategy. All twelve warm-up and measured encoded outputs exactly
reproduce the corresponding original matched-video SHA hashes.

For the single-H800 LTX student, the median valid-file chunk throughput
after five initial chunks is 14.58 FPS over three scenes. The first playable
chunk arrives a median 1.54 seconds after its native rollout begins; this
rollout clock excludes complete future-guide preparation. The 233-frame
rollout gives a median 13.70 FPS including its initial and final chunks.
These chunk statistics and Eden's full-request statistics have different
boundaries. The primary paper's two-H800 fresh-input experiments separately
measure capture, file and browser clocks.

Peak sampled device-wide NVML memory across the three native LTX scenes is
70.77 GiB for the student and 75.22 GiB for the teacher. Eden's measured
peak is 38.18 GiB. LTX sampling targets 0.2-second intervals and Eden targets
0.05-second intervals. These are sampled physical-device peaks, rather than
allocator guarantees. None of these offline probes measures semantic
action-response latency.

\section{Controlled decode-overlap ablation}
The PSE ablation freezes one shipyard input and two executions before generation:
normal asynchronous decoding and a serialized variant that waits for every
submitted decode to finish before denoising the next chunk. The original
offline shipyard video is a reproducibility reference, not the timing baseline.
A fresh asynchronous repeat and the serialized run use the same two physical
GPU UUIDs, input hashes, task adapter, sampling settings, caches, seeds and
15-chunk source. Only decode synchronization changes. Both fully decode 233
frames. Warm valid-file rates are 25.065 and 13.904 FPS, respectively, with P95
publication intervals 0.647 and 1.154 s. Cold job times are 61.87 and 69.04 s.

The speed ratio is 1.803 for this one case/pair. Decoded RGB is not bitwise
identical. Of 233 frames, 38 match exactly. Across all frames, the mean absolute difference is 0.571, with RMSE 1.255 and maximum absolute difference 42 on the 0--255 scale. This numerical
comparison is not a perceptual-quality or physical-equivalence proof. All
future control frames are supplied in this ablation; online timing remains a
separate measurement. The earlier 729-frame sampling/priority development
comparison is retained below.
\begin{table}[t]
\centering\small
\begin{tabular}{lrrl}
\toprule
Configuration & FPS $\uparrow$ & P95(s) $\downarrow$ & Final pose\\
\midrule
4 steps, $(4,4,1,1)$ & 20.31 & 0.796 & Roof-down\\
3 steps, $(4,4,1)$ & \underline{25.24} & \underline{0.642} & Roof-down\\
3 steps, $(4,1,1)$ & \textbf{25.54} & \textbf{0.639} & Upright error\\
\bottomrule
\end{tabular}
\caption{Matched 729-frame collision runs on two H800s, $960\times544$,
two latent frames per chunk, one latent frame of left context and no look-ahead.
P95 measures valid-file publication intervals after five initial chunks.
Guides are pre-encoded; pose labels are qualitative development-case reviews.
The fastest profile has an incorrect upright aftermath and is rejected. Emphasis ranks measured execution only; the qualitative final-pose labels remain a separate correctness check.}
\label{tab:speed48}
\end{table}

\section{Latency with arriving simulator frames}
\label{sec:reference-staging103}

\paragraph{Paired live protocol.}
We repeat the two solid-guide interactions from
Sec.~\ref{sec:live-object-surfaces}, with two seeds and command times
per scene. Each scene and seed group supplies one original and one staged
stream on the same pair of H800 GPUs. Half the groups run staging first.
The source advances the physics solver by twenty steps for each frame
and targets a wall-clock pace of 24 captures per second. The anchor,
text, solver, camera, denoiser and decoder are shared within each pair.
The first nine guide frames initialize the renderer. Each remaining
guide frame arrives individually after model readiness.

\paragraph{Causal host staging.}
The original encoder retains decoded JPEGs and repeats pixel preparation
for each 25- or 33-frame window. The staged encoder normalizes each new
frame to BF16 in host memory as it arrives and retains the overlapping
normalized tensors. When the last required frame arrives, it assembles
the window in pinned memory and submits a single asynchronous transfer
to the encoder GPU. The VAE consumes the same ordered frames with the same
temporal context. Bounded history is evicted after each submission.

\paragraph{Content equivalence.}
The four pairs match all 932 native states, camera poses and input JPEGs.
All 60 corresponding reference blocks contain identical BF16 latents.
Each browser presents all 233 frames. We compare frame pixels from the
fragment payloads after packet-only concatenation. 350 of 932 matched delivered frames decode to identical RGB pixels. The largest per-clip mean absolute 8-bit channel difference is 1.61. The maximum single-channel difference is 59.

\paragraph{Timing protocol.}
We exclude five initial blocks and retain the ten subsequent 16-frame
blocks. File throughput measures the intervals between decoded-file
publications. Browser throughput uses the interval between the first and
last warm frame callbacks. Stage measurements share a monotonic host clock.
We report the one-way source frame age and treat the time before the
last required input separately from model computation. Warm
measurements begin after checkpoint loading.

\begin{figure*}[!tp]
\centering
\includegraphics[width=\textwidth]{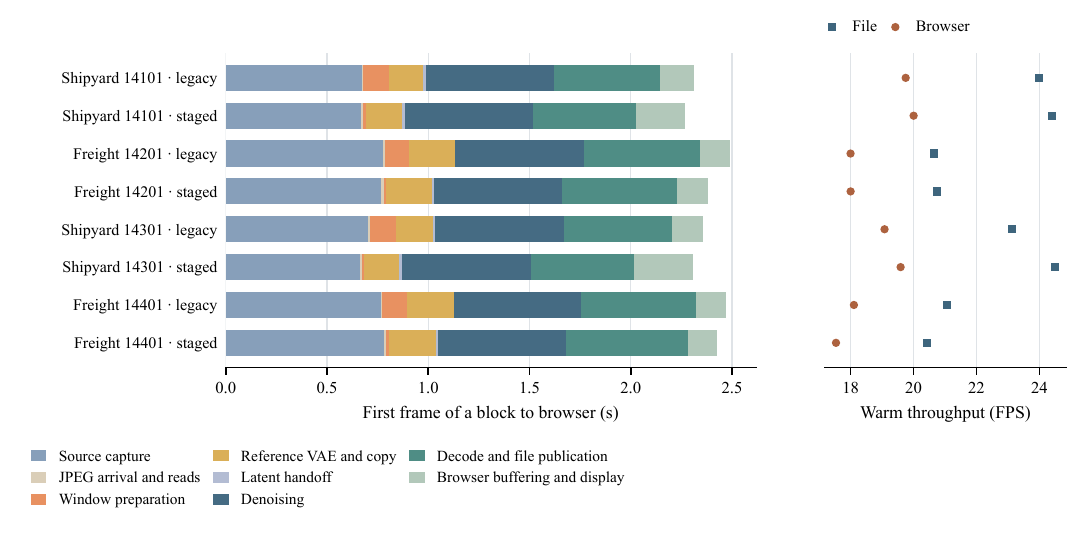}
\caption{From simulator capture to browser presentation. Each bar averages ten warm 16-frame blocks and
follows the first frame in a block. The file and browser throughput
markers are computed from the corresponding warm interval of each run.}
\label{fig:reference-staging103}
\end{figure*}

\paragraph{Results.}
Reference latency falls by 96--125 ms across the four
pairs. Median reference latency is 335.7 ms
with original preparation and 223.6 ms
with staging. Browser frames arrive a median 53 ms earlier across pairs.
Warm browser throughput is 18.59 FPS and
18.79 FPS, respectively.
Fig.~\ref{fig:reference-staging103} shows that capture, denoising
and decoding account for most first-frame delay in both profiles.
The pre-encoded throughput experiment in the main paper measures
block availability with reference latents already resident.

\begin{table*}[!tp]
\centering\small
\setlength{\tabcolsep}{6pt}
\begin{tabular}{lrrrrr}\toprule
Preparation & Window (ms) $\downarrow$ & Capture to latent (ms) $\downarrow$ &
File FPS $\uparrow$ & Browser FPS $\uparrow$ & Frame age (ms) $\downarrow$\\\midrule
Original & \underline{126.0} & \underline{335.7} & \underline{22.09} & \underline{18.59} & \underline{2384.8} \\
Staged & \textbf{11.4} & \textbf{223.6} & \textbf{22.58} & \textbf{18.79} & \textbf{2325.3} \\
\bottomrule\end{tabular}
\caption{Warm medians across four fresh live runs per arm on matched H800 pairs.
Window timing covers final assembly through VAE submission. Capture to latent
starts at the last required source capture's completion and ends at the
reference encoder's result. Frame age spans the native capture start to the
host receipt of the corresponding browser callback.}
\label{tab:reference-staging103}
\end{table*}

\section{Projection precision in live serving}
\label{sec:precision104}

\paragraph{Post-fusion scaling.}
We compare BF16 with FP8 in the two feed-forward matrices per video block
and with FP8 in those matrices plus the self- and text-attention
projections. Each profile starts from the same weights after adapter fusion.
For a token vector $x_t$ and a weight row $w_j$, set
$s_t=\max(\|x_t\|_\infty,\epsilon)/448$ and
$r_j=\max(\|w_j\|_\infty,\epsilon)/448$, with $\epsilon=10^{-12}$.
We store $Q(w_j/r_j)$ once and compute $Q(x_t/s_t)$ at each call, where
$Q$ clips to the finite E4M3 range and rounds to the FP8 representation.
The scaled product returns
$s_t r_j\langle Q(x_t/s_t),Q(w_j/r_j)\rangle+b_j$ in BF16 for output
channel $j$ with bias $b_j$. All three profiles share the same
attention rule, layer normalization, VAE, text encoder and sampler.

\paragraph{Matched execution.}
Each of the four action settings uses one H800 pair across all three
profiles. The twelve 233-frame streams use the staged encoder of
Sec.~\ref{sec:reference-staging103} and retain the same 60 guide
blocks per profile. Source JPEGs, camera poses, simulator states and
BF16 guide tensors match exactly across the arms. The browser receives all
233 frames per stream. Warm evaluation uses the final ten blocks.
The AI-assisted outcome inspection uses masked precision labels, an
initial frame and three late frames at identical source times. A shipyard
outcome requires a visible persistent opening and displaced masonry.
A freight outcome requires a raised gate and a recognizable crate
beyond the stops.

\begin{figure*}[!tp]
\centering
\includegraphics[width=\textwidth]{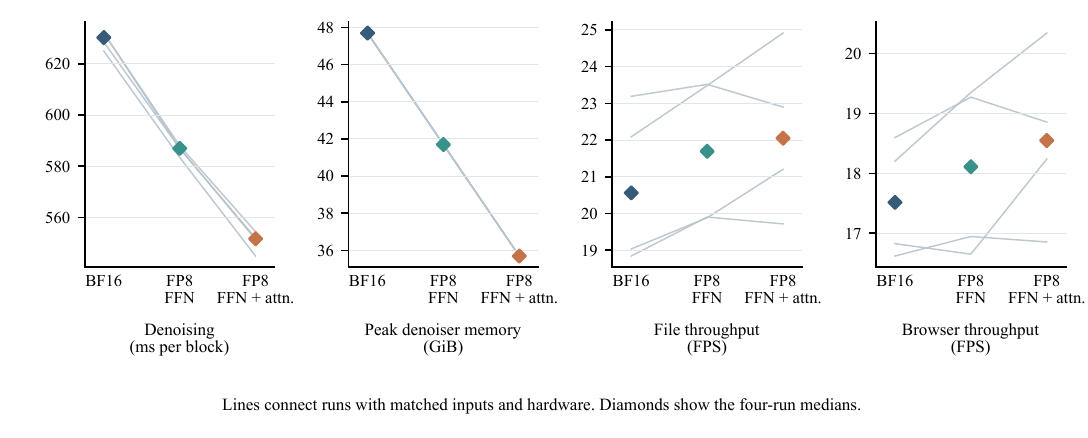}
\caption{Warm denoising, memory and throughput under matched live inputs.
Thin connections join settings with identical input, seed and GPU pair.
Diamonds mark the run medians for each configuration.}
\label{fig:precision104-timing}
\end{figure*}

\paragraph{Kernel and system timing.}
At 1,020 tokens, the two feed-forward projection shapes take
0.271 and 0.257 ms
with random BF16 operands and 0.168 and
0.217 ms with row-scaled FP8, including
activation quantization. Applying FP8 to the feed-forward and attention
projections reduces median live denoising by 12.5\% and peak
allocated denoiser memory by 12.0 GiB.
The decrease in warm denoising spans 77--80 ms across pairs.
Browser throughput changes from 17.52 to
18.55 FPS. Across matched pairs, feed-forward
FP8 shortens median frame age by 66 ms. With additional attention
quantization, the median change in frame age is +2 ms.
Table~\ref{tab:precision104} records
the physical outcome counts and Fig.~\ref{fig:precision104-timing}
shows the individual pairs. Across matched BF16 and FP8 clips, the
largest clip-level mean RGB deviation is 6.13 intensity
levels on the 8-bit scale.

\begin{table*}[!tp]
\centering\small
\setlength{\tabcolsep}{4.2pt}
\begin{tabular}{lrrrrrr}\toprule
Precision & \shortstack{Denoising\\(ms) $\downarrow$} &
\shortstack{Peak memory\\(GiB) $\downarrow$} &
\shortstack{File\\FPS $\uparrow$} &
\shortstack{Browser\\FPS $\uparrow$} &
\shortstack{Frame age\\(ms) $\downarrow$} & \shortstack{Late outcome\\count $\uparrow$}\\\midrule
BF16 & 630 & 47.7 & 20.56 & 17.52 & \underline{2360} & \textbf{4} \\
FP8 feed-forward & \underline{587} & \underline{41.7} & \underline{21.69} & \underline{18.11} & \textbf{2316} & \textbf{4} \\
FP8 feed-forward and attention & \textbf{552} & \textbf{35.7} & \textbf{22.05} & \textbf{18.55} & 2368 & \textbf{4} \\
\bottomrule\end{tabular}
\caption{Four matched runs per precision. Denoising covers the current reference pass and
three target updates per block. Peak memory is PyTorch's allocated memory on
the denoising GPU during generation. FPS and frame age use the warm interval.
The final column counts qualified outcomes out of four. Bold and underline
indicate the best and second distinct values.}
\label{tab:precision104}
\end{table*}

\begin{figure*}[!tp]
\centering
\includegraphics[width=.93\textwidth,height=.42\textheight,keepaspectratio]{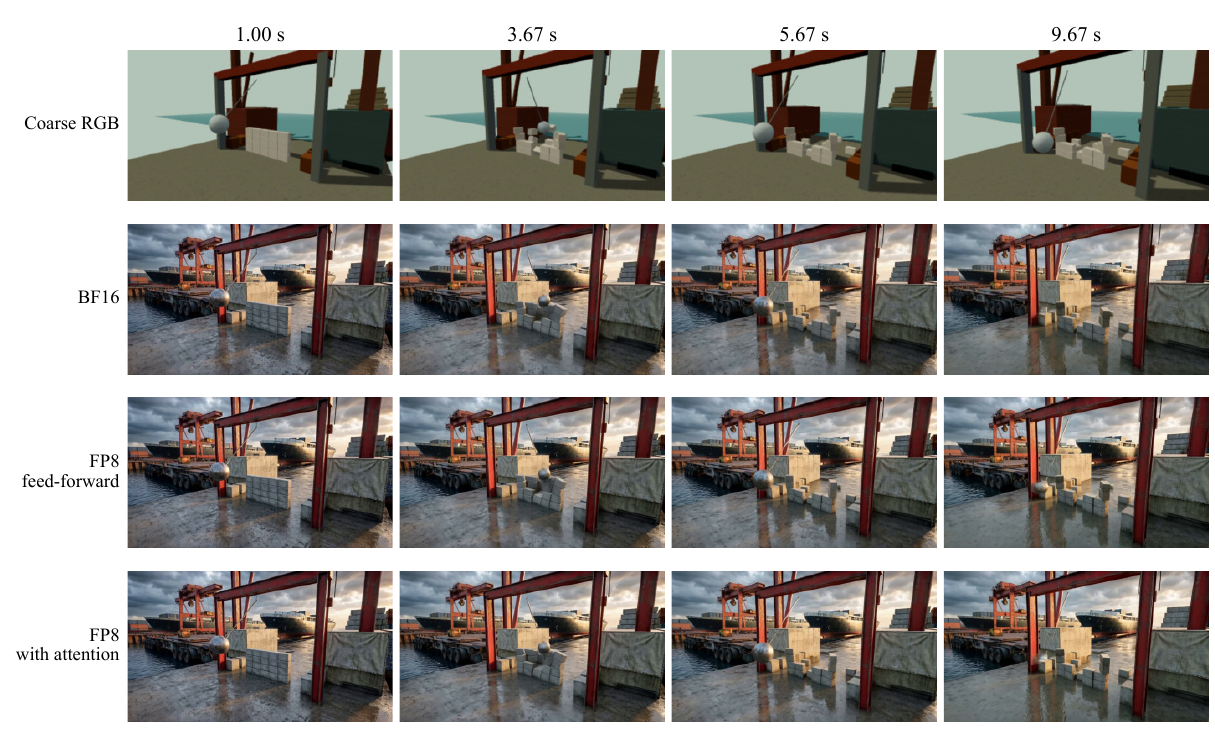}
\par\medskip
\includegraphics[width=.93\textwidth,height=.42\textheight,keepaspectratio]{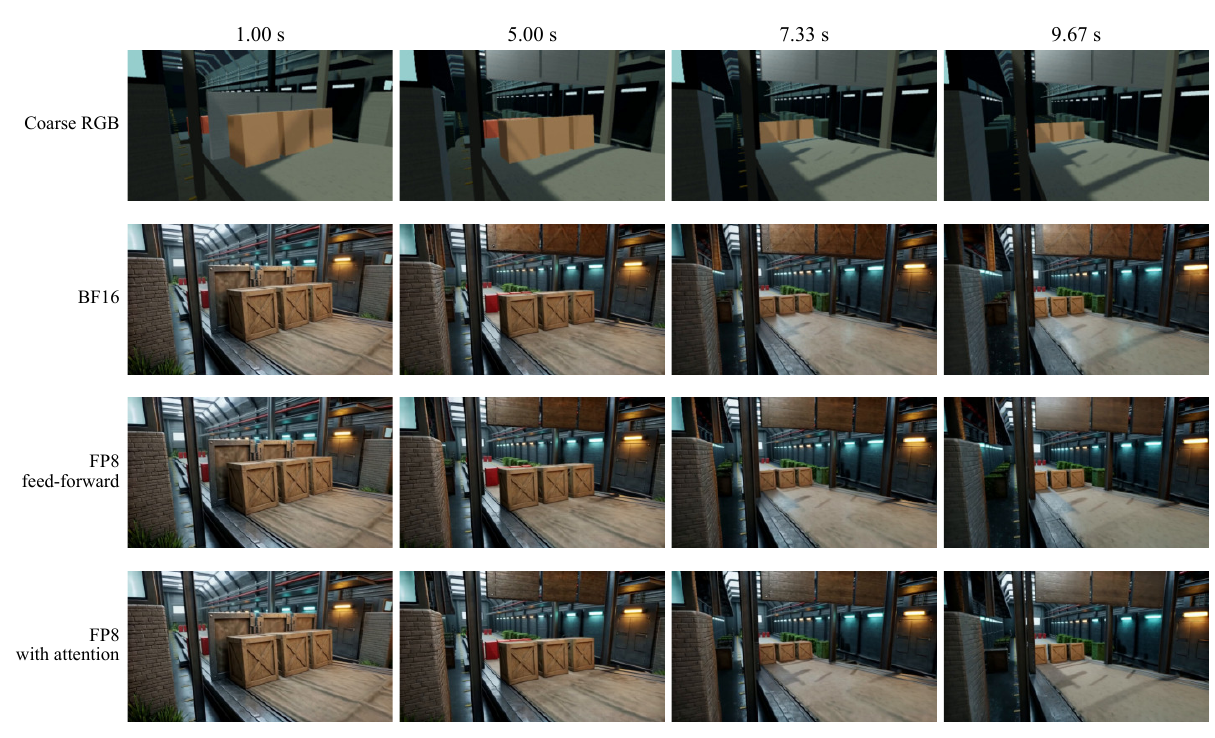}
\caption{Delivered video frames at matched source times. The shipyard pendulum displaces masonry (top)
and the freight gate releases wooden crates (bottom). Each panel shows
the arriving RGB guide and the three matched model variants.}
\label{fig:precision104-sequences}
\end{figure*}

\section{Early observations from simulator events}
\label{sec:early105}

\paragraph{Event-triggered output.}
A new simulator observation can arrive before the renderer's
16-frame block is complete. We test if a temporary one-latent pass can
show its consequence sooner. The serving process reads the native
state accompanying the first eight source frames in the block. It
starts a preview if the first threshold crossing occurred in that
half. The preview takes the shorter causal RGB prefix, the first
noise latent of the original block and the previously committed K/V.
It runs the same reference pass and three denoising updates over one
latent. It decodes eight frames with one latent of left context.
The ordinary pass still consumes the complete block and commits its
K/V. If a preview was sent, the ordinary decoder publishes the latter
eight frames of that block and continues with normal output.

\paragraph{Paired controls.}
Each pair shares the two H800s, guide pixels, full-block noise, source
trajectory and broad FP8 projection profile from Sec.~\ref{sec:precision104}.
Four action settings place the shipyard displacement or freight
threshold in the first half-block. Two additional settings place it in
the latter half. Each stream delivers 233 frames. We first test all
six pairs at the short path's first use. We repeat the four eligible
pairs after two synthetic warm-up calls in both arms using a 510-token
query and the full 12,240-token history. The warm-up values are
discarded before serving.

\begin{figure*}[!tp]
\centering
\includegraphics[width=\textwidth]{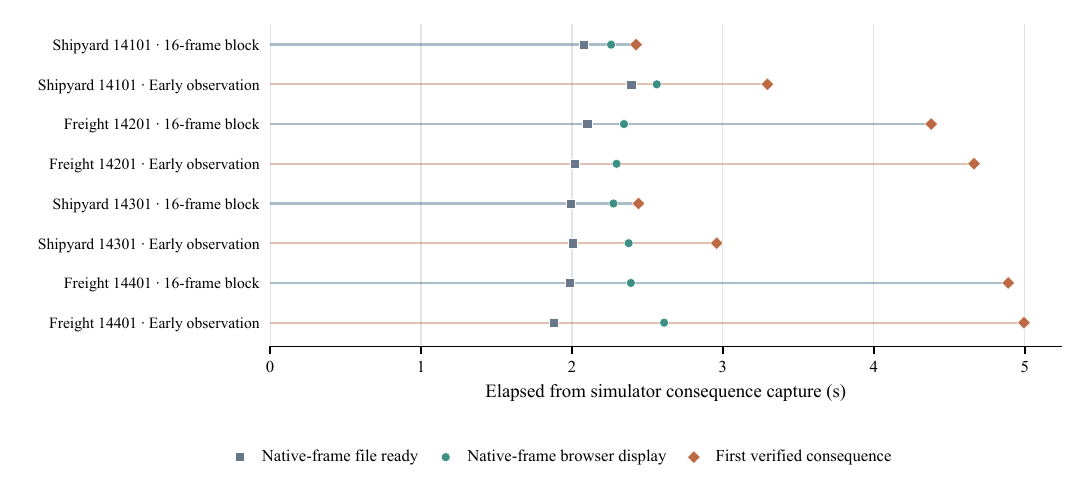}
\caption{File availability, browser display and the first verified consequence.
All clocks begin when source capture starts at the native threshold.
The first two markers track the same frame index. The diamond uses the
first visible frame that satisfies the masked review criterion.}
\label{fig:early105-time}
\end{figure*}

\paragraph{State and presentation verification.}
All 2,330 matched source frames share simulator states, camera poses
and identical JPEGs. All 150 corresponding committed BF16 blocks
match exactly, including every block after the alternate pass. The two
late-phase cases follow regular block delivery. All 20 videos meet the
expected frame count and all 4,660 frames have browser callbacks.
An AI-assisted review with hidden condition labels verifies
the required late state in 20 videos. In the warmed trials,
we inspect from the native threshold at four-frame intervals and
require two consecutive positive samples for a verified consequence.
Fig.~\ref{fig:early105-time} reports the callback of the first
of these two samples.

\paragraph{Timing and continuity.}
Preview denoising takes 546--561 ms on
first use and 382--393 ms after warm-up.
In the warmed cohort, the matched native-frame file is available
earlier in 2 of four pairs and its browser callback arrives
earlier in 1 pair. The median paired callback time
increases by 161 ms.
The preview contains the first verified consequence in 0
of four warmed trials. For the first verified consequence, the
preview policy adds 0.10--0.87 s across
the four pairs, with a median of 0.40 s.
At the splice back to the ordinary pass, adjacent-frame RGB mean
absolute distance is 6.90--8.54 on the 8-bit
scale, compared with 1.17--2.99 at the same
frame indices in the regular stream. The preview latent waits
121--235 ms for the denoiser. Decoder submission to file
availability takes 0.87--1.27 s, including queuing,
decoding and muxing.

\begin{table*}[!tp]
\centering\small
\setlength{\tabcolsep}{6pt}
\begin{tabular}{lrrrrr}\toprule
Output policy & File (s) $\downarrow$ & Display (s) $\downarrow$ &
Verified outcome (s) $\downarrow$ & Browser FPS $\uparrow$ & Late outcome $\uparrow$\\\midrule
16-frame blocks & \underline{2.03} & \textbf{2.31} & \textbf{3.41} & \underline{17.70} & \textbf{4} \\
Early observation & \textbf{2.01} & \underline{2.47} & \underline{3.98} & \textbf{18.01} & \textbf{4} \\
\bottomrule\end{tabular}
\caption{Four warmed pairs. File and Display time the segment and callback
that carry the frame at the native state threshold. Verified outcome uses
a visually qualified observation. All three times start at capture of
the threshold frame. Browser FPS spans displayed frame indices 73--232.
Late outcome counts qualified trials out of four.}
\label{tab:early-observation105}
\end{table*}

\begin{figure*}[!tp]
\centering
\includegraphics[width=.94\textwidth,height=.42\textheight,keepaspectratio]{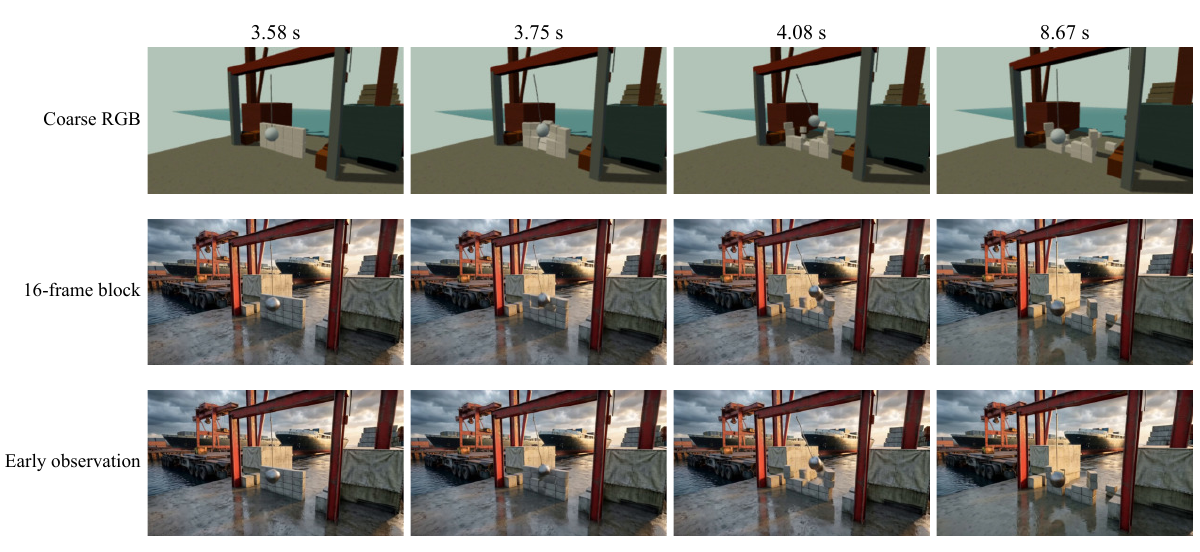}
\par\medskip
\includegraphics[width=.94\textwidth,height=.42\textheight,keepaspectratio]{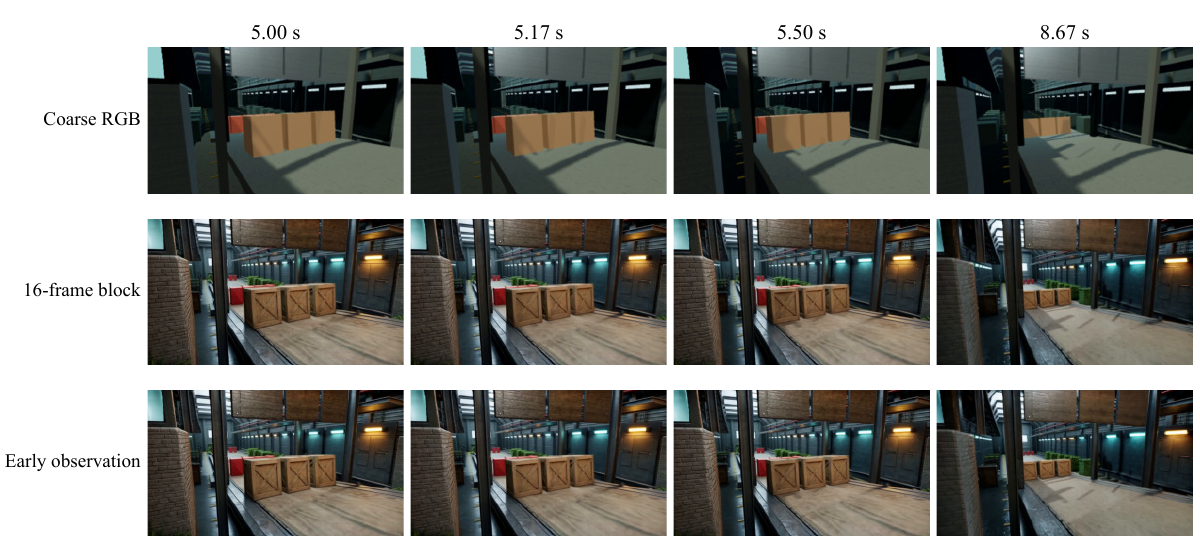}
\caption{Matched frames around the native event. The shipyard is above the freight gate. Model
rows use the same arriving guide and display packet pixels. The last
column shows the persistent state after the regular stream resumes.}
\label{fig:early105-frames}
\end{figure*}

\section{Codec placement and scheduling}
\label{sec:codec106}

\paragraph{Two-GPU layouts.}
With newly arriving simulator frames, guide encoding and video decoding
can overlap the denoiser. We place the denoiser on the first H800 and
both codecs on the second. We compare separate codec processes with
one process containing separate CUDA streams for the two VAEs.
One shared-context profile gives the streams equal priority. The
other raises the decoder stream priority. Each codec synchronizes
its own stream before returning output. The same pinned-host reference
staging, FP8 denoiser, 16-frame blocks, decoder weights and browser
transport are used by all arms.

\paragraph{Encoder isolation.}
An independent cohort keeps the two codec processes and moves the
reference encoder to a third H800. The denoiser and decoder retain
their physical devices. The third H800 is reserved during the
two-GPU control. Each cohort contains four matched scene and seed
settings covering the shipyard and the freight gate. All 20 streams
present 233 frames. 5 attempts interrupted before model readiness
are preserved in the experiment records and repeated on their original
GPUs. All throughput measurements begin after five blocks.

\paragraph{Output equivalence.}
Across the 12 pairwise comparisons, 2,796 source JPEGs
and 180 BF16 guide blocks match. The denoiser commits
180 matching blocks. We decode the browser's packet
payloads for comparison. 912 paired output frames
have exactly matching pixels, with a maximum clip-level mean absolute
RGB deviation of 1.69 on the 8-bit scale.
All 20 streams qualify in an AI-assisted review
of initial and late states with layout labels hidden.

\begin{figure*}[!tp]
\centering
\includegraphics[width=\textwidth]{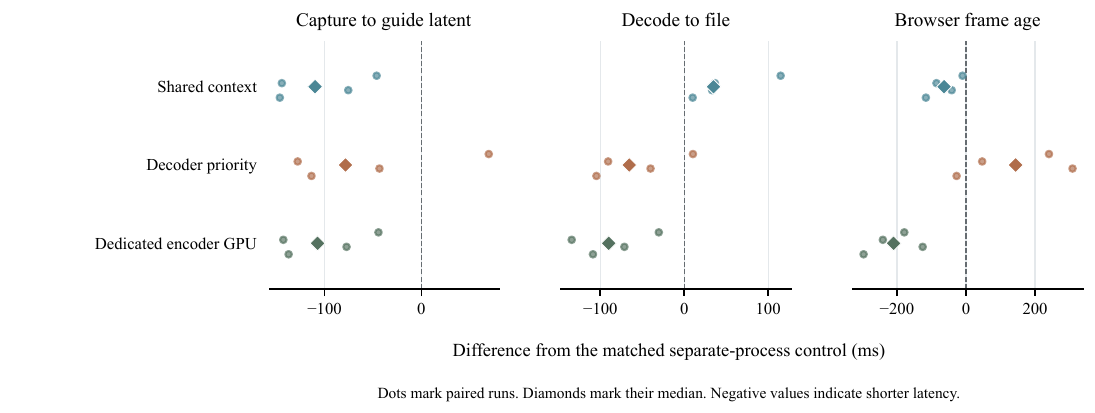}
\caption{Warm paired stage timing across codec placements. Every point compares a fresh stream
with its matched separate-process control. Time decreases to the left.}
\label{fig:codec106-timing}
\end{figure*}

\paragraph{Stage and browser timing.}
On two GPUs, sharing a context changes capture-to-latent time by
-110 ms, decode-to-file time by
+35 ms and browser frame age by
-63 ms in matched medians.
Raising decoder priority changes decoder execution by
-65 ms and browser frame age by
+144 ms. Warm submission-to-worker wait has
median 1.6--1.7 ms across the two-GPU
layouts. On the dedicated encoder, paired median changes in
capture-to-latent and decode-to-file are
-107 and -90 ms.
The corresponding browser frame age and presentation rate change by
-210 ms and -0.05 FPS.
Figure~\ref{fig:codec106-timing} shows the spread across all settings.

\begin{table*}[!tp]\centering\small
\setlength{\tabcolsep}{5pt}
\begin{tabular}{lrrrrrr}\toprule
Codec layout & GPUs & \shortstack{Capture to latent\\(ms) $\downarrow$}
  & \shortstack{Decode to file\\(ms) $\downarrow$} & \shortstack{File rate\\(FPS) $\uparrow$}
  & \shortstack{Browser rate\\(FPS) $\uparrow$} & \shortstack{Frame age\\(ms) $\downarrow$}\\\midrule
\multicolumn{7}{l}{\textit{Identical two-GPU layouts}}\\
Separate processes & 2 & 299 & \underline{604} & 21.50 & \underline{18.43} & \underline{2310} \\
Shared context & 2 & \textbf{190} & 641 & \underline{21.76} & 17.47 & \textbf{2257} \\
Decoder priority & 2 & \underline{231} & \textbf{535} & \textbf{22.35} & \textbf{18.45} & 2448 \\
\midrule
\multicolumn{7}{l}{\textit{Physical encoder isolation}}\\
Separate processes & 2 & \underline{286} & \underline{599} & \underline{21.75} & \underline{18.43} & \underline{2332} \\
Dedicated encoder GPU & 3 & \textbf{179} & \textbf{510} & \textbf{21.96} & \textbf{18.45} & \textbf{2097} \\
\bottomrule\end{tabular}
\caption{Warm medians over four matched scene and seed settings per layout.
Capture to latent starts at the last input frame's capture completion.
Decode to file includes queueing, VAE, video encoding, and packet publication.
Frame age is capture start to browser presentation receipt for the same index.
Bold and underlined values rank layouts within each cohort.}
\label{tab:codec106}
\end{table*}

\begin{figure*}[!tp]
\centering
\includegraphics[width=\textwidth]{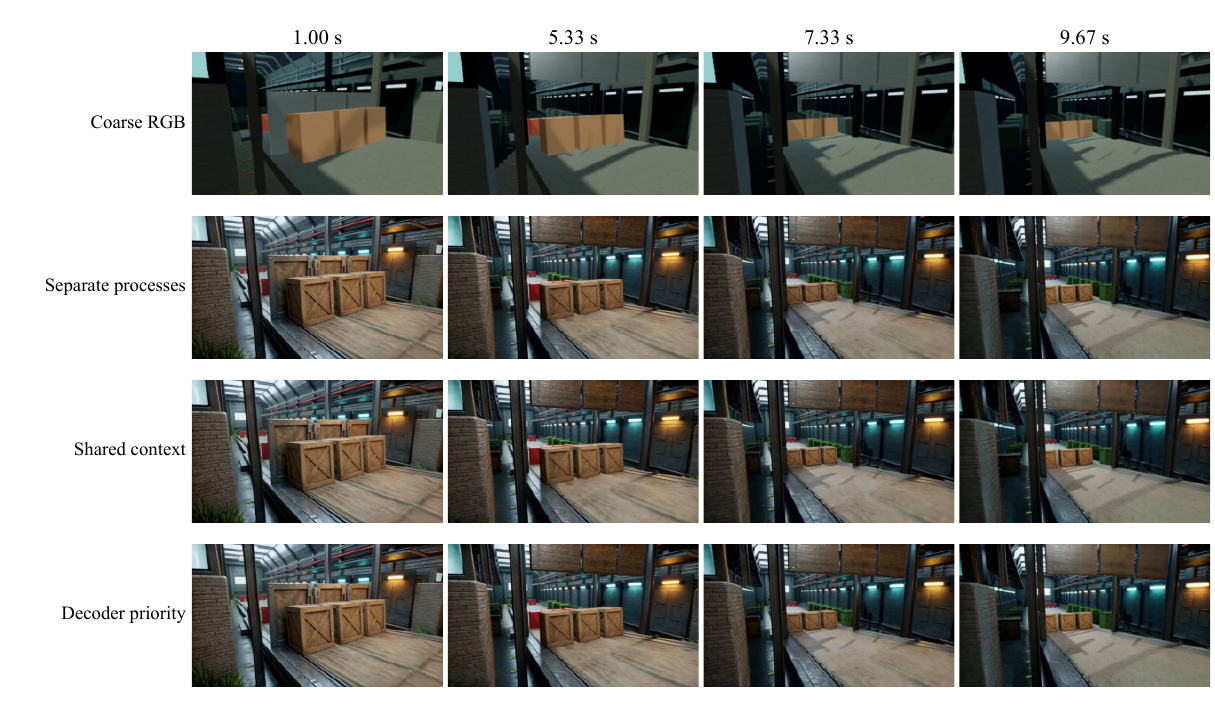}
\caption{An example of delivered images with the same simulator inputs. The views are sampled at the same frame
indices. Both console actions precede the freight gate's rise and release
of the three crates.}
\label{fig:codec106-video}
\end{figure*}

\section{External baseline from arriving simulator frames}
\label{sec:arrival109}

\paragraph{Shared source.}
Each trial captures one 201-frame MuJoCo world at $960\times544$ with
a 24 FPS source timebase. The controller issues either the release or
opening command at a fixed source frame after both renderers report
readiness. Its matched idle trial starts in the same state. Two request times
and two seeds per world yield eight trials per profile. The source
captures are byte-identical up to that frame in each action--idle pair.
Both renderers consume files from the same live writer and use the same
appearance anchor and prompt. The input directory contains only the captures
written so far. The compiled-profile source capture rate is
22.94 FPS at the median across runs.
The first input block has nine frames. CSVR advances in
16-frame blocks. EdenLive advances in 12-frame blocks and samples one
proxy image per four source frames as specified by Game2V.

\paragraph{Streaming renderer.}
We use EdenLive 5B's released Game2V weights, DINO representation,
four-step sampler, cache policy and LightTAE decoder.
The primary profile uses the released compiled DiT and DINO setting. The
eager test repeats the same eight trials with compilation disabled for
these two components. Across the two profiles, 1,608 of
1,608 source captures are byte-identical.
Each renderer publishes H.264 packets with CRF 20, the veryfast
preset and 4:2:0 chroma to a common loopback MediaSource client. The
encoding wrappers use their own thread settings.
EdenLive runs on a single H800. CSVR runs its denoiser on one
H800 and its codecs on a second. The comparison measures these
deployment configurations under the same visual input and capture clock.
\href{https://github.com/VAST-AI-Research/EdenLive/tree/2ea01626e6eaa32592a3b466d99d9739ceca35b0/realtime}{EdenLive release configuration.}

\paragraph{Measurements.}
We independently decode all published packets to verify frame indices.
The media contain 6,432 generated frames and we record 6,430
unique browser callbacks.
The warm browser rate is computed using actual frame presentation receipts
starting at source frame 73. Frame age spans source capture start to local
receipt of the frame's Chromium presentation callback. Packet throughput
starts at the shared boundary of 57 completed frames.
The aggregate reports the median of each run's timing statistic.
The AI-assisted visual audit uses full frames with method and configuration
labels masked. An action--idle pair
passes when the action's physical consequence and the idle state's
object configuration persist across the last three samples.
The pendulum trial requires two dislodged masonry blocks. The lift gate
must open and a visible crate must clear its initial stop line. Command
latency uses the browser receipt of the first qualifying sample with
persistent evidence. The eight fixed times set the measurement resolution.

\begin{figure*}[!tp]
\centering
\includegraphics[width=\textwidth]{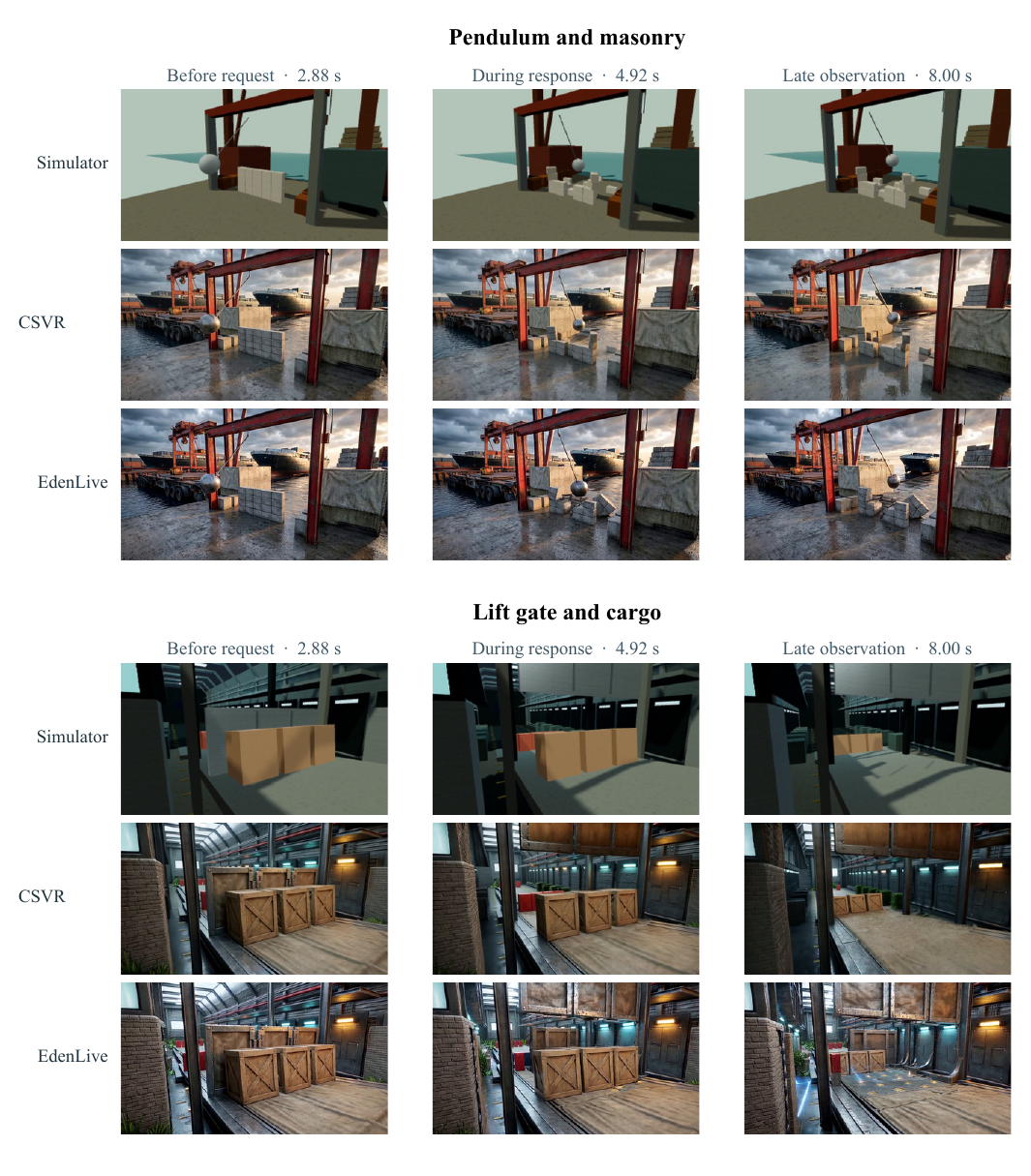}
\caption{Two renderers receive the same live input. Columns use matched times on the source clock.
The first frozen action trial in each world is shown with compiled EdenLive.}
\label{fig:arrival109}
\end{figure*}

\paragraph{Comparison.}
For the compiled profile, the median paired difference (CSVR minus
EdenLive) is +1.29 s in frame age and -3.37 FPS
in browser throughput. The per-run age differences span
$[+0.99, +1.61]$ s. Model readiness
after process initialization takes 100.0 s in compiled runs and
43.8 s in eager runs at the median for EdenLive, with the compiler
cache populated before these trials. The throughput and age figures use the
post-warm-up streams. For each presented frame, we split age at the end
of the newest capture required by its block. The two deployments spend
0.37 and 0.27 s in the capture window,
then 2.24 and 1.08 s through browser playback,
respectively, at the median of run medians. The latter interval covers
remaining processing, delivery and playback buffering. Table~\ref{tab:arrival109-scenes} and
Fig.~\ref{fig:arrival109} show the episode-level consequences.
The compiled EdenLive run at seed 2102 shows the wall falling as a largely
contiguous slab. The two-block criterion for this trial is unresolved.
A freight run introduces a freestanding foreground stand as its
crates pass the raised gate.

\begin{table*}[!tp]
\centering\small
\begin{tabular}{llrrrrrrr}\toprule
EdenLive mode & Renderer & Steps & H800s & Packet FPS $\uparrow$ & Browser FPS $\uparrow$ &
Age (s) $\downarrow$ & P95 age (s) $\downarrow$ & Pairs $\uparrow$\\\midrule
Compiled & CSVR & 3 & 2 & \textbf{23.26} & \underline{18.86} & \underline{2.64} & \underline{2.69} & \textbf{4} \\
 & EdenLive 5B & 4 & 1 & \underline{23.07} & \textbf{22.95} & \textbf{1.36} & \textbf{1.39} & \underline{3} \\
\midrule
Eager & CSVR & 3 & 2 & \textbf{23.09} & \underline{19.45} & \underline{2.46} & \underline{2.50} & \textbf{4} \\
 & EdenLive 5B & 4 & 1 & \underline{22.07} & \textbf{22.48} & \textbf{1.48} & \textbf{1.53} & \textbf{4} \\
\bottomrule\end{tabular}
\caption{Medians over eight live runs for each renderer and compilation
profile. P95 age is the median of run-level 95th percentiles. The final
column counts visual passes over four pairs. Bold and underlined values rank
first and second within each profile.}
\label{tab:arrival109-summary}
\end{table*}

\begin{table*}[!tp]
\centering\small
\begin{tabular}{lrr ccc ccc}\toprule
& & & \multicolumn{3}{c}{CSVR} & \multicolumn{3}{c}{EdenLive}\\
Scene & Seed & Request frame & Action & Idle & Sample time (s) $\downarrow$ &
Action & Idle & Sample time (s) $\downarrow$\\\midrule
Pendulum & 2101 & 70 & Pass & Pass & 4.77 & Pass & Pass & 3.34 \\
Pendulum & 2102 & 88 & Pass & Pass & 4.94 & Fail & Pass & \textemdash \\
Freight & 2201 & 70 & Pass & Pass & 7.02 & Pass & Pass & 5.92 \\
Freight & 2202 & 88 & Pass & Pass & 6.10 & Pass & Pass & 5.04 \\
\bottomrule\end{tabular}
\caption{Matched inputs with two H800s for CSVR and one for compiled EdenLive.
Time runs from the request to the browser callback for the first qualifying action sample. A dash marks a failed action.}
\label{tab:arrival109-scenes}
\end{table*}

\section{Batched causal video decoding}
\label{sec:cache110}

\paragraph{Feature reuse.}
CSVR can use a causal convolutional decoder with the released
wide TAE weights for LTX latents. A memory block at layer $\ell$ consumes
the current feature $x^\ell_{k,j}$ and its immediate predecessor
at temporal index $j$ of packet $k$. For $j>1$ we use
$x^\ell_{k,j-1}$. For $j=1$ we use $r^\ell_{k-1}$, the last input
feature saved from the previous packet. We update
$r^\ell_k=x^\ell_{k,n}$, where $n$ is the number of features in this
packet at layer $\ell$. Each layer processes the packet in parallel
over time. The cache starts at zero and the seven alignment frames are
trimmed at the start of the stream. Two latent frames give nine frames
in the first packet and sixteen thereafter. The retained features occupy
20.9 MiB at $960\times544$. In BF16, synthetic
blockwise and full-sequence decodes differ by
0.044 levels in mean absolute
8-bit RGB. \href{https://github.com/madebyollin/taehv/tree/32ac0146b11007cda5a57b60a3b35653361fb8a4}{Wide TAE release.}

\paragraph{Matched live evaluation.}
We run eight action and idle conditions on the same two H800s within
each comparison. Each 201-frame run captures the same source frames
on the 24 FPS simulation timebase. The two FP8 profiles hold guide
staging, the 3-step generator, the input streams and hardware fixed.
All 104 guide blocks and 104 committed generation blocks are bit-identical
between these two profiles. Both publish through the same H.264
and Chromium playback path. Decoder time spans worker acquisition
through the CUDA fence, including input transfer. Browser age uses
loopback receipt of the presentation callback.

\paragraph{Speed and detail.}
For the FP8 pair, median decoder-worker time falls from
532.6 to 23.8 ms.
The median paired age difference is -626 ms.
The time between publishing a block and playing its frames is
495 and 486 ms at the median of run
medians. Table~\ref{tab:cache110} includes the published throughput and
browser rates. All three profiles pass the four endpoint checks, which
use the two late-state criteria in Sec.~\ref{sec:arrival109} with model
labels masked. On identical FP8 latents, the lightweight decoder
retains 79.6\% of mean luma gradient
magnitude and reaches 30.58 dB luma PSNR relative
to DiffVAE. Fine textures soften. The ratio of mean luma changes at
chunk boundaries to their neighboring increments falls from
3.48 to 2.50.
The two worlds test visible object state at fixed times.

\paragraph{Shared-source external comparison.}
We repeat the eight live conditions of Sec.~\ref{sec:arrival109} using the
cached CSVR deployment and the compiled EdenLive profile. The two
renderers share each arriving guide stream and the same playback client.
All 1,608 input JPEGs match the earlier compiled cohort.
CSVR uses two H800s, and EdenLive uses one.
Warm browser rates are 22.35 and 23.35 FPS,
with median ages of 1.70 and 1.34 s.
The paired visual endpoint passes are 4 and 3
out of four. At seed 2102, the EdenLive wall falls in fused sections and
does not meet the two-block criterion. The eight replays include the same
guide bytes, both delivered streams and the presentation clocks.

\begin{table*}[!tp]
\centering\small\setlength{\tabcolsep}{4.4pt}
\begin{tabular}{lrrrrrrr}\toprule
Configuration & Guide (ms) $\downarrow$ & Denoise (ms) $\downarrow$ &
Decode (ms) $\downarrow$ & File FPS $\uparrow$ & Browser FPS $\uparrow$ &
Age (s) $\downarrow$ & Pairs $\uparrow$\\\midrule
BF16 and DiffVAE & {415.9} & {631.5} & {540.8} & {23.10} & \underline{18.91} & {2.60} & \textbf{4} \\
FP8 and DiffVAE & \underline{295.5} & \textbf{550.2} & \underline{532.6} & \underline{23.47} & {18.59} & \underline{2.30} & \textbf{4} \\
FP8 and cached TAE & \textbf{192.3} & \underline{551.8} & \textbf{23.8} & \textbf{23.70} & \textbf{21.99} & \textbf{1.70} & \textbf{4} \\
\bottomrule\end{tabular}
\caption{Warm stage and end-to-end medians across eight live runs per
profile. The last column counts visual passes out of four action--idle
pairs. Bold and underlined values indicate the first and second ranks.}
\label{tab:cache110}
\end{table*}

\begin{figure*}[!tp]\centering
\includegraphics[width=\textwidth]{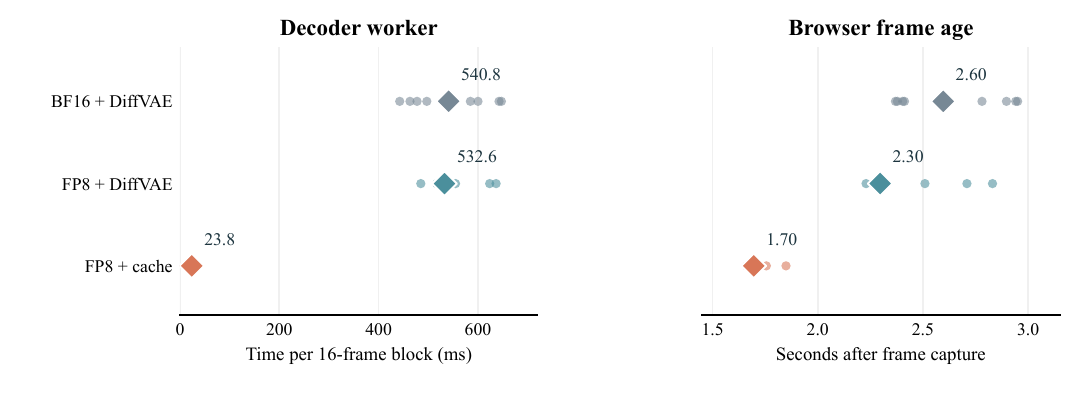}
\caption{Warm latency with three renderer profiles. Circles indicate per-run medians and diamonds
indicate their aggregate. All groups use the same source frames.}
\label{fig:cache-clock110}
\end{figure*}

\begin{figure*}[!tp]\centering
\includegraphics[width=\textwidth]{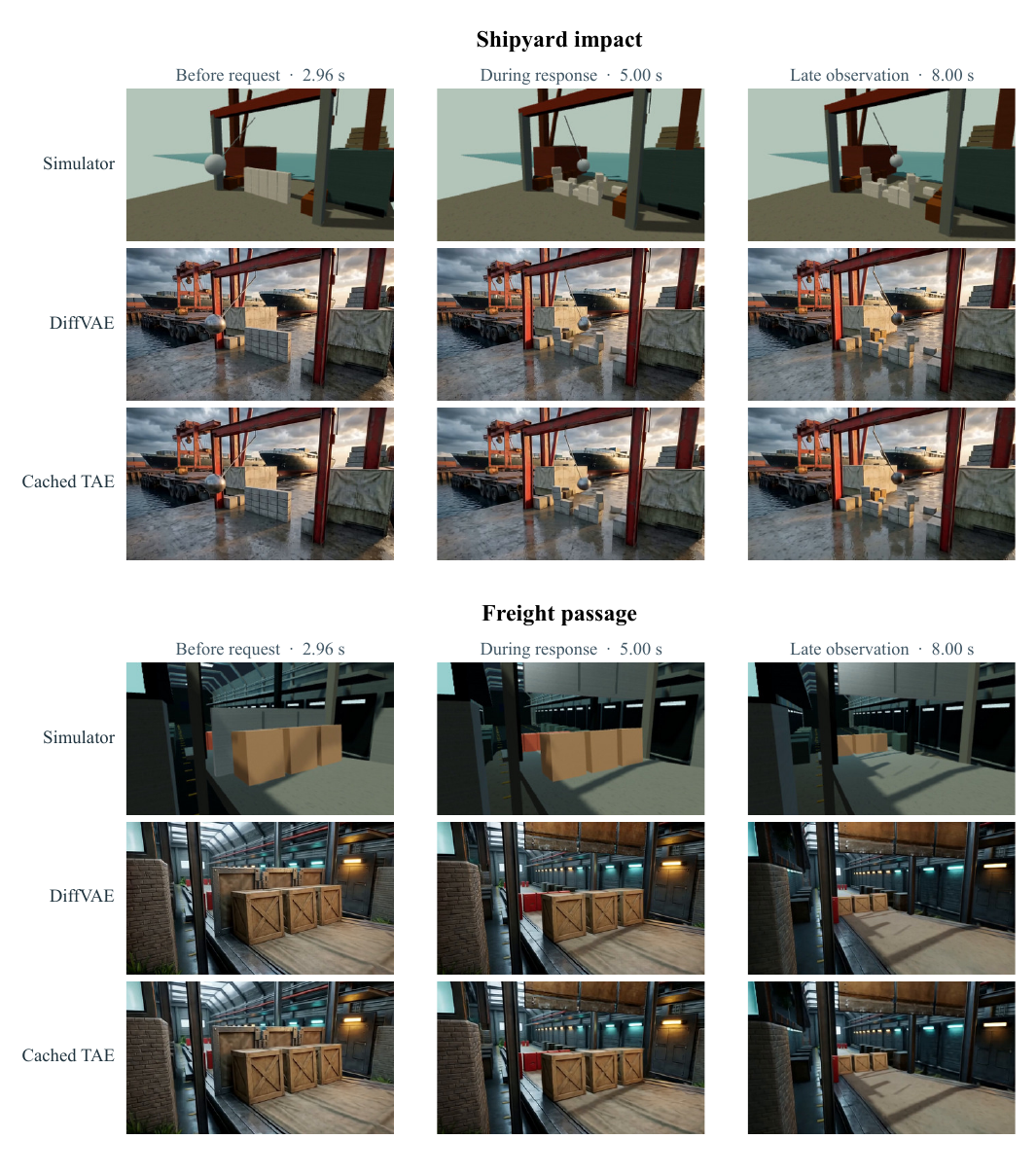}
\caption{Matched simulator and decoded frames at the same times. Each world shows the first action seed and
two decoder outputs from identical FP8 latents.}
\label{fig:cache-video110}
\end{figure*}

\section{Single-H800 live comparison}
\label{sec:single-h800111}

\paragraph{Placement and startup.}
The reference encoder, generator and cached video decoder share one CUDA
context. The codec threads use independent streams and synchronize locally
before handing work to the next stage. Each renderer has its own H800 in this
comparison. We alternate which card runs each renderer across four fixed
device pairs. Each action and idle pair uses the same two cards. The
source camera, appearance anchor, prompts, seeds, model settings and
browser client follow Sec.~\ref{sec:cache110}. The development trial uses
a separate seed. It was relaunched after correcting its packet logging.

\paragraph{Shared context development trial.}
Replacing three processes on one H800 with one process and codec threads
reduces median frame age from 2.78 to 2.27 s.
Browser throughput increases from 21.53 to 22.09 FPS.
The peak summed device memory sampled at half-second intervals is
44.7 GiB for the shared-context run.
The two runs match all 201 guide JPEGs and all 13 guide and generated latent blocks.

\begin{figure*}[!tp]\centering
\includegraphics[width=.84\textwidth]{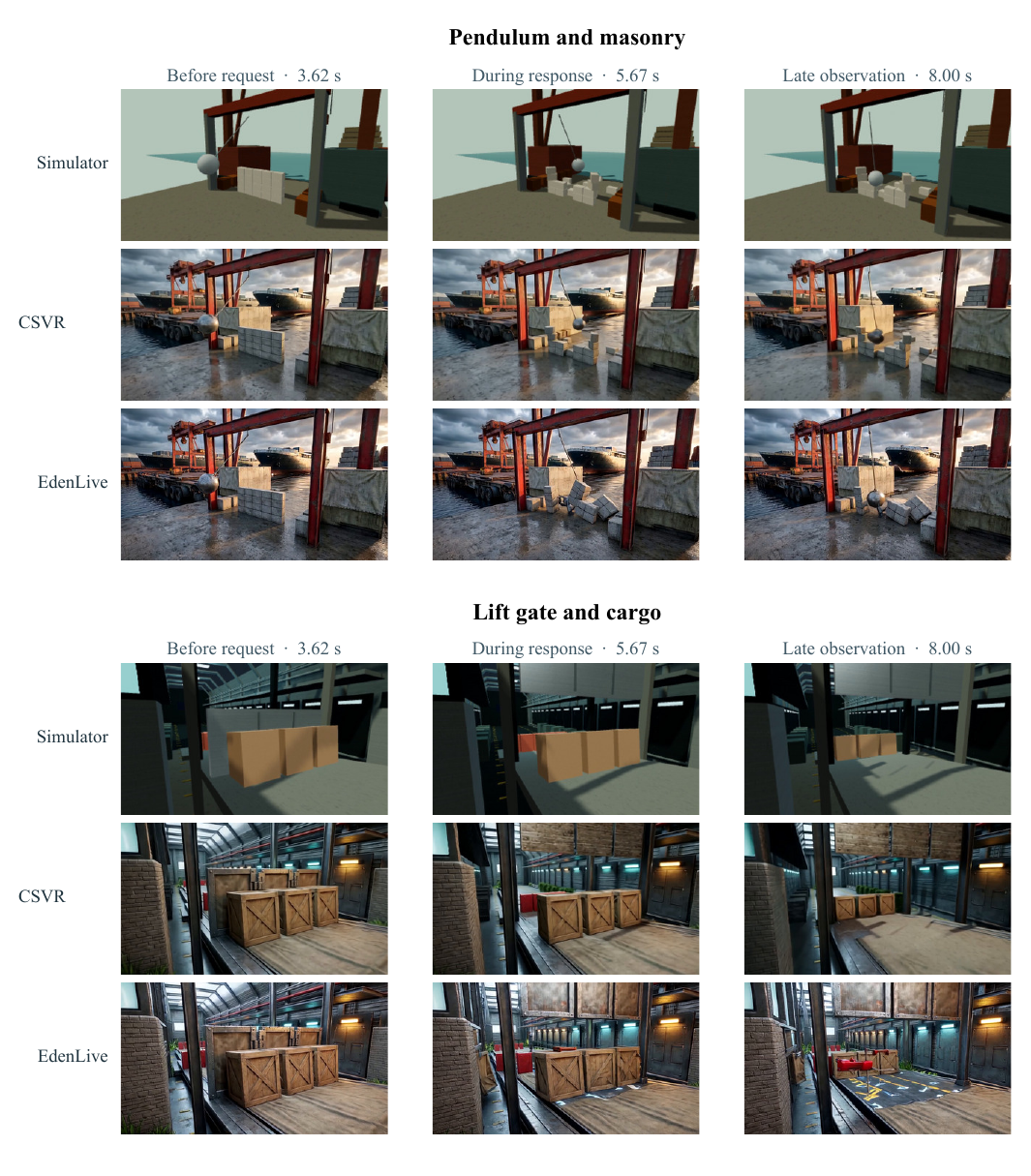}
\caption{Matched views on one H800 per renderer. For each world, we show the later command condition
at three matched source times. The late masonry panels distinguish independent
block displacement from fused fracture sections.}
\label{fig:one-h800111}
\end{figure*}

\paragraph{Matched live input and output.}
Eight fresh trials compare CSVR and compiled EdenLive. CSVR
presents 22.09 FPS and EdenLive presents 23.01 FPS, with median frame ages
of 2.18 and 1.37 s, respectively.
The median paired frame-age difference is +0.82 s.
Both models deliver all 1,608 frames. We record 1,608 and
1,607 unique browser callbacks. The action and idle endpoints
pass in 4 and 3 of four pairs.
In the later pendulum trial, EdenLive shows the wall fall in fused sections
and the two-block endpoint remains unresolved (Fig.~\ref{fig:one-h800111}).

\paragraph{Placement parity and stage timing.}
All 1,608 guide JPEGs and 104 generated
latent blocks match the two-H800 CSVR cohort. Of the decoded
frame pairs, 793 are pixel-identical. The largest mean
absolute RGB difference averaged within a clip is 0.146
on an 8-bit scale. Warm reference preparation and generation take
485 and 718 ms, and cached decoding takes
19.2 ms at the median of run medians. Publishing to
playback contributes 484 ms. The one-device placement adds
a median 488 ms of paired frame age
relative to the earlier two-device cohort. We matched the native captures to the corresponding rendered packets and presentation receipts.

\section{Transport finalization and independent input pacing}
\label{sec:drain127}

\paragraph{Origin of the terminal tail.}
In all 32 freight traces the only callbacks beyond 3 s of age are the last
two, with run maxima between 3.68 and 4.76 s. The archived runtime joins the
decoder process before writing its completion marker. The final fragmented
file already exists at that point. Across 48 traces from the freight shutter,
observatory and drainage scenes, the median interval between final-fragment
and marker file timestamps is 2.35 s. Most earlier frames are presented
before the marker. Terminal timestamps therefore capture a cost that the
median age over a warm window can obscure.

\paragraph{Packet-ready finalization.}
We require a contiguous sequence of the expected fragments, each with the
declared sample count and 24-FPS media timestamps. The transport validates
each atomic publication once. After the last fragment validates and the
client appends it, the client calls \emph{endOfStream}. The model process
still reports its own completion and failures. Playback can drain the
validated bitstream while the decoder shuts down.

\paragraph{Browser experiment.}
Each replay uses the final six original fragments of one trace. All 96
frames, compressed bytes and scheduled release offsets match across the
two arms. The deferred arm releases the end signal after the archival
marker gap, while the packet-ready arm uses the validated sequence. We
time receipt of the final indexed \emph{requestVideoFrameCallback} from
final-fragment release. Table~\ref{tab:drain127} runs each arm in a separate
single-video playback, with order fixed before replay. The callback count
measures observations available to the application. The browser composition
counter is recorded independently.

\begin{table}[!htbp]
\small\centering\setlength{\tabcolsep}{4pt}
\begin{tabular}{lrrrr}\toprule
Scene & Pairs & Deferred $\downarrow$ & Validated $\downarrow$ & Gain $\uparrow$ \\
\midrule
Freight shutter & 32 / 32 & \underline{2.43} & \textbf{0.76} & 1.68 \\
Observatory & 8 / 8 & \underline{2.33} & \textbf{0.76} & 1.58 \\
Drainage & 8 / 8 & \underline{2.52} & \textbf{0.79} & 1.60 \\
All & 48 / 48 & \underline{2.43} & \textbf{0.77} & 1.64 \\
\bottomrule\end{tabular}
\caption{Last callback after final-fragment availability, in seconds.
Pairs shows the number with a final callback in both arms. Each arm median
uses its available final receipts. Gain is the median paired reduction.}
\label{tab:drain127}\end{table}

The single-video experiment records a final callback in 48
deferred and 48 packet-ready trials out of 48. Callback
coverage has medians of 96 and 96
of 96 indices. Two additional workloads display both arms concurrently.
They yield gains of 1.60 s on
44 pairs with a final callback in both and
1.63 s on 39 pairs,
respectively, of 48 attempts each. These replays isolate the transport
cost after publication of encoded fragments.

\paragraph{Independently paced native controls.}
A separate process releases the recorded simulator JPEGs at absolute host
clock intervals. Models receive nine priming images. Each subsequent image
becomes visible through an atomic rename at its scheduled arrival, and the
video clock stays at 24 FPS. We verified the pacing and browser route with
native RGB encodes of two 729-frame trajectories at 20 and 24 offered FPS.
Table~\ref{tab:pace127} records this native control. The 720 measured input
arrivals per run have zero overruns longer than one input period. The
encoder consumes only images already released and waits for each block's
last image.

\begin{table}[!htbp]
\small\centering\setlength{\tabcolsep}{3pt}
\begin{tabular}{lrrrr}\toprule
Scene & Input FPS & Jitter P95 & Age P95 & Callbacks $\uparrow$ \\
\midrule
Pendulum & 20.00 & 0.34 & 1.01 & 729 \\
Pendulum & 24.00 & 0.39 & 1.04 & 729 \\
Granular flow & 20.00 & 0.42 & 1.00 & 729 \\
Granular flow & 24.00 & 0.41 & 0.89 & 729 \\
\bottomrule\end{tabular}
\caption{Native RGB pacing controls. Jitter P95 is lateness at publication
in milliseconds. Age P95 is release-to-callback age in seconds for source
indices 73--728. Each row contains 729 source frames.}
\label{tab:pace127}\end{table}

\paragraph{Native feedback control on three mechanisms.}
We test actual follow-up inputs after a concealed actuator branch on an
observation window, a courtyard drain and a forest gate. The visual reader
uses native RGB templates from the development episode and six consecutive
observations after settling. The clock policy issues the same command for
each matched delivered and withheld pair. A correct command either retries
a withheld action or continues after verified clearance. Completion requires
the native clearance state and the final inspection camera position.
Table~\ref{tab:branch127} uses source-frame time in accelerated native runs.
The forest reader confuses its earlier appearance with the calibrated late
state; this setup records those errors and abstentions.

\begin{table}[!htbp]
\small\centering\setlength{\tabcolsep}{3.5pt}
\begin{tabular}{lrrrr}\toprule
Scene & RGB $\uparrow$ & Clock $\uparrow$ & Abstain $\downarrow$ & Idle $\uparrow$ \\
\midrule
Observatory & 6 / 6 & 3 / 6 & 0 & 1 / 1 \\
Drainage & 6 / 6 & 3 / 6 & 0 & 1 / 1 \\
Forest gate & 3 / 6 & 3 / 6 & 1 & 1 / 1 \\
\bottomrule\end{tabular}
\caption{Completed native tasks under each reader. Abstain counts trials
with no visual decision. Idle measures unchanged native state. These trials
exercise the simulator and native image control.}
\label{tab:branch127}\end{table}

\begin{table*}[!tp]
\centering\small
\begin{tabular}{llrrrrrr}\toprule
Renderer & Playout & FPS $\uparrow$ & Age (s) $\downarrow$ & P95 (s) $\downarrow$ &
Confirm (s) $\downarrow$ & Passed $\uparrow$ & Late $\downarrow$\\\midrule
Native RGB & Fixed & 24.00 & 0.88 & 0.90 & 3.45 & 4 & 0 \\
Native RGB & Bounded & 24.05 & 0.83 & 0.86 & 3.37 & 4 & 0 \\
\midrule
CSVR, one step & Fixed & 24.02 & 1.37 & 1.38 & 3.92 & \underline{2} & \underline{2} \\
CSVR, one step & Bounded & 24.02 & \underline{1.28} & \underline{1.31} & \underline{3.83} & \textbf{4} & \textbf{0} \\
CSVR, two steps & Fixed & 24.03 & 1.53 & 1.55 & 4.09 & \underline{2} & \underline{2} \\
CSVR, two steps & Bounded & \textbf{24.08} & 1.42 & 1.45 & 3.96 & \underline{2} & \underline{2} \\
EdenLive & Fixed & 23.99 & 1.29 & \underline{1.31} & 3.85 & \textbf{4} & \textbf{0} \\
EdenLive & Bounded & \underline{24.05} & \textbf{1.23} & \textbf{1.26} & \textbf{3.77} & \textbf{4} & \textbf{0} \\
\bottomrule\end{tabular}

\caption{Four repeated tight-deadline trials per row. Age is the median
publication-to-display time. Confirm includes all correct six-frame decisions.
Late records a brake issued after the mechanical cutoff.}
\label{tab:bounded-playout139}
\end{table*}
\section{Bounded playout at a physical deadline}
The original renderer dependencies from Table~\ref{tab:deadline-same-seed138}
are held fixed. We use the same viewer rule for all renderers. On a packet
append, let $b$ be its start time in the media timeline, $t$ the playhead,
and $d$ the packet duration. During the following $d$ seconds, the playback
rate is $r=1+\min(0.20,\max(0,b-t-0.08)/d)$.
The 80\,ms term retains headroom for delivery and jitter. Each append can
update the rate. The rule preserves input cadence and the media timestamps.
The observer still needs six qualifying displayed frames.

For one-step rendering the median age falls from 1.37 to
1.28\,s, and both applied brakes arrive with 42 to 83\,ms of
native slack. Each original one-step run presents at least 439 of 441 frames.
EdenLive also benefits from the same viewer rule and completes all four
tasks. Two-step rendering issues two brakes after the cutoff in both
playout settings. All valid one-step outcomes retain both load positions
in at least 16 of 18 late samples.
Across two additional noise seeds, each viewer passes 7
of eight tasks. The median frame age moves from 1.36 to
1.28\,s. These repetitions measure the timing effect with
the original rigid-body motion and independent video noise.

\section{Playback reserve on identical packets and new trials}
We replay six recorded packet sequences from the same hoist comparison.
The three renderers contribute one sequence for each applied release offset.
For each sequence, fixed playback and the two bounded viewers read exactly
the same media bytes. We repeat each schedule with a deterministic burst
of packet delays cycling through 0, 35, 0, 58, 0, 85, 17 and 0 milliseconds
without reordering. The two bounded policies keep 80 and 200 ms of
reserve. Each viewer receives the recorded packet-append times normalized
to the source timeline. Browser traces measure delivery independently
of changes in model execution, and commands are frozen in this replay.

\noindent\begin{minipage}{\columnwidth}
\centering\small
\setlength{\tabcolsep}{2.0pt}
\begin{tabular}{@{}>{\raggedright\arraybackslash}p{.18\columnwidth}>{\raggedright\arraybackslash}p{.20\columnwidth}rrrr@{}}\toprule
Schedule & Viewer & \shortstack{Age\\(ms) $\downarrow$} & \shortstack{Waiting\\(ms) $\downarrow$} & \shortstack{P95 gap\\(ms) $\downarrow$} & \shortstack{Missing\\$\downarrow$}\\\midrule
Recorded & Fixed & 1453 & \textbf{0} & \textbf{52} & \textbf{0} \\
Recorded & 80-ms reserve & \textbf{1358} & \underline{704} & \underline{66} & \underline{1} \\
Recorded & 200-ms reserve & \underline{1444} & \textbf{0} & \textbf{52} & \textbf{0} \\
\midrule
Added burst & Fixed & 1486 & \textbf{0} & \textbf{52} & \textbf{0} \\
Added burst & 80-ms reserve & \textbf{1378} & 872 & \underline{67} & \underline{1} \\
Added burst & 200-ms reserve & \underline{1452} & \underline{35} & \textbf{52} & \textbf{0} \\
\bottomrule\end{tabular}

\captionof{table}{Six identical media traces per schedule and viewer. Age and
P95 gap summarize the median of the per-trial values. Waiting sums the
warm interruptions within each trial and takes their median. Missing
counts frames without presentation acknowledgment.}
\label{tab:viewer-replay140}
\end{minipage}\par

At 200 ms reserve, the same recorded packet sequences show no missing
acknowledgments in the warm window.
\par\smallskip
The recorded and burst schedules use the same six sequences.
The 80-ms viewer minimizes age in each schedule, while fixed
playback minimizes waiting. The 200-ms policy ties fixed
playback on both the P95 gap and the missing-frame count.
\par\smallskip
Waiting and the P95 gap describe different parts of a session.
A brief interruption can affect a small fraction of the gaps.
For example, in the burst replay the fixed and 200-ms viewers
both have a P95 gap of 52\,ms, even though their median
accumulated waiting times differ by 35\,ms. We therefore
report both quantities alongside the age of the displayed frames.
\par\newpage\noindent\begin{minipage}{\columnwidth}
\centering\includegraphics[width=\linewidth]{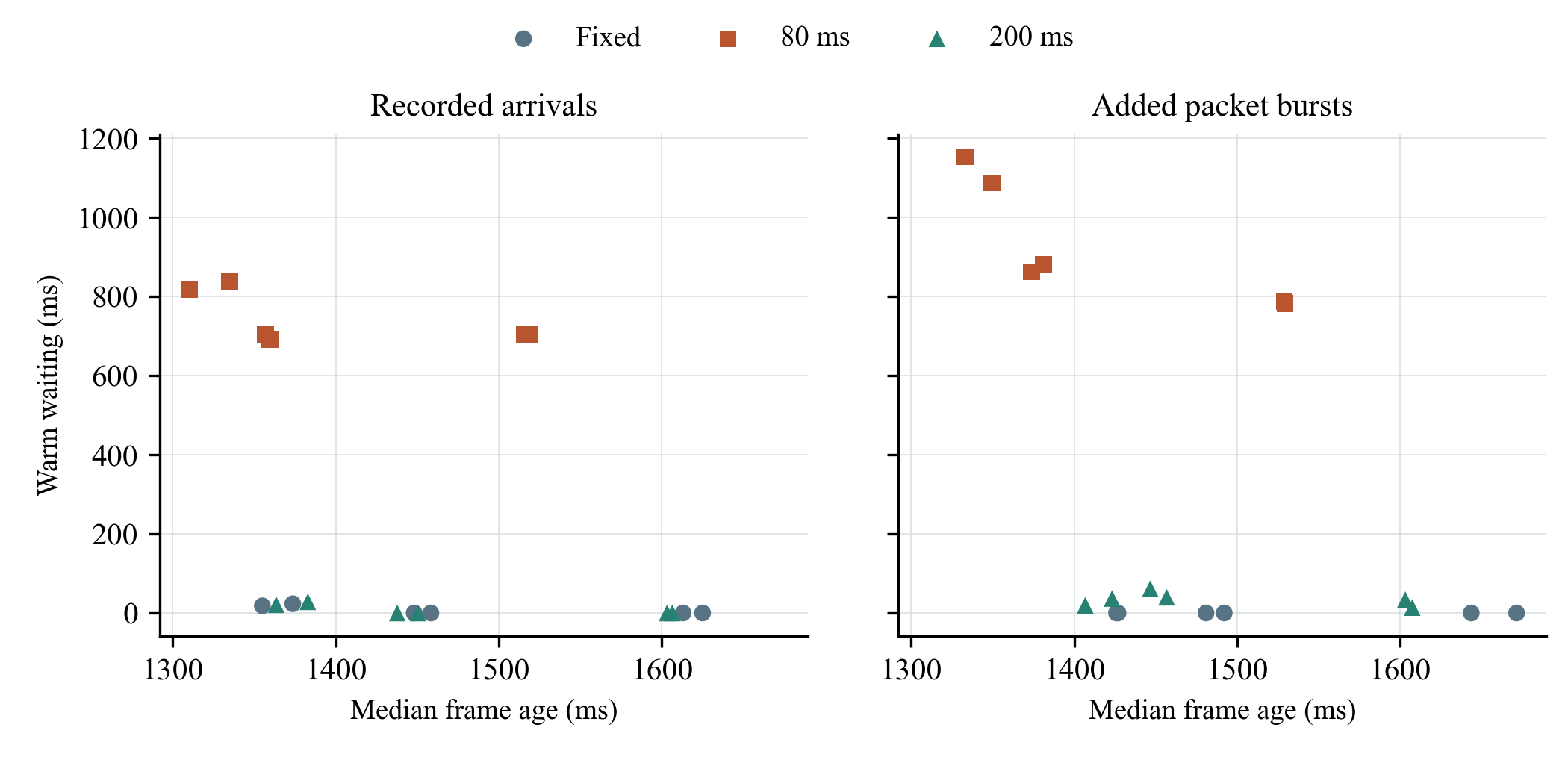}

\captionof{figure}{Age and continuity for each replay. Every symbol summarizes one
sequence under the indicated viewer. The two panels use matched video bytes.}
\label{fig:viewer-replay140}
\end{minipage}\par\smallskip

\paragraph{What does the reserve buy?}
At the recorded append times, increasing the reserve from 80 to
200\,ms raises median age by 86\,ms. Median waiting drops from
704\,ms to zero and the P95 gap decreases from 66 to 52\,ms.
Under the imposed burst, the corresponding age cost is 74\,ms.
Median waiting falls from 872 to 35\,ms and the P95 gap falls
from 67 to 52\,ms. In both schedules the 80-ms reserve has
one missing acknowledgment and the 200-ms reserve has none.
The extra reserve gives up some of the age reduction to keep
playback continuous.

\paragraph{Does smoother playback improve control?}
With a 200-ms reserve we repeat eight one-step hoist trials,
fixing motion, seed, resolution, reader and pacing. Six meet the
deadline, versus seven for each earlier policy. Both late commands
brake correctly. Every warm frame is acknowledged and median age
is 1.35\,s. The packet replay isolates a viewer effect.
The separate live trials show why that improvement cannot
serve as a proxy for task completion. The observer still needs
enough time to act on the displayed event.
\twocolumn[{\begin{minipage}{\textwidth}
\supplementpart{Timing and action effects}
\section{Does the video preserve the timing of the simulation?}
\label{sec:phase}
\captionsetup{hypcap=false}
\centering\small
\setlength{\tabcolsep}{2pt}\renewcommand{\arraystretch}{1.10}
\begin{tabular*}{\linewidth}{@{\extracolsep{\fill}}llrrrrrr@{}}
\toprule
& & \multicolumn{3}{c}{Image motion} & \multicolumn{3}{c}{After removing translation}\\
\cmidrule(lr){3-5}\cmidrule(lr){6-8}
Renderer & Guide & Error $\downarrow$ & Rank $\downarrow$ & First $\uparrow$ & Error $\downarrow$ & Rank $\downarrow$ & First $\uparrow$\\
\midrule
CSVR & Abstract & \underline{7.31} & \underline{5.15} & \underline{19} & \underline{6.67} & \underline{5.25} & \underline{19}\\
 & Simulation & \win{5.10} & \win{1.73} & \win{40} & \win{5.15} & \win{1.81} & \win{39}\\
\midrule
EdenLive & Abstract & \underline{6.34} & \underline{3.08} & \underline{33} & \underline{5.86} & \underline{3.04} & \underline{30}\\
 & Simulation & \win{4.20} & \win{2.00} & \win{41} & \win{4.36} & \win{1.96} & \win{42}\\
\bottomrule\end{tabular*}
\captionof{table}{\textbf{Recovering the original timing on 48 WorldDraft scenes.}
We rank the correct temporal alignment among 15 offsets using a separate Previs render. Error is the mean endpoint error in pixels at the correct alignment. Rank is the mean position of that alignment. First counts strict wins over every other offset. Formatting compares the two guides for each renderer.}
\label{tab:phase-overall}
\end{minipage}\medskip}]
\paragraph{Why test timing?}
A wind screen can return to its initial pose
after a gust (Fig.~\ref{fig:actions128}b). Both a still image
and a delayed response could show the correct final pose.
We therefore ask whether the measured motion identifies
the original timing of the simulation.

\paragraph{Matched videos.}
We reuse the 192 outputs in the WorldDraft comparison
of Table~\ref{tab:guide-motion156-supp}. Within a renderer
the two runs differ in their supplied guide. The initial
image, prompt and scene trajectory are fixed. Each scene
has an aligned Previs render that neither renderer receives.
We use its reliable moving sites for all four outputs. This
diagnostic evaluates motion transfer on the released scenes.

\paragraph{Scoring.}
For each 121-frame clip we compute 15 consecutive flow
fields eight frames apart. Let $v_t(x)$ and $u_t(x)$ denote
the Previs and output vectors at grid point $x$ in interval
$t$, with $0\leq t<15$. The mask $M$ consists of pairs
$(t,x)$ that pass the Previs reliability checks in
Sec.~\ref{sec:guide-motion156} and have $\|v_t(x)\|_2\geq1$
pixel. For offset $k$ we compute
\begin{equation}
 E_k=\frac{1}{|M|}\sum_{(t,x)\in M}
 \left\|v_t(x)-u_{(t-k)\bmod 15}(x)\right\|_2 .
 \label{eq:rank-motion}
\end{equation}
We permute precomputed flow fields. This avoids creating
artificial transitions between the last and first images.
The correct offset wins if $E_0<E_k$ for every $k$ from
1 to 14. Ties count against the correct alignment. A
temporally constant field therefore never wins.

\paragraph{Paired uncertainty.}
Each resample draws 48 scenes with replacement, keeping
all four outputs together. We take the 2.5th and 97.5th
percentiles of 20,000 differences in the proportion of
scenes ranked first. The scene is the unit of analysis.

\begin{table}[!t]\centering\small
\setlength{\tabcolsep}{1.2pt}
\begin{tabular*}{\linewidth}{@{\extracolsep{\fill}}lrrrr@{}}\toprule
& \multicolumn{2}{c}{CSVR} & \multicolumn{2}{c}{EdenLive}\\
\cmidrule(lr){2-3}\cmidrule(lr){4-5}
Scene group & Abs.$\,\uparrow$ & Sim.$\,\uparrow$ & Abs.$\,\uparrow$ & Sim.$\,\uparrow$\\
\midrule
Multiple entities & \underline{2} & \win{6} & \underline{4} & \win{6}\\
Multi-stage dynamics & \underline{2} & \win{6} & \underline{5} & \win{7}\\
Reappearance & \underline{2} & \win{5} & \underline{3} & \win{5}\\
Camera motion & \underline{4} & \win{8} & \win{8} & \win{8}\\
Deformation & \underline{3} & \win{7} & \underline{6} & \win{7}\\
Hybrid interactions & \underline{6} & \win{8} & \underline{7} & \win{8}\\
\bottomrule\end{tabular*}
\caption{\textbf{Correct timing by scene group.} Each row contains eight
scenes. Abs. and Sim. denote Abstract and Simulation. We compare the
two guides within each model using the original flow fields.}
\label{tab:phase-groups}
\end{table}

\newpage
\paragraph{Where the timing improves.}
With CSVR, 24 scenes move into first place under Simulation
and three move out. The gain is 43.8 percentage points
(95\% CI $[27.1,60.4]$). For EdenLive, nine scenes gain
and one loses first place, a net increase of 16.7 points
($[6.3,29.2]$). CSVR gains in all six groups
(Table~\ref{tab:phase-groups}). Even after removing the eight
camera-motion scenes, its count rises from 15 to 32 on the
remaining 40 scenes. EdenLive rises from 25 to 33.

\paragraph{Sensitivity to camera motion.}
An overall pan can reveal timing independently of any
object. We subtract the componentwise spatial median
from each flow field, separately for Previs and each output,
before applying Eq.~\ref{eq:rank-motion}. The median uses
the whole grid. We rebuild $M$ using residual Previs speed
and the same reliability filter. CSVR gains 20 scenes
and EdenLive gains 12. This removes uniform translation.
Rotation, parallax and zoom may still contribute to the
score.

\paragraph{Interpretation.}
The two renderers recover similar numbers of alignments
with Simulation, despite different motion amplitudes.
The native test in Table~\ref{tab:motion-pairs} isolates
material cues at fixed geometry.
\twocolumn[{\begin{minipage}{\textwidth}
\section{What motion changes when a command is withheld?}
\label{sec:branch-evaluation}
\centering\small
\captionsetup{hypcap=false}
\setlength{\tabcolsep}{2pt}
\renewcommand{\arraystretch}{1.05}
\begin{tabular*}{\linewidth}{@{\extracolsep{\fill}}lrrr rrr rrr@{}}
\toprule
& & & & \multicolumn{3}{c}{Action effect error (px) $\downarrow$} & \multicolumn{3}{c}{Both identified $\uparrow$}\\
\cmidrule(lr){5-7}\cmidrule(lr){8-10}
World & Sites & Intervals & Null & RGB & White & Structure & RGB & White & Structure\\
\midrule
Floating fenders & 36 & 9 & 3.32 & \win{1.82} & \underline{2.11} & 2.59 & \win{3} & \win{3} & \underline{0}\\
Spillway & 25 & 5 & 27.27 & \win{1.59} & 10.03 & \underline{3.68} & \win{3} & \underline{2} & \win{3}\\
Wind screen & 34 & 14 & 1.56 & \win{0.75} & \underline{0.77} & 0.95 & \win{3} & \win{3} & \win{3}\\
Canopy & 23 & 9 & 1.65 & \underline{1.41} & \win{1.15} & 1.73 & \win{3} & \underline{2} & 1\\
Contact chain & 72 & 6 & 1.83 & 1.08 & \win{0.83} & \underline{1.06} & \win{3} & \win{3} & \win{3}\\
\midrule
All worlds & 190 & 43 & 7.13 & \win{1.33} & 2.98 & \underline{2.00} & \win{15} & \underline{13} & 10\\
\bottomrule\end{tabular*}
\captionof{table}{\textbf{Motion caused by an action.} We compare 90 videos from five worlds, three seeds, three guides and two branches.
Sites and intervals are counted across time. Null is the error if both branches have identical motion. We average errors over seeds and then worlds. Counts sum over seeds. RGB denotes shaded coarse RGB, White denotes white mesh, and Structure denotes the unlit structural proxy.}
\label{tab:branch-effects}
\medskip
\begin{tabular*}{\linewidth}{@{\extracolsep{\fill}}lrrr rrr rrr@{}}
\toprule
&\multicolumn{3}{c}{Camera A $\downarrow$}&\multicolumn{3}{c}{Camera B $\downarrow$}&\multicolumn{3}{c}{Larger error $\downarrow$}\\
\cmidrule(lr){2-4}\cmidrule(lr){5-7}\cmidrule(lr){8-10}
World & Teacher & EdenLive & CSVR & Teacher & EdenLive & CSVR & Teacher & EdenLive & CSVR\\
\midrule
Loading gate & 1.65 & \underline{1.57} & \win{1.19} & \win{1.24} & 1.31 & \underline{1.25} & 1.65 & \underline{1.57} & \win{1.25}\\
Road contact & \win{0.54} & \underline{0.79} & 0.90 & 2.41 & \underline{1.74} & \win{1.26} & 2.41 & \underline{1.74} & \win{1.26}\\
Fire response & \win{0.99} & 1.18 & \underline{1.10} & \win{0.60} & 0.93 & \underline{0.63} & \win{0.99} & 1.18 & \underline{1.10}\\
\midrule
Mean & \win{1.06} & \underline{1.18} & \win{1.06} & 1.42 & \underline{1.33} & \win{1.05} & 1.68 & \underline{1.50} & \win{1.20}\\
\bottomrule\end{tabular*}
\captionof{table}{\textbf{Does each camera show the effect?} Three executable worlds supply two views of both branches to three renderers. We report the action effect error in pixels for each camera, then take the larger error within each world before averaging. The teacher uses eight steps, EdenLive four, and the CSVR student three. All 36 videos use supplied shaded guides.}
\label{tab:two-view-effects}
\end{minipage}\medskip}]

\paragraph{An action and its control.}
For each pair in Table~\ref{tab:motion-pairs}, let $u_a,u_h$
denote output flow with an applied or withheld command.
Let $v_a,v_h$ be the corresponding simulator flows from
the two-guide consensus in Sec.~\ref{sec:guide-motion156}.
For a field $z$, write $D(z)$ for the mean Euclidean norm
over the selected sites. We measure
\begin{equation}
 e_\Delta=D\big((u_a-u_h)-(v_a-v_h)\big).
 \label{eq:action-effect}
\end{equation}
A pair also passes a paired identification test if
$D(u_a-v_a)<D(u_a-v_h)$ and
$D(u_h-v_h)<D(u_h-v_a)$. Each output must favor its own
branch. A constant response cannot pass.

\paragraph{Where the branches differ.}
We keep intervals starting at or after the command.
Sites must be reliable on both branches, lie in either
visible target mask at the start of the interval, and have
$\|v_a-v_h\|_2\ge1$ pixel. Camera poses match on all 233 frames.
The 190 sites describe five interventions. Each intervention is repeated with three noise seeds.

\paragraph{Dependence on the task.}
The largest effect occurs at the spillway. Excluding that
world gives mean errors of 1.27 pixels for RGB, 1.22 for
white mesh and 1.58 for structure. At a 0.5-pixel threshold the three guides pass 14, 12
and nine pairs. At two pixels they pass 13, 14 and ten.
At one pixel, using only white flow gives 12, eight and eight
passes. Using only RGB gives 15, 11 and seven.

\paragraph{Testing both views.}
We verify identical simulator states for the two observers
and compare each active replay with an idle one. For the loading gate's active A view, the EdenLive
comparison reuses its matched pilot clip. We use
the whole image from the first change in player state,
events or camera pose. The same reliability and one-pixel
criteria apply. All three renderers identify both branches
in every view. Their errors distinguish the magnitude
and direction of the response. At road contact, the
teacher is most accurate in A but has the largest error
in B (Table~\ref{tab:two-view-effects}).

\paragraph{Camera paths.}
Only the loading gate's A camera and both fire cameras
follow identical paths across branches. On these three
views, CSVR, EdenLive and the teacher average 0.97,
1.23 and 1.08 pixels. The other views include motion of
the observer. This comparison measures fidelity to each
projected trajectory. It cannot establish that independently
rendered views agree on object identity.

\paragraph{Choice of reference.}
Using RGB flow alone, the mean larger error is 2.03 pixels
for CSVR and 2.21 for EdenLive. With white flow alone
the values are 2.27 and 2.25. The small gap changes sign
under this choice of reference.

\onecolumn
\noindent\begin{minipage}{\textwidth}
\section{Motion reference and guide choice}
\label{sec:reference-choice}
\captionsetup{hypcap=false}
\begingroup\centering
\setlength{\tabcolsep}{1pt}\renewcommand{\arraystretch}{1.12}\small
\begin{tabular*}{\linewidth}{@{\extracolsep{\fill}}llrrrrrr@{}}\toprule
& &\multicolumn{4}{c}{Shaded RGB in both renderers} & \multicolumn{2}{c}{Guide change in CSVR}\\
\cmidrule(lr){3-6}\cmidrule(l){7-8}
Trajectories & Reference & CSVR $\downarrow$ & EdenLive $\downarrow$ & Difference $\downarrow$ & 95\% interval & vs.\ white $\downarrow$ & vs.\ structure $\downarrow$\\
\midrule
All five & RGB & \win{0.888} & \underline{1.394} & $-0.506$ & $[-1.143,\,-0.078]$ & $-0.412$ & $-0.642$ \\
 & White & \win{1.124} & \underline{1.522} & $-0.398$ & $[-1.296,\,0.065]$ & $-0.079$ & $-0.317$ \\
 & Shared & \win{0.670} & \underline{0.928} & $-0.258$ & $[-0.860,\,0.073]$ & $-0.222$ & $-0.379$ \\
\midrule
Without spillway & RGB & \win{0.823} & \underline{1.026} & $-0.203$ & $[-0.446,\,-0.042]$ & $-0.264$ & $-0.363$ \\
 & White & \underline{1.037} & \win{0.987} & $0.049$ & $[0.028,\,0.074]$ & $0.020$ & $-0.070$ \\
 & Shared & \underline{0.637} & \win{0.599} & $0.038$ & $[-0.009,\,0.094]$ & $-0.088$ & $-0.175$ \\
\bottomrule\end{tabular*}

\captionof{table}{\textbf{Sensitivity of Table}~\ref{tab:guide-motion156} \textbf{to the motion reference.} We average endpoint error in pixels over paths. Differences subtract EdenLive from CSVR or the indicated guide from shaded RGB within CSVR. Intervals use all paired bootstrap resamples of paths.}
\label{tab:matched-sensitivity}
\par\endgroup
\smallskip
\noindent
We score the same 30 videos against RGB flow, white mesh flow and their mean at shared sites. We retain shared sites when both flows are reliable and differ by at most 1.35 pixels plus a quarter of the mean vector's length. Here the paired 95\% intervals for shaded RGB within CSVR are $[-0.509,-0.017]$ against white and $[-0.790,-0.159]$ pixels against the structural proxy. Excluding the spillway reverses the renderer ordering on these sites but preserves the guide ordering in CSVR.
\par\medskip
\noindent\textbf{Material responses in the causal student}\par\smallskip
\centering
\includegraphics[page=1,width=0.973\linewidth]{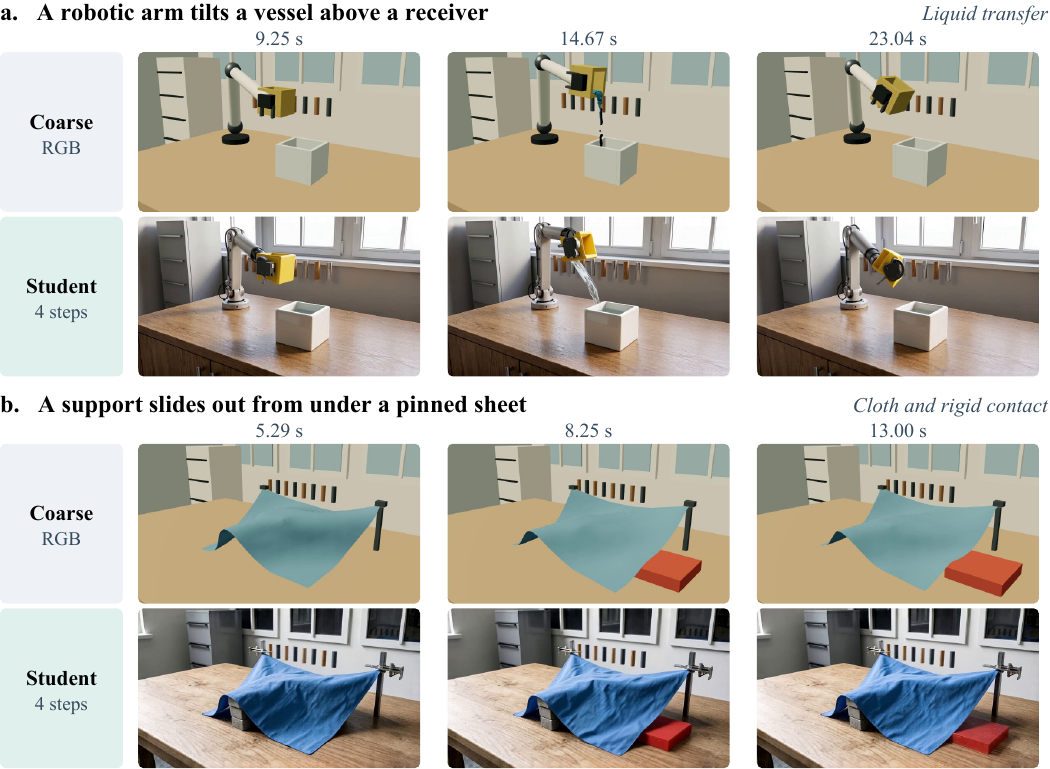}
\captionof{figure}{\textbf{Liquid transfer and support removal in separate Genesis simulations.} The four-step student renders both clips offline. (a) A robot tilts a vessel of simulated fluid above a receiver. (b) A red support slides out beneath a pinned sheet. Each pair shares a clock at 24 FPS. These examples are separate from the five matched paths.}
\label{fig:material-student}
\end{minipage}\par

\clearpage
\noindent\begin{minipage}{\textwidth}
\section{Contact and deformation in the offline teacher}
\label{sec:contact-teacher}
\captionsetup{hypcap=false}\centering
\includegraphics[page=2,width=\linewidth]{figures/supplementary-plates.pdf}
\captionof{figure}{\textbf{Three Genesis simulations rendered by the eight-step teacher.} (a) An elastic sphere leaves the platform, strikes the first plate and deforms as the row falls. (b) The falling plates set a yellow ball in motion. Three red plates on the near side remain upright. (c) The grippers lift the shirt hem and carry it toward the sleeves. The simulator prescribes the grasps. These examples and those in Fig.~\ref{fig:material-student} come from 729-frame recordings at 24 FPS. The teacher processes three consecutive windows, using the last generated frame of each as the next appearance anchor.}
\label{fig:material-teacher}
\end{minipage}\par

\clearpage
\noindent\begin{minipage}{\textwidth}
\section{Cloth, surface waves and wind in the causal renderer}
\label{sec:student-motion-studies}
\captionsetup{hypcap=false}\centering
\includegraphics[page=3,width=\linewidth]{figures/supplementary-plates.pdf}
\captionof{figure}{\textbf{Material responses at matched playback times.}
(a) The center of a simulated sheet meets the sphere before the hem reaches the floor.
(b) Displacement by a buoyant ball launches a ring across a damped height field.
(c) A traveling gust bends the stems, modeled as damped springs.
The three-step student receives a complete shaded RGB guide and a single appearance image.
We render that image in Cycles for (a) and (b) and use OpenAI image generation to refine the initial guide frame for (c).
Each video contains 121 frames at 24 FPS.}
\label{fig:moving-materials}
\end{minipage}\par

\clearpage
\noindent\begin{minipage}{\textwidth}
\section{Changing the cue direction under a fixed prompt}
\label{sec:cue-directions}
\captionsetup{hypcap=false}\centering
\includegraphics[page=4,width=\linewidth]{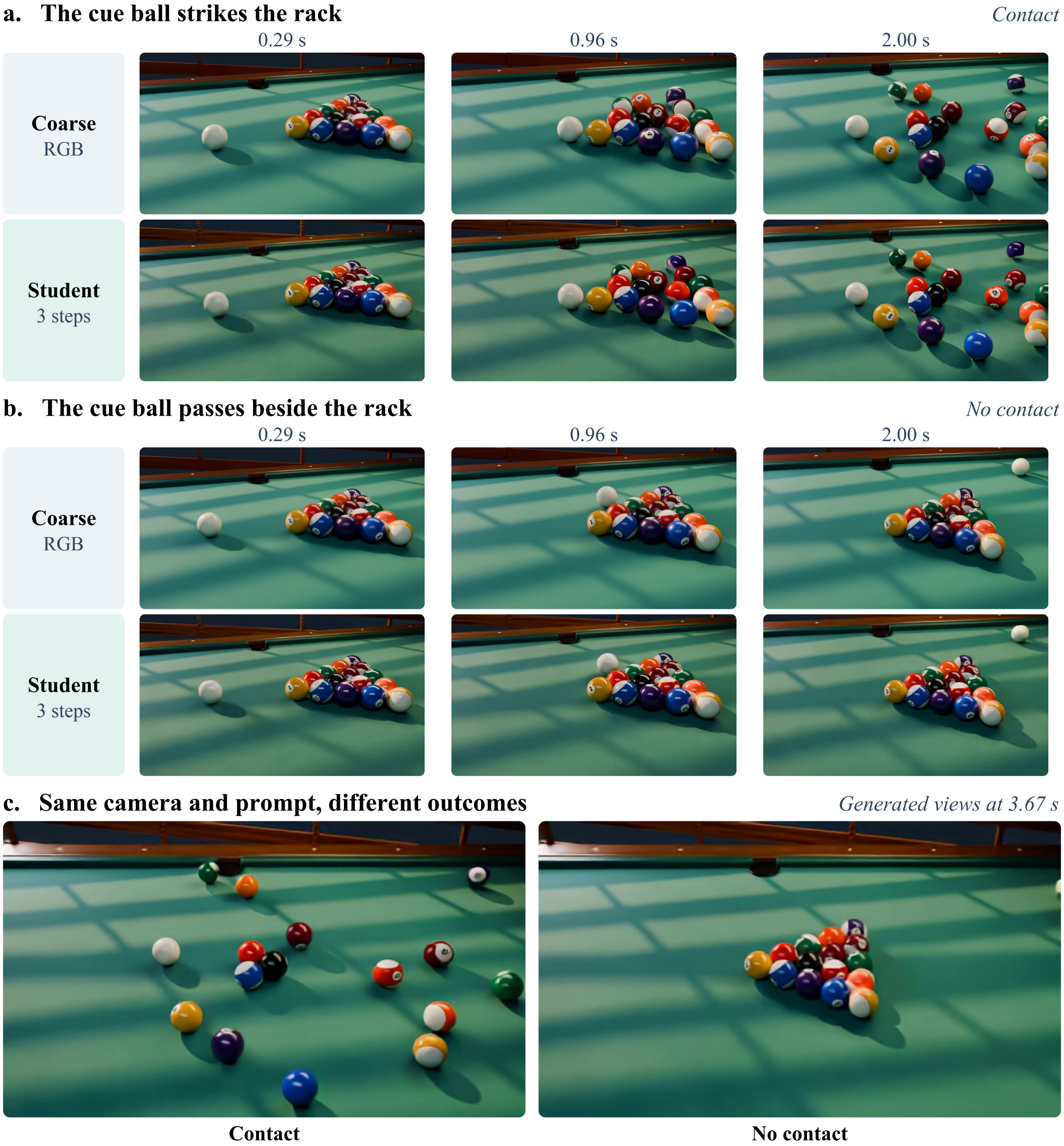}
\captionof{figure}{\textbf{The prompt requests a break in both videos.}
We change only the initial direction of the cue ball in a planar simulation of 16 balls. The initial speed, camera path, appearance image, prompt, three-step student and seed (42) are fixed.
(a) At 2.5 degrees to the long axis of the table, the cue ball strikes the rack at 0.62~s.
(b) At 23 degrees, it passes behind the rack without touching a ball.
(c) The student renders a dispersed group in the first case and an intact triangle in the second. The contrast concerns the arrangement of the balls. Individual markings can drift.
Both sequences and those in Fig.~\ref{fig:moving-materials} use offline CPU inference with the cached decoder.}
\label{fig:cue-directions}
\end{minipage}\par

\clearpage
\noindent\begin{minipage}{\textwidth}
\section{From coarse RGB to rendered motion}
\label{sec:simulation-gallery}
\captionsetup{hypcap=false}
\centering
\includegraphics[page=14,width=.979\linewidth]{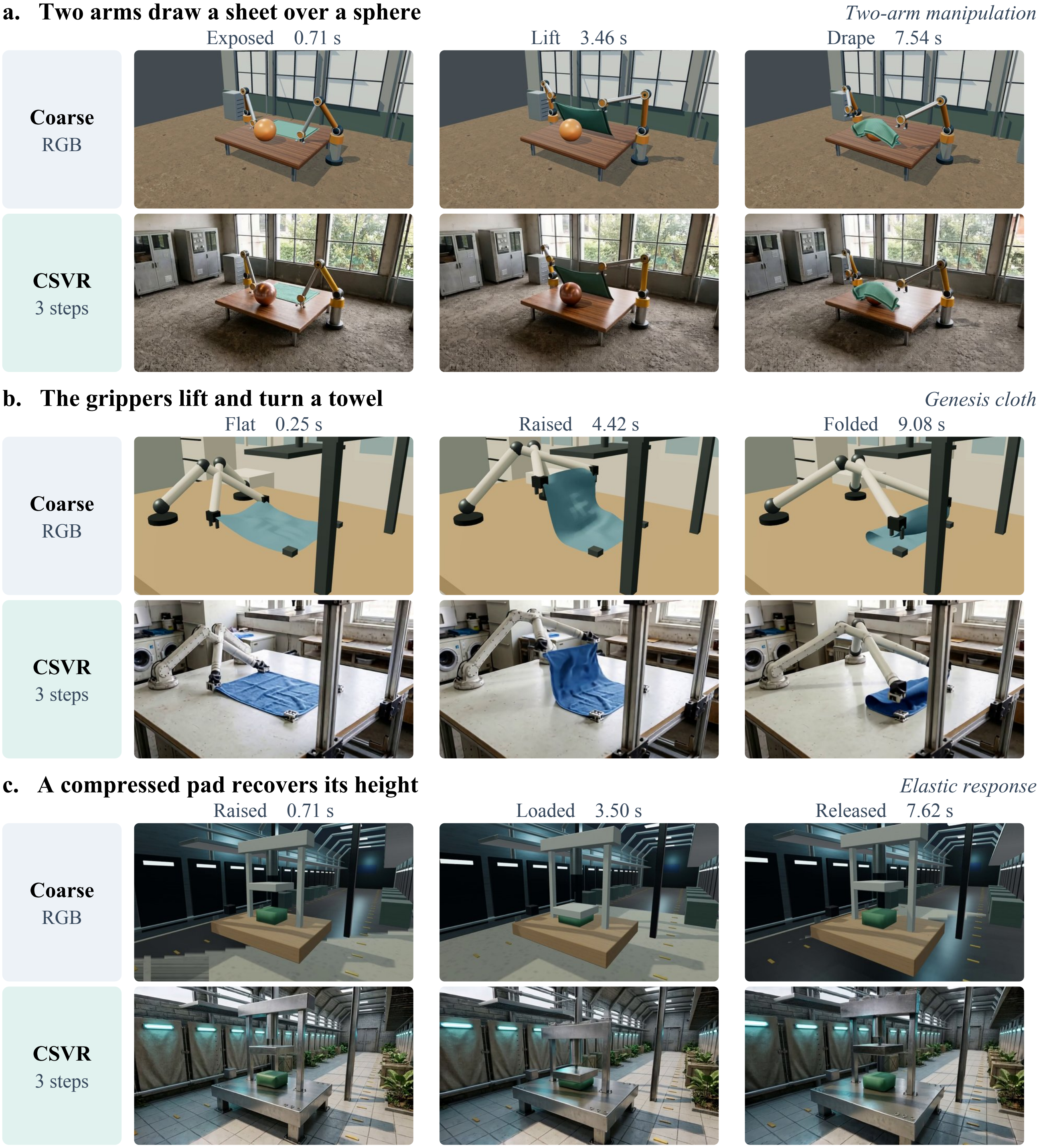}
\captionof{figure}{\textbf{Contact changes the shape of a surface.}
(a) Two arms pull a sheet over a sphere. The cloth hides the sphere but retains its rounded outline.
(b) As the grippers turn a towel, the free edge curls back toward the worktop.
(c) The pad flattens under the press and expands after release.
The sheet uses distance constraints and analytic contacts. The towel uses the Genesis cloth solver.
In Figs.~\ref{fig:cloth-motion}--\ref{fig:reduced-motion}, the upper row of each pair shows the actual video guide. The lower row shows the three-step CSVR student at the same frame indices. Times are relative to the start of each offline replay at 24~FPS.}
\label{fig:cloth-motion}
\end{minipage}\par

\clearpage
\noindent\begin{minipage}{\textwidth}
\noindent\textbf{Which changes persist after contact?}\par\medskip
\captionsetup{hypcap=false}\centering
\includegraphics[page=15,width=.979\linewidth]{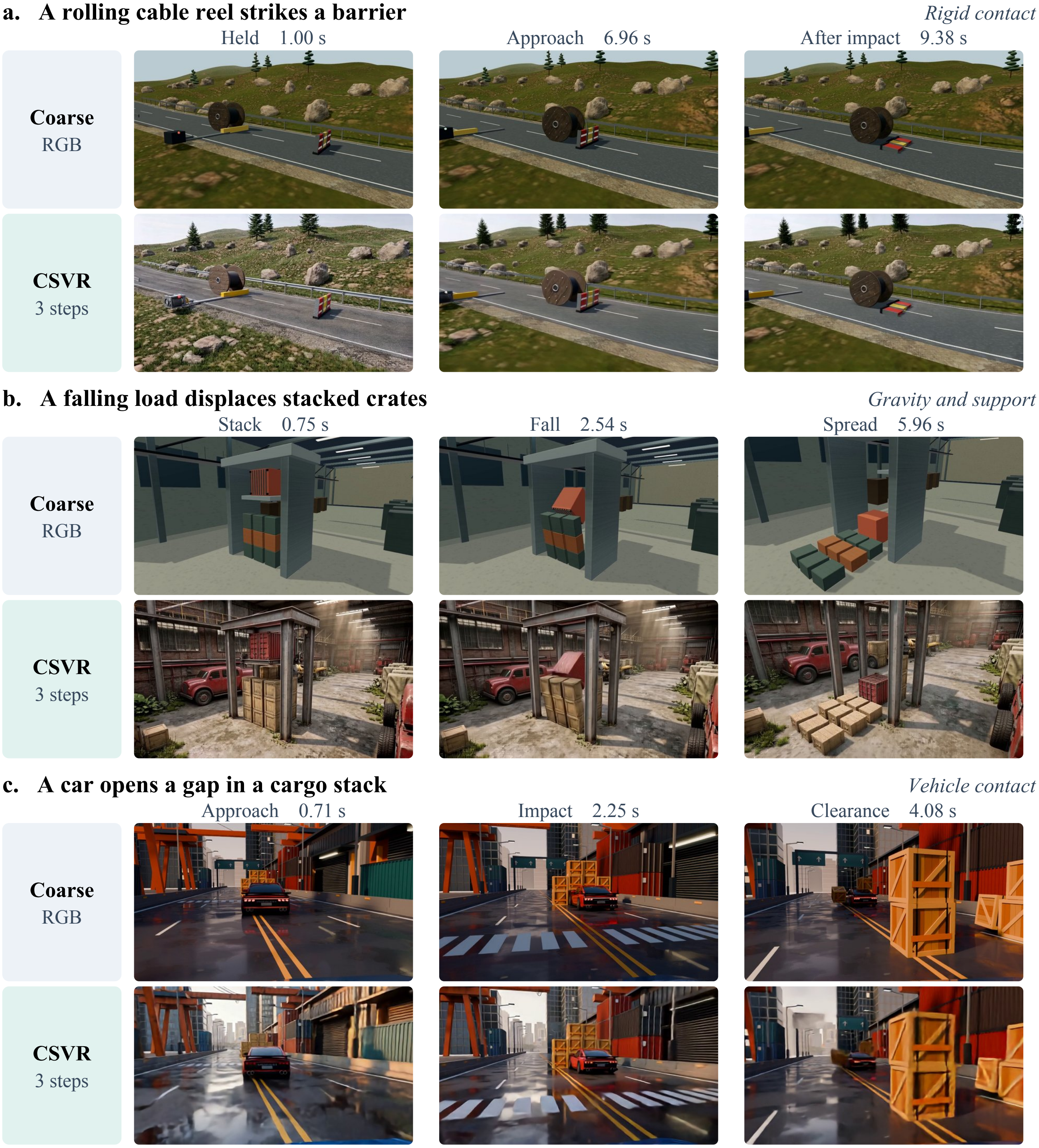}
\captionof{figure}{\textbf{Objects remain displaced after an impact.}
(a) A wheel stop holds a cable reel on a slope. When the stop retracts, the reel rolls downhill and knocks the barrier flat.
(b) A support slides away beneath the red load. The load tips into the stack and the smaller crates spread across the floor.
(c) A pursuit camera follows a car through a stack of crates. The opening remains visible as the camera approaches.
Rapier integrates the reel and barrier. In the driving scene the vehicle paths are prescribed and MuJoCo resolves crate contacts. Figure~\ref{fig:terminal} shows the two drivers' views of this event.}
\label{fig:impact-motion}
\end{minipage}\par

\clearpage
\noindent\begin{minipage}{\textwidth}
\noindent\textbf{What do two observers see as a channel opens?}\par\medskip
\captionsetup{hypcap=false}\centering
\includegraphics[page=16,width=.979\linewidth]{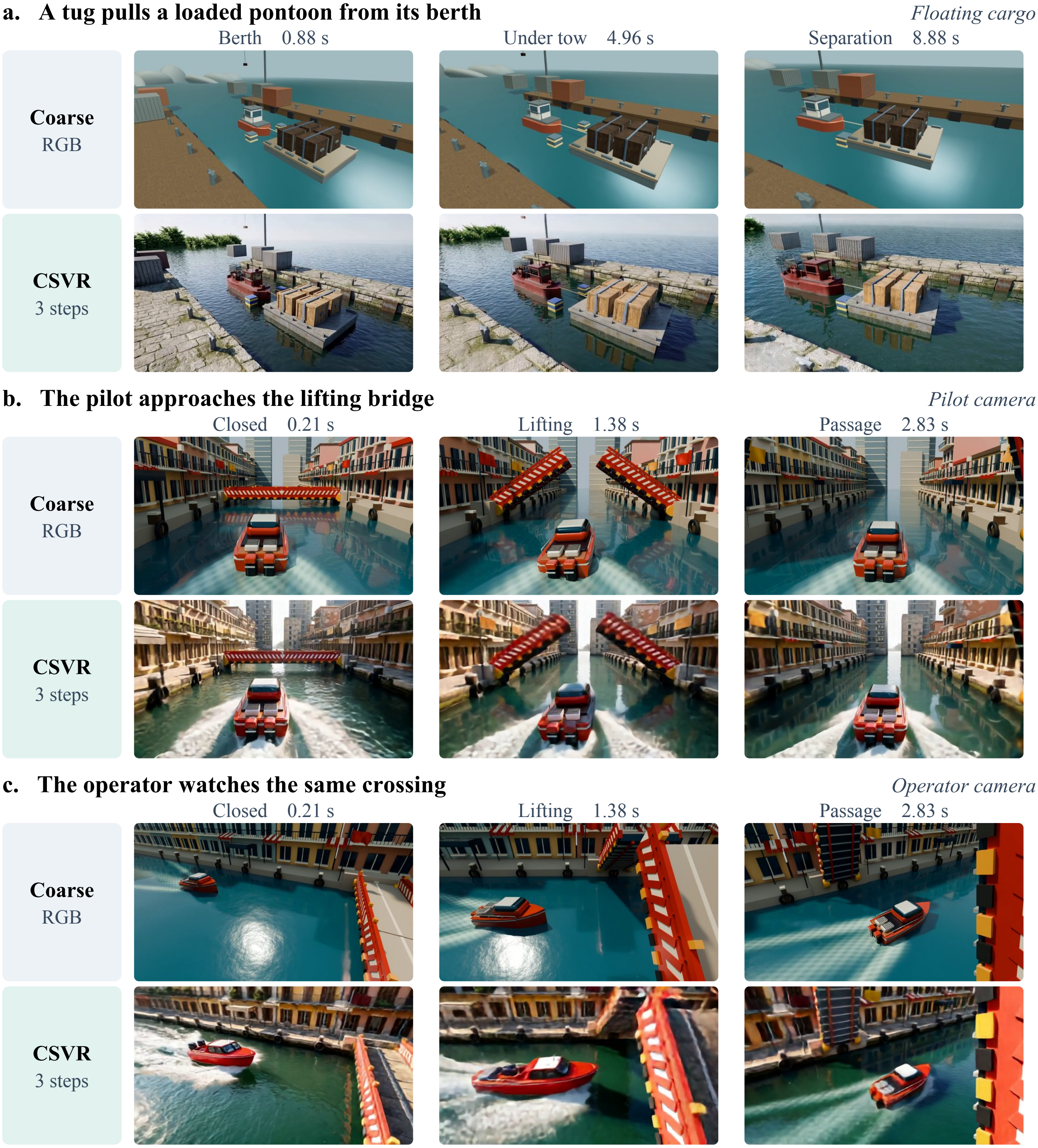}
\captionof{figure}{\textbf{Motion on water from a moving camera.}
(a) A tug draws a loaded pontoon away from its berth. The strip of water between the hull and the quay widens in both rows.
(b,c) Two cameras observe a single bridge opening. The pilot sees the two spans separate, while the operator sees the red boat cross beneath the raised span. The two renderers read different projections of the same state at the same times.
The canal simulation uses a damped height field. Reflections and foam are appearance cues. The comparison follows the boat and bridge through the crossing.}
\label{fig:water-motion}
\end{minipage}\par

\clearpage
\noindent\begin{minipage}{\textwidth}
\noindent\textbf{How much of the scene must the guide describe?}\par\medskip
\captionsetup{hypcap=false}\centering
\includegraphics[page=17,width=.979\linewidth]{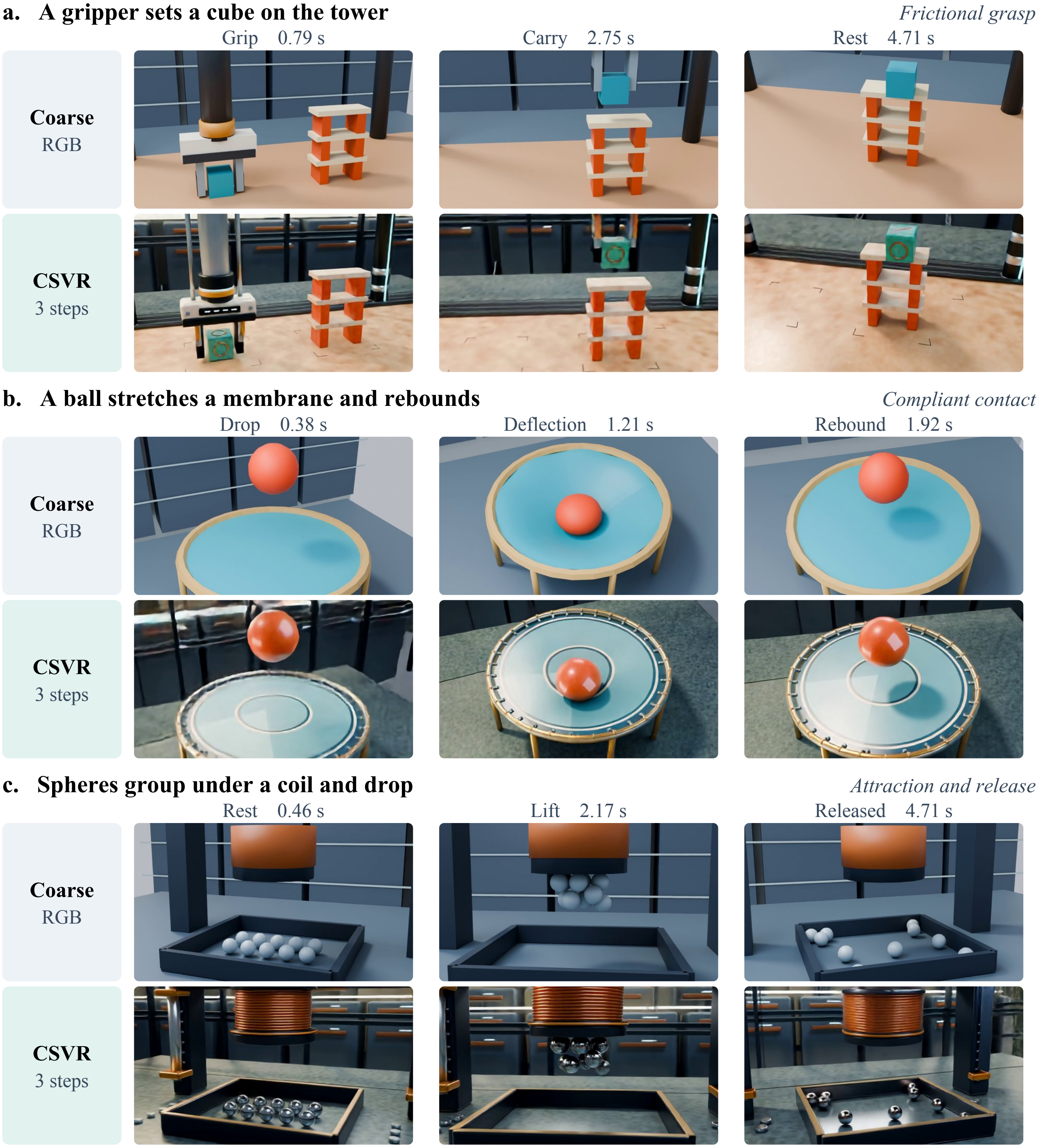}
\captionof{figure}{\textbf{Simple shaded geometry conveys the timing of contact.}
We render the simulated poses with simple shapes and diffuse materials. A detailed opening image specifies the appearance.
(a) The turquoise cube stays on the top plate after the gripper releases it.
(b) A ball deflects a membrane and rebounds. We draw the membrane with 15 radial samples and show the motion at 0.4 times physical speed.
(c) A prescribed attractive force lifts the spheres. When the force stops, the spheres fall back into the tray.
The generator adds surface markings, rim details and metallic reflections. Table~\ref{tab:matched-sensitivity} compares guide types on a separate set of five paths.}
\label{fig:reduced-motion}
\end{minipage}\par

\clearpage
\noindent\begin{minipage}{\textwidth}
\noindent\textbf{From contact to deformation}\par\medskip
\captionsetup{hypcap=false}\centering
\includegraphics[page=18,width=.979\linewidth]{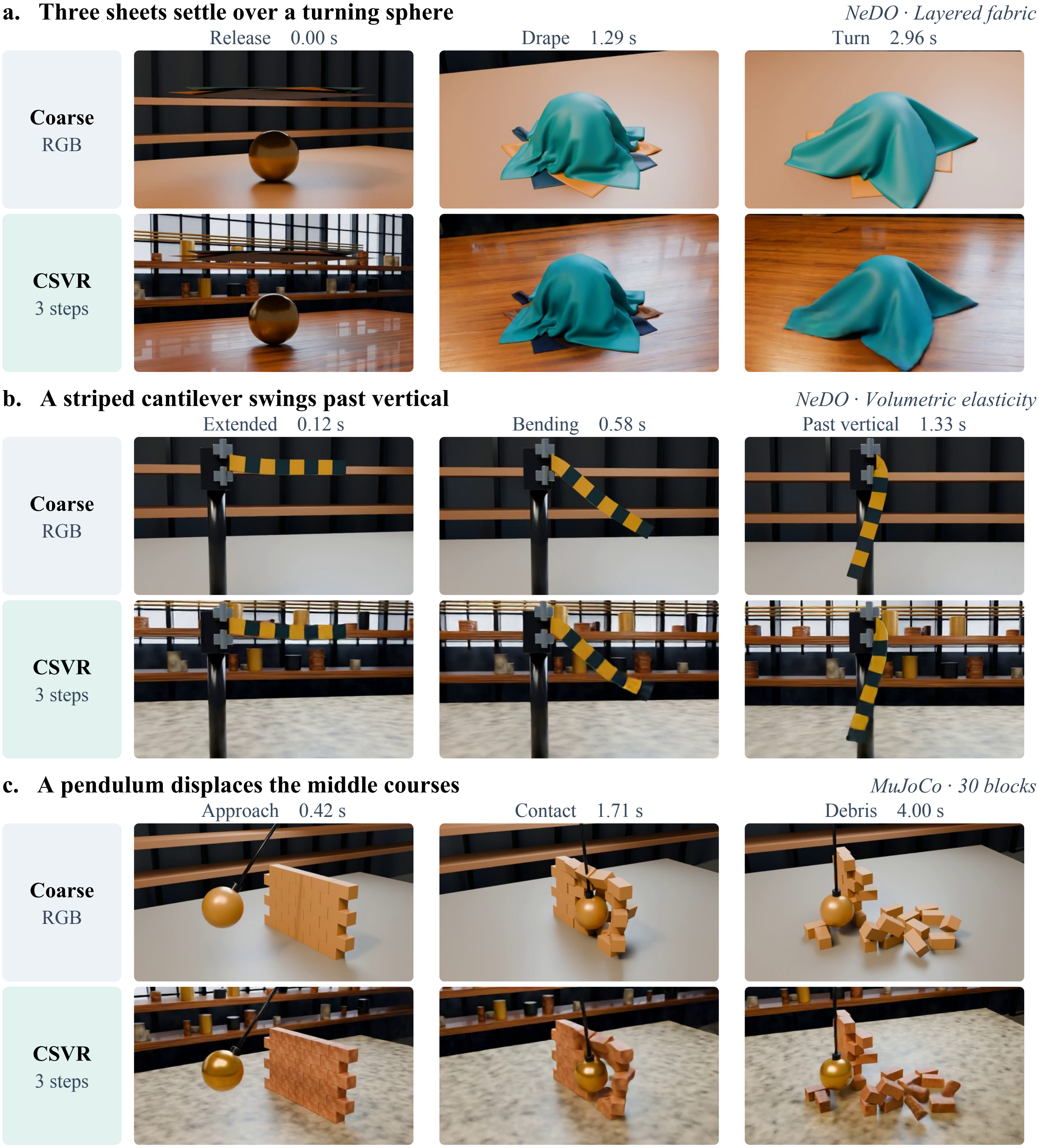}
\captionof{figure}{\textbf{How contact propagates through cloth, an elastic solid and a stack of loose blocks.}
Each column pairs the shaded guide with the corresponding three-step CSVR frame. A detailed Cycles rendering supplies the initial appearance.
We use \href{https://github.com/zhojyu/nedo}{Neural Deformable Optimizer (NeDO, Zhou et al.)} for (a) and (b).
(a) Three sheets fall over a sphere. The upper sheet comes to rest before the sphere turns and pulls the folds sideways.
(b) A cantilever with alternating stiffness bends under gravity. The free end swings past the clamp while the stripes follow the bend.
(c) A pendulum strikes a wall of 30 unbonded blocks. MuJoCo integrates the contacts at 1,200 Hz. The opening persists as the bob swings back.
Playback follows simulation time in (a) and runs at $0.4\times$ speed in (b) and (c).}
\label{fig:deformable-contact}
\end{minipage}\par
\clearpage
\noindent\begin{minipage}{\textwidth}
\noindent\textbf{Changing the obstacle and initial water depth}\par\medskip
\captionsetup{hypcap=false}\centering
\includegraphics[page=19,width=.979\linewidth]{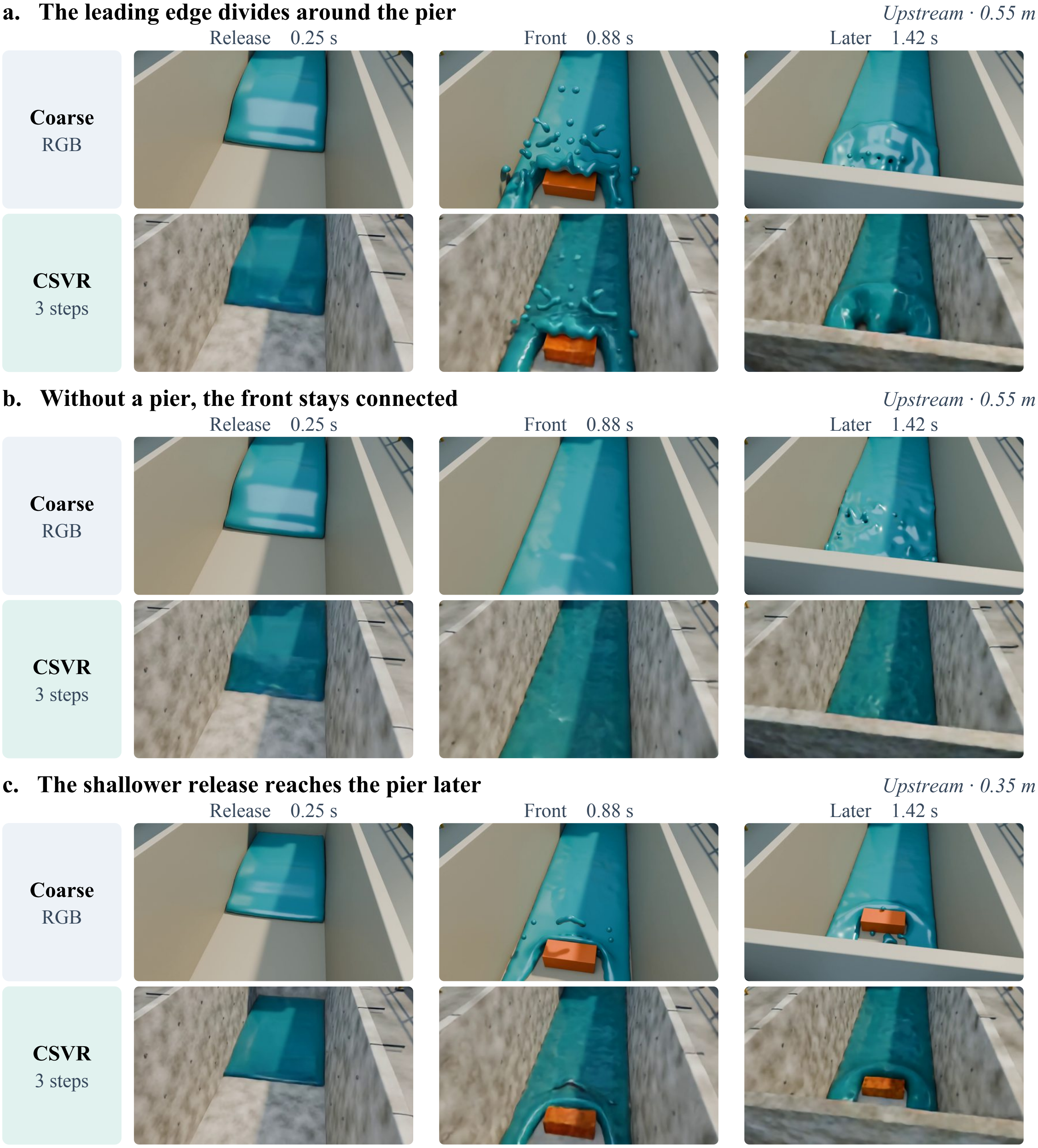}
\captionof{figure}{\textbf{Three releases seen from the same moving camera.}
We reconstruct the free surface of each Genesis SPH trajectory with pySplashSurf and render the meshes in Blender.
(a) Water from a 0.55\,m reservoir splits around a fixed pier.
(b) Removing the pier at the same depth leaves the advancing front connected across the channel.
(c) A 0.35\,m release reaches the pier later and leaves more of the top exposed.
In the particle traces, the first frame with at least 1\% of the particles past the upstream face of the pier occurs at 0.58\,s in (a) and 0.71\,s in (c). The rendered views show the different surface profiles at matched times.
Figure~\ref{fig:water-guide} tests whether the student carries the advancing front into the video when the guide materials change.}
\label{fig:release-depth}
\end{minipage}\par
\clearpage
\noindent\begin{minipage}{\textwidth}
\noindent\textbf{Which guide preserves the advancing water front?}\par\smallskip
\captionsetup{hypcap=false}\centering
\includegraphics[page=20,width=.958\linewidth]{figures/supplementary-plates.pdf}
\captionof{figure}{\textbf{A material change in the guide shifts the visible water front.}
The two top rows render identical meshes with the same moving camera and lights. The gray pass assigns one diffuse material to all surfaces. The RGB pass distinguishes water, concrete and the pier.
The two bottom rows show CSVR with the same appearance image, text, weights and seed. At 0.92\,s, the RGB-conditioned video shows water on both sides of the pier. With the gray guide the visible water remains upstream.}
\label{fig:water-guide}
\smallskip
\captionof{table}{\textbf{Visibility of the simulated water surface in CSVR video.}
Clay assigns a single gray material to the entire scene. Mono retains every decoded luma sample of the shaded RGB guide and removes chroma. All three runs use the same seed and first image for each view. We average frames 1 through 120 at 24~Hz and weight the six clips equally. Bold and underline indicate the best and second result within each metric.}
\label{tab:water-guide}
\smallskip
\small
\begin{tabular*}{.98\linewidth}{@{\extracolsep{\fill}}llcccccc@{}}
\toprule
 & & \multicolumn{3}{c}{Water mask IoU (\%) $\uparrow$}&\multicolumn{3}{c}{Grayscale AUC $\uparrow$}\\
\cmidrule(lr){3-5}\cmidrule(lr){6-8}
Camera & Release & Clay & Mono & RGB & Clay & Mono & RGB\\
\midrule
Overhead & 0.55 m, pier & {29.05} & \underline{77.65} & \textbf{79.12} & {0.540} & \underline{0.873} & \textbf{0.945}\\
Overhead & 0.55 m, open & {53.64} & \textbf{83.19} & \underline{80.63} & {0.741} & \underline{0.909} & \textbf{0.931}\\
Overhead & 0.35 m, pier & {30.21} & \textbf{75.65} & \underline{66.46} & {0.527} & \underline{0.846} & \textbf{0.873}\\
Upstream & 0.55 m, pier & {70.73} & \underline{73.70} & \textbf{96.12} & {0.834} & \underline{0.836} & \textbf{0.862}\\
Upstream & 0.55 m, open & {41.09} & \underline{89.75} & \textbf{96.78} & {0.710} & \textbf{0.888} & \underline{0.887}\\
Upstream & 0.35 m, pier & {31.36} & \underline{86.46} & \textbf{94.03} & {0.695} & \underline{0.807} & \textbf{0.940}\\
\midrule
\multicolumn{2}{l}{Mean} & {42.68} & \underline{81.07} & \textbf{85.52} & {0.675} & \underline{0.860} & \textbf{0.906}\\
\bottomrule
\end{tabular*}
\par\smallskip
\raggedright
We render a separate binary visibility mask from the water mesh at $240\times136$ pixels. We average each $4\times4$ block of video pixels and identify teal water when green and blue each exceed red by at least 16 on an eight-bit scale. Grayscale AUC measures how often water pixels are darker than nonwater pixels, counting ties as half.
\par\smallskip
\textbf{What carries the signal?} Preserving shading and material contrast in Mono recovers much of the difference between Clay and RGB. RGB increases mean IoU by 4.46 percentage points over Mono at the stated threshold. The ordering depends on the color cutoff. Mono leads RGB by 4.98 points at 8, while RGB leads by 9.00 points at 24. Both shaded guides outperform Clay at all three thresholds. These tests measure surface visibility in a dark-water, light-concrete scene. They do not estimate fluid velocity or pressure.
\end{minipage}\par

\clearpage
\noindent\begin{minipage}{\textwidth}
\section{Does the rendered water front follow the simulation?}
\label{sec:wet-switch}
\captionsetup{hypcap=false}
\centering
\includegraphics[page=21,width=.949\linewidth]{figures/supplementary-plates.pdf}
\captionof{figure}{\textbf{Water reaches a pier in an upstream view.} The top row marks visible water in a separate geometry pass. All CSVR rows share the first image, prompt and seed (42). At 0.83~s the RGB replay shows water on both sides of the pier. The white mesh replay still shows the front upstream.}
\label{fig:wet-switch}
\par\smallskip\raggedright
\textbf{A test at fixed image coordinates.}
We score locations where water appears or disappears. A separate pass gives the visibility mask $M_t(p)$ at pixel $p$ and frame $t$. We compare two times separated by $d$ frames and retain the set $\mathcal{C}_d$ of pairs $(p,t)$ with $M_t(p)\ne M_{t+d}(p)$. Let $Y_w$ and $Y_b$ be the grayscale intensities at that location when water and background are visible, respectively. In this concrete channel, water is darker than the surrounding concrete. We measure
\[
 A_d=\frac{100}{|\mathcal{C}_d|}\sum_{(p,t)\in\mathcal{C}_d}
 \left[\mathbf{1}\{Y_w<Y_b\}+\tfrac{1}{2}\mathbf{1}\{Y_w=Y_b\}\right].
\]
Here $\mathbf{1}$ denotes an indicator. A frozen frame scores 50\%. We average pixel pairs per clip and then weight clips equally. We use frames 1 to 120, downsampled to $240\times136$ as in Table~\ref{tab:water-guide}. Both camera motion and surface motion can change visibility.
\par\smallskip\centering
\captionof{table}{\textbf{Water visibility with and without chroma.} Each seed covers three releases from two cameras (18 clips per guide overall). $A_{12}$ compares observations half a second apart. IoU marks $\min(G,B)-R\ge16$ in 8-bit RGB. Grayscale AUC compares water and background within one frame. }
\label{tab:wet-switch}
\smallskip
\begingroup\small\setlength{\tabcolsep}{1pt}\renewcommand{\arraystretch}{1.1}
\begin{tabular*}{\linewidth}{@{\extracolsep{\fill}}lrrrrrrrrr@{}}
\toprule
&\multicolumn{3}{c}{$A_{12}$ (\%) $\uparrow$}&\multicolumn{3}{c}{Mask IoU (\%) $\uparrow$}&\multicolumn{3}{c}{Grayscale AUC $\uparrow$}\\
\cmidrule(lr){2-4}\cmidrule(lr){5-7}\cmidrule(lr){8-10}
Seed & Clay & Mono & RGB & Clay & Mono & RGB & Clay & Mono & RGB \\ \midrule
42 & {60.56} & \underline{80.66} & \textbf{86.59} & {42.68} & \underline{81.07} & \textbf{85.52} & {0.675} & \underline{0.860} & \textbf{0.906} \\
2027 & {62.79} & \underline{85.47} & \textbf{87.94} & {34.17} & \textbf{88.55} & \underline{86.28} & {0.706} & \underline{0.840} & \textbf{0.900} \\
4101 & {60.59} & \underline{86.21} & \textbf{86.73} & {32.23} & \textbf{85.71} & \underline{84.89} & {0.645} & \underline{0.856} & \textbf{0.869} \\
\midrule
Mean & {61.31} & \underline{84.11} & \textbf{87.09} & {36.36} & \underline{85.11} & \textbf{85.56} & {0.675} & \underline{0.852} & \textbf{0.892} \\
\bottomrule
\end{tabular*}\endgroup
\par\smallskip\raggedright
\textbf{Separating material contrast from color.}
We replace both chroma planes of the RGB guide with neutral values and verify exact equality of the decoded luma planes. This keeps shadows and material contrast. Clay assigns one diffuse material. At half a second, preserving luma recovers 22.8 percentage points over Clay. Adding chroma gives a further 3.0 points. At lags of six and 24 frames, RGB scores 84.5\% and 88.7\%, respectively. Mono scores 80.4\% and 85.7\%. RGB leads Mono on five of six camera--release combinations. Mono leads on the overhead view of the shallower release.
\end{minipage}\par

\clearpage
\noindent\begin{minipage}{\textwidth}
\section{Do different views preserve the same teammate cues?}
\label{sec:crew-agreement}
\captionsetup{hypcap=false}
\centering
\includegraphics[page=22,width=.982\linewidth]{figures/supplementary-plates.pdf}
\captionof{figure}{\textbf{Four viewpoints of a single catch.} Each player holds a corner of a sheet above a pool. The fabric dips under the ball and then lifts it. The left column shows the four shaded guides at 1.83~s. Each remaining column shows synchronized student frames at one simulator time. At 1.83~s, the player in violet is opposite A, to the right of B and to the left of D. The four replays share a simulation and use separate rendering histories.}
\label{fig:crew-agreement}
\par\medskip\raggedright
\textbf{One event, four cameras.}
We simulate a catch over a pool, a lift in a harbor and a high toss. For each event we reuse the camera paths, clothing assignments, prompts and first images. We render four views under three guides at seeds 42 and 2027, giving 72 clips. Gray converts each shaded frame to grayscale before encoding. Clay replaces the materials. These are separate offline runs of the three-step student.
\par\medskip\centering
\captionof{table}{\textbf{Agreement on a shared color cue.} Single counts correct suit hues in visible teammate regions. Joint requires two cameras to recover the intended hue for the same player at the same instant. The last three columns give the error in the triangulated ball center. We rank guides within each metric and average the six scene--seed groups equally.}
\label{tab:crew-agreement}
\smallskip
\begingroup\small\setlength{\tabcolsep}{1pt}\renewcommand{\arraystretch}{1.1}
\begin{tabular*}{\linewidth}{@{\extracolsep{\fill}}lrrrrrrrrr@{}}
\toprule
&\multicolumn{3}{c}{Single (\%) $\uparrow$}&\multicolumn{3}{c}{Joint (\%) $\uparrow$}&\multicolumn{3}{c}{Ball error (cm) $\downarrow$}\\
\cmidrule(lr){2-4}\cmidrule(lr){5-7}\cmidrule(lr){8-10}
Event & Clay & Gray & RGB & Clay & Gray & RGB & Clay & Gray & RGB \\ \midrule
Pool catch & \underline{39.7} & {32.1} & \textbf{99.7} & \underline{26.2} & {14.3} & \textbf{99.4} & {11.0} & \textbf{8.4} & \underline{10.0} \\
Harbor lift & \underline{98.3} & \textbf{99.0} & {96.0} & \underline{96.6} & \textbf{97.8} & {93.6} & \underline{8.2} & \textbf{6.6} & {8.4} \\
High toss & {61.6} & \underline{74.2} & \textbf{88.7} & {47.1} & \underline{61.5} & \textbf{81.6} & \textbf{37.5} & \underline{37.7} & {42.2} \\
\midrule
Mean & {66.6} & \underline{68.4} & \textbf{94.8} & {56.6} & \underline{57.9} & \textbf{91.5} & \underline{18.9} & \textbf{17.6} & {20.2} \\
\bottomrule
\end{tabular*}\endgroup
\par\medskip\raggedright
\textbf{Matched regions.}
At $480\times272$, we retain simulated clothing masks of at least 128 pixels and skip the first frame. A region passes when its assigned hue wins a unique plurality and covers at least 35\% of the mask. An abstention counts as a miss. All guides use the same 6,430 pairs of observations, with repeated measurements of the same players. Gray leads in the harbor. The largest RGB gain occurs in the pool.
\par\smallskip
\textbf{Sensitivity.}
Without the pool, joint accuracy averages 87.6\% for RGB, 79.7\% for Gray and 71.8\% for Clay. Over all events, RGB leads at both 25\% and 45\% coverage thresholds.
\par\smallskip
\textbf{Geometry.}
We locate the ball by color near the image center and fit a point to the four calibrated rays. We cap errors at 100~cm and charge the cap if any detection is missing. The high toss is difficult even on the simulator frames, where this detector gives 23.9~cm error. The gain in clothing color does not extend to this localization measure.
\end{minipage}\par

\clearpage
\noindent\begin{minipage}{\textwidth}
\section{Does the rendered trajectory identify the intervention?}
\label{sec:response}
\captionsetup{hypcap=false}\centering
\includegraphics[page=23,width=.978\linewidth]{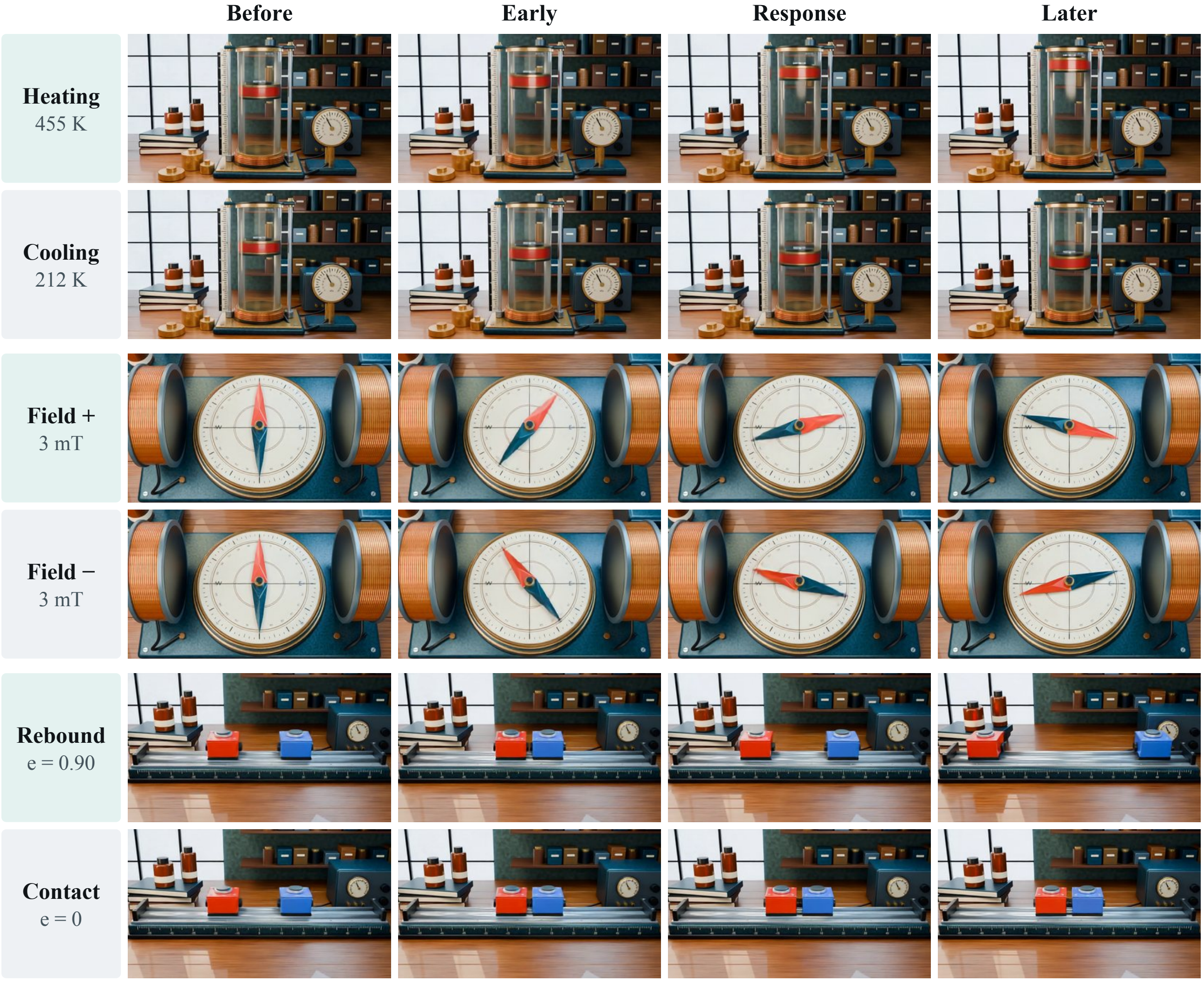}
\captionof{figure}{\textbf{Changing one physical parameter under a fixed prompt.}
Each row shows four frames of an RGB-guided student video at seed 2027. Paired rows share their initial image and camera. The upper pair shows the piston at 0.42, 1.13, 2.00 and 4.38~s. The middle pair shows the needle at 0.42, 0.96, 1.25 and 2.08~s. The lower pair shows the gliders at 1.33, 2.00, 3.00 and 4.67~s. The weak rebound also enters the measurements.}
\label{fig:bench-pairs}
\par\medskip\raggedright
\textbf{Heating and cooling.}
An ideal gas at 300~K supports a constant load. At 0.5~s we change the bath temperature $T_b$. With initial height $h_0=90$~mm and time constant $\tau=1.42$~s, the height after a further $u$ seconds is $h(u)=h_0[T_b+(300\,\mathrm{K}-T_b)\exp(-u/\tau)]/(300\,\mathrm{K})$. The two temperatures move the same piston in opposite directions.
\par\smallskip
\textbf{Reversing a field.}
At 0.5~s a uniform field $B=\pm3$~mT acts on a horizontal dipole. For clockwise angle $\theta$ from the initial direction, $I\ddot\theta+b\dot\theta=\mu B\cos\theta$, where $I$ is the moment of inertia, $b$ is the damping coefficient and $\mu$ is the magnetic moment. A fourth-order Runge--Kutta solver integrates the motion at 480~Hz. The sign of the field determines which end swings to the right.
\par\smallskip
\textbf{Rebound after contact.}
Two equal masses approach at 0.128~m/s each. At 1.992~s they collide and separate at $e$ times their approach speed. The coefficient of restitution $e$ takes values 0, 0.32 and 0.90. We added the intermediate setting after observing a missing glider in a pilot run. The program determines each trajectory before rendering.
\end{minipage}\par

\clearpage
\noindent\begin{minipage}{\textwidth}
\noindent\textbf{Measuring motion against the simulator}\par\medskip
\captionsetup{hypcap=false}\centering
\includegraphics[page=24,width=.986\linewidth]{figures/supplementary-plates.pdf}
\captionof{figure}{\textbf{Heating, positive field and strong rebound.} Colored curves show the mean luma-based readout across the six seeds for the indicated guide. The dotted curve shows the programmed motion. The piston and gliders use camera projections relative to the initial pose. For display we unwrap the needle axis continuously from its initial direction. All three views have a fixed camera.}
\label{fig:physical-traces}
\par\medskip\raggedright
\textbf{Reading motion from video.}
We read only the decoded luma plane of the student video. For the piston and gliders we match image gradients from the first generated frame by normalized cross-correlation along the axis of motion. We subtract the initial position and compare the resulting displacement or separation change with the projected simulator centers. For the needle we fit the axis of the dark pointer on the light dial using its second angular moment. We measure its error modulo $180^\circ$. A reversal of both poles leaves this axis unchanged.
\par\smallskip
\textbf{Scoring.}
Within each apparatus, all replays share a detailed first image and a prompt. We pair the seeds across guides. We start at frame 13 for the bath and field, and frame 48 for the collision, using zero-based indices. We retain every frame through 120, including weak matches. We first average the absolute error within a clip, then weight parameter settings and seeds equally within each apparatus. For each clip, we also select the programmed trajectory with the smallest error among the two or three alternatives. A tie counts as incorrect.
\par\medskip\centering
\captionof{table}{\textbf{Trajectory error after the inputs diverge.} The last column counts correct trajectory matches across all seven settings at three seeds. A choice fixed per apparatus can recover at most nine of 21. We compare guides within each seed group.}
\label{tab:instrument-fidelity}
\smallskip
\begingroup\small\setlength{\tabcolsep}{2pt}\renewcommand{\arraystretch}{1.11}
\begin{tabular*}{\linewidth}{@{\extracolsep{\fill}}llrrrr@{}}
\toprule
Seeds & Guide & Piston (px) $\downarrow$ & Axis ($^\circ$) $\downarrow$ & Separation (px) $\downarrow$ & Correct $\uparrow$ \\ \midrule
Initial & Clay & \textbf{2.55} & {2.75} & \underline{3.59} & \textbf{21} \\
 & Mono & \underline{2.75} & \textbf{1.53} & \textbf{2.39} & \textbf{21} \\
 & RGB & {2.76} & \underline{2.05} & {13.26} & \underline{20} \\
\midrule
Repeat & Clay & \textbf{2.33} & {2.69} & \underline{4.53} & \textbf{21} \\
 & Mono & \underline{2.70} & \textbf{1.47} & \textbf{2.39} & \textbf{21} \\
 & RGB & {2.73} & \underline{1.96} & {7.00} & \textbf{21} \\
\bottomrule
\end{tabular*}\endgroup
\par\medskip\raggedright
\textbf{What the comparison isolates.}
The initial seeds are 42, 2027 and 4101. We fixed the readouts before generating the repeat panel at seeds 7919, 104729 and 130363. The two panels comprise 126 videos with the same seven trajectories. Repetition measures sensitivity to sampling noise within these scenes.
\par\smallskip
\textbf{Visibility and precision.}
One RGB replay at zero restitution loses a glider. Its 96.8-pixel error contributes to the reported mean. All three guides identify every programmed response in the repeat panel. The lowest displacement error for the piston comes from Clay, while Mono gives the smallest angular error in both panels.   \par\smallskip   \textbf{Sensitivity to the tracker.}   Changing the Gaussian smoothing scale before gradient matching from 2 to 3.5 pixels preserves the trajectory choices. In the repeat panel, mean glider separation errors change to 3.94 pixels for Clay, 3.31 for Mono and 2.26 for RGB. The order reverses for RGB, so the images support a more reliable comparison of outcomes than of small localization differences.
\end{minipage}\par

\clearpage
\noindent\begin{minipage}{\textwidth}
\section{Does the renderer follow a change in event time?}
\label{sec:retime}
\captionsetup{hypcap=false}\centering
\includegraphics[page=25,width=.97\linewidth]{figures/supplementary-plates.pdf}
\captionof{figure}{\textbf{The same video timestamp under four start times.}
At 1.75~s, the needle has swung past horizontal in the first column and has barely moved in the third. At 2.00~s, only the first pair of gliders has met. Each column uses a different shaded guide with the same noise seed (7919).}
\label{fig:retime}
\par\medskip\raggedright
\textbf{Intervention.}
To isolate control over event timing, we hold the initial state for $d\in\{0,8,24,40\}$ frames. At frame $t$, the renderer receives the original guide frame $\max(0,t-d)$. We verify the decoded guide samples, keep the prompt, first image, camera and noise seed fixed, and generate each video anew. The hold delays the entire trajectory.
\par\smallskip
\textbf{Measuring the shift.}
Let $x_t$ denote the original simulator trajectory and $y^{(d)}_t$ the reading from a generated video. We fit an integer shift $\hat k_d$ independently for each replay. With $[u]_{0}^{120}$ denoting clipping to the recorded interval, we use
\[
\hat k_d=\underset{k\in\{-8,\ldots,56\}}{\arg\min}
 \sum_{t=1}^{120} D\!\left(y^{(d)}_t,x_{[t-k]_{0}^{120}}\right),
 \qquad \epsilon_d=\left|\hat k_d-\hat k_0-d\right|.
\]
We use the absolute displacement or angular distance $D$ from Sec.~\ref{sec:response} and take the smallest minimizer. Subtracting the original fit removes a constant offset shared by a matched set. A set is ordered if $\hat k_0<\hat k_8<\hat k_{24}<\hat k_{40}$. Identical outputs fail this test.
\par\medskip\centering
\captionof{table}{\textbf{Temporal control in frames at 24 Hz.} For each apparatus, we report the mean of $\epsilon_d$ over the three nonzero delays, parameter settings and seeds. The final columns show the percentage of sets within one frame at each delay and the count in strict temporal order. Each guide has 42 sets.}
\label{tab:retime}
\begingroup\small\setlength{\tabcolsep}{1pt}\renewcommand{\arraystretch}{1.13}
\begin{tabular*}{\linewidth}{@{\extracolsep{\fill}}lrrrrrrr@{}}
\toprule
&\multicolumn{3}{c}{Mean shift error (frames) $\downarrow$}&\multicolumn{3}{c}{Within one frame (\%) $\uparrow$}& Ordered $\uparrow$\\
\cmidrule(lr){2-4}\cmidrule(lr){5-7}
Guide & Piston & Needle & Gliders & $d=8$ & $d=24$ & $d=40$ & Sets \\ \midrule
Clay & \textbf{0.22} & {0.31} & \underline{0.09} & \textbf{100.0} & \textbf{100.0} & \underline{97.6} & \textbf{42} \\
Mono & \underline{0.25} & \textbf{0.03} & \textbf{0.00} & \textbf{100.0} & \textbf{100.0} & \textbf{100.0} & \textbf{42} \\
RGB & {0.36} & \underline{0.14} & \textbf{0.00} & \textbf{100.0} & \textbf{100.0} & \textbf{100.0} & \textbf{42} \\
\bottomrule
\end{tabular*}\endgroup
\par\medskip\raggedright
\textbf{Timing and precision.}
Across all three guides the median fitted shifts are 8, 24 and 40 frames, respectively. At the wider tracking scale, 42 of 42 sets preserve the order for Clay, 42 for Mono and 42 for RGB. Only one of the 378 shifts differs from the requested delay by more than one frame. It occurs under Clay at $d=40$. Averaging over the seven trajectories gives mean absolute errors of 0.19 frames for Clay, 0.08 for Mono and 0.14 for RGB.
\par\smallskip
\textbf{Scope.}
Each of the 6 seeds contributes seven programmed trajectories under three guides. The 504 replays include 126 original observations from Table~\ref{tab:instrument-fidelity}. This test measures how closely a video follows the simulation clock. Table~\ref{tab:wmb74} reports the wall-clock rendering time separately.
\end{minipage}\par

\clearpage
\noindent\begin{minipage}{\textwidth}
\section{Can other players see the effect of one missing action?}
\label{sec:other-views}
\captionsetup{hypcap=false}\centering
\includegraphics[page=26,width=.97\linewidth]{figures/supplementary-plates.pdf}
\captionof{figure}{\textbf{Withholding one corner command.}
Four players lower a sheet to catch a ball and raise it again. When A holds one corner fixed, the ball rolls to B's right and C's left, then out of the catch. Each row compares two CSVR replays from the same moving camera with a shaded RGB guide and seed 42.}
\label{fig:observer-branches}
\par\medskip\raggedright
\textbf{One intervention, three observers.}
For each event in Sec.~\ref{sec:crew-agreement}, we run the simulation twice. We first execute all four commands. We then fix A's corner at its initial position, keeping the other commands unchanged. Each observer follows the original camera path in both runs, so a camera change cannot reveal the missing command. Within each pair the text, first image, decoded guide prefix and seed are identical. The common prefix lasts 20 frames in the pool and high toss and 15 in the harbor. We render each pair with three guides and two seeds, yielding 108 offline videos.
\par\smallskip
\textbf{Can the observer distinguish the two outcomes?}
We project the ball from the four-command simulation into both videos. At the same pixels in each replay we measure the strength of edges near the predicted contour. A pair passes if the mean edge response is strictly larger in the four-command replay. We also compare the fraction of a central disk with the expected ball color. All 18 pairs per guide pass both tests. We therefore report the measured differences for each event.
\par\medskip\centering
\captionof{table}{\textbf{Response to one missing action.} Differences subtract the fixed-corner reading from the four-command reading, averaged over six pairs per event. Larger values indicate stronger separation. The last column counts events and seeds for which all three observers pass the edge test.}
\label{tab:other-views}
\begingroup\small\setlength{\tabcolsep}{1pt}\renewcommand{\arraystretch}{1.13}
\begin{tabular*}{\linewidth}{@{\extracolsep{\fill}}lrrrrrrr@{}}
\toprule
&\multicolumn{3}{c}{Edge gap (luma units) $\uparrow$}&\multicolumn{3}{c}{Color gap (percentage points) $\uparrow$}&Sets $\uparrow$\\
\cmidrule(lr){2-4}\cmidrule(lr){5-7}
Guide & Pool & Harbor & High toss & Pool & Harbor & High toss & All three \\ \midrule
Clay & \underline{42.53} & \underline{35.73} & \underline{26.63} & \textbf{75.8} & \underline{84.1} & {76.2} & \textbf{6} \\
Mono & \textbf{43.74} & {32.29} & {20.10} & \underline{75.3} & \textbf{84.5} & \underline{78.4} & \textbf{6} \\
RGB & {37.56} & \textbf{38.91} & \textbf{27.23} & {68.3} & {76.6} & \textbf{82.1} & \textbf{6} \\
\bottomrule
\end{tabular*}\endgroup
\par\medskip\raggedright
\textbf{Contour sampling.}
The simulator selects 40 to 89 frames per camera. We require a projected ball radius $r$ of at least 12 pixels, a center more than $1.35r$ from the image boundary and a separation of at least 1.5 times the sum of both radii when both centers are in front. On each of 96 rays, we take the largest absolute luma change across $0.08r$ at distances from $0.80r$ to $1.22r$ and average over rays and frames. In the central disk of radius $0.72r$, blue pixels must exceed red by 40 and green by 16 on the 8-bit scale. For an orange ball, we exchange red and blue. The margins measure contrast at the programmed position.
\par\smallskip
\textbf{Checking both positions.}
Fabric edges can also raise the contour score. Where both projections meet the sampling criteria, we subtract the same edge difference at the alternative position. Each guide passes all 18 comparisons and all 12 with at least ten shared frames. The change in ball position is visible under every guide. Preserving a teammate's suit color across views is more sensitive to the guide (Table~\ref{tab:crew-agreement}).
\end{minipage}\par

\clearpage
\noindent\begin{minipage}{\textwidth}
\section{Can a new observation override the first frame?}
\label{sec:cue-change}
\captionsetup{hypcap=false}
\centering
\includegraphics[page=27,width=.952\linewidth]{figures/supplementary-plates.pdf}
\captionof{figure}{\textbf{Two views of a color change during a high toss.} Both cameras follow the ball upward. When they return, look at the player opposite each observer. In C's view the orange suit turns blue in the second replay. In D's view the blue suit turns orange. The camera tracks and simulated motion are identical across replays. These are student outputs at full guide chroma with seed 2027.}
\label{fig:cue-change}
\par\smallskip\raggedright
\textbf{Intervention.}
A renderer could retain the opening colors in Table~\ref{tab:crew-agreement}. We fix the first image, prompt and seed, then reverse the signed chroma inside both projected suit masks from frame 49 onward. All decoded luma values match across branches. The detector recovers both assignments on every scored guide sample, even at 55\% chroma.
\par\smallskip\centering
\captionof{table}{\textbf{Guide priority and color updates.} Original and Switched each require the correct hue in both cameras. The last four columns require success in both branches for the same player and time. Entries are percentages. We rank schedules separately at each chroma strength.}
\label{tab:cue-change}
\smallskip
\begingroup\small\setlength{\tabcolsep}{1.7pt}\renewcommand{\arraystretch}{1.04}
\begin{tabular*}{\linewidth}{@{\extracolsep{\fill}}llrrrrrr@{}}
\toprule
&&\multicolumn{2}{c}{One branch}&\multicolumn{4}{c}{Both branches}\\
\cmidrule(lr){3-4}\cmidrule(lr){5-8}
Chroma & Priority $\gamma$ & Original $\uparrow$ & Switched $\uparrow$ & Pool $\uparrow$ & Harbor $\uparrow$ & High toss $\uparrow$ & Mean $\uparrow$ \\ \midrule
100\% & $(1,1,1)$ & {84.8} & {10.0} & \underline{0.0} & {0.0} & {28.4} & {9.5} \\
100\% & $(1,4,4)$ & \underline{99.0} & \underline{44.4} & \underline{0.0} & \textbf{50.0} & \underline{83.3} & \underline{44.4} \\
100\% & $(4,1,4)$ & {85.7} & {22.2} & \underline{0.0} & \underline{13.7} & {52.8} & {22.2} \\
100\% & $(4,4,1)$ & \textbf{99.8} & \textbf{54.4} & \textbf{19.6} & \textbf{50.0} & \textbf{93.3} & \textbf{54.3} \\
\midrule
55\% & $(1,1,1)$ & {84.4} & {4.8} & \underline{0.0} & {0.0} & {13.8} & {4.6} \\
55\% & $(1,4,4)$ & \textbf{99.9} & \underline{32.4} & \underline{0.0} & \underline{49.6} & \underline{47.5} & \underline{32.4} \\
55\% & $(4,1,4)$ & {87.7} & {15.6} & \underline{0.0} & {0.0} & {46.8} & {15.6} \\
55\% & $(4,4,1)$ & \underline{99.8} & \textbf{40.9} & \textbf{19.6} & \textbf{50.0} & \textbf{52.8} & \textbf{40.8} \\
\bottomrule
\end{tabular*}\endgroup
\par\smallskip\raggedright
\textbf{Paired score.}
We use the hue rule of Table~\ref{tab:crew-agreement} on frames 73 through 120 at 24~Hz. Both views must contain at least 128 mask pixels for the scored player. This leaves 56, 78 and 94 player--time pairs per seed. We average rates equally over the three scenes and seeds 42, 2027 and 4101. The 288 videos share trajectories. A guide that contains only luma gives identical inputs for opposite assignments.
\par\smallskip
\textbf{When does priority help?}
We compared schedules after inspecting the default replays. At full chroma, $(4,4,1)$ raises paired accuracy from 9.5\% with unit weights to 54.3\%. At equal total weight, $(1,4,4)$ reaches 44.4\% and $(4,1,4)$ reaches 22.2\%. Reducing suit chroma to 55\% lowers the default score to 40.8\%. The pool remains difficult at full strength. Table~\ref{tab:transfer} tests color across the whole scene with stable suit assignments.
\end{minipage}\par

\clearpage
\noindent\begin{minipage}{\textwidth}
\section{How much color do four cameras need?}
\label{sec:transfer}
\captionsetup{hypcap=false}
\centering
\includegraphics[page=28,width=.994\linewidth]{figures/supplementary-plates.pdf}
\captionof{figure}{\textbf{Teammate recognition and ball localization across five settings.} Each group of four bars follows the legend order from top to bottom. Higher accuracy is better on the left and lower error is better on the right. In the pool, both color guides preserve the suits. In the high toss, reducing chroma improves the estimated ball position at both seeds.}
\label{fig:transfer}
\par\medskip\raggedright
\textbf{A whole-scene intervention.}
Here the suit assignments remain fixed. We vary color throughout the guide, including the fabric and water. Before encoding, we scale each pixel's difference from its grayscale value by 0.55 or 1.30, clipping to the display range. We keep the same prompt, first image and simulated trajectory for each view. Table~\ref{tab:crew-agreement} contributes 72 of the 108 videos. The remaining 36 cover the extra color levels and a repeat.
\par\medskip\centering
\captionof{table}{\textbf{Motion and appearance under different guide strengths.} Selection uses the harbor at seed 42. Transfer averages the five settings in Fig.~\ref{fig:transfer} equally. Repeat uses the same harbor with a fresh seed (4101). Each setting includes all four views. We rank within each group.}
\label{tab:transfer}
\smallskip
\begingroup\small\setlength{\tabcolsep}{1pt}\renewcommand{\arraystretch}{1.06}
\begin{tabular*}{\linewidth}{@{\extracolsep{\fill}}llrrrrrr@{}}
\toprule
Split & Guide & Time $\uparrow$ & Local $\uparrow$ & Gap (frames) $\downarrow$ & Scale (\%) $\downarrow$ & Joint (\%) $\uparrow$ & Ball (cm) $\downarrow$ \\ \midrule
Selection & Clay & \underline{0.9929} & {0.8849} & \textbf{0.25} & {5.05} & \underline{96.44} & {8.67} \\
 & Gray & {0.9915} & {0.9243} & \underline{0.50} & \textbf{3.73} & \textbf{97.79} & \textbf{6.73} \\
 & 55\% & {0.9926} & \underline{0.9476} & \textbf{0.25} & {4.86} & {94.81} & {8.11} \\
 & RGB & {0.9923} & \textbf{0.9481} & \textbf{0.25} & {5.41} & {93.08} & {8.39} \\
 & 130\% & \textbf{0.9930} & {0.9472} & \textbf{0.25} & \underline{4.84} & {91.15} & \underline{7.95} \\
\midrule
Transfer & Clay & {0.9847} & {0.7135} & {1.35} & \textbf{6.22} & {48.66} & {20.95} \\
 & Gray & {0.9867} & {0.8459} & {1.70} & \underline{6.82} & {49.89} & \underline{19.75} \\
 & 55\% & \underline{0.9884} & \underline{0.8819} & \underline{0.50} & {6.85} & \underline{88.69} & \textbf{15.04} \\
 & RGB & \textbf{0.9885} & \textbf{0.8901} & \textbf{0.40} & {7.55} & \textbf{91.20} & {22.58} \\
\midrule
Repeat & 55\% & \underline{0.9901} & \textbf{0.9441} & \textbf{0.25} & \textbf{6.55} & \textbf{93.85} & \textbf{8.18} \\
 & RGB & \textbf{0.9905} & \underline{0.9428} & \textbf{0.25} & \underline{7.84} & \underline{93.56} & \underline{8.20} \\
\bottomrule
\end{tabular*}\endgroup
\par\medskip\raggedright
\textbf{Where and when does the image change?}
We convert every video to grayscale at $240\times136$ and measure absolute differences between consecutive frames from frame 1 through 120. Time correlates the frame means with the same shaded RGB reference for every method. Local correlates changes in a $12\times8$ grid after subtracting the frame mean. Gap measures the distance between peaks. Scale measures the absolute percentage error in mean change. We average these four measures over cameras. Joint and Ball use the hue and triangulation rules in Table~\ref{tab:crew-agreement}.
\par\smallskip
\textbf{Selection and transfer.}
Among the two modified color levels, 55\% leads 130\% narrowly in local correlation on the selection run. We carry 55\% forward. On transfer, RGB gives the highest joint accuracy and local correlation. The reduced guide yields a smaller mean ball error (15.04 versus 22.58~cm). The largest differences occur in the high toss, where the tracker must locate the ball against the sky and the water. The gap narrows to 0.02~cm in the harbor repeat. These correlations include camera movement and can reward a close copy of the reference. The five settings reuse three trajectories.
\end{minipage}\par

\end{document}